\documentclass{article}
\usepackage{microtype,graphicx,booktabs,adjustbox,longtable}
\usepackage[hyperfootnotes=false]{hyperref}
\usepackage{xurl}

\usepackage[preprint]{icml2027}
\usepackage{bookmark}
\usepackage{amsmath,amssymb,amsthm,mathtools,bm,array}
\usepackage{placeins,tikz}
\newcommand{\inlineid}[1]{\refstepcounter{equation}\label{#1}\nobreak\hspace{.28em}\textup{(\theequation)}}
\newcommand{\E}{\mathbb E}
\newcommand{\R}{\mathbb R}
\newcommand{\TV}{d_{\mathrm{TV}}}
\newcommand{\norm}[1]{\left\lVert #1\right\rVert}
\newcommand{\diag}{\operatorname{diag}}
\newcommand{\Cov}{\operatorname{Cov}}
\newcommand{\SiLU}{\operatorname{SiLU}}
\newcommand{\dd}{\mathrm{d}}
\newcommand{\pos}[1]{\left[#1\right]_+}
\newtheorem{theorem}{Theorem}

\newtheorem{proposition}{Proposition}
\newtheorem{corollary}{Corollary}
\theoremstyle{remark}

\icmltitlerunning{Algebraic Velocity Fields}
\hypersetup{pdfauthor={Adhiraj Banerjee},pdfsubject={Preprint},pdftitle={Algebraic Velocity Fields: When Better Velocity Prediction Leads to Worse Transport}}
\begin{document}
\lefthyphenmin=2 \righthyphenmin=3
\twocolumn[
\icmltitle{Algebraic Velocity Fields:\texorpdfstring{\\}{ }When Better Velocity Prediction Leads to Worse Transport}
\begin{icmlauthorlist}\icmlauthor{Adhiraj Banerjee}{iitk}\end{icmlauthorlist}
\icmlaffiliation{iitk}{Department of Electrical Engineering, Indian Institute of Technology Kanpur, India}
\icmlcorrespondingauthor{Adhiraj Banerjee}{\mbox{\href{mailto:adhirajbanerjee35@gmail.com}{adhirajbanerjee35@gmail.com}}}
\vskip 0.3in]
\printAffiliationsAndNotice{}
\begin{abstract}
A lower flow-matching loss can yield worse samples at the same inference budget. To explain this reversal, we study algebraic velocity fields (AVF), 19 ways to combine network outputs with the state and optional observations. In a balanced Gaussian mixture, the radius helps distinguish two scales. Multiplying a coordinate by a bounded radial feature improves velocity prediction over an additive fit in every dimension. Coarse steps underestimate the radius and steer too many samples toward the narrower component. In sufficiently high dimension, the additive fit has lower Wasserstein error than both the multiplicative fit and the exact field on any fixed Euler grid with at least two steps or any fixed explicit midpoint grid. For the multiplicative fit and the exact field, $\Theta(\log d)$ suitably spaced Euler steps are necessary and sufficient for vanishing squared Wasserstein error per coordinate. In all nine trained network pairs, access to the radius improves velocity prediction but worsens transport at four Euler steps. At 32 it improves both. The budget also changes model rankings in planar generation and synthetic restoration. At four Euler steps, combining state and observation gains improves image PSNR by $.95$~dB and speech SI-SDR by $.63$~dB over a three-head sum.
\end{abstract}

\section{Introduction}\label{sec:starintro}
Flow matching learns a velocity field along a prescribed probability path \citep{lipman2023}. With the same backbone and target, a network can predict velocity directly, scale the evolving state, or combine state and observation gains with a residual. We introduce \emph{algebraic velocity fields} (AVF), a family of 19 interfaces. Alongside established predictors and controls, we propose LearnedAffine, GatedAffine, DualAffine and PathAffine.

\emph{Does better velocity prediction imply better transport?} The loss measures velocity error along the training path. A feature that improves prediction there can mislead a solver at states produced by its own steps. Small estimation errors can disrupt sampling \citep{zhou2026small}. We show that discretization alone can favor a simpler predictor over the exact field.

\textbf{Why the ranking reverses.} In $d=128$, take a Gaussian source ($\sigma=.487$) and a balanced Gaussian mixture with scales $1/\sqrt{101}$ and $3/\sqrt{10}$. Allowing the product of a coordinate and a bounded radial feature lowers excess risk over labeled regression from $.11506$ to $.00571$ per coordinate. After the first of four Euler steps, $94.9\%$ of radii fall below the feature threshold versus $53.1\%$ on the path. The product favors the narrow component too often. Relative to addition, squared Wasserstein error per coordinate rises from $.163$ to $.392$ at four steps but falls from $.169$ to $.090$ at 32.

\textbf{Resolving both scales.} For the exact field, vanishing error requires $N/d^{1/4}\to\infty$ with $N$ uniform Euler steps. A tailored grid achieves the optimal $\Theta(\log d)$ order for the exact field and the fitted product (Sections~\ref{sec:main_risk}--\ref{sec:main_geometry}).

\textbf{From transport to restoration.} We test whether correcting the radius in trained flows recovers both scales. We compare models selected by velocity error or sample quality on four planar tasks (ten independent test panels) and nine synthetic restoration channels. We then measure how the interface and solver affect image denoising, despeckling, inpainting and speech enhancement (Sections~\ref{sec:main_learn}--\ref{sec:transfer}).

\section{Algebraic velocity fields}\label{sec:main_method}
Let $Y_t$ join $(P,T)$ with $U_t=\dot Y_t\in L^2$. For independent uniform $t$ on $[0,1]$, conditional flow matching (CFM) minimizes $\E\|v(Y_t,C,t)-U_t\|^2$ with optimum $v^*=\E[U_t\mid Y_t,C,t]$. For unconditional generation $C$ is constant.

An AVF \emph{interface} combines neural heads $b_\theta$, state $y$ and optional observation $x$ into $v_\theta(y,C,t)=\mathcal A_t(b_\theta(y,C,t);x,y)$\inlineid{eq:main_interface}. A \emph{recipe} specifies the interface and any branch losses.

For $Y_t=(1-t)P+tT$, $U=T-P$. Let $S$ denote data and $Z\sim\mathcal N(0,I)$ be independent of $(S,C)$. We integrate $(P,T)=(Z,S)$ forward for planar generation, $(S,\sigma Z)$ backward for scale mixtures and $(S,X+\sigma Z)$ backward for restoration given $X$ in $C$.

\begin{table}[t]
\centering\small
\caption{The 19 AVF interfaces. Products act coordinatewise, $s$ is sigmoid and $\SiLU(b)=bs(b)$. Counts give wins over Linear in field mean squared error (MSE) and empirical sliced $W_2^2$ (SWD$^2$) at 4 and 32 Euler calls on 27 channel--seed pairs (4,096 draws). $^*$Sum4 uses 12 planar pairs averaged over ten panels. $^\dagger$One failure leaves 26 pairs. The final block gives fixed-feature test MSE (normalized) and repeats DualAffine.}\label{tab:main_interfaces}
\begin{adjustbox}{max width=\linewidth}
\begin{tabular}{@{}llrrr@{}}\toprule
Interface & Velocity & Field & 4 & 32\\\midrule
Linear & $a$ & \multicolumn{3}{c}{Reference}\\
Sum2 & $a+b$ & 7 & 14 & 9\\
Sum3 & $a+b+c$ & 6 & 16 & 8\\
Sum4$^*$ & $a+b+c+d$ & 3 & 7 & 4\\
\addlinespace[2pt]
SiLUAdd & $a+\SiLU(b)$ & 15 & 15 & 16\\
LearnedProduct & $ab$ & 14 & 19 & 14\\
LearnedGate & $as(b)$ & 18 & 15 & 18\\
LearnedAffine & $a+bc$ & 20 & 15 & 12\\
GatedAffine & $a+bs(c)$ & 21 & 12 & 16\\
\addlinespace[2pt]
StateProduct & $ya$ & 0 & 18 & 0\\
StateAffine & $a+yb$ & 26 & 20 & 23$^\dagger$\\
PathAffine & $c_Yy+c_Xx+c_Sa$ & 1 & 3 & 2\\\midrule
ObsProduct & $xa$ & 0 & 15 & 0\\
DualProduct & $xa+yb$ & 6 & 9 & 3\\
ObsAffine & $a+xb$ & 25 & 17 & 19\\
DualAffine & $a+xb+yc$ & 26 & 11 & 26\\\midrule
Fixed features & Velocity & \multicolumn{2}{r}{Erasure} & Clip\\\midrule
CrossProduct & $xya$ & \multicolumn{2}{r}{$.981$} & $.692$\\
CrossAffine & $a+xyb$ & \multicolumn{2}{r}{$.926$} & $.517$\\
FullAffine & $a+xb+yc+xyd$ & \multicolumn{2}{r}{$.782$} & $.270$\\
DualAffine & $a+xb+yc$ & \multicolumn{2}{r}{$.748$} & $.407$\\\bottomrule
\end{tabular}\end{adjustbox}
\end{table}

The first 12 interfaces in Table~\ref{tab:main_interfaces} need no observation on this path. The other seven use $x$. Sum3 and DualAffine each use three heads, but Sum3 sends all three the same velocity-loss gradient.

\paragraph{What multiplication adds.} On fixed features spanning $\mathcal H$, unrestricted linear heads give Linear and Sum2--4 the same span. StateAffine adds $y\mathcal H$, ObsAffine adds $x\mathcal H$ and DualAffine adds both. The reduction in risk equals the squared norm of the residual projected onto new directions orthogonal to $\mathcal H$ (Proposition~\ref{prop:features}). A backbone may already supply them.

\paragraph{Restrictions on motion.} ObsProduct vanishes at $x_i=0$ in coordinate $i$. StateProduct obeys $y_i'=m_i y_i$ and preserves real coordinate signs for integrable gains. CrossProduct inherits both restrictions. An additive branch can move a zero. Adding $xy$ to DualAffine cuts fixed-feature clipping error by a third but $xy$ vanishes at erased entries.

Forward Euler can change a sign when $1+hm_i<0$ (Section~\ref{sec:planar_main}). StateProduct loses all 27 field comparisons in Table~\ref{tab:main_interfaces} but wins 18 at four calls.

\paragraph{PathAffine.} Set $K_t=(1-t)T-tP$ and $q_t=(1-t)^2+t^2$. Then $(Y_t,K_t)/\sqrt{q_t}$ is a rotation of $(P,T)$ \citep{salimans2022,kim2025simple}. Since $U=((2t-1)Y_t+K_t)/q_t$, use $(c_Y,c_X,c_S)=(2t-1,0,1)/q_t$ and predict $\E[K_t\mid Y_t,C,t]$.

\subsection{How should the branches share a velocity?}\label{sec:allocation}
In StateAffine, $v=a+y\odot m$. Replacing gain $m$ and residual $a$ by $m+q$ and $a-y\odot q$ preserves $v$ for any $q$. Euler and midpoint use only $v$.

\paragraph{When the split matters.} Freezing $a,m$ for a reverse step $h$ gives $y^+=y-h\varphi_1(-hm)\odot v$, where $\varphi_1(z)=(e^z-1)/z$ and $\varphi_1(0)=1$. For smooth $v$ with state Jacobian $J_v$, let $D_v=\partial_t v+J_v v$. The leading local error (exact minus frozen) is $h^2(D_v-m\odot v)/2$ and depends on the gain.

\paragraph{Branch targets.} With $r=y$ (R) or $x$ (O), set $a^*=U-r\odot m^*$. Adding $\|m_\theta-m^*\|^2+\|a_\theta-a^*\|^2$ to the velocity loss can change the fitted field even though $a^*+r\odot m^*=U$.

\emph{R-local} minimizes $\|U-y\odot m\|^2+\lambda\|m\|^2$ for $\lambda>0$, trading residual energy against gain size.

\emph{R-Dyn} minimizes $\|J_v-\diag(m)\|_F^2$, matching the reference field's Jacobian diagonal for real states.

\emph{R-Int} minimizes $\|D_v-m\odot v\|^2+\lambda\|m\|^2$, targeting the leading integration error. This gives $m_i^*=\overline v_i D_{v,i}/(|v_i|^2+\lambda)$. R-Int-Safe bounds $|hm_i|$. R-Int-FS uses the exact displacement as an oracle (Appendix~\ref{sec:finitealloc}).

\emph{O-terminal} fits a clean mask $q$ by minimizing $|S-Xq|^2+\lambda|q-1|^2$ over $|q|\le3$ per coordinate. Reverse integration subtracts velocity, so ObsAffine uses $m^*=1-q$.

Images and speech use $\lambda=.01$ and a frozen Linear teacher for derivatives. R-Dyn uses random signs to estimate the diagonal (complex-linear part for speech, Appendix~\ref{app:terminalimpl}).

\section{Velocity risk and endpoint transport}\label{sec:main_risk}
We fit the aggregate velocity for unconditional generation. Let $S\mid j\sim Q_j$ for a hidden label $j\in\{0,1\}$ with $\pi_0=p$, $\pi_1=1-p$ and $0<p<1$. A sampler starting from a common source produces the same law $H$ for both labels.

\subsection{Which distribution should the sampler match?}\label{sec:separation}
For the mixture $M=\sum_j\pi_j Q_j$ we rank samplers by $D_d(H)=W_2^2(H,M)/d$, the minimum mean squared distance per coordinate over couplings of $H$ and $M$. Scoring $H$ against each group gives $J_d(H)=\sum_j\pi_j W_2^2(H,Q_j)/d$. Write $J_*=\inf_H J_d(H)$. For distinct groups $J_d(M)>0$ even though $D_d(M)=0$.

\paragraph{Regression without the label.} Let $p_j$ and $u_j$ be the state density and regression velocity in group $j$ at time $t$. Put $w_j=\pi_jp_j$. The excess risk over labeled regression is $\mathcal E_d(f)=\int_0^1\!\int\sum_jw_j\|f-u_j\|^2\,\dd y\,\dd t$. Minimizing the integrand gives $w_0w_1\|u_1-u_0\|^2/(w_0+w_1)$, zero off support. Thus a large difference in velocity can cost little where the groups barely overlap.

\begin{theorem}[Sharp mixture bound]\label{thm:separation}
For two laws on $\R^d$ with finite second moments, $J_*=p(1-p)W_2^2(Q_0,Q_1)/d$ and $J_*\le J_d(M)\le2J_*$. Set $G_b=\mathcal N(0,b^2I_d)$ and $Q_j=G_{s_j}$ for $0<s_0<s_1$. On $Y_t=(1-t)S+t\sigma Z$ with $\sigma>0$, the smooth shared regression optimum $f_{\rm P}$ transports $G_\sigma$ to $M$ in reverse time. At fixed weights and scales, $\mathcal E_d(f_{\rm P})/d\to0$ and $J_d(M)/J_*\to2$ as $d\to\infty$.
\end{theorem}

\paragraph{Proof sketch.} Interpolation along an optimal coupling attains $J_*$. Matching the common component gives the upper bound. For scale $b$, write $q_b(t)=\sqrt{(1-t)^2b^2+t^2\sigma^2}$ and $a_b=\dot q_b/q_b$. In each component the velocity is $u_j=a_{s_j}y$. The posterior field $f_{\rm P}=y\sum_j w_j a_{s_j}/\sum_j w_j$ averages these slopes given the state. This reproduces the marginal flux of the mixture. The Gaussian overlap factor $[2q_{s_0}q_{s_1}/(q_{s_0}^2+q_{s_1}^2)]^{d/2}$ vanishes for $t<1$. Domination gives the risk limit. Concentration of radii gives the cost limit (Appendix~\ref{app:gap}).

\subsection{What the multiplier can see}
Compare a time-only gain $a(t)y$ with an adaptive gain $m(y,t)y$. We fix smooth representatives. A change at one time can affect a solver without affecting integrated risk.

\begin{theorem}[State adaptation]\label{thm:adaptive}
For the Gaussians in Theorem~\ref{thm:separation}, write $\bar s=\sum_j\pi_js_j$ and $r^2=\sum_j\pi_js_j^2$. The time-only optimum $f_{\rm T}=a_r(t)y$ ends at $G_r$. The adaptive optimum is $f_{\rm P}$. For every $d\ge1$, $\mathcal E_d(f_{\rm P})<\mathcal E_d(f_{\rm T})$ and $J_*=J_d(G_{\bar s})<J_d(G_r)<J_d(M)$.
\end{theorem}
Regression with weights $\pi_j q_{s_j}^2$ gives $a_r$. The posterior slope varies strictly with radius at interior times. Gaussian scaling gives $J_d(H)=J_*+W_2^2(H,G_{\bar s})/d$. Among laws with second moment $dr^2$, only $G_r$ attains the Cauchy--Schwarz lower bound $(r-\bar s)^2$ on the last term (Appendix~\ref{app:adaptive}).

\section{When integration reverses the ranking}\label{sec:main_geometry}
We now score the pooled law. Exact integration gives $D_d(M)=0<D_d(G_r)$. Can discretization alone reverse this ranking on a common grid?

Reverse Euler takes $y$ to $y-hf(y,t)$ at time $t-h$. Starting from $G_\sigma$, a slope $a_b$ gives final scale $c_N(b)=\sigma\prod_{k=1}^N(1-a_b(k/N)/N)$ on a uniform grid. Put $L(c)=\sum_j\pi_j(c-s_j)^2=J_*+(c-\bar s)^2$.

\begin{theorem}[Finite-budget reversal]\label{thm:budget}
Set $p=1/2$ in Theorem~\ref{thm:adaptive}. Write $A_{d,N},T_{d,N}$ for the laws after $N$ uniform reverse Euler steps with $f_{\rm P},f_{\rm T}$ respectively. For fixed $N\ge2$ as $d\to\infty$, $D_d(A_{d,N})\to L(c_N(s_0))$ and $D_d(T_{d,N})\to L(c_N(r))$, with $L(c_N(s_0))>L(c_N(r))$. At fixed $d$ the posterior wins for all sufficiently large $N$. Both give zero output at $N=1$.
\end{theorem}

\paragraph{Proof.} Both fields equal $y$ at $t=1$. The first step of size $h=1/N$ therefore sends $\sigma Z$ to $(1-h)\sigma Z$. Its normalized radius $R=\|y\|/\sqrt d$ tends to $(1-h)\sigma$, below even the narrow scale $q_{s_0}(1-h)$.

At an interior time put $u=q_{s_0}^2/q_{s_1}^2<1$. If $R\to v\le q_{s_0}$, the log odds of the broad component divided by $d$ tend to $(\log u+(1-u)v^2/q_{s_0}^2)/2\le(\log u+1-u)/2<0$. The posterior thus selects the narrow slope with probability tending to one. Convexity gives $0<q_b(t)(1-ha_b(t))\le q_b(t-h)$ on these steps, so the same argument applies at every subsequent query.

The two final radii converge to $c_N(s_0)$ and $c_N(r)$ in $L^2$ by boundedness of the gains. Matching radii along common directions gives the costs. Since $a_b$ decreases with $b$ at interior times, $c_N(s_0)<c_N(r)$ and their sum is at most $s_0+r<s_0+s_1$. At fixed $d$, refinement recovers $M$ and $G_r$ (Appendix~\ref{app:budgetproof}).\hfill$\square$

\begin{theorem}[Midpoint reversal]\label{thm:midpoint}
In the setting of Theorem~\ref{thm:budget}, explicit midpoint on any fixed strict partition of $[0,1]$ gives $f_{\rm T}$ lower $D_d$ than $f_{\rm P}$ for all sufficiently large $d$. At fixed $d$, $f_{\rm P}$ wins under sufficient refinement.
\end{theorem}
Midpoint evaluates a half-step trial state before updating the original state. Both limiting radii stay at or below the narrow scale for the posterior (Appendix~\ref{app:midpoint}).

\subsection{Which readouts reverse the ranking?}
\begin{theorem}[Interface-induced reversal]\label{thm:interface}
In the balanced setting of Theorem~\ref{thm:budget}, give each readout $y_i$ and the same even features $e(-y)=e(y)$ at each time. Suppose their even span contains constants and the posterior gain. With unrestricted linear heads, Sum3 admits optimum $f_{\rm T}$ and StateAffine admits $f_{\rm P}$. StateAffine has strictly lower risk for these smooth optima. On any fixed strict Euler grid with at least two steps or any fixed strict explicit midpoint grid, Sum3 has lower $D_d$ for all sufficiently large $d$.
\end{theorem}
\paragraph{Proof.} Reflection makes every even feature orthogonal to both $y_i$ and the odd target velocity. Sum3 can use only a scalar multiple of $y_i$ to reduce risk. StateAffine can multiply $y_i$ by the posterior gain. Applying the fixed-grid limits yields the reversal (Appendix~\ref{app:interface}).

\paragraph{Can a simpler feature suffice?} Set $m(t)=\E\|Y_t\|^2/d=(q_{s_0}^2+q_{s_1}^2)/2$.

\begin{theorem}[Bounded-feature reversal]\label{thm:bounded}
For the balanced mixture, fit each head in the span of $1,y_i$ and $h_d=\tanh(\sqrt{d/2}\,(R^2/m(t)-1))$ by population least squares at each time. Set $f(y,1)=y$. Linear and Sum2--4 attain $f_{\rm T}$. StateProduct, StateAffine, LearnedProduct and LearnedAffine attain the same optimum $f_{\rm B}$ with coordinates $y_i(A(t)+B(t)h_d)$. For every $d\ge1$, $\mathcal E_d(f_{\rm B})<\mathcal E_d(f_{\rm T})$. Moreover $\mathcal E_d(f_{\rm B})/d\to0$. On every fixed grid of Theorem~\ref{thm:interface}, $f_{\rm B}$ has the same limiting $D_d$ as $f_{\rm P}$. Thus $f_{\rm T}$ wins in sufficiently high dimension.
\end{theorem}

\paragraph{Proof sketch.} Reflection splits risk into odd-part error and even-part energy. Each product has odd part in the span of $y_i,y_i h_d$. Factors $y_i$ and $A+B h_d$ realize any such part with zero even term. We regress $a_{s_j}$ on $1,h_d$ with weights $R^2$. The groups have distinct weighted feature means at interior times, giving a strict gain. As $d$ grows, $h_d$ tends to $-1$ and $+1$ in the two groups, so $A-B\to a_{s_0}$ and $A+B\to a_{s_1}$. Interior solver queries stay below $\sqrt m$ in the limit and select the narrow slope (Appendix~\ref{app:bounded}).

The separation concerns fixed features. Linear matches $f_{\rm B}$ given $y_i h_d$. At $R^2=m$, $\partial h_d/\partial R^2=\sqrt{d/2}/m$ and the radial Jacobian eigenvalue $A+B\sqrt{2d}$ can grow with $d$. With $R^2/(1+R^2)$ instead, the product still lowers risk but loses at 32 calls for $d=128,2048$ at our introductory scales (Appendix~\ref{app:boundednumbers}).

\subsection{When does Euler resolve both scales?}
In elapsed time $x=1-t$ the field is $-f(y,1-x)$. Near zero the typical radii $b_j(x)=q_{s_j}(1-x)$ differ by order $x^2$ and fluctuate by order $d^{-1/2}$. These scales balance at $\delta=d^{-1/4}$, where a small numerical bias can change which component a sample follows.

Take $x_k=(k/N)^\gamma$ for fixed $\gamma\ge1$. Let $A^\gamma,T^\gamma$ be the Euler output laws of $f_{\rm P},f_{\rm T}$ and $\kappa=N/d^{1/(4\gamma)}$. The first step has size $\delta/\kappa^\gamma$.

\begin{theorem}[Power grids]\label{thm:growing}
In the balanced setting of Theorem~\ref{thm:budget} at fixed scales, let $d,N\to\infty$. Then $D_d(T^\gamma)\to L(r)\in(0,(s_1-s_0)^2/2)$. For $\kappa\to0$, $D_d(A^\gamma)\to(s_1-s_0)^2/2$. For $\kappa\to\infty$, $D_d(A^\gamma)\to0$.
\end{theorem}
If the first step skips this interval, both groups follow the narrow slope. Finer steps preserve the sign of the initial fluctuation, sending half the mass to each component (Appendix~\ref{app:growing}).

\begin{table}[t]
\centering\small
\caption{Balanced mixture at the introductory scales. First uniform Euler win over addition for the posterior (P) and bounded product (B), then $D_d$ on the grid in Section~\ref{sec:gridrate} with $N=\lceil4\log d\rceil$.}\label{tab:eulermain}
\begin{tabular}{@{}r rr rrrr@{}}\toprule
 &\multicolumn{2}{c}{First win}&\multicolumn{4}{c}{Constructed grid}\\
\cmidrule(lr){2-3}\cmidrule(l){4-7}
$d$ & P & B & $N$ & Additive & P & B\\\midrule
8&4&7&9&.1032&.0234&.0662\\
128&9&15&20&.1659&.0351&.1011\\
2,048&16&19&31&.1876&.0404&.0605\\
$2^{16}$&35&37&45&.1946&.0368&.0418\\
$2^{20}$&66&68&56&.1962&.0330&.0355\\
$2^{24}$&127&131&67&.1969&.0295&.0313\\\bottomrule
\end{tabular}
\end{table}

\begin{figure*}[t]
\centering\begin{tikzpicture}[x=1pt,y=1pt,font=\footnotesize,inner sep=1pt]
\definecolor{inkavf}{HTML}{163851}
\definecolor{blueavf}{HTML}{126495}
\definecolor{rustavf}{HTML}{BD4C19}
\definecolor{mintavf}{HTML}{007C69}
\node[anchor=west,font=\small\bfseries] at (0,152) {(a) Critical resolution};
\node[anchor=west] at (0,138) {Limiting pooled $W_2^2/d$};
\foreach \y/\v in {16/0,43.5/.1,71/.2,98.5/.3,126/.4}{
\draw[black!15] (20,\y)--(145,\y);
\node[anchor=east] at (18,\y) {\v};}
\draw[inkavf] (20,16)--(145,16);
\begin{scope}[shift={(4.2,0)},xscale=.718]
\draw[blueavf,line width=1.1pt] (22.000,115.152)--
(24.719,115.152)--
(27.438,115.152)--
(30.156,115.151)--
(32.875,115.145)--
(35.594,115.128)--
(38.312,115.084)--
(41.031,114.985)--
(43.750,114.793)--
(46.469,114.462)--
(49.188,113.948)--
(51.906,113.212)--
(54.625,112.232)--
(57.344,111.001)--
(60.062,109.529)--
(62.781,107.841)--
(65.500,105.967)--
(68.219,103.944)--
(70.938,101.804)--
(73.656,99.579)--
(76.375,97.293)--
(79.094,94.966)--
(81.812,92.612)--
(84.531,90.241)--
(87.250,87.860)--
(89.969,85.477)--
(92.688,83.097)--
(95.406,80.727)--
(98.125,78.373)--
(100.844,76.044)--
(103.562,73.749)--
(106.281,71.494)--
(109.000,69.287)--
(111.719,67.135)--
(114.438,65.042)--
(117.156,63.013)--
(119.875,61.049)--
(122.594,59.152)--
(125.312,57.322)--
(128.031,55.560)--
(130.750,53.864)--
(133.469,52.234)--
(136.188,50.669)--
(138.906,49.167)--
(141.625,47.726)--
(144.344,46.344)--
(147.062,45.021)--
(149.781,43.754)--
(152.500,42.540)--
(155.219,41.379)--
(157.938,40.268)--
(160.656,39.205)--
(163.375,38.189)--
(166.094,37.217)--
(168.812,36.287)--
(171.531,35.399)--
(174.250,34.550)--
(176.969,33.738)--
(179.688,32.962)--
(182.406,32.220)--
(185.125,31.512)--
(187.844,30.834)--
(190.562,30.187)--
(193.281,29.568)--
(196.000,28.977);
\draw[rustavf,line width=1pt,dashed] (22,71.797)--(196,71.797);
\draw[inkavf,densely dotted] (105.912,16)--(105.912,71.797);
\draw[fill=white,inkavf,line width=1pt] (105.912,71.797) circle(2.5pt);
\draw[inkavf,->] (130,105)--(107.912,75.797);
\node[inkavf] at (143,112) {$\lambda\simeq 1.904$};
\end{scope}
\foreach \x/\l in {20/.5,51.25/1,82.5/2,113.75/4,145/8}{
\node at (\x,6) {\l};}
\node[blueavf,fill=white] at (78,29) {Adaptive};
\node[rustavf,fill=white] at (122,81) {Time-only};
\node at (82,-5) {Scaled budget $\lambda$};
\draw[black!17] (155,-5)--(155,157);
\draw[black!17] (316,-5)--(316,157);
\begin{scope}[shift={(161,0)}]
\node[anchor=west,font=\small\bfseries] at (0,152) {(b) Fitted and exact fields};
\node[anchor=west] at (0,138) {Pooled $W_2^2/d$, $d=128$};
\foreach \y/\v in {16/0,43.5/.1,71/.2,98.5/.3,126/.4}{
\draw[black!15] (20,\y)--(145,\y);
\node[anchor=east] at (18,\y) {\v};}
\draw[inkavf] (20,16)--(145,16);
\foreach \x/\l in {20/4,42.32/9,69.1/15,109.29/24,145/32}{\node at (\x,6) {\l};}
\node at (84,-5) {Uniform Euler calls};
\draw[rustavf,dashed,line width=1.1pt] (20.00,60.76)--(24.46,59.85)--(28.93,59.62)--(33.39,59.66)--(37.86,59.81)--(42.32,60.00)--(46.79,60.20)--(51.25,60.40)--(55.71,60.58)--(60.18,60.76)--(64.64,60.93)--(69.11,61.08)--(73.57,61.22)--(78.04,61.35)--(82.50,61.47)--(86.96,61.58)--(91.43,61.69)--(95.89,61.78)--(100.36,61.87)--(104.82,61.96)--(109.29,62.04)--(113.75,62.11)--(118.21,62.18)--(122.68,62.24)--(127.14,62.31)--(131.61,62.36)--(136.07,62.42)--(140.54,62.47)--(145.00,62.52);
\draw[blueavf,line width=1.1pt] (20.00,110.46)--(24.46,90.94)--(28.93,78.62)--(33.39,69.26)--(37.86,61.70)--(42.32,55.72)--(46.79,50.99)--(51.25,47.19)--(55.71,44.08)--(60.18,41.49)--(64.64,39.31)--(69.11,37.45)--(73.57,35.85)--(78.04,34.45)--(82.50,33.23)--(86.96,32.15)--(91.43,31.20)--(95.89,30.34)--(100.36,29.57)--(104.82,28.88)--(109.29,28.25)--(113.75,27.67)--(118.21,27.15)--(122.68,26.67)--(127.14,26.22)--(131.61,25.81)--(136.07,25.43)--(140.54,25.08)--(145.00,24.75);
\draw[mintavf,line width=1.1pt] (20.00,123.85)--(24.46,114.74)--(28.93,106.29)--(33.39,98.08)--(37.86,90.24)--(42.32,83.34)--(46.79,77.50)--(51.25,72.63)--(55.71,68.53)--(60.18,65.04)--(64.64,62.05)--(69.11,59.45)--(73.57,57.19)--(78.04,55.20)--(82.50,53.44)--(86.96,51.88)--(91.43,50.48)--(95.89,49.23)--(100.36,48.09)--(104.82,47.06)--(109.29,46.12)--(113.75,45.26)--(118.21,44.48)--(122.68,43.75)--(127.14,43.08)--(131.61,42.46)--(136.07,41.88)--(140.54,41.35)--(145.00,40.84);
\draw[blueavf,densely dotted] (42.32,16)--(42.32,55.72);
\fill[blueavf] (42.32,55.72) circle (2pt);
\draw[mintavf,densely dotted] (69.11,16)--(69.11,59.45);
\fill[mintavf] (69.11,59.45) circle (2pt);
\node[mintavf] at (86,101) {Bounded product};
\node[rustavf] at (110,73) {Additive};
\node[blueavf] at (51,25) {Posterior};
\end{scope}\begin{scope}[shift={(322,0)}]
\node[anchor=west,font=\small\bfseries] at (0,152) {(c) Field and endpoint ranks};
\node[anchor=west] at (0,138) {Median Spearman $\rho$, 10 interfaces};
\foreach \y/\l in {26/0,49/.25,72/.5,95/.75,118/1}{
\draw[black!16] (21,\y)--(151,\y);
\node[anchor=east] at (20,\y) {\l};}
\draw[black!55] (21,26)--(151,26);
\fill[mintavf] (28,26) rectangle (42,35.479);
\node[inkavf,font=\footnotesize] at (35,43.709) {$.10$};
\fill[blueavf] (46,26) rectangle (60,51.091);
\node[inkavf,font=\footnotesize] at (53,57.091) {$.27$};
\fill[rustavf] (64,26) rectangle (78,109.079);
\node[inkavf,font=\footnotesize] at (71,115.079) {$.90$};
\draw[inkavf,line width=.7pt] (35,27.115)--(35,37.709) (32,27.115)--(38,27.115) (32,37.709)--(38,37.709);
\node at (53,19) {4};
\fill[mintavf] (93,26) rectangle (107,61.127);
\node[inkavf,font=\footnotesize] at (100,73.261) {$.38$};
\fill[blueavf] (111,26) rectangle (125,109.079);
\node[inkavf,font=\footnotesize] at (118,115.079) {$.90$};
\fill[rustavf] (129,26) rectangle (143,111.309);
\node[inkavf,font=\footnotesize] at (136,117.309) {$.93$};
\draw[inkavf,line width=.7pt] (100,34.364)--(100,67.261) (97,34.364)--(103,34.364) (97,67.261)--(103,67.261);
\node at (118,19) {32};

\node[inkavf] at (86,9) {Velocity calls};
\fill[mintavf] (5,-7) rectangle (12,0);
\node[anchor=west] at (14,-3.5) {Planar E};
\fill[blueavf] (56,-7) rectangle (63,0);
\node[anchor=west] at (65,-3.5) {Rest. E};
\fill[rustavf] (103,-7) rectangle (110,0);
\node[anchor=west] at (112,-3.5) {Rest. M};
\end{scope}
\end{tikzpicture}
\caption{\textbf{When does lower field error help?} (a) Uniform Euler limit for posterior and time-only fields. (b) At $d=128$ the posterior and product first beat addition after 9 and 15 steps. (c) Median correlation of field MSE and SWD$^2$ across four planar tasks and nine restoration channels for Euler (E) and midpoint (M). We rank three-seed means per task. Planar bars use ten-panel averages and whiskers span individual panel medians (Appendix~\ref{app:panelranks}).}\label{fig:comparison}
\end{figure*}
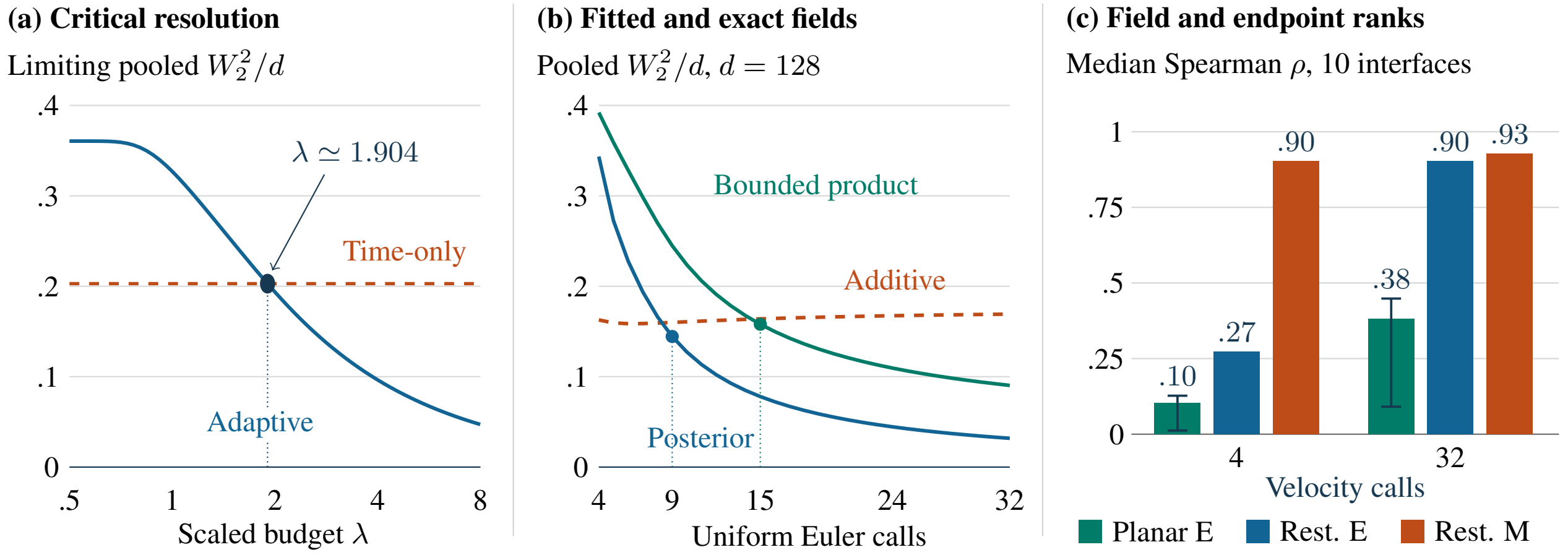

\subsection{How much mass is lost at the transition?}
For $\kappa\to\lambda\in(0,\infty)$, define $v_k=(k/\lambda)^\gamma$, $w_k=v_{k+1}-v_k$, $\alpha=(s_0^2+s_1^2)/(4\sigma^2)$ and $\beta=(s_1^2-s_0^2)/(2\sigma^2)$.

Start the radial fluctuation at $Z_0\sim\mathcal N(0,1/2)$. Iterate $Z_{k+1}=Z_k+\beta v_kw_k\tanh(\beta v_k^2 Z_k)-\alpha w_k^2$\inlineid{eq:criticalmain}. The posterior amplifies the fluctuation while Euler subtracts $\alpha w_k^2$.

\begin{theorem}[Critical ratio]\label{thm:critical}
In Theorem~\ref{thm:growing}, if $\kappa\to\lambda\in(0,\infty)$ there is a threshold $z_*>0$ such that Eq.~\eqref{eq:criticalmain} tends to $+\infty$ above it and $-\infty$ below it. With $P_\gamma(\lambda)=\Pr(Z_0>z_*)$, the limit of $D_d(A^\gamma)$ is $(1/2-P_\gamma(\lambda))(s_1-s_0)^2$. This limit is continuous in $\lambda$ and crosses $L(r)$ at least once.
\end{theorem}
The limit is the missing broad mass times the squared gap between scales. For uniform Euler at the introductory scales, the unique crossing lies in $(1.9039,1.9041)$ (Proposition~\ref{prop:unique}). The posterior needs $\kappa\to\infty$ for vanishing cost, hence $N/d^{1/4}\to\infty$ on uniform grids. This transition law uses the exact posterior.

\subsection{Optimal grid complexity}\label{sec:gridrate}
Can a grid tailored to $d$ do better? We allow any deterministic partition shared by all draws, holding the path and field fixed.

\begin{theorem}[Logarithmic complexity]\label{thm:log}
In the balanced setting of Theorem~\ref{thm:budget}, let $A$ be the posterior output law on such a grid of $N$ Euler steps. If $N=o(\log d)$ as $d\to\infty$, then $\liminf D_d(A)\ge(s_1-s_0)^2/2$. There exist grids with $N=O(\log d)$ and $D_d(A)\to0$.
\end{theorem}

\paragraph{Construction.} Set $\ell=\log(1+1/\delta)$ and $S_d(x)=\ell x+\log(1+x/\delta)+\ell x/(x+\delta)$. Take $N=\lceil S_d(1)/\eta\rceil$ equal steps in $S_d$ for small fixed $\eta>0$. The three terms shrink the largest step, bound relative step sizes and resolve the initial interval, respectively (Appendix~\ref{app:log}).

\begin{theorem}[Euler complexity of the fitted product]\label{thm:boundedlog}
Fix $0<s_0<s_1$ and $\sigma>0$. Let $B_d$ be the output law of $f_{\rm B}$ in Theorem~\ref{thm:bounded} on a deterministic Euler grid shared across draws. For every $0<\tau<(s_1-s_0)^2/2$, there exists $c_\tau>0$ such that in all sufficiently large dimensions, $D_d(B_d)\le\tau$ requires $N\ge c_\tau\log d$. For some fixed $\eta>0$ the grid above achieves $D_d(B_d)\to0$.
\end{theorem}

\paragraph{Why the fitted gain works.} At $x=u\delta$, the argument of $\tanh$ converges within each component to a unit-variance Gaussian with mean $\pm u^2(s_1^2-s_0^2)/(2\sqrt2\sigma^2)$. The fitted feature coefficient in elapsed time is nonnegative and $O(x)$ for bounded $u$. On any interval $[0,M\delta]$ with fixed $M$, the grid gives $\sum h^2=o(\delta^2)$. The bias is negligible on the scale of the initial fluctuation. Away from zero the gain amplifies its sign until saturation, selecting either scale with limiting probability $1/2$.

\paragraph{Why fewer steps fail.} The ratios $(x_{k+1}+\delta)/(x_k+\delta)$ multiply to $1+1/\delta$. With $o(\log d)$ steps the largest ratio diverges. Write the state as $CZ$. Across that step from $x$ to $y$ we have $|C(y)|\le b_0(y)(1+O(xy))$. The feature threshold exceeds $b_0(y)$ by order $y^2$, while $xy$ and initial fluctuations of order $\delta^2$ are both $o(y^2)$. With probability tending to one, later queries stay on the narrow side (Appendix~\ref{app:boundedlog}).

\paragraph{Finite budgets.} At $d=2^{24}$ the product first beats addition at 131 uniform steps and wins at 67 on our grid. For $N/\log d\to c\in(0,\infty)$, spacing steps uniformly in $\log(1+x/\delta)$ leaves positive limiting posterior cost. Our grid beats uniform Euler in 33/36 population cases but shifted log in only 12/36 (Table~\ref{tab:stresslaw}). Shifted log wins all 36 learned comparisons.

\section{From training states to solver queries}\label{sec:main_learn}
\subsection{A sharp threshold for one midpoint step}
With initial gain $-1$, midpoint queries $\sigma Z/2$. Its $R^2$ concentrates at $v=\sigma^2/4$. Under the midpoint training law $P$, even the narrow component concentrates higher, at $v_0=v+s_0^2/4$. The relative entropy per coordinate from trial to narrow Gaussian is $I_*=(v/v_0-1-\log(v/v_0))/2\simeq .000413$.

Let $G$ be the posterior gain at midpoint. Suppose a radial gain $F_d$ has finite endpoint second moments and $\E_P[R^2(F_d-G)^2]\le Ce^{-cd}$. Near the trial radius the log density ratio is $d(I_*+o(1))$. Thus for $c>I_*$ the gain error still vanishes in probability under the query law and the time-only field wins for large $d$ (Theorem~\ref{thm:threshold}).

Both rankings occur at equality. The exact gain loses ($.41556$ versus $.19377$ in the limit). A smooth feature varying over a band of width $v/d$ in $R^2$ lets a fitted gain split the trial mass equally, reducing the cost to $.01764$. Its derivatives can grow with dimension.

\subsection{Testing the mechanism in learned fields}\label{sec:main_witness}\label{sec:main_experiments}
\paragraph{Fixed features, different readouts.} We fit Sum3 and StateAffine to population velocities using a coordinate and the same 32 frozen radial activations at each time. StateAffine lowers field error for all three seeds at $d=8,128,2048$. At four Euler steps it wins only at $d=8$. At 32 it wins all nine. At $d=128$ its excess risk per coordinate over the posterior is $5\times10^{-7}$ versus $.110$, yet four-step costs are $.375$ versus $.163$ (Appendix~\ref{app:refit}).

\paragraph{Fixed readout, different inputs.} Two StateProduct networks share initialization, batches, boundary slopes and two width-32 layers. Both see time. One also sees $\operatorname{arsinh}(\sqrt{d/2}\,(R^2/\hat m-1))$, estimating $m$ from 8,192 targets and source variance. The adaptive model lowers field error in all nine pairs and wins $0,3,6,9$ on transport at $4,8,16,32$ uniform Euler calls.

\begin{table}[t]
\centering\small
\caption{Second of four Euler queries at $d=2048$. Exact replaces the radius by its marginal quantile at the same rank. Mass is the final fraction with $R>(s_0+s_1)/2$. Three-seed means.}\label{tab:intervened}
\begin{tabular}{@{}llrr@{}}\toprule
Gain input & State & Adaptive $D_d$ & Mass\\\midrule
Numerical & Numerical & .40600 & .00000\\
Exact & Numerical & .37904 & .00000\\
Numerical & Exact & .39871 & .00000\\
Exact & Exact & \textbf{.02183} & .49886\\\bottomrule
\end{tabular}
\end{table}

\paragraph{Changing the second query.} At $d=2048$ substituting the exact velocity at the numerical state changes cost from $.40600$ to $.40591$. Matching the true second moment gives $.35390$. Only resetting both inputs to the oracle radius restores nearly half the mass (Tables~\ref{tab:intervened}, \ref{tab:stressreset}).

At $d=8,128,2048$ the posterior first beats the time-only fit at $4,9,16$ uniform Euler steps. The trained pairs first favor radius at $5$, $10$--$11$ and $18$ steps (Appendix~\ref{app:learnwins}).

\paragraph{Solver choice.} Selecting among nine schedules on two seeds and testing on the third favors adaptation in 33/36 folds. All losses occur at $d=2048$ with four calls ($.32668$ versus $.17725$). Midpoint to $\delta$ then Heun uses two network calls and two boundary slopes. Adding it gives 36/36 wins ($.13787$ there). We designed this rule on that case, so its gain is exploratory (Appendix~\ref{app:fixedpolicy}).

\subsection{Planar generation}\label{sec:planar_main}
We train 12 interfaces on four planar mixtures (Table~\ref{tab:laws}) with three seeds, giving 144 fits. We average scores over ten test panels of 4,096 draws and 64 projections per condition. With matched inputs, initial trunks and head counts, StateAffine beats Sum2 on field MSE in 11/12 pairs and on four-call Euler SWD$^2$ in 1/12. Ten pairs improve field accuracy but worsen transport (Appendix~\ref{app:panelranks}).

\paragraph{When a sign change helps.} Each conditional class lies almost entirely in one half-plane. At 32 calls StateProduct gives SWD$^2$ $.59473$ with sign-preserving exponential steps and $.00660$ with Euler on the benchmark panel. Quadrant total variation from the target falls from $.49878$ to $.01567$. Matching the target requires $24.16\%$ of coordinates to change sign. Euler changes $24.32\%$ (Table~\ref{tab:signmain}).

\section{Solver and interface selection}\label{sec:two}
The same solver can improve distributional fit and worsen recovery of a paired target.

\begin{proposition}[Shared queries]\label{prop:shared}
From $Y=X+\sigma Z$ at $t=1$, take $k$ uniform Euler steps ($E_k$) or one explicit midpoint step ($M_2$) to zero. For any deterministic field, $2E_2=E_1+M_2$.
\end{proposition}
Indeed $a=v(Y,c,1)$ and $b=v(Y-a/2,c,1/2)$ give $E_1=Y-a$, $E_2=Y-(a+b)/2$ and $M_2=Y-b$. Since $Y\perp S\mid c$, boundary regression gives $E_1=Y-v^*(Y,c,1)=\E[S\mid c]=:\mu_c$\inlineid{eq:collapse} \citep{martin2025pnp,shoushtari2026}. Midpoint then doubles Euler's displacement from $\mu_c$. A fitted field may violate Eq.~\eqref{eq:collapse}.

\begin{corollary}[Two-call transport]\label{cor:twoW}
Fix $c$ and assume Eq.~\eqref{eq:collapse} almost surely, with measurable outputs of finite second moment. Write $U'=E_2-\mu_c$, $V'=S-\mu_c$, $B=\E\|U'\|^2$ and $C=\sup_\pi\E_\pi\langle U',V'\rangle$ over couplings of their laws. On conditional laws, $W_2^2(M_2,S)-W_2^2(E_2,S)=3B-2C$.
\end{corollary}
Scaling preserves optimal alignment (Appendix~\ref{app:two}). For any field let $\Delta=E_2-E_1$. Expanding $M_2=E_1+2\Delta$ gives midpoint minus Euler paired error $3\E\|\Delta\|^2+2\E\langle E_1-S,\Delta\rangle$\inlineid{eq:pairdiff}. Under Eq.~\eqref{eq:collapse}, conditioning on $(c,Z)$ cancels the cross term. Spread then hurts paired MSE even if $2C>3B$ favors midpoint in transport.

\subsection{Conditional restoration on nine channels}
\begin{table}[t]
\centering\small
\caption{Channels with $S\in\R^8$ a balanced Gaussian mixture with opposite means, $\E\|X-S\|^2/8=.25$, $\epsilon$ standard Gaussian, $J$ uniform on eight operators and $B$ a random mask. Planar Gaussian components have equal weights.}\label{tab:laws}
\begin{tabular}{@{}ll@{}}\toprule
Channel & Observation $X$\\\midrule
Additive & $S+.5\epsilon$\\
Mixed & $D_{.5}S+\sqrt{.125}\epsilon$\\
Gain-dominant & $D_{.1}S+\sqrt{.025}\epsilon$\\
Random gain & $A_JS+\sqrt{.025}\epsilon$\\
Erasure & $B\odot S$\\
Convolution & $H_JS$\\
Noisy convolution & $\widetilde H_JS+\sqrt{.125}\epsilon$\\
Impulsive & $S+\sqrt V\epsilon$, $V=.05$ or $2.05$\\
Clipping & $\max(-c,\min(S,c))$\\\midrule
Planar mixture & Centers and component scale\\\midrule
Two modes & $(\pm2,0)$, $.4$\\
Two moons & 16 points on each semicircle, $.12$\\
Ring & Regular octagon of radius 2, $.22$\\
Class-conditional & $(2\ell,\pm1)$ given $\ell=\pm1$, $.35$\\\bottomrule
\end{tabular}\par\smallskip
\raggedright
For diagonal $D_f$, noise contributes fraction $f$ of distortion. $A_J$ is diagonal, $H_J,\widetilde H_J$ causal filters and $\Pr(V=2.05)=.1$. Erasure and clipping match the same distortion. Planar scales are standard deviations. Classes are equiprobable.
\end{table}
We fit 15 interfaces per channel (no Sum4 or cross terms), three seeds each (405 fits, four width-256 layers, $\sigma=.487$, 50,000 updates). StateAffine beats Sum2 in 26/27 pairs on field MSE and 19/27 on four-call Euler SWD$^2$.

\begin{table}[t]
\centering\small
\caption{Midpoint wins over Euler on SWD$^2$. All columns use 4,096 draws, sorted in blocks of the indicated size.}\label{tab:blockwins}
\begin{tabular*}{\linewidth}{@{\extracolsep{\fill}}lrrrrr@{}}\toprule
Calls & Finite fits & 64 & 256 & 1,024 & 4,096\\\midrule
2 &405&359&394&396&396\\
4 &405&364&389&391&392\\
32&404&3&278&308&314\\\bottomrule
\end{tabular*}
\end{table}

\paragraph{Scoring.} Each channel has three panels of 64 observations. For each observation, SWD$^2$ averages squared gaps between sorted projections of 4,096 outputs and 4,096 independent targets along 32 shared directions.

At two calls midpoint lowers mean SWD$^2$ from $.03696$ to $.00855$ but raises paired MSE from $.15496$ to $.23741$. It wins 396/405 distributional comparisons and no paired comparison (Appendix~\ref{app:draws}).

\paragraph{Same outputs, different scores.} At 32 calls, sorting all draws together instead of in blocks of 64 flips 313/404 rankings, 312 toward midpoint (Table~\ref{tab:blockwins}). Mean SWD$^2$ is $.004716$ for Euler and $.004648$ for midpoint. Both fail on one StateAffine clipping observation (seed 23). Small blocks can favor contraction (Appendix~\ref{app:draws}).

At 32 calls, using 4,096 instead of 64 to select a solver and interface lowers held-out SWD$^2$ by $12.13\%$ but raises paired MSE by $3.48\%$ (Appendix~\ref{app:drawchoice}).

\subsection{Does choosing by field error cost accuracy?}
\begin{table}[t]
\centering\small
\caption{Selection among the first 12 interfaces in Table~\ref{tab:main_interfaces} except Sum4 and StateAffine. Wins count lower test Euler SWD$^2$ after selecting by SWD$^2$ (End) or field MSE (Field). Excess is the median percentage increase from using Field. Planar scores average ten test panels.}\label{tab:selectionmain}
\begin{tabular*}{\linewidth}{@{\extracolsep{\fill}}lrrrrr@{}}\toprule
Task & Calls & End & Tie & Field & Excess\\\midrule
Planar & 4 & 10 & 1 & 1 & $3.86\%$\\ 
& 32 & 5 & 2 & 5 & $0.00\%$\\\midrule
Restoration & 2 & 72 & 5 & 4 & $11.57\%$\\
& 4 & 69 & 2 & 10 & $9.54\%$\\
& 32 & 16 & 48 & 17 & $0.00\%$\\\bottomrule
\end{tabular*}
\end{table}
At each budget we select by mean analytic field MSE or mean SWD$^2$ on two seeds and test on the third. We freeze planar choices before the ten test panels. Restoration also holds out one panel. Folds overlap (Table~\ref{tab:selectionmain}).

\paragraph{Four calls.} With Euler, endpoint selection wins 9--11 of 12 planar folds on each panel. Omitting any task leaves $3.06$--$5.86\%$ median excess. Sampled velocity loss gives $9.52\%$ median excess on planar tasks. On restoration endpoint selection wins 69/81 with Euler and 13/81 with midpoint (51 ties).

\paragraph{Dependence on the candidates.} On six restoration channels endpoint selection always picks StateProduct. It beats the field choice in all 54 folds at four calls and loses all 54 at 32 with choices fixed. Excluding it and reselecting reduces median excess from $9.54\%$ to $.018\%$ on restoration but leaves it at $3.86\%$ on planar tasks (Appendices~\ref{app:planarstability}, \ref{app:selectiondrivers}).

At 32 calls reselection leaves zero median excess in both domains, yet median Spearman $\rho$ between errors is $.903$ on restoration and $.382$ on planar tasks (Figure~\ref{fig:comparison}c).

\paragraph{How common are reversals?} Of 80 planar pairs beating Linear on field MSE, 11 lose by over $1\%$ at four Euler calls and win by over $1\%$ at 32. Ten involve two moons. The opposite ordering occurs ten times. On restoration the counts are 15 and 7 among 184 field wins, with 13 of 15 on impulsive noise (Tables~\ref{tab:symmetric}, \ref{tab:drawrev}).

\paragraph{Channel transfer.} At four and 32 calls the best mean SWD$^2$ rank among 30 solver--interface pairs on eight channels always selects DualAffine with midpoint for the ninth. Field ranking at fixed midpoint agrees. Also holding out a seed gives 26/27 wins over Linear with midpoint per budget. At two calls joint selection raises mean error by $2.2\%$ (Appendix~\ref{app:sharedranks}).
\section{Paired image and speech restoration}\label{sec:transfer}
We train 13 recipes per domain ($\sigma=.487$, 30,000 updates, three seeds). Among nine using velocity loss alone, DualAffine leads on mean image PSNR in all 11 solver--budget settings and speech SI-SDR in all nine (Table~\ref{tab:rawmain}, Appendix~\ref{app:budgetranks}).

\subsection{Natural images}
We train width-12 U-Nets on DIV2K \citep{agustsson2017}. On CBSD68 and Kodak24 \citep{kodak} we add Gaussian noise of scale $(15,25,50)/255$, multiply by $1+\nu\epsilon$ with standard normal $\epsilon$ and $\nu=.1,.2,.3$, or erase pixels at rate $.1,.3,.5$. We pair corruptions and source draws.

\paragraph{Two-call error.} Across 270 cells and five interfaces the mean cross term in Eq.~\eqref{eq:pairdiff} ($-.001433$) offsets part of the spread penalty ($+.001921$ per component). Midpoint raises raw MSE and lowers peak signal-to-noise ratio (PSNR) after clipping in the same 267 cells. At four calls it comes closer to a 64-call midpoint solve than Euler in 249 cells but farther from the clean image in 239 of these (Appendices~\ref{app:imgidentity}, \ref{app:imgrefine}).

\begin{table}[t]
\centering\small
\caption{Four-call image PSNR gain (dB) over Sum3 for DualAffine. Min.\ is the smallest two-seed mean over 18 settings after omitting a common seed (Appendix~\ref{app:robust}).}\label{tab:main_image}
\begin{tabular}{@{}lrrrrr@{}}\toprule
Solver & Seed 13 & Seed 23 & Seed 37 & Mean & Min.\\\midrule
Euler & 1.270 & 1.257 & .322 & .949 & .789\\
Midpoint & .761 & 1.031 & $-.138$ & .551 & .312\\\bottomrule
\end{tabular}
\end{table}

\paragraph{Three heads.} At four Euler calls DualAffine gains $.949$~dB over Sum3 (49/54 wins, Table~\ref{tab:main_image}), $.793$ over LearnedAffine and $.699$ over StateAffine. Midpoint reduces the gain over Sum3 to $.551$~dB and the structural similarity (SSIM) gain from $.0243$ to $.00023$.

\begin{table}[t]
\centering\small
\caption{Four Euler calls. Image scores average 18 settings and three seeds. Speech scores average three seeds per split. Higher is better for PSNR (dB), SSIM and SI-SDR (dB), lower for WER (\%). The last four recipes supervise branches.}\label{tab:rawmain}
\setlength{\tabcolsep}{2.25pt}
\begin{adjustbox}{max width=\linewidth}
\begin{tabular}{@{}lrrrrrr@{}}\toprule
 & \multicolumn{2}{c}{Images} & \multicolumn{2}{c}{VoiceBank} & \multicolumn{2}{c}{DNS}\\
\cmidrule(lr){2-3}\cmidrule(lr){4-5}\cmidrule(l){6-7}
Recipe & PSNR & SSIM & SI-SDR & WER & SI-SDR & WER\\\midrule
Linear & 26.61 & .748 & 15.29 & 8.16 & 10.19 & 14.69\\
Sum2 & 27.40 & .755 & 15.27 & 8.05 & 10.17 & 14.65\\
Sum3 & 27.66 & .759 & 15.28 & 8.07 & 10.17 & 15.01\\
LearnedAffine & 27.82 & .765 & 15.26 & 8.02 & 10.13 & 14.92\\
GatedAffine & 27.35 & .756 & 15.31 & 8.06 & 10.19 & 14.40\\
PathAffine & 26.72 & .716 & 15.35 & 7.57 & 10.25 & 13.67\\
ObsAffine & 26.82 & .751 & 15.14 & 7.29 & 10.26 & 13.48\\
StateAffine & 27.91 & .778 & 15.75 & 7.29 & 10.66 & 13.96\\
DualAffine & \textbf{28.61} & \textbf{.783} & 15.83 & 6.72 & 10.86 & 12.98\\\midrule
O-terminal & 26.74 & .747 & \textbf{15.90} & \textbf{6.02} & \textbf{11.06} & \textbf{12.33}\\
R-local & 23.75 & .585 & 13.26 & 7.07 & 9.40 & 13.51\\
R-Dyn & 22.11 & .578 & 10.34 & 8.93 & 7.66 & 13.29\\
R-Int & 23.55 & .595 & 9.94 & 10.45 & 7.11 & 16.13\\\bottomrule
\end{tabular}
\end{adjustbox}
\end{table}

\subsection{What does branch supervision change?}
\paragraph{Fixed velocity.} On separate Gaussian components, four Euler calls give MSE $.0462$ against the exact endpoint for the same draw. Freezing branches gives $.0251$ for R-local, $.0249$ for R-Dyn and $.6911$ for R-Int. Bounding $|hm|$ by 2 reduces the latter to $.00168$. Fourth-order Runge--Kutta gives $.00000719$ (Appendix~\ref{sec:solverexp}).

\paragraph{Learned branches.} On images, StateAffine beats every supervised state variant in all 54 four-call Euler comparisons. Freezing gains capped at $|m|\le20$ gives R-Int 48/54 wins as aggregate PSNR falls from $27.91$ to $22.60$~dB and R-Int from $23.55$ to $23.46$. Bounding $|hm|\le.5$ leaves 11 wins (Table~\ref{tab:allocationresults}).

\subsection{Speech enhancement}
We train a width-24 complex spectral U-Net on VoiceBank+DEMAND \citep{valentini2016} and test on 824 held-out utterances and 150 non-reverberant DNS utterances \citep{reddy2020dns}. Linear uses time-reversed FlowSE \citep{lee2025flowse}. At two calls Euler beats midpoint on scale-invariant signal-to-distortion ratio (SI-SDR) in all 78 recipe--split--seed means. At four Euler calls DualAffine gains $.627$~dB over Sum3 and $.141$ over StateAffine, weighting splits equally (Appendix~\ref{app:realpair}).

\paragraph{Observation supervision.} O-terminal beats ObsAffine on SI-SDR in all 30 comparisons across splits, seeds and $1,2,4,8,16$ Euler calls (mean $.756$~dB). Distil-Whisper word error rate (WER) falls in 29, by $1.159$ percentage points on average. At four calls WER exceeds noisy input on VoiceBank ($6.02\%$ versus $3.78\%$) and DNS ($12.33\%$ versus $7.04\%$).

Of 1,602 comparisons with noisy input, 1,098 improve SI-SDR. None improves WER or short-time objective intelligibility (Appendix~\ref{app:speechresults}).

\section{Related work and discussion}
\paragraph{Velocity parameterization.} MaRFlow \citep{marflow} uses state and observation gains for speech. AVF connects these gains to masking and preconditioning \citep{williamson2016crm,karras2022edm} and studies their role in exponential integration \citep{hochbruck2010,lin2026}.

\paragraph{Mixtures and numerical error.} \citet{aranguri2025} study separated means. For centered Gaussians of unequal variance the $\frac14\log d$ separation time of \citet{achilli2026} corresponds to our $d^{-1/4}$ interval. \citet{levy2026correcting} change the path for midpoint. \citet{zhou2026small} gives smooth examples with divergent moments and bounded networks tuned to an Euler budget. We keep the path and both predictors fixed. The exact field recovers the target at fixed dimension under refinement. We quantify the missing mass as dimension grows (Appendix~\ref{app:related}).

\paragraph{Endpoint supervision.} At four nominal calls DualAffine with Euler beats both Generative Anchored Fields samplers \citep{deressa2025gaf} on mean PSNR in all 18 image settings and iterative refinement on 64-draw SWD$^2$ in three of nine synthetic channels (reported means, Appendix~\ref{app:gafscope}).

\paragraph{Scope.} The step bounds concern deterministic
Euler grids on balanced scale mixtures. With unequal
weights the same radius bias can favor either field
(Appendix~\ref{app:budgetproof}). Appendix~\ref{app:compiled}
maps the proofs to our
\href{https://github.com/adhirajAI/AVFLean}{Lean~4 code on GitHub}
\citep{demoura2021lean,mathlib2020}.

\section{Conclusion}
A feature that improves velocity prediction can mislead a
numerical solver. In our Gaussian mixture, the radius
distinguishes the two components along the training path.
In high dimensions, a coarse first Euler step makes nearly
all samples appear to belong to the narrower component,
even with the exact velocity field. Resolving this early
separation recovers both scales in $\Theta(\log d)$
suitably spaced Euler steps.
In planar generation and synthetic restoration, changing
the inference budget can reverse model rankings. In image
and speech restoration, explicit state and observation
interactions improve reconstruction over a matched
additive interface. Yet a closer match to the conditional
distribution can increase reconstruction error.
We recommend evaluating velocity parameterizations and
solvers jointly at the intended inference budget and
measuring distributional accuracy and paired
reconstruction separately.
\label{last-main-page}
\clearpage
\section*{Impact Statement}
Structured velocity prediction offers a means of improving learned transport and restoration within a common flow-matching framework. Improved restoration can benefit image and speech processing, but it can also alter visual details or linguistic content. The reported results do not certify faithful recovery for every input. The input-relative speech diagnostics illustrate the need to evaluate signal reconstruction and recognition separately.
\section*{AI Disclosure Statement}
The author used ChatGPT Astra 6.3 to assist with mathematical derivations, proofs, formalization, code development and manuscript editing. The author reviewed the mathematical arguments and proofs, ran the Lean builds, and developed and ran implementation tests, including smoke tests and numerical consistency checks. The author takes responsibility for all claims, results, code and references in this work.

\section*{Acknowledgment} \label{ack}
I thank my doctoral supervisor, Prof. Vipul Arora
(Department of Electrical Engineering, KU Leuven, Belgium;
\texttt{vipul.arora@kuleuven.be}) for providing access to
the GPU computing infrastructure at MADHAV Lab, IIT Kanpur, which was used to
conduct the experiments presented in this work.

\bibliographystyle{icml2027}
\bibliography{references}
\clearpage
\appendix
\onecolumn
\renewcommand{\theHsection}{appendix.\Alph{section}}
\hypertarget{avfguide}{}
\section*{Guide to the appendices}
\noindent For the training design see p.~\pageref{app:inventory}. For 4,096-draw scores see Tables~\ref{tab:drawscores2}--\ref{tab:drawscores32}. Table~\ref{tab:staroutcomes} covers all 19 interfaces.\par\medskip
\noindent\textbf{Where to find each argument}\par\smallskip
\newcommand{\route}[3]{\hyperref[#1]{#2}& #3 &\pageref{#1}\\[1pt]}
\noindent\begin{tabular}{@{}p{.36\linewidth}p{.551\linewidth}r@{}}\toprule
Question & Claim and evidence & Page\\\midrule
\route{app:bounded}{Why does the product lose?}{Bounded-feature proof, Euler complexity (p.~\pageref{app:boundedlog}) and first wins (p.~\pageref{app:fitgrids}).}
\route{sec:oracles}{How are branches supervised?}{Objectives and solver defects, exact-field scores (p.~\pageref{sec:solverexp}), training targets (p.~\pageref{app:terminalimpl}) and matched results (p.~\pageref{app:allocationresults}).}
\route{app:stress}{How sensitive is the grid?}{Velocity and state replacement, scale transfer and calibration at fixed budgets (pp.~\pageref{app:stressqueries}--\pageref{app:stresscal}).}
\route{app:riskexact}{What does a contrast cap cost?}{Theorem~\ref{thm:riskexact} projects the velocity difference. Proposition~\ref{prop:budget} bounds how a uniform cap propagates.}
\route{app:sharp}{Which endpoints remain possible?}{Theorem~\ref{thm:sharp} gives the relaxation. Proposition~\ref{prop:commonbase} evaluates the shared-base case.}
\route{app:gap}{Why can the exact field lose?}{Theorems~\ref{thm:separation} and~\ref{thm:adaptive} compare pooled and componentwise targets. Corollaries~\ref{cor:trade} and~\ref{cor:shift} cover mixed scores and shifts.}
\route{app:budgetproof}{When does a fixed grid lose mass?}{Euler and midpoint (p.~\pageref{app:midpoint}), the transition and its crossing (p.~\pageref{app:crossing}).}
\route{app:log}{How should the steps be spaced?}{Complexity, shifted-log floor (p.~\pageref{app:shiftlog}) and finite budgets (p.~\pageref{app:meshprofile}).}
\route{app:partial}{Can the sampler weaken the gain?}{Proposition~\ref{prop:partial} gives the constrained optimum. Theorems~\ref{thm:adaptlimit} and~\ref{thm:times} treat deterministic and state-dependent blending.}
\route{app:interface}{When does multiplication help?}{Exact and approximate readouts (p.~\pageref{app:approxfeature}), frozen refits (p.~\pageref{app:refit}) and the incremental gain (p.~\pageref{app:features}).}
\route{app:threshold}{Does marginal error control a query?}{Theorem~\ref{thm:threshold}, the equality construction (p.~\pageref{app:equalproof}), fitted bounds (p.~\pageref{app:networkbound}) and numerical refits (p.~\pageref{app:equalityfit}).}
\route{app:learnradial}{Does the effect survive fitting?}{First wins (p.~\pageref{app:learnwins}), seed selection (p.~\pageref{app:selectmesh}), fixed solver (p.~\pageref{app:fixedpolicy}), limit (p.~\pageref{app:hybridlimit}) and clipping (p.~\pageref{app:residual}).}
\route{app:two}{What can change at two calls?}{Shared queries, perturbations (p.~\pageref{app:tests}) and coverage by winner (p.~\pageref{app:rollout}).}
\route{app:held}{How costly is choosing by field loss?}{Selection and transfer (p.~\pageref{app:shortlist}), five-interface interventions (p.~\pageref{sec:checksyn}).}
\route{app:planarpanels}{Which interface should we select?}{Planar ranks (p.~\pageref{app:panelranks}), scores (p.~\pageref{app:panelmeans}) and sensitivity to the candidate set (pp.~\pageref{app:planarstability}, \pageref{app:selectiondrivers}).}
\route{app:draws}{What changes at 4,096 draws?}{Rankings and transfer (p.~\pageref{app:drawcorr}), reversals (p.~\pageref{app:drawheads}), selection (p.~\pageref{app:drawchoice}) and scores (p.~\pageref{app:drawraw}).}
\route{app:budgetranks}{Do gains persist across budgets?}{Image and speech rankings, seed effects (p.~\pageref{app:robust}), solver refinement (p.~\pageref{app:imgrefine}) and paired scores (p.~\pageref{app:spaired}).}
\route{app:compiled}{What exactly does Lean check?}{Formal hypotheses, statements and links to the proof modules.}
\bottomrule\end{tabular}
\par\medskip
\noindent\textbf{Section directory}\par\smallskip
\newcommand{\direntry}[2]{\ref{#1}&\hyperref[#1]{#2}&\pageref{#1}}
\noindent\begin{tabular*}{\linewidth}{@{\extracolsep{\fill}}llrllr@{}}\toprule
& Section & Page && Section & Page\\\midrule
\direntry{app:method}{Notation and interfaces}&\direntry{app:witness}{Gaussian conditional regression}\\
\direntry{app:transporttheory}{Risk, transport and Euler grids}&\direntry{app:images}{Image restoration}\\
\direntry{app:learning}{Learning geometry}&\direntry{app:speech}{Speech enhancement}\\
\direntry{app:integration}{Allocation and integration}&\direntry{app:mechanisms}{Features and ablations}\\
\direntry{app:screening}{Analytical comparisons}&\direntry{app:protocols}{Protocols and uncertainty}\\
\direntry{app:exactfield}{Exact-field experiments}&\direntry{app:related}{Related work}\\
\direntry{app:generation}{Planar generation}&\direntry{app:lean}{Lean correspondence}\\
\direntry{app:native}{Restoration and selection}&\direntry{app:gaf}{Generative Anchored Fields}\\\bottomrule
\end{tabular*}
\par\medskip
\noindent\textbf{Reading the scores.} We report $W_2^2/d$ for radial laws, sliced costs for synthetic and planar laws, and paired scores for images and speech. NFE counts field evaluations.
\clearpage
\hypertarget{avfinventory}{}\section*{Model inventory}\label{app:inventory}
\noindent A \emph{run} is one set of fitted parameters for one task, training recipe and seed. A recipe specifies an interface, its inputs, its loss and any auxiliary branch supervision. Each fitted model counts once across all evaluations.
\par\medskip
\noindent\begin{tabular*}{\linewidth}{@{\extracolsep{\fill}}llrrr@{}}\toprule
Training study & Architecture & Updates & Fits per seed & Runs\\\midrule
\hyperref[app:learnradial]{Radial gains} & Two hidden layers, width 32 & 6,000 & $3\times2$ &18\\
\hyperref[app:trainedrestoration]{Synthetic restoration} & Four hidden layers, width 256 & 50,000 & $9\times15$ &405\\
\hyperref[sec:branchcontrols]{Width and initialization} & Width 64 or 256 &50,000 & $3+2$ &15\\
\hyperref[app:witness]{Gaussian conditional regression} & Three hidden layers, width 64 &10,000 & $1\times12$ &36\\
\hyperref[app:witness]{Auxiliary weight} & Three hidden layers, width 64 &10,000 & $1\times2$ &6\\
\hyperref[app:trainedgen]{Planar generation} & Three hidden layers, width 64 &30,000 & $4\times15$ &180\\
\hyperref[app:images]{Image restoration} & RGB U-Net, width 12 &30,000 & $3\times13$ &117\\
\hyperref[app:speech]{Speech denoising} & Spectral U-Net, width 24 &30,000 & $1\times13$ &39\\\midrule
\multicolumn{3}{l}{AVF and matched controls, three seeds per configuration} &272&\textbf{816}\\\bottomrule
\end{tabular*}
\par\smallskip
\noindent The radial study uses seeds 13, 37 and 71. The other 798 fits use 13, 23 and 37. Table~\ref{tab:main_interfaces} specifies the 19 output formulas. The following matrix lists the training recipes. A dash indicates that the study does not fit that recipe.
\par\medskip
\noindent\begin{tabular*}{\linewidth}{@{\extracolsep{\fill}}lrrrrr@{}}\toprule
Recipe group & Synthetic & Planar & Gaussian & Images & Speech\\\midrule
Linear, Sum2, Sum3 & 3&3&3&3&3\\
Sum4 &--&1&--&--&--\\
SiLUAdd, LearnedProduct, LearnedGate &3&3&--&--&--\\
ObsProduct, DualProduct &2&--&--&--&--\\
StateProduct &1&1&--&--&--\\
ObsAffine, DualAffine &2&--&2&2&2\\
StateAffine, LearnedAffine &2&2&2&2&2\\
GatedAffine, PathAffine &2&2&--&2&2\\
PathAffine-Clean, CertifiedDirect &--&--&2&--&--\\
O-terminal &--&--&--&1&1\\
R-local, R-Dyn, R-Int &--&3&3&3&3\\\midrule
Recipes per task &15&15&12&13&13\\\bottomrule
\end{tabular*}
\paragraph{What the rows mean.} The first eight rows use the aggregate velocity objective. O-terminal supervises an observation gain and residual. The three R recipes supervise StateAffine using a local ridge fit, the field derivative or the leading integration defect (Table~\ref{tab:oracle}). PathAffine-Clean uses a regularized clean estimate. CertifiedDirect limits contrast by construction. CrossProduct, CrossAffine and FullAffine enter the analytical comparisons in Appendix~\ref{app:screening}.
\paragraph{Controlled differences.} The radial pairs compare time-only and radius-aware StateProduct at $d=8,128,2048$. On random gain, Linear, StateAffine and DualAffine use a width-64 control. On erasure, ObsProduct and StateProduct use calibrated initialization. The Gaussian weight study compares auxiliary weight $.1$ with $1$ for R-local and R-Int.
\paragraph{Evaluation subsets.} The four primary benchmarks contain $405+180+117+39=741$ fits. Ten independent panels reuse 144 of the 180 planar fits. The 4,096-draw restoration study reuses all 405 synthetic fits. The five-interface tests cover 135 synthetic and 45 image fits. The nine known fields require no training.
\paragraph{Baseline.} Appendix~\ref{app:gaftrained} reports the three-seed GAF comparison across all five benchmark domains. The 816 fits exclude GAF, exact fields and frozen-feature refits.
\clearpage

\section{Notation, velocity interfaces and training objectives}\label{app:method}
\subsection{Unified algebraic velocity fields}\label{app:unifiedavf}
Let $S\in\R^d$ be a clean target, $x=x(c)\in\R^d$ the observed signal, and $c$ the complete conditioning input, possibly including known acquisition metadata. With $Z\sim\mathcal N(0,I)$ independent of $(S,c)$, use the interpolant
\begin{equation}
Y_t=\alpha_t S+\beta_t x+\gamma_t Z,\quad
U_t=\dot\alpha_t S+\dot\beta_t x+\dot\gamma_t Z.
\label{eq:path}
\end{equation}
For restoration, time $t$ increases toward the observation and integration is in reverse. Observation-free generation uses forward time as specified in Eq.~\eqref{eq:genpath}; the state-only and learned algebraic interfaces do not require an observation. We assume finite second moments and use times and weights for which the sampled regression loss is finite. The objective is $\mathcal L(v)=\E\norm{v(Y_t,c,t)-U_t}^2$, whose population minimizer is $v^*=\E[U_t\mid Y_t,c,t]$ almost everywhere. This is a standard conditional regression identity.

For the algebraic map in Eq.~\eqref{eq:main_interface}, we use the notation
\begin{equation}
v_\theta(y,c,t)=\mathcal A(b_\theta(y,c,t);x,y).
\label{eq:avf}
\end{equation}
\begin{table}[!htbp]
\centering\small

\caption{The 19 AVF interfaces. Here $x,y$ are scalar observation and state entries, $a,b,c,d$ are local head outputs, $s$ is sigmoid and $\SiLU(z)=zs(z)$. The squared head gradient $g=\|\nabla_{\boldsymbol b}\mathcal A\|^2$ measures local sensitivity at fixed references. The six affine interfaces in both restoration applications appear in bold.}\label{tab:gradient_all}

\begin{adjustbox}{max width=\linewidth}
\begin{tabular}{@{}lll@{}}\toprule
Interface & Velocity & $g$\\\midrule

Linear & $a$ & $1$\\
Sum2 & $a+b$ & $2$\\
Sum3 & $a+b+c$ & $3$\\
Sum4 & $a+b+c+d$ & $4$\\
\addlinespace[2pt]
SiLUAdd & $a+\SiLU(b)$ & $1+\SiLU'(b)^2$\\
LearnedProduct & $ab$ & $a^2+b^2$\\
LearnedGate & $as(b)$ & $s(b)^2+a^2s'(b)^2$\\
\addlinespace[2pt]
ObsProduct & $xa$ & $x^2$\\
StateProduct & $ya$ & $y^2$\\
DualProduct & $xa+yb$ & $x^2+y^2$\\
\addlinespace[2pt]
\textbf{ObsAffine} & $a+xb$ & $1+x^2$\\
\textbf{StateAffine} & $a+yb$ & $1+y^2$\\
\textbf{DualAffine} & $a+xb+yc$ & $1+x^2+y^2$\\
\addlinespace[2pt]
CrossProduct & $xya$ & $x^2y^2$\\
CrossAffine & $a+xyb$ & $1+x^2y^2$\\
FullAffine & $a+xb+yc+xyd$ & $1+x^2+y^2+x^2y^2$\\
\addlinespace[2pt]
\textbf{LearnedAffine} & $a+bc$ & $1+b^2+c^2$\\
\textbf{GatedAffine} & $a+bs(c)$ & $1+s(c)^2+b^2s'(c)^2$\\
\addlinespace[2pt]
\textbf{PathAffine} & $c_Y y+c_X x+c_S a$ & $c_S^2$\\\bottomrule

\end{tabular}\end{adjustbox}
\end{table}

To compute the last column of Table~\ref{tab:gradient_all}, pad the head vector $z$ to four coordinates and fix the references and time. For each output map $A$, differentiate $A(z+\tau h)$ at $\tau=0$. For instance, the product rule gives $h_a+s(c)h_b+b\,s'(c)h_c$ for GatedAffine. Evaluating this linear form on the four coordinate vectors recovers the row $p$ of partial derivatives, including a zero for each unused coordinate. Thus $g=\sum_j p_j^2$. For loss $(A-u)^2/2$ the corresponding sum is $(A-u)^2g$. This calculation differentiates with respect to the head outputs before composing with the network Jacobian. The complete distinct-reference family is classified in Appendix~\ref{app:inv}; the trained recipes are specified in the experimental protocols.

\paragraph{Learned interactions.}
LearnedAffine predicts $a+b\odot d$ and GatedAffine predicts $a+b\odot\operatorname{sigmoid}(d)$. Both retain an unrestricted route $a$ while allowing the features to control the interaction between the other two outputs. The first permits signed, unbounded modulation; the second bounds its gate. Neither needs a corrupted observation.

\paragraph{Reference-affine predictors.}
ObsAffine predicts $a+x\odot b$, StateAffine predicts $a+y\odot b$, and DualAffine predicts $a+x\odot b+y\odot d$. These expose multiplicative corrections along the available references while preserving a direct residual for coordinates where those references vanish. The branches are jointly optimized under aggregate velocity regression, rather than applied as masks to the final reconstructed signal.

\paragraph{Path-derived predictor.}
PathAffine replaces the learned state multiplier with coefficients derived from the interpolation itself (Section~\ref{sec:paths}). This creates an explicit integrable component with no additional learned multiplier head. Table~\ref{tab:main_interfaces} gives the full family, including controls for head redundancy, learned modulation and explicit references. The ten reference-linear forms belong to a larger fifteen-member subfamily generated by the nonempty subsets of $\{1,x,y,xy\}$. Sum2--4, the five nonlinear learned-interaction forms and PathAffine extend that subfamily. CrossProduct, CrossAffine and FullAffine are analytical controls; fifteen interfaces are trained in native restoration and twelve in observation-free generation. Oracle variants specify training recipes, not additional algebraic maps.

\subsection{Probability-path interactions}\label{sec:paths}
For $\gamma_t>0$ and $\mu_t=\E[S\mid Y_t=y,c,t]$, elimination of $Z$ gives
\begin{equation}
\begin{aligned}
v^*&=c_Y(t)y+c_X(t)x+c_S(t)\mu_t,\\
c_Y&=\dot\gamma/\gamma,\quad c_X=\dot\beta-\beta c_Y,\\
c_S&=\dot\alpha-\alpha c_Y.
\end{aligned}\label{eq:pathcoeff}
\end{equation}
For $\alpha=1-t,\beta=t$ the three paths are given in Table~\ref{tab:paths}. We distinguish stochastic path fidelity from deterministic restoration. Constant-variance ICFM \citep{cross2025} has a smoothed stochastic target, and a paired Brownian bridge is not automatically the entropy-optimal Schr\"odinger bridge \citep{tong2024}. For the bridge, use nonsingular interior intervals and a matched source marginal. The same integrability check applies to PathAffine models with singular time coefficients.

\paragraph{Path-induced learning geometry.} In conditional Gaussian transport, $\E[Y_{t,i}^2\mid c]=M_{t,i}^2+q_t^2$. This is the expected StateProduct branch multiplier; ObsProduct's multiplier is $x_i^2$ and FullAffine's is $(1+x_i^2)(1+M_{t,i}^2+q_t^2)$ after averaging over state. The distribution of multipliers, not merely its mean, affects the residual-weighted gradient and pullback kernel. Holding the data law fixed while changing the path separates these effects from changes in the restoration problem. CFM exposes a state term, ICFM an observation term, and a paired bridge both, but learned heads may absorb these interactions and no ranking follows solely from the analytical coefficient.

The path-curvature argument is given in Appendix~\ref{app:solver}.

\begin{table}[!htbp]
\centering\small
\caption{Population velocities and conditional endpoint laws. $S_c\sim p(S\mid c)$, $Z$ independent; bridge endpoints are marginal limits. The names denote paths in this paper, not distinct network backbones.}\label{tab:paths}
\begin{adjustbox}{max width=\linewidth}
\begin{tabular}{@{}llll@{}}\toprule
Path & $\gamma_t$ & Population velocity & Source $\to$ target \\\midrule
CFM (restoration) & $t\sigma$ & $(y-\mu_t)/t$ & $x+\sigma Z\to S_c$\\
ICFM & $\sigma$ & $x-\mu_t$ & $x+\sigma Z\to S_c+\sigma Z$\\
Paired bridge & $\sigma\sqrt{t(1-t)}$ & $\frac{1-2t}{2t(1-t)}y+\frac{x}{2(1-t)}-\frac{\mu_t}{2t}$ & $x\to S_c$\\\bottomrule
\end{tabular}
\end{adjustbox}
\end{table}

For linear interpolation between endpoints $P$ and $T$, we introduce a nonsingular companion-variable construction. Set $Y_t=(1-t)P+tT$, $K_t=(1-t)T-tP$ and $q_t=(1-t)^2+t^2$. Algebra gives
\begin{equation}
T-P=\frac{(2t-1)Y_t+K_t}{q_t},\qquad
v_\theta(y,c,t)=\frac{(2t-1)y+a_\theta(y,c,t)}{q_t}.
\label{eq:starpath}
\end{equation}
To see the relation to angular velocity prediction \citep{salimans2022}, put $u=(1-t)/\sqrt{q_t}$ and $w=t/\sqrt{q_t}$. Then $u^2+w^2=1$ and
\[
  (Y_t,K_t)/\sqrt{q_t}=(uP+wT,-wP+uT).
\]
The second coordinate is the derivative of the first with respect to the angle whose cosine and sine are $u,w$. For linear time, Eq.~\eqref{eq:starpath} implies the sample identity
\[
 \|v_\theta(Y_t,c,t)-(T-P)\|^2=q_t^{-2}\|a_\theta(Y_t,c,t)-K_t\|^2 .
\]
Thus a uniform loss on the unnormalized companion would change the time weighting. The fixed skip and output scale are a form of path-dependent preconditioning, closely related to Simple ReFlow \citep{kim2025simple}. Our analysis uses the exposed state coefficient to compare numerical steps at fixed field.

The companion \textbf{PathAffine} predicts $\E[K_t\mid Y_t,c,t]$ through aggregate velocity regression. Since $q_t\ge1/2$, its learned coefficient and state coefficient are finite throughout the path. For restoration take $(P,T)=(S,X+\sigma Z)$ and integrate backwards; for generation take $(P,T)=(Z,S)$ and integrate forwards. No target statistics or extra learned multiplier are needed. PathAffine-Clean in the scalar witness uses a regularized clean prediction, a separate control.

\subsubsection{Branch-supervised velocity learning}
For $v_\theta=a_\theta+y\odot m_\theta$, infinitely many allocations of $a,m$ realize the same aggregate. We develop supervision that selects a branch allocation according to a desired property. A generic training objective is
\begin{equation}
\mathcal L_{\rm AVF}=\E\|v_\theta(Y_t,c,t)-U_t\|^2+\eta\,\mathcal L_{\rm branch},
\end{equation}
where $\eta=0$ for aggregate-only AVF and the auxiliary term uses the recipe's specified branch targets and weights. For scalar instantaneous allocation $u$, R-local minimizes $(u-ym)^2+\lambda m^2$. R-Dyn projects $J_{v^*}$ onto diagonal state multipliers, and R-Int minimizes the regularized leading integration defect. Their allocations are
\begin{equation}
m_{\rm local}=\frac{yu}{y^2+\lambda},\quad
m_{{\rm Dyn},i}=\partial_{y_i}v^*_i,\quad
m_{{\rm Int},i}=\frac{v_i^*D_{v^*,i}}{(v_i^*)^2+\lambda},
\qquad D_{v^*}=\partial_t v^*+J_{v^*}v^* .
\end{equation}
The complementary additive target is $a=u-y\odot m$ for instantaneous allocations, with $u$ specified by the training recipe. O-terminal instead allocates the displacement $S-X$ along the observation and a residual, then converts it to an instantaneous training target consistent with the path. Table~\ref{tab:oracle} summarizes these principles. Derivative targets use the exact population field in controlled experiments and a matched frozen Linear EMA teacher on images and speech. Appendix~\ref{sec:oracles} specifies the oracle derivations, scale-dependent regularization, and target conventions; Appendices~\ref{app:trainedrestoration}, \ref{app:generative} and \ref{app:imagefull} give the implemented training recipes. Compatible allocations preserve the unrestricted population optimum of the aggregate objective; supervision additionally constrains how the branches realize it.

\begin{table}[!htbp]
\centering\small
\caption{Distinct oracle principles. The first four may use sample-level data; Jacobian and material derivative targets require an exact population field or a justified estimator. Terminal and path-derived targets have their own semantics.}
\label{tab:oracle}
\begin{adjustbox}{max width=\linewidth}
\begin{tabular}{@{}lll@{}}\toprule
Principle & Allocation or objective & Purpose\\\midrule
Aggregate-only & No branch target & Identify aggregate only\\
Minimum-energy (R-local) & $m_i=y_i u_i/(y_i^2+\lambda)$ & Regularized instantaneous allocation\\
Scale-normalized & $\lambda(t)=\rho\E[Y_{t,i}^2]$ & Relative, scale-equivariant allocation\\
Terminal-displacement (O) & Fit $S-X$ using $X$ and a residual & Allocate overall restoration displacement\\
Jacobian-aware (R-Dyn) & $m_i=\partial_{y_i}v_i^*$ & Match diagonal spatial derivative\\
Integration-aware (R-Int) & $m_i=v_i^*D_{v^*,i}/((v_i^*)^2+\lambda)$ & Reduce leading exponential-step defect\\
Path-derived & $c_Yy+c_Xx+c_S\mu_t$ & Use prescribed interpolant coefficients\\\bottomrule
\end{tabular}
\end{adjustbox}
\end{table}
\FloatBarrier
\section{Representation and conditional transport theory}\label{app:transporttheory}
\subsection{Structural invariants and finite branch perturbations}\label{app:representation}
\paragraph{Algebraic invariants.} For continuous real fields with locally integrable coefficients, a pure observation product fixes coordinate $i$ whenever $x_i=0$, while a pure state product preserves the zero set and sign of $y_i$. CrossProduct inherits both restrictions. DualProduct fixes the coordinate if both references vanish; it can cross the state-zero plane if the observation term is nonzero there. An unrestricted additive branch removes these particular algebraic obstructions. These statements concern continuous transport under the specified regularity, not arbitrary numerical sign flips or complex coordinates. Appendix~\ref{app:inv} classifies the complete reference family and gives distributional error bounds. With $\|b_i\|\le B$, the reference-linear field satisfies $|v_i|\le B\|\phi_i\|$, yielding the pointwise squared error floor $(|v_i^*|-B\|\phi_i\|)_+^2$. This restriction disappears only insofar as the relevant reference or coefficient bound permits it.

\paragraph{Finite branch perturbations.} At fixed scalar references $x,y$, let $(\Delta a,\Delta b,\Delta c)$ be arbitrary finite changes to the head outputs, and write $s$ for the sigmoid. The exact changes in aggregate velocity are
\begin{equation}
\begin{aligned}
\Delta v_{\rm LearnedAffine}
  &=\Delta a+c\Delta b+b\Delta c+\Delta b\Delta c,\\
\Delta v_{\rm GatedAffine}
  &=\Delta a+s(c)\Delta b
    +(b+\Delta b)\big[s(c+\Delta c)-s(c)\big],\\
\Delta v_{\rm DualAffine}
  &=\Delta a+x\Delta b+y\Delta c.
\end{aligned}
\label{eq:finite_branch_increments}
\end{equation}
These identities, checked in \texttt{AVF.Interfaces} (declarations \texttt{learnedAffine\_exact\_increment}, \texttt{gatedAffine\_exact\_increment} and \texttt{dualAffine\_exact\_increment} in namespace \texttt{AVF}), distinguish learned multiplicative interactions from reference-linear allocation beyond the infinitesimal multipliers in Table~\ref{tab:gradient_all}. DualAffine is exactly linear in the head perturbations for fixed references; LearnedAffine has a mixed second-order term, and GatedAffine has a nonlinear gate increment. The additive branch allows any desired scalar output at each fixed reference if the branch outputs are unrestricted, as verified for StateAffine and DualAffine. These properties hold for the algebraic interface at any learned weights, without implying that a finite backbone can realize every field or that finite parameter updates equal finite head updates.

\paragraph{Exact finite-network separation.} In the class of finite affine--SiLU networks, the positive-tail slope $\lim_{y\to+\infty}f(y,x,t)/y$ at fixed $t,x$ does not depend on $x$. Direct and additive controls inherit the restriction; ObsAffine has at most an affine slope dependence on $x$. A StateAffine head can realize a nonlinear conditional slope. Appendix~\ref{app:silu} constructs a genuine conditional Gaussian witness for exact single-time representation. This is a result for the specified operations and the unbounded state axis, not a uniform approximation lower bound for unrestricted neural networks, nor a restriction on learned products or attention in general.

\subsection{Exact constrained population CFM risk}
\label{sec:exactrisk}
Fix a common observation $o$ and time $t$, and compare two metadata conditions $j\in\{0,1\}$. Write $u_j(y)=v^*(y,o,j,t)$, $p_j(y)=p(Y_t=y\mid o,j)$, and let $\pi_j>0$, $\pi_0+\pi_1=1$ be the condition weights. Equal weights define a balanced conditional experiment; for the population objective, $\pi_j=\Pr(R=j\mid O=o)$. Set $w_j(y)=\pi_j p_j(y)$, $w=w_0+w_1$, $g=w_0w_1/w$ (zero where $w=0$), and $\delta=u_1-u_0$. Consider the weighted excess CFM risk $\mathcal E(f)=\int\sum_jw_j\norm{f_j-u_j}^2\dd y$ and a measurable budget $b_c(y)\ge0$ on $\norm{f_1-f_0}$. For a global contrast certificate take $b_c(y)=B$; the state-dependent version is a risk diagnostic, not necessarily an endpoint certificate. Assume the densities, weights, fields and cap are measurable and nonnegative where appropriate. For the real-valued risk and risk-gap statement, assume at least one measurable feasible pair has finite weighted risk (in particular, finite target second moments suffice by taking both fields zero); compare feasible pairs of finite risk.

\begin{theorem}[Contrast risk]\label{thm:riskexact}
For measurable fields with $\norm{f_1(y)-f_0(y)}\le b_c(y)$ almost everywhere,
\begin{equation}
\boxed{\inf_f\mathcal E(f)=\int g\pos{\norm{\delta}-b_c}^2\dd y.}\label{eq:exactrisk}
\end{equation}
Let $e=\delta-\operatorname{proj}_{\norm{z}\le b_c}(\delta)$. A minimizing pair where $w>0$ is
\begin{equation}
 f_0^*=u_0+(w_1/w)e,\qquad f_1^*=u_1-(w_0/w)e.\label{eq:optimalfields}
\end{equation}
For any feasible pair, $\mathcal E(f)-\mathcal E(f^*)\ge\int\sum_jw_j\norm{f_j-f_j^*}^2\dd y$. Thus a small excess over the constrained optimum certifies closeness in weighted field MSE. These identities integrate over $(O,t)$ with the actual conditional weights and the chosen time law.
\end{theorem}
\paragraph{Proof idea.} Decompose the risk into the error of the density-weighted barycenter and the error of the cross-condition contrast. The former can be set to zero; the latter is a projection onto a Euclidean ball. The variational inequality for this weighted projection gives the risk-gap bound. Appendix~\ref{app:riskexact} gives the full proof and an average-contrast extension. With $\pi_j=1/2$, Eq.~\eqref{eq:exactrisk} has density factor $p_0p_1/[2(p_0+p_1)]$. The overlap factor matters: a network can infer a regime from the state distribution, so a large contrast of the true fields alone need not imply a large population loss.

\paragraph{An unrestricted diagnostic.} Write $d_f=f_1-f_0$, $\bar f=\sum_j w_j f_j/w$ and define $\bar u$ analogously. Integrals below also average over the chosen law of observation and time. The exact risk decomposition is
\begin{equation}
\mathcal E=\underbrace{\int w\norm{\bar f-\bar u}^2}_{\mathcal E_{\rm common}}+\underbrace{\int g\norm{d_f-\delta}^2}_{\mathcal E_{\rm contrast}}.
\label{eq:diagnostic}
\end{equation}
For $V=\int g\norm{\delta}^2$, $C=\int g\norm{d_f}^2$, and $H=\int g\langle d_f,\delta\rangle$, the second term is exactly $V+C-2H$, hence at least $(\sqrt V-\sqrt C)^2$. If only $C\le C_0$ is imposed, its sharp relaxed minimum is $(\sqrt V-\sqrt{C_0})_+^2$. This gives a distribution-weighted diagnostic applicable to any finite-risk predictor, including unconstrained Direct, without a uniform sensitivity bound. Report $V,C,H$ and both risk terms; energy alone can miss incorrect contrast direction. This diagnostic is not a uniform endpoint certificate or an optimization theorem.

\paragraph{An architectural certificate.} For binary metadata, a direct comparator $f(y,o,r,t)=h(y,o,t)+(2r-1)(B/2)g_\theta(y,o,t)$ with $\norm{g_\theta}\le1$ satisfies the contrast cap by construction. This avoids loose products of layer norms for the contrast; it does not automatically certify the state sensitivity of $h$ or $g_\theta$. A standard unconstrained direct network is an essential independent control. The exact minimizer in Eq.~\eqref{eq:optimalfields} need not be attained by a finite network and may have large state derivatives. The following endpoint analysis therefore requires its own state-expansion certificate.

\subsubsection{Proof of the exact population contrast-risk theorem}\label{app:riskexact}
For $w=w_0+w_1>0$, let $\bar f=(w_0f_0+w_1f_1)/w$, $\bar u=(w_0u_0+w_1u_1)/w$, and $d=f_1-f_0$. The weighted sum-of-squares identity gives
\begin{equation}
\sum_jw_j\norm{f_j-u_j}^2=w\norm{\bar f-\bar u}^2+\frac{w_0w_1}{w}\norm{d-\delta}^2.
\end{equation}
First take the loss as a nonnegative integral, so even infinite-risk competitors are admissible. Give the two labels the respective submeasures $w_0\,\dd\mu,w_1\,\dd\mu$ on the common state space. Integration of the labeled squared error then yields the left side integrated against $\mu$. For every nonnegative test function $\psi$, integrating $\psi w_1/w$ against $w\,\dd\mu$ gives $\int\psi w_1\,\dd\mu$, including the set $w=0$ where both weights vanish. Thus the posterior averages use the same law as the risk. When both weights are positive, the linear change of coordinates $(f_0,f_1)\leftrightarrow(\bar f,d)$ is invertible. The minimizer sets $\bar f=\bar u$ and $d$ equal to the Euclidean projection of $\delta$ onto the closed ball of radius $b_c$. In particular, $d=\delta$ when $\norm{\delta}\le b_c$ and $d=b_c\delta/\norm{\delta}$ otherwise. Substitution yields Eq.~\eqref{eq:optimalfields} and its objective value. When just one weight is positive the same expressions keep the weighted field unchanged and adjust the other to satisfy the constraint; when $w=0$ any feasible pair suffices. The displayed formulas are measurable. Thus the integral of the pointwise minimum is attained under the joint label law, including when its value is infinite. The minimizing pair has finite weighted squared error whenever some feasible pair has finite risk: its pointwise nonnegative risk is bounded by that of the feasible pair. Finite target second moments are a sufficient condition, since the zero pair is feasible. Under this finite-risk condition the real-valued minimum is attained and the gap can be computed by subtraction. By the projection variational inequality, $\norm{d-\delta}^2-\norm{d^*-\delta}^2\ge\norm{d-d^*}^2$ for feasible $d$. The barycenter identity applied again gives the stated risk-gap bound. Tonelli's theorem integrates the nonnegative terms over observation and time; for the actual population loss use posterior regime probabilities and the actual time weighting. The irreducible sampled-target variance is common to all fields, by the conditional-expectation decomposition. Reversal of the sign of both target fields preserves the squared objective and contrast projection.

\paragraph{A contrast-energy relaxation.} This decomposition also yields a diagnostic without a global Lipschitz certificate. Fix a joint law of observations and times, and integrate with respect to that law as well as $y$. Let $V=\int g\norm{\delta}^2$ and impose $\int g\norm{d}^2\le C$. The exact relaxed minimum is $(\sqrt V-\sqrt C)_+^2$, by the reverse triangle inequality in the Hilbert space with density $g$. Take $C\ge0$ and set $\bar f=\bar u$. In $L^2(g\,\dd\mu)$ choose $d=\delta$ if $\|\delta\|\le\sqrt C$, including $\delta=0$. Otherwise choose $d=(\sqrt C/\|\delta\|)\delta$. Its squared norm is $C$ and the distance to $\delta$ is $\|\delta\|-\sqrt C$. To lift this optimum to the labeled risk, take measurable representatives, put $r=d-\delta$ and define $e_0=-(w_1/w)r$, $e_1=r+e_0$ with $0/0=0$. Then $f_j=u_j+e_j$ has contrast $d$, and $w_0 e_0+w_1 e_1=0$ even where a weight vanishes. Its labeled loss is exactly $\int g\|r\|^2\,\dd\mu$. Every competitor dominates its own contrast loss by the nonnegative barycenter term. The lower bound thus includes infinite labeled losses. Unlike the uniform contrast cap, this average constraint does not imply a finite $W_\infty$ budget. It is a complementary measurable field-level diagnostic, not an endpoint guarantee. These projections are function-space statements: neither theorem requires a neural optimizer to attain the minimizer.

\subsection{From velocity sensitivity to endpoint constraints}
\label{sec:budget}
Write reverse time as $r\in[0,T]$ and the restoration dynamics as $\dot z_r=F(z_r,c,r)$, with $F=-v$ after the time change. Let $P_1,P_2$ be the source laws for two conditions $c_1,c_2$; assume a coupling of initial states with distance at most $D_0$ almost surely. The generated endpoint laws are $\widehat Q_1,\widehat Q_2$. Suppose the field has a uniform cross-condition bound
\begin{equation}
\norm{F(z,c_1,r)-F(z,c_2,r)}\le a(r)
\label{eq:cross}
\end{equation}
and a one-sided state Lipschitz envelope $b(r)$:
\begin{equation}
\langle z-w,F(z,c_j,r)-F(w,c_j,r)\rangle
\le b(r)\norm{z-w}^2.
\label{eq:oneside}
\end{equation}
The envelopes are integrable, $a\ge0$, and the flows are assumed well-defined with absolutely continuous trajectories satisfying the ODE almost everywhere and measurable endpoint maps. The one-sided envelope may be negative: contraction need not be counted as amplification.

\begin{proposition}[Cross-condition displacement budget]\label{prop:budget}
Define $B(r,s)=\int_s^r b(u)\,\dd u$. Then
\begin{equation}
\begin{aligned}
K &=e^{B(T,0)}D_0+\int_0^T e^{B(T,s)}a(s)\,\dd s,\\
W_\infty(\widehat Q_1,\widehat Q_2)&\le K.
\end{aligned}\label{eq:budget}
\end{equation}
\end{proposition}
This follows by comparing the two trajectories using their coupled initial states. Appendix~\ref{app:budget} gives the differential argument. With common Gaussian initialization $z_0=x(c_j)+\sigma Z$, $D_0=\norm{x(c_1)-x(c_2)}$; for identical observed signals and distinct noise metadata, $D_0=0$. The same reasoning applies to any coupling satisfying the source bound, not just shared Gaussian noise.

For constant state Lipschitz $L_y$ and conditioning Lipschitz $L_c$, one may take $b=L_y$ and $a=L_c\norm{c_1-c_2}$. Finite affine--SiLU networks with additive skips have finite global Lipschitz constants in raw state and conditioning inputs; the layer operator norms supply computable (often loose) envelopes. Networks with multiplicative gates, input-dependent normalization or attention need separate certification. The theorem concerns a field property, not all models called direct.

\subsubsection{Proof of the cross-condition budget}\label{app:budget}
Assume the initial coupling is supported on pairs whose distance is at most $D_0$. Run the two deterministic flows using this coupling. Let $d_r=z_r^1-z_r^2$ and $D_r=\norm{d_r}$. Add and subtract $F(z_r^2,c_1,r)$ in the differential equation. For $D_r>0$,
\begin{equation}
\frac{\dd D_r}{\dd r}=\frac{\langle d_r,F(z_r^1,c_1,r)-F(z_r^2,c_2,r)\rangle}{D_r}\le b(r)D_r+a(r).
\end{equation}
The norm is 1-Lipschitz, so $D_r$ is absolutely continuous. At almost every $r$ at which $D_r=0$, its derivative exists and equals zero (a differentiable nonnegative function has derivative zero at an interior zero). Since $a(r)\ge0$, the comparison thus holds almost everywhere, including collisions. Integrating the scalar inequality with its integrating factor gives Eq.~\eqref{eq:budget} pointwise for almost all initial pairs. The resulting endpoint coupling proves the $W_\infty$ bound. The proof permits a signed one-sided envelope $b$, provided it is integrable and the flows exist. It does not require global two-sided state Lipschitz constants.

For a network built from affine layers and coordinatewise activations with Lipschitz constants $C_\ell$, the product $\prod_\ell C_\ell\norm{W_\ell}_2$ bounds the global Lipschitz constant (the final affine layer is included with activation constant one). In a residual network sum the bounds along additive paths, or recursively apply $L_{f+g}\le L_f+L_g$. SiLU has bounded derivative, hence finite Lipschitz constant. For a two-head output, $a+\SiLU(b)$ is covered by the same composition bound. Explicit products require a different argument; a coefficient head's Lipschitz constant does not bound the product uniformly over unbounded state. If $v=a+o b$ and $o$ is fixed across two conditions that differ only in metadata, the two-head bound becomes $L_a+|o|L_b$ in the scalar case. If the raw observation changes, the term $(o_1-o_2)b$ need not have uniformly bounded magnitude. Thus ObsAffine is not universally in the direct bounded-sensitivity class. A PathAffine baseline with fixed reference and bounded time coefficients inherits the learned head's cross-condition bound up to the known coefficients. Singular coefficients (e.g., $1/t$ in CFM data prediction) need separate cancellation or a truncated interval; the full-interval certificate is not automatic for such a baseline.

\subsection{A sharp conditional distribution error floor}
\label{sec:floor}
The displacement budget leads to a distribution-level constraint independent of the target path. For $Q_1,Q_2$ with finite second moments define
\begin{equation}
\mathcal C_K(Q_1,Q_2)=\inf_{\pi\in\Pi(Q_1,Q_2)}
\E_\pi\pos{\norm{U-V}-K}^2.
\label{eq:cost}
\end{equation}
Here $\Pi$ is the set of couplings and $K\ge0$. This is a transport cost, not asserted to be a metric. Define the best relaxed approximation error
\begin{equation}
\mathcal R_K=\inf_{W_\infty(H_1,H_2)\le K}
\frac{W_2^2(H_1,Q_1)+W_2^2(H_2,Q_2)}2.
\label{eq:relax}
\end{equation}

\begin{theorem}[Endpoint relaxation]\label{thm:sharp}
For arbitrary probability laws $Q_1,Q_2\in\mathcal P_2(\R^d)$,
\begin{equation}
\boxed{\mathcal R_K=\tfrac14\mathcal C_K(Q_1,Q_2).}
\label{eq:sharp}
\end{equation}
\end{theorem}
Consequently every transport satisfying Proposition~\ref{prop:budget} has average endpoint error at least $\mathcal C_K/4$. The relaxation is sharp over endpoint pairs, not necessarily over realizable neural ODEs.

\paragraph{Proof sketch.} Glue optimal couplings from each target to its approximation with a coupling of the approximations having displacement at most $K$. The triangle inequality and the sum-of-squares inequality yield the lower bound. Conversely, for a minimizing coupling of target points $U,V$, move both points toward each other by half their excess separation $\pos{\norm{U-V}-K}$. Their new distance is at most $K$ and the total approximation cost attains the lower bound. Existence and the full construction are in Appendix~\ref{app:sharp}.

Theorem~\ref{thm:sharp} is a product-space specialization of Wasserstein metric projection (Appendix~\ref{app:sharp}); compare \citet{cutler2026}. It converts an architecture-dependent sensitivity restriction into a best-achievable distribution approximation error, rather than only a restriction on a regression target. It also applies when the targets have non-Gaussian distributions. A simple lower certificate, by Minkowski's inequality, is
\begin{equation}
\mathcal R_K\ge\tfrac14\pos{W_2(Q_1,Q_2)-K}^2.
\label{eq:jensen}
\end{equation}
If $W_\infty(Q_1,Q_2)>K$, the exact cost is strictly positive. Since $W_2\le W_\infty$, this positivity criterion is weaker than requiring $W_2>K$ and can hold even when the simpler lower certificate in Eq.~\eqref{eq:jensen} vanishes.

\subsubsection{Exact endpoint relaxation: proof and extensions}\label{app:sharp}
Write $\mathcal P_2$ for probability laws of finite second moment on Euclidean space and $W_\infty$ for the infimum of the essential supremum of the coupling distance. For $W_\infty(H_1,H_2)\le K$, a coupling supported on distance at most $K$ exists: take couplings with bounds $K+1/n$, use tightness of fixed marginals and Prokhorov's theorem, and pass to a weak limit. For every $\varepsilon>0$, the approximating couplings are eventually supported on the closed set $\{\norm{a-b}\le K+\varepsilon\}$; Portmanteau implies the limit has mass one there. Intersect these sets for a sequence $\varepsilon\downarrow0$. The marginal constraints are preserved by weak convergence. Similarly the nonnegative continuous cost $(\norm{U-V}-K)_+^2$ admits an optimal coupling by tightness and lower semicontinuity, and its infimum is finite. These observations also prove that $\mathcal C_K=0$ exactly when $W_\infty(Q_1,Q_2)\le K$.

\begin{proof}[Proof of Theorem~\ref{thm:sharp}]
Take arbitrary couplings $(U,A)$ and $(B,V)$ of $Q_1,H_1$ and $H_2,Q_2$, respectively. The closed displacement constraint supplies a coupling $(A,B)$ supported on $\norm{A-B}\le K$. The gluing lemma yields a joint law of $(U,A,B,V)$ with these marginals. Pointwise,
\begin{equation}
\pos{\norm{U-V}-K}\le\norm{U-A}+\norm{V-B}.
\end{equation}
Square, apply $(a+b)^2\le2(a^2+b^2)$ and integrate. The left side dominates $\mathcal C_K$. Take the infima over the two outer couplings independently to get
\begin{equation}
\tfrac12\{W_2^2(H_1,Q_1)+W_2^2(H_2,Q_2)\}\ge\tfrac14\mathcal C_K.
\end{equation}
For the reverse inequality start with any coupling $(U,V)$ of $Q_1,Q_2$. Put $D=\norm{U-V}$ and $\lambda=(D-K)_+/(2D)$ when $D>0$, with $\lambda=0$ otherwise. Define
\begin{equation}
A=U+\lambda(V-U),\qquad B=V+\lambda(U-V).
\end{equation}
Then $\norm{A-B}=\min(D,K)$ and $\norm{U-A}=\norm{V-B}=(D-K)_+/2$. The laws of $A,B$ belong to $\mathcal P_2$ and form a feasible pair. Their exhibited couplings to the targets have average cost $\E[(D-K)_+^2]/4$. Taking the infimum over $(U,V)$ proves equality. For actual flow outputs, Proposition~\ref{prop:budget} supplies the cap used in the first direction, provided the terminal laws have finite second moments. Attaining the relaxed optimum with a prescribed ODE is a separate question.
\end{proof}

\paragraph{Relation to metric projection.} The relaxation admits a direct product-space derivation. Let $C_K=\{(a,b):\norm{a-b}\le K\}$, and equip the product space with its Euclidean norm. For a fixed joint target coupling $\pi$, the metric-projection identity of \citet[Lemma~A.1]{cutler2026} gives
\begin{equation}
\inf_{\zeta:\operatorname{supp}\zeta\subset C_K}W_2^2(\pi,\zeta)=\int \operatorname{dist}^2((u,v),C_K)\,\dd\pi=\tfrac12\E_\pi\pos{\norm{u-v}-K}^2.
\end{equation}
The support-restricted minimization is justified by the continuous Euclidean projection onto the closed convex set $C_K$. Minimizing jointly over all target couplings and over the admissible endpoint joint laws gives twice the relaxed average marginal error: any joint coupling bounds the sum of marginal costs from above, and gluing marginal optimal couplings achieves equality for fixed admissible endpoint marginals after optimizing the target coupling. This recovers Theorem~\ref{thm:sharp}. We therefore treat the endpoint formula as an application and specialization of established Wasserstein projection geometry rather than an asserted new general OT projection theorem.

\paragraph{Unequal weights.} If the error weights are $p,1-p$ with $0<p<1$, the corresponding exact minimum is $p(1-p)\mathcal C_K$. Indeed, with $a=\norm{U-A}$, $b=\norm{V-B}$, $p a^2+(1-p)b^2\ge p(1-p)(a+b)^2$. Move $U$ by $(1-p)(D-K)_+$ and $V$ by $p(D-K)_+$ toward each other along their joining segment to attain the bound. This also clarifies how nonuniform condition frequencies enter the relaxation.

\paragraph{Several conditions.} For $n$ equally weighted conditions and certified pair budgets $K_{ij}$, write $e_i=W_2^2(H_i,Q_i)$ and $C_{ij}=\mathcal C_{K_{ij}}(Q_i,Q_j)$. Each pair satisfies $e_i+e_j\ge C_{ij}/2$. Summing over all pairs gives $n^{-1}\sum_i e_i\ge[2n(n-1)]^{-1}\sum_{i<j} C_{ij}$. More generally use nonnegative edge weights whose incident sums are at most $1/n$ to avoid double counting. This is a lower certificate, not an assertion that independent pairwise optimizers are jointly consistent. Exact multi-condition relaxation is left open.

\subsection{Gaussian targets and dimensional scaling}
\begin{corollary}[Gaussian conditional uncertainty]\label{cor:gauss}
For equal-mean isotropic Gaussian targets $Q_j=\mathcal N(\mu,s_j^2I_d)$, $s_j>0$, set $\Delta=|s_1-s_2|$. For $R\sim\chi_d$,
\begin{equation}
\boxed{\mathcal R_K=\tfrac14\E\pos{\Delta R-K}^2.}
\label{eq:chi}
\end{equation}
If $\Delta>0$, the floor is positive for every finite $K$. In dimension one with arbitrary means, replace $\Delta R$ by $|\mu_1-\mu_2+(s_1-s_2)Z|$, $Z\sim\mathcal N(0,1)$.
\end{corollary}
The proof uses the optimal shared-base coupling for the convex truncated displacement cost (Proposition~\ref{prop:commonbase}). The result extends to common-base location--scale families with arbitrary means. The role of the corollary is to make the cross-condition restriction quantitative. General covariance matrices can be handled through projections, as in Appendix~\ref{app:gauss}.

For $\Delta>0$ and fixed $\eta=K/(\Delta\sqrt d)$, the normalized floor converges as $d\to\infty$:
\begin{equation}
\frac{\mathcal R_K}{d\Delta^2}\longrightarrow
\tfrac14(1-\eta)_+^2.
\label{eq:highd}
\end{equation}
This follows from $R/\sqrt d\to1$ in $L^2$. In particular, the effect need not be restricted to rare scalar tail events: when the budget is smaller than the typical radial scale difference, the floor stays positive per coordinate in this regime. This statement fixes the scaling of $K$; it does not assume that learned field sensitivities are dimension-independent.

\paragraph{When the certificate is uninformative.} Strict positivity is not quantitative relevance. For $\eta>1$, standard Gaussian concentration for the 1-Lipschitz radius and $\E R\le\sqrt d$ imply
\begin{equation}
\frac{\mathcal R_K}{d\Delta^2}\le\frac{e^{-d(\eta-1)^2/2}}{2d}.
\label{eq:vacuity}
\end{equation}
The proof integrates the tail probability of $(R-\eta\sqrt d)_+$. Thus even moderately excessive $K$ can make the floor exponentially small in dimension. Conversely the limit in Eq.~\eqref{eq:highd} is substantial when $\eta$ stays below one. Report $\eta$ and the normalized floor, not merely positivity. If a global expansion envelope makes $K$ enormous, the implication remains valid but cannot explain endpoint error. This is a failure of the propagated certificate, not of the exact risk projection or the relaxed OT identity. Appendix~\ref{app:gauss} reports analytical values.

\subsubsection{Proofs and dimensional scaling}\label{app:gauss}
\begin{table}[!htbp]
\centering\small
\caption{Analytical relaxed error floor $\mathcal R_K/(d\Delta^2)$ in percent. Computed from Eq.~\eqref{eq:chi}; no learned-model results.}\label{tab:radial}
\begin{adjustbox}{max width=\linewidth}
\begin{tabular}{@{}r rrrr@{}}\toprule
$d$ & $\eta=.25$ & $.5$ & $1$ & $2$\\\midrule
1 & 16.485 & 10.482 & 3.767 & 0.288\\
8 & 14.446 & 7.014 & 0.670 & $<.001$\\
32 & 14.160 & 6.445 & 0.182 & $<.001$\\
128 & 14.087 & 6.299 & 0.047 & $<.001$\\
$\infty$ & 14.063 & 6.250 & 0 & 0\\\bottomrule
\end{tabular}
\end{adjustbox}
\end{table}
For the bound in Eq.~\eqref{eq:vacuity}, Gaussian concentration for the Euclidean norm yields $\Pr(R\ge\eta\sqrt d+u)\le\exp[-((\eta-1)\sqrt d+u)^2/2]$ for $u\ge0$ and $\eta>1$. Put $a=(\eta-1)\sqrt d>0$. The layer-cake identity gives
\begin{align*}
\E(R-\eta\sqrt d)_+^2
&=\int_0^\infty 2u\Pr(R>\eta\sqrt d+u)\dd u\\
&\le 2e^{-a^2/2}\int_0^\infty u e^{-au}e^{-u^2/2}\dd u\\
&\le 2e^{-a^2/2}.
\end{align*}
The cross term $2au$ in $(a+u)^2$ is nonnegative, so $e^{-au}\le1$; the remaining integral equals one. Divide by $4d$. This bound is a standard concentration consequence, not a new concentration theorem.

\subsubsection{Exact location--scale relaxation}
The following extension emerges naturally from the common-base convexity argument used in the formalization. It does not require Gaussianity, radial symmetry or a one-dimensional quantile argument.
\begin{proposition}[Common-base location--scale transport]\label{prop:commonbase}
Let $Z$ have any probability law on $\R^d$ with $\E\|Z\|^2<\infty$, and let $Q_j=\operatorname{Law}(\mu_j+s_j Z)$ with $s_j>0$, $\mu_j\in\R^d$ and $K\ge0$. Then the shared-base coupling minimizes the cost in Eq.~\eqref{eq:cost}, and
\begin{equation}
\mathcal R_K=\frac14\E\pos{\|\mu_2-\mu_1+(s_2-s_1)Z\|-K}^2.
\label{eq:commonbasefloor}
\end{equation}
In particular, if $s_1=s_2$, the floor is $\pos{\|\mu_2-\mu_1\|-K}^2/4$.
\end{proposition}
\begin{proof}
Let $g(x)=\pos{\|x\|-K}^2$, a convex function since the positive-part squared function is convex and nondecreasing on the nonnegative norm domain after the shift by $K$. More explicitly, $r\mapsto\pos{r-K}^2$ is convex and nondecreasing for $r\ge0$, so composition with the norm is convex. Write $m=\mu_2-\mu_1$. In the case $s_2>s_1$, put $a=(s_2-s_1)/s_2\in(0,1)$. Every target coupling can be written as $(\mu_1+s_1U,\mu_2+s_2V)$ with $U,V$ both distributed as $Z$, by invertibility of the positive-scale maps. The pointwise identity
\begin{align*}
m+(s_2-s_1)V
&=a(m+s_2V-s_1U)\\
&\quad +(1-a)(m+(s_2-s_1)U)
\end{align*}
and convexity give
\begin{align*}
\E g(m+(s_2-s_1)Z)
&\le a\E g(m+s_2V-s_1U)\\
&\quad +(1-a)\E g(m+(s_2-s_1)Z).
\end{align*}
All costs are integrable by the finite second moment assumption. Rearranging proves the lower bound on every coupling, with equality when $U=V=Z$. If $s_1>s_2$, interchange the two targets and use $g(-x)=g(x)$. If $s_1=s_2=s$, Jensen's inequality gives $\E g(m+s(V-U))\ge g(m)$ since $\E V=\E U$; the same shared-base coupling attains equality. Equation~\eqref{eq:commonbasefloor} now follows from Theorem~\ref{thm:sharp}.
\end{proof}

\begin{proof}[Proof of Corollary~\ref{cor:gauss}]
Apply Proposition~\ref{prop:commonbase} with $Z\sim\mathcal N(0,I_d)$. For common means, $\|Z\|\sim\chi_d$, giving Eq.~\eqref{eq:chi}. If $\Delta>0$ and $d\ge1$, the event $\|Z\|>K/\Delta$ has positive probability (it contains the event that a single Gaussian coordinate exceeds $K/\Delta$), so the integrable nonnegative hinge cost has strictly positive expectation. In one dimension with arbitrary means this is the scalar formula stated in the corollary. In any dimension with unequal means and unequal scales the full vector expression in Eq.~\eqref{eq:commonbasefloor} applies. This proof avoids a separate polar-coordinate or quantile optimality theorem.
\end{proof}

For $d=1$ and equal means, let $r=K/\Delta$ with $\Delta>0$. Using $\int_r^\infty z\varphi(z)\dd z=\varphi(r)$ and $\int_r^\infty z^2\varphi(z)\dd z=r\varphi(r)+\Phi(-r)$ gives
\begin{equation}
\frac{\mathcal R_K}{\Delta^2}=\frac12[(1+r^2)\Phi(-r)-r\varphi(r)].
\end{equation}
For arbitrary $d$, $\E(R^2/d)=1$ and $\operatorname{Var}(R^2/d)=2/d$. Since $|\sqrt u-1|\le|u-1|$ for $u\ge0$, $R/\sqrt d\to1$ in $L^2$. The positive-part function is 1-Lipschitz, so its squared $L^2$ norm converges to $(1-\eta)_+^2$ at fixed $\eta$. This proves Eq.~\eqref{eq:highd}. More quantitatively, for $\Delta>0$, $d\ge1$, $K=\eta\Delta\sqrt d$ with $\eta\ge0$, and any $\varepsilon>0$, the same argument with Young's inequality gives the audited finite-dimensional estimate
\begin{equation}
\left|\frac{\mathcal R_K}{d\Delta^2}-\frac{(1-\eta)_+^2}{4}\right|
\le\frac{\varepsilon(1-\eta)_+^2+(1+\varepsilon^{-1})2/d}{4}.
\label{eq:normalizedfloorerror}
\end{equation}
Indeed, set $A=(R/\sqrt d-\eta)_+$ and $b=(1-\eta)_+$. Then $\E(A-b)^2\le 2/d$; expand $A^2-b^2=(A-b)^2+2b(A-b)$ and apply $2b|A-b|\le\varepsilon b^2+\varepsilon^{-1}|A-b|^2$. The limit is a normalized asymptotic in which the budget itself scales as $\sqrt d$; for a different scaling, evaluate the corresponding ratio. A large-dimensional Gaussian slice does not by itself establish typicality over the observation distribution.

\paragraph{Anisotropic Gaussian targets.} For a unit vector $u$, projection is 1-Lipschitz. If $W_\infty(H_1,H_2)\le K$ then the projected output pair also has $W_\infty\le K$. For $Q_j=\mathcal N(\mu_j,\Sigma_j)$, define $s_{j,u}=\sqrt{u^\top\Sigma_j u}$ and $\Delta\mu_u=u^\top(\mu_1-\mu_2)$. The scalar corollary gives
\begin{equation}
\frac{W_2^2(H_1,Q_1)+W_2^2(H_2,Q_2)}2\ge\frac14\E\pos{|\Delta\mu_u+(s_{1,u}-s_{2,u})Z|-K}^2.
\end{equation}
For an orthonormal basis $(u_l)_{l=1}^d$, the sum of the coordinatewise squared Wasserstein costs is bounded above by the full cost: project any full coupling and sum its coordinate costs. Thus the right sides can be summed over the basis, and the supremum over bases yields a valid multivariate lower bound. This may be loose because each projected budget uses the full Euclidean $K$. Equation~\eqref{eq:jensen} supplies an independent dimension-sensitive certificate. If $\Sigma_1\ne\Sigma_2$, some $u$ has $s_{1,u}\ne s_{2,u}$, proving $W_\infty(Q_1,Q_2)=\infty$ by the scalar quantile formula, with degenerate cases interpreted by constant quantiles. We do not claim a closed form for the general anisotropic truncated-cost optimum.

\begin{table}[!htbp]
\centering\small
\caption{Analytical scalar error floors at $o=0$, known noise regime, shared stochastic initialization. ICFM target is smoothed.}\label{tab:natural}
\begin{adjustbox}{max width=\linewidth}
\begin{tabular}{@{}r rr@{}}\toprule
Cross-regime cap $L_R$ & CFM & ICFM\\\midrule
.10 & .12947 & .05067\\
.25 & .07543 & .02296\\
.50 & .02703 & .00474\\
1.00 & .00205 & .00007\\\bottomrule
\end{tabular}
\end{adjustbox}
\end{table}

\subsection{Why state-affine transport escapes the bound}
\label{sec:escape}
If two nondegenerate Gaussian conditional target covariances differ, some scalar projection has distinct standard deviations. Its quantile difference is unbounded, so $W_\infty(Q_1,Q_2)=\infty$. Any model with the finite cross-condition budget in Eq.~\eqref{eq:budget} cannot recover both targets exactly, even with an exact solver. The obstruction is a restriction across conditions, not a difficulty transporting a single Gaussian.

For a genuine conditional Gaussian data law $S\mid c\sim\mathcal N(\mu(c),s(c)^2I_d)$, Eq.~\eqref{eq:path} gives
\begin{align}
M_t&=\alpha_t\mu(c)+\beta_t x(c),\\
q_t^2&=\alpha_t^2s(c)^2+\gamma_t^2,\\
v^*(y,c,t)&=\dot M_t+\frac{\dot q_t}{q_t}(y-M_t).
\label{eq:gaussianfield}
\end{align}
The field is state-affine with gain $m^*=\dot q_t/q_t$ and residual $a^*=\dot M_t-m^*M_t$. Its exact flow on intervals with $q_t>0$ is
\begin{equation}
y_s=M_s+\frac{q_s}{q_t}(y_t-M_t).
\label{eq:gaussianflow}
\end{equation}
If the two conditions require different ratios, their coupled particles separate proportionally to the initial noise. There is no finite uniform cross-condition displacement bound. Yet on compact conditioning sets and nonsingular time intervals with continuous bounded coefficients, both heads can be bounded, and the field can have uniformly bounded state sensitivity. The advantage comes from explicit conditional scaling, not increased state amplification capacity alone.

\paragraph{Finite learned heads.} Existence of the coefficients does not guarantee exact representation by finite networks. However, approximate their continuous functions uniformly on a compact conditioning/time domain by affine--SiLU networks, with the gain head independent of $y$. Uniform coefficient errors imply an endpoint error tending to zero (Appendix~\ref{app:upper}). This gives a separation between the norm/sensitivity-constrained direct class and a family of state-affine networks, not a universal equal-width learning theorem. For two discrete noise regimes at a fixed observed signal, Appendix~\ref{app:construct} gives a constructive one-hidden-layer SiLU upper bound with $O(\epsilon^{-1/2})$ units for $\epsilon$-accurate $C^2$ coefficient functions. Its head Lipschitz constants remain bounded as $\epsilon$ decreases, though its weight magnitudes need not. The comparison controls conditioning sensitivity of the neural heads; the full algebraic field is intentionally allowed to violate the direct class's uniform cross-condition bound. Matching parameters and FLOPs alone is not sufficient to establish the sensitivity budget.

\subsubsection{A natural data law: known noise regimes}
Rather than design a posterior variance around a particular activation, let $S\sim\mathcal N(0,I_d)$, $R\in\{0,1\}$ equiprobable and independent of $S$, and let $O=S+\tau_R E$ for independent $E\sim\mathcal N(0,I_d)$ and known $\tau_j>0$. Condition on $c=(o,R)$ and set $x=o$. Then
\begin{equation}
\mu_j(o)=\frac{o}{1+\tau_j^2},\qquad
s_j^2=\frac{\tau_j^2}{1+\tau_j^2}.
\label{eq:posterior}
\end{equation}
If $\tau_0\ne\tau_1$, the posterior scales differ for every $o$. At matched $o$, the CFM and ICFM source laws are identical; $D_0=0$. The endpoint separation therefore cannot be attributed to different source noise scales. The state-affine exact field is Eq.~\eqref{eq:gaussianfield}. For the paired bridge, compare appropriate interior marginals; they need not be identical.

As an analytical scalar example take $\tau_0=.1,\tau_1=3,\sigma=.487$, $o=0$, and a constant cross-regime field cap $a=L_R$. Use the reference envelope $b(r)=\max_j[-\dot q_{1-r,j}/q_{1-r,j}]$, which is realized by the larger-variance Gaussian path for CFM and ICFM. This is a separately imposed state-expansion cap on the comparator; it is not implied by the contrast cap or by population-risk optimality. The corresponding budget is $K=L_R\int_0^1 q_{0,1}/q_{t,1}\,\dd t$. It evaluates to $1.7021 L_R$ (CFM) and $1.5963 L_R$ (ICFM). Table~\ref{tab:natural} quantifies the floor against each path's own target. These caps are specified analytically, not measurements of trained networks. The full-data risk can also be bounded by integrating over the common observation-density overlap (Appendix~\ref{app:natural}).

\subsubsection{Connecting the obstruction to learning and NFE}
\label{sec:learning}
The reference-trajectory stability inequality connects endpoint error to population CFM risk when the reference follows the prescribed marginals (Appendix~\ref{app:upper}). The resulting field-risk lower bound divides the endpoint floor by a squared amplification factor. It may be doubly uninformative if the endpoint floor is tiny and expansion is large. We therefore use Theorem~\ref{thm:riskexact} and Eq.~\eqref{eq:diagnostic} as the principal field-level diagnostics; the stability-derived bound is supplementary.

\paragraph{Finite-step transport.} For a sequence of numerical steps $T_{k,j}$, assume $\norm{T_{k,j}(z)-T_{k,j}(w)}\le M_k\norm{z-w}$ and $\norm{T_{k,1}(z)-T_{k,2}(z)}\le A_k$ uniformly. The discrete budget is $D_{k+1}=M_kD_k+A_k$ and $K_N=D_N$. For Euler with step size $h_k$, ordinary Lipschitz constants give $M_k=1+h_kL_{y,k}$ and $A_k=h_ka_k$. Equation~\eqref{eq:sharp} applies without a small-step assumption. One-sided continuous envelopes alone cannot certify this discrete Lipschitz factor. For affine--SiLU direct networks, positive-tail slopes of finite Euler compositions are conditioning-independent under positive asymptotic gains; ObsAffine can have polynomial slope dependence of degree at most $N$ on a scalar observation. StateAffine can expose nonlinear conditional scaling in one step. Precise conditions and proof are in Appendix~\ref{app:tails}.

An exact Gaussian interval map has gain $q_{t-h}/q_t$ (Eq.~\eqref{eq:gaussianflow}); it can be expressed as a single state-affine Euler-like update with interval-dependent coefficients. Those coefficients are not generally the instantaneous CFM target. Even an exactly represented instantaneous CFM field can collapse variance in a single Euler step. Appendix~\ref{app:solver} separates that bias from decomposition-dependent exponential integration, whose local defect is studied separately in Section~\ref{sec:oracles}.

\subsection{State-affine approximation and the learning-risk link}\label{app:upper}
Let the reference flow $F^*$ transport the prescribed source to $Q_c$, with reference trajectory $Z_r^*$. Let $F$ obey a one-sided state envelope $b$ and share its initialization. Define $e_c(r)=\E\norm{F(Z_r^*,c,r)-F^*(Z_r^*,c,r)}^2$. Coupled trajectory comparison and Minkowski give
\begin{equation}
W_2(\widehat Q_c,Q_c)\le
\int_0^T e^{B(T,r)}\sqrt{e_c(r)}\,\dd r.
\label{eq:upper}
\end{equation}
If the reference marginals are those of the CFM path, $e_c$ is population velocity excess risk, not raw noisy regression error. With a time weight $w(r)>0$, Cauchy--Schwarz shows
\begin{equation}
\frac12\sum_{j=1}^2\int_0^T w(r)e_{c_j}(r)\,\dd r
\ge \frac{\mathcal R_K}{\int_0^T e^{2B(T,r)}/w(r)\,\dd r}.
\label{eq:fieldfloor}
\end{equation}
This connects the endpoint obstruction back to the population CFM objective for a common envelope and finite denominator. It holds for exact integration; it is not an optimization convergence or generalization guarantee. If the lower bound is tiny under certified envelopes, this argument cannot establish a practically meaningful advantage.

For isotropic Gaussian conditionals the centered random path has variance $q_t^2$. Joint Gaussian regression of the sampled velocity onto the state gives its coefficient $\operatorname{Cov}(U_t,Y_t)/q_t^2=\dot q_t/q_t$. The remaining mean coefficient is $\dot M_t-(\dot q_t/q_t)M_t$. This proves Eq.~\eqref{eq:gaussianfield}; differentiating $(y_t-M_t)/q_t$ proves Eq.~\eqref{eq:gaussianflow}. For Gaussian conditionals with general covariance $\Sigma_c$, the state covariance is $C_t=\alpha_t^2\Sigma_c+\gamma_t^2 I$ and the gain matrix is $A_t=(\alpha_t\dot\alpha_t\Sigma_c+\gamma_t\dot\gamma_t I)C_t^{-1}$. All matrices commute in time at fixed $c$, so the centered map is $C_s^{1/2}C_t^{-1/2}$. Coordinatewise state-affine heads express this exact linear form if covariances are diagonal in a common chosen coordinate basis. Arbitrary rotations generally require matrix-valued gains or nonlinear residual heads, not a claim about the existing coordinatewise AVF code.

For the learned approximation statement, assume $m^*,a^*$ are continuous and bounded on a compact conditioning/time set, with $q$ bounded away from zero. Finite SiLU networks can approximate these continuous functions uniformly (for instance scaled SiLU approximates ReLU on compacts, and piecewise linear networks are dense). Discrete conditions can be extended continuously to a compact neighborhood for this argument. Choose coefficient heads independent of $y$ and errors $\norm{m_\theta-m^*}_\infty\le\epsilon_m$, $\norm{a_\theta-a^*}_\infty\le\epsilon_a$. Then on the exact trajectory,
\begin{equation}
\sqrt{\E\norm{v_\theta(Y_t,c,t)-v^*(Y_t,c,t)}^2}
\le\epsilon_m\sqrt{\E\norm{Y_t}^2}+\epsilon_a.
\end{equation}
The learned state envelope is bounded by the supremum of its coefficient (using the corresponding reverse-time sign). The trajectory moment is bounded over the compact domain. Hence Eq.~\eqref{eq:upper} gives a squared endpoint error of order $(\epsilon_m+\epsilon_a)^2$. The bound is for a sequence of finite networks approximating the coefficient functions; a single fixed finite network need not exactly realize their continuous time dependence. The coefficient norm and parameter cost of this approximation must be measured or bounded before claiming quantitative equal-budget superiority. If the state envelope is prescribed exactly at the reference value, approximations may require a small certified slack; we do not assume automatically that arbitrary network approximations preserve a tight envelope.

\paragraph{Proof of Eq.~\eqref{eq:upper}.} Couple both trajectories by a common source. Assume the absolute continuity and integrable envelope hypotheses of Proposition~\ref{prop:budget}. Write $D_t=\|Z_t-Z_t^*\|$, $k(t)=\exp B(T,t)$ and $a_t=\|F(Z_t^*,c,t)-F^*(Z_t^*,c,t)\|$. We use the bound on the reference trajectory alone. Where $D_t>0$, differentiating $D_t^2$ and inserting $F(Z_t^*,c,t)$ gives $\dot D_t\le b(t)D_t+a_t$. At a differentiable collision the nonnegative distance has derivative zero. Absolute continuity of the norm difference and the integrating factor yield $D_T\le\int_0^T k(t)a_t\,\dd t$. Take $a_t$ integrable along almost every path, $D_T$ and $a_t$ square integrable over the source for almost every $t$, and $\int_0^T k(t)\sqrt{e_c(t)}\,\dd t<\infty$. Multiplication by $D_T$, exchange of integrals and Cauchy--Schwarz give $\E D_T^2\le\int_0^T k(t)\E[D_Ta_t]\,\dd t\le\sqrt{\E D_T^2}\int_0^T k(t)\sqrt{e_c(t)}\,\dd t$. The mixed integrand is taken jointly measurable and integrable, as required for the exchange. Division when the norm is positive and the common-source coupling bound prove Eq.~\eqref{eq:upper}. For $w>0$, apply Cauchy--Schwarz to $k/\sqrt w$ and $\sqrt{we_c}$ in $L^2$. Averaging the squared bounds and using Theorem~\ref{thm:sharp} gives Eq.~\eqref{eq:fieldfloor} when the denominator is positive and finite. The CFM interpretation requires the prescribed reference marginals.

\subsubsection{Constructive head-complexity upper bound}\label{app:construct}
Fix an observed scalar $o$, two known noise regimes $R\in\{0,1\}$, and a compact time interval rescaled to $t\in[0,1]$. The scalar Gaussian state-affine coefficients $m_j(t),a_j(t)$ are $C^2$ on nonsingular intervals for the smooth schedules considered here. For either coefficient write $g_j(t)$ for its restriction to regime $j$ and set $z=t+2R$. Extend $g$ to $[0,3]$ by $g(z)=g_0(z)$ on $[0,1]$, $g(z)=g_1(z-2)$ on $[2,3]$, and a linear connection over $[1,2]$. The connector belongs to the interpolant. For differentiation, use the smooth regime formulas on neighborhoods of the two closed intervals. No derivative matching across the connector is required.

Let $M=\max_j\sup|g_j''|$. Use knots $t_i=i/n$ for $0\le i\le n$ and $t_{n+1+j}=2+j/n$ for $0\le j\le n$. Set $y_i=g(t_i)$ and $s_i=(y_{i+1}-y_i)/(t_{i+1}-t_i)$. Cell $n$ is the connector. Each occupied point lies in a closed cell of width $1/n$, including the endpoints at $1$ and $2$. On a cell $[a,b]$ let $P$ be the chord. At an interior $x$, subtract $k(z-a)(z-b)$ from $g(z)-P(z)$, choosing $k$ to make the difference vanish also at $x$. Applying Rolle's theorem twice gives $2k=g''(\xi)$ for some $\xi\in(a,b)$. Thus $|g(x)-P(x)|\le M(b-a)^2/8=M/(8n^2)$, with zero error at the endpoints. The piecewise linear interpolant $g_n$ has the representation
\begin{equation}
g_n(z)=g_n(0)+s_0z+\sum_l d_l(z-\xi_l)_+,
\end{equation}
where $d_l$ are the slope jumps at at most $2n$ internal knots. If $L=\max_j\sup|g_j'|$ and $s_b=g_1(0)-g_0(1)$ is the connector slope, the total slope variation obeys
\begin{equation}
V_n=\sum_l|d_l|\le 2M+2L+2|s_b|=:V.
\end{equation}
Indeed, for step $h=1/n$ apply the mean value theorem to $g(z+h)-g(z)$ over the preceding cell. The slope jump is $g'(\xi+h)-g'(\xi)$ and has magnitude at most $Mh$. Each connector jump costs at most $L+|s_b|$. In the hinge representation the active slope jumps telescope to the current cell slope minus $s_0$, proving the formula by induction from the left endpoint. Replace each hinge by $\SiLU(\kappa(z-\xi_l))/\kappa$. For $v=\kappa|u|$, the absolute hinge error is $v/[\kappa(1+e^v)]\le 1/(e\kappa)$ since $v\le e^{v-1}$. The identity $\SiLU(z)-\SiLU(-z)=z$ realizes the linear term. Summing the errors against the absolute jumps, a one-hidden-layer network with at most $2n+2$ units therefore satisfies
\begin{equation}
\sup_{R,t}|g_\theta(t+2R)-g_R(t)|\le M/(8n^2)+V/(e\kappa).
\end{equation}
Choosing $n\ge\sqrt{M/(4\epsilon)}$ (at least one) and $\kappa\ge 2V/(e\epsilon)$ (strictly positive) ensures coefficient error at most $\epsilon$. With $p=(1+e^{-z})^{-1}$, $\SiLU'(z)=p+zp(1-p)$. The second term has magnitude at most $|\SiLU(z)-z_+|\le 1/e$, hence $|\SiLU'|\le2$. The derivative of the constructed head is bounded by $|s_0|+2V$, independently of $n,\kappa$. The corresponding metadata sensitivity is at most twice this bound. Both gain and additive coefficients can share the same knot features and have separate linear projections. For two scalar outputs, the explicit input dimension is two (time and metadata, at fixed $o$); a dense implementation therefore uses at most $5(2n+2)+2$ trainable scalar parameters, with $n$ chosen for the worse coefficient and $\kappa$ common. Under the trajectory assumptions and a uniform reference second-moment bound, this gives $O(\epsilon^2)$ squared endpoint cost with bounded coefficient-head sensitivity. The required internal weights can grow with $\kappa$, and the bound does not assert an identical spectral-norm budget or optimization success. This construction is a concrete sufficient architecture size for the two-regime slice, not an approximation rate for arbitrary observed images or posterior laws.

\subsection{Natural noise regimes: population and numerical details}\label{app:natural}
For the Gaussian corruption law in Eq.~\eqref{eq:posterior}, ordinary completion of the square gives the posterior mean and variance. The marginal observation density conditional on regime $j$ is $p_j(o)=\mathcal N(o;0,(1+\tau_j^2)I)$. The equal-prior test risk is $\int [p_0(o)e_0(o)+p_1(o)e_1(o)]\dd o/2$, where $e_j$ denotes squared endpoint Wasserstein error. At each matched $o$, suppose the comparator satisfies uniform certified bounds giving budget $K(o)$. Theorem~\ref{thm:sharp} gives the population certificate
\begin{equation}
\E_{O,R}e_R(O)\ge\int\min(p_0(o),p_1(o))\,\mathcal R_{K(o)}(Q_{o,0},Q_{o,1})\dd o.
\end{equation}
In dimension one, for uniform $K$, the scalar truncated-distance formula is an even convex function of the mean difference (because the centered Gaussian difference is symmetric). Its minimum occurs at zero mean difference. Therefore the population floor is at least the density-overlap coefficient times the zero-mean pair floor in Table~\ref{tab:natural}. This is a genuine distribution-average lower bound rather than a claim about a measure-zero conditioning slice. For the scalar example in Table~\ref{tab:natural}, quadrature gives overlap $0.49849$; at $L_R=.25$ the corresponding population lower bounds are about $.03760$ for CFM and $.01145$ for ICFM. The overlap coefficient can be small, especially for high-dimensional observations with widely separated noise scales. That limitation must be measured rather than hidden.

The CFM and ICFM source laws at a matched $o$ are identical across regimes, and the target standard deviations are $s_j$ and $\sqrt{s_j^2+\sigma^2}$, respectively. For the two paths the forward state coefficient $\dot q_t/q_t$ is nonincreasing as a function of $s^2$ at every $t\in[0,1]$. This follows either by direct differentiation, or by expressing it as the weighted mean of $\dot\alpha/\alpha$ and $\dot\gamma/\gamma$ with weights $\alpha^2s^2$ and $\gamma^2$. Hence the larger-variance path supplies the maximum reverse coefficient. With $r=1-t$, integration of $-\dot q_{1-r,1}/q_{1-r,1}$ from $r$ to 1 gives $\log(q_{0,1}/q_{1-r,1})$. This yields the budget integral in the main text. The associated envelope is signed; replacing it by a large global two-sided Lipschitz bound would weaken the numerical certificate. Table~\ref{tab:natural} uses specified model-class caps, not estimates of actual trained model norms. 

\subsection{Supporting algebraic restrictions}\label{app:inv}
Use four binary selectors for $\{1,x,y,xy\}$ and let absent terms have zero coefficient. Evaluation at $x=0$ leaves only the constant and state terms. Evaluation at $y=0$ leaves only the constant and observation terms. The joint origin leaves only the constant. Each restriction holds for all coefficients exactly when those surviving terms are absent. For real coordinates, if every basis contains $x_i$, then $x_i=0$ freezes that coordinate. If every basis contains $y_i$, then along a regular trajectory with integrable multiplier $M_i$,
\begin{equation}
y_i(t)=y_i(t_0)\exp\!\left(\int_{t_0}^t M_i(y_s,c,s)\dd s\right).
\end{equation}
Indeed, on a compact time interval the integral of the multiplier is absolutely continuous. Multiplying the coordinate by the exponential of the negative integral gives an absolutely continuous function with derivative zero almost everywhere. The fundamental theorem of calculus gives the displayed identity and thus preserves sign. If the constant basis is absent, setting $x_i=0$ leaves only state-containing terms, so $x_i=y_i=0$ is invariant under the same integrability or uniqueness assumptions. Conversely, a constant coefficient for any monomial not possessing the stated factor supplies a counterexample to universality. Table~\ref{tab:inv} lists the subsets. These simple results characterize elementary failure modes; they are not presented as the principal theoretical novelty. Complex coordinates preserve zero for an integrable multiplicative coefficient, but do not preserve a real-valued sign. Coarse Euler may violate continuous-time sign preservation.

\begin{table}[!htbp]
\centering\small
\caption{Universal coordinate restrictions for the reference family. A dash means the restriction is not forced by the basis.}\label{tab:inv}
\begin{adjustbox}{max width=\linewidth}
\begin{tabular}{llll}\toprule
Basis & Frozen if $x_i=0$ & Sign invariant & Joint-zero invariant\\\midrule
$1$ & -- & -- & --\\
$x$ & yes & -- & yes\\
$y$ & -- & yes & yes\\
$xy$ & yes & yes & yes\\
$1,x$ & -- & -- & --\\
$1,y$ & -- & -- & --\\
$1,xy$ & -- & -- & --\\
$x,y$ & -- & -- & yes\\
$x,xy$ & yes & -- & yes\\
$y,xy$ & -- & yes & yes\\
$1,x,y$ & -- & -- & --\\
$1,x,xy$ & -- & -- & --\\
$1,y,xy$ & -- & -- & --\\
$x,y,xy$ & -- & -- & yes\\
$1,x,y,xy$ & -- & -- & --\\\bottomrule
\end{tabular}
\end{adjustbox}
\end{table}

Let $\pi$ be the coordinate sign map. If $P$ is the source and $H$ the output of a sign-preserving transport, then $\pi_\#H=\pi_\#P$. Testing the laws on preimages of sign events gives $\TV(H,Q)\ge\TV(\pi_\#P,\pi_\#Q)$. For scalar laws in $\mathcal P_2$, put $p=F_P(0)=F_H(0)$ and $q=F_Q(0)$. With the generalized inverse convention, $W_2^2(H,Q)\ge\int_{\min(p,q)}^{\max(p,q)} |F_Q^{-1}(u)|^2\,\dd u$. To see this for $p<q$, project both laws by $z\mapsto(-z)_+$. This contraction cannot increase cost. Both projected quantiles, as functions of the original rank, are nonincreasing, so common rank is optimal by the nested-tail argument in Appendix~\ref{app:budgetproof} with the order reversed. On $(p,q]$ the projected output is zero and the projected target is $-F_Q^{-1}(u)$. Drop the remaining nonnegative cost. For $q<p$ use $z\mapsto z_+$ on $(q,p]$. The argument allows atoms at zero. For coefficient budget $B$, projection onto the attainable interval gives the pointwise lower bound $(|v_i^*|-B\sqrt{\sum_j|\phi_{ji}|^2})_+^2$, including a zero feature vector. Additive routes remove these particular restrictions. See \citet{dupont2019} for general topology-related Neural ODE restrictions.

\subsection{Finite affine--SiLU representation separation}\label{app:silu}
At fixed time, for a finite network composed solely of affine maps and SiLU, the positive-tail limit $f(y,x)/y$ as $y\to+\infty$ is independent of the fixed observation $x$. Induct on the operations: affine preactivations inherit the property, and if $z(y)/y\to k$, then $\SiLU(z(y))/y\to\max(k,0)$. Additive sums and SiLUAdd have the same property. Thus Direct and these additive controls have a constant tail slope, while ObsAffine has an affine tail slope in $x$. StateAffine with an observation-only gain can realize a nonlinear slope. To construct a genuine scalar Gaussian witness at a fixed interior time with $\alpha,\gamma>0$, let $\ell=\dot\alpha/\alpha$, $g=\dot\gamma/\gamma$ with $\ell\ne g$, and choose $A(x)=(\ell+g)/2+\delta\SiLU(x)$ on a compact observation interval, with $\delta>0$ small enough that $A$ lies strictly between $\ell$ and $g$. Set $s^2(x)=\gamma^2(g-A(x))/(\alpha^2(A(x)-\ell))>0$. The Gaussian slope $\dot q/q$ then equals $A(x)$ at this time. Choose the conditional mean $\mu(x)$ so the intercept is affine when $\dot\alpha-A\alpha\ne0$: e.g. choose $\mu(x)=(A\beta-\dot\beta)x/(\dot\alpha-A\alpha)$ to make it zero. Consequently the exact field $yA(x)$ has a finite StateAffine representation but no exact direct affine--SiLU or observation-affine representation on the entire unbounded state axis. This is an exact single-time witness, not a positive unrestricted approximation error or a full-path finite-network ranking. Nonlinear learned-product and gated families are not covered by the affine--SiLU slope lemma. The bounded-sensitivity population and finite-time results elsewhere require their own assumptions.

\subsection{The sharp mixture bound and its Gaussian limit}\label{app:gap}
For clarity we write $\pi_0=p$ and $\pi_1=1-p$, with $0<p<1$. The scoring weights are the same weights used in the population regression. The group label is withheld from the shared field, even though it is available to define the losses. The distinction is consequential. A generator assessed against the pooled distribution incurs zero pooled error by generating the mixture. In this section the objective is the weighted average of two separate squared Wasserstein errors, divided by dimension.

\begin{proof}[Proof of Theorem~\ref{thm:separation}]
\emph{Step 1. Compare the mixture and the barycenter.}
Let $D=W_2(Q_0,Q_1)$ and let $(X_0,X_1)$ have an optimal coupling. Put $e_j=W_2(H,Q_j)$. The triangle inequality and the weighted two-point variance identity give $dJ_d(H)=p e_0^2+(1-p)e_1^2\ge p(1-p)(e_0+e_1)^2\ge p(1-p)D^2$.
The law of $pX_0+(1-p)X_1$ achieves equality by coupling this interpolant to the two endpoints. This is the two-law displacement barycenter \citep{agueh2011}. Now draw $I$ independently with probabilities $\pi_j$. Coupling $X_I$ to $X_0$ and to $X_1$ shows that $W_2^2(M,Q_0)\le(1-p)D^2,\quad W_2^2(M,Q_1)\le pD^2$.
Averaging gives $J_d(M)\le 2J_*$. Distinct point masses already give equality. The remaining steps show that smooth Gaussian marginals can approach the same bound while normalized velocity excess vanishes.

\emph{Step 2. Identify the shared regression optimum and its flow.}
Take $0<s_0<s_1$, $Q_j=G_{s_j}=\mathcal N(0,s_j^2I_d)$ and $\sigma>0$. Fix these parameters and $p$ as $d$ increases. For independent standard Gaussian $Z$ and clean draw $S\mid j\sim Q_j$, write $Y_t=(1-t)S+t\sigma Z$. For $j=0,1$ define $q_j^2=(1-t)^2s_j^2+t^2\sigma^2,\quad a_j=\dot q_j/q_j,\quad p_j(y,t)=\mathcal N(y;0,q_j^2 I_d),\quad w_j=\pi_j p_j $.
Within label $j$ write $S=s_j E$, set $u=t\sigma/q_j$ and $v=(1-t)s_j/q_j$, and rotate the independent Gaussian pair to $A=uZ+vE$, $B=-vZ+uE$. Since $u^2+v^2=1$, the joint characteristic function factors into two standard Gaussian characteristic functions. Thus $Y_t=q_j A$ and $\sigma Z-S=a_j Y_t-(\sigma s_j/q_j)B $.
Conditioning on $Y_t$ removes the independent centered term, giving $u_j(y,t)=a_j y$. The sign corresponds to increasing $t$. Relative to the optimal label-aware fields, the common field $f$ has excess
\[
 \mathcal E_d(f)=\int_0^1\int_{\R^d}\sum_j w_j\|f(y,t)-u_j(y,t)\|^2\,\dd y\,\dd t .
\]
With $W=w_0+w_1$, the smooth version of the minimizer in Theorem~\ref{thm:riskexact} is $f_{\rm P}=(w_0a_0+w_1a_1)y/W$. Each $p_j$ satisfies $\partial_t p_j+\nabla\cdot(p_j u_j)=0$. The weighted sum gives $\partial_t W+\nabla\cdot(Wf_{\rm P})=0$, the marginal field construction of \citet{lipman2023}. To obtain the endpoint law, keep the initial direction and match the radial quantile of $G_\sigma$ to the mixture quantile at time $t$. Appendix~\ref{app:flowlean} proves the full vector pushforward and differentiates this quantile equation to recover $f_{\rm P}$, with the zero vector stationary. At time zero the law is $M$. This construction uses the smooth representative at every state.

\emph{Step 3. The mixture attains the limiting cost ratio.}
We give a finite-dimensional bound. Let $t=\sqrt d$, $m=\bar s=ps_0+(1-p)s_1$ and $v=ps_0^2+(1-p)s_1^2$. A shared Gaussian draw and Cauchy--Schwarz give $D^2=d(s_1-s_0)^2$ and $J_*=v-m^2$. The scaling identity in Eq.~\eqref{eq:barygap} expresses $J_d(M)$ as $J_*+W_2^2(M,G_m)/d$. For any coupling $X\sim M$, $Z\sim G_1$, put $U=\|X\|$ and $V=\|Z\|$. We have $\E U=m\E V\le mt$, $\E U^2=vt^2$ and $\E(V-t)^2\le 2$ since $(V/t-1)^2\le(V^2/t^2-1)^2$. Now $2mUV \le 2mtU+U^2/t+tm^2(V-t)^2 $.
Expanding $(U-mV)^2\le\|X-mZ\|^2$ and taking expectations gives $\E\|X-mZ\|^2\ge t^2(v-m^2)-t(v+2m^2)$. Every coupling with $G_m$ arises this way since $m>0$. Taking the infimum and applying Step~1 yields
\begin{equation}\label{eq:sharpquant}
 0\le 2J_*-J_d(M)\le (v+2m^2)/\sqrt d .
\end{equation}
Thus $J_d(M)/J_*\to2$. The bound needs only the indicated radial moments and a common scale family. It does not require a limiting optimal coupling.

\emph{Step 4. Normalized excess risk tends to zero.}
Condition on label $j$, write $k=1-j$, and sample $Y_t=q_j Z$ with $Z\sim G_1$. Set $z=\|Z\|/\sqrt d$ and $u=q_j^2/q_k^2$. The odds assigned to the other label are
\[
 O=\frac{\pi_k}{\pi_j}\exp\!\left\{\frac d2[\log u+(1-u)z^2]\right\}.
\]
With $\theta=O/(1+O)$ the normalized conditional excess is $q_j^2(a_k-a_j)^2\E[\theta^2 z^2]$. For each $t<1$, $u\ne1$, so $\log u+1-u<0$. For any $\epsilon>0$, continuity makes $\theta\le\epsilon$ for all sufficiently large $d$ throughout a fixed neighborhood $|z-1|<\Delta$. Outside it $z\le(1+1/\Delta)|z-1|$. Thus $\E[\theta^2 z^2]\le\epsilon^2+2(1+1/\Delta)^2/d $.
This expectation tends to zero and is at most $\E z^2=1$. The continuous prefactor vanishes at $t=1$. Dominated convergence in time, then averaging with probabilities $\pi_j$, gives the claim. To keep the normalizations explicit, the loss above is the excess over the label-specific regressors. The raw sampled loss per coordinate adds their irreducible conditional variance, averaged over time and labels. Thus only the excess vanishes. The endpoint ratio uses the infimum of the group scores after division by $d$. Because $d>0$, this equals the unnormalized infimum divided by $d$.
\end{proof}

\paragraph{Why stability allows the gap.} Use elapsed time $x=1-t$ and the two reference paths $C_{s_j}(x)Z$, where $C_v(x)=\sqrt{\sigma^2(1-x)^2+v^2x^2}$. Assume the absolute continuity and integrability conditions of Appendix~\ref{app:upper}, with a common one-sided state envelope and square-integrable amplification factor. Along each path the squared field discrepancy is the squared gain difference times $\|C_{s_j}(x)Z\|^2$. Its expectation is the corresponding label term of the excess risk. Apply Eq.~\eqref{eq:upper} and Cauchy--Schwarz to each label before averaging with weights $\pi_j$. This gives
\[
 0<J_*\le J_d(M)\le \frac{\mathcal E_d(f_{\rm P})}{d}
 \int_0^1\exp(2B(1,u))\,\dd u .
\]
Consequently every sequence of valid amplification integrals diverges. This calculation identifies the missing uniform control in the present trajectory comparison. The vanishing quantity is excess velocity risk divided by dimension, and the reference fields are label-aware. Deterministic flow-matching estimates must be read with their regularity assumptions \citep{benton2023}.

\subsection{A strict reversal within StateProduct}\label{app:adaptive}
\begin{proof}[Proof of Theorem~\ref{thm:adaptive}]
\emph{Time-only regression.}
For a shared scalar $a(t)$, integrating out the state gives
\[
 \frac{\mathcal E_d(a y)}{d}=\int_0^1\sum_j\pi_jq_j^2(a-a_j)^2\,\dd t .
\]
The unique continuous minimizer at each time is $a_{\rm T}=\sum_j\pi_j q_j^2a_j/\sum_j\pi_j q_j^2$. Write $\tilde q_b(t)^2=(1-t)^2b^2+t^2\sigma^2$ for a generic terminal scale $b>0$, using $\tilde q_b$ here with a scale subscript. Then $\sum_j\pi_j q_j^2=\tilde q_r^2$ and $a_{\rm T}=\dot \tilde q_r/\tilde q_r$, with $r^2=\sum_j\pi_js_j^2$. The ratio $y_t/\tilde q_r(t)$ is constant along trajectories. Hence $f_{\rm T}=a_{\rm T}y$ carries $G_\sigma$ to $G_r$. Taking $b=\bar s$ instead constructs a second time-only field with terminal law $G_{\bar s}$.

\emph{Adaptive regression.}
The scalar multiplier of $f_{\rm P}$ is $a_0+(a_1-a_0)w_1/W$. Its posterior odds satisfy
\[
 \log\frac{w_1}{w_0}=\log\frac{1-p}{p}+d\log\frac{q_0}{q_1}
  +\frac{\|y\|^2}{2}(q_0^{-2}-q_1^{-2}),\qquad
 a_1-a_0=-\frac{t(1-t)\sigma^2(s_1^2-s_0^2)}{q_0^2q_1^2}.
\]
Thus the multiplier varies strictly with squared radius at every interior time. Both densities are everywhere positive. No time-only multiplier agrees with this field almost everywhere, and the projection identity yields
\[
 \mathcal E_d(f_{\rm T})-\mathcal E_d(f_{\rm P})=
 \int_0^1\int W\|f_{\rm T}-f_{\rm P}\|^2\,\dd y\,\dd t>0.
\]
These are nested function classes with no additional sensitivity constraint. The argument uses the smooth adaptive optimum and makes no finite-width optimization assumption.

\emph{Endpoint ordering.}
For $H\in\mathcal P_2(\R^d)$ let $C(H)$ be the supremum of $\E\langle X,Z\rangle$ over couplings of $H$ and $G_1$. Expanding $\|X-Z\|^2$ and taking the infimum gives $2C(H)=\E\|X\|^2+d-W_2^2(H,G_1)$. Scaling the second coordinate by $b>0$ and reversing the scaling carries couplings in both directions. Hence $W_2^2(H,G_b)=\E\|X\|^2+db^2-2bC(H)$.
Taking a weighted average over $b=s_j$ gives
\begin{equation}
 J_d(H)=p(1-p)(s_1-s_0)^2+W_2^2(H,G_{\bar s})/d .
 \label{eq:barygap}
\end{equation}
The two laws $M$ and $G_r$ have second moment $dr^2$. Their expected radii differ by $(r-\bar s)\E\|Z\|>0$. For any coupling, the squared difference of expected radii is bounded by its cost, by Jensen's inequality and the reverse triangle inequality. Hence $W_2^2(M,G_r)>0$. Subtracting the scaling formulas at $b=r$ and $b=\bar s$ yields
\[
 J_d(M)-J_d(G_r)=\frac{\bar s}{r}\frac{W_2^2(M,G_r)}d>0 .
\]
In particular, $J_d(M)>J_d(G_r)=J_*+(r-\bar s)^2>J_d(G_{\bar s})=J_* $.
The last strict inequality uses $r>\bar s$ for distinct scales and nondegenerate weights. In particular, evaluating the scale identity at $G_{\bar s}$ gives the same value $p(1-p)(s_1-s_0)^2$ as the infimum over all output laws. The comparison therefore uses a single optimizer and a single normalization throughout. The common conditional variance in the two sampled losses cancels in their difference.
\end{proof}

\begin{table}[htbp]
\centering\small
\caption{Balanced mixture at $d=128$ (scales in Section~\ref{sec:main_geometry}). Per-coordinate excess field risk and exact-flow groupwise cost $J_d$. Symmetric averages the two component gains. The first two rows minimize cost and risk respectively among time-only gains (Appendix~\ref{app:adaptive}).}\label{tab:capmain}
\begin{tabular}{@{}lrrr@{}}\toprule
Shared field & Risk & Cost & Cost/$J_*$\\\midrule
Barycenter path & .13157 & .18028 & 1.000\\
Time-only optimum & .11506 & .20290 & 1.125\\
Symmetric & .38283 & .22730 & 1.261\\
Adaptive optimum & .00520 & .33930 & 1.882\\\bottomrule
\end{tabular}
\end{table}

\paragraph{From excess to sampled loss.} Conditional on the label, the covariance of $U=\sigma Z-S$ given the state is $\sigma^2s_j^2 I_d/q_j^2(t)$ by Gaussian regression. Substituting $z=t/(1-t)$ in the integral over time gives the per-coordinate loss common to all fields,
\[
 \sum_j\pi_j\int_0^\infty\frac{\sigma^2s_j^2}{s_j^2+\sigma^2 z^2}\,\dd z
 =\frac{\pi\sigma\bar s}{2}.
\]
At the settings of Table~\ref{tab:capmain} this adds approximately $.401$ to each entry in the risk column. Thus the reduction from time-only to adaptive is $95.5\%$ on excess risk and $21.3\%$ on sampled loss.

\paragraph{Four shared fields.} For Table~\ref{tab:capmain} use $p=1/2$, $s_j=\tau_j/\sqrt{1+\tau_j^2}$, $(\tau_0,\tau_1)=(.1,3)$ and $\sigma=.487$. The barycenter and time-only rows use $\dot \tilde q_b/\tilde q_b$ at $b=\bar s$ and $b=r$ respectively. Symmetric averages the two slopes pointwise, giving terminal scale $\sqrt{s_0s_1}$. The scalar risk integral above gives $.13156766$, $.11505777$ and $.38283016$ respectively. The endpoint costs are $.18027649$, $.20289866$ and $.22730116$. The projected field is the adaptive optimum at zero cap. Independently, with $Z\sim G_1$, the risk per coordinate of the latter can be integrated as
\[
 \int_0^1p(a_1-a_0)^2 q_0^2\,\E\left[
 \frac{\|Z\|^2}{d}\frac{w_1(q_0Z,t)}{W(q_0Z,t)}
 \right]\dd t .
\]
The squared norm is chi-squared. Absorbing its factor into the density shifts the degrees of freedom from $d$ to $d+2$. The calculation uses generalized Gauss--Laguerre quadrature on the resulting gamma variable and integrates over time separately. Its risk and endpoint costs are compared with the dimension sweep in Table~\ref{tab:full_cfm_01_30}. At $d=128$ its cost is $1.8821$ times $J_*$.

\paragraph{An independent endpoint calculation.} Let $F_d$ denote the $\chi_d$ CDF and $r(u)$ the quantile of the mixture of radii. Solve $[F_d(r/s_0)+F_d(r/s_1)]/2=u$ by 65 bisections on $[s_0 F_d^{-1}(u),s_1 F_d^{-1}(u)]$. Pair radii monotonically with a common uniform direction. This coupling attains the radial lower bound because Euclidean distance dominates absolute radius difference and equal directions attain equality. Thus
\[
 J_d(M_d)=\frac{1}{2d}\sum_{j=0}^1\int_0^1\left(r(u)-s_jF_d^{-1}(u)\right)^2\,\dd u .
\]
We apply 512 Gauss--Legendre nodes on $a\in[0,1]$ for each of $u=b,\,1/2-b,\,1/2+b,\,1-b$, with $b=a^3/4$. The substitutions concentrate nodes near the tails and the transition at $1/2$. This gives $.2375999,.2881092,.3200398,.3392955$ for $d=1,8,32,128$. This calculation uses only the endpoint laws and agrees with the ODE values of Table~\ref{tab:full_cfm_01_30} to their printed precision. It checks the example independently of the time solver.

\paragraph{Positive caps.} At $B=.1\sqrt d$ the optimal regression projection can also incur higher endpoint error on the constant-noise ICFM path. At $d=128$ the Projected and Symmetric risks are $.002596$ and $.04443$, respectively, with costs $.05513$ and $.05293$ against the smoothed target. At the same cap the CFM endpoint ordering favors Projected ($.1793$ versus $.1938$). Tables~\ref{tab:full_cfm_01_30} and~\ref{tab:full_icfm_01_30} show these orderings in all four dimensions. The positive-cap cases are numerical comparisons. Theorem~\ref{thm:separation} uses a common field throughout.

\subsection{Finite-step reversal for the pooled target}\label{app:budgetproof}
We compare two exact regression optima from Theorem~\ref{thm:adaptive}, keeping the population path, target, grid and numerical rule fixed. The target is $M=(G_{s_0}+G_{s_1})/2$ for fixed $0<s_0<s_1$ and $G_b=\mathcal N(0,b^2 I_d)$. The source is $G_\sigma$, with $\sigma>0$ fixed. The following proof uses the scale $b$ as subscript in $q_b(t)$ and $a_b(t)$, whereas $w_j$ still indexes a mixture component. Define $L(c)=\tfrac12\sum_{j=0}^1(c-s_j)^2=J_*+(c-\bar s)^2$ and $D_d(H)=W_2^2(H,M)/d$.

\begin{proof}[Proof of Theorem~\ref{thm:budget}]
\emph{Scalar Euler factors.} At time $t=k/N$ put $h=1/N$ and define $\rho_b(t)=1-ha_b(t),\quad a_b(t)=\frac{t\sigma^2-(1-t)b^2}{(1-t)^2b^2+t^2\sigma^2}$.
Since $1-ta_b(t)=(1-t)b^2/q_b^2(t)$ and $t\ge h$, all factors are positive for $N\ge2$. Both gains at time 1 equal one. For $N=1$ both predictors therefore yield $\delta_0$ and recover none of the target variance. Fix $N\ge2$ in the following dimension limit. For $0<t<1$ we have
\[
 \partial_{b^2}a_b(t)=-\frac{t(1-t)\sigma^2}{q_b^4(t)}<0,\qquad
 q_b''(t)=\frac{b^2\sigma^2}{q_b^3(t)}>0 .
\]
Thus $\rho_b(t)$ increases with $b$ in the interior. Convexity of $q_b$ gives
\begin{equation}
 q_b(t)\rho_b(t)=q_b(t)-h q_b'(t)\le q_b(t-h).
 \label{eq:convexstep}
\end{equation}
The product of the factors times $\sigma$ is $c_N(b)$, positive, strictly increasing in $b$ and at most $b$. In particular $T_{d,N}=G_{c_N(r)}$.

\emph{Adaptive recursion.} At a state $y$ define $R_d(y)=\|y\|/\sqrt d$ and let $\eta_d(y,t)$ be the broad component's posterior probability. With $u(t)=q_{s_0}^2(t)/q_{s_1}^2(t)$, the posterior odds and Euler update are
\begin{align}
 \frac1d\log\frac{\eta_d(y,t)}{1-\eta_d(y,t)}
 &=\frac12\left[\log u(t)+(1-u(t))\frac{R_d(y)^2}{q_{s_0}^2(t)}\right], \label{eq:gateodds}\\
 y^+&=\big[(1-\eta_d(y,t))\rho_{s_0}(t)+\eta_d(y,t)\rho_{s_1}(t)\big]y .\label{eq:adaptiveEuler}
\end{align}
These formulas evaluate the population regressor at any input, including points visited by the numerical solver. The posterior weights belong to the training path. They are not recomputed from the law of the numerical trajectory.

Let $Y_k^{(d)}$ be the adaptive iterate at time $t_k=k/N$, initialized by $Y_N^{(d)}=\sigma Z$. Define $v_N=\sigma$ and $v_{k-1}=\rho_{s_0}(t_k)v_k$. By Eq.~\eqref{eq:convexstep}, $v_k\le q_{s_0}(t_k)$, and $v_0=c_N(s_0)$. Since $R_d(Z)\to1$ in $L^2$, the first step yields $R_d(Y_{N-1}^{(d)})=(1-h)\sigma R_d(Z)\longrightarrow (1-h)\sigma=v_{N-1}<q_{s_0}(1-h)$.
Write the actual iterate as $Y_k^{(d)}=\alpha_{k,d}(z)Z$ where $z=R_d(Z)$. We claim $\alpha_{k,d}(z)\to v_k$ jointly as $d\to\infty$ and $z\to1$. The first step has a common multiplier. At an interior node, the inductive limit in Eq.~\eqref{eq:gateodds} is at most $(\log u+1-u)/2<0$ because $v_k\le q_{s_0}(t_k)$. Hence the broad posterior vanishes and Eq.~\eqref{eq:adaptiveEuler} gives the next limit. The product of broad multipliers bounds the final coefficient by $s_1$. This argument holds on any fixed strictly increasing deterministic elapsed-time grid with at least two steps, using the local step sizes throughout.

\emph{From the recursion to the cost.} Couple the last iterate with $cZ$, $c=c_N(s_0)$, using the same $Z$. For each $\epsilon>0$, the joint limit gives $|\alpha_{0,d}(z)-c|\le\epsilon$ for all sufficiently large $d$ and $|z-1|<\Delta$ for some fixed $\Delta>0$. The same tail bound as in Step~4 of the proof of Theorem~\ref{thm:separation} gives $d^{-1}W_2^2(A_{d,N},G_c)\le\epsilon^2+ \frac{2(c+s_1)^2}{d}(1+1/\Delta)^2 $.
This tends to zero after sending $\epsilon\downarrow0$. For either limiting scale $v>0$, the scaling identity with $m=(s_0+s_1)/2$ gives $D_d(G_v)=L(v)+(v/m)\{J_d(M)-2J_*\}\longrightarrow L(v)$
by Eq.~\eqref{eq:sharpquant}. The triangle inequality for $W_2/\sqrt d$ now gives the two limits. The strict gap follows from $L(c_N(s_0))-L(c_N(r))= (c_N(r)-c_N(s_0))(s_0+s_1-c_N(r)-c_N(s_0))>0$,
because $s_0<r<s_1$ and $c_N(b)\le b$. A positive limiting gap gives strict inequality for all sufficiently large $d$ at each such $N$.

\emph{Radial identity for later use.} For rotationally invariant laws with finite second moments, $W_2^2/d$ equals the squared Wasserstein distance of their normalized radii. The norm is contractive. Conversely, multiply monotonically coupled radii by $\sqrt d$ and a common independent uniform direction to attain this lower bound.

\emph{Fixed dimension.} Fix $d$ and the initial draw $\sigma Z$. The broad tangent bound gives $\|Y_i\|\le C_{s_1}(x_i)\|Z\|$ for the adaptive Euler path. Smoothness on a common compact ball gives a Lipschitz constant $K$ for the field. Uniform continuity of the exact trajectory derivative bounds the local residual by $\varepsilon h_i$ on a sufficiently fine grid. Hence $e_{i+1}\le(1+Kh_i)e_i+\varepsilon h_i$ and $e_N\le\varepsilon e^K$. Both terminal norms are bounded by $s_1\|Z\|$, so dominated convergence under the common draw gives $D_d(A_N)\to0$. The time-only scale converges to $r$, and the scaling identity gives convergence of its cost to $D_d(G_r)>0$. This reverses the fixed-grid ranking. Finally $c_N(s_0)\to s_0$, so taking dimension first gives $(s_1-s_0)^2/2$ and taking grid refinement first gives zero. The quantifiers here have different orders. For each fixed grid there is a dimension beyond which the time-only field wins. For each fixed positive dimension there is a refinement index beyond which the adaptive field wins. Both statements hold along power grids with any fixed $\gamma>0$ since their sums of squared step sizes tend to zero. Taking $\gamma=1$ and $N_j=j+2$ gives the uniform-grid claim for every $N\ge2$.
\end{proof}

\paragraph{Which conclusion depends on balance?} A fixed narrow weight $p\in(0,1)$ adds $d^{-1}\log((1-p)/p)$ to Eq.~\eqref{eq:gateodds}. The posterior still follows the narrow scale in the fixed-grid limit. Put $\bar s=ps_0+(1-p)s_1$ and $r^2=ps_0^2+(1-p)s_1^2$. The limiting cost $p(c-s_0)^2+(1-p)(c-s_1)^2$ favors the time-only scale $c_N(r)$ over $c_N(s_0)$ exactly when $2\bar s>c_N(s_0)+c_N(r)$ for $N\ge2$. Balance ensures this inequality. At the introductory scales, the limiting costs (posterior, time-only) for uniform Euler are $(.40663,.18222)$ at four calls and $(.36698,.19540)$ at 32. With $p=.95$ the corresponding pairs are $(.04302,.03450)$ and $(.03675,.04074)$. Thus the same collapse can give either ordering. Appendices~\ref{app:growing} and~\ref{app:critical} treat growing budgets under balance.

\paragraph{Independent quadrature at $d=128$.} For the balanced $d=128$ example, the one-step factor in Eq.~\eqref{eq:adaptiveEuler} is nonnegative and nondecreasing in radius because $\rho_{s_1}\ge\rho_{s_0}$ and the posterior of the broader component increases with radius. Consequently the radial update preserves order. Apply the recursion to input quantiles $\sigma F_d^{-1}(u)$, where $F_d$ is the $\chi_d$ CDF. Denote an output radius quantile by $R(u)$ and the mixture radius quantile by $r_M(u)$ as computed in Appendix~\ref{app:adaptive}. To verify the laws, take $U$ uniform on $(0,1)$ and $q_F(u)=\inf\{z:F(z)\ge u\}$. The CDF limits make the defining set nonempty and bounded below. Monotonicity and right continuity give $q_F(u)\le z\iff u\le F(z)$, hence $q_F(U)$ has CDF $F$. In particular $F_d^{-1}(U)$ has the Gaussian radius law. Applying the ordered Euler update to the scaled radius therefore gives the output radius law. A common uniform rank maximizes the cross moment. Indeed for nonnegative radii $X,Y$, Tonelli gives $\E[XY]=\int_{(0,\infty)^2}\Pr(X>s,Y>t)\,\dd s\,\dd t$. Each joint tail is at most the smaller marginal tail. Under nondecreasing maps of one rank, the two upper sets are nested, so equality holds at every pair of thresholds. Expanding the square and using the radial identity gives
\[
 D_d=\frac1d\int_0^1(R(u)-r_M(u))^2\,\dd u,\qquad
 J_d=\frac1{2d}\sum_{j=0}^1\int_0^1(R(u)-s_j F_d^{-1}(u))^2\,\dd u .
\]
The exact-flow row of \texttt{selection/euler.csv} sets $R=r_M$ or $R=rF_d^{-1}$. We split the quantile interval at quartiles and where the broad-component log odds at intermediate iterates attain $-18,-5,0,5,18$ when these roots lie within the numerical range. Cubic substitutions cluster nodes near both ends of each subinterval. Doubling Gauss--Legendre order from 64 to 128 on each transformed half changes every displayed cost by less than $10^{-6}$ in our calculation. This resolution check does not certify a quadrature error bound. The script \texttt{selection/euler.py} regenerates these values. Appendix~\ref{app:fitgrids} gives the quadrature for Table~\ref{tab:eulermain}.

\subsection{Euler with a power grid}\label{app:growing}
Throughout Appendices~\ref{app:growing}--\ref{app:critical} the target is the balanced mixture of Theorem~\ref{thm:budget} with $0<s_0<s_1$, $\sigma>0$ fixed. We use elapsed reverse time $x=1-t$. For a fixed exponent $\gamma\ge1$ define $x_k=(k/N)^\gamma,\quad h_k=x_{k+1}-x_k,\quad \delta=d^{-1/4},\quad \kappa=N\delta^{1/\gamma}$.
Thus $x_k/\delta=(k/\kappa)^\gamma$. The initial step has length $h_0=N^{-\gamma}$ and the largest step is at most $\gamma/N$. For $k\ge1$,
\begin{equation}
 \frac{\gamma}{k}\le\frac{h_k}{x_k}=(1+1/k)^\gamma-1\le C_\gamma/k .
 \label{eq:powerstep}
\end{equation}
These estimates follow from convexity and the mean value theorem. In this proof $c,C$ are positive constants that may change between occurrences and may depend on the fixed scales and exponent. Numerical laws on this grid are denoted $A^\gamma_{d,N}$ and $T^\gamma_{d,N}$.

\paragraph{Radial equations.}
Let $R_k=\|y_k\|/\sqrt d$, $Q_j(x)=q_{s_j}(1-x)$, $g_j=Q_j'/Q_j$. The adaptive Euler update is $R_{k+1}=R_k[1+h_k\{g_0(x_k)+\eta_k(g_1(x_k)-g_0(x_k))\}], \quad R_0=\sigma\|Z\|/\sqrt d$,
where $\eta_k$ is the posterior probability of the broad component at $(R_k,x_k)$. Positivity for $N\ge2$ follows as in Appendix~\ref{app:budgetproof} from $h_k\le1-x_k$ and $h_0<1$. The $Q_j$ are bounded above and away from zero. Differentiation yields
\[
 0<m\le Q_j''=\sigma^2s_j^2/Q_j^3\le C,\qquad |g_j|\le C,\qquad
 0\le g_1-g_0=\frac{\sigma^2(s_1^2-s_0^2)x(1-x)}{Q_0^2Q_1^2}\le Cx .
\]
Both numerical radii are bounded by $e^C R_0$, and $\E R_0^4=\sigma^4(1+2/d)$. For the time-only field the normalized radius is the scalar Euler approximation to $q_r(1-x)$ multiplied by $\|Z\|/\sqrt d$. The scalar equation has bounded smooth coefficients and global error $O(\max h_k)$ by summing the local $O(h_k^2)$ errors with amplification at most $e^C$. Hence as $d,N\to\infty$, its terminal radius converges to $r$ in $L^2$ and its cost to $L(r)$ by the radial identity in Appendix~\ref{app:budgetproof}. The same argument applies to a single component.

\paragraph{Posterior concentration.}
Put $u=Q_0^2/Q_1^2$. The log odds divided by $d$ equal $\ell(R,x)=\tfrac12[\log u+(1-u)R^2/Q_0^2]$.
The quantity $1-u=(s_1^2-s_0^2)x^2/Q_1^2$ lies between positive multiples of $x^2$. Integration gives $\log u+1-u\le-(1-u)^2/2$ at the narrow scale and $\log u+u^{-1}-1\ge(1-u)^2/2$ at the broad scale. For $|R-Q_j(x)|\le a x^2$, $a\le1$, the change of $\ell$ from its value at $Q_j$ is at most $Ca x^4$. Thus for small enough fixed $a>0$,
\begin{equation}
 |R-Q_j(x)|\le ax^2\ \Longrightarrow\ |\eta(R,x)-j|\le \exp(-cdx^4),\qquad j=0,1 .
 \label{eq:tubegate}
\end{equation}
Monotonicity extends the estimate for $j=0$ to all $0\le R\le Q_0(x)$.

\paragraph{Once a component has been selected.}
For $K\ge1$ and $J\in\{0,1\}$ use the relative error $E_i=|R_i/Q_J(x_i)-1|$. Put $c_0=(s_1^2-s_0^2)/(\sigma^2+s_1^2)$ and $0<\epsilon\le\min(1,c_0/24)$. When $E_i\le\epsilon x_i^2$, the squared radius ratio differs from one by at most $3\epsilon x_i^2\le(1-u)/8$. The odds bound then gives $|\eta_i-J|\le\exp(-qdx_i^4)$ with $q=c_0^2/16$. Allow a gain error bounded by $\varepsilon_d x_i$, taking $\varepsilon_d=0$ for the unperturbed field. Write $\tau=\varepsilon_d+H_*\exp(-qdx_K^4)$ where $g_1-g_0\le H_*x$. The error of the Euler multiplier relative to $1+h_i g_J$ is at most $\tau h_ix_i$ in absolute value.

The tangent ratio $Q_J(x_i)(1+h_i g_J)/Q_J(x_{i+1})$ lies in $[1-K_Jh_i^2,1]$ by the squared tangent identity. Since $R_i/Q_J(x_{i+1})\le D_J=2\max Q_J/\min Q_J$ in the band, subtracting one after normalization gives $E_{i+1}\le E_i+K_J h_i^2+D_J\tau x_ih_i$.
If $E_K\le\epsilon x_K^2$, $h_i\le\rho x_i$ for $i\ge K$ and $K_J\rho+D_J\tau\le2\epsilon$, induction preserves the band since $2x_i h_i\le x_{i+1}^2-x_i^2$. Summation gives
\begin{equation}
 E_k\le\epsilon x_k^2,\qquad E_N\le E_K+K_J\sum_i h_i^2+D_J\tau .
 \label{eq:powerprop}
\end{equation}
On a power grid one may take $\rho=(1+1/K)^\gamma-1$. For an inverse grid the relative step can stay bounded away from zero while $\sum_i h_i^2\to0$. This is why we use separate bounds for staying in the band and for terminal accuracy.

\paragraph{Exactly rescaled update.}
Before the last step use
\[
 \tau=\frac{x}{1-x},\quad v=\tau/\delta,\quad V=\frac{R}{1-x},\quad H=\frac{V/\sigma-1}{\delta^2},
 \qquad P_j=\sigma^2+s_j^2\delta^2v^2,\qquad (\omega_0,\omega_1)=(1-\eta,\eta).
\]
For consecutive nodes $x,x+h<1$ the Euler update obeys
\begin{equation}
 H^+=H+\Delta v\,F_\delta(v,H),\qquad F_\delta(v,H)=v(V/\sigma)\sum_j\omega_j s_j^2/P_j,\quad
 \Delta v=\frac{h}{\delta(1-x)(1-x-h)} .
 \label{eq:criticalstep}
\end{equation}
Indeed $Q_j=(1-x)\sqrt{P_j}$, so division of the radial update by $1-x-h$ gives
$V^+=V+(\tau^+-\tau)\tau V\sum_j\omega_js_j^2/P_j$. 

For the compact-set limit, put $u_*=(P_1-P_0)/P_1$. The log odds are
\begin{equation}
 \log\frac{\eta}{1-\eta}
 =\frac{\log(1-u_*)+u_*+u_*(V^2/P_0-1)}{2\delta^4}.
 \label{eq:rescaledodds}
\end{equation}
Both $u_*$ and $V^2/P_0-1$ are $\delta^2$ times functions continuous at $\delta=0$. The quotient $[\log(1-u_*)+u_*]/u_*^2$ extends continuously there with value $-1/2$. Thus the odds exponent extends continuously in the rescaled coordinates, including at $v=0$. Compactness makes this convergence uniform on bounded closed rectangles.

\begin{proof}[Proof of Theorem~\ref{thm:growing}]
\emph{Coarse grids, $\kappa\to0$.}
We prove a more general statement. On a deterministic grid with $N\ge2$, write $Y_i=\alpha_i(z)Z$ for the numerical vector, where $z=\|Z\|/\sqrt d$ and $R_i=z\alpha_i(z)$. Let $F_j=1+h_i g_j(x_i)$ at step $i$. The coefficient starts at $\sigma$ and is multiplied by $F_0+(F_1-F_0)\eta_i$. The broad tangent gives $\alpha_i\le Q_1(x_i)$. The narrow product gives a lower bound. For a single scale $b$ write $c_{\mathcal G}(b)$ for the final Euler coefficient. The tangent deficit estimate in Appendix~\ref{app:proofpath} implies $0\le b-c_{\mathcal G}(b)\le bK_b\sum_i h_i^2\le bK_b\max_i h_i $.
Indeed the product of normalized tangent ratios is $c_{\mathcal G}(b)/b$ and its deficit is at most the sum of their deficits.

\emph{A bound after any selected node.}
Let $y=x_j>0$, and suppose $\alpha_j\le Q_0(y)$. Write $c=(s_1^2-s_0^2)/(\sigma^2+s_1^2)$ and fix $0<\epsilon\le\min(1,c/120)$. On $|z-1|<\epsilon y^2$, if $dy^4$ is sufficiently large, then $\alpha_i\le Q_0(x_i)(1+\epsilon x_i^2)\quad(j\le i\le N)$.
To see this, assume the bound at $x=x_i$. Then $R_i^2/Q_0^2\le(1+\epsilon x^2)^4\le1+15\epsilon x^2\le1+(1-u)/8$ since $1-u\ge cx^2$. Using $\log u+1-u\le-(1-u)^2/2$ gives $\eta_i\le E=\exp(-c^2dy^4/16)$. The narrow tangent bound and $F_1-F_0\le Cxh_i$ give $\alpha_{i+1}\le Q_0(x_{i+1})(1+\epsilon x^2)+C'xh_iE $.
For $C'E\le\epsilon\min Q_0$, the last term is absorbed by the increase of $\epsilon x^2$. This closes the induction and includes $j=N$.

For $j=1$ both gains coincide at the preceding node, so the starting bound holds. On the power grid, $dy^4=\kappa^{-4\gamma}\to\infty$. More generally, if $dy^4\to\infty$ at the first node and $\sum_i h_i^2\to0$, then $c_{\mathcal G}(s_0)\le\alpha_N\le s_0(1+\epsilon)$ on this event. Couple with $s_0 Z$ as in Appendix~\ref{app:budgetproof}. Outside the event the normalized squared error contributes at most $2(s_0+s_1)^2(1+1/(\epsilon y^2))^2/d\le 8(s_0+s_1)^2/(\epsilon^2dy^4)$.
Sending $d\to\infty$ and then $\epsilon\downarrow0$ gives the cost $L(s_0)$. The same scalar product bound at $r$ and the scaling identity give the time-only limit $L(r)$ for any vanishing maximum step.

\emph{Fine grids, $\kappa\to\infty$.}
Use $z_i=H_i-\alpha v_i^2$ with $\alpha=(s_0^2+s_1^2)/(4\sigma^2)$ and $\beta=(s_1^2-s_0^2)/(2\sigma^2)$. Given $M>1$, let $K$ be the first index with $x_K\ge M\delta$. Since $x_i/\delta=(i/\kappa)^\gamma$, uniform continuity of the power function on compact intervals gives $x_K/\delta\to M$ and $\max_{i<K}\Delta v_i\to0$. Write $B=2(M+1)$, so $v_i\le B$ up to $K$ eventually. At each step put $w=\Delta v_i$. By Eq.~\eqref{eq:criticalstep}, the centered increment divided by $w$ is $F_\delta(v,z+\alpha v^2)-\alpha(2v+w)\ \longrightarrow\ f(v,z)=\beta v\tanh(\beta v^2z)$.
This follows from Eq.~\eqref{eq:rescaledodds} as detailed below for the critical case. Convergence is uniform on each compact rectangle as $\delta,w\to0$.

Fix any limiting initial value $y\ne0$. For all initial values sufficiently close to $y$, put $j=\operatorname{sign}(y)$ and $u=jz_0\in[t,3t]$ with $t=|y|/2$. The limiting drift is odd in $z$. For $r\ge u/2$, it satisfies $0\le f(v,r)\le\beta v,\quad \beta v-f(v,r)\le\beta+2/u $.
Indeed for $v\le1$ use the upper bound, and for $v\ge1$ use $1-\tanh h=2/(e^{2h}+1)$ with $e^{2h}\ge1+2h$. Choose the uniform drift error below $\zeta=\min(1,t/(2B))$ and take $w\le1$. Induction up to $K$ gives $jz_i\ge u-\zeta v_i\ge u/2,\quad |jz_i-u-\beta v_i^2/2|\le(2\beta+2/u+2)v_i $.
For the second inequality subtract $\beta v_i w+\beta w^2/2$ from the signed increment and use the preceding bounds. The estimates hold through any first exit from the rectangle $|z|\le3t+\beta B^2/2+(2\beta+2/t+2)B+1$, hence exclude that exit.

Take $J=(1+j)/2$. At $K$ we have $z_K/v_K^2=j\beta/2+O_t(1/M)$ and $s_J^2/\sigma^2=2\alpha+j\beta$. Squaring the rescaled radius gives $\frac{R_K^2-Q_J(x_K)^2}{\sigma^2 x_K^2} =2z_K/v_K^2+2\alpha-s_J^2/\sigma^2+\delta^2 H_K^2/v_K^2$.
The last term vanishes for fixed $M$. Taking $M$ large and then $d$ large gives $E_K\le\epsilon x_K^2$. Since $dx_K^4\ge M^4$ and $K\to\infty$, Eq.~\eqref{eq:powerprop} gives convergence of the terminal radius to $s_J$ locally away from $y=0$. The coefficient of $Z$ has the same limit because $\|Z\|/\sqrt d=1+\delta^2z_0$.

\emph{Transfer to cost.} The initial fluctuation $\|Z\|-\sqrt d$ converges in law to $\mathcal N(0,1/2)$ (Appendix~\ref{app:formalgrid}). More generally, suppose the bounded coefficient selects $s_1$ above a threshold $z_*$ and $s_0$ below it, locally away from $z_*$. Outside a small interval about $z_*$ and on a fixed compact interval, a finite cover gives uniform convergence. The limiting Gaussian assigns arbitrarily small mass to the omitted sets as the compact interval grows and the excluded interval shrinks. Thus the coefficient error tends to zero in mean square. Multiplication by $\|Z\|/\sqrt d$ preserves the conclusion since this factor tends to one in mean square and the coefficients are bounded. The target radius likewise converges in mean square under its label coupling to the balanced two-point law. Projecting by the norm and lifting with a common independent direction gives equality of radial and vector costs after normalization. Here $z_*=0$, so symmetry gives the same limiting masses and hence zero cost.

Finally, $L(r)>0$ since $s_1>s_0$, and $(s_1-s_0)^2/2-L(r)=(r-s_0)(s_1-r)>0$. In either extreme regime, choose a number strictly between the two limiting costs. Eventually the realized costs lie on opposite sides of this number. Thus the time-only solver wins for $\kappa\to0$ and the adaptive solver wins for $\kappa\to\infty$.

\end{proof}

\subsection{A limiting law at the critical ratio}\label{app:critical}
Let $\kappa\to\lambda\in(0,\infty)$ and retain all assumptions and notation of Appendix~\ref{app:growing}. The critical quantity is the limiting probability of reaching the broad component. This probability is determined during the first few rescaled steps, even though the remaining steps are needed to reach the correct terminal radii. Set
\[
 \alpha=\frac{s_0^2+s_1^2}{4\sigma^2},\qquad
 \beta=\frac{s_1^2-s_0^2}{2\sigma^2},\qquad
 v_k=(k/\lambda)^\gamma,\qquad w_k=v_{k+1}-v_k.
\]
Write $F_k(z)=z+\beta v_k w_k\tanh(\beta v_k^2z)-\alpha w_k^2$ and $\Psi_K=F_{K-1}\circ\cdots\circ F_0$. The initial scalar in this recursion encodes the fluctuation of the Gaussian radius. Its variance is $1/2$.

\begin{proof}[Proof of Theorem~\ref{thm:critical}]
\emph{Finite prefixes.} At node $k$, the finite-dimensional coordinate $v=x_k/[(1-x_k)\delta]$ converges to $v_k$ for fixed $k$. Center the coordinate $H$ from Eq.~\eqref{eq:criticalstep} by setting $z=H-\alpha v^2$. Initially $z=\|Z\|-\sqrt d$ converges in law to $Z_0\sim\mathcal N(0,1/2)$. First take any deterministic sequence of initial fluctuations tending to $y$.

On compact $(v,z)$ sets the quantities in Eq.~\eqref{eq:rescaledodds} expand as $u_*=2\beta\delta^2v^2+O(\delta^4),\quad V^2/P_0-1=\delta^2(2z+\beta v^2)+O(\delta^4)$.
The quadratic term in $\log(1-u_*)+u_*$ cancels the term in $\beta^2v^4$ in the numerator. Thus the log odds equal $2\beta v^2z+O(\delta^2)$, so $2\eta-1\to\tanh(\beta v^2z)$ uniformly on compact sets. The increment of $H$ in Eq.~\eqref{eq:criticalstep} converges at fixed $k$ and convergent $z$ to $v_kw_k[2\alpha+\beta\tanh(\beta v_k^2z)]$. Subtracting $\alpha(2v_kw_k+w_k^2)$ gives exactly $F_k(z)-z$. Induction gives convergence of every fixed prefix to the recursion started at $y$.

\emph{Construction of the separating threshold.}
Each $F_k$ maps $\R$ onto $\R$ and $F'_k\ge1$. Once $Z_k\le0$, all subsequent values decrease. For all sufficiently large $k$, define
\begin{equation}
 b_k=\frac{1}{\beta v_k^2}\operatorname{arctanh}\!\left(\frac{\alpha w_k}{\beta v_k}\right).
 \label{eq:criticalband}
\end{equation}
Here $w_k/v_k=(1+1/k)^\gamma-1$ decreases to zero, so $b_k$ is positive and decreases to zero. For $Z_k\ge b_k$, we have $Z_{k+1}\ge Z_k>b_{k+1}$. Moreover $F_k(0)<0$ and $F_k(b_k)=b_k$. Consequently the closed intervals $I_k=\Psi_k^{-1}([0,b_k])$
are nonempty and nested from this point on. Since each inverse is 1-Lipschitz, $|I_k|\le b_k$. Their intersection consists of one point $z_*(\lambda,\gamma)$. This point is positive, since $F_0(z)=z-\alpha w_0^2$ and $z= \alpha w_0^2$ eventually maps to a negative value. Any starting value strictly below $z_*$ eventually yields a negative iterate, and one strictly above $z_*$ eventually exceeds $b_k$. The exceptional point has zero Gaussian probability.

\emph{From the recursion to a component.}
Fix $y\ne z_*$, start the limiting recursion at $y$ and put $J=\mathbf1\{y>z_*\}$. The hyperbolic tangent in the recursion tends to $2J-1$, since the iterates eventually stay bounded away from zero on the selected side. Divide successive increments by the growth of the squared rescaled time. For $k\ge1$,
\[
 \frac{Z_{k+1}-Z_k}{v_{k+1}^2-v_k^2}
 =\frac{\beta\tanh(\beta v_k^2Z_k)-\alpha w_k/v_k}{2+w_k/v_k}
 \longrightarrow (2J-1)\beta/2 .
\]
Since $v_k^2$ increases without bound, summation between any fixed index and $K$ yields $Z_K/v_K^2\to(2J-1)\beta/2$. For each fixed $K\ge1$ first take $d\to\infty$. Expanding $Q_J(x_K)=(1-x_K)\sqrt{P_J}$ and using $s_J^2/(2\sigma^2)=\alpha+(2J-1)\beta/2$ gives
\[
 \frac{R_K-Q_J(x_K)}{x_K^2}\ \longrightarrow\
 \sigma\left(\frac{Z_K}{v_K^2}-(2J-1)\frac{\beta}{2}\right)
\]
for every such convergent sequence of initial fluctuations. The right side tends to zero as $K\to\infty$.

\emph{Endpoint cost.}
In Eq.~\eqref{eq:powerprop}, $dx_K^4\to(K/\lambda)^{4\gamma}$. For any sufficiently small $\epsilon$, choose $K$ large enough for the relative step and leakage terms to satisfy the induction bound with strict slack. The preceding radius limit ensures $E_K\le\epsilon x_K^2$ for large $d$ after increasing $K$ if necessary. Thus $E_N\le\epsilon$ and the coefficient converges locally away from $z_*$. The cost transfer above applies with limiting broad mass $P_\gamma(\lambda)=\Pr(Z_0>z_*)=\tfrac12\operatorname{erfc}(z_*)\in(0,1/2)$.
The target has limiting broad mass $1/2$. Any coupling of the two limiting laws must move at least $1/2-P_\gamma(\lambda)$ between the scales. Matching all common mass attains the bound, giving $(1/2-P_\gamma(\lambda))(s_1-s_0)^2$.

\emph{Continuity and existence of a crossing.}
On any compact interval of positive $\lambda$, the construction of $I_k$ starts at a common index and $b_k\to0$ uniformly. Its endpoints are continuous in $\lambda$ by continuity and strict monotonicity of each map with inverse Lipschitz constant at most one. Their common limit $z_*$ is continuous. The first iteration subtracts $\alpha\lambda^{-2\gamma}$, so $z_*\ge\alpha\lambda^{-2\gamma}$ and the cost tends to $(s_1-s_0)^2/2$ as $\lambda\downarrow0$. For $\lambda\to\infty$ start at any $y>0$ and take $K=\lceil\lambda\rceil$. Up to that node $v_K\le2^\gamma$ and $\max w_i\to0$. The total downward drift while positive is bounded by $\alpha v_K\max w_i$, hence the orbit stays above $y/2$. From $K$ onward $v_i\ge1$ and $\alpha w_i/(\beta v_i)<\tanh(\beta y/2)$ eventually, uniformly in $i\ge K$. The orbit therefore stays above $y/2$. This gives $z_*\to0$ and zero limiting cost. Since $L(r)$ is strictly intermediate, continuity gives a crossing. Appendix~\ref{app:crossing} proves uniqueness for the uniform example. To pass from the normalized orbit to divergence, on the positive branch its ratio to the squared node eventually exceeds $\beta/4$. The squared nodes tend to infinity. Applying the same argument to the negative of the orbit gives divergence to $-\infty$ on the other branch. Neither argument assigns the threshold itself to a branch.
\end{proof}

\paragraph{Computing the limit.}
Starting with $[0,b_K]$, invert the $K$ monotone scalar maps in reverse order. In exact arithmetic, applying the survival function of $\mathcal N(0,1/2)$ to the endpoints in reverse order brackets $P_\gamma(\lambda)$ with width at most $b_K/\sqrt{\pi}$. The scripts use floating-point root finding, so their output is a resolution check rather than a certified enclosure. For the scales of Table~\ref{tab:eulermain}, $L(r)=.202899$. Adaptation has smaller limiting cost exactly when $P_\gamma(\lambda)>1/2-L(r)/(s_1-s_0)^2\simeq .21863$. At $\gamma=1$, the computed costs are $.20329$ and $.19377$ at $\lambda=1.9$ and $2$. Solving for equality numerically gives $\lambda\simeq1.904$. This value describes the asymptotic comparison for these scales. At $d=128$, for example, eight uniform steps still favor the time-only field even though $8/128^{1/4}>1.904$.

\subsection{Numerical checks of budget, risk and metric}\label{app:popchecks}
All calculations here use the same balanced mixture as Table~\ref{tab:eulermain}. Unless we vary a parameter explicitly, $s_0=.1/\sqrt{1.01}$, $s_1=3/\sqrt{10}$, $\sigma=.487$ and $d=128$. These are population calculations with known fields.

\paragraph{What fraction of the training error is removable?}
For $U=\sigma Z-S$ and $Y_t=(1-t)S+t\sigma Z$, let $\mathcal R(f)=\E\|U-f(Y_t,t)\|^2/d$ under uniform time. Conditional Gaussian regression gives
\[
 \operatorname{Var}(U_i\mid Y_t,t,I=j)=
 \frac{\sigma^2s_j^2}{(1-t)^2s_j^2+t^2\sigma^2},\qquad
 \mathcal R(f)=\underbrace{\pi\sigma\bar s/2}_{B_0}+\mathcal E_d(f)/d .
\]
To see both identities, fix a label, write $a=s_j$, $x=1-t$ and set $C^2=\sigma^2(1-x)^2+a^2x^2$. Rotate the two independent standard Gaussian inputs $(Z,S/a)$ by the orthogonal matrix with rows $(u,v)$ and $(-v,u)$, where $(u,v)=(\sigma(1-x),ax)/C$. The outputs $A,B$ are independent standard Gaussians. Then $Y_t=CA$ and $-U=g_a(x)Y_t+(\sigma a/C)B$ in elapsed time. Conditioning on $A$ removes the mixed term in the squared loss for any measurable vector predictor with finite second moments. Reversing both velocity signs preserves that loss. A primitive of $\sigma^2a^2/C^2$ is $\sigma a\arctan[(ax-\sigma(1-x))/(ax+\sigma(1-x))]$. The denominator is positive even at the endpoints. Its arctangent changes from $-\pi/4$ to $\pi/4$. Integrating over uniform time and averaging over labels gives $B_0$. The excess in Table~\ref{tab:capmain} is measured above the risk $B_0=.400920$ of the label-aware optimal field. Passing from the time-only to the adaptive optimum reduces this excess from $.115058$ to $.005200$ ($95.48\%$). The full sampled-target MSE falls from $.515978$ to $.406120$ ($21.29\%$). The native restoration field probe uses a different protocol (Appendix~\ref{app:native}).

\begin{table}[!htbp]
\centering\small
\caption{Pooled $D_d$ at $d=128$ for adaptive (A) and time-only (T) gains. Euler-Q uses quadratic spacing.}\label{tab:solvers}
\begin{tabular}{@{}lrrrr@{}}\toprule
&\multicolumn{2}{c}{4 calls}&\multicolumn{2}{c}{8 calls}\\
\cmidrule(lr){2-3}\cmidrule(l){4-5}
Method & A & T & A & T\\\midrule
Euler & .34350 & \textbf{.16275} & .16617 & \textbf{.15931}\\
Euler-Q & .27163 & \textbf{.16806} & \textbf{.12141} & .15866\\
Heun & .32063 & \textbf{.16167} & .19700 & \textbf{.17191}\\
Midpoint & .25852 & \textbf{.17303} & \textbf{.01327} & .17513\\
RK4 & .35988 & \textbf{.18787} & \textbf{.13932} & .17419\\\bottomrule
\end{tabular}
\end{table}
\paragraph{Holding field evaluations fixed.}
For each uniform-grid budget we use equal reverse steps, one call per Euler step, two for explicit midpoint or Heun (explicit trapezoid), and four for classical RK4. No intermediate stages are reused across steps. On each of $2^{19}$ equally spaced midpoint probabilities we propagate the Gaussian radius along a fixed direction. Intermediate signed values are allowed. We sort the absolute final values and match them to the mixture radial quantiles computed by bisection. This permits nonmonotone output maps. Changing from $2^{17}$ to $2^{19}$ points changes the uniform-grid costs in Table~\ref{tab:solvers} and the 16-call panel below by less than $2\times10^{-6}$. At 16 calls all four schemes favor adaptation. These checks measure numerical sensitivity, without certifying integration error.

\begin{table}[ht]
\centering\small
\caption{Population sensitivity. Left, pooled $D_d$ after 16 calls. Right, normalized radius mass above $(s_0+s_1)/2$ under adaptive Euler at several fixed ratios $\kappa=N/d^{1/4}$. The right panel reports a probability, independent of the cost units on the left.}\label{tab:shellmass}
\begin{tabular}{@{}lrr@{}}\toprule
Method & Adaptive & Time-only\\\midrule
Euler & .07217 & .16444\\
Heun & .03447 & .17481\\
Midpoint & .00681 & .17549\\
RK4 & .00041 & .17552\\\bottomrule
\end{tabular}\qquad
\begin{tabular}{@{}lrrrr@{}}\toprule
$d$ & $\kappa=1$ & $2$ & $4$ & $8$\\\midrule
$2^{8}$ & .01943 & .21383 & .35849 & .43129\\
$2^{16}$ & .03154 & .21438 & .35799 & .43083\\
$2^{24}$ & .04177 & .22642 & .36381 & .43348\\
$2^{32}$ & .04513 & .23004 & .36556 & .43428\\\bottomrule
\end{tabular}
\end{table}

\paragraph{Dimension, scales and the finite-dimensional transition.}
Using $2^{15}$ radial quantiles, the adaptive to time-only cost ratio at four Euler calls is $.84,.96,1.48,2.11,2.34,2.29$ at $d=2,8,32,128,512,2048$. At $d=128$ changing $s_0$ alone to $.2,.4,.6,.8$ gives ratios $2.21,2.27,1.91,1.28$. To study intermediate budgets, we invert the increasing radial recursion by bisection at the midpoint of the scales and evaluate the corresponding source chi-square tail. Monotonicity follows from positivity and the increasing posterior in Eq.~\eqref{eq:adaptiveEuler}. At a fixed ratio, the measured broad-side probability can remain well below the limiting target value $1/2$ (Table~\ref{tab:shellmass}). We compare these finite probabilities with the limiting formula in Appendix~\ref{app:powerdata}.

\paragraph{Population sliced distance.}
For rotationally invariant laws each unit projection has the same law. For $d>1$ and unnormalized radius $r_y$, the absolute projection equals $r_y\sqrt{B}$ in law with independent $B\sim\operatorname{Beta}(1/2,(d-1)/2)$. By symmetry, matching absolute quantiles with a common random sign is optimal in one dimension. The target absolute CDF is $\Phi(z/s_0)+\Phi(z/s_1)-1$ for $z\ge0$. We use deterministic midpoint quantiles for this target and the time-only Gaussian. For the adaptive field, we use four scrambled Sobol grids (seeds 0--3) of $2^{19}$ points for radius and projection, then average the four costs. The largest change in the reported means from $2^{17}$ points is below $10^{-5}$. The projection already yields a scalar cost, so we do not divide again by $d$.

\begin{table}[ht]
\centering\small
\caption{Population SWD$^2$ for the two regressors. Exact denotes continuous integration. The columns use uniform Euler except for the final column.}\label{tab:popproject}
\begin{tabular}{@{}lrrrrrrr@{}}\toprule
Calls & 1 & 2 & 4 & 8 & 16 & 32 & Exact\\\midrule
Adaptive & .45495 & .43030 & .29044 & .08854 & .02267 & .00567 & .00000\\
Time-only & .45495 & .14678 & .06962 & .04855 & .04399 & .04360 & .04466\\\bottomrule
\end{tabular}
\end{table}
The two metrics agree on the ranking at all displayed budgets. This comparison changes the metric while retaining the Gaussian law and fields. The learned experiment in Figure~\ref{fig:comparison}c also changes the data, fitted classes and finite-sample estimator.

\subsection{Testing the critical law and varying the grid}\label{app:powerdata}
\paragraph{Two independent computations.}
For each grid exponent we evaluate the finite-dimensional Euler recursion and the limiting threshold separately. In the finite calculation we invert the increasing radius map at $(s_0+s_1)/2$ and use the source chi-square tail. This is a proxy for broad mass at finite dimension, with a rigorous limit because the limiting radius has no atom at the midpoint. The second calculation inverts the scalar maps of Eq.~\eqref{eq:criticalmain}. We use $K=80$ for the latter, with changes below $10^{-9}$ at $K=40$ in Table~\ref{tab:critsweep}. The columns compare probabilities at the same $\kappa$ within each grid. At the same dimension, matching $\kappa$ across different exponents generally means different step counts.

\begin{table}[ht]
\centering\small
\caption{Broad-side probability under power-grid Euler and its predicted limit. The final column uses Theorem~\ref{thm:critical} to compute the adaptive cost in the limit. The time-only limit is $.20290$ throughout. Numerical entries use the scales in Section~\ref{sec:main_geometry}.}\label{tab:critsweep}
\begin{tabular}{@{}lrrrrrr@{}}\toprule
Exponent & $\kappa$ & $d=2^{16}$ & $d=2^{24}$ & $d=2^{32}$ & $P_\gamma(\kappa)$ & Limiting $D_d$\\\midrule
1 & 1 & .03154 & .04177 & .04513 & .04632 & .32715\\
1 & 2 & .21438 & .22642 & .23004 & .23129 & .19377\\
1 & 4 & .35799 & .36381 & .36556 & .36616 & .09651\\
1 & 8 & .43083 & .43348 & .43428 & .43456 & .04719\\\midrule
2 & 1 & .00000 & .00000 & .00000 & .00000 & .36055\\
2 & 2 & .08739 & .10055 & .10567 & .10752 & .28302\\
2 & 4 & .29186 & .30002 & .30280 & .30379 & .14149\\
2 & 8 & .40315 & .40650 & .40764 & .40804 & .06631\\\bottomrule
\end{tabular}
\end{table}
The values printed as $.00000$ are positive and below $10^{-5}$. At fixed $\gamma$ with finite $\kappa$, the limiting adaptive cost is positive. It can nevertheless be smaller than the time-only cost. In particular, perfect recovery of the mixture weights is unnecessary for a strict ranking reversal.

\paragraph{Equal evaluation budgets.}
Table~\ref{tab:gridsweep} instead changes the spacing at fixed dimension and step count. For each probability $u=(i+1/2)/M$, $0\le i<M$, propagate the source radius $\sigma F_d^{-1}(u)$ with the appropriate $h_k$, and compare to the mixture radius at the same quantile. Monotonicity follows as for uniform Euler. The fine calculation uses $M=2^{17}$. The largest absolute change from $2^{15}$ nodes over all pooled costs in the sweep was below $1.2\times10^{-5}$. The square-root grid is included as a numerical control with fewer early evaluations. Theorems~\ref{thm:growing} and~\ref{thm:critical} assume $\gamma\ge1$.
\begin{table}[ht]
\centering\small
\caption{Same fields and step count, different Euler grids. Entries give pooled $W_2^2/d$ for the adaptive (A) and time-only (T) fields. Bold identifies the better field within each grid.}\label{tab:gridsweep}
\begin{tabular}{@{}rrrrrrrr@{}}\toprule
& &\multicolumn{2}{c}{$\gamma=1/2$}&\multicolumn{2}{c}{$\gamma=1$}&\multicolumn{2}{c}{$\gamma=2$}\\
\cmidrule(lr){3-4}\cmidrule(lr){5-6}\cmidrule(l){7-8}
$d$ & $N$ & A & T & A & T & A & T\\\midrule
128 & 4 & .38629 & \textbf{.19090} & .34350 & \textbf{.16275} & .27163 & \textbf{.16806}\\
128 & 8 & .37109 & \textbf{.16117} & .16617 & \textbf{.15931} & \textbf{.12141} & .15866\\
128 & 16 & .30396 & \textbf{.15944} & \textbf{.07217} & .16444 & \textbf{.04973} & .16294\\
128 & 32 & .17925 & \textbf{.16418} & \textbf{.03181} & .16916 & \textbf{.02120} & .16806\\
4096 & 16 & .36756 & \textbf{.17843} & .21694 & \textbf{.18500} & \textbf{.10945} & .18315\\
65536 & 16 & .36806 & \textbf{.18162} & .34920 & \textbf{.18845} & \textbf{.16085} & .18655\\\bottomrule
\end{tabular}
\end{table}

At $d=128$ and four calls the simpler regressor wins for all five tested exponents $.5,1,1.5,2,3$. With uniform Euler it also wins when $\sigma$ alone is changed to $.1,.25,.5,.75,1,1.5,2,3$. These finite comparisons leave the optimal grid for any one budget open.

\subsection{Optimal order over deterministic Euler grids}\label{app:log}
Fix $0<s_0<s_1$ and $\sigma>0$ independently of dimension, balanced weights, independent Gaussian source and the smooth population field of Theorem~\ref{thm:budget}. Write $\mathcal G=(0=x_0<\cdots<x_N=1)$ and use the ordinary Euler increment $h_i f$ in elapsed time, with the sign of the original velocity reversed. The grid is common to all draws and may depend on $d$. Reusing $Q_j,g_j,R_i,\delta=d^{-1/4}$ from Appendix~\ref{app:growing}, all pointwise radial equations and posterior bounds there apply to these grids. For $N=1$ the multiplier is zero. Otherwise it is positive. The estimate $R_i\le e^C R_0$ is uniform in the grid.

\begin{proof}[Proof of Theorem~\ref{thm:log}]
\emph{Necessity.} Since $g_0\le g_1$, every adaptive multiplier is bounded above by $1+h_i g_1(x_i)$. Convexity gives $Q_1(x_i)+h_i Q_1'(x_i)\le Q_1(x_{i+1})$. Hence $R_i\le (R_0/\sigma)Q_1(x_i),\quad R_0/\sigma=1+O_{\mathbb P}(\delta^2)$.
Choose adjacent nodes $x<y$ maximizing $(y+\delta)/(x+\delta)$. The product of all $N$ ratios equals $1+1/\delta$, so the largest ratio tends to infinity when $N=o(\log d)$. In particular $x/y\to0$ and $\delta/y\to0$. Bound this single step with the tangent to the broad scale.
\[
 R(y)\le\frac{R_0}{\sigma}\left[Q_1(x)+(y-x)Q_1'(x)\right]
 =\frac{R_0}{\sigma}\frac{\sigma^2(1-x)(1-y)+s_1^2xy}{Q_1(x)}
 \le\frac{R_0}{\sigma}\big[\sigma(1-y)+Cxy\big].
\]
The tangent divided by $R_0/\sigma$ in this display is a deterministic bound for the coefficient $\alpha$ of $Z$, also valid at $Z=0$ by its recursion. Since $Q_0(y)-\sigma(1-y)=s_0^2y^2/[Q_0(y)+\sigma(1-y)]\ge c y^2$ and $x/y\to0$, we have $\alpha(y)\le Q_0(y)$ for all sufficiently large $d$. Explicitly, putting $m_1=\min(\sigma^2,s_1^2)/2$, the squared tangent is at most $Q_0(y)^2$ whenever $s_1^2(2\sigma^2+s_1^2)x\le m_1s_0^2 y $.
This follows by expanding the numerator squared, bounding $(1-x)(1-y)$ and $xy$ by one in the cross and last terms, and using $Q_1(x)^2\ge m_1$.

Since $dy^4\to\infty$, the bound after a selected node in Appendix~\ref{app:growing} gives $\alpha_N\le s_0(1+\epsilon)$ on $|z-1|<\epsilon y^2$. No refinement assumption is required. Let $P_d$ be the law of $\min(\alpha_N,s_0)Z$. The same coupling and tail estimate give $W_2^2(P_d,A)/d\to0$. The finite-dimensional radius bound proved in Appendix~\ref{app:fulladapt} applies to any output with norm bounded by $s_0\|Z\|$, giving $D_d(P_d)\ge(s_1-s_0)^2/2-6s_1^2/\sqrt d $.
The triangle inequality transfers the lower limit to $A$. A single step gives zero output and satisfies the same norm bound. For sequences that include such steps, one can substitute two uniform steps at those dimensions for the preceding argument and use the direct bound at the replaced indices. The budget increases by at most one. The proof applies along any subsequence with $N/\log d\to0$, so consistency requires $N=\Omega(\log d)$.

\emph{Construction.} Put $\ell=\log(1+1/\delta)$ and choose a sufficiently small fixed $\eta>0$, depending only on the scales. Define
\begin{equation}
 S_d(x)=\ell x+\log(1+x/\delta)+\ell x/(x+\delta),\qquad
 N=\lceil S_d(1)/\eta\rceil,\qquad x_i=S_d^{-1}\big(i S_d(1)/N\big).
 \label{eq:logmesh}
\end{equation}
Here $S_d$ is strictly increasing, and $S_d(1)=(2+1/(1+\delta))\ell$. Each of the three summands increases by at most $\eta$ per step. The first gives $\max h_i\le\eta/\ell$. The second gives $h_i\le(e^\eta-1)(x_i+\delta)$. The third controls resolution near the source.

Fix $M>1$. Let $K$ be the first index with $x_K\ge M\delta$. Then $x_K+\delta\le e^\eta(M+1)\delta$. Up to this node the derivative of $\ell x/(x+\delta)$ is at least $\ell/[e^{2\eta}(M+1)^2\delta]$. It follows that $\max_{i<K}h_i/\delta=O_{M,\eta}(1/\ell)$ and $x_K/\delta\to M$. In Eq.~\eqref{eq:criticalstep}, the largest increment in $v=x/[(1-x)\delta]$ before $K$ tends to zero on a bounded rescaled interval. The signed drift estimate in Appendix~\ref{app:growing} therefore applies. For every limiting fluctuation $y\ne0$, the selected index is $J=\mathbf1\{y>0\}$. Choose $M$ large and then $d$ large to get $E_K\le\epsilon x_K^2$ for nearby initial fluctuations.

\emph{Terminal accuracy.} Set $\epsilon=\min(1,c_0/24)$ as in Appendix~\ref{app:growing}. For $i\ge K$ we have $h_i/x_i\le2(e^\eta-1)=\rho$. Choose $\eta$ so small that $K_J\rho\le\epsilon$ for both labels. Since $dx_K^4\ge M^4$, increasing $M$ makes $D_JH_*\exp(-qM^4)\le\epsilon$. Eq.~\eqref{eq:powerprop} gives $E_N\le\epsilon x_K^2+K_J\eta/\ell+D_J H_*\exp(-qM^4)$.
The first two terms vanish at fixed $M$ as $d\to\infty$. Sending $M\to\infty$ gives local convergence off zero. The bounded-coefficient argument in Appendix~\ref{app:growing} yields the balanced limiting masses and zero cost. Neither $M$ nor the initial fluctuation enters the grid construction. Since $\max h_i\to0$, the time-only cost tends to $L(r)>0$ by the scalar estimate there.

The lower bound is an extended-real liminf. Indeed, for every real $q<(s_1-s_0)^2/2$ the finite bound eventually exceeds $q$. Taking the supremum over these $q$ yields the asserted inequality without assuming convergence of the costs. Together with the construction this gives the stated logarithmic complexity.

\end{proof}

The result concerns vanishing \emph{normalized} squared Wasserstein error. It gives no universal constant on the number of steps for a prescribed finite tolerance. It does not cover alternative paths, time changes applied to the vector field, adaptive feedback solvers or higher-order methods.

\paragraph{Finite-dimensional check.} For equal step counts, use the inverse in Eq.~\eqref{eq:logmesh} with $N$ specified directly. The third budget at each dimension uses $\eta=1/4$ as an illustration, with no assertion that this is below the sufficient asymptotic constant. As in Appendix~\ref{app:powerdata} we integrate monotone radial quantiles. Increasing the node count from $2^{14}$ to $2^{16}$ changes the costs by less than $.000023$. The four columns give the adaptive cost on three grids and the time-only cost on the constructed grid.
\begin{center}\small
\begin{tabular}{@{}rrrrrr@{}}\toprule
$d$ & Calls & Uniform & Quadratic & Constructed & Time-only, constructed\\\midrule
128 & 8 & .16617 & .12141 & .11113 & .15914\\
128 & 16 & .07217 & .04972 & .04620 & .16416\\
128 & 17 & .06710 & .04607 & .04286 & .16464\\
4096 & 8 & .36472 & .24986 & .21685 & .17711\\
4096 & 16 & .21694 & .10945 & .09456 & .18348\\
4096 & 26 & .13080 & .06207 & .05386 & .18796\\
65536 & 8 & .38459 & .33461 & .27273 & .17957\\
65536 & 16 & .34920 & .16085 & .11990 & .18565\\
65536 & 34 & .19699 & .06751 & .05018 & .19269\\
1048576 & 8 & .38469 & .39972 & .31311 & .18004\\
1048576 & 16 & .37305 & .22858 & .13835 & .18530\\
1048576 & 42 & .28767 & .07633 & .04525 & .19432\\
\bottomrule
\end{tabular}
\end{center}
At $d=2^{20}$ the adaptive field still loses to the time-only field on the constructed grid at eight calls. At 16 it wins on this grid but loses on both fixed powers. The change in ordering illustrates the distinction between consistency and the finite budget needed for a particular comparison.
\subsection{A unique crossing for the uniform-grid example}\label{app:crossing}
Theorem~\ref{thm:critical} gives existence for all fixed exponents and scales under its hypotheses. For the example of Section~\ref{sec:main_geometry}, a direct comparison gives more.

\begin{proposition}\label{prop:unique}
For $\gamma=1$, $s_0^2=1/101$, $s_1^2=9/10$ and $\sigma=487/1000$, the limiting costs cross exactly once, at $1.9039<\lambda_*<1.9041$. The adaptive field wins above this ratio.
\end{proposition}
\begin{proof}
Set $A=\alpha$, $B=\beta$, $t=\lambda^{-2}$ and let $z$ be the initial scalar corresponding to equal costs. From $L(r)=2r(r-\bar s)$ and $(s_1-s_0)^2=4(r^2-\bar s^2)$ we obtain $\operatorname{erf}(z)=2L(r)/(s_1-s_0)^2=r/(r+\bar s)$.
Thus a crossing occurs exactly when $z=z_*(\lambda,1)$. We use the bounds $.54930<z<.54931$, $.959<A<.960$ and $1.876<B<1.877$, justified below. Run Eq.~\eqref{eq:criticalmain} from $Z_0=z$. In the coordinate $U_k=tZ_k$, $U_{k+1}=U_k+t^2 H_k(U_k),\quad H_k(u)=Bk\tanh(Bk^2u)-A,\quad U_1=tz-At^2$.
For $k\ge1$, $H_k$ has zero $b'_k=\operatorname{arctanh}(A/(Bk))/(Bk^2)$. This decreases strictly to zero. The threshold orbit must satisfy $0<U_k<b'_k$ for all $k\ge1$, since reaching either boundary commits it to one side. Also $b'_k<.31/k^3$ for all $k$, and $b'_2<.035$. Indeed $\operatorname{arctanh}(v)/v$ is increasing for $0<v<1$, so it suffices to check $k=1,2$ for the respective bounds.

\emph{Exclude $0<t\le .2$.} As long as the preceding values are positive, $U_k\ge t(z-kAt)$. For $t\le .04$, choose $k=\lceil t^{-1/2}\rceil$. Then $kt\le\sqrt t+t\le .24$, giving $U_k>.31t>.31/k^3$. For $.04\le t\le .11$ choose $k=3$. The concave quadratic $t(.54930-3\cdot .960t)$ exceeds $.31/27$ at both endpoints, hence throughout. For $.11\le t\le .2$, $\tanh(BU_1)>.07$ and
\[
 U_2\ge t\big[.54930-(1.920-.07\cdot1.876)t\big]>.035
\]
by the same endpoint check. In all cases the preceding lower bounds are positive and the orbit crosses the upper boundary.

\emph{At most one crossing for $t\ge .2$.} Differentiate $U_2=tz-2At^2+Bt^2\tanh(BU_1)$. Using $BU_1\le Bz^2/(4A)<.149$ and $B^2t^2(z-2At)_+\le B^2z^3/(27A^2)<.024$ gives $\frac{\dd U_2}{\dd t}\le z+.024+t(-4A+2B\cdot.149)<0 $.
If two values $t_2>t_1$ yielded threshold orbits, $U_2(t_2)<U_2(t_1)$. While both are threshold orbits $H_k$ is increasing and negative at both iterates. Therefore the larger $t$ has a more negative increment at every subsequent step. Their positive separation cannot decrease. This contradicts $0<U_k(t_j)<b'_k\to0$. Theorem~\ref{thm:critical} gives existence and the ordering on either side.

\emph{Rational bracket.} The maps are increasing in the state. At $\lambda=1.9039$ even starting from $.54931$ gives $Z_5<-.002$. At $\lambda=1.9041$ starting from $.54930$ gives $Z_5>.028$, hence $U_5>.31/125$. The two orbits leave on opposite sides, proving the bracket.
\end{proof}

\paragraph{Reproducible inequalities.} The script \texttt{population/crossing.py} uses rational arithmetic throughout these comparisons. Integer square roots bound radicals between consecutive multiples of $10^{-16}$. Machin's identity $\pi=16\arctan(1/5)-4\arctan(1/239)$ with 16 and 17 alternating terms bounds $\pi$. For $\operatorname{erf}$ use 12 and 13 terms of the integrated alternating series for $\exp(-u^2)$ at the two trial points. For $\tanh v$ use oddness and $(e^y-1)/(e^y+1)$ at $y=2|v|<2$. Sum through degree 20 and bound the positive tail by $y^{21}/[21!(1-y/22)]$. Round each resulting hyperbolic tangent outwards to multiples of $10^{-16}$. These inequalities establish the stated bracket independently of the plotted floating-point curve. An independent Lean proof uses an eight-term exponential expansion under the Gaussian integral, the library bounds on $\pi$, and ten terms with an absolute remainder at the hyperbolic tangent evaluations. It certifies the same two strict exits. The argument does not require monotonicity of the whole cost curve. Uniqueness for other exponents or arbitrary scales remains open.

\paragraph{From a limiting ratio to an integer budget.}\label{app:finitecross}
For these same scales, define $\Delta_N=D_d(A_N)-D_d(T_N)$ on the uniform grid, with $A_N$ and $T_N$ denoting the adaptive and time-only output laws. We scan integer budgets from two to the first strictly negative numerical gap $\widehat N$. At the midpoint probabilities $(k-1/2)/m$, we compute the normalized source radii using the $\chi_d$ quantile and invert the mixture CDF by bisection between the two component quantiles. We then propagate each source radius through the two population recursions and average squared differences from the target quantile. The adaptive radii were ordered at every tested budget. The two resolutions $m=4096$ and $16384$ give the same first winning budgets. Gaps below use the finer grid.
\begin{center}\small
\begin{tabular}{@{}rrrrr@{}}\toprule
$d$ & $\widehat N$ & $\widehat N/d^{1/4}$ & $\Delta_{\widehat N-1}$ & $\Delta_{\widehat N}$\\\midrule
8 & 4 & 2.3784 & .041182 & $-.004852$\\
128 & 9 & 2.6757 & .006872 & $-.015561$\\
2048 & 16 & 2.3784 & .012742 & $-.000554$\\
4096 & 19 & 2.3750 & .006681 & $-.004236$\\
65,536 & 35 & 2.1875 & .002398 & $-.003290$\\
1,048,576 & 66 & 2.0625 & .000478 & $-.002446$\\\bottomrule
\end{tabular}
\end{center}
At $d=128$ rounding $1.904d^{1/4}$ up gives seven steps, two short of the first observed win. Even at $2^{20}$ the measured ratio exceeds the limiting value. These numerical crossings provide neither certified finite-dimensional brackets nor a claim of monotonicity after the first win.
\subsection{Constrained regression and partial state adaptation}\label{app:partial}
Use the population measure on state and time from Theorem~\ref{thm:adaptive}. In its vector-valued $L^2$ space let $\mathcal T$ denote the subspace of fields $a(t)y$. For the joint law $\mu$ define $\nu(E)=\int_{t\in E}\|y\|^2\,\dd\mu(t,y)$. Then $a\mapsto a(t)y$ is a linear isometry from $L^2(\nu)$ because its squared norm is $\int |a|^2\,\dd\nu$. This also handles $y=0$. Completeness gives a closed range. Write $\Delta_f=\|f_{\rm P}-f_{\rm T}\|_2>0$. This scale depends on the population distribution.

\begin{proposition}[Restricting the departure from a time-only gain]\label{prop:partial}
For $0\le w\le1$, the optimum among fields of distance at most $w\Delta_f$ from $\mathcal T$ is, up to null sets, $f_w=(1-w)f_{\rm T}+wf_{\rm P},\quad \mathcal E_d(f_w)-\mathcal E_d(f_{\rm P})=(1-w)^2\Delta_f^2$.
The same optimum holds on restricting the feasible set to scalar state-dependent gains.
\end{proposition}
\begin{proof}
The common regression residual is orthogonal to all state-time functions, giving $\mathcal E_d(f)-\mathcal E_d(f_{\rm P})=\|f-f_{\rm P}\|_2^2$. At each time the inner product of $f_{\rm P}-f_{\rm T}$ with $c(t)y$, integrated over the state, equals $dc(t)\sum_j\pi_jq_j^2(a_j-a_{\rm T})=0$. Thus $f_{\rm T}$ is the orthogonal projection onto $\mathcal T$. Write $f=g+h$ with $g\in\mathcal T$ and $h\perp\mathcal T$. The constraint is $\|h\|_2\le w\Delta_f$. Squared distance to $f_{\rm P}$ separates into $\|g-f_{\rm T}\|_2^2$ and $\|h-(f_{\rm P}-f_{\rm T})\|_2^2$. Project the second coordinate onto the ball and keep the first unchanged. Both terms in the resulting blend are scalar gains multiplying the state.
\end{proof}

\paragraph{Interface interpretation.} Choose the smooth representatives. A StateProduct head with features $a_{\rm T}(t)$ and $m(y,t)-a_{\rm T}(t)$ can use the coefficient vector $(1,w)$, where $f_{\rm P}=m(y,t)y$. For the translated example of Appendix~\ref{app:conditional}, a tied DualProduct head uses this gain on $y-x$. A direct readout with the products as features is equally capable. The constraint concerns the realized function. A learned gate value in a general unconstrained network need not equal $w$.

\paragraph{Numerical intervention.} At each step form a convex combination of the two gains at the \emph{current blended state}. This differs from blending two generated samples. The multipliers are nonnegative and nondecreasing in radius, properties preserved under a fixed convex combination. We may therefore integrate squared quantile differences as in Appendix~\ref{app:budgetproof}. Below are the pooled costs for $d=128$ using $2^{17}$ midpoint probabilities, with the scales from Section~\ref{sec:main_geometry}. The largest absolute change from $2^{15}$ was below $.0000031$. Bold marks the best of the five tested weights in each row.
\begin{center}\small
\begin{tabular}{@{}lrrrrrr@{}}\toprule
Grid & Calls & $w=0$ & $.25$ & $.50$ & $.75$ & $1$\\\midrule
Uniform & 4 & \textbf{.16275} & .16623 & .20857 & .29298 & .34350\\
Uniform & 8 & .15931 & .12380 & \textbf{.09415} & .14309 & .16617\\
Uniform & 16 & .16444 & .12575 & \textbf{.05427} & .05970 & .07217\\
Quadratic & 4 & .16806 & \textbf{.15878} & .18285 & .22278 & .27163\\
Quadratic & 8 & .15866 & .11854 & \textbf{.08058} & .10494 & .12141\\
Quadratic & 16 & .16294 & .12439 & .04877 & \textbf{.04104} & .04973\\\bottomrule
\end{tabular}
\end{center}
At eight uniform steps $w=.5$ eliminates $75\%$ of the regression gap and reduces transport error by $40.9\%$ relative to $f_{\rm T}$ and $43.3\%$ relative to $f_{\rm P}$. These comparisons hold the grid fixed. They establish a numerical example of an interior improvement, with no assertion that $.5$ is the continuous optimum or transfers to other laws.
\subsection{When must the multiplier fully adapt?}\label{app:fulladapt}
We use the smooth representatives in Appendix~\ref{app:partial}. Each weight is deterministic and constant in time and across samples at a given dimension. Denote the normalized radius by $R$ and use elapsed time $x$. To distinguish values of the scale from component indices in Appendix~\ref{app:growing}, write $C_b(x)=\sqrt{\sigma^2(1-x)^2+b^2x^2},\quad g_b=C_b'/C_b,\quad B=s_1,\quad r^2=(s_0^2+B^2)/2$.
Here the subscript of $g_b$ denotes a scale. At $x\in(0,1)$, $\partial_{b^2}g_b=\sigma^2 x(1-x)/C_b^4$. The full posterior gain $g$ is a convex combination of $g_{s_0}$ and $g_B$ at the current state. The elapsed-time gain of the blend is $\tilde g=(1-w)g_r+wg$. All three component and time-only Euler multipliers are nonnegative, including the zero multiplier of a single full step. Since $g_b$ is nondecreasing in $b$, $g_{s_0}\le\tilde g\le g_B$.

Put $f_w=(1-w)f_{\rm T}+w f_{\rm P}$ for $0\le w\le1$.
\begin{theorem}[Partial adaptation]\label{thm:adaptlimit}
In Theorem~\ref{thm:log}, let $A^{(w)}$ use $f_w$ throughout. On every grid sequence, for fixed $w$,
\[
 \liminf_d D_d(A^{(w)})\ge\tfrac12(s_1-r^{1-w}s_1^w)^2.
\]
For deterministic blends $w_d$, vanishing cost requires $w_d\to1$ and $N=\Omega(\log d)$. If $w_d\to1$, the construction in Theorem~\ref{thm:log} suffices in $O(\log d)$ steps.
\end{theorem}

\begin{proof}[Proof of Theorem~\ref{thm:adaptlimit}]
\emph{A deterministic upper bound on radius.}
Define $P_w=C_r^{1-w}C_B^w$. We have $\tilde g\le P_w'/P_w$. A geometric mean of convex functions need not be convex. Here the balanced mixture supplies the required scale comparison. Indeed
\[
 \frac{P_w''}{P_w}=(1-w)\frac{C_r''}{C_r}+w\frac{C_B''}{C_B}
       -w(1-w)(g_B-g_r)^2.
\]
Since $C_b''/C_b=\sigma^2 b^2/C_b^4$, direct evaluation gives
\[
 \frac{(g_B-g_r)^2}{C_r''/C_r}
 =\frac{\sigma^2(B^2-r^2)^2 x^2(1-x)^2}{r^2 C_B^4}
 \le\frac{(B^2-r^2)^2}{4r^2B^2}\le\frac18 .
\]
The first inequality uses $C_B^2\ge2\sigma Bx(1-x)$ on the interior and continuity at both endpoints. The second follows from $B^2/2\le r^2\le B^2$. Thus $P_w''\ge0$. At every step convexity gives $0\le 1+h_i\tilde g(R_i,x_i)\le 1+h_i P_w'(x_i)/P_w(x_i)\le P_w(x_{i+1})/P_w(x_i)$.
Multiplying these inequalities yields the following bound at every dimension and on every deterministic mesh.
\begin{equation}
 R_N\le(R_0/\sigma)r^{1-w}B^w.\label{eq:blendcap}
\end{equation}
Write $c=r^{1-w}B^w$ and $t=\sqrt d$. Lift any output coupling to its source and the target label as in Appendix~\ref{app:times}. Let $Z=R_0/\sigma$, $Y$ be the normalized target radius, $S$ its scale and $P$ the broad-label indicator. On $P=1$, $B-c\le |R_N-Y|+|Y-S|+B|Z-1|$. Multiply by $2(B-c)$ and use $2uv\le u^2+v^2$ on the first term and $2uv\le u^2/t+tv^2$ on each remaining term. Including $P=0$ gives $(B-c)^2P\le (R_N-Y)^2+t(Y-S)^2+tB^2(Z-1)^2+2B^2/t $.
Since $\E P=1/2$, $\E(Y-S)^2\le 2B^2/d$ and $\E(Z-1)^2\le2/d$, taking the infimum yields the finite-dimensional bound $D_d(A^{(w)})\ge (B-c)^2/2-6B^2/\sqrt d $.
Weighted arithmetic--geometric mean gives $B-c\ge (B-r)(1-w)$. Thus vanishing cost requires $w_d\to1$, uniformly over the choice of grid.

\emph{Stability under an error in the gain.}
We give the remaining argument for any measurable radial gain $\tilde g$ satisfying, at every nonnegative radius and every elapsed time,
\begin{equation}
 g_{s_0}\le\tilde g\le g_B,\qquad |\tilde g-g|\le \varepsilon_d x,\qquad \varepsilon_d\to0.
 \label{eq:gainerror}
\end{equation}
For the blend this holds with $\varepsilon_d=C(1-w_d)$ by the derivative comparison in Appendix~\ref{app:growing}. This stronger uniform hypothesis is useful because the solver evaluates the gain away from the exact trajectories. Integrated regression error alone need not control these evaluations.

Suppose $N=o(\log d)$. The broad tangent bound in Appendix~\ref{app:log} still holds. After the largest relative step $x\to y$, $R(y)\le C_{s_0}(y)$ with probability tending to one. Through a first exit from the one-sided bound $(R_i-C_{s_0}(x_i))_+\le ax_i^2$, radii are bounded. The extra term in the one-step excess recurrence is therefore at most $C\varepsilon_d h_i x_i$. As $\sum_{i<k}h_i x_i\le x_k^2/2$, the new bound is
\[
 (R_k-C_{s_0}(x_k))_+\le C'x_k^2\big[\exp(-cdy^4)+\varepsilon_d\big].
\]
This precludes exit for sufficiently large $d$ and gives the same lower bound $(B-s_0)^2/2$ on the limiting inferior cost. For the blend one obtains a uniform version. Fix $L<(B-s_0)^2/2$ and a sufficiently small $\epsilon>0$. The posterior contribution to the broad multiplier is at most $\eta_i+1-w_d$. If $N\log K<\tfrac14\log d$, the shifted grid has a jump with $Kx<y$ and $dy^4>(K-1)^4$. Choose $K$ large and $1-w_d$ small. The trapping estimate then bounds the final coefficient by $c=s_0(1+\epsilon)$ on $|Z-1|<\epsilon y^2$, where $Z$ is the normalized source radius. As in Appendix~\ref{app:log}, clipping at $c$ changes the law by squared transport cost per coordinate at most $8(c+B)^2/(\epsilon^2dy^4)$. Increasing $K$ makes this at most $\epsilon^2$. The transport comparison gives the original cost at least $(1-\epsilon)[(B-c)^2/2-6B^2/\sqrt d]-\epsilon>L$ eventually. Consistency therefore requires $N\ge\log d/(4\log K)$ eventually.

\emph{Sufficiency without a prescribed rate for $1-w_d$.}
Use the grid of Eq.~\eqref{eq:logmesh} with the same fixed $\eta$ as in Appendix~\ref{app:log}. Let $K$ be the first index with $x_K\ge M\delta$. At a node before $K$, multiplication by the additional gain changes the centered increment divided by $\Delta v_i$ by $u_i v_i(1+\delta^2H_i),\quad u_i=(1-x_i)^3(\tilde g-g)/x_i\quad (x_i>0)$.
This follows by substituting Eq.~\eqref{eq:criticalstep}. At zero take $u_i=0$ since the gains coincide. By Eq.~\eqref{eq:gainerror}, $|u_i|\le\varepsilon_d$. On each compact rescaled rectangle the extra drift tends uniformly to zero. The signed induction in Appendix~\ref{app:growing} therefore gives exactly the same entry bound $E_K\le\epsilon x_K^2$ locally off zero for large $M$ and then large $d$.

After entry use $\tau=\varepsilon_d+H_*\exp(-qdx_K^4)$ in Eq.~\eqref{eq:powerprop}. The choice $K_J\rho\le\epsilon$ leaves room for $D_J\tau\le\epsilon$ as $M$ and then $d$ increase. Hence
\[
 E_N\le\epsilon x_K^2+K_J\eta/\ell+D_J\big[\varepsilon_d+H_*\exp(-qM^4)\big].
\]
Taking the limits in this order gives convergence off zero. Measurability follows by composition of the nodewise gains. The slope bounds preserve positivity and bound the coefficient by the broad scalar Euler product, which is at most $B$ at the endpoint. The bounded-coefficient cost argument now gives convergence to the balanced target for every such gain, including the blend with $w_d\to1$.

\emph{A common grid for all blend sequences.} Fix the scales and the grid just constructed. Its choice is independent of $w_d$. Taking $w_d=1$ in the sufficiency argument gives vanishing cost, so the necessary bound also applies to this grid. Its call count is therefore $\Theta(\log d)$. On that same grid, for every deterministic sequence in $[0,1]$, vanishing cost is equivalent to $w_d\to1$. On an arbitrary grid only the necessity direction follows from this argument.

\end{proof}

\paragraph{What the restriction means for AVF.}
Take the features $a_{\rm T}$ and $m-a_{\rm T}$ from Appendix~\ref{app:partial}. StateProduct uses the linear coefficient vector $(1,w)$ to read out a single gain. DualProduct can tie the two reference coefficients with opposite signs after translation. GatedAffine can use the three outputs $a_{\rm T}y$, $(m-a_{\rm T})y$ and the constant $\log(w/(1-w))$ when $0<w<1$. With these features the fixed blend has the same restriction in all three implementations. Appendix~\ref{app:times} treats schedules that redistribute this specific correction across times and states. Conversely, Eq.~\eqref{eq:gainerror} supplies a sufficient accuracy condition for an approximate scalar radial head on the constructed mesh without assigning any physical meaning to its internal weights.

\paragraph{Adaptation on the constructed mesh.}
At the scales of Section~\ref{sec:main_geometry}, the lower bound for $w=.5$ is approximately $.01106$. The table compares blends at finite budgets on the inverse mesh in Eq.~\eqref{eq:logmesh} with the number of calls specified directly. We update the gain at the current state at every step. The radial multipliers are nonnegative and nondecreasing in radius, so the monotone quantile calculation in Appendix~\ref{app:partial} applies. The best tested weight is bold. The maximum change over the 40 entries from $2^{16}$ to $2^{17}$ quadrature nodes is below $.000006$.
\begin{center}\small
\begin{tabular}{@{}rrrrrrr@{}}\toprule
$d$ & Calls & $w=0$ & $.25$ & $.50$ & $.75$ & $1$\\\midrule
128 & 8 & .15914 & .11903 & \textbf{.07534} & .09558 & .11113\\
128 & 16 & .16416 & .12656 & .04733 & \textbf{.03736} & .04620\\
4096 & 16 & .18348 & .14720 & .09564 & \textbf{.09410} & .09456\\
4096 & 26 & .18796 & .15176 & .07205 & .05525 & \textbf{.05386}\\
65536 & 16 & .18565 & .16034 & \textbf{.11560} & .12083 & .11990\\
65536 & 34 & .19269 & .16285 & .07371 & .05387 & \textbf{.05018}\\
1048576 & 16 & .18530 & .15974 & \textbf{.13237} & .13940 & .13836\\
1048576 & 42 & .19432 & .16192 & .07467 & .04974 & \textbf{.04525}\\
\bottomrule
\end{tabular}
\end{center}
Increasing the call count moves the best tested weight toward full adaptation in each of these four comparisons. Neither monotonicity of the optimizing weight nor a universal finite-budget optimum follows from the limit theorem.
\subsection{State-dependent attenuation on both mixture components}\label{app:times}
\begin{theorem}[State-dependent adaptation]\label{thm:times}
In Theorem~\ref{thm:log}, use $f_{w_i}$ with any measurable $w_i(Y_{1-x_i})\in[0,1]$ on $N\ge2$ steps. For $g_b=C_b'/C_b$ and $h_i=x_{i+1}-x_i$, set $\Lambda_d=\sum_i\frac{h_i(1-w_i)(g_{s_1}-g_r)(x_i)} {1+h_i g_{s_1}(x_i)}$.
The output law $H$ satisfies $\E\Lambda_d^2\le C(D_d(H)+1/d)$ with $C$ depending only on the scales.
\end{theorem}
Keep the balanced mixture, fixed scales $0<a=s_0<B=s_1$, $\sigma>0$ and common deterministic Euler grid of Theorem~\ref{thm:log}. Let $R_i=\|Y_{1-x_i}\|/\sqrt d$, $Z=R_0/\sigma\sim\chi_d/\sqrt d$ and $H_2=\sum_i h_i^2$. At each node choose any measurable $w_i=w_i(Y_{1-x_i})\in[0,1]$, possibly depending on $d$ and the grid. It may depend on direction as well as radius. Only the coefficient is free. In elapsed time the scalar gain is $\widetilde g_i=(1-w_i)g_r(x_i)+w_i g(R_i,x_i),\quad C_b(x)^2=\sigma^2(1-x)^2+b^2x^2,\quad g_b=C_b'/C_b$,
where $g$ is the exact posterior average of $g_a,g_B$ and $r^2=(a^2+B^2)/2$. For measurable weights in $[0,1]$, induction gives a measurable state at every step. Each blended gain has magnitude at most $|g_r|+|g_a|+|g_B-g_a|$ at its node. A step multiplies the state norm by at most one plus the step length times that bound. Thus every finite iterate has a finite second moment. A single Euler step returns zero. We consider $N\ge2$. Appendix~\ref{app:lean} specifies the discrete implications checked in Lean.

\begin{proof}[Proof of Theorem~\ref{thm:times}]
\emph{One loss controls both sides.} Put $A_i(b)=1+h_i g_b(x_i)$, $F_i=1+h_i\widetilde g_i$ and let $\lambda_i$ denote summand $i$ of $\Lambda_d$. At $x=x_i$,
\[
 A_i(b)=\frac{\sigma^2(1-x)(1-x_{i+1})+b^2xx_{i+1}}{C_b(x)^2}>0,\qquad
 g_v-g_u=\frac{\sigma^2(v^2-u^2)x(1-x)}{C_v^2 C_u^2}.
\]
The balanced choice of $r$ gives $g_r-g_a=(g_B-g_r)C_B^2/C_a^2\ge g_B-g_r$. Thus $g_a\le g\le g_B$ and $A_i(a)\le A_i(B)$ imply $A_i(a)(1+\lambda_i)\le F_i,\quad F_i(1+\lambda_i)\le A_i(B)$.
Indeed $F_i\le A_i(B)(1-\lambda_i)$, so $0\le\lambda_i<1$. Choose $G$ bounding both $-g_B$ and $g_B-g_r$. If $G h_i<1/2$, then $A_i(B)\ge1/2$ and $\lambda_i\le 2G h_i$. Otherwise the same bound follows from $\lambda_i<1$. Summing gives $\Lambda_d\le L=2G$.

\paragraph{Grid error.} Put $y=x+h_i$, $P=C_b(x)C_b(y)$ and $T=\sigma^2(1-x)(1-y)+b^2xy$. The normalized step is $q_i(b)=T/P=C_b(x)A_i(b)/C_b(y)$. Expanding $P^2-T^2$ gives $1-q_i(b)=\frac{\sigma^2 b^2 h_i^2}{P(P+T)} $.
Here $0<T\le P$ and $\min(\sigma^2,b^2)/2\le C_b^2\le\sigma^2+b^2$. Thus $1-q_i(a)\le K h_i^2$ and $q_i(B)(1+ch_i^2)\le1$, where $K=4a^2\sigma^2/\min(\sigma^2,a^2)^2$ and $c=B^2\sigma^2/[2(\sigma^2+B^2)^2]$. Put $\ell=\sigma\prod_i A_i(a)$ and $U=\sigma\prod_i A_i(B)$. Multiply the step bounds, telescope the $C_b$ ratios and use $1-\prod q_i\le\sum(1-q_i)$ and $\prod(1+t_i)\ge1+\sum t_i$ for $t_i\ge0$. This gives
\begin{equation}\label{eq:timeceiling}
\begin{aligned}
 0\le a-\ell&\le a K H_2, & U(1+cH_2)&\le B,\\
 Z\ell(1+\Lambda_d)&\le R_N, & R_N(1+\Lambda_d)&\le ZU .
\end{aligned}
\end{equation}

\paragraph{Coupling to both components.} Take any coupling of the output and target and lift it to their inputs by conditioning on each endpoint. Write $Y$ for the normalized target radius, $J$ for its label and $D_\pi$ for the coupling's squared cost per coordinate. Set $\Delta=|R_N-s_J|+B|Z-1|$. The reverse triangle inequality gives $\E(R_N-Y)^2\le D_\pi$. Both $Z$ and $Y/s_J$ have the normalized chi law, with $\E(Z-1)^2\le\E(Z^2-1)^2=2/d$. Therefore $\E\Delta^2\le 2\E(R_N-Y)^2+4\E[(Y-s_J)^2+B^2(Z-1)^2]\le2D_\pi+16B^2/d $.
On $J=1$, Eq.~\eqref{eq:timeceiling} gives $R_N(1+t)\le ZB$ for both $t=\Lambda_d$ and $t=cH_2$. Writing $Bt=(B-R_N)(1+t)+R_N(1+t)-B$ gives $B\Lambda_d\le(1+L)\Delta,\quad BcH_2\le(1+c)\Delta $,
since $H_2\le1$. On $J=0$, use the lower bound to obtain $a\Lambda_d\le |R_N-a|+(1+L)|a-Z\ell|\le(1+L)(\Delta+a K H_2)$.
Take $k=(1+L)/a+(1+L)K+(1+c)/(Bc)$. On both labels $\Lambda_d\le k(\Delta+H_2)$, and on the broad half $H_2\le k\Delta$. Thus $H_2^2\le2k^2\E\Delta^2$. Squaring the first bound and then taking the infimum over couplings gives $H_2^2+\E\Lambda_d^2\le (4k^2+4k^4)(2D_d(H)+16B^2/d)$.
Since $D_d(H)\ge0$, dropping $H_2^2$ and taking $C=(4k^2+4k^4+1)(2+16B^2)$ gives Theorem~\ref{thm:times} uniformly over the dimension, grid and measurable gates. The left side depends only on the original source draw and its deterministic recursion. If $D_d(H)\to0$, then $H_2\to0$ and $\Lambda_d\to0$ in $L^2$. For each $\epsilon>0$, $\Pr(|\Lambda_d|\ge\epsilon)\le\E\Lambda_d^2/\epsilon^2$ on the source space of dimension $d$.
\end{proof}

\paragraph{Consequences and limits.} On any closed subinterval of $(0,1)$ the gain gap has a positive minimum. Thus consistency forces the sum of $h_i(1-w_i)$ there to vanish in $L^2$. For continuous $w:[0,1]\to[0,1]$, extend by $w(\min(1,\max(0,x)))$. This preserves all node values. For $w_i=w(x_i)$, mesh refinement and uniform convergence of $A_i(B)$ to one give
\[
 \Lambda_d\longrightarrow\int_0^1(1-w(x))(g_B(x)-g_r(x))\,dx .
\]
The integral vanishes only for $w\equiv1$. For a constant $w$ it equals $(1-w)\log(B/r)$, agreeing with Theorem~\ref{thm:adaptlimit}. At $x_0=0$ every gain is $-1$ and $\lambda_0=0$, so $w_0$ is immaterial. On a uniform grid with $N=\max(2,\lceil\log d\rceil)$ and $w_i=1$, we have $\Lambda_d=0$ and $H_2\to0$. Yet $Nd^{-1/4}\to0$, so Theorem~\ref{thm:growing} gives limiting cost $(B-a)^2/2>0$. On the constructed grid a uniformly vanishing gain perturbation of the form in Eq.~\eqref{eq:gainerror} suffices. The bound concerns a blend of two specified population predictors. It imposes no convergence requirement on arbitrary internal gates of a learned network.
\subsection{Why a midpoint query can also lose the broad component}\label{app:midpoint}
A midpoint step first predicts a state using a half Euler step. Its second query uses this predicted state, while the final update starts from the original one. The proof must therefore control two radii at each step. In particular, convergence of one-step Euler alone would say little about a single two-call midpoint step.

\begin{proof}[Proof of Theorem~\ref{thm:midpoint}]
Write $a=s_0$, $b=s_1$, $r^2=(a^2+b^2)/2$ and $s=\sigma^2$. We use elapsed time $x=1-t$. For a target \emph{variance} $p>0$ define $V_p(x)=s(1-x)^2+px^2,\quad C_p(x)=\sqrt{V_p(x)},\quad g_p(x)=\frac{px-s(1-x)}{V_p(x)}$.
Here $C_p$ uses variance as index only in this proof. On a step $[x,y]$ put $u=(y-x)/2$, $m=x+u$. For a gain $g$ evaluated at time and normalized radius, let $R=\|Y\|/\sqrt d$. The two stages are $H=(1+ug(x,R))Y,\quad Y^+=Y+2u g(m,\|H\|/\sqrt d)H$.
For the adaptive field $g$ is the posterior average of $g_{a^2},g_{b^2}$. For the time-only field it is $g_{r^2}$. These are the elapsed-time gains, so the updates use a plus sign.

\paragraph{The scale bound.}
For a single component set $U=V_p(x)$, $V=V_p(y)$, $K=s(1-x)(1-y)+pxy$, $S=\sqrt U$ and $T=\sqrt V$. Using $4V_p(m)=U+2K+V$, expansion gives the multiplier $F_p=1+2u g_p(m)(1+u g_p(x))=\frac{K(U+V)+2UV}{U(U+V+2K)}$.
We have $K\ge0$ and $UV-K^2=4spu^2$. Consequently $F_p>0$ and $S F_p\le T$, because $ST(U+V+2K)-K(U+V)-2UV=(ST-K)(S-T)^2$.
Also $F_p-K/U=2(UV-K^2)/[U(U+V+2K)]\ge0$. Here $K/U=1+2u g_p(x)$ is the full Euler factor.

\paragraph{Strict ordering without a small-step hypothesis.}
Let $A=1-x$, $B=1-m$ and $q>p$. Subtraction and clearing denominators yield
\[
\begin{aligned}
 &\frac{(F_q-F_p)V_p(x)V_p(m)V_q(x)V_q(m)}{2us(q-p)}\\
 &\quad=s^2 B^2 A(m A^2-u x B)+(p+q)sx A m^2B^2
          +pq(x^3 m^2B+u x A m^3).
\end{aligned}
\]
The first term is strictly positive since $uxB\le AxA<AmA$. The others are nonnegative. This proves strict increase even for $x=0,y=1$.

\paragraph{Posterior selection at both queries.}
Write $Z\sim G_1$ and $z=\|Z\|/\sqrt d$. Propagate a signed coefficient $Y=cZ$, initially $c=\sigma$. The posterior depends only on $(cz)^2$, so the recursion also covers a negative finite-dimensional coefficient. We prove convergence along every sequence $d\to\infty$, $z\to1$. At time zero both gains are $-1$. At an interior node where the limiting coefficient is $0<v\le C_{a^2}(x)$, put $w=V_{a^2}(x)/V_{b^2}(x)<1$. The broad log odds divided by $d$ converge to $\tfrac12[\log w+(1-w)v^2/V_{a^2}(x)]\le\tfrac12(\log w+1-w)<0 $.
The first query thus uses the narrow gain in the limit. The internal coefficient tends to $v(1+ug_{a^2}(x))$, positive by the Euler factor formula with endpoint $m<1$ and at most $C_{a^2}(m)$ by convexity. Applying the same odds bound at $m$ gives the narrow gain again. The full coefficient tends to $vF_{a^2}\le C_{a^2}(y)$. This closes the induction for any fixed strict partition.

\paragraph{From coefficients to costs.}
Let $K_0$ bound both component gains on $[0,1]$. The absolute multiplier is at most $1+2u K_0(1+K_0)$, hence every coefficient is bounded by $\sigma\exp(K_0(1+K_0))$. Concentration of $z$ and its bounded fourth moment give mean-square convergence of the normalized radii. Write $c_j=\sigma\prod_i F_{j^2,i}$ for $j=a,r$. Both outputs are spherical. Matching directions reduces transport to matching radii, and the normalized target radii converge in squared transport to equal atoms at $a,b$. Thus the limiting costs are $L(c_a)$ and $L(c_r)$ from Theorem~\ref{thm:budget}. Since $0<c_a<c_r$ and $c_a+c_r\le a+r<a+b$, the adaptive cost exceeds the time-only cost by $(c_r-c_a)(a+b-c_a-c_r)>0$.

\paragraph{Refinement at fixed dimension.}
The time-only endpoint scale lies between the Euler product and $r$, so it tends to $r$. For each source draw the uniform coefficient bound confines the adaptive states to a compact ball. The field is smooth and the internal perturbation in time and state tends uniformly to zero there. Uniform continuity gives an $o(1)$ change of velocity. The exact path has a uniform $o(h_i)$ first-order remainder. With $K_1$ a Lipschitz constant on a compact neighborhood of both paths, the errors therefore obey $e_{i+1}\le(1+K_1h_i)e_i+\eta h_i,\quad e_0=0,\quad \eta\to0$.
Iteration bounds the final error by $\eta e^{K_1}$. The coefficient bound times $\|Z\|$ supplies an integrable square envelope. Coupling by the common initial draw yields convergence in $W_2$ to the exact adaptive law $M$. The time-only limit $G_r$ differs from $M$, giving the claimed strict comparison. For positive steps summing to one, $\max h_i^2\le\sum h_i^2\le\max h_i$, so either mesh criterion gives this refinement.
\end{proof}

\paragraph{Where the comparison changes.}
We propagate normalized source chi quantiles, sort absolute endpoint radii and match the balanced target quantiles. The numerical rows use 32,768 equally weighted quantile midpoints. All winner comparisons agree at 8,192. The limit uses the product formula. Each pair of columns compares the exact adaptive and time-only fields at the same number of evaluations.
\begin{center}\small
\begin{tabular}{@{}lrrrrrrrr@{}}\toprule
&\multicolumn{2}{c}{2 calls}&\multicolumn{2}{c}{4 calls}&\multicolumn{2}{c}{8 calls}&\multicolumn{2}{c}{16 calls}\\
\cmidrule(lr){2-3}\cmidrule(lr){4-5}\cmidrule(lr){6-7}\cmidrule(lr){8-9}
$d$ & Adaptive & Time & Adaptive & Time & Adaptive & Time & Adaptive & Time\\\midrule
128 & .413978 & .167798 & .258522 & .173030 & .013273 & .175132 & .006814 & .175488\\
2,048 & .415152 & .187058 & .378758 & .193019 & .242107 & .195374 & .040159 & .195772\\
65,536 & .415489 & .192570 & .379427 & .198740 & .362457 & .201168 & .300109 & .201578\\
1,048,576 & .415543 & .193467 & .379536 & .199671 & .362593 & .202111 & .360744 & .202522\\
Limit & .415561 & .193766 & .379572 & .199981 & .362638 & .202425 & .360791 & .202837\\\bottomrule
\end{tabular}
\end{center}
At $d=2048$, increasing the budget from eight to sixteen calls reverses the ranking. A grid chosen as a function of $d$ falls outside the fixed-partition limit. The midpoint calculation leaves its optimal growing budget open.

\subsection{Pooled versus groupwise evaluation}\label{app:choice}
Pooled sampling is the goal when a user wants draws from the conditional law given all available information. A different evaluation arises if a service has to return one distribution at the same input across acquisition settings, and performance is assessed against each setting's reference law before aggregation. Pooling the reference data first can hide a discrepancy that is visible within either setting. The weights $\pi_j$ define the population of settings. Separately, $\lambda$ controls the relative importance of the two scoring procedures. No particular value of $\lambda$ is required by flow matching.

\begin{corollary}[Objective choice]\label{cor:trade}
Under Theorem~\ref{thm:adaptive} with exact integration, score by $L_\lambda=(1-\lambda)D_d+\lambda J_d$ for $0\le\lambda\le1$. Adaptation wins below $\lambda^*=r/(r+\bar s)$, ties there and loses above. Over all endpoint laws, $\inf_H L_\lambda(H)=\lambda J_*+\lambda(1-\lambda)D_d(G_{\bar s})$.
\end{corollary}

\paragraph{Proof of Corollary~\ref{cor:trade}, pairwise comparison.}
Retain the notation of Theorem~\ref{thm:adaptive}. For any $b>0$, the Gaussian scaling identity in Appendix~\ref{app:adaptive} and the common second moment $dr^2$ of $M$ and $G_r$ give
\[
 \frac{W_2^2(M,G_b)-W_2^2(G_r,G_b)}{d}
 = 2b\left(r-\frac{C(M)}d\right).
\]
At $b=r$ the left side is $D_d(G_r)$. At $b=\bar s$ it equals $J_d(M)-J_d(G_r)$ by Eq.~\eqref{eq:barygap}. Dividing, using $D_d(G_r)>0$ for distinct scales and nondegenerate weights, gives $J_d(M)-J_d(G_r)=\frac{\bar s}{r}D_d(G_r)$.
Since $D_d(M)=0$, the difference of the two weighted scores is
\begin{equation}
 L_\lambda(M)-L_\lambda(G_r)=
 \left[\lambda\frac{\bar s}{r}-(1-\lambda)\right]D_d(G_r).
 \label{eq:tradeoff}
\end{equation}
The coefficient is strictly increasing in $\lambda$ and vanishes at $\lambda^*=r/(r+\bar s)$. Because $r>\bar s>0$, the threshold lies in $(1/2,1)$ and is independent of $d$ and $\sigma$. This compares the endpoints of the two regression optima. We optimize over output laws separately below.

\paragraph{Numerical check.} At the scales in Table~\ref{tab:capmain}, $\bar s=.52409351$, $r=.67450018$, $\bar s/r=.77701018$ and $\lambda^*=.56274298$. At $d=128$ the pooled cost of the time-only optimum is $.17554064$ per coordinate. The adaptive optimum has zero pooled cost and an additional groupwise cost of $.13639686$. Thus it wins at equal weighting of the two scores but loses when the groupwise weight is $.75$. The script \texttt{check\_tables.py} independently evaluates $D_d(G_r)$ from the ordered radial quantiles of $M$ and $G_r$ and checks Eq.~\eqref{eq:tradeoff}.

\paragraph{Optimizing the score over endpoint laws.} To complete the proof of Corollary~\ref{cor:trade}, Eq.~\eqref{eq:barygap} gives $L_\lambda(H)=\lambda J_*+ \frac{(1-\lambda)W_2^2(H,M)+\lambda W_2^2(H,G_{\bar s})}{d}$.
Apply the two-point argument to $M,G_{\bar s}$ with weights $1-\lambda,\lambda$. For each coupling $(U,V)$, the common output $(1-\lambda)U+\lambda V$ has weighted squared cost at most $\lambda(1-\lambda)\E\|U-V\|^2/d$ above $\lambda J_*$. Taking the infimum matches the two-point lower bound. This gives the displayed value even if one uses only a minimizing sequence. An optimal coupling gives an optimal interpolated law.

\paragraph{Optimizing within the time-only class.} In this paragraph write $b_\star=C(M)/d$, with $C$ defined in Appendix~\ref{app:adaptive}. All $G_b$, $b>0$, are attainable with the time-only gain $\dot q_b/q_b$ using the scale convention of Section~\ref{sec:main_geometry}. Conversely, for scalar gain $q$ continuous in elapsed time, the derivative of $\exp(-\int_0^x q(u)\,\dd u)Y_{1-x}$ vanishes. Thus the terminal law is Gaussian with positive scale $\sigma\exp(\int_0^1 q(u)\,\dd u)$. Gaussian scaling gives $D_d(G_b)=r^2+b^2-2b{b_\star},\quad J_d(G_b)=J_*+(b-\bar s)^2$.
We show $\bar s<b_\star<r$. The upper bound follows from $b_\star=r-D_d(G_r)/(2r)$ and strict positivity of $D_d(G_r)$. For the lower bound consider the coupling $(s_I Z,rZ)$ with independent label and standard Gaussian. Take two independent copies and swap their second coordinates exactly when the sum of the two costs decreases. The event is symmetric in the copies, so either selected second coordinate still has law $G_r$, and both first coordinates are unchanged. Write $a=s_0$, $B=s_1$. For labels $0,1$ and inputs $ty,y$ with $y\ne0$ and $1<t<B/a$, the cost decreases by $2r(t-1)(B-at)\|y\|^2>0$. By continuity and full Gaussian support the decrease occurs with positive probability. The two output pairs have the same law by symmetry. Hence $D_d(G_r)<p(a-r)^2+(1-p)(B-r)^2=2r(r-\bar s)$, proving the lower bound.

For $c=(1-\lambda)b_\star+\lambda\bar s>0$, substitution gives $L_\lambda(G_b)-L_\lambda(G_c)=(b-c)^2$. In particular $G_{b_\star}$ strictly improves both $D_d$ and $J_d$ over $G_r$. At $d=128$, ${b_\star}=r-D_d(G_r)/(2r)=.54437$. The score pair $(D_d,J_d)$ changes from $(.17554,.20290)$ at $G_r$ to $(.15861,.18069)$ at $G_{b_\star}$. The time-only regression optimum is therefore suboptimal for every weighted endpoint score in this family, even though it beats the adaptive regression optimum for sufficiently large $\lambda$.

\subsection{Conditional transport with an unobserved acquisition setting}\label{app:conditional}
\begin{corollary}[Conditional transport]\label{cor:shift}
Let $S=X+s_I E$ for independent observation $X$, label $I$ and standard Gaussian $E$. With source $X+\sigma Z$ for independent $Z\sim G_1$, Theorems~\ref{thm:separation}--\ref{thm:boundedlog} and~\ref{thm:adaptlimit}, together with Corollary~\ref{cor:trade}, hold under their respective hypotheses conditional on $X=x$ after centering by $x$.
\end{corollary}
\begin{proof}[Proof of Corollary~\ref{cor:shift}]
Let $X\in\R^d$ have any finite-second-moment law. Draw a group $I$ with probabilities $\pi_j$ independently of $X$, and take $E,Z$ to be independent standard Gaussian vectors independent of $(X,I)$. Let $S=X+s_I E$. The predictor observes $X$, time and state. An evaluator can additionally use $I$. Let $\nu$ be the product law of $(I,Z,E)$ and define $K(x,\cdot)$ by pushing $\nu$ forward under $(i,z,e)\mapsto(i,x+\sigma z,x+s_i e)$. Joint measurability makes $K$ a probability kernel. Integrating it over the law of $X$ gives the joint law with the observation by the product integral formula. This specifies a version even at null observations. Under $K(x,\cdot)$ the targets are $Q_j^x=\mathcal N(x,s_j^2I_d)$ and the source is $\mathcal N(x,\sigma^2 I_d)$ in both groups. All the weights $\Pr(I=j\mid X=x)=\pi_j$ remain fixed. The straight restoration path and its sampled velocity satisfy $z_t=Y_t-x=(1-t)s_I E+t\sigma Z,\quad U=\sigma Z-s_I E $.
Thus the centered conditional problem agrees with the one in Theorems~\ref{thm:separation}--\ref{thm:adaptive}. More precisely, a centered field $f(z,t)$ produces $v(y,x,t)=f(y-x,t)$ with exactly the same conditional velocity risk. Its ODE solutions translate by $x$. For the balanced Euler family let $F_i$ be the scalar step factor evaluated at $\|y_i-x\|/\sqrt d$. The translated update $y_{i+1}=y_i+(F_i-1)(y_i-x)$ gives $y_{i+1}-x=F_i(y_i-x)$. Starting at $x+\sigma Z$, induction yields the translated output at every step, including the one-call tie at $x$. This includes the time-only and fully adaptive endpoints of the blend. For any deterministic sequence of observations $x_d$, the conditional costs thus equal the centered costs dimension by dimension. The fixed-budget ordering, power-grid limits, critical-ratio curve, and logarithmic necessity and sufficiency follow with precisely their original grid and weight hypotheses. Translation is an isometry for $W_2$, so all endpoint scores and Eq.~\eqref{eq:tradeoff} transfer pointwise in $x$ and after averaging conditional scores over $X$. For the infimum over output laws, translation by $x$ sends every finite-second-moment competitor to another such law since $\|x+z\|^2\le2\|x\|^2+2\|z\|^2$. Translation by $-x$ gives the inverse, so the two sets of attainable scores coincide. An observation-dependent time-only gain $a(x,t)$ has the same optimum for every $x$. These claims concern averaging conditional scores, not evaluating the unconditional law after discarding $X$.
\end{proof}

\paragraph{A single posterior gate.} The log odds in Appendix~\ref{app:adaptive} yield
\[
 \alpha_t=\log\frac{1-p}{p}+d\log\frac{q_0}{q_1},\qquad
 \beta_t=\tfrac12(q_0^{-2}-q_1^{-2}),\qquad
 m(z,t)=a_0+(a_1-a_0)\operatorname{sigmoid}(\alpha_t+\beta_t\|z\|^2).
\]
The state energy $\|z\|^2$ is sufficient to compute the posterior weight. At $t=1$ it conveys no information about $I$ because $q_0=q_1=\sigma$. At interior times the posterior can depend strongly on radius. The scalar gate can be broadcast over coordinates. In Table~\ref{tab:main_interfaces}, GatedAffine realizes the desired velocity given the three outputs $a_0z$, $(a_1-a_0)z$ and the broadcast log odds. DualProduct realizes $m(z,t)(y-x)$ with gains $-m$ on $x$ and $m$ on $y$. At $x=0$ the same field is StateProduct. These are exact interface identities given the specified features. They do not assert that a fixed neural trunk computes those features exactly or that training recovers the optimal gain.

\paragraph{Why the two observation models must be distinguished.}
The experiment with known noise levels in Eq.~\eqref{eq:posterior} instead uses independent standard Gaussian $S,E$ and $X=S+\tau_I E$. With equal prior weights the high-noise posterior at zero is
\[
 \Pr(I=1\mid X=0)
 =\frac{\eta_d}{1+\eta_d},\qquad
 \eta_d=\left(\frac{1+\tau_0^2}{1+\tau_1^2}\right)^{d/2}.
\]
For $(\tau_0,\tau_1)=(.1,3)$ this probability equals approximately $.2412$, $1.0405\times10^{-4}$, $1.1726\times10^{-16}$ and $1.8905\times10^{-64}$ at $d=1,8,32,128$. The equal weighting in the centered comparison is a controlled choice under this observation model. Table~\ref{tab:full_data} uses the natural scalar observation distribution. In Corollary~\ref{cor:shift}, equal prior weights instead give equal conditional weights for all $x$, so the balanced example holds without reweighting or selecting a special observation. None of these analytical constructions trains an additional network.

\paragraph{What can be represented with the label?} In the known-noise model the conditional mean is $\mu_j=x/(1+\tau_j^2)$ and the variance per coordinate is $s_j^2=\tau_j^2/(1+\tau_j^2)$. Write $M_t=(1-t)\mu_j+tx$. The exact conditional field $\dot M_t+a_j(y-M_t)$ can expose the two slopes in StateAffine. A finite affine--SiLU direct network is Lipschitz in the metadata for fixed input encoding, and cannot match unequal conditional slopes on the entire unbounded state axis. It can still approximate on compact domains (Appendix~\ref{app:construct}). This experiment studies label-aware fitting and a positive contrast cap, distinct from the common-field restriction in the two corollaries.

\subsection{Intervening on the first state of learned radial flows}\label{app:learnradial}
\paragraph{Question.} Theorem~\ref{thm:budget} predicts a specific failure. A common first Euler step places the state too far inside the narrow component. The posterior gain then propagates that initial displacement differently from a time-only gain. We test the prediction by fitting both classes to the very same mixture used in Table~\ref{tab:eulermain}, changing only the state supplied at the second query, and keeping each trained function fixed thereafter. We use elapsed time $x$ throughout this test. It is separate from the label-aware conditional witness in Appendix~\ref{app:witness} and the nine corruption laws in Appendix~\ref{app:native}.

\paragraph{Networks.} For each $d\in\{8,128,2048\}$ and seed in $\{13,37,71\}$ we fit two scalar StateProduct gains with identical initialization, sampled batches and update counts. The field in elapsed time is $g_\theta y$. For $R=\|y\|/\sqrt d$ let
\[
 g_\theta=2x-1+x(1-x)F_\theta(2x-1,z),\qquad
 z_{\rm T}=0,\qquad
 z_{\rm A}=\operatorname{arsinh}\!\left(\sqrt{d/2}\left[R^2/C_{\widehat r}^2(x)-1\right]\right).
\]
Here $\widehat r^2$ is the sample mean of $\|S\|^2/d$ on 8192 separate draws. The normalization uses the known interpolation and an empirical second moment. Both networks have two width-32 tanh layers with biases and an affine scalar readout. The endpoint factors encode the two known boundary slopes, so both have exactly the same first Euler state. Only A receives radial information. Neither network receives a label, component scale, posterior probability or target gain as an input. Both see the time. These are purpose-built restrictions of one interface, with a fixed radial feature in A. They do not model an unrestricted image network.

\paragraph{Training from sampled pairs.} Draw $x$ uniformly. Given the unobserved component scale $b$ write $Y=xS+(1-x)\sigma Z$ and $V=S-\sigma Z$. For $H=\langle V,Y\rangle/\|Y\|^2$, the per-coordinate loss is $d^{-1}\|g_\theta Y-V\|^2 = R^2(g_\theta-H)^2+d^{-1}\|V-HY\|^2$.
The second term has zero parameter gradient. To sample the first term without materializing vectors we use independent $U\sim\chi^2_d$ and $G\sim\mathcal N(0,1)$ and draw $R^2=C_b^2(x)U/d,\quad H=g_b(x)+\frac{b\sigma G}{C_b(x)\sqrt{dR^2}} $.
This is exact because conditional on $Y,b,x$, $V$ has mean $g_bY$ and covariance $b^2\sigma^2 I_d/C_b^2$. The component is used to simulate data only. In particular the training response remains noisy. We use 6000 Adam updates with batches of 512, moments $(.9,.999)$, denominator $\sqrt{v_t}+10^{-8}$ on uncorrected second moments and bias correction in the step size. The learning rate follows a cosine from $.003$ to $.0001$. Each entry uses the final iterate. Training and evaluation use float64. All 18 fitted networks and the empirical scales are included.

\paragraph{Evaluation.} We estimate excess field MSE $d^{-1}\E\|g_\theta Y-gY\|^2$ against the exact posterior field $gY$ on $2^{17}$ fresh draws per seed, paired across T and A. This differs from the projected noisy loss used in optimization. Endpoint columns give normalized squared Wasserstein costs against the pooled target. We apply the numerical radial map to $2^{15}$ midpoint source quantiles, sort absolute final radii and pair with exact target radii obtained by 56 bisections. Sorting allows nonmonotone learned maps. Spherical symmetry is preserved even by a negative multiplier. The maximum cost change from $2^{13}$ nodes across the learned and analytical controls is below $.000021$. All costs below are three-seed averages. The analytic rows use the same finite evaluation procedure as the learned rows. The last column substitutes the exact first marginal at $x=1/4$ and then uses the three remaining Euler steps.
\begin{center}\small
\begin{tabular}{@{}rlrrrrrrr@{}}\toprule
$d$ & Gain & Excess MSE & 2 calls & 4 calls & 8 calls & 16 calls & 32 calls & Exact start at $1/4$\\\midrule
8 & T & 0.08143 & 0.17727 & 0.11591 & 0.10354 & 0.10385 & 0.10604 & 0.10287\\
8 & A & 0.00043 & 0.33942 & 0.12016 & 0.03520 & 0.00933 & 0.00214 & 0.04057\\
8 & Exact T & 0.08143 & 0.17763 & 0.11588 & 0.10356 & 0.10381 & 0.10596 & 0.10285\\
8 & Exact A & 0.00000 & 0.34476 & 0.11102 & 0.03587 & 0.01084 & 0.00321 & 0.03406\\
128 & T & 0.10989 & 0.20862 & 0.16279 & 0.15932 & 0.16451 & 0.16927 & 0.14183\\
128 & A & 0.00005 & 0.43356 & 0.37994 & 0.20666 & 0.08891 & 0.03780 & 0.07004\\
128 & Exact T & 0.10989 & 0.20890 & 0.16275 & 0.15931 & 0.16444 & 0.16916 & 0.14181\\
128 & Exact A & 0.00000 & 0.43408 & 0.34350 & 0.16617 & 0.07217 & 0.03181 & 0.02357\\
2048 & T & 0.11442 & 0.21847 & 0.17725 & 0.17646 & 0.18309 & 0.18860 & 0.14368\\
2048 & A & 0.00008 & 0.43492 & 0.40600 & 0.36368 & 0.19999 & 0.09425 & 0.02183\\
2048 & Exact T & 0.11441 & 0.21853 & 0.17719 & 0.17648 & 0.18311 & 0.18862 & 0.14364\\
2048 & Exact A & 0.00000 & 0.43467 & 0.40612 & 0.33390 & 0.18253 & 0.08620 & 0.01659\\
\bottomrule\end{tabular}
\end{center}

\paragraph{Interventions on the first marginal.}
At $h=1/4$ use the original source direction and radial quantile $u$. Euler supplies $(1-h)\sigma F_{\chi_d}^{-1}(u)/\sqrt d$. The covariance control replaces the prefactor by $C_r(h)$, giving a Gaussian with the correct covariance. The exact control uses the quantile of the mixture of $C_{s_j}(h)\chi_d/\sqrt d$. This is the true intermediate law along the chosen path. The diagnostic supplies oracle distributional information and is excluded from sampler comparisons at equal cost. The next three physical times, coefficients and network weights are unchanged.

To measure the response at that first interior node, define $I=(g_\theta-g_{s_0})/(g_{s_1}-g_{s_0})$ at $h$. At the optimal adaptive gain $I$ equals the broad posterior. A learned $I$ can fall outside $[0,1]$, so we leave it unclipped and do not treat it as a probability. Write $p$ for the mean true posterior at the supplied state and $q$ for the eventual fraction of output radii above $(s_0+s_1)/2$. The latter measures location at finite dimension and need not equal a latent class probability. Below we show the two starts for A and the third control for its final mass.
\begin{center}\small
\begin{tabular}{@{}rrrrrrrr@{}}\toprule
 &\multicolumn{3}{c}{First Euler state}&\multicolumn{3}{c}{Exact marginal}&Covariance\\
\cmidrule(lr){2-4}\cmidrule(lr){5-7}\cmidrule(l){8-8}
$d$ & $p$ & Mean $I$ & $q$ & $p$ & Mean $I$ & $q$ & $q$\\\midrule
8 & .4460 & .4206 & .2117 & .5000 & .4748 & .3433 & .3487\\
128 & .1155 & .1345 & .0196 & .5000 & .5105 & .4071 & .3300\\
2048 & .0000 & $-.0041$ & .0000 & .5000 & .4968 & .4989 & .0181\\\bottomrule
\end{tabular}
\end{center}
The effect on the final cost depends on the full intermediate law. Each pair of columns gives mean $D_d$ at four steps for the same three fitted pairs under the indicated first-state distribution.
\begin{center}\small
\begin{tabular}{@{}rrrrrrr@{}}\toprule
&\multicolumn{2}{c}{Euler}&\multicolumn{2}{c}{Covariance}&\multicolumn{2}{c}{Exact marginal}\\
\cmidrule(lr){2-3}\cmidrule(lr){4-5}\cmidrule(l){6-7}
$d$ & T & A & T & A & T & A\\\midrule
8 & .116 & .120 & .107 & .040 & .103 & .041\\
128 & .163 & .380 & .159 & .122 & .142 & .070\\
2048 & .177 & .406 & .175 & .354 & .144 & .022\\\bottomrule
\end{tabular}
\end{center}
For $d=2048$ the ordinary mean posterior is about $3.9\times10^{-12}$. Supplying the exact marginal changes the learned gain index by about $.501$. The time-only gain is unchanged at this query by construction. The cost ordering flips on all nine pairs under the exact intervention, and on six under the covariance intervention. At $d=8$ the exact population ranking at four calls differs from the learned one. At $d=128$ the adaptive cost after the intervention still exceeds its analytical counterpart by $.04647$. The observed direction of the effect is more stable than its magnitude.

\paragraph{Partial adaptation with fitted gains.} At each step evaluate $(1-w)g_{\rm T}+wg_{\rm A}$ at the same current state using the two trained networks from the same seed. The following sweep uses ordinary uniform Euler from the common source. No network is refitted and no oracle correction is used. The maximum cost change between the two resolutions for the learned blends and covariance controls is below $.000004$.
\begin{center}\small
\begin{tabular}{@{}rrrrrrr@{}}\toprule
$d$ & Euler steps & $0$ & $.25$ & $.50$ & $.75$ & $1$\\\midrule
8 & 4 & 0.11591 & 0.09514 & 0.08572 & 0.09570 & 0.12016\\
8 & 8 & 0.10354 & 0.07233 & 0.04271 & 0.02828 & 0.03520\\
8 & 16 & 0.10385 & 0.07196 & 0.03742 & 0.01296 & 0.00933\\
128 & 4 & 0.16279 & 0.20715 & 0.27076 & 0.33125 & 0.37994\\
128 & 8 & 0.15932 & 0.15179 & 0.17001 & 0.19026 & 0.20666\\
128 & 16 & 0.16451 & 0.09708 & 0.08154 & 0.08255 & 0.08891\\
2048 & 4 & 0.17725 & 0.22008 & 0.28634 & 0.35249 & 0.40600\\
2048 & 8 & 0.17646 & 0.20112 & 0.26528 & 0.32408 & 0.36368\\
2048 & 16 & 0.18309 & 0.18285 & 0.19475 & 0.19741 & 0.19999\\
\bottomrule\end{tabular}
\end{center}
Interior weights use two network calls per step on a common trajectory. The endpoints use one. We hold the step count fixed to isolate partial adaptation. The finite-grid minimum depends on the fitted functions. For example at $d=128$ the lowest tested cost at eight steps is $.15179$ at $w=.25$. The exact population comparison in Appendix~\ref{app:partial} gives $.09415$ at $.5$. The learned gains need not satisfy the uniform approximation or envelope assumptions in Appendix~\ref{app:fulladapt}. This finite experiment tests the proposed failure mechanism under an imposed radial architecture. It neither establishes asymptotic complexity for neural networks nor explains the gain of an unrestricted head on other tasks.

\paragraph{Where the preferred weight moves.} Let $D^{\rm pop}_N(w)$ use the exact blended field and $D^{\rm fit}_N(w)$ average over the three fitted pairs. The difference $R_N(w)=D^{\rm fit}_N(w)-D^{\rm pop}_N(w)$ measures how fitting changes the endpoint cost on the chosen mesh, including the effect of evaluating later gains on a perturbed trajectory. Comparing $R_N$ across budgets tests whether that change is constant. At $d=128$, the entries below use the uniform-grid costs in Appendix~\ref{app:partial} and the table above.
\begin{center}\small
\begin{tabular}{@{}lrrrrr@{}}\toprule
Weight $w$ & 0 & .25 & .50 & .75 & 1\\\midrule
$D^{\rm pop}_8$ & .15931 & .12380 & .09415 & .14309 & .16617\\
$D^{\rm fit}_8$ & .15932 & .15179 & .17001 & .19026 & .20666\\
$R_8$ & .00001 & .02799 & .07586 & .04717 & .04049\\\bottomrule
\end{tabular}
\end{center}
Increasing $w$ from $.25$ to $.5$ saves $.02965$ in the population calculation. The fitting difference grows by $.04787$, reversing that improvement to a loss of $.01822$. At $w=1$ the difference is $.03644$ at four steps and $.01674$ at sixteen. This dependence on step count cautions against treating the fitting difference as a solver-independent regression error. A decomposition into pure approximation and integration losses would require an exact flow for each fitted network.

\paragraph{Independent sample check.} For each fitted pair we additionally draw 8192 fresh full vectors, form the actual sampled velocity $S-\sigma Z$ and measure the full per-coordinate CFM loss including the orthogonal residual. Independently, we use 32,768 new radii from each of the initial, target and oracle intermediate laws. We pair the sorted terminal and target radii. All nine pairs retain lower sampled loss for A, higher four-step Euler cost for A and lower cost for A after the intervention. For $d=8,128,2048$ the three-seed mean losses (T, A) are $(.5163,.4366),(.5131,.4029),(.5138,.3994)$. The corresponding four-step A costs are $.1192,.3801,.4050$ without and $.0402,.0680,.0223$ with the population first marginal. This resampling checks the radial study only. The restoration comparison uses the shared panels in Appendix~\ref{app:joint}.

\subsection{Separating the second query from the grid choice}\label{app:learnmesh}
We evaluate all 18 fitted gains in Appendix~\ref{app:learnradial}. The following exploratory comparisons ask whether either use of the first state explains the reversal and whether changes that require no target quantiles also reverse it. They hold the trained parameters fixed.

\paragraph{Two uses of one radius.} Let $U$ be the numerical radius after one uniform step and $V$ the exact marginal radius at the same source percentile. At the second query write the resulting radius as $R[1+g_\theta(1/4,H)/4]$. Euler uses $(R,H)=(U,U)$. Gain only uses $(U,V)$, state only uses $(V,U)$ and full replacement uses $(V,V)$. Later queries use the actual resulting state. The time-only gain ignores $H$, giving two exact control equalities in Table~\ref{tab:splitprobe}. The interventions use oracle information and affect all subsequent states. They isolate two inputs at one query, without decomposing the final cost into independent effects.

\begin{center}
\begin{minipage}{.94\linewidth}
\centering\small
\captionsetup{type=table}
\caption{Four uniform Euler calls. T and A give mean $D_d$ over three matched seeds. W counts pairs won by A. Mass is the mean fraction of A radii above $(s_0+s_1)/2$ on the quadrature grid.}\label{tab:splitprobe}
\begin{tabular}{rlrrrr}\toprule
$d$ & Intervention & T & A & W & Mass\\\midrule
8 & Euler & .11591 & .12016 & 0 & .21171\\
8 & Gain only & .11591 & .09712 & 3 & .24342\\
8 & State only & .10287 & .05591 & 3 & .31095\\
8 & Both & .10287 & .04057 & 3 & .34327\\
128 & Euler & .16279 & .37994 & 0 & .01959\\
128 & Gain only & .16279 & .24127 & 0 & .15307\\
128 & State only & .14183 & .33116 & 0 & .06942\\
128 & Both & .14183 & .07004 & 3 & .40711\\
2048 & Euler & .17725 & .40600 & 0 & .00000\\
2048 & Gain only & .17725 & .37904 & 0 & .00000\\
2048 & State only & .14368 & .39871 & 0 & .00000\\
2048 & Both & .14368 & .02183 & 3 & .49886\\
\bottomrule\end{tabular}
\end{minipage}
\end{center}
At $d=128$ and $2048$, neither isolated substitution reverses any pair. Full replacement reverses all six. At $d=2048$, only the joint substitution restores detectable broad mass ($.499$). Its cost reduction is $.38417$ compared with $.02696+.00729=.03425$ for the sum of the isolated reductions. The difference reflects interaction over the ensuing rollout. At $d=8$ either change suffices and the exact adaptive field already wins at four steps. Thus fitting can change the sign of the comparison at finite dimension.

\paragraph{Ordinary solvers at fixed cost.} We give each method $N$ network calls. Euler uses $x_i=i/N$, $(i/N)^2$ or $S_d^{-1}(i S_d(1)/N)$ from Eq.~\eqref{eq:logmesh}. Explicit midpoint uses $N/2$ uniform steps. None of these four methods uses an exact marginal at inference. We vary $N$ independently of the sufficient asymptotic prescription in Theorem~\ref{thm:log}.
\begin{center}
\begin{minipage}{\linewidth}
\centering\small
\captionsetup{type=table}
\caption{Changing the solver for learned gains. Entries are mean costs and counts of paired A wins out of three, with the same conventions as Table~\ref{tab:splitprobe}.}\label{tab:learnmesh}
\setlength{\tabcolsep}{3pt}
\begin{adjustbox}{max width=\linewidth}
\begin{tabular}{@{}rr*{4}{rrr}@{}}\toprule
&&\multicolumn{3}{c}{Uniform Euler}&\multicolumn{3}{c}{Quadratic Euler}&\multicolumn{3}{c}{Constructed Euler}&\multicolumn{3}{c}{Midpoint}\\
\cmidrule(lr){3-5}\cmidrule(lr){6-8}\cmidrule(lr){9-11}\cmidrule(l){12-14}
$d$&$N$&T&A&W&T&A&W&T&A&W&T&A&W\\\midrule
8 & 4 & .11591 & .12016 & 0 & .12441 & .10674 & 3 & .11521 & .09267 & 3 & .10794 & .01034 & 3\\
8 & 8 & .10354 & .03520 & 3 & .10477 & .03407 & 3 & .10348 & .02798 & 3 & .10961 & .00099 & 3\\
8 & 16 & .10385 & .00933 & 3 & .10337 & .00904 & 3 & .10389 & .00720 & 3 & .10977 & .00071 & 3\\
8 & 32 & .10604 & .00214 & 3 & .10547 & .00208 & 3 & .10608 & .00160 & 3 & .10979 & .00061 & 3\\
128 & 4 & .16279 & .37994 & 0 & .16813 & .35515 & 0 & .16351 & .34006 & 0 & .17270 & .28837 & 0\\
128 & 8 & .15932 & .20666 & 0 & .15866 & .17221 & 0 & .15916 & .15193 & 3 & .17538 & .05195 & 3\\
128 & 16 & .16451 & .08891 & 3 & .16300 & .06687 & 3 & .16423 & .06013 & 3 & .17567 & .00987 & 3\\
128 & 32 & .16927 & .03780 & 3 & .16816 & .02707 & 3 & .16908 & .02484 & 3 & .17570 & .00348 & 3\\
2048 & 4 & .17725 & .40600 & 0 & .18156 & .42652 & 0 & .17986 & .42254 & 0 & .19261 & .37839 & 0\\
2048 & 8 & .17646 & .36368 & 0 & .17524 & .25572 & 0 & .17557 & .23137 & 0 & .19545 & .26355 & 0\\
2048 & 16 & .18309 & .19999 & 0 & .18127 & .10968 & 3 & .18187 & .09877 & 3 & .19576 & .06666 & 3\\
2048 & 32 & .18860 & .09425 & 3 & .18733 & .05099 & 3 & .18776 & .04647 & 3 & .19579 & .02176 & 3\\
\bottomrule\end{tabular}
\end{adjustbox}
\end{minipage}
\end{center}
At $d=128$ and eight calls, A improves over uniform Euler on the quadratic grid but still loses to T. On the constructed grid it wins all three pairs. At $d=2048$ and 16 calls that grid reduces A's mean cost by $50.6\%$, though midpoint improves further. At eight calls it beats midpoint for A but both still lose to their respective T. At four calls it worsens A relative to uniform Euler. These outcomes support the role of early resolution in a model supplied with a radial statistic. They neither demonstrate that a general network learns this statistic nor estimate an asymptotic rate from three dimensions.

\paragraph{Numerical checks.} We use common source and target percentiles, sorting final radii before comparing with the target. The maximum absolute change in any of 342 costs relative to 32,768 nodes was $6.79\times10^{-5}$ at 4096 nodes and $1.44\times10^{-5}$ or less at 16,384. All 90 overlapping scores agree within $10^{-10}$ with Appendix~\ref{app:learnradial}.

\paragraph{Which comparison favors the constructed grid?}
For A we compare methods within each of three dimensions, four call budgets ($4,8,16,32$) and three seeds. The constructed Euler grid beats uniform Euler in 33/36 cases and quadratic Euler in 36/36. Median reductions $100(1-D_{\rm constructed}/D_{\rm comparator})$ are $26.11\%$ and $10.36\%$. Uniform explicit midpoint takes half as many steps at the same number of network queries and beats constructed Euler in 33/36. All three exceptions occur at $d=2048,N=8$. Averaging seeds first gives 11/12, 12/12 and 11/12 wins respectively in the same directions. At $d=128,N=8$ the four costs for A are $.20666$ (uniform), $.17221$ (quadratic), $.15193$ (constructed) and $.05195$ (midpoint). Resolving the early interval improves Euler performance here, while the best tested rule also depends on the update formula. The same fitted gains contribute to multiple budgets.

\subsection{Separating the grid from the update formula}\label{app:gridstudy}
We cross three grids with two update rules on the same fitted A and T fields. For $K$ calls, Euler uses $N=K$ intervals and explicit midpoint uses $N=K/2$. Each midpoint stage is halfway through its interval in elapsed time. The constructed grid spaces $S_d(x)$ equally. The shifted-log grid spaces $\log(1+x/\delta)$ equally (Corollary~\ref{cor:shiftlog}). All six comparisons below use 16,384 midpoint quantiles of the source and mixture radius distributions and average costs over seeds. A win means strictly smaller $D_d$ for A than T within a seed.
\begin{center}
\begin{minipage}{.86\linewidth}\small
\noindent\textbf{Eight calls at $d=2048$.} The ordering changes with grid choice for midpoint alone.
\par\smallskip\centering
\begin{tabular}{@{}lrrrrrr@{}}\toprule
&\multicolumn{3}{c}{Euler}&\multicolumn{3}{c}{Explicit midpoint}\\
\cmidrule(lr){2-4}\cmidrule(l){5-7}
Grid&A&T&A wins&A&T&A wins\\\midrule
Uniform&.363684&.176461&0/3&.263548&.195453&0/3\\
Constructed&.231370&.175573&0/3&.095292&.194704&3/3\\
Shifted log&.225902&.175607&0/3&.084276&.194195&3/3\\\bottomrule
\end{tabular}
\end{minipage}
\end{center}
The shifted logarithm reduces the mean adaptive midpoint cost by $68.0\%$ relative to uniform steps. The corresponding time-only cost changes by less than $1\%$. At these weights and budgets the grid interacts strongly with the information used by the gain.
\begin{center}\small
\begin{tabular}{@{}llrrr@{}}\toprule
& & &\multicolumn{2}{c}{Median reduction (\%)}\\
\cmidrule(l){4-5}
Method for A&Comparator for A& Wins &4,096 nodes&16,384 nodes\\\midrule
Shifted-log Euler&Constructed Euler&36/36&3.19&3.19\\
Constructed midpoint&Uniform midpoint&35/36&23.95&23.95\\
Shifted-log midpoint&Constructed midpoint&33/36&4.84&5.47\\\bottomrule
\end{tabular}
\end{center}
The nine A fits each contribute four budgets. The win counts agree at both resolutions. Small absolute costs make relative differences sensitive to quadrature. The largest absolute change in an A cost is below $6.80\times10^{-5}$. The shifted logarithm is a strong finite-budget comparator even though it fails the population Euler consistency requirement at $N\sim c\log d$. The growing-budget behavior of explicit midpoint is a separate question.

\paragraph{Simple midpoint schedules.}
As a sensitivity check, apply three additional transforms to $u=i/N$ with $N$ midpoint intervals. The table compares all six schedules at $d=2048$ and eight evaluations, using 16,384 quantiles. The final column counts the smallest A cost among all six at each of 36 fit--budget pairs.
\begin{center}\small
\begin{tabular}{@{}lrrrr@{}}\toprule
Grid & A & T & A wins against T & Best for A across panel\\\midrule
Uniform &.263548&.195453&0/3&0/36\\
$(1-\cos(\pi u))/2$ &.162066&.194937&3/3&0/36\\
$u^2$ &.123508&.194509&3/3&9/36\\
$u^{1.5}$ &.111436&.195099&3/3&1/36\\
Constructed &.095292&.194704&3/3&2/36\\
Shifted log &.084276&.194195&3/3&24/36\\\bottomrule
\end{tabular}
\end{center}
Each alternative to uniform spacing reverses the ranking in this example. The counts agree at 4,096 nodes. These exploratory comparisons support testing simple grids at a fixed budget. The order guarantee in Theorem~\ref{thm:log} concerns Euler consistency along a sequence of dimensions.

\paragraph{How far does fitting move the first win?}\label{app:learnwins}
For uniform Euler, scan integers from two up to the first strict win for A. At $d=8,128,2048$ the exact posterior and time-only fields first favor adaptation at $4,9,16$ steps (Appendix~\ref{app:crossing}). The corresponding learned counts for seeds $(13,37,71)$ are $(5,5,5)$, $(11,10,10)$ and $(18,18,18)$. Both 2,048 and 8,192 quantiles give these counts. The shift is one or two steps in every pair relative to $f_{\rm P}$. The bounded readout $f_{\rm B}$ has its own crossing (Table~\ref{tab:eulermain}). This scan establishes neither uniqueness of the crossing nor an asymptotic law for the learned networks.

\subsection{Do the fitted gains satisfy the population restrictions?}\label{app:pathcheck}
Each admissible blend in Theorem~\ref{thm:times} lies between the two component gains. For A on the constructed Euler grid, let $e_i$ be the distance from the fitted gain at its own state to $[g_{s_0}(x_i),g_{s_1}(x_i)]$. The entries below are percentages of trajectories for which some $e_i>10^{-10}$ at a positive left endpoint, averaged over three fits at 16,384 quantiles.
\begin{center}\small
\begin{tabular}{@{}lrrrr@{}}\toprule
Dimension &4 calls&8 calls&16 calls&32 calls\\\midrule
8 &32.5&52.5&81.0&85.6\\
128&86.7&96.0&98.0&99.8\\
2,048&84.2&81.1&77.0&77.9\\\bottomrule
\end{tabular}
\end{center}
Across 36 fit--budget pairs the violation fraction ranges from $18.94\%$ to $100\%$, while the median $(\E\sum_i h_i e_i^2)^{1/2}$ is $.0151$. Projecting the gain onto this interval at every recomputed state lowers cost in 17/36 comparisons. The interval is a necessary condition for the population blend. Projection alone need not produce an admissible blend.

\paragraph{Size of the transport perturbation.}
Apply Theorem~\ref{thm:rollout} to signed normalized radii on the same draws. Use the fully adaptive population Euler map $F_i$ and the absolute secant slope between the learned and exact radii, setting it to zero at coincidence. The common radial pairing with a shared uniform direction gives a feasible vector coupling even when a signed radius changes sign. The median absolute change in $\sqrt{D_d}$ is $.0209$, the median paired endpoint distance is $.0861$, and the median propagated bound is $.2218$. Without propagation the median root mean square of the sum of absolute local defects is $.0259$. This last quantity need not bound the error. For example, at $d=2048$ and 16 calls the mean propagated bound is $1.73$ versus a mean paired distance of $.0944$. At 4,096 quantiles the propagated bound there is $2.38$. The calculation illustrates sensitivity to a few high-amplification paths and does not certify a population error rate.

\subsection{Does tuning the sampler remove the reversal?}\label{app:selectmesh}
\paragraph{Protocol.}
Hold the dimension and number of network evaluations fixed. For each original fitted gain class separately, choose the solver and schedule minimizing the two-seed mean of $D_d$ and evaluate that choice on the third seed. Repeat for all three held-out seeds. The menu includes Euler with uniform, constructed and shifted-log spacing, and midpoint with the six schedules in Appendix~\ref{app:gridstudy}. This compares the two fields after giving each the same tuning opportunity. Theorem~\ref{thm:interface} compares fields on a common fixed grid. Different choices for the two fields answer a separate decision question.

\begin{center}\small
\begin{tabular}{@{}rr rrrr@{}}\toprule
$d$ &Gain&4 calls&8 calls&16 calls&32 calls\\\midrule
8&A&\textbf{.00723}&\textbf{.00069}&\textbf{.00043}&\textbf{.00051}\\
 &T&.10514&.10347&.10385&.10604\\
128&A&\textbf{.11609}&\textbf{.03534}&\textbf{.00819}&\textbf{.00340}\\
 &T&.16279&.15916&.16423&.16908\\
2,048&A&.32668&\textbf{.08428}&\textbf{.02522}&\textbf{.01097}\\
 &T&\textbf{.17725}&.17557&.18187&.18776\\\bottomrule
\end{tabular}
\end{center}
The entries are mean held-out costs at 16,384 quantiles. A wins 33 of the 36 comparisons. Selecting the field jointly with its sampler on the same two seeds also picks A in those 33 folds and T in the remaining three. A always selects midpoint, with shifted log in 23 folds, quadratic in nine, power $1.5$ in two and the constructed mesh in two. T selects Euler in 33 folds. Restricting both solvers to the three common schedules still gives A 33 wins. With only uniform grids it gives 27. Both resolutions agree on all three totals.

Sampler choice changes the decision near the transition. At $d=2048$ and eight calls, the best tested configuration for A selected on the other seeds more than halves the cost relative to tuned T. At four calls, T wins on every seed in this menu. Allowing mixed stages changes that decision (Appendix~\ref{app:mixed}). These conclusions concern a finite menu and the same mixture, with shared quadrature and overlapping training seeds. The sharp asymptotic statement applies to the population Euler field. Appendix~\ref{app:meshprofile} examines its finite-dimensional approach to the limiting regime.

\subsection{What a prescribed tolerance implies for Euler}\label{app:accuracy}
\begin{corollary}[Fixed accuracy]\label{cor:accuracy}
In Theorem~\ref{thm:log}, fix $0<\epsilon<(s_1-s_0)^2/2$. There are positive $c,C$ and $d_0$ such that for every $d\ge d_0$ every deterministic Euler grid attaining $D_d\le\epsilon$ uses at least $c\log d$ steps. Some such grid uses at most $C\log d$ steps.
\end{corollary}
\begin{proof}
The constructive upper bound in Theorem~\ref{thm:log} eventually meets the tolerance. If the lower bound failed, for each $i\ge1$ we could choose a strictly increasing sequence of dimensions $d_i$ and successful grids with $N_i/\log d_i<1/i$. Fill all other dimensions with one Euler step. This sequence has $N=o(\log d)$ but $\liminf D_d\le\epsilon$, contradicting Theorem~\ref{thm:log}.
\end{proof}
The tolerance stays fixed as dimension grows. This argument gives neither a numerical threshold dimension nor the dependence of the optimal budget on a shrinking tolerance.

\begin{corollary}[A finite-dimensional budget constraint]\label{cor:finite}
For the state-dependent Euler recursion in Theorem~\ref{thm:times}, let $a=s_0$, $B=s_1$, and take $k$ as in Appendix~\ref{app:times}. For every $d\ge1$, $N\ge2$, $N^{-2}+\E\Lambda_d^2\le (4k^2+4k^4)(2D_d(H)+16B^2/d)$.
\end{corollary}
\begin{proof}
The estimate for $H_2^2+\E\Lambda_d^2$ in Appendix~\ref{app:times} uses $H_2=\sum_i h_i^2$. Since $\sum_i(h_i-1/N)^2=H_2-1/N\ge0$, replacing $H_2$ by $1/N$ gives the inequality. One explicit choice in that estimate is $G=\sum_{z\in\{B,r\}}2(\sigma^2+z^2)/\min(\sigma^2,z^2)$, obtained by bounding the numerator of $g_z$ by $\sigma^2+z^2$ and its denominator below by $\min(\sigma^2,z^2)/2$.
\end{proof}
The finite bound allows direction-dependent gates. It can be loose at practical dimensions. The sharper logarithmic order in Corollary~\ref{cor:accuracy} applies to the fully adaptive population field.

\subsection{Why spacing nodes uniformly in log time can fail}\label{app:shiftlog}
The construction in Theorem~\ref{thm:log} assigns steps both near the initial fluctuation scale and across the rest of the path. To separate these roles, remove the two terms involving $\ell$ from $S_d(x)$, leaving just the shifted logarithm.
\begin{corollary}[Shifted-log error floor]\label{cor:shiftlog}
Under Theorem~\ref{thm:times}, put $\delta=d^{-1/4}$ and $\ell=\log(1+1/\delta)$. For $x_i=\delta(\exp(i\ell/N)-1)$ and $N/\log d\to c\in(0,\infty)$, every admissible sequence of gates satisfies
\[
 \liminf_{d\to\infty}D_d(H)\ \ge\
 \frac{(1-\exp(-1/(4c)))^4}{C_*}>0,\qquad
 C_*=(4k^2+4k^4+1)(2+16s_1^2)
\]
with $k$ as in Corollary~\ref{cor:finite}. This includes the fully adaptive field.
\end{corollary}
\begin{proof}
The nodes increase from zero to one. The final step has length
$h_{N-1}=(1+\delta)(1-\exp(-\ell/N))$. Since $\ell=\frac14\log d+\log(1+\delta)$, its limit is $1-\exp(-1/(4c))$. Retain the mesh term before the final relaxation in Corollary~\ref{cor:finite}. Then
$h_{N-1}^4\le(\sum_i h_i^2)^2\le C_*(D_d(H)+1/d)$.
Divide by $C_*$ and take the lower limit.
\end{proof}
\paragraph{How the two grids differ.}
For $N\sim c\log d$, shifted log gives $x_1/\delta\to e^{1/(4c)}-1$. For the full construction $S_d(x_1)=S_d(1)/N\to 3/(4c)$. Its third term bounds $x_1/\delta$ by $O(1/\ell)$, so the first two terms vanish and $\ell x_1/\delta\to 3/(4c)$. Thus the constructed grid starts at scale $\delta/\ell$ and refines the terminal interval as well. The error floor follows from the terminal interval alone. It concerns the population Euler recursion and leaves room for a finite-budget advantage of shifted log, including on fitted models.

\subsection{Which schedule wins at a finite dimension?}\label{app:meshprofile}
We compare the fully adaptive population Euler recursion on the constructed and shifted-log grids at identical budgets $N=\lceil c\log d\rceil$, using natural logarithms. This isolates the schedules from fitting error. The columns give the first step divided by $\delta=d^{-1/4}$, the last step, and the squared Wasserstein error per coordinate. Each pair lists shifted log first and the construction second.
\begin{center}\small
\begin{tabular}{@{}rr rrr rrr@{}}\toprule
& &\multicolumn{2}{c}{$x_1/\delta$}&\multicolumn{2}{c}{$1-x_{N-1}$}&\multicolumn{2}{c}{$D_d$}\\
$\log_2 d$&$N$ ($c=4$)&Shifted&Full&Shifted&Full&Shifted&Full\\\midrule
7 &20&.0764&.0735&.0921&.0802&\textbf{.03399}&.03512\\
11&31&.0682&.0591&.0733&.0595&\textbf{.03999}&.04044\\
16&45&.0650&.0480&.0648&.0468&.03923&\textbf{.03682}\\
24&67&.0643&.0366&.0613&.0355&.03778&\textbf{.02954}\\
32&89&.0643&.0292&.0607&.0284&.03740&\textbf{.02405}\\
48&134&.0640&.0204&.0602&.0200&.03711&\textbf{.01711}\\\bottomrule
\end{tabular}
\end{center}
We test $c\in\{1,2,4,8\}$ and $\log_2d\in\{7,11,16,20,24,28,32,36,40,44,48\}$. Shifted log wins all eight comparisons at the two smaller dimensions. The construction wins all 36 at the larger dimensions. At $2^{48}$ its $D_d$ is $.07756,.03595,.01711,.00833$ in order of increasing $c$. The corresponding shifted-log costs are $.17434,.07970,.03711,.01789$. These measurements locate a change in ordering between sampled dimensions. They do not establish a unique crossover or consistency for every choice of $c$.

We integrate ordered radial quantiles by the midpoint rule as in Appendix~\ref{app:finitecross}, using 16,384 probabilities. The largest absolute cost change at 4,096 probabilities is below $.00010$ and no winner changes. The two CDF inversion residuals are below $2\times10^{-9}$ on the evaluated nodes. This deterministic calculation propagates one radius per percentile, so even the largest dimensions require no high-dimensional simulation. The asymptotic lower bound in Corollary~\ref{cor:shiftlog} is independent of this numerical check.

\subsection{How the algebraic interface induces a solver reversal}\label{app:interface}
We work in elapsed time $x=1-t$, so the gain of component $j$ is $g_{s_j}=C_{s_j}'/C_{s_j}$, with $C_{s_j}^2=\sigma^2(1-x)^2+s_j^2x^2$. For this proof write $v=C_{s_0}^2$, $u=C_{s_1}^2$, $A=g_{s_0}(x)$ and $B=g_{s_1}(x)$. Denote the centered Gaussian density of covariance $vI$ by $\phi_v$. With equal component weights the posterior gain is
\[
 G_x(y)=A+(B-A)\rho_x(y),\qquad
 \rho_x(y)=\frac{\phi_u(y)}{\phi_v(y)+\phi_u(y)}
 =\operatorname{sigmoid}\!\left(\tfrac d2\log(v/u)+\tfrac12(v^{-1}-u^{-1})\|y\|^2\right).
\]
Consequently $\{1,\rho_x\}$ already spans the required even functions for this realization. Neither readout sees the component label.

\begin{proof}[Proof of Theorem~\ref{thm:interface}]
Fix $x$ and coordinate $i$. Write $E_x$ for the given span of even features and $H_i=\{y\mapsto c y_i+e(y):c\in\R,\ e\in E_x\}$. Each of the three unrestricted additive branches has span $H_i$, so their sum also has span $H_i$. The StateAffine class is $H_i+y_i H_i$. The features are common to the two interfaces. Coefficients can be chosen separately at each time and coordinate. We compare measurable candidates of finite risk.

\emph{Additive optimum.} It suffices to compare excess risks above the label-aware regression loss. For a component of variance $v$ and slope $A$, the two residuals of $F=c y_i+e(y)$ at $y$ and $-y$ are $e(y)\pm(c-A)y_i$. Since $\phi_v(-y)=\phi_v(y)$, averaging the two squares and using $\int y_i^2\phi_v(y)\dd y=v$ gives
\[
 \int (F(y)-Ay_i)^2\phi_v(y)\dd y
 = v(c-A)^2+\int e(y)^2\phi_v(y)\dd y .
\]
The same identity holds for $(u,B)$. Dropping the even term is feasible. The remaining average $\tfrac12[v(c-A)^2+u(c-B)^2]$ is minimized at $(vA+uB)/(v+u)=g_r(x)$ since $r^2=(s_0^2+s_1^2)/2$. This proves the claim without tying the coordinate coefficients.

\emph{State product.} At each $y$, the density-weighted excess above the minimum is
\[
 \tfrac12(\phi_v(y)+\phi_u(y))\,\big(F(y)-G_x(y)y_i\big)^2 .
\]
The optimum $G_x(y)y_i$ belongs to $H_i+y_iH_i$ by setting the additive branch to zero. Summing over coordinates and integrating in time yields the two smooth representatives of Theorem~\ref{thm:adaptive}, with strictly smaller risk for the product. We evaluate those representatives at all solver queries, including the endpoints.

\emph{Ranking.} The fixed-grid Euler proof of Theorem~\ref{thm:budget} uses only a positive first step smaller than one and positive subsequent steps. On a fixed partition replace the uniform product by $\sigma\prod_i(1+h_i g_b(x_i))$. The first factor is identical for both fields. Every later factor strictly increases with $b$ and convexity bounds each product by $b$. The limiting adaptive and additive scales thus satisfy $0<c_{s_0}<c_r$ and $c_{s_0}+c_r\le s_0+r<s_0+s_1$. Applying $L$ gives the strict reverse ordering. Appendix~\ref{app:midpoint} proves the corresponding claim for every fixed strict midpoint partition, including a single step.
\end{proof}

\paragraph{Scope of the feature assumption.}
The separation arises because the even information can influence a slope through multiplication. A trunk containing the odd products $y_i\rho_x(y)$ already lets a direct head realize the same field. The theorem makes no claim that a learned trunk recovers $\rho_x$. With the prescribed representatives the limits in Theorems~\ref{thm:growing}--\ref{thm:log} apply to the two fields identified above. The fitted StateProduct experiments vary radial information within one interface. The following projection isolates that dependence without a second training run.

\subsection{Removing radial dependence from a fitted gain}\label{app:projected}
\begin{corollary}[Time-only projection]\label{cor:projected}
At fixed $x$, let $R=\|Y\|/\sqrt d$ and let $g$ be a scalar fitted gain. Assume $0<\E R^2<\infty$ and $\E[R^2g^2]<\infty$. For $P=\E[R^2g]/\E[R^2]$ and any scalar $c$, $\E[R^2(g-c)^2]=\E[R^2(g-P)^2]+\E[R^2](c-P)^2$.
Thus $P$ uniquely minimizes squared velocity discrepancy per coordinate from the fitted field over time-only gains.
\end{corollary}
\begin{proof}
The weighted first moment is finite by Cauchy--Schwarz. Expanding the squares leaves the cross term $2(P-c)\E[R^2(g-P)]$, which vanishes by the definition of $P$. The final term is strictly positive for $c\ne P$.
\end{proof}

\paragraph{Two controls for one fitted function.}
Write A for the fitted adaptive gain, T for the separately trained time-only gain and P for the projection of A. The projection uses the training-path marginal at each queried time, including internal midpoint stages. It can be tabulated offline here because the two variances are known. P uses the fitted gain on the entire path marginal, so it differs from evaluating the adaptive network once with its radial input set to zero. This is a diagnostic with access to the law. Network call budgets refer to the solver after tabulation.

For each component we use the same increasing $\chi_d$ quantiles scaled by the corresponding $C_{s_j}/\sqrt d$. Field excess compares each velocity with the true mixture velocity using 64 Gauss--Legendre time nodes and 4,096 radial nodes per component. A has smaller risk in all nine comparisons, also at 32 time nodes and 1,024 radii. The table gives means of excess per coordinate and first strict uniform Euler wins, in seed order $13,37,71$.
\begin{center}\small
\begin{tabular}{@{}rrrrrr@{}}\toprule
$d$&A excess&P excess&Population crossing&A versus T&A versus P\\\midrule
8&.000425&.081399&4&5, 5, 5&5, 5, 5\\
128&.000054&.109867&9&11, 10, 10&11, 10, 10\\
2,048&.000080&.114379&16&18, 18, 18&18, 18, 18\\\bottomrule
\end{tabular}
\end{center}

\noindent We compare A with P on the same three grids, two solvers and four budgets used for A versus T in Appendix~\ref{app:gridstudy}. For transport we use 16,384 nodes both to project and to evaluate the output, with 4,096 as a check. The mean uniform Euler costs over three dimensions and three seeds are
\begin{center}\small
\begin{tabular}{@{}lrrrr@{}}\toprule
Calls&4&8&16&32\\\midrule
A&.302035&.201847&.099411&.044732\\
P&.152282&.146417&.150459&.154630\\
A wins against P&0/9&3/9&6/9&9/9\\\bottomrule
\end{tabular}
\end{center}
Replacing T by P preserves the sign of the cost difference in all 216 comparisons at both resolutions. The largest absolute difference in normalized cost between P and T is below $.00175$. These comparisons reuse nine adaptive fits. They show that separate optimization of T is unnecessary for the observed reversal. Appendix~\ref{app:refit} holds the learned features fixed and changes the readout.

\hypertarget{avfbounded}{}
\subsection{A single bounded radial feature}\label{app:bounded}
The comparison below uses the law only to normalize a squared radius and to fit two coefficients by population regression. In particular, evaluating the two heads at a state requires neither a component label nor posterior probabilities. The same normalized radius is available to both.

\begin{proof}[Proof of Theorem~\ref{thm:bounded}]
Work in elapsed time $x=1-t$. Thus a forward step in $x$ uses the negative of the velocity in the original time convention. At a fixed $x$ set
\[
 v_j=(1-x)^2\sigma^2+x^2s_j^2,\qquad
 g_j=\frac{xs_j^2-(1-x)\sigma^2}{v_j},\qquad
 Q=\frac{\|Y\|^2}{d},\qquad m=\frac{v_0+v_1}{2}.
\]
Write $h=h_d(Q)=\tanh(\sqrt{d/2}(Q/m-1))$. Conditional on component $j$, $Y\sim\mathcal N(0,v_j I_d)$ and the regression target is $g_jY$. The labeled conditional variance is independent of the choice of readout.

\emph{Reduction of all eight readouts.}
A head has the form $u+vY_i+wh$. Reflection of the whole state leaves $h$ fixed. Against an odd target the expected squared error is the error of the odd part plus the squared norm of the even part. For Linear and Sum2--4 the odd part is a multiple of $Y_i$. For StateProduct and StateAffine it has the form $Y_i(A+B h)$. For a product of two heads, with coefficients indexed by 1 and 2, its odd part is $Y_i\{v_1u_2+u_1v_2+(v_1w_2+w_1v_2)h\}$.
An additive head changes only the constant in braces. Conversely, choosing the factors $Y_i$ and $A+B h$ realizes every such odd part with zero even component. This proves the same reduction for LearnedProduct and LearnedAffine. It does not require the coefficients to be tied across coordinates.

\emph{Population fit.}
By permutation symmetry, $\E[Y_i^2 f(Q)\mid j]=\E[Q f(Q)\mid j]$ for any integrable terms of this form. Put $Z_d=\|\xi\|^2/d$ for $\xi\sim\mathcal N(0,I_d)$, $w_j=v_j/2$ and $H_j=\E[Z_d h_d(v_j Z_d)],\quad K_j=\E[Z_d h_d(v_j Z_d)^2]$.
Since $\E Z_d=1$, the per-coordinate labeled excess for the product class is exactly
\[
 \mathcal R_d(A,B;x)=\sum_j w_j\big[(A+B H_j-g_j)^2+B^2(K_j-H_j^2)\big].
\]
The additive class sets $B=0$ and fits $A=(w_0g_0+w_1g_1)/m=g_r$, where $g_r$ uses scale $r$. For $0<x<1$ we have $v_1>v_0$, $g_1-g_0=x(1-x)\sigma^2(s_1^2-s_0^2)/(v_0v_1)>0$, and $H_1>H_0$ by strict monotonicity and $Z_d>0$ almost surely. With $H=\sum_jw_jH_j$, the determinant of the normal matrix is $m\sum_j w_jK_j-H^2 =m\sum_jw_j(K_j-H_j^2)+w_0w_1(H_1-H_0)^2>0 $.
The numerator of the fitted slope is $w_0w_1(H_1-H_0)(g_1-g_0)>0$. The optimum $(A_d,B_d)$ therefore improves strictly on $B=0$ throughout the interior. At $x=0$ the prescribed slope is $-1$ and at $x=1$ both component slopes are 1. These endpoint choices agree with pointwise regression. The moment functions are measurable, and so are the coefficient functions on the nonsingular interval. The risk is dominated by the continuous additive risk. Integration proves strict improvement in every positive dimension. For the original reverse-time convention negate both fitted coefficients.

\emph{Separation and query values.}
The identities $\E Z_d=1$ and $\E(Z_d-1)^2=2/d$ imply that $h_d(v_jZ_d)$ tends in probability to $2j-1$ at each fixed $x>0$. For any $|f|\le1$, $|\E[(Z_d-1)f]|\le\sqrt{2/d}$. Hence $H_0\to-1$, $H_1\to1$ and $K_j\to1$. The determinant tends to $4w_0w_1>0$. The limiting regression interpolates both rows, giving $A_d\to(g_0+g_1)/2,\quad B_d\to(g_1-g_0)/2,\quad \mathcal R_d(A_d,B_d;x)\to0 $.
Dominated convergence gives the integrated limit. At any fixed $x>0$, for any sequence of signed radii $\rho_d$ with $\rho_d^2\to Q_*\le v_0$, we also have $h_d(\rho_d^2)\to-1$, since $v_0<m$. The fitted slope therefore tends to $g_0$ throughout the region needed by the fixed-grid argument. Its value away from that region need not approximate the posterior uniformly.

\emph{Fixed-grid endpoints.}
Write the state as $C_i\xi$ and $z=\|\xi\|/\sqrt d$. Start with $C_0=\sigma$. With $F_d(x,\rho)=A_d+B_d h_d(\rho^2)$ in elapsed time, the Euler and explicit midpoint coefficients over an interval of length $u$ are, respectively, $C^+=C[1+uF_d(x,Cz)],\quad C^+=C[1+uH F_d(x+u/2,CHz)],\quad H=1+\tfrac u2F_d(x,Cz)$.
For every sequence $z\to1$ as $d\to\infty$, the initial query uses $-1$. The tangent inequality of Appendix~\ref{app:budgetproof} bounds the next limiting Euler radius by $\sqrt{v_0(x+u)}$. In midpoint it bounds the internal radius by $\sqrt{v_0(x+u/2)}$, and the full-step inequality of Appendix~\ref{app:midpoint} gives the endpoint bound. Applying the query limit at each positive node proves inductively that the limiting coefficients equal the narrow Gaussian coefficients. This argument also covers the single midpoint step.

At the finitely many query times the fitted coefficients are bounded in $d$. Thus each signed output coefficient is bounded uniformly in $z,d$, using $|h|\le1$. As the source $z\to1$ in probability and $\sup_d\E z^4\le3$, coupling to the limiting dilation of the same Gaussian gives vanishing mean squared distance per coordinate. The time-only coefficient is unchanged. The radial cost limit and strict ordering in Appendices~\ref{app:budgetproof} and~\ref{app:midpoint} finish the proof.
\end{proof}

\paragraph{Additional interfaces with an observation.}
The same algebra applies conditionally. At a fixed observation $X$, let the clean law be the centered mixture and set $Y=(1-x)(X+\sigma Z)+xS$. Subtract the known center to obtain $z_i=Y_i-(1-x)X_i$. Use linear heads on $1,z_i,h_d(\|z\|^2/d)$ with unrestricted coefficients conditional on time and $X$. In elapsed time the regression target is $-X_i+g_j z_i$. Both solvers integrate the affine center exactly, including the midpoint stage. For a coordinate with $X_i\ne0$, the following are equalities of spans, with $\mathcal H=\mathrm{span}\{1,z_i,h_d\}$.
\[
\begin{array}{ll}
\text{Linear, Sum2--4, ObsProduct, ObsAffine, PathAffine}&\mathcal H,\\
\text{StateAffine, DualProduct, DualAffine, CrossAffine, FullAffine}
    &\mathcal H+z_i\mathcal H.
\end{array}
\]
Indeed $X_i\mathcal H=\mathcal H$ and $Y_i=z_i+(1-x)X_i$. PathAffine has a nonzero free coefficient and its known term lies in $\mathcal H$. In the second row one can subtract the offset times the coefficient of $Y_i$ through the free term. Reflection about the known center then gives the two optima above. For observations with all coordinates nonzero, the same transport comparison follows by translation. At $X_i=0$ the observation-only product and the cross product vanish. These calculations do not classify the nonlinear gates or SiLUAdd. They require this conditional path, feature span and coefficient freedom.

\paragraph{Population quadrature.}\phantomsection\label{app:boundednumbers}
The table uses $s_0=1/\sqrt{101}$, $s_1=3/\sqrt{10}$ and $\sigma=.487$. The entries are deterministic quadratures of the two population fits. Under weighting by $Z_d$, $dZ_d$ has a $\chi^2_{d+2}$ law by multiplying the $\chi^2_d$ density by its argument divided by $d$. We use Gauss--Legendre integration over time and over 48 subintervals of the positive part of the mean plus or minus 32 standard deviations of this tilted law. We match sorted absolute output radii to mixture quantiles. The finest calculation uses 192 time nodes, 96 nodes per radial subinterval and 65,536 equally weighted source quantiles. Halving the quantile count and using orders 128 and 64 changes any reported cost or risk by less than $9\cdot10^{-6}$. This is a resolution check.

\begin{center}
\begin{tabular}{@{}r rr rr rr@{}}\toprule
&\multicolumn{2}{c}{Excess risk per coordinate}&\multicolumn{2}{c}{Euler 4, $D_d$}&\multicolumn{2}{c}{Euler 32, $D_d$}\\
$d$ & Additive & Product & Additive & Product & Additive & Product\\\midrule
8 & .115058 & .058813 & \textbf{.11588} & .15984 & .10596 & \textbf{.03650}\\
128 & .115058 & .005707 & \textbf{.16275} & .39217 & .16916 & \textbf{.09034}\\
2048 & .115058 & .000703 & \textbf{.17719} & .40612 & .18862 & \textbf{.10961}\\\bottomrule
\end{tabular}
\end{center}
\paragraph{Sensitivity to the feature.}
Multiplying the argument of $\tanh$ by either $.5$ or $2$ retains every four- and 32-call winner. At $d=128$ these two choices give product costs $.14641$ and $.05899$ at 32 calls. With the dimension-independent feature $Q/(1+Q)$, the product still lowers risk in every case but loses at 32 calls for $d=128,2048$. The sign holds at both 8,192 and 32,768 quantiles. The costs of this alternative are sensitive to large output radii. The theorem requires a feature that separates the two scales and selects the narrow slope on the limiting queries. Its proof gives no refinement guarantee for a general fitted feature. The optimal deterministic Euler order for the specified $h_d$ follows in Appendix~\ref{app:boundedlog}. The critical mass recursion in Theorem~\ref{thm:critical} concerns the posterior.
\subsection{Euler complexity of the fitted bounded feature}\label{app:boundedlog}
\begin{proof}[Proof of Theorem~\ref{thm:boundedlog}]
Use elapsed time $x=1-t$ and the population fit of Appendix~\ref{app:bounded}. Write $a=s_0$, $b=s_1$, $r^2=(a^2+b^2)/2$ and $\delta=d^{-1/4}$. Here subscripts of $g$ denote scales. For $c\in\{a,r,b\}$ put $C_c(x)=\sqrt{\sigma^2(1-x)^2+c^2x^2},\quad g_c=C_c'/C_c $.
Thus $v_j=C_{s_j}^2$ and $m=C_r^2$. We first estimate the fitted gain
$F_d(x,R)=A_d+B_d h_d(R^2)$ at possible solver queries. Here $A_d$ and $B_d$ are the two fitted coefficients. For $x=O(\delta)$ the weighted feature mean approaches zero. Once both time and radial separation are sufficiently large, the gain approaches the corresponding component slope.

\emph{Centering near the source.}
With $w_j,H_j,K_j,H$ as in Appendix~\ref{app:bounded}, set
$\bar H=H/m$ and $\mathcal D=m\sum_j w_j K_j-H^2$.
For $0<x\le1$ the normal equations give
\[
 F_d-g_r=B_d\big[h_d(R^2)-\bar H\big],\qquad
 \frac{B_d}{x}=\frac{\sigma^2(b^2-a^2)(1-x)(H_1-H_0)}{4\mathcal D}\ge0 .
\]
At $x=0$ the gain equals $g_r=-1$. To control the denominator, let $Z_d=\|\xi\|^2/d$ for $\xi\sim\mathcal N(0,I_d)$. The argument of $\tanh$ under component $j$ is exactly
\[
 T_d+(2j-1)\lambda_d Z_d,\qquad
 T_d=\sqrt{d/2}(Z_d-1),\qquad
 \lambda_d=\frac{(b^2-a^2)(x/\delta)^2}{2\sqrt{2}\,m}.
\]
On any sequence with $x/\delta\to v<\infty$, the central limit theorem gives $T_d\Rightarrow G\sim\mathcal N(0,1)$, $Z_d\to1$ in probability and $\lambda_d\to\lambda=(b^2-a^2)v^2/(2\sqrt{2}\,\sigma^2)$. Bounded continuity and $\E|Z_d-1|\le\sqrt{2/d}$ give convergence of $H_j,K_j$ to the first two moments of $\tanh(G+(2j-1)\lambda)$. The means cancel by symmetry and the second moments agree. Since $w_j\to\sigma^2/2$, $\bar H\to0,\quad \mathcal D\to \sigma^4\E[\tanh^2(G+\lambda)]>0 $.
This includes $v=0$. By subsequence compactness, for every fixed $M>0$ we have $\bar H=o(1)$ and $0\le B_d\le C_M x$ uniformly on $0<x\le M\delta$.

\emph{The fit farther from the source.}
When $x/\delta\to\infty$, $\lambda_d\to\infty$ while $T_d$ stays tight. Hence $H_j\to2j-1$ and $K_j\to1$. To retain the correct accuracy as $x$ tends to zero, transform the two regression responses to
\[
 \psi_c(x)=\frac{g_c(x)+1}{x}
 =\frac{c^2(1+x)-\sigma^2(1-x)}{C_c(x)^2}.
\]
These extend continuously to zero. The transformed coefficients are $(A_d+1)/x,B_d/x$. Along any subsequence on which $x$ converges, $\mathcal D$ tends to the limit of $4w_0w_1$, which is positive. The transformed fit therefore converges to the line interpolating the limiting responses at $-1,1$. Since $|h_d|\le1$, for every $\varepsilon>0$ there is an $M>0$ such that for all sufficiently large $d$, all $M\delta\le x\le1$ and all real $R$,
\begin{equation}
 \left|F_d(x,R)-\frac{g_a+g_b}{2}-\frac{g_b-g_a}{2}h_d(R^2)\right|\le\varepsilon x .
 \label{eq:bflogfit}
\end{equation}
Indeed if the inequality failed for arbitrarily large $d$ at each integer $M$, we could select a sequence of violations with $x/\delta\to\infty$.

The slope identity $g_b-g_a=\frac{\sigma^2(b^2-a^2)x(1-x)}{C_a^2 C_b^2}$
bounds this difference below by $k x(1-x)$ and above by $Kx$ for positive constants $k,K$. Also $g_a\le g_r\le g_b$. Combining Eq.~\eqref{eq:bflogfit} at $\varepsilon=1$ with the centering estimate for the corresponding $M$ gives a constant $L>0$ such that, for all sufficiently large $d$,
\begin{equation}
 |F_d(x,R)-g_c(x)|\le Lx
 \quad(0\le x\le1,\ R\in\R,\ c\in\{a,r,b\}).
 \label{eq:bflogwide}
\end{equation}

\emph{Queries on either side of the central scale.}
Write $c(-1)=a$, $c(+1)=b$. For $\tau\in\{-1,1\}$, $R\ge0$ and $u>0$, suppose
\begin{equation}
 \tau\big[R/C_r(x)-1\big]\ge u\delta^2 .
 \label{eq:bflogside}
\end{equation}
Then $\tau h_d(R^2)\ge\tanh(u/2)$ by factoring $R^2/m-1$. We use three consequences, each uniform over the indicated queries for all sufficiently large $d$.

\emph{(i)} For fixed $M,u,\varepsilon>0$ and $x\le M\delta$,
$\tau(F_d-g_r)\ge-\varepsilon x$. This follows from $B_d\ge0$, $B_d\le C_M x$ and $\bar H=o(1)$, with equality of the gains at zero.

\emph{(ii)} For each $u>0$ there exist $p_0,M>0$ such that for every fixed $B>0$ and $M\delta\le x\le B\delta$,
$\tau(F_d-g_r)\ge p_0 x$. Take $p_0=k\tanh(u/2)/8$. For $x\le1/2$ the signed feature term in Eq.~\eqref{eq:bflogfit} is at least $2p_0 x$. Use that equation with error $p_0x/2$. The remaining difference $|(g_a+g_b)/2-g_r|$ is at most $p_0x/2$ eventually on this interval, since $\psi_r(0)=(\psi_a(0)+\psi_b(0))/2$.

\emph{(iii)} For each $\varepsilon>0$ there are $M,U>0$ such that for $x\ge M\delta$ and Eq.~\eqref{eq:bflogside} with $u=U$,
$|F_d-g_{c(\tau)}|\le\varepsilon x$. Use Eq.~\eqref{eq:bflogfit} with error $\varepsilon x/2$ and choose $K[1-\tanh(U/2)]\le\varepsilon$.

\emph{One Euler step.}
Write $Y_i=\theta_i(z)\xi$, $z=\|\xi\|/\sqrt d$, $R_i=\theta_i(z)z$ and $h_i=x_{i+1}-x_i$. Thus $\theta_0=\sigma$ and $\theta_{i+1}=\theta_i(1+h_iF_i)$, where $F_i=F_d(x_i,R_i)$. The signed radius $R_i$ is allowed because $F_d$ is even in its second argument. Put
\[
 \underline C_c^2=\min(\sigma^2,c^2)/2,\qquad
 \overline C_c^2=\sigma^2+c^2,\qquad k_c=\overline C_c/\underline C_c,\qquad
 J_c=\sigma^2 c^2/\underline C_c^4 .
\]
Then $\underline C_c\le C_c\le\overline C_c$. For $x=x_i$, $h=h_i$, $y=x+h$, the factor multiplying $\theta_i/C_c(x)$ to give $\theta_{i+1}/C_c(y)$ is
\[
 M_{c,i}=q+\frac{C_c(x)}{C_c(y)}(F_i-g_c(x))h,\qquad
 q=\frac{\sigma^2(1-x)(1-y)+c^2xy}{C_c(x) C_c(y)} .
\]
Here $0\le q\le1$ and $1-q\le J_c h^2$, since $1-q^2=\sigma^2c^2h^2/[C_c(x)^2 C_c(y)^2]$. Thus Eq.~\eqref{eq:bflogwide} gives $|M_{c,i}-1|\le W_c h$, where $W_c=J_c+k_c L$. In particular $|\theta_i|/C_c(x_i)\le e^{W_c x_i}$
on every grid, uniformly in $z$. We use these bounds only for sufficiently large dimensions.

\emph{The lower bound on arbitrary grids.}
Put $P_i=|\theta_i|/C_a(x_i)$ and $C_*=e^{W_a} k_a$. Since $|q|\le1$, $|F_i-g_a(x_i)|\le \nu x_i\quad\Longrightarrow\quad P_{i+1}\le P_i+C_* \nu x_i h_i $.
Suppose $N=o(\log d)$. Choose adjacent nodes $x<y$ maximizing $(y+\delta)/(x+\delta)$. The ratios multiply to $1+1/\delta$, so the largest diverges. Thus $x/y\to0$ and $\delta/y\to0$. Up to and including this step all left endpoints are at most $x$. Applying the last estimate with $\nu=L$ yields
$P_j\le1+C_*Lxy=1+o(y^2)$ at $x_j=y$.

Fix $u>0$ and choose $0<\epsilon\le1$ with $a\epsilon\le u$ and $8\epsilon\le(r^2-a^2)/(\sigma^2+r^2)$. Then $C_a(v)/C_r(v)\le1-4\epsilon v^2$ on $[0,1]$ by the difference of the squared scales. On $|z-1|<\epsilon y^2$ we claim $P_i\le1+\epsilon x_i^2$ for $i\ge j$. This holds at $j$ eventually. If it holds at $i$, writing $v=x_i$ gives $\frac{|R_i|}{C_r(v)}\le(1+\epsilon v^2)^2(1-4\epsilon v^2)\le1-\epsilon v^2 $.
Use (iii) with $\tau=-1$ and error coefficient $\nu=\epsilon/C_*$. For its fixed $M,U$ we have $y\ge M\delta$ and $\epsilon y^2\ge U\delta^2$ eventually. Thus (iii) applies at $|R_i|$ and gives $P_{i+1}\le1+\epsilon v^2+\epsilon v h_i\le1+\epsilon x_{i+1}^2$. This proves the claim even if some Euler factors change sign. It includes a single step, whose output is zero.

Consequently $|\theta_N|\le a+u$ on this event. Its probability tends to one since $\E(z-1)^2\le 2/d$ and $dy^4\to\infty$. Clip $\theta_N$ to $[-a,a]$ and denote the resulting output law by $P_d$. In the coupling using the same $\xi$, the event contributes at most $u^2\E z^2=u^2$ to the expected squared cost per coordinate. The contribution of the complement vanishes by the uniform coefficient bound, Cauchy--Schwarz and $\E z^4\le3$. Since $u$ was arbitrary the normalized coupling cost tends to zero. The norm bound $a\|\xi\|$ gives $D_d(P_d)\ge (b-a)^2/2-6b^2/\sqrt d$ by Appendix~\ref{app:fulladapt}. The triangle inequality for $W_2/\sqrt d$ gives the required lower limit.

This lower bound is uniform over grids at each fixed tolerance $q<(b-a)^2/2$. Indeed, if no $c_q>0$ made $D_d\le q$ imply $N\ge c_q\log d$ for all sufficiently large $d$, we could select strictly increasing $d_k$ and grids with $D_{d_k}\le q$ and $N<(\log d_k)/k$. Use those grids at $d_k$ and two uniform steps in every other dimension. The resulting family has $N=o(\log d)$ and contradicts the lower limit.

\emph{Drift on refining grids.}
For the upper bound assume $\max h_i\to0$ and $1/2\le z\le2$. Eventually $W_c h_i\le1/2$, hence $M_{c,i}\ge1-W_c h_i\ge e^{-2W_c h_i}$. The relative radii satisfy $l_c=\tfrac12 e^{-2W_c}\le V_{c,i}:=R_i/C_c(x_i)\le 2e^{W_c}=:u_c $.
For a sign $\tau$ put $D_i=\tau(V_{r,i}-1)$, $A=l_r/k_r$, $E=u_r k_r$ and $T=u_r J_r$. The formula for $M_{r,i}$ yields, for any $P,Q\ge0$,
\begin{equation}
 \tau(F_i-g_r(x_i))\ge P-Q
 \quad\Longrightarrow\quad D_{i+1}-D_i\ge (AP-EQ)h_i-T h_i^2 .
 \label{eq:bflogdrift}
\end{equation}
Indeed the coefficient of the signed gain difference times $h_i$ is $V_{r,i}C_r(x_i)/C_r(x_{i+1})\in[A,E]$. For later use the same formula at scale $c$ gives
\begin{equation}
 |V_{c,i+1}-V_{c,i}|\le u_c J_c h_i^2+u_c k_c |F_i-g_c(x_i)| h_i .
 \label{eq:bflogtrack}
\end{equation}

\emph{Amplification of the initial displacement.}
Suppose $D_0\ge2u\delta^2$ for fixed $u>0$. Choose $p_0,M$ from (ii) for this $u$, and set $\Gamma=(A+2E)M+T+A,\quad p=\min(1,p_0,uA/\Gamma^2)$.
For any fixed $B>0$, consider a node $x_j\le B\delta$ with $h_i\le p\delta$ for $i<j$. While $D_i\ge u\delta^2$, (i) with $\varepsilon=p$ up to $M\delta$ and (ii) thereafter give $\tau(F_i-g_r(x_i))\ge p x_i-2pM\delta$. Use Eq.~\eqref{eq:bflogdrift} with $P=p x_i$ and $Q=2pM\delta$. Since $h_i\le p\delta$ and $p\le1$, $D_{i+1}-D_i\ge p(A x_i-\Gamma\delta)h_i+\tfrac12 pA h_i^2 $.
Summation up to any such step and completion of the square yield $D_i\ge2u\delta^2+\tfrac12 pA x_i^2-p\Gamma\delta x_i \ge u\delta^2+\tfrac14 pA x_i^2 $.
The last inequality uses $p\Gamma^2\le uA$. This closes the induction through $j$. The constant $p$ is independent of $B$.

\emph{Preservation of the selected side.}
By the slope identity applied to the pairs $a,r$ and $r,b$, there is $p_*>0$ with
$\tau(g_{c(\tau)}-g_r)\ge p_*x(1-x)$ for both signs. Put $\alpha=A p_*/6$. Take $M_0,U_0$ from (iii) with error coefficient $\alpha/(2E)$. Fix $\rho>0$ with $(T+3\alpha)\rho\le\alpha/2$.
Suppose at a node $j$ we have $M_0\delta\le x_j\le1/4,\quad D_j\ge W\delta^2\quad(W\ge U_0),\quad h_i\le\rho x_i\ \text{ for all }i\ge j $.
Then $D_i\ge W\delta^2$ persists to the last node. Indeed, while this holds, (iii) and Eq.~\eqref{eq:bflogdrift} imply, with $x=x_i$, $h=h_i$ and $\Phi(x)=3x^2-2x^3$,
\[
 \begin{aligned}
 D_{i+1}-D_i
 &\ge [6\alpha x(1-x)-\alpha x/2]h-T h^2\\
 &\ge \alpha[\Phi(x+h)-\Phi(x)]-\tfrac12\alpha[(x+h)^2-x^2].
 \end{aligned}
\]
Here $\Phi(x+h)-\Phi(x)\le6x(1-x)h+3h^2$, and $(T+3\alpha)h^2\le\alpha xh/2$. The right side sums to a nonnegative quantity from $j$ to every later node $y$, since
$\Phi(y)-\Phi(x_j)\ge(y^2-x_j^2)/2$. To see this, factor out $y-x_j$ and use $y^2+yx_j+x_j^2\le(5/4)(y+x_j)$ for $x_j\le1/4$ and $x_j\le y\le1$. This proves persistence by induction.

\emph{Choice of grid and terminal accuracy.}
Use Eq.~\eqref{eq:logmesh} with any fixed $0<\eta\le\log(1+\rho/2)$. By Appendix~\ref{app:log}, $N=O(\log d)$, $\max h_i\to0$ and $h_i\le(e^\eta-1)(x_i+\delta)\le\rho x_i$ whenever $x_i\ge\delta$. For every fixed $V\ge1$, the first node $x_j\ge V\delta$ satisfies $x_j\le B\delta$ for some fixed $B$ and $\max_{i<j}h_i/\delta\to0$.

Consider $z=1+\delta^2 y_d$ with $y_d\to y\ne0$. Put $\tau=\operatorname{sign}(y)$ and $u=|y|/4$. Then $D_0\ge2u\delta^2$ eventually. For arbitrary $\varepsilon>0$ use (iii) to choose $M,U$, and put $W=\max(U,U_0)$. With $p$ from the amplification estimate choose
\[
 V\ge\max\big(1,M,M_0,\sqrt{4W/(pA)}\big).
\]
At the first node $x_j\ge V\delta$, amplification gives $D_j\ge W\delta^2$ eventually. Since $x_j\to0$, persistence applies from there on. Thus (iii) gives $|F_i-g_{c(\tau)}(x_i)|\le\varepsilon x_i$ for every $i\ge j$. The choices depending on $y$ and $\varepsilon$ enter only the proof. The grid spacing was fixed using the scales alone.

Summing Eq.~\eqref{eq:bflogtrack} at $c=c(\tau)$ with Eq.~\eqref{eq:bflogwide} before $j$ gives $|V_{c,N}-1|\le |z-1|+u_c J_c\sum_i h_i^2+u_c k_c(L x_j^2+\varepsilon)$.
Since $\sum_i h_i^2\le\max_i h_i$, the right side tends to zero on taking $d\to\infty$ and then $\varepsilon\downarrow0$. From $V_{c,N}=\theta_N z/c$ we obtain $\theta_N\to c(\tau)$.

Finally $\sqrt d(z-1)=\sqrt2\,T_d/(z+1)\Rightarrow\mathcal N(0,1/2)$. The preceding sequential convergence is uniform for fluctuations in compact sets avoiding zero, by subsequence compactness. Tightness and the absence of an atom at zero therefore give convergence of the normalized output radius to the balanced law on $\{a,b\}$ in distribution. The uniform coefficient bound and $\E z^4\le3$ give convergence in $W_2$. The normalized target radius has the same $W_2$ limit since $z\to1$ in mean square. Both vector laws are rotationally invariant, so coupling their radii with a common uniform direction gives the claimed vanishing $D_d$.
\end{proof}

\paragraph{Why uniform posterior accuracy is stronger.}
For each fixed $d$, as $x\downarrow0$ we have $H_1-H_0\to0$ and $\mathcal D$ tends to $\sigma^4$ times the variance of $\tanh(T_d)$ under the probability measure with density $Z_d$ relative to the source. This variance is positive by strict monotonicity. Thus $F_d=g_r+o(x)$ uniformly in $R$. Yet at every $0<x<1$ the exact posterior gain $g(x,R)$ tends to $g_b(x)$ as $R\to\infty$, since the broad Gaussian dominates the tail. Consequently for every $d$,
\[
 \sup_{0<x<1,\ R\ge0}\frac{|F_d(x,R)-g(x,R)|}{x}
 \ \ge\ \lim_{x\downarrow0}\frac{g_b(x)-g_r(x)}{x}
 \ =\ \frac{b^2-a^2}{2\sigma^2}.
\]
The error condition in Eq.~\eqref{eq:gainerror} thus fails for this fitted feature.

\subsection{Finite budgets for the bounded readout}\label{app:fitgrids}
We compare the same population fields as in Theorems~\ref{thm:bounded} and~\ref{thm:boundedlog} on the same normalized radial quantiles. For each elapsed time we integrate the normal equations on the probability scale of the tilted $\chi^2_{d+2}$ law. The two resolutions use $256,1024$ Gauss--Legendre nodes and $4096,32768$ midpoint probabilities for transport respectively. To evaluate $D_d$, sort the absolute output radii and compare them with mixture quantiles found by bisection between the two component quantiles. The first wins in Table~\ref{tab:eulermain} agree at both resolutions. We test every integer budget from 2 through $35,35,35,60,100,180$ respectively in increasing order of dimension. This search assumes no monotonicity.

\paragraph{Mass at the feature boundary.} At $d=128$ and $t=.75$, put $v_j=(.75\sigma)^2+s_j^2/16$, $m=(v_0+v_1)/2$ and let $F$ be the $\chi^2_d$ distribution function. On the path, $\Pr(h_d<0)=\tfrac12\sum_j F(dm/v_j)=.53065$. After the first uniform Euler step of width $1/4$, it is $F(dm/(.75\sigma)^2)=.94930$. This measures the sign of the feature. The direction of motion also depends on the fitted intercept. With 32,768 quantiles the median normalized terminal radii are $.04965$ for the product and $.47873$ for addition. The fractions below $(s_0+s_1)/2$ are $.99619$ and $.93195$. This second threshold alone poorly distinguishes the output laws.

\paragraph{Feature sensitivity.} With $u=\|y\|^2/d$ and $g(u)=A+B h_d(u)$ the Jacobian of $yg(u)$ is $gI+(2/d)g'yy^\top$. At $u=m$, $g=A$ and $g'=B\sqrt{d/2}/m$, giving radial eigenvalue $A+B\sqrt{2d}$ and tangential eigenvalues $A$. At $d=128$, the first uniform Euler win for $\tanh(\alpha\sqrt{d/2}(R^2/m-1))$ is at $24,15,11$ calls for $\alpha=.5,1,2$ respectively. At nine calls exact regression costs $.14444$, the additive fit costs $.15999$ and the three products cost $.28860,.24486,.20081$. This distinguishes a common asymptotic step order from the first budget at which the readouts exchange rank. The constructed grid at $N=\lceil4\log d\rceil$ is an illustrative finite choice. Theorem~\ref{thm:boundedlog} specifies the existence of a spacing and does not identify the best finite constant.

\paragraph{Changing only the sampler.} At four calls use one midpoint step ending at $\delta$ and one Heun step ending at $1$. At higher budgets use midpoint on a shifted-log grid, with nodes $x_i=\delta[(1+1/\delta)^{2i/N}-1]$. We use the optimal isotropic Gaussian scale as a benchmark. If $z_i$ are unit Gaussian radial quantiles and $t_i$ the target mixture quantiles, its estimated scale is $\sum_i z_i t_i/\sum_i z_i^2$. All columns give $D_d$.
\begin{center}\small
\begin{tabular}{@{}r r r r r r r@{}}\toprule
&Best Gaussian&Uniform Euler&\multicolumn{4}{c}{Bounded product with the budget-dependent rule}\\
\cmidrule(l){4-7}
$d$&scale cost&Product, 4&4&8&16&32\\\midrule
8&.10306&.15984&.04805&.03309&.02955&.02885\\
128&.15861&.39217&.07668&.09787&.05290&.04269\\
2,048&.17476&.40612&.13797&.10455&.03508&.01834\\
$2^{16}$&.17930&.40654&.20373&.12925&.03963&.01237\\
$2^{20}$&.18003&.40660&.23105&.19617&.05566&.01450\\
$2^{24}$&.18022&.40662&.24500&.29244&.07213&.01883\\\bottomrule
\end{tabular}
\end{center}
The four-call mixed rule beats the best Gaussian scale for the first three dimensions and loses at the three larger ones. The rule changes at eight calls, so a larger budget can hurt at that transition. Theorem~\ref{thm:hybrid} treats the exact posterior. The table concerns the fitted $h_d$ and supplies no asymptotic midpoint guarantee. The comparisons reuse the same population coefficients wherever query times agree. Appendix~\ref{app:mixed} applies these schedules to trained radial networks.
\subsection{Reversal with an approximate radial representation}\label{app:approxfeature}

Theorem~\ref{thm:interface} makes a representability assumption. Here the gain need only have a nonzero projection on the centered radial features for a strict regression improvement. Whether that improvement leads to worse sampling depends on a separate condition at the visited states.

\paragraph{Setup.}
Fix a dimension $d\ge1$ in the balanced mixture. Work in elapsed time $x$, using the same sign for every gain. At each time $Y$ has the population path law, $R=\|Y\|/\sqrt d$ and $G=G_x(Y)$ is the exact posterior gain. Write $m=\E R^2>0,\quad \E_w U=m^{-1}\E[R^2U],\quad \phi_c=\phi-\E_w\phi,\quad G_c=G-\E_wG $.
Both readouts use the constant, $Y_i$ and the same vector of $k$ measurable radial features $\phi=\phi(x,R)$. Coefficients may depend on time and coordinate. Assume $\E_w(\|\phi\|^2+G^2)<\infty$ and take finite-risk candidates. Put
$\Sigma=\E_w[\phi_c\phi_c^\top]$ and $b=\E_w[\phi_cG_c]$. Use measurable representatives at the solver queries and assume the two risk functions are integrable in time. As in Theorem~\ref{thm:interface}, the population projection specifies a function up to null sets. The solver comparison concerns the actual representatives used, including their boundary values.

\begin{theorem}[Approximate-feature reversal]\label{thm:approxfeature}
Use $1,y_i,\phi$ in the balanced setting, with finite weighted second moments and measurable finite-risk optima. The system $\Sigma a=b$ is solvable. StateAffine reduces Sum3 risk per coordinate by $mb^\top a$ at that time, strictly if $b\ne0$. Let $r_A,r_T$ be posterior and time-only root costs $\sqrt{D_d}$ on a fixed grid. Assume measurable outputs with finite second moments. If the sum of the two normalized root mean square deviations from their respective reference outputs is below $r_A-r_T$, StateAffine has higher transport cost.
\end{theorem}

\begin{proof}[Proof of Theorem~\ref{thm:approxfeature}]
\emph{Reduction to a slope.}
At coordinate $i$ the target conditional mean is $Y_iG$. Every Sum3 output is an even function plus $cY_i$. StateAffine also permits a term $Y_i a^\top\phi_c$ and the even term proportional to $Y_i^2$. Averaging the loss at $Y$ and $-Y$ removes the cross term between even and odd errors. The even part can be set to zero. For any radial square-integrable residual $H$ under the weighted law, exchangeability gives $\E[Y_i^2H^2]=\E[R^2H^2]$. The best additive slope is $\E_wG=g_r(x)$ by Theorem~\ref{thm:adaptive}. Centering makes the optimal intercept the same in the product class. The remaining problem is to approximate $G_c$ by $a^\top\phi_c$.

\emph{Projection and strictness.}
In ordinary $L^2$ put $g=RG_c$ and $Az=Rz^\top\phi_c$. Both are orthogonal to $R$. The range of $A$ is finite dimensional, hence closed. The orthogonal projection of $g$ onto this range has a preimage $a$. Orthogonality gives
\[
 \langle Aa,Az\rangle=\langle g,Az\rangle
 \quad\text{for all }z,\qquad
 \langle Aa,Az\rangle=m z^\top\Sigma a,\qquad
 \langle g,Az\rangle=m z^\top b .
\]
Thus $\Sigma a=b$ has a solution even when features are redundant. Choosing the Moore--Penrose solution $a=\Sigma^\dagger b$ yields the equivalent gain $m b^\top\Sigma^\dagger b$. For any solution, any coefficient vector $z$ and any intercept change $u$, $\|g-Az-uR\|_2^2=\|g-Aa\|_2^2+\|Aa-Az\|_2^2+m u^2 $.
In particular the projected response is unique in $L^2$. The optimal product slope is $\E_wG+a^\top\phi_c$. Setting $z=0$ and $u=0$ gives $\Delta(x)=\|g\|_2^2-\|g-Aa\|_2^2 =\|Aa\|_2^2=\langle g,Aa\rangle=m b^\top a $.
The common irreducible regression error cancels. A direction $z$ with $z^\top b\ne0$ forces $Aa\ne0$. Conversely if $b=0$ the gain is zero. Thus $\Delta$ is nonnegative and strictly positive wherever $b\ne0$. Integration gives strict improvement if this set has positive measure. All times can use the same underlying space by drawing a common label and standard Gaussian and scaling the Gaussian at each time.

\emph{Transport on a prescribed grid.}
For $j=A,T$, let $X^j$ follow the exact adaptive and time-only recursions respectively and $Y^j$ follow the product and additive readouts. Each pair starts at the same draw. Write
\[
 e_j=\left(\E\|Y^j_N-X^j_N\|^2/d\right)^{1/2}.
\]
For the corresponding reference and readout root costs $r_j,\widehat r_j$, the reverse triangle inequality and this particular coupling give $|\widehat r_j-r_j|\le e_j$. Consequently $\widehat r_A-\widehat r_T\ge r_A-r_T-e_A-e_T>0 $.
Squaring preserves the ordering. For the canonical additive optimum $e_T=0$. Under the additional hypotheses of Theorem~\ref{thm:rollout}, $e_j\le(\E[(b_N^j)^2]/d)^{1/2}$. Substituting these upper bounds into the sufficient condition gives a second, potentially less decisive test.
\end{proof}

\paragraph{A single feature can suffice.}
For a direction with $z^\top\Sigma z>0$, Cauchy--Schwarz applied to $\langle Aa,Az\rangle$ gives $\Delta(x)\ge m(z^\top b)^2/(z^\top\Sigma z)$. The scalar case attains equality. A constant feature alone has no centered direction. At the opposite extreme, if the centered span contains $G_c$, the residual vanishes and the canonical representative recovers Theorem~\ref{thm:interface}. Neither the covariance nor the training loss controls a local defect at an atypical solver state.

\subsection{Readout fitting on identical learned features}\label{app:refit}
\paragraph{Comparison.}
Freeze each of the nine adaptive networks of Appendix~\ref{app:learnradial}. At each elapsed time give both interfaces the constant, the output coordinate and all 32 activations in the final hidden layer. The activations are even because the trunk sees radius and time. Fit to the known Gaussian regression target. For Sum3 use the analytic time-only slope, which is the optimum for these features. For StateAffine solve the normal problem in Theorem~\ref{thm:approxfeature} on the retained directions of the weighted design. This comparison isolates the algebraic readout conditional on an adaptive representation. It uses the law for fitting and gives the coefficients freedom at each time. It does not measure how readily an end-to-end network learns those coefficients.

\paragraph{Quadrature and conditioning.}
For $q$ equally spaced midpoint probabilities, use the $\chi_d$ quantiles to construct $q$ normalized radii per component of the training marginal. Center the feature columns with weights proportional to $R^2$, multiply each centered row by $R$, and fit the response $R(G-g_r)$. We use a relative singular-value cutoff of $10^{-6}$ and fix the intercept to the population value $g_r$. The source and target use $q$ radial quantiles each. We recompute the readout at every Euler and midpoint query. The two boundary slopes are exact. For the excess over the posterior, hold the fitted coefficients and centering fixed. Integrate against a separate rule for the marginal at each time. Transform Gauss--Legendre nodes on $[-11,11]$ with standard normal density weights via $z\mapsto F^{-1}_{\chi^2_d}(\Phi(z))/d$, using the inverse survival function in the upper tail. The first two columns use 128 time nodes on $[0,1]$ and 1,200 radial nodes per component. For Sum3 the excess is $\E[R^2(G-g_r)^2]$.

\begin{center}\small
\begin{tabular}{@{}rrrrrrrr@{}}\toprule
 &\multicolumn{2}{c}{Excess over posterior}&\multicolumn{2}{c}{Four Euler calls}&\multicolumn{2}{c}{32 Euler calls}&Four-call\\
$d$&Product&Sum3&Product&Sum3&Product&Sum3&product wins\\\midrule
8&$6.11\,10^{-7}$&.08132&\textbf{.11102}&.11587&\textbf{.00320}&.10596&3/3\\
128&$4.87\,10^{-7}$&.10986&.37475&\textbf{.16275}&\textbf{.03256}&.16916&0/3\\
2,048&$1.07\,10^{-8}$&.11438&.40612&\textbf{.17719}&\textbf{.08751}&.18862&0/3\\\bottomrule
\end{tabular}
\end{center}
Here Product denotes StateAffine. Values average three seeds at $q=4096$. The first two columns measure field error per coordinate. Pairs of solver columns measure $D_d$. The product reduces field error in all nine cases. At four calls the low-dimensional result differs from the separately optimized gains. At $d=8$ the refitted product already wins, consistent with the population ordering at this dimension.

\paragraph{Resolution of the field diagnostic.} At 32, 96 and 128 time nodes the mean product excess at $d=128$ is $4.61,4.99,4.87$ in units of $10^{-7}$. At $d=2048$ the corresponding estimates are $.598,.997,1.067$ in units of $10^{-8}$. At $d=8$ they are $6.10,5.99,6.11$ in units of $10^{-7}$. Halving the radial order changes the means by less than $.001\%$. The singular-value cutoff changes the effective regression dimension with time. These are numerical diagnostics. The conclusions concern the risk ordering and the endpoint comparisons.

\paragraph{Changing the feature set.}
Compare the same two heads with a single even feature equal to the frozen scalar gain, and with the full hidden layer at a second cutoff of $10^{-10}$. At each resolution a design gives $9\times3\times2\times4=216$ comparisons on the grids, solvers and budgets of Appendix~\ref{app:gridstudy}. Each design agrees with the original paired networks in 213 cases and with the exact fields in 213 cases. The disagreements with the networks are at $(d,N)=(8,4)$ and those with the population fields at $(2048,16)$, all on uniform Euler. The two resolutions $q=1024,4096$ agree on the winners in all $3\times216$ comparisons. These are repeated evaluations of nine feature sources.

\paragraph{Relation to trajectory error.} For the $10^{-6}$ cutoff at $q=4096$, the propagated bound of Appendix~\ref{app:margins} resolves all six four-step uniform Euler reversals. It abstains on all three $d=2048$ comparisons at 16 uniform steps. The test applies to these discrete radial laws. Truncation and quadrature approximate the regression optimum.
\subsection{Why marginal accuracy does not settle a numerical ranking}\label{app:rare}
The margin in Theorem~\ref{thm:approxfeature} concerns errors along solver trajectories. Could we replace it by an arbitrarily small uniform-in-time marginal error? Even the population optimum on a single shared feature gives a counterexample. We use a bounded, measurable readout with plateaus of positive width. The change occurs on a space--time region of positive training probability for every finite $d$.

\begin{theorem}[Marginal accuracy can change the winner]\label{thm:rare}
For $p=1/2$, $(s_0^2,s_1^2,\sigma)=(1/101,.9,.487)$, a bounded shared radial feature $H_d$ satisfies $\sup_x\E[R^2(H_d-G)^2]\le Ce^{-cd}$ for constants $C,c>0$. For large $d$, the optimal StateAffine readout lowers risk and beats Sum3 in one midpoint step, where the exact posterior loses.
\end{theorem}
\begin{proof}[Proof of Theorem~\ref{thm:rare}]
\par\noindent\textbf{Two-call geometry.}
Take $a=1/\sqrt{101}$, $b=3/\sqrt{10}$, $\sigma=.487$, $r^2=(a^2+b^2)/2$, and $\bar s=(a+b)/2$. Let $V_j(x)=\sigma^2(1-x)^2+j^2x^2$ and $g_j(x)=(j^2x-\sigma^2(1-x))/V_j(x)$ for $j\in\{a,b,r\}$. Put $A=g_a$, $B=g_b$ and let $G$ be the posterior gain. The initial gain is $-1$. At $x_*=1/2$ the trial state is half the source draw. A single Gaussian gain gives limiting output radius $c(j)=\sigma(1+g_j(x_*)/2)=2\sigma j^2/(\sigma^2+j^2)$.
The exact adaptive and additive limits are respectively $c(a)$ and $c(r)$ by Appendix~\ref{app:midpoint}. Here $c(a)\simeq .03903<\bar s\simeq .52409<c(r)\simeq .64024$. Set
\[
 k=\frac{2(\bar s/\sigma-1)-A(x_*)}{B(x_*)-A(x_*)},\qquad
 h_{u,v}(q)=
 \begin{cases}
 u+k(v-u),&q\le .060,\\
 u,&.060<q\le .15,\\
 v,&q>.15 .
 \end{cases}
\]
The choice of $k$ makes $\sigma(1+h_{A(x_*),B(x_*)}(0)/2)=\bar s$. Use elapsed time and the squared normalized radius $q=R^2$. Define the shared scalar feature $H_d$ by $h_{A(x),B(x)}(q)$ on $I=[.499,.501]$ and by $G$ elsewhere. The time window has fixed width. Outside it use the canonical exact optimum. Inside it $B>A$ and every affine function of $H_d$ is exactly one $h_{u,v}$, with free values on the two outer bins. By reflection the additive optimum is still $g_r$.

\par\noindent\textbf{A bound uniform over the window.}
Put $Z=\|Z_0\|^2/d$ for a standard Gaussian $Z_0$ and $\epsilon_d=e^{-10^{-5}d}$. On $I$, the two variances $V_a,V_b$ belong to $[.0614,.064]$ and $[.27,.30]$. If $.98\le Z\le1.02$, then $V_aZ$ lies in the middle bin and $V_bZ$ in the upper bin. For the complementary event $E$, $\E[Z\mathbf{1}_E]\le 5\epsilon_d $.
Indeed, let $T_{t,u}=\exp(td(Z-u))$. For $(t,u)=(-.005,.98),(.005,1.02)$ the Gaussian moment formula gives
$\E T_{t,u}=\exp(-tud)(1-2t)^{-d/2}\le\epsilon_d^2$
using $\log z\ge 1-1/z$. The sum $T$ dominates $\mathbf{1}_E$.
Use $Z\mathbf{1}_E\le\epsilon_d Z^2+T/\epsilon_d$ and $\E Z^2=1+2/d$.

\par\noindent\textbf{The population optimum.}
At a fixed $x\in I$ write $S_d(u,v)$ for
\[
 \frac12\sum_{j\in\{a,b\}} V_j\,\E\left[Z\big(h_{u,v}(V_jZ)-g_j\big)^2\right].
\]
Conditioning on the state subtracts the same irreducible variance from every candidate, since the conditional mean of the component gain is $G$. Thus $S_d$ has the same minimizers as the weighted posterior loss, and dominates it. In particular $\E[R^2(H_d-G)^2]\le S_d(A,B)\le 5\epsilon_d (A-B)^2[1+k^2+(k-1)^2]$.
The first error is zero off $I$ and $|A|,|B|\le20$ on $I$. This proves the asserted uniform bound. Restricting the score to the two correctly assigned shells gives, when $5\epsilon_d\le 1/2$, $(u-A)^2+(v-B)^2\le100 S_d(u,v)$.
This finite quadratic is coercive and strictly convex since the two shell values vary independently with positive weight. Its unique minimizer $(u_d,v_d)$ is measurable in $x$ by the nonsingular two-variable normal equations. Its score is at most $S_d(A,B)$. Hence $(u_d,v_d)\to(A,B)$ uniformly on $I$. A constant $u=v$ has squared parameter error at least $(A-B)^2/2$. The gap $B-A$ is continuous and positive on $I$, so the product strictly improves integrated risk for large $d$.

\par\noindent\textbf{The solver sees the third value.}
At the midpoint query $q=\sigma^2 Z/4\to .05929225<.060$ in probability. Thus the fitted gain converges to $A(x_*)+k(B(x_*)-A(x_*))$. The output radius converges to $\bar s$ in $L^2$ by bounded coefficients and the Gaussian fourth moment. With $L(z)=(b-a)^2/4+(z-\bar s)^2$, the radial transport limit yields
\[
 \lim D_d(\text{fitted product})=L(\bar s)\simeq .180276
 <L(c(r))\simeq .193766 <L(c(a))\simeq .415561 .
\]
The strict limits give the ranking for all sufficiently large dimensions.
\end{proof}
The feature is constructed with knowledge of the mixture. The result rules out marginal accuracy alone as a uniform guarantee over measurable features. It does not assert that this specific feature arises from training or that the sufficient bound of Theorem~\ref{thm:approxfeature} is necessary.
\subsection{The contribution of each query at four calls}\label{app:queryaudit}
We isolate the effect of evaluating a fitted or population slope at each query. The experiment uses the $d=2048$ networks (seeds 13, 37 and 71) and the same target as Appendix~\ref{app:learnradial}. We report $D_d$, estimated by sorting absolute normalized radii and pairing them with target quantiles.

\paragraph{Fixed nodes for both fields.}
Use two explicit midpoint steps with elapsed nodes $(0,\delta,1)$, where $\delta=d^{-1/4}\simeq .14865$. The split is one of several evaluated node choices, making the comparison exploratory. The split depends on $d$ and the test uses one finite dimension. Theorem~\ref{thm:midpoint} quantifies over grids held fixed as $d$ grows. The exact posterior costs $.102902$, below the time-only cost $.185576$. The trained radial network costs $.306049$ against $.185564$ for the paired time-only fit. The winner changes for every seed, including at splits $.15$, $.157$ and $.16$. At $.25$ the exact and trained radial fields both lose.

\paragraph{Holding the first three evaluations fixed.}
At the initial time the analytic and trained adaptive gains equal $-1$. At each of the three remaining calls choose either the analytic posterior gain or the trained gain on the state produced by the preceding choices. This gives eight interventions. For source radius $S$, second and third gains $g_2,g_3$ and last gain $g_4$, compute
\[
 H=(1-\delta/2)S,\quad Y=S+\delta H g_2(\delta/2,H),\quad
 V=Y+\tfrac{1-\delta}{2}Yg_3(\delta,Y),\quad
 Y^+=Y+(1-\delta)Vg_4((1+\delta)/2,V).
\]
The entry in each cost column is a mean over three seeds at 65,536 source quantiles. Mass is the output fraction with $|Y^+|>\bar s$ when using the exact fourth evaluation. With a trained fourth evaluation that fraction is zero in each row.
\begin{center}
\begin{tabular}{llrrr}\toprule
Call 2 & Call 3 & Exact call 4 & Trained call 4 & Mass, exact call 4\\\midrule
Exact & Exact & .102902 & .296234 & .367996\\
Exact & Trained & .148924 & .309332 & .301458\\
Trained & Exact & .106147 & .297310 & .366353\\
Trained & Trained & .139440 & .306049 & .317891\\\bottomrule
\end{tabular}
\end{center}
On this grid every combination with the population fourth call beats the time-only network. Every combination with the fitted fourth call has higher cost. The second and third calls affect the size of the gap. For $x=(1+\delta)/2$, measure $\E[R^2(g_\theta(x,R)-G(x,R))^2]$ at two input distributions. The path law draws both component radii at $x$ with equal weight. The solver law uses $V$ from the trained first three calls.
\begin{center}
\begin{tabular}{rrr}\toprule
Seed & Path law & Solver law\\\midrule
13 & $2.67\cdot10^{-6}$ & .50543\\
37 & $8.59\cdot10^{-7}$ & .50405\\
71 & $5.72\cdot10^{-6}$ & .42394\\\bottomrule
\end{tabular}
\end{center}
The solver changes the distribution of inputs at the same time. The intervention establishes sensitivity to the gain on those inputs. In contrast, the coarse Euler reversal in Theorem~\ref{thm:interface} occurs with zero field error. Both effects can matter in learned models.

\paragraph{Refitting on the same trunk.}
The projection in Appendix~\ref{app:refit} uses the known training law to refit the slope separately at each query time. The additive cost is $.185576$ in every row. The last two columns evaluate hybrids of the projected and exact posterior gains.
\begin{center}
\begin{tabular}{lrrr}\toprule
Features & Product refit & Only last call exact & Only last call refitted\\\midrule
32 units, $10^{-6}$ & .305916 & .102886 & .305917\\
32 units, $10^{-10}$ & .304989 & .102902 & .304989\\
Scalar gain & .308044 & .146565 & .296371\\\bottomrule
\end{tabular}
\end{center}
We use 16,384 quantiles per component for refits. The fitted-product ranking persists at 1,024 and 4,096. For trained gains the intervention rankings also persist at 4,096 and 16,384. These resolutions check numerical sensitivity. They do not provide independent runs.

\paragraph{Choosing the grid separately for each field.}
The fixed-grid comparison keeps calls at identical times. A second question is whether the user can reduce the gap by tuning each field. We retain the nine candidates of Appendix~\ref{app:selectmesh} and allow two Heun steps with interior node $j/100$, $1\le j\le99$. For $F(x,y)=yg(x,y)$ the step uses $P=y+hF(x,y),\quad y^+=y+\tfrac h2[F(x,y)+F(x+h,P)] $.
Choose the smallest mean cost on two seeds per field and evaluate the remaining seed. The four-call budget applies to inference and excludes search. The table uses 16,384 quantiles. The winners agree at 4,096.
\begin{center}
\begin{tabular}{lrrr}\toprule
Candidates per field & Adaptive & Time-only & Difference\\\midrule
Three Euler and six midpoint grids & .326680 & .177248 & .149432\\
Same menu plus 99 Heun grids & .176934 & .174762 & .002172\\\bottomrule
\end{tabular}
\end{center}
Every fold selects Heun with split $.11$ for the adaptive network and $.66$ for the time-only network in the larger menu. The adaptive costs are $.176417,.176741,.177642$ in seed order. The time-only model still wins in each fold, although the mean gap falls by $98.5\%$. This test changes the solver family and the search size together. It gives no global optimum and the candidate design uses knowledge of the difficult setting. It is separate from the 36 comparisons in the main selection panel.
\subsection{How much can the feature vary?}\label{app:plateaus}
The midpoint trial and the two training shells occupy disjoint intervals of squared radius in the limit. This gives freedom to set the gain on the trial shell. We can quantify that freedom and remove both discontinuities of the construction in Appendix~\ref{app:rare}.

\begin{theorem}[Robust interval and smooth feature]\label{thm:robust}
Use the law and notation of Theorem~\ref{thm:rare}. Put $c_0=c(a)$, $c_1=c(b)$, $c_T=c(r)$, $\Delta=c_1-c_0$ and $k_-=(2\bar s-c_T-c_0)/\Delta,\quad k_+=(c_T-c_0)/\Delta$.
For each fixed $k\in[0,1]$ there is a shared bounded feature $H_d(x,q)$, smooth jointly in elapsed time and squared normalized radius, with $\sup_{0\le x\le1}\E[R^2(H_d-G)^2]\le8000e^{-10^{-5}d}$.
The timewise optimal affine gain on this feature strictly lowers integrated regression risk relative to the additive readout for sufficiently large $d$. Its one-step midpoint cost tends to $L(c_0+k\Delta)$. This limit is smaller than $L(c_T)$ exactly for $k_-<k<k_+$, with ties exactly at the endpoints. The same limit and criterion hold for the three bins of Appendix~\ref{app:rare} with this $k$.
\end{theorem}

\begin{proof}[Proof of Theorem~\ref{thm:robust}]
Let $s(u)=\eta(u)/(\eta(u)+\eta(1-u))$, where $\eta(u)=\exp(-1/u)$ for $u>0$ and $0$ otherwise. This smooth step is zero up to $0$ and one from $1$ onwards. Define $P=s((q-.070)/.13),\quad F_k(q)=P+(1-P)k\,s((.0601-q)/.0001),\quad w(x)=s((x-.499)/.0005)s((.501-x)/.0005)$.
Write $h_{u,v}(q)=u+F_k(q)(v-u)$ and set
\[
 H_d(x,q)=G(x,q)+w(x)\big[h_{A(x),B(x)}(q)-G(x,q)\big].
\]
Both weights are in $[0,1]$. For the equal priors, $G=(p_a A+p_b B)/(p_a+p_b)$ with
$p_j=\exp[-(d/2)\log(2\pi V_j)-dq/(2V_j)]$.
Positive variances make this a smooth function. All gains are bounded on the path since they are convex combinations of the two bounded slopes. Composing with $q=\|y\|^2/d$ is smooth also at $y=0$.

\paragraph{Training shells.}
On $I$ and $.98\le Z\le1.02$, we have $.0601\le V_a Z\le .070$ and $V_b Z\ge .20$. Thus $F_k$ equals zero and one respectively. The label error vanishes there. Off these shells, convexity bounds its squared value by $(A-B)^2$. The weighted tail estimate in Appendix~\ref{app:rare} gives $S_d(A,B)\le5\epsilon_d(A-B)^2$. Conditioning bounds the discrepancy of $h_{A,B}$ by this score. Multiplying by $w^2$ gives the displayed bound as $|A-B|\le40$ on $I$ and $w=0$ outside.

\paragraph{Optimal readout.}
On $[.4995,.5005]$, $w=1$. Since $B>A$, the affine gains $c+mH_d$ are precisely $h_{u,v}$ with $u=c+mA$ and $v=c+mB$. The two-shell lower bound of Appendix~\ref{app:rare} applies unchanged. Thus the fitted pair converges to $(A,B)$ uniformly there and strictly improves on every constant on this interval for large $d$. Elsewhere a constant remains feasible. For clarity, at each time take the weighted regression slope $\operatorname{Cov}(G,H_d)/\operatorname{Var}(H_d)$ under the $R^2$ tilt, using slope zero if the denominator vanishes, and match the weighted mean. These moments are measurable, and optimal risk is bounded by that of the constant. At the initial time the gain is $-1$. Reflection again gives $g_r$ for Sum3. These choices give the integrated strict inequality.

\paragraph{Sampler shell.}
The trial squared radius tends to $.05929225$ and $F_k=k$ throughout $q\le .060$. The bounded fitted coefficients at the midpoint give the same radial convergence argument, now to $c_0+k\Delta>0$. Only the three plateau values and $0\le F_k\le1$ entered the argument, so the hard bins work as well. Since $\Delta>0$ and $c_T>\bar s$, the strict comparison is equivalent to
$|c_0+k\Delta-\bar s|<c_T-\bar s$. Solving yields the stated open interval and the two equality cases.
\end{proof}

The endpoints satisfy $.50410<k_-<.50411$ and $.82151<k_+<.82152$. Thus even $k=.6$ works without matching the optimal radius. Each strict limit implies the same finite-dimensional ranking eventually for that fixed $k$. At a tie the limit alone does not order finite dimensions. Smoothness applies to the feature. We impose no derivative bound uniform in dimension and require no smoothness of the fitted timewise coefficients.

\subsection{Where the trial and training distributions separate}\label{app:finitebins}
For the three bins and the center-matching value $k\simeq .662807$ of Theorem~\ref{thm:rare}, we compute the population projection directly. If $Z\sim\chi_d^2/d$, multiplying its density by $Z$ gives
$\E[Z\mathbf1_{Z\le t}]=\Pr(\chi^2_{d+2}\le dt)$ by the gamma recurrence. For each component $j$, difference this CDF at bin edges divided by $V_j$. Multiply the resulting masses by $V_j/2$ and solve weighted least squares against $g_j$ with rows $(1-k,k),(1,0),(0,1)$. This calculation uses no fitted neural parameters.
\begin{center}\small
\begin{tabular}{@{}rrrrrrr@{}}\toprule
$d$ & Narrow & Trial & $S_d(A,B)$ & Posterior & Sum3 & Fitted product\\\midrule
8&.54385&.57580&.13164&.25915&.10527&.12006\\
128&.42490&.55439&.04613&.41398&.16780&.12558\\
2,048&.18032&.65205&.02110&.41515&.18706&.12556\\
8,192&.03260&.77820&.00386&.41536&.19039&.14044\\
32,768&.000110&.93630&$1.30\,10^{-5}$&.41546&.19208&.16784\\
65,536&$8.55\,10^{-8}$&.98438&$1.02\,10^{-8}$&.41549&.19257&.17658\\
524,288&$8.18\,10^{-50}$&$>.99999$&$9.74\,10^{-51}$&.41554&.19334&.17993\\\bottomrule
\end{tabular}
\end{center}
Narrow and Trial are the unweighted probabilities that $q\le .060$ under the narrow training component and the midpoint trial. The score bounds posterior discrepancy at this time only. The last three columns estimate $D_d$ by 65,536 ordered radial quantiles. At 16,384 nodes the rankings agree. The fitted product loses to Sum3 at $d=8$ and wins at every larger dimension tested. These computations use the hard bins.

\paragraph{Direct check of the smooth feature.}
At the trial time $w=1$. Fit the intercept and slope on $F_k$ using the first two moments of $F_k(V_j Z)$ under the $Z$ tilt for each component. We integrate the constant regions by the same CDF identity and use 192-point Gauss--Legendre quadrature on each transition interval. The table gives fitted midpoint costs at 65,536 source quantiles. Bold entries beat Sum3.
\begin{center}\small
\begin{tabular}{@{}rrrrrrrr@{}}\toprule
$d$ & $k=.4$ & $.5$ & $.6$ & $.7$ & $.8$ & $.9$ & Sum3\\\midrule
8&.18783&.16013&.13425&.11157&\textbf{.09317}&\textbf{.07977}&.10527\\
128&.23505&.18961&\textbf{.14857}&\textbf{.11377}&\textbf{.08663}&\textbf{.06773}&.16780\\
2,048&.21496&\textbf{.17605}&\textbf{.14371}&\textbf{.11847}&\textbf{.10053}&\textbf{.08967}&.18706\\
32,768&.21381&\textbf{.18871}&\textbf{.17373}&\textbf{.16888}&\textbf{.17416}&\textbf{.18957}&.19039\\
65,536&.21608&.19270&\textbf{.17990}&\textbf{.17769}&\textbf{.18606}&.20503&.19257\\
524,288&.21705&.19421&\textbf{.18207}&\textbf{.18065}&\textbf{.18994}&.20995&.19334\\\bottomrule
\end{tabular}
\end{center}
At 96 points and 16,384 quantiles every comparison agrees and the largest absolute cost change for the product is below $2.3\cdot10^{-7}$. The interval describes limiting costs. At $d=2048$, $k=.9$ wins despite lying outside it. At $d=65{,}536$ and $524{,}288$ the six tested weights have the predicted signs. The two resolutions test numerical sensitivity without certifying rounding errors.
\subsection{Can sampler choice avoid the inaccurate query?}\label{app:mixed}
The intervention in Appendix~\ref{app:queryaudit} uses an oracle for the fourth gain. The same diagnosis suggests a test that uses only the fitted model and the two prescribed boundary values. Write M for explicit midpoint and H for Heun. Fix $d=2048$ and $\delta=d^{-1/4}$. The first letter advances from zero to $\delta$, the second from $\delta$ to one. The resulting four-call costs use 65,536 quantiles.
\begin{center}\small
\begin{tabular}{@{}lrrrr@{}}\toprule
Stages & Exact A & Exact T & Fitted A & Fitted T\\\midrule
MM & .102902 & .185576 & .306049 & .185564\\
MH & .131908 & .203432 & .137873 & .203142\\
HM & .330935 & .186062 & .376047 & .185986\\
HH & .231360 & .202990 & .212390 & .202757\\\bottomrule
\end{tabular}
\end{center}
MM and MH share their first three calls. For $h=1-\delta$, $Y$ the intermediate state and $F=Yg_3(\delta,Y)$, MH returns
$Y+\tfrac h2[F+(Y+hF)]$ since the terminal gain is one. This avoids evaluating a learned gain at $(1+\delta)/2$. The change also alters the final quadrature weights and trial state. The exact adaptive field does better with MM, whereas the learned adaptive field reduces its cost by $55\%$ with MH. The three MH costs are $.136368,.138302,.138947$. At $d=128$ the fitted MH means are $.065760$ and $.161944$. Every scheme is charged four field evaluations. With the prescribed initial and terminal slopes, MH requires only two interior network evaluations, MM three.

\paragraph{Comparison with every Gaussian scale.}
A scalar time-only linear field on a deterministic common grid maps the Gaussian source to a scaled Gaussian under these explicit Runge--Kutta updates. Each stage is a scalar multiple of the initial state by induction. By Corollary~\ref{cor:trade} its cost is at least $r^2-b_\star^2$, including a possible zero scale by continuity. At matched quantiles let $z_i,t_i$ be normalized standard Gaussian and target radii. We estimate the optimum by minimizing $\sum_i(bz_i-t_i)^2$, giving $\widehat b=\sum_i z_i t_i/\sum_i z_i^2$. At $d=2048$ this gives $.52933$ and minimum mean cost $.174758$. Fitted A with MH is $21.1\%$ below this estimate. The comparison excludes state-dependent step selection. The quadrature estimate has no certified error bar.

\paragraph{Split selection.}
For each of MM, MH, HM and HH, try all 99 splits $j/100$. Selecting separately for each field on two training seeds and scoring the third gives mean A and T costs $.135826$ and $.174759$ at 16,384 nodes. All three folds select MH at $.16$ for A. The same choice holds at 4,096 nodes. This search explores a single dimension and budget. The candidate design followed an exploratory stage search including Ralston steps.

\paragraph{One extra schedule across dimensions and budgets.}
Give both fields the nine options of Appendix~\ref{app:selectmesh} plus a single schedule for each even call budget $N$ tested. Take one M step of width $d^{-1/4}$ and $N/2-1$ equal H steps over the remainder. At each $(d,N)$ select by mean cost on the other two seeds, separately for A and T. Entries are means over held-out seeds at 16,384 quantiles, with the estimated best Gaussian cost in the last column.
\begin{center}\small
\begin{tabular}{@{}rlrrrrr@{}}\toprule
$d$ & Field & 4 calls & 8 calls & 16 calls & 32 calls & Gaussian\\\midrule
8&A&.007234&.000688&.000434&.000510&.103055\\
&T&.105137&.103471&.103851&.106038&\\
128&A&.065761&.035339&.008187&.003396&.158608\\
&T&.161944&.159156&.164235&.169078&\\
2,048&A&.137873&.084276&.025219&.010973&.174758\\
&T&.177248&.175573&.181871&.187759&\\\bottomrule
\end{tabular}
\end{center}
At both resolutions A beats T and the estimated Gaussian minimum in all 36 folds. Its largest cost relative to that minimum is $.796$ or less. The mixed schedule is selected only at four calls, for A at $d=128,2048$ and T at $d=128$. Used alone for A, it beats the Gaussian estimate in 33/36 cases and loses all three at $d=2048$ and eight calls (mean $.266642$). The 36 comparisons reuse nine network pairs. The folds hold out a seed for selection within a menu, but the menu itself was informed by the difficult setting. These results measure sensitivity to the available solvers. They provide no independent estimate for a new law.

\paragraph{A fixed rule by budget.}\phantomsection\label{app:fixedpolicy}
How much of the advantage requires selecting a solver on other seeds? For A, take MH with split $\delta=d^{-1/4}$ at four calls. At $N=8,16,32$ calls, take $N/2$ explicit midpoint steps equally spaced in $\log(1+x/\delta)$. This rule uses only dimension and budget. We retain the ten-option selection for T to give the comparator the same tuning opportunity as above.

\begin{center}\small
\begin{tabular}{@{}lrrr@{}}\toprule
Adaptive policy & Mean $D_d$ & Wins over selected T & Wins over Gaussian minimum\\\midrule
Selected from ten & .031657 & 36/36 & 36/36\\
Fixed by budget & .033153 & 36/36 & 36/36\\\bottomrule
\end{tabular}
\end{center}
The table weights the 36 dimension, budget and seed combinations equally at 16,384 quantiles. Both win counts persist at 4,096 quantiles. The fixed rule raises mean cost by $4.72\%$. The loss concentrates at $d=8$ and four calls, where mean cost rises from $.007234$ to $.025267$ and the largest individual ratio is $3.68$ (seed 13). Thus the ordering survives a much simpler decision, although the cost of that decision varies widely. The rule is fitted to this family. Its performance on other laws remains untested, and Theorem~\ref{thm:hybrid} limits what the four-call choice can achieve even on the population fields.

\subsection{Why the four-call gain need not persist}\label{app:hybridlimit}
The comparison in Appendix~\ref{app:mixed} concerns a fitted field at a particular dimension. Even if both fields were exact, removing an inaccurate interior query would still leave quadrature error.

\begin{theorem}[Limit of midpoint followed by Heun]\label{thm:hybrid}
For the balanced scales of Theorem~\ref{thm:budget}, take one explicit midpoint step of width $x_d\in[0,1]$ followed by one Heun step of width $1-x_d$. If $x_d\to0$, both the posterior and time-only output laws converge to the law of half the source in squared Wasserstein distance per coordinate. Both costs tend to $L(\sigma/2)$. In particular this holds for $x_d=d^{-1/4}$.
\end{theorem}
\begin{proof}[Proof of Theorem~\ref{thm:hybrid}]
Use elapsed time and let $g$ denote a gain evaluated at the current state. Each component gain is continuous on the unit interval, with initial value $-1$ and terminal value $1$. The posterior is a convex combination of the two gains, so these boundary values hold uniformly over states and dimensions. The same holds for the time-only gain with scale $r$. For a source $\sigma Z$ the first step gives $Y=\sigma Z[1+x(1-x/2)g(x/2,\sigma Z(1-x/2))],\quad x=x_d$.
Thus its multiplier tends uniformly to one. Write $h=1-x$ and $g_3=g(x,Y)$. The terminal evaluation has unit gain, so the Heun multiplier is $1+\tfrac h2(g_3+1+hg_3)=\tfrac12+\tfrac{1+h}2(1+hg_3)$.
Here $g_3\to-1$ uniformly. In fact $1+hg_j(x)=s_j^2x/[\sigma^2(1-x)^2+s_j^2x^2]$ for each component. The combined multiplier is bounded and tends uniformly to $1/2$. Since $\E\|Z\|^2/d=1$, the stated coupling error vanishes. The radial dilation limit then gives $L(\sigma/2)$.
\end{proof}

\paragraph{Numerical check on the same law.}
At the scales of Theorem~\ref{thm:rare}, $L(\sigma/2)=.259009$ while the limiting best Gaussian cost is $.180276$. The table uses only analytic gains with $x=d^{-1/4}$. For each of 65,536 equally spaced probability midpoints, we propagate the Gaussian radius and match sorted absolute output radii to the target quantiles. G denotes the minimum over centered isotropic Gaussian scales on that quadrature. A and T denote the posterior and time-only gains.
\begin{center}\small
\begin{tabular}{@{}rrrrrr@{}}\toprule
$d$ & G & MH A & MM A & MH T & MM T\\\midrule
2,048&.174758&.131908&.102902&.203432&.185576\\
4,096&.176368&.149564&.150804&.211675&.187450\\
8,192&.177510&.165473&.343648&.218863&.188860\\
16,384&.178318&.179499&.372781&.225056&.189929\\
32,768&.178891&.191675&.389015&.230350&.190746\\
65,536&.179297&.202135&.402021&.234850&.191374\\
16,777,216&.180215&.244725&.418599&.252948&.193318\\\bottomrule
\end{tabular}
\end{center}
MH A is above G at $16{,}384$ and above MM T at $32{,}768$. These are comparisons on a sampled grid. They neither locate a first crossing nor evaluate a reselected menu. Repeating at 4,096 and 16,384 nodes checks resolution sensitivity. The theorem leaves open other stage orders and a growing number of Heun steps.

\subsection{How accurate must the marginal fit be?}\label{app:threshold}
The interval in Theorem~\ref{thm:robust} measures how much we can vary a gain on the trial shell. A different question is how much that variation costs under the training distribution. For a single midpoint step, the answer has a sharp exponential rate. Fix the initial gain at $-1$. Thus every model queries the same trial state $\sigma Z/2$ for $Z\sim\mathcal N(0,I_d)$. Put $v=\sigma^2/4,\quad v_j=(\sigma^2+s_j^2)/4,\quad Q=\mathcal N(0,vI_d),\quad P_j=\mathcal N(0,v_j I_d),\quad P=(P_0+P_1)/2 $.
Use $q=\|y\|^2/d$ and write $G$ for the posterior gain at $x=1/2$. The weighted mean square
$E_d=\E_P[q(F_d-G)^2]$ measures excess regression risk per coordinate at this time. A time average alone gives no control of this particular query. The relevant exponent is $D_{\rm KL}(Q\Vert P_0)/d$. The exponential of a KL divergence also gives a sample-size scale in importance sampling \citep{chatterjee2015}. Here the object being transferred is a weighted regression error. The solver specifies the shift, and the question is whether changing the fitted gain can change the preferred sampler.

\begin{theorem}[Marginal-to-query threshold]\label{thm:threshold}
Use the scales of Theorem~\ref{thm:rare}. Define $J(u)=(u-1-\log u)/2,\quad I_*=J(v/v_0)=0.00041253\ldots $.
For measurable radial gains $F_d$, if $E_d\le C e^{-cd}$ with fixed $c>I_*$, then $\E_Q[\min(1,q(F_d-G)^2)]\to0$. If the fitted endpoint law $\mu_d^F$ has finite second moment for all sufficiently large $d$, then
\[
 \liminf_{d\to\infty}D_d(\mu_d^F)\ge L(c_0)>L(c_T).
\]
Thus the time-only readout wins eventually. Uniformly bounded gains give $\E_Q[q(F_d-G)^2]\to0$ and $D_d(\mu_d^F)\to L(c_0)$.
Conversely, for every $0<c<I_*$ and $k_-<k<k_+$ there exists a smooth shared feature whose timewise optimal affine gains have $E_d\le C e^{-cd}$ for large $d$. They strictly improve integrated regression risk over the additive readout and have limiting cost $L(c_0+k\Delta)<L(c_T)$.

At $c=I_*$ both rankings are possible under the stated upper bound. There is a bounded, jointly smooth feature for each $d$ whose optimal affine gains satisfy $E_d\le C e^{-I_*d}$ and strictly lower integrated regression risk for all sufficiently large $d$. For the one-step midpoint sampler their costs satisfy
\[
 \lim_{d\to\infty}D_d(\mu_d^F)
 =\tfrac12(c_0-s_0)^2+\tfrac12(c_1-s_1)^2
 \simeq .017639 < L(c_T)\simeq .193766 .
\]
Here $c_0,c_1,c_T$ are the output scales in Theorem~\ref{thm:robust}. Smoothness is per dimension, with no uniform derivative bound.
\end{theorem}

\begin{proof}[Proof of Theorem~\ref{thm:threshold}]
For $0<t<v$ let $\ell(t)=[\log(v_0/v)-t(1/v-1/v_0)]/2$. On $q\ge t$, the Gaussian densities give $dQ/dP_0\le e^{d\ell(t)}$. For $Z_d=\|Z\|^2/d$ and $\tau<1/2$, $\E e^{d\tau(Z_d-u)}=\exp\{d[-\tau u-\tfrac12\log(1-2\tau)]\}$.
Taking $\tau=(1-1/u)/2$ for $0<u<1$ gives $\Pr(Z_d\le u)\le e^{-dJ(u)}$. Since $P\ge P_0/2$, for $|F_d-G|\le K$ we obtain
\begin{equation}\label{eq:transfer}
 \E_Q[q(F_d-G)^2]\le K^2 t\,e^{-dJ(t/v)}+2e^{d\ell(t)}E_d .
\end{equation}
For the clipped loss the first term becomes $e^{-dJ(t/v)}$, since the integrand is at most one. The second term still bounds the contribution above $t$ by monotonicity. Both terms vanish for some fixed $t<v$ because $\ell(v)=I_*<c$. This gives convergence of the weighted query error in probability even without a uniform bound. For bounded gains, use the full mean square. Under the same draw the two endpoints differ by $(\sigma Z/2)(F_d-G)$. Consequently the square root of the right side bounds the change in root cost. The posterior limit follows from Theorem~\ref{thm:midpoint}, and the strict comparison follows from Theorem~\ref{thm:robust} at $k=0$ and the strict separation of the radii.

\paragraph{A lower bound without bounded gains.}
A small set of extreme queries could affect a mean square. To obtain the ranking, use the bounded function $f(r)=\min(1,|r-c_0|)$ and write
$T_d(\mu)=\E_\mu f(\|Y\|/\sqrt d)^2$. Since $f$ is 1-Lipschitz, for any $\eta>0$ and laws with finite second moments, $T_d(\mu)\le(1+\eta)W_2^2(\mu,\nu)/d+(1+1/\eta)T_d(\nu)$.
Indeed, bound the first function by the second plus $\|Y-Y'\|/\sqrt d$ in any coupling, square using Young's inequality and take the infimum. For $Y=sZ$, the normalized radius tends to $s$ in mean square, since $\E(\|Z\|/\sqrt d-1)^2\le2/d$. Thus $T_d$ tends to $f(s)^2$. At the target mixture it tends to $L(c_0)$ since both $|s_j-c_0|<1$. At the posterior endpoint $\mu_d^G$ it tends to zero by the radial limit and the inequality with $\nu$ the law of $c_0 Z$.
Under the common draw the difference of the two function values is bounded by $\min(1,\sqrt q|F_d-G|)$. Hence $T_d(\mu_d^F)\le 2T_d(\mu_d^G)+2\E_Q[\min(1,q(F_d-G)^2)]\longrightarrow0 $.
Apply the inequality to the target and $\mu_d^F$ and let $\eta\downarrow0$ after taking the lower limit. This rules out a reversal even when extreme gains prevent a matching upper bound.

\paragraph{Construction below the threshold.}
Choose $v/v_0<u<1$ with $J(u)>c$. Set $t_2=\min(.0601,uv_0)$ and $t_1=(v+t_2)/2$. In the smooth construction of Theorem~\ref{thm:robust}, retain the time window and replace the radial function by $P_*(q)=s((q-.10)/.10),\quad F_k(q)=P_*(q)+(1-P_*(q))k\,s((t_2-q)/(t_2-t_1))$.
Here $s$ is the smooth step defined in that proof. The values on the two training shells are unchanged. On $q\le t_1$ the value is $k$ and $v<t_1$. Hence the two-shell fit, strict risk inequality and sampler limit in that proof still apply.

For the sharper midpoint estimate, the feature agrees with the narrow slope when $u\le Z_d\le1.5$ under $P_0$, since $1.5v_0<.10$. It agrees with the broad slope when $Z_d\ge.8$ under $P_1$, since $.8v_1>.20$. On each exceptional set, bound the squared difference by $(A-B)^2$. To absorb the weight $Z_d$, use the three exponentials above with $(\tau,u)$ equal to $((1-1/u)/2,u)$, $(.1,1.4)$ and $(-.1,.8)$. On each lower tail the corresponding exponential is at least one. On $Z_d>1.5$, $e^{.1d(Z_d-1.4)}\ge Z_d$ for $d\ge100$ by $e^z\ge1+z$. The last two expectations are bounded by $e^{-.001d}$ and $I_*<.001$. Thus the feature's weighted label error is at most $3(v_0+v_1)(A-B)^2e^{-cd}/2$. Least squares cannot increase this error, and conditioning removes the nonnegative conditional variance. This proves the claimed rate for the fitted gain.

\paragraph{At the critical exponent.}\phantomsection\label{app:equalproof}
Set $u=v/v_0$, so $J(u)=I_*$. Keep the same time window $w$ and define
\[
 B_d(q)=P_*(q)+(1-P_*(q))\,s\!\left(d(1-q/v)\right),\qquad
 H_d(x,q)=G(x,q)+w(x)\big[A(x)+B_d(q)(B(x)-A(x))-G(x,q)\big].
\]
The two transitions are disjoint because $v<.10$. The weight $B_d$ equals one on $q\le v(1-1/d)$, zero on $[v,.10]$ and one on $[.20,\infty)$. In particular, both training plateaus are unchanged throughout the time window. The feature is smooth and bounded. At the midpoint the preceding three-tail estimate works with $t_2=v$, $t_1=v(1-1/d)$ and $k=1$. The Chernoff estimate permits equality in the exponent. Hence both the candidate and the optimal fit have weighted posterior error at most $3(v_0+v_1)(A-B)^2 e^{-I_*d}/2$ for $d\ge100$.

Write the fitted gain at the midpoint as $\alpha_d+B_d(q)(\beta_d-\alpha_d)$. The training shells used in Theorem~\ref{thm:robust} give the same lower bound on the component score for every $B_d$, since it depends only on the two training plateaus. Thus $(\alpha_d,\beta_d)\to(A,B)$. On the entire core interval $[.4995,.5005]$ both plateaus carry uniformly positive weighted training mass for large $d$. The label error of the candidate tends uniformly to zero there and the component slopes stay separated. The fit therefore improves strictly on every constant throughout this interval. Constants are feasible elsewhere. Using the measurable least-squares choice from Theorem~\ref{thm:robust} gives the integrated comparison.

\paragraph{Why the output has two radii.}
Under $Q$, write $Y_d=\|Z\|-\sqrt d$ so $q=v(1+Y_d/\sqrt d)^2$ and $Y_d\Rightarrow\mathcal N(0,1/2)$. For any sequence $y_d\to y<0$ we have $2y_d+(y_d^2+1)/\sqrt d<0$ eventually. Hence $q\le v(1-1/d)$ at $Y_d=y_d$. If $y_d\to y>0$, eventually $v\le q\le.10$. Thus the endpoint multiplier approaches $c_1$ on the negative side and $c_0$ on the positive side. The shrinking transition has asymptotically zero probability, since the limiting fluctuation has no atom at zero.

For clarity, let $M_d=\sigma(1+F_d(q)/2)$ and $C_d=c_1\mathbf1_{\{Y_d\le0\}}+c_0\mathbf1_{\{Y_d>0\}}$. The two fitted plateau multipliers converge to numbers strictly between zero and one. Thus $0\le M_d\le1$ for all large $d$ by convexity. The preceding convergence off zero and boundedness imply $\E(M_d-C_d)^2\to0$ (restrict first to a compact set away from zero). In particular,
\[
 \E\big(M_d\|Z\|/\sqrt d-C_d\big)^2
 \le 2\E(M_d-C_d)^2+2\E(\|Z\|/\sqrt d-1)^2\longrightarrow0.
\]
This couples the normalized output radius to a two-point law whose weights tend to $1/2$. The target radius converges in the same quadratic transport metric to the balanced pair at $s_0,s_1$. The two vector laws are rotationally invariant, so the radial identity reduces $D_d$ to the squared transport cost of their normalized radii. Although the smaller \emph{input} radii take the larger multiplier, the optimal coupling matches the sorted \emph{output} radii $c_0<c_1$ to $s_0<s_1$. This gives the displayed limit. The exact posterior has $E_d=0$ and cost tending to $L(c_0)>L(c_T)$, giving the other ordering under the same error bound.
\end{proof}

\paragraph{Using the threshold.}
An upper bound on the feature error suffices when the fitted class contains that feature and regression is optimal at the midpoint. For a finite dimension, minimize the right side of \eqref{eq:transfer} over $0<t<v$ and compare its square root with the positive gap in reference root costs. A smaller bound preserves the ranking. The exponent concerns a mean square, so the corresponding root-mean-square exponent is $I_*/2$. For $0<c\le I_*$ the error bound alone permits either ranking. The condition $E_d=O(e^{-cd})$ allows faster decay, including zero error. The transition at equality has width $v/d$, smaller than the trial fluctuations of order $v/\sqrt d$. It uses the known trial law and becomes increasingly steep. A guarantee for a class with dimension-independent regularity would require a separate argument.

\paragraph{Testing the bound on fitted networks.}\phantomsection\label{app:networkbound}
We evaluate \eqref{eq:transfer} for one explicit midpoint step (two calls) on each pair of networks from Appendix~\ref{app:learnradial}. This step queries $x=1/2$ from the prescribed initial gain. The fourth call studied in Appendix~\ref{app:queryaudit} occurs at a different time and state.

Let $\widehat G,\widehat g_T$ be the fitted adaptive and time-only gains at $x=1/2$, with population counterparts $G,g_T$. The adaptive model gives $\widehat G=(hW+b)/4$ at this time. Each entry of its final hidden vector $h$ lies in $[-1,1]$, and the posterior lies between the component slopes $A,B$. Thus $K=\tfrac14(\|W\|_1+|b|)+\max(|A|,|B|)$
bounds $|\widehat G-G|$ for every input. The nine values range from $7.71$ to $8.44$. Write $U_d(t)$ for the right side of \eqref{eq:transfer} with $F_d=\widehat G$. For reference costs $D_d^G>D_d^T$, define
\[
 \rho_d=\frac{\sqrt{\min_t U_d(t)}+\sqrt v\,|\widehat g_T-g_T|}
                   {\sqrt{D_d^G}-\sqrt{D_d^T}} .
\]
The second term in the numerator accounts for the fitted time-only model under the same source draw. The triangle inequality gives $D_d^{\widehat G}>D_d^{\widehat g_T}$ whenever $\rho_d<1$. Computing this ratio uses the reference costs and marginal errors. The fitted endpoint costs below serve only to check the prediction.

\begin{center}\small
\begin{tabular}{@{}rrrrrrr@{}}\toprule
$d$ & Maximum $E_d$ & Selected $t/v$ range & Maximum $\rho_d$ & Direct & Fitted A & Fitted T\\\midrule
8 & $2.69\,10^{-4}$ & $.0163$--$.0184$ & $14.62\%$ & $9.64\%$ & .250903 & .105398\\
128 & $3.20\,10^{-5}$ & $.4851$--$.5024$ & $7.97\%$ & $1.67\%$ & .412963 & .168036\\
2,048 & $4.37\,10^{-6}$ & $.8735$--$.8782$ & $29.91\%$ & $.97\%$ & .415628 & .187119\\\bottomrule
\end{tabular}
\end{center}
For each dimension we take maxima and ranges over seeds and report mean endpoint costs. We minimize over $t/v=j/10{,}000$ for $0\le j\le10{,}000$, extending the bound continuously to the endpoints. All minimizers are interior. For $q\sim v_j\chi_d^2/d$, weighting by $q$ replaces the law by $v_j$ times the law of $v_j\chi_{d+2}^2/d$. We integrate under this latter chi-square density over its mean plus or minus 32 standard deviations, restricted to the positive axis. We use 64 equal intervals of 128 Gauss--Legendre nodes each and 32,768 radial quantiles for endpoint costs. With 64 nodes per interval and 8,192 quantiles the largest change in $\rho_d$ is below $1.2\,10^{-6}$.

The Direct column replaces $\min_t U_d(t)$ by the gain error $\E_Q[q(\widehat G-G)^2]$ evaluated under the trial law and again reports the maximum ratio across seeds. This query error is smaller than the training marginal error in all nine fits. At $d=2048$, the directly measured deviation consumes less than $1\%$ of the root-cost gap even though the upper bound uses nearly $30\%$. The numerical criterion preserves all nine rankings, each favoring T. It tests a single known Gaussian query and one direction of the ordering. The quadrature has no rigorous error enclosure. These results establish neither an exponential learning rate for the networks nor a decision rule for unknown target laws.

\paragraph{Population fits at the critical rate.}\phantomsection\label{app:equalityfit}
We also solve the two-column normal equations at the midpoint for the dimension-dependent feature in Theorem~\ref{thm:threshold}. We integrate the constant regions by chi-square probabilities and each smooth transition by 192-point Gauss--Legendre quadrature under the same weighted law. The first two probability columns below use the unweighted trial law $Q$. They give the masses of $q\le v(1-1/d)$ and $v(1-1/d)<q<v$. The last two columns give costs at 32,768 ordered radial quantiles.
\begin{center}\small
\begin{tabular}{@{}rrrrr@{}}\toprule
$d$ & Inner plateau & Transition & Fitted affine & Time-only\\\midrule
128 & .491641 & .024983 & .037521 & .167798\\
2,048 & .497921 & .006234 & .022380 & .187058\\
8,192 & .498961 & .003117 & .018747 & .190395\\
32,768 & .499481 & .001558 & .018124 & .192076\\
65,536 & .499633 & .001102 & .017981 & .192570\\
262,144 & .499816 & .000551 & .017809 & .193168\\\bottomrule
\end{tabular}
\end{center}
With 96 integration nodes per transition and 8,192 quantiles the projected costs change by less than $2.5\,10^{-6}$. The shrinking transition leaves nearly half the trial mass on each plateau. These projections use the prescribed analytic feature and illustrate the two-atom limit independently of the neural fits.

\subsection{How closely do the learned gains follow a convex blend?}\label{app:residual}
Theorem~\ref{thm:times} assumes that the gain lies between the posterior and time-only gains. A fitted network can leave that interval. At each time and state write $a,t,g$ for the posterior, time-only and learned gains. Clip $g$ to the closed interval with endpoints $t,a$, obtaining $\tilde g=t+w(a-t)$. Here $w$ clips $(g-t)/(a-t)$ to $[0,1]$ if $a\ne t$, and $w=1$ otherwise. These formulas are measurable. Run a separate Euler trajectory using $\tilde g$ at its own states.

\begin{theorem}[Adaptation with a projection residual]\label{thm:residual}
Use the grid and scales of Theorem~\ref{thm:times}. Let $D$ and $\tilde D$ denote learned and projected costs. Given $|\sqrt{\tilde D}-\sqrt D|\le B$, the attenuation $\tilde\Lambda_d$ computed along the projected trajectory satisfies $\E\tilde\Lambda_d^2\le C(2D+2B^2+1/d)$.
\end{theorem}
\begin{proof}[Proof of Theorem~\ref{thm:residual}]
The clipped field has a valid state-dependent weight at every query, including coincident endpoints. Apply Theorem~\ref{thm:times} to this field and use $\tilde D\le(\sqrt D+B)^2\le2D+2B^2$.
\end{proof}

\paragraph{What the residual measures.}
One can take $B$ to be the normalized root-mean-square endpoint distance under the common draw. Alternatively, let $X_i,Y_i$ be the projected and learned states. With $\tilde P_i$ the projected step, propagate
\[
 b_{i+1}=\frac{\|\tilde P_i(X_i)-\tilde P_i(Y_i)\|}{\|X_i-Y_i\|}b_i+
 h_i\|Y_i\|\,|g_i(Y_i)-\tilde g_i(Y_i)|,\qquad b_0=0,
\]
using zero for a coincident pair. The triangle inequality gives $\|X_N-Y_N\|\le b_N$ and $B=(\E b_N^2/d)^{1/2}$ suffices. Both choices require paired paths. A small learned cost forces small projected attenuation only when this residual also vanishes.

\paragraph{Clipping the nine fitted radial networks.}
Use the constructed Euler grid at 4, 8, 16 and 32 calls and 16,384 source quantiles per run. For each of the twelve seed--budget pairs per dimension, record the fraction of paths leaving the interval by more than $10^{-10}$ at least once. The table gives the minimum fraction across pairs, the median root integrated squared gain residual $[\sum_i h_i\E(g_i(Y_i)-\tilde g_i(Y_i))^2]^{1/2}$, mean costs and the median root-mean-square attenuation.
\begin{center}\small
\begin{tabular}{@{}rrrrrrr@{}}\toprule
$d$ & Outside & Residual & $D$ & $\tilde D$ & $\tilde D<D$ & RMS $\tilde\Lambda_d$\\\midrule
8 & 74.16\% & .1072 & .03236 & .03029 & 10/12 & .0436\\
128 & 99.11\% & .2034 & .14424 & .11310 & 12/12 & .0538\\
2,048 & 100\% & .1554 & .19979 & .19266 & 8/12 & .0667\\\bottomrule
\end{tabular}
\end{center}
Clipping helps in 30/36 comparisons at both 4,096 and 16,384 nodes. Across the 36 runs the median direct and propagated bounds are $.0620$ and $.0971$. This intervention uses the exact fields. Frequent violations preclude treating fitted gains as literal gates, and the residuals give no evidence of asymptotic decay.

\paragraph{Where do ranking bounds abstain?}
For the 216 comparisons of Appendix~\ref{app:margins}, stratify by the absolute difference in reference root costs. Counts at both resolutions agree.
\begin{center}\small
\begin{tabular}{@{}lrrrr@{}}\toprule
Margin & Pairs & Same ranking & Propagated decisions & Paired decisions\\\midrule
$[0,.01]$ & 9 & 3 & 0 & 0\\
$(.01,.05]$ & 12 & 12 & 4 & 6\\
$(.05,\infty)$ & 195 & 195 & 119 & 165\\\bottomrule
\end{tabular}
\end{center}
All six disagreements fall in the smallest bin. Even above $.05$, the propagated test abstains 76 times. Using the realized endpoint distance resolves 46 more cases there. The bins describe these comparisons retrospectively and cannot replace a bound on query errors. Both tests use reference information, and the numerical counts carry quadrature uncertainty.
\FloatBarrier
\subsection{Grid placement and calibration at fixed budgets}\label{app:stress}
We separate two questions raised by Section~\ref{sec:main_experiments}. How sensitive is a trained solver to its query states? How well does the constructed Euler grid work when the component scales or the feature normalization change? Sections~\ref{app:stressgrids} and~\ref{app:stressqueries} hold the neural weights fixed. Section~\ref{app:stresstransfer} studies the population regression of the bounded product in Theorem~\ref{thm:boundedlog}. All costs are $D_d=W_2^2/d$ against the corresponding mixture, with smaller values preferred.

\subsubsection{Comparisons on identical learned fields}\label{app:stressgrids}
We pair the adaptive gain A and the time-only gain T from Section~\ref{app:learnradial} by dimension and seed ($13,37,71$). The nine pairs each contribute four budgets $N$ and five schedules. Given $u=i/N$, the four Euler grids use nodes $u$, $u^2$, $\delta(\exp(Lu)-1)$ and $S_d^{-1}(uS_d(1))$, respectively. Here $\delta=d^{-1/4}$, $L=\log(1+1/\delta)$ and $S_d(x)=Lx+\log(1+x/\delta)+Lx/(x+\delta)$. Uniform explicit midpoint takes $N/2$ steps. All schedules count the prescribed boundary call. We sort absolute terminal radii from 4,096 common source percentiles and compare them to target quantiles at the same ranks.

\begin{table}[!htbp]
\centering\small
\caption{Absolute costs averaged over the three seeds at each dimension and call budget. Only the last column pair changes the update formula. The common 4,096-node panel also defines the query diagnostics below.}\label{tab:stressgrid}
\setlength{\tabcolsep}{3pt}
\begin{adjustbox}{max width=\linewidth}
\begin{tabular}{@{}rr*{5}{rr}@{}}\toprule
&&\multicolumn{2}{c}{Uniform Euler}&\multicolumn{2}{c}{Quadratic Euler}&\multicolumn{2}{c}{Shifted-log Euler}&\multicolumn{2}{c}{Constructed Euler}&\multicolumn{2}{c}{Uniform midpoint}\\
\cmidrule(lr){3-4}\cmidrule(lr){5-6}\cmidrule(lr){7-8}\cmidrule(lr){9-10}\cmidrule(lr){11-12}
$d$ & $N$ & A & T & A & T & A & T & A & T & A & T\\
\midrule
8 & 4 & .120156 & .115909 & .106742 & .124408 & .089729 & .115153 & .092667 & .115201 & .010338 & .107940\\
 & 8 & .035197 & .103537 & .034072 & .104765 & .027208 & .103467 & .027985 & .103477 & .000985 & .109602\\
 & 16 & .009332 & .103848 & .009042 & .103365 & .006943 & .103898 & .007196 & .103890 & .000708 & .109770\\
 & 32 & .002139 & .106035 & .002075 & .105464 & .001534 & .106085 & .001600 & .106077 & .000610 & .109788\\
\addlinespace
128 & 4 & .379944 & .162787 & .355150 & .168131 & .329402 & .163459 & .340064 & .163513 & .288367 & .172703\\
 & 8 & .206661 & .159324 & .172212 & .158663 & .146525 & .159174 & .151926 & .159157 & .051952 & .175383\\
 & 16 & .088911 & .164513 & .066869 & .162997 & .057725 & .164270 & .060129 & .164235 & .009871 & .175670\\
 & 32 & .037804 & .169274 & .027073 & .168163 & .023833 & .169105 & .024844 & .169078 & .003481 & .175703\\
\addlinespace
2048 & 4 & .406004 & .177249 & .426525 & .181563 & .421032 & .179732 & .422542 & .179858 & .378387 & .192610\\
 & 8 & .363685 & .176461 & .255716 & .175239 & .225902 & .175608 & .231370 & .175573 & .263545 & .195454\\
 & 16 & .199990 & .183087 & .109677 & .181275 & .097111 & .181938 & .098768 & .181871 & .066675 & .195760\\
 & 32 & .094236 & .188596 & .050998 & .187331 & .045789 & .187810 & .046480 & .187759 & .021811 & .195793\\
\bottomrule\end{tabular}
\end{adjustbox}
\end{table}

\begin{table}[!htbp]
\centering\small
\caption{Strict paired wins for A over T by budget (nine pairs per column). Over 36 comparisons, $+$ and $-$ count reversals in favor of and against A relative to uniform Euler. The last two columns compare A with itself on uniform Euler, counting lower costs and reporting the median paired percentage reduction.}\label{tab:stressgain}
\setlength{\tabcolsep}{5pt}
\begin{adjustbox}{max width=\linewidth}
\begin{tabular}{@{}lrrrrrrrr@{}}\toprule
&\multicolumn{4}{c}{A versus T}&\multicolumn{2}{c}{Reversals}&\multicolumn{2}{c}{A versus uniform Euler}\\
\cmidrule(lr){2-5}\cmidrule(lr){6-7}\cmidrule(lr){8-9}
Schedule & 4 & 8 & 16 & 32 & $+$ & $-$ & Wins & Reduction (\%)\\
\midrule
Uniform & 0 & 3 & 6 & 9 & 0 & 0 & -- & --\\
Quadratic & 3 & 3 & 9 & 9 & 6 & 0 & 32 & 13.61\\
Shifted log & 3 & 6 & 9 & 9 & 9 & 0 & 33 & 28.72\\
Constructed & 3 & 6 & 9 & 9 & 9 & 0 & 33 & 26.11\\
Midpoint & 3 & 6 & 9 & 9 & 9 & 0 & 36 & 76.01\\
\bottomrule\end{tabular}
\end{adjustbox}
\end{table}

\paragraph{Equal rankings can hide different costs.}
The shifted-log and constructed grids give the same A--T ordering in every cell, yet shifted log gives a lower A cost in all 36. Uniform midpoint lowers A cost relative to constructed Euler in 33 cells. All three exceptions occur at $d=2048,N=8$. The signs of these contrasts and the counts in Table~\ref{tab:stressgain} agree with 16,384 quantiles. At $N/d^{1/4}=2^{5/4}$, the three settings $(8,4),(128,8),(2048,16)$ all favor T on uniform Euler and A on the constructed grid. This slice was chosen after observing the outcomes. The threshold in the population theory refers to an exact field.

\paragraph{Selecting within these five schedules.}
Choose the lowest mean $D_d$ at fixed budget and network type on the other two seeds or on all six fits at the other two dimensions. The latter rule transfers the grid formula to the held-out dimension. Both rules beat uniform Euler for A in all 36 cells. Mean costs are $.088257$ and $.099275$, respectively, against $.162005$ for uniform Euler and $.091394$ for fixed midpoint. For T they are $.149495$ and $.150543$ against $.150885$ for uniform Euler. These overlapping folds use a smaller menu than Section~\ref{app:selectmesh}.
\FloatBarrier

\subsubsection{Changing a state or a velocity}\label{app:stressqueries}
\paragraph{Replacing the second state.}
Set $h=1/4$ and let $z=\|Z\|/\sqrt d$ for standard Gaussian $Z$. At the second call of uniform Euler, replace the incoming normalized radius $(1-h)\sigma z$ by
\[
 z\sqrt{(1-h)^2\sigma^2+h^2v}.
\]
For $v$ we use either the fitted moment $\widehat r^2$ from 8,192 clean vectors or $r^2=(s_0^2+s_1^2)/2$. Both choices preserve the source rank and produce a single Gaussian in the population. The exact marginal control instead maps that rank to the two-component mixture at $h$. Each new radius determines both state and gain input. We hold the feature normalization fixed and recompute all three remaining steps. The velocity control keeps the incoming state and replaces only the second velocity by the exact posterior velocity there.

\begin{table}[!htbp]
\centering\small
\caption{Four Euler calls, three-seed means. W counts A wins over T. Mass is the fraction with final normalized radius above $(s_0+s_1)/2$, a geometric statistic distinct from the latent mixing weight.}\label{tab:stressreset}
\setlength{\tabcolsep}{6pt}
\begin{adjustbox}{max width=\linewidth}
\begin{tabular}{@{}rlrrrrr@{}}\toprule
$d$ & Second call & A cost & T cost & W & A mass & T mass\\
\midrule
8 & No change & .120156 & .115909 & 0 & .21175 & .29842\\
 & Posterior velocity & .111231 & .104168 & 0 & .22428 & .25928\\
 & Sample moment & .039868 & .107171 & 3 & .35026 & .44816\\
 & True moment & .040472 & .107242 & 3 & .34871 & .44645\\
 & Exact marginal & .040567 & .102868 & 3 & .34326 & .43490\\
\addlinespace
128 & No change & .379944 & .162787 & 0 & .01961 & .06714\\
 & Posterior velocity & .380392 & .165342 & 0 & .01969 & .05729\\
 & Sample moment & .118793 & .158853 & 3 & .33431 & .53988\\
 & True moment & .121855 & .158865 & 3 & .33008 & .53532\\
 & Exact marginal & .070041 & .141827 & 3 & .40706 & .48918\\
\addlinespace
2048 & No change & .406004 & .177249 & 0 & .00000 & .00000\\
 & Posterior velocity & .405914 & .204020 & 0 & .00000 & .00000\\
 & Sample moment & .351486 & .174759 & 0 & .01986 & .69564\\
 & True moment & .353903 & .174760 & 0 & .01807 & .68050\\
 & Exact marginal & .021834 & .143677 & 3 & .49886 & .50000\\
\bottomrule\end{tabular}
\end{adjustbox}
\end{table}

At $d=128$, changing the second velocity alone slightly increases the mean A cost. Matching the marginal second moment instead reverses the ordering. At $d=2048$, the mean A reduction from replacing this velocity is $.000090$, compared with $.384170$ from replacing the state by the exact marginal. Even a correct local velocity can propagate a poorly placed state. Section~\ref{app:learnmesh} separates the two uses of this state.

\paragraph{Locating influential calls.}
For a queried vector $y$ at time $x$, the squared velocity error per coordinate is $R^2(g_\theta-g_{\rm P})^2$, where $R=\|y\|/\sqrt d$ and $g_{\rm P}$ is the posterior gain. Average over the numerical inputs at that call, including internal midpoint stages, or over the training marginal at the same time (4,096 quantiles per component). Both use equal weight across calls. Independently replace each velocity in turn by the posterior velocity at the solver input and recompute every subsequent stage. The 5,400 positions include 360 prescribed initial velocities with zero effect. For a single replacement let $\Delta$ denote baseline cost minus resulting cost. The peak rule uses the call with largest query error. A uniform choice averages $\Delta$ over all calls. Choosing the best $\Delta$ retrospectively gives an upper bound for this intervention on these draws. Ties favor the earlier call.

\begin{table}[!htbp]
\centering\small
\caption{Single-call posterior substitution. Each row averages 45 comparisons (nine fits, five schedules). $Q>P$ counts higher query than path error. Hit counts matches of the peak and best calls. Beat counts cases in which peak improves on uniform choice. Differences below $10^{-10}$ are treated as ties for comparisons of errors and gains.}\label{tab:stressquery}
\setlength{\tabcolsep}{4pt}
\begin{adjustbox}{max width=\linewidth}
\begin{tabular}{@{}lrrrrrrrrr@{}}\toprule
&&\multicolumn{2}{c}{Velocity MSE}&\multicolumn{3}{c}{Counts out of 45}&\multicolumn{3}{c}{Mean $\Delta$}\\
\cmidrule(lr){3-4}\cmidrule(lr){5-7}\cmidrule(lr){8-10}
Gain & $N$ & Path & Query & $Q>P$ & Hit & Beat & Uniform & Peak & Best\\
\midrule
A & 4 & .000130 & .013915 & 39 & 27 & 39 & .007161 & .020876 & .023703\\
 & 8 & .000170 & .006326 & 45 & 2 & 30 & .003892 & .005944 & .018833\\
 & 16 & .000185 & .001435 & 45 & 2 & 44 & .000976 & .003474 & .008306\\
 & 32 & .000185 & .000537 & 45 & 1 & 42 & .000301 & .002002 & .003649\\
\addlinespace
T & 4 & .087092 & .078760 & 15 & 27 & 30 & .004210 & .012834 & .027970\\
 & 8 & .088664 & .045127 & 0 & 35 & 39 & .009324 & .039012 & .045279\\
 & 16 & .088693 & .033617 & 0 & 17 & 38 & .004333 & .018492 & .027645\\
 & 32 & .088686 & .031064 & 0 & 0 & 39 & .001784 & .006850 & .012969\\
\bottomrule\end{tabular}
\end{adjustbox}
\end{table}

For A, the query error exceeds the same-time path error in 174/180 comparisons. Peak substitution helps in 164, beats uniform choice in 155 and selects the best call in only 32. For T the counts are 15, 158, 146 and 79, respectively. T cannot condition on radius, so its path error includes this restriction. Query error is a useful diagnostic of distribution shift, but its ranking alone does not measure downstream influence.
\FloatBarrier

\subsubsection{Changing the component scales}\label{app:stresstransfer}
We return to the population-optimal bounded product $f_{\rm B}$ of Theorem~\ref{thm:bounded}. Keep $\sigma=.487$ and equal component weights. Write $r_*^2=(1/101+.9)/2$ for the reference target mean square. For each multiplier $a$ and scale ratio $b$, set
\[
 s_0=a r_*\sqrt{2/(1+b^2)},\qquad s_1=b s_0 .
\]
We recompute the two regression coefficients for each law. The three Euler grid formulas stay fixed across laws and require only $d$ and $N=\lceil4\log d\rceil$. Thus the comparison tests transfer of grid placement across mixtures. The models themselves use the corresponding population moments.

\begin{table}[!htbp]
\centering\small
\caption{Absolute $D_d$ for the bounded readout at 12 scale pairs and three dimensions. U denotes uniform, L shifted log and C constructed Euler. Bold marks the lowest cost within each triplet.}\label{tab:stresslaw}
\setlength{\tabcolsep}{3pt}
\begin{adjustbox}{max width=\linewidth}
\begin{tabular}{@{}rr*{3}{rrr}@{}}\toprule
&&\multicolumn{3}{c}{$d=128$, $N=20$}&\multicolumn{3}{c}{$d=2048$, $N=31$}&\multicolumn{3}{c}{$d=65{,}536$, $N=45$}\\
\cmidrule(lr){3-5}\cmidrule(lr){6-8}\cmidrule(lr){9-11}
$a$ & $b$ & U & L & C & U & L & C & U & L & C\\
\midrule
0.5 & 1.5 & \textbf{.002111} & .002661 & .002594 & .002810 & \textbf{.002760} & .002822 & .003604 & \textbf{.002217} & .002353\\
 & 2 & \textbf{.005133} & .005522 & .005497 & .005598 & \textbf{.004656} & .004828 & .007050 & \textbf{.003475} & .003693\\
 & 4 & .015087 & \textbf{.014820} & .014918 & .012298 & \textbf{.009101} & .009484 & .014880 & \textbf{.006197} & .006529\\
 & 8 & .023310 & \textbf{.022597} & .022808 & .016889 & \textbf{.012146} & .012681 & .020072 & \textbf{.008003} & .008425\\
\addlinespace
1 & 1.5 & .010492 & \textbf{.008624} & .008896 & .016630 & \textbf{.010434} & .010956 & .024266 & \textbf{.009369} & .009662\\
 & 2 & .026201 & \textbf{.020652} & .021198 & .034604 & \textbf{.019699} & .020386 & .050232 & .016387 & \textbf{.016288}\\
 & 4 & .076530 & \textbf{.060157} & .061368 & .078035 & \textbf{.041689} & .042538 & .110249 & .031791 & \textbf{.030585}\\
 & 8 & .117639 & \textbf{.092885} & .094716 & .107775 & \textbf{.056789} & .057742 & .150113 & .042036 & \textbf{.040120}\\
\addlinespace
2 & 1.5 & .071275 & \textbf{.041061} & .042683 & .111462 & \textbf{.052724} & .053398 & .147857 & .050897 & \textbf{.047809}\\
 & 2 & .167112 & \textbf{.101643} & .104009 & .238196 & .105860 & \textbf{.104728} & .333814 & .095684 & \textbf{.085931}\\
 & 4 & .459486 & \textbf{.296010} & .299764 & .547702 & .232931 & \textbf{.226330} & .774920 & .195761 & \textbf{.169943}\\
 & 8 & .695308 & \textbf{.455277} & .460549 & .759879 & .320046 & \textbf{.309724} & 1.068824 & .262310 & \textbf{.225810}\\
\bottomrule\end{tabular}
\end{adjustbox}
\end{table}

Following Section~\ref{app:fitgrids}, we use 512 Gauss--Legendre nodes for the regression and 16,384 midpoint probabilities for transport. The constructed grid beats uniform Euler in 10, 11 and 12 of the 12 cases in increasing dimension. Against shifted log the counts are 2, 3 and 7. Median paired cost ratios across all 36 cases are $.594$ and $1.018$, respectively. Halving the regression order and using 4,096 transport nodes preserves all 72 comparisons. The asymptotic consistency guarantee in Theorem~\ref{thm:boundedlog} leaves room for shifted log to perform better at these budgets.

\subsubsection{Estimating the normalization}\label{app:stresscal}
Return to $s_0=1/\sqrt{101}$ and $s_1=\sqrt{.9}$. Estimate the target mean square from $n$ independent draws,
\[
 \widehat v_n=\frac1n\sum_{i=1}^n s_{J_i}^2 U_i/d,\qquad U_i\sim\chi_d^2,\quad \Pr(J_i=j)=1/2,\quad j\in\{0,1\}.
\]
The $U_i$ are independent of the labels. Replace the feature denominator by $(1-x)^2\sigma^2+x^2\widehat v_n$ at every query, keeping the same estimate for all schedules and times within each trial. Two experiments separate the response of a population fit from that of a frozen neural network.

\paragraph{Population regression given the estimated center.}
At each time we use $h=\tanh(\sqrt{d/2}\,[R^2/((1-x)^2\sigma^2+x^2\widehat v_n)-1])$. For each estimate, solve the population normal equations for the two coefficients of the gain in $\operatorname{span}\{1,h\}$. The training law and evaluation target retain their true scales. Use 256 regression nodes and 4,096 transport quantiles, with 100 calibration sets for each $(d,n)$ and $N$ as in Table~\ref{tab:stresslaw}. We seed the random stream with $1702+d$ and draw sets in order of increasing $n$.

\begin{table}[!htbp]
\centering\small
\caption{Population bounded product with an estimated center. Mean costs and empirical quantiles are absolute $D_d$. Last columns count trials out of 100 in which C has strictly lower cost than U or L, paired on the estimated center.}\label{tab:stresscal}
\setlength{\tabcolsep}{4pt}
\begin{adjustbox}{max width=\linewidth}
\begin{tabular}{@{}rr*{6}{r}rr@{}}\toprule
&&\multicolumn{3}{c}{Mean costs}&\multicolumn{3}{c}{Quantiles for C}&\multicolumn{2}{c}{C wins}\\
\cmidrule(lr){3-5}\cmidrule(lr){6-8}\cmidrule(lr){9-10}
$d$ & $n$ & U & L & C & 10\% & 50\% & 90\% & vs.\ U & vs.\ L\\
\midrule
128 & 32 & .125560 & .100695 & .102548 & .041972 & .102791 & .164176 & 98 & 2\\
 & 128 & .122102 & .096083 & .098028 & .068947 & .097824 & .131096 & 100 & 0\\
 & 512 & .122144 & .095976 & .097932 & .083851 & .097281 & .111008 & 100 & 0\\
\addlinespace
2048 & 32 & .107544 & .062280 & .063077 & .019273 & .057834 & .122808 & 91 & 14\\
 & 128 & .106769 & .054832 & .055766 & .018769 & .054820 & .091881 & 100 & 4\\
 & 512 & .114238 & .060615 & .061628 & .042285 & .061725 & .079373 & 100 & 0\\
\addlinespace
65536 & 32 & .147713 & .055490 & .054252 & .017152 & .042462 & .122637 & 93 & 77\\
 & 128 & .148645 & .038096 & .036322 & .010552 & .036393 & .067656 & 100 & 94\\
 & 512 & .156343 & .043350 & .041346 & .022363 & .040676 & .059808 & 100 & 100\\
\bottomrule\end{tabular}
\end{adjustbox}
\end{table}

With the exact center and the same quadrature, constructed Euler costs $.101065$, $.060435$ and $.041748$ in increasing dimension. At $d=65{,}536$ and $n=32$, the 90th percentile is $2.94$ times that reference. At $n=512$ the factor drops to $1.43$. The coefficients still use population expectations. This experiment isolates center estimation and leaves finite-sample coefficient estimation open.

\paragraph{Frozen neural gains.}
For the nine adaptive networks of Section~\ref{app:learnradial}, modify the denominator of their inverse hyperbolic sine feature without changing the fitted coefficients or the incoming state. The baseline uses the original estimate from 8,192 examples. We substitute either the true mean square or an estimate from each of 16 independent sets per dimension and sample size. Sets are shared across seeds, schedules and budgets at fixed $(d,n)$, giving 48 independent sets for each $n$ and 2,880 paired scores. The time-only network has no dependence on this center. This intervention changes the feature throughout the trajectory, unlike the one-time state replacement in Table~\ref{tab:stressreset}.

\begin{table}[!htbp]
\centering\small
\caption{Frozen neural network A. The baseline mean cost across all five schedules is .127254. $R_D$ is the modified cost divided by its matched baseline. $\Delta_D$ is the signed change in cost units, modified minus baseline. The final column compares constructed to uniform Euler under the same calibration.}\label{tab:stressfrozen}
\setlength{\tabcolsep}{4pt}
\begin{adjustbox}{max width=\linewidth}
\begin{tabular}{@{}lrrrrrrr@{}}\toprule
Center & Scores & Mean $D_d$ & Median $R_D$ & $R_{D,90\%}$ & $\Delta_{D,90\%}$ & $R_D>2$ & C wins\\
\midrule
Exact & 180 & .125175 & .972 & 1.000 & $-.000008$ & 2 & 33/36\\
32 & 2,880 & .128621 & 1.044 & 4.195 & .047394 & 596 & 486/576\\
128 & 2,880 & .128423 & 1.040 & 2.790 & .029510 & 429 & 496/576\\
512 & 2,880 & .125373 & .991 & 1.504 & .011807 & 191 & 512/576\\
\bottomrule\end{tabular}
\end{adjustbox}
\end{table}

Small baseline costs magnify ratios, so we also report the 90th percentile of the signed cost change. It falls from $.047394$ with 32 examples to $.011807$ with 512. Even in the latter case, 191 of 2,880 scores more than double. These measurements concern the frozen feature map on the reference mixture. They give no uniform bound on the effect of estimating the center.
\FloatBarrier
\FloatBarrier
\section{Learning geometry and reference curvature}\label{app:learning}\label{sec:geometry}
Let $w=(y,c,t)$, $e=v_\theta(w)-U_t$, and use the half-squared loss $\ell=\|e\|^2/2$ in this section. Define $A=J_b\mathcal A$ and $B=J_\theta b_\theta$. References are fixed when differentiating the loss at a sampled training point. We assume differentiability of the parameter maps and differentiability of their first derivatives where the exact Hessian is used; the smooth-map setting also covers the gradient-flow calculation along its assumed differentiable trajectory.
\begin{equation}
\nabla_b\ell=A^\top e,\qquad \nabla_\theta\ell=B^\top A^\top e.
\label{eq:gradgeom}
\end{equation}
Table~\ref{tab:gradient_all} evaluates the first identity for scalar real coordinates. Product-only reference branches receive attenuated gradients near zero references, while an additive branch retains a direct gradient route. Learned products and gates depend on the current branch allocation, including possible saturation or joint zero initialization. These are output-space statements; neither the residual nor the trainable Jacobian is held fixed across trained architectures.

\begin{proposition}[Pullback geometry]\label{prop:pullback}
At a fixed sample the aggregate Gauss--Newton matrix is $B^\top A^\top AB$. The exact parameter Hessian additionally contains $\sum_i e_i\nabla_\theta^2 v_i$. For gradient flow on this single example, $\dot e=-K e$ with $K=ABB^\top A^\top$ and $\dot\ell=-e^\top K e$. On a finite dataset with loss summed over samples, the corresponding stacked kernel has blocks
\begin{equation}
K_{ij}=A_i B_i B_j^\top A_j^\top.
\label{eq:kernel}
\end{equation}
\end{proposition}
Write $J=D_\theta v_\theta=AB$. The derivative of the squared loss is $D\ell[p]=\langle e,Jp\rangle$. Differentiating in another direction gives
\begin{equation}
D^2\ell[p,q]=\langle Jp,Jq\rangle+\langle e,DJ[p]q\rangle,
\label{eq:actual_hessian}
\end{equation}
which is the stated Hessian in coordinates, without dropping the residual term. Along $\dot\theta=-\nabla_\theta\ell=-J^\top e$, the chain rule gives $\dot e=-JJ^\top e$. For a finite dataset define the actual objective $\mathcal L_{\rm sum}(\theta)=\sum_j\|v_j(\theta)-u_j\|^2/2$, where $v_j(\theta)=\mathcal A_j(b_j(\theta))$ fixes the sample-dependent references and targets. Differentiation and the Riesz identification give
\begin{equation}
\nabla_\theta\mathcal L_{\rm sum}=\sum_j J_j^\top e_j=\sum_j B_j^\top A_j^\top e_j.
\label{eq:stacked_actual_gradient}
\end{equation}
Applying the chain rule to $e_i$ along the gradient flow of this objective gives $\dot e_i=-\sum_j J_iJ_j^\top e_j$, hence Eq.~\eqref{eq:kernel}. As an immediate analytical consequence, the stacked kernel is positive semidefinite: for arbitrary sample vectors $z_i$, $\sum_{i,j}\langle z_i,K_{ij}z_j\rangle=\|\sum_i J_i^\top z_i\|^2$. In particular, $\dot{\mathcal L}_{\rm sum}=-\|\sum_i J_i^\top e_i\|^2\le0$ along the assumed continuous gradient flow. This dissipation identity does not imply strict descent, parameter identifiability or convergence to a global minimum. For averaged loss the dynamics contain the corresponding sample normalization.

\begin{proposition}[Reference curvature and allocation ambiguity]\label{prop:curvature}
For a reference-linear scalar output $v=\phi^\top b$, the branch Hessian is $H_{\rm agg}=\phi\phi^\top$. If $\phi\ne0$, its sole nonzero eigenvalue is $\|\phi\|^2$ and the remaining $K-1$ directions have zero curvature. If $\phi=0$, all directions are flat. With an auxiliary loss $\alpha(b-b^*)^\top W(b-b^*)/2$, for fixed symmetric positive-definite $W$ and $\alpha>0$,
\begin{equation}
H_{\rm sup}=\phi\phi^\top+\alpha W.
\end{equation}
Its eigenvalues lie in $[\alpha\lambda_{\min}(W),\|\phi\|^2+\alpha\lambda_{\max}(W)]$. For $W=I$, $K>1$ and $\phi\ne0$, its eigenvalues are $\alpha+\|\phi\|^2$ and $\alpha$ (multiplicity $K-1$).
\end{proposition}
For a fixed scalar target, direct differentiation of the aggregate half-squared loss yields $D^2\ell[p,q]=(\phi^\top p)(\phi^\top q)$; the symmetric quadratic penalty contributes $\alpha p^\top Wq$. The rank-one operator acts by $\|\phi\|^2$ on $\operatorname{span}(\phi)$ and vanishes on its orthogonal complement of dimension $K-1$ when $\phi\ne0$. The Rayleigh quotient of the sum is bounded below by $\alpha\lambda_{\min}(W)$ and above by $\|\phi\|^2+\alpha\lambda_{\max}(W)$; with identity $W$ the eigenspaces persist and every eigenvalue shifts by $\alpha$. At the parameter level the supervised Gauss--Newton matrix is $B^\top(A^\top A+\alpha W)B$; it is positive on directions with nonzero $B$ but may retain parameter nullspaces. For nonlinear $\mathcal A$ the exact branch Hessian also contains $\sum_i e_i\nabla_b^2\mathcal A_i$ and need not be positive semidefinite. Thus local branch conditioning does not establish better network conditioning or faster stochastic optimization.

\paragraph{Population compatibility.} If $\phi^\top b^*(w)=v^*(w)$ and $b^*$ has finite weighted second moment, an unrestricted branch model can simultaneously minimize the aggregate and supervised population objectives. For sample-dependent oracle targets $T$, the auxiliary population minimizer under fixed $W(w)$ is $\E[T\mid w]$; compatibility requires that its composed field equal $v^*$ (automatic for reference-linear maps when $\phi^\top T=U_t$). It is not automatic for learned products or gates. Even compatible targets can conflict in restricted networks: take $v=m+a$, $U=1$, $m^*=a^*=1/2$, and restrict $a=0$. With auxiliary weight $\alpha>0$, $m=(1+\alpha/2)/(1+\alpha)$ rather than the aggregate optimum $1$. Supervision therefore selects a split and changes the objective, but may increase aggregate error under finite capacity. The example specifically shows why population compatibility of a decomposition with the unrestricted regression minimizer (including the contrast-risk analysis) does not extend to a restricted network; it is not evidence of an observed neural optimization effect.

\paragraph{Measurements for learned networks.} At matched aggregate outputs and inputs, compare branch gradients, parameter-gradient norms, shared-trunk alignment, empirical kernel spectra and field regression. Stratify by reference magnitude and gate saturation; compare actual training dynamics across learning rates and widths. The expected multiplier $\E[g]$ is not generally the expected squared gradient divided by expected squared residual, since $g$ and $e^2$ can be correlated. These controls distinguish reference geometry from mere changes in scale or head count. Section~\ref{sec:nativegeometry} reports trained-trunk fits and sampled pullbacks, kernels and spatial geometry; learning-rate sensitivity remains untested.

\subsection{What extra readout directions can buy}\label{app:features}
Fix the representation, evaluation law and target $U$ at a real coordinate. Let $\mathcal H$ be the span of finitely many features including a constant. Assume the target, features and all displayed products are square integrable. For unrestricted linear heads with the same inputs, the four spaces are
\[
\begin{array}{rlrl}
 \mathcal V_{\rm Linear}=\mathcal V_{\rm Sum3}&=\mathcal H,&
 \mathcal V_{\rm StateAffine}&=\mathcal H+y\mathcal H,\\
 \mathcal V_{\rm ObsAffine}&=\mathcal H+x\mathcal H,&
 \mathcal V_{\rm DualAffine}&=\mathcal H+x\mathcal H+y\mathcal H .
\end{array}
\]
The products use the observation and state entries of that coordinate. The following identity measures the incremental value of either branch after fitting all available directions. We use full squared error for this comparison.

\begin{proposition}[Population benefit of nested features]\label{prop:features}
For closed subspaces $N\subseteq M$ of a real Hilbert space let $P_N,P_M$ denote orthogonal projections. Then $u=P_M U-P_N U\in M\cap N^\perp$ and
\[
 \|U-P_N U\|^2-\|U-P_M U\|^2=\|u\|^2 .
\]
If $M=N+E$, put $g=U-P_NU$ and $W=(I-P_N)E$. Then $W=M\cap N^\perp$ and $u=P_W g$. The improvement is strict exactly when some $e\in E$ satisfies $\langle g,e-P_N e\rangle\ne0$.
\end{proposition}
\begin{proof}
Both projections lie in $M$. The residuals $U-P_NU$ and $U-P_MU$ are orthogonal to $N$, hence so is their difference $u$. Since $U-P_MU$ is orthogonal to $u$, the Pythagorean identity gives the risk difference. For $e\in E$, the residual $e-P_Ne$ belongs to $M\cap N^\perp$. Conversely if $z=n+e$ lies in this intersection with $n\in N$ and $e\in E$, then $0=P_Nz=n+P_Ne$, hence $z=e-P_N e$. This identifies $W$, which is closed. Now $g-u=U-P_MU$ is orthogonal to $W$ and $u\in W$. Thus $u=P_Wg$. It vanishes precisely when $g$ is orthogonal to all the indicated residuals.
\end{proof}

\paragraph{Which interaction adds information?}
For the observation branch of DualAffine beyond StateAffine, take $N=\mathcal H+y\mathcal H$ and $E=x\mathcal H$. For the reverse comparison use $N=\mathcal H+x\mathcal H$ and $E=y\mathcal H$. The two increments need not agree, since observation and state products can explain overlapping residuals. If the trunk already spans $E$, then $W=\{0\}$. Even a nonzero $W$ helps only when the target residual has a component in it. In Theorem~\ref{thm:interface}, reflection removes the even directions from the additive fit while the new state product represents the missing odd component.

These are optima on one probability law. In Appendix~\ref{app:mechanisms}, the DualAffine refit has lower validation field error than Linear on 25/27 random trunks and 27/27 StateAffine trunks, but on 0/27 Linear trunks. A truncated singular-value fit can discard directions and a fit on one sample can generalize imperfectly. Zero validation wins therefore give evidence of dependence on the representation without establishing $W=\{0\}$ for the trained Linear trunk.

\subsection{When adding one state product reverses the optimal ranking}\label{app:readout}
Consider a single unit update in elapsed time on one coordinate of a state. Its current value is $B$ and another available coordinate is $C$. The target displacement is $S-B$. With $B$ in both feature spans, fitting this displacement is equivalent to fitting the updated coordinate to $S$. We evaluate its pooled marginal, integrating over both inputs. This is a local regression problem with a specified joint law, separate from the independent Gaussian source in Section~\ref{sec:main_geometry}.

\begin{theorem}[Readout reversal]\label{thm:readout}
Let $B\sim{\rm Bernoulli}(w)$, $0<w<1$, and let $C,Z$ be fair signs, all independent. Put $S=BC+(1-B)Z$. Freeze the features $h=(1,C,B)$. For Sum3 and StateAffine with state reference $B$, the population least-squares updates $P$ have the following risks and squared marginal costs.
\[
\begin{array}{lccc}
 &P&\E(S-P)^2&W_2^2(\mathcal L(P),\mathcal L(S))\\ \hline
 \mathrm{Sum3}&wC&1-w^2&(1-w)^2\\
 \mathrm{StateAffine}&BC&1-w&1-w
\end{array}
\]
The state product reduces paired risk by $w(1-w)$ and increases transport cost by exactly $w(1-w)$.
\end{theorem}
\begin{proof}
Summing affine heads preserves the span of $h$. Adding $Bh$ contributes only $BC$ since $B^2=B$. For $P=l+uC+vB+tBC$ the risk is
\[
 (1-w)(1+l^2+u^2)+w((l+v)^2+(u+t-1)^2).
\]
With $t=0$ this is $1-w^2+(u-w)^2+(1-w)l^2+w(l+v)^2$. With $t$ free its minimum is $1-w$ at $l=u=v=0,t=1$. The target law is uniform on the two signs. A coupling can be described by the probability of assigning $+1$ at each input atom, with average $1/2$. Any plan on prediction values lifts this way by giving atoms with identical prediction the same conditional probabilities. For either prediction the cost against any sign is at least $(1-|P|)^2$. Assigning the sign $C$ attains equality on every atom and has the required marginal. Taking expectations gives both entries and subtraction gives the two changes.
\end{proof}
On the event $B=0$, the conditional mean is zero. Recovering that mean puts mass at a value absent from the target. The restricted predictor keeps both signs on this event. This mechanism requires no integration error and makes no assertion about the ranking of trained trunks.
\FloatBarrier
\section{Allocation and numerical integration theory}\label{app:integration}
\paragraph{Distinguishing three contributions to endpoint error.} Let $J$ denote a fixed score with optimum $J_*$. Write $J_R,J_F,J_N$ for the scores of the exactly integrated population regression optimum, the exactly integrated fitted field, and its numerical solution respectively. The identity
\[
 J_N-J_*=(J_R-J_*)+(J_F-J_R)+(J_N-J_F)
\]
separates the population objective and representation gap, the effect of fitting and the effect of numerical integration. The latter two terms can have either sign. Only a comparison with the same fixed field isolates the numerical contribution. For pooled sampling the adaptive field has zero first term in Theorem~\ref{thm:budget}. For the groupwise criterion it already has a positive first term, even though the time-only class contains a field attaining the groupwise optimum.

\subsection{Oracle decomposition and numerical dynamics}
\label{sec:oracles}
An oracle specifies a branch allocation rather than a new probability path. Consider the state-affine split $v=y\odot m+a$. For any $q$, $(m+q,a-y\odot q)$ yields the same aggregate field. Let $u$ denote either an instantaneous sampled target $U_t$ or the exact population field $v^*$, as explicitly indicated. We define the additive oracle by $a^*=u-y\odot m^*$ for instantaneous allocations.

\paragraph{Energy and scale.} The energy allocation minimizes $(u_i-y_im_i)^2+\lambda m_i^2$ for each coordinate. More generally, a weighted least-norm allocation minimizes $b^\top W b$ subject to $\phi^\top b=u$. For $W\succ0$ and $\phi\ne0$,
\begin{equation}
b^*=\frac{W^{-1}\phi}{\phi^\top W^{-1}\phi}u.
\label{eq:weightedalloc}
\end{equation}
This follows from the Lagrange multiplier equation. If $\phi=0$, the constraint is feasible only for $u=0$. A dimensionless ridge $\rho$ with $\lambda(t)=\rho\E[Y_{t,i}^2]$ preserves $m$ when $Y,u$ are scaled by the same nonzero factor; any floor must scale consistently. This changes the scale convention, not the fundamental energy objective. In complex coordinates use conjugate products, with real-block derivatives for general nonholomorphic fields.

\paragraph{Terminal and path-derived targets.} For an observation-mediated decomposition $v=x\odot m+a$, define the terminal displacement $\Delta=S-X$ and allocate $M_i=x_i\Delta_i/(x_i^2+\lambda)$, $R=\Delta-x\odot M$. These allocate displacement, not instantaneous velocity. A compatible conversion uses a differentiable cumulative restoration progress $k(t)$ with $k(1)=0,k(0)=1$: $m_t=\dot k(t)M$, $a_t=U_t-x\odot m_t$. The additive term also accounts for the remainder of the sampled path derivative, including noise. The image and speech implementations project the mask before taking its complement (Appendix~\ref{app:terminalimpl}). PathAffine uses the analytical coefficients in Section~\ref{sec:paths}; supervise its learned posterior-mean branch where appropriate. The target must be chosen to preserve the intended aggregate objective and endpoint convention.

\paragraph{Dynamics-aware allocation.} With the exact field $v^*$ and real coordinates, minimize $\|J_{v^*}-\diag(m)\|_F^2$. The minimizer is $m_i=\partial_{y_i}v_i^*$; the irreducible residual consists of off-diagonal entries. This projects the full Jacobian onto diagonal multipliers. It does not identify the full Jacobian of the learned affine field, which includes derivatives of both branches.

\paragraph{Decomposition-dependent integration.} Ordinary reverse Euler $y^+=y-hv$ is invariant to reallocation. Its Jacobian is $I-h[\diag(m)+\diag(y)J_m+J_a]$; the isolated gain cannot certify stability. In contrast, freezing the two branches at the current point and solving the resulting affine ODE gives
\begin{equation}
\begin{aligned}T_m(y)&=y-h\varphi_1(-hm)\odot v,\\
\varphi_1(z)&=\frac{e^z-1}{z},\quad\varphi_1(0)=1.\end{aligned}
\label{eq:expstep}
\end{equation}
Exponential integration is established \citep{hochbruck2010,lin2026}; our question is how to allocate a fixed velocity for this step. Let $D_v=\partial_t v+J_vv$. For a smooth field and finite coefficients, Taylor expansion along the trajectory gives the exact-minus-numerical defect
\begin{equation}
 e_m=\tfrac12 h^2(D_v-m\odot v)+O(h^3).
\label{eq:localdefect}
\end{equation}
Euler corresponds to $m=0$ in this expression.
\begin{proposition}[Integration-aware allocation]\label{prop:int}
For fixed $v,D_v$ and $\lambda>0$, minimizing $\|D_v-m\odot v\|^2+\lambda\|m\|^2$ yields $m_i^*=v_iD_{v,i}/(v_i^2+\lambda)$ and $a_i^*=v_i-y_im_i^*$. The remaining leading defect is $\lambda D_{v,i}/(v_i^2+\lambda)$, which is strictly reduced in norm if any $v_iD_{v,i}\ne0$.
\end{proposition}
This follows by coordinatewise quadratic minimization. If $|m_i|\le M$, clip the minimizer; zero remains feasible and the leading defect norm cannot exceed Euler's. If $v_i=0,D_{v,i}\ne0$, no finite $m_i$ cancels that defect. For a scalar nonzero velocity, a displacement $\Delta=y(t-h)-y(t)$ can be realized by the frozen step iff $-\Delta/(hv)>0$, because $\varphi_1$ is strictly increasing onto $(0,\infty)$. With bounded coefficient the attainable interval is $[\varphi_1(-hM),\varphi_1(hM)]$. Unregularized cancellation gives local $O(h^3)$ error only where coefficients are finite; global second order requires uniform smoothness and stability. See Appendix~\ref{app:solver} for details. The regularized oracle generally retains first-order global error. The scale-equivariant integration ridge is proportional to $\E[v_i^2]$, rather than $\E[Y_i^2]$.

For centered Gaussian transport, $m_{\rm Dyn}=\dot q/q$, but $m_{\rm Int}=\ddot q/\dot q$ without regularization where $v\ne0$. These differ even with an exact aggregate field. The integration allocation can become singular at dispersion turning points. Exact $v^*$ and its derivatives are generally unavailable in image and speech data: a frozen teacher or other derivative estimator requires separate calibration and computational accounting. Differentiating a sampled target $U_t$ is not equivalent to computing the population material derivative. Equal network evaluations also need not mean equal wall-clock cost.

\subsubsection{Step-aware safeguarding and finite-interval allocation}\label{sec:finitealloc}
The infinitesimal allocation in Proposition~\ref{prop:int} does not control the magnitude of $hm$, the dimensionless exponent in the frozen step. For a positive reverse step $h$, define R-Int-Safe by
\begin{equation}
 m_{\rm safe}=\operatorname{clip}(m_{\rm Int},-L_h,L_h),\qquad
 L_h=\min(M,\rho/h),\qquad a_{\rm safe}=v-y\odot m_{\rm safe},
 \label{eq:safealloc}
\end{equation}
where $M>0$ is the original coefficient cap and $\rho>0$ is a dimensionless safeguard. The aggregate field is unchanged. This is also the constrained minimizer of the local quadratic oracle objective under $|m_i|\le L_h$. Since $\varphi_1(z)=\int_0^1 e^{sz}\dd s$ is positive and strictly increasing, each nonzero coordinate displacement obeys
\begin{equation}
 h\varphi_1(-\rho)|v_i|\le |(T_m(y)-y)_i|\le h\varphi_1(\rho)|v_i|.
 \label{eq:safebound}
\end{equation}
This is a displacement bound at a fixed input, not a Lipschitz or global stability certificate: the field and allocation still vary with state and time. For bounded $m$, the step-aware constraint becomes inactive as $h\to0$; the original coefficient cap remains in effect. Neither clipping nor the leading-defect objective guarantees a smaller finite-step or endpoint error.

A more direct objective uses the exact reverse interval displacement $\Delta_h^*(y,t)=\Phi_{t\to t-h}^*(y)-y$ of the population ODE. Define the finite-step integration-aware family (R-Int-FS) by
\begin{equation}
 \min_{|m_i|\le L_h}\ \norm{\Delta_h^*+h\varphi_1(-hm)\odot v^*}^2+\lambda_h\norm{m}^2,
 \qquad a=v^*-y\odot m.
 \label{eq:finitealloc}
\end{equation}
Here $\lambda_h\ge0$ is a separate finite-displacement regularizer. The exact-field experiment below uses $\lambda_h=0$ to isolate feasibility rather than conflate regularization and finite-step approximation.
\begin{proposition}[Bounded finite-step allocation]\label{prop:finitealloc}
For a real scalar coordinate with $v_i^*\ne0$, write $r_i=-\Delta_{h,i}^*/(hv_i^*)$, $\ell=hL_h$, and $p_i=\operatorname{clip}(r_i,\varphi_1(-\ell),\varphi_1(\ell))$. The unique unregularized bounded optimum is
\begin{equation}
 m_i=-h^{-1}\varphi_1^{-1}(p_i),\qquad
 |e_i|^2=h^2(v_i^*)^2(r_i-p_i)^2.
\end{equation}
If $v_i^*=0$, every finite allocation leaves that coordinate fixed and its squared error is $(\Delta_{h,i}^*)^2$. Exact realization requires the target ratio to belong to the attainable interval for each nonzero coordinate and zero displacement for each zero-velocity coordinate.
\end{proposition}
\begin{proof}
For $v_i^*\ne0$ the objective is $h^2(v_i^*)^2(r_i-\varphi_1(-hm_i))^2$. The strictly monotone continuous map sends the bounded coefficient interval bijectively onto $[\varphi_1(-\ell),\varphi_1(\ell)]$. Euclidean projection onto this interval minimizes the objective; the inverse gives the stated coefficient. For a zero velocity the numerical displacement vanishes independently of the allocation.
\end{proof}
The unregularized finite-step oracle cannot have larger \emph{one-step} squared discrepancy than any feasible allocation at the same input, including Euler. This comparison does not order complete trajectories, since successive methods visit different inputs and local errors can cancel. When $v_i^*\ne0$ and the field is smooth, $r_i=1-hD_{v^*,i}/(2v_i^*)+O(h^2)$ and $\varphi_1(-hm_i)=1-hm_i/2+O(h^2)$; away from degeneracies and with inactive bounds the finite-step solution tends to $D_{v^*,i}/v_i^*$, recovering the unregularized infinitesimal allocation. At a turning point the expansion is not uniform. If a finite displacement points against the instantaneous reverse velocity ($r_i\le0$), no finite real coefficient produces it exactly, even without clipping. A zero-velocity input can require a midpoint or another higher-order evaluation rather than a different allocation of the same frozen field.

The interval target is privileged information in these experiments. A practical step-conditioned branch could be supervised using a calibrated high-accuracy teacher trajectory during training; a learned approximation, off-policy trajectory generalization, derivative or teacher cost and stability would all require separate evaluation. Unlike R-Int, R-Int-FS is explicitly conditioned on the integration interval. It is not claimed to define a new population CFM regression target or to be a cost-matched numerical method when exact target intervals are supplied at inference.

\subsection{Finite-step maps and asymptotic scaling}\label{app:tails}
For common source coupling and the step bounds of Appendix~\ref{sec:learning}, the triangle inequality yields $D_{k+1}\le M_kD_k+A_k$, with
\begin{equation}
K_N=\left(\prod_{k=0}^{N-1}M_k\right)D_0+
\sum_{k=0}^{N-1}A_k\prod_{j=k+1}^{N-1}M_j.
\end{equation}
The resulting endpoint pair obeys the same relaxed error floor. This proof does not need ODE convergence or invertibility of each numerical step. It requires uniform step sensitivity bounds, not just estimates at observed test samples.

\paragraph{Asymptotic slope lemma.} For a scalar state $y$, fixed $c,t$, and a finite network of affine transformations, SiLU activations and additive skips, $\lim_{y\to+\infty} f(y,c,t)/y$ exists and is independent of the conditioning input at fixed time (indeed independent of all other fixed raw inputs). Normalize every affine map by $y$. If an input to SiLU has limiting normalized value $\ell$, its normalized output tends to $\max(\ell,0)$: for positive or negative $\ell$ this follows from the sigmoid limit, and for zero $\ell$ use $|\SiLU(z)|\le|z|$. Induction proves the lemma. The same proof along $y\to-\infty$ yields another conditioning-independent slope, with the negative-tail activation limit $\min(\ell,0)$ when normalizing by $y$. For scalar ObsAffine, with $c=x$, the positive-tail slope is $L_a+x L_b$.

\paragraph{Composition.} Suppose each Euler step has a strictly positive positive-tail multiplier $g_k(c)=1-h_k L_k(c)$ for the conditions being considered. An input tending to $+\infty$ then remains on the positive tail after each step. By composition, the terminal positive-tail slope equals $\prod_k g_k(c)$. It is constant across conditions for the direct affine--SiLU class; for scalar ObsAffine it is a polynomial in $x$ of degree at most $N$, on intervals where all the multipliers stay positive. If a multiplier vanishes or changes sign, that positive-tail formula does not apply. The discrete sensitivity budget above remains valid when its uniform hypotheses hold. With StateAffine and a head $m(x)$ independent of $y$, one Euler step can realize a nonlinear observation-dependent tail slope $1-hm(x)$. This is an expressivity statement about numerical maps, not a claim that CFM training chooses an optimal map. The nonlinear slope need not be impossible for every gated or internally multiplicative baseline.

\paragraph{Interval direction versus instantaneous velocity.} For Gaussian paths Eq.~\eqref{eq:gaussianflow} defines an exact interval map with $g=q_{t-h}/q_t$. It can be written $y-h(my+a)$ with $m=(1-g)/h$ and $a=(gM_t-M_{t-h})/h$. These coefficients are interval-dependent and in general not the CFM population regression coefficients. This provides a representational upper reference for finite-step maps, not a training result or a justification for mixing instantaneous and interval learning objectives.

\subsection{The one-step law for an arbitrary clean distribution}\label{app:collapse}
Let $S$ have finite second moment, $X$ be measurable with respect to $c$, $Z$ be independent of $(S,c)$ and $Q=X+\sigma Z$. On the straight restoration path, define the population field at $t=1$ by the endpoint regression $v^*(Q,c,1)=\E[Q-S\mid Q,c]$. Since $S$ and $Q$ are conditionally independent given $c$, this is $Q-\mu_c$ with $\mu_c=\E[S\mid c]$. A full reverse Euler step returns $\mu_c$, proving Eq.~\eqref{eq:collapse}. This endpoint convention matters because changing a field on a single time slice leaves an integral loss with a continuous time law unchanged.

For any predictor define $e=v_\theta(Q,c,1)-v^*(Q,c,1)$ and $H_c=\operatorname{Law}(Q-v_\theta(Q,c,1)\mid c)$. Assuming finite conditional second moments, the one-step identities are
\begin{align*}
 \E[Q-v_\theta\mid c]&=\mu_c-\E[e\mid c],&
 \Cov(Q-v_\theta\mid c)&=\Cov(e\mid c),\\
 W_2^2(H_c,\delta_{\mu_c})&=\E[\|e\|^2\mid c],&
 W_2^2(\delta_{\mu_c},\operatorname{Law}(S\mid c))&=\operatorname{tr}\Cov(S\mid c).
\end{align*}
Both transport identities follow because a point mass admits only one coupling with a given law. The reverse triangle inequality therefore bounds the one-step $W_2$ error from below by the absolute difference between the square roots of the two displayed costs. In particular, exact endpoint regression minimizes conditional squared reconstruction error for an independent target but loses the entire conditional variance. A biased predictor can place mass away from $\mu_c$. Whether its distribution improves depends on the law of the error. These statements apply to a full Euler step from the endpoint with no clipping or extra noise. The empirical sliced distances are separate finite-sample measurements.

\subsection{Two identical velocity queries with different output weights}\label{app:two}
\begin{proof}[Proof of Proposition~\ref{prop:shared}]
Fix $Y,c$ and use a deterministic field with identical preprocessing. Both uniform Euler with steps of length $1/2$ and a single explicit midpoint step form $H=Y-v(Y,c,1)/2$. Write $a=v(Y,c,1)$ and $b=v(H,c,1/2)$. Euler returns $H-b/2$, midpoint returns $Y-b$, and the one-call output is $Y-a$. Hence $E_2=(E_1+M_2)/2,\quad M_2-\mu_c=2(E_2-\mu_c)+e,\quad e=\mu_c-E_1 $.
The statement is pointwise for every interface and input. It requires neither a population optimum nor a Gaussian target. It excludes intermediate clipping, independent stochastic evaluations and a change of time grid.
\end{proof}

\paragraph{The pairing in squared loss.}
For $\Delta=E_2-E_1$ the two errors relative to $S$ are $E_1-S+\Delta$ and $E_1-S+2\Delta$. Subtracting their squared norms cancels $\|E_1-S\|^2$ and gives Eq.~\eqref{eq:pairdiff} after expectation. With a deterministic field, both predictions and $\Delta$ are measurable given $(c,Z)$. The restoration source noise is independent of the pair $(S,c)$. Thus for square-integrable outputs and target, $\E\langle E_1-S,\Delta\rangle =\E\langle E_1-\E[S\mid c,Z],\Delta\rangle =\E\langle E_1-\mu_c,\Delta\rangle $.
If the first estimate equals $\mu_c$ almost surely, the paired penalty is $3\E\|E_2-\mu_c\|^2$, strictly positive unless $E_2=\mu_c$ almost surely. A negative cross term can offset this penalty when the first estimate is imperfect. The conditioning uses the experimental pairing of initial noise and clean target. A distributional comparison optimizes the coupling and can have the opposite sign. Appendix~\ref{sec:checksyn} varies the first prediction and recomputes the second query. Appendix~\ref{app:imgidentity} measures the two terms on raw images, before any clipping or logarithm.

\begin{proof}[Proof of Corollary~\ref{cor:twoW}]
Work throughout under one conditional law and set $m=\mu_c$. By Proposition~\ref{prop:shared}, the midpoint output equals $T_2(E_2)$ almost surely for $T_a(x)=m+a(x-m)$. Let $P$ be the law of $E_2$, $Q$ that of $S$, and $D=\E\|S-m\|^2$. We keep the original coordinates so that the cost is between the actual output and target laws.

For $a>0$, pushing the first coordinate of any $\pi\in\Pi(P,Q)$ through $T_a$ gives a coupling of $(T_a)_\#P$ and $Q$. Conversely, pushing its first coordinate through $T_{1/a}$ recovers the original coupling. Both transformations are continuous. Expanding the transported cost on the original plan gives
\[
 \int\|T_a(x)-y\|^2\,\dd\pi
 = a^2 B+D-2a\int\langle x-m,y-m\rangle\,\dd\pi.
\]
Cauchy--Schwarz bounds the absolute cross moment by $\sqrt{BD}$ for every plan. The product plan makes the set nonempty. Since $2a>0$, taking the infimum of the costs gives $a^2 B+D-2aC$ without requiring an optimizer. Subtract the value at $a=1$ from the value at $a=2$. The difference is $3B-2C$, strictly negative precisely for $2C>3B$.
\end{proof}

\paragraph{Interpreting the criterion.} The second moment $B$ uses the target mean as origin. It includes any bias in the Euler mean. The cross moment $C$ optimizes over couplings, so replacing it by the cross moment from a particular pairing can change the decision. In one dimension with $m=0$, for instance, if $S$ has the same law as $2E_2$, midpoint gives zero cost. If $S$ has the law of $E_2$, Euler already gives zero cost. The covariance multiplier is four in both examples. The same argument applies separately after each fixed linear projection, with its own optimal coupling. The experiments use empirical projections and learned first estimates. They do not estimate the population criterion from paired samples.

\paragraph{Conditional moments.} Suppose the outputs have finite second moments. In this paragraph all means and covariances condition on $c$. Let $\Sigma_U=\Cov(U\mid c)$ and $\Sigma_{U,V}=\Cov(U,V\mid c)$. Test the centered vector identity against two arbitrary linear functionals. Bilinearity of scalar covariance then gives every matrix entry, while integration gives the mean. Thus $\Sigma_{M_2}=4\Sigma_{E_2}+\Sigma_e+2(\Sigma_{E_2,e}+\Sigma_{e,E_2}),\quad \E[M_2\mid c]-\mu_c=2(\E[E_2\mid c]-\mu_c)+\E[e\mid c]$.
For the endpoint regression representative in Eq.~\eqref{eq:collapse}, $e=0$ and the conditional covariance quadruples. This conclusion only needs exact regression at the first query. It concerns covariance itself. Neither a fourfold improvement in variance estimation nor a lower transport cost follows. For an arbitrary head, the conditional $L^2$ norm of a centered vector is the square root of its covariance trace. Apply the reverse triangle inequality to the centered identity to obtain
\[
 \left|\sqrt{\operatorname{tr}\Sigma_{M_2}}-2\sqrt{\operatorname{tr}\Sigma_{E_2}}\right|
 \le\sqrt{\operatorname{tr}\Sigma_e}.
\]
At the population field the second query has a further interpretation. Write $m(h,c)=\E[S\mid Y_{1/2}=h,c]$ for the path regression. Since $Q-S=2(Y_{1/2}-S)$, one has $E_2=m(H,c)$ and $M_2=2m(H,c)-\mu_c$ for compatible representatives. The input $H=(Y+\mu_c)/2$ generally has a different distribution from the training midpoint. For $\sigma>0$ both laws have positive densities conditional on $c$, so evaluation of this regression version is well defined almost surely.

\paragraph{A diagnostic available from aggregate scores.} For paired draws, take the sample mean of each endpoint separately at every observation and subtract the target mean. View these errors as arrays $u_1,u_2,u_M$ with the inner product averaged across observations and coordinates. They satisfy $2u_2=u_1+u_M$. For $B_j=\|u_j\|^2$, the cosine between the two outer error arrays, when both are nonzero, is $\frac{4B_2-B_1-B_M}{2\sqrt{B_1 B_M}}$.
The mean MSEs imply feasible cosines in all 405 cases. The median is $.044$ and the median $B_1/B_M$ is $.130$. This calculation assumes the pairing in the evaluation code. It checks compatibility of summaries and cannot recover sample covariances. In particular the median $B_M/B_2$ of $3.778$ does not by itself validate the population covariance formula. Appendix~\ref{app:learnradial} separately checks the pointwise identity using saved neural weights.

\subsection{When the first estimate misses the conditional mean}\label{app:stability}
\begin{corollary}[Endpoint stability]\label{cor:robust}
Keep the paired deterministic queries and conditional finite second moments of Corollary~\ref{cor:twoW}, allowing any first estimate. In Euclidean space set $\eta=(\E[\|E_1-\mu_c\|^2\mid c])^{1/2},\quad R=W_2(E_2,S),\quad R_*=(R^2+3B-2C)^{1/2}$.
Then $|W_2(M_2,S)-R_*|\le\eta$. Midpoint wins if $R_*+\eta<R$ and Euler wins if $R+\eta<R_*$.
\end{corollary}
\begin{proof}
Let $m=\mu_c$ and $T=m+2(E_2-m)$. The plan transformation in the proof of Corollary~\ref{cor:twoW} gives $W_2(T,S)=R_*$ independently of the first estimate. Proposition~\ref{prop:shared} gives $M_2-T=m-E_1$ on the same draw. This coupling costs $\eta^2$, so $W_2(M_2,T)\le\eta$. The two triangle inequalities with the target give the interval and the two strict comparisons.
\end{proof}
The interval can straddle $R$. A conditional mean error alone omits the within-observation variation of $E_1$. Aggregate SWD$^2$ for the 405 restoration fits therefore cannot determine the interval. Computing $C$ also requires target information. The result is a validation criterion for paired queries.

\paragraph{A direct two-call test on learned gains.}
The radial fits in Appendix~\ref{app:learnradial} impose the exact initial slope, hence $m=E_1=0$. For a spherical output, the maximum cross moment is the integral of the product of matched radial quantiles. Indeed the inner product is bounded by the product of lengths, increasing quantile matching maximizes that product, and a common uniform direction attains the bound. We compute $B/d$ and $C/d$ from normalized radii and evaluate both solver costs separately on each network. The margin $(2C-3B)/d$ is positive when midpoint has lower cost. The table uses 32,768 quantiles. Columns give means over three seeds except for the minimum.
\begin{center}\small
\begin{tabular}{@{}rlrrrr@{}}\toprule
$d$ & Gain & Euler $D_d$ & Midpoint $D_d$ & Mean margin & Minimum margin\\\midrule
8 & Time-only & .177266 & .105398 & .071868 & .071324\\
8 & Adaptive & .339416 & .250903 & .088513 & .087557\\
128 & Time-only & .208623 & .168036 & .040587 & .039929\\
128 & Adaptive & .433556 & .412963 & .020593 & .020173\\
2,048 & Time-only & .218470 & .187119 & .031351 & .031004\\
2,048 & Adaptive & .434916 & .415628 & .019288 & .019083\\\bottomrule
\end{tabular}
\end{center}
The two-call cost difference agrees with the margin within $10^{-12}$ on the same discrete quantiles. All 18 fits improve, yet time-only still wins all nine paired midpoint comparisons. Both conclusions hold at 8,192 nodes. This checks the exact-boundary prediction on fitted fields. Appendix~\ref{sec:checksyn} tests a learned first prediction on the restoration channels.

\subsection{Two tests without optimal transport}\label{app:tests}
\begin{corollary}[Sufficient moment tests]\label{cor:tests}
Under Corollary~\ref{cor:twoW}, let $D=\E\|V\|^2$ and take any feasible coupling $\pi$ of the centered variables. Midpoint wins if $2\E_\pi\langle U,V\rangle>3B$. Euler wins if $9B>4D$.
\end{corollary}
\begin{proof}
The alignment of any feasible coupling is at most $C$. For the second test, nonnegativity of the optimal squared cost from $\tfrac32U$ to $V$ gives $0\le9B/4+D-3C$. Thus $4D<9B$ implies $2C<3B$. Apply Corollary~\ref{cor:twoW}.
\end{proof}
The first test can use any available pairing with the correct marginals. Both tests can abstain. When the boundary is approximate the stability interval must also be accounted for.

For the 18 radial fits at the exact boundary, pair each Euler output with the target radius at its \emph{initial} source percentile and the same initial direction. This is feasible even if trajectories change radial order. Without sorting the outputs, the smallest value of $(2\E_\pi\langle U,V\rangle-3B)/d$ is $.01908$ at both 4,096 and 16,384 quantiles. The first test therefore certifies all 18 midpoint wins on these discrete radial laws. It uses knowledge of the target quantiles.

\paragraph{Controlled boundary errors.}
On each of the 18 fitted radial fields we change only the first prediction to $E_1=\epsilon Y$ and recompute the second query at $(Y+E_1)/2$. Here $\mu_c=0$. We use the same 16,384 normalized radial quantiles for both solvers. With distances divided by $\sqrt d$, we compute $\eta$ as the empirical root mean square of $|\epsilon|\|Y\|/\sqrt d$ and $R_*$ by matching sorted radii of $2E_2$ to target radii. We compare $R_*+\eta<R$ with the actual midpoint win on the same discrete laws.
\begin{center}\small
\begin{tabular}{@{}lrrrrrrrrrrr@{}}\toprule
$\epsilon$&$-.50$&$-.25$&$-.10$&$-.05$&$-.01$&$0$&$.01$&$.05$&$.10$&$.25$&$.50$\\\midrule
Midpoint certified&0&3&11&12&18&18&18&9&6&3&0\\
Midpoint wins&18&18&18&18&18&18&18&12&12&15&9\\\bottomrule
\end{tabular}
\end{center}
The interval gives no incorrect decisions and never certifies Euler here. The sign of the perturbation changes the second state even at equal $\eta$. At $|\epsilon|=.50$ the bound abstains everywhere. This stress test does not estimate boundary errors in the 405 synthetic restoration fits.

\subsection{From errors on visited states to a transport comparison}\label{app:rollout}
\begin{theorem}[Propagation along paired trajectories]\label{thm:rollout}
Let $X_0=Y_0$ and $X_{i+1}=F_i(X_i)$ on a common probability space in Euclidean space. For arbitrary approximate states $Y_i$, take nonnegative, possibly sample-dependent $L_i$ with
$\|F_i(Y_i)-F_i(X_i)\|\le L_i\|Y_i-X_i\|$.
Set $b_0=0$ and $b_{i+1}=L_i b_i+\|Y_{i+1}-F_i(Y_i)\|$.
For measurable square-integrable endpoints, integrable $b_N^2$ and any target law $\nu$ of finite second moment, $|W_2(\mathcal L(Y_N),\nu)-W_2(\mathcal L(X_N),\nu)| \le (\E\|Y_N-X_N\|^2)^{1/2}\le(\E b_N^2)^{1/2}$.
\end{theorem}
\begin{proof}
Insert $F_i(Y_i)$ between $Y_{i+1}$ and $X_{i+1}$ and use the assumed inequality. Induction gives $\|Y_i-X_i\|\le b_i$. Square and integrate. The common input gives a feasible endpoint coupling, and the reverse triangle inequality bounds the change in distance to $\nu$.
\end{proof}
For an Euler gain the local defect equals $h_i\|Y_i\||\widehat g_i(Y_i)-g_i(Y_i)|$. Thus a small error on the training path alone does not control the right side. Appendix~\ref{app:pathcheck} evaluates the bound using actual secant ratios between paired trajectories. Computing those ratios uses access to the population recursion.

\phantomsection\label{app:margins}
\begin{corollary}[Ranking transfer]\label{cor:margin}
Apply Theorem~\ref{thm:rollout} to two pairs of trajectories indexed by $j\in\{\mathrm A,\mathrm T\}$ on a common probability space with the same target. Denote their reference and fitted endpoint distances by $R_j,S_j$ and let $e_j=(\E b_{j,N}^2)^{1/2}$. Then $|(S_{\rm T}-S_{\rm A})-(R_{\rm T}-R_{\rm A})|\le e_{\rm T}+e_{\rm A}$.
The ranking is preserved whenever $|R_{\rm T}-R_{\rm A}|>e_{\rm T}+e_{\rm A}$.
\end{corollary}
\begin{proof}
Subtract the two distance changes. The triangle inequality bounds the absolute difference by the sum of their absolute values. Apply Theorem~\ref{thm:rollout} twice. The strict margin keeps the interval for the fitted difference on one side of zero.
\end{proof}

\paragraph{What the bound detects.}
For each solver and grid, compare exact and learned gains on the same 16,384 source quantiles. One $F_i$ is a full step on signed normalized radii, including the internal query for midpoint. Use the absolute secant between the two visited radii for $L_i$, and compare the reference root-cost gap with the sum of the propagated bounds using a $10^{-10}$ buffer. Using the paired endpoint discrepancies in the same inequality instead gives a tighter check. Distances are normalized by $\sqrt d$. The 216 comparisons combine nine pairs of fits, two solvers, three grids and four call budgets. Each fit enters 24 comparisons.
\begin{center}\small
\begin{tabular}{@{}lrrrr@{}}\toprule
Fitted winner & Comparisons & Same exact winner & Propagated & Paired endpoints\\\midrule
Adaptive &165&165&108 (65.5\%)&153 (92.7\%)\\
Time-only &51&45&15 (29.4\%)&18 (35.3\%)\\\midrule
Total &216&210&123 (56.9\%)&171 (79.2\%)\\\bottomrule
\end{tabular}
\end{center}
All six disagreements arise on uniform Euler at $(d,N)=(8,4)$ and $(2048,16)$, across the three seeds. Each is the first winning budget of the corresponding population adaptive field. The reference margins are $.00720$ and $.00065$. A valid strict bound necessarily abstains on disagreements. Its more informative limitation is coverage of the reversals in which the time-only fit wins. Even at reference gaps above $.05$, propagation resolves just 15/36 such wins versus 104/159 adaptive wins. At 4,096 quantiles the totals agree, although two individual propagated decisions change.

These are retrospective diagnostics on discrete radial laws. Propagation requires reference trajectories, realized defects and reference costs. The tighter check uses the fitted endpoints directly. Neither procedure predicts a winner from training loss. The single midpoint step in Appendix~\ref{app:networkbound} uses a different comparison based on a known Gaussian density ratio.
\subsection{Path bias and optional decomposition-dependent integration}\label{app:solver}
For scalar Gaussian conditional transport with affine mean $M_t$, exact Euler using the instantaneous field propagates the centered state by $1-h\dot q_t/q_t$ rather than the correct $q_{t-h}/q_t$. For nonnegative Euler multipliers, convex $q$ produces underdispersion and concave $q$ produces overdispersion, by the tangent inequality. Direct differentiation gives $\ddot q=s^2\sigma^2/q^3>0$ for CFM and ICFM, and $\ddot q=-\sigma^4/(4q^3)<0$ for a paired Brownian bridge. This result depends on the path, not on AVF. For CFM with $s,\sigma>0$ one Euler step from $t=1$ collapses variance. Two steps from 1 through $r\in(0,1)$ to zero yield a terminal standard deviation divided by $s$ equal to $r(1-r)\sigma s/q_r^2\le 1/2$ by AM--GM. Here $q_r^2=(1-r)^2s^2+r^2\sigma^2$. The inequality is sharp when the two summands coincide. Constant-variance ICFM avoids the one-step variance collapse but its stochastic target is smoothed. A bridge has singular source at $t=1$ and a divergent sampled target second moment near the endpoints under uniform time sampling; use matched interior endpoints and a finite-loss time law.

\paragraph{Decomposition equivalence.} For $v=ym+a$, replacing $(m,a)$ by $(m+q,a-yq)$ leaves the aggregate field and every ordinary Euler update unchanged. Hence a small isolated gain $1-hm$ is not a stability certificate. The actual Euler state Jacobian is $I-h[\diag(m)+\diag(y)J_m+J_a]$. A frozen-coefficient exponential update instead uses the decomposition explicitly:
\begin{equation}
y_{t-h}=y-h\varphi_1(-hm)\odot v,\qquad \varphi_1(z)=(e^z-1)/z,\quad\varphi_1(0)=1.
\end{equation}
This is established exponential-integration machinery \citep{hochbruck2010,lin2026}. For a smooth field at a nonsingular time, exact-minus-numerical leading local defect is $h^2(D_v-m\odot v)/2$, where $D_v=\partial_tv+J_vv$; Euler has leading defect $h^2D_v/2$. Minimizing the regularized squared defect gives $m_i=v_iD_{v,i}/(v_i^2+\lambda)$ for real coordinates and $\lambda>0$, and the remaining leading defect is $\lambda D_{v,i}/(v_i^2+\lambda)$. An unregularized oracle is locally second order where $v_i\ne0$ and coefficients are bounded; global order requires stability and regularity. If $v_i=0$ and $D_{v,i}\ne0$, the exponential step cannot reproduce the second-order displacement. For real scalar $v\ne0$, the exact displacement is achievable by a finite real coefficient iff $(y-y(t-h))/(hv)>0$, since $\varphi_1$ is strictly increasing onto $(0,\infty)$. With $|m|\le M$, the same ratio must lie in $[\varphi_1(-hM),\varphi_1(hM)]$. These are local numerical properties, distinct from the cross-condition transport result. The trained R-Int and R-Dyn recipes investigate practical integration- and dynamics-aware allocations; their empirical performance depends on the target approximation and numerical protocol. Energy-based allocations provide complementary controls. All complex-valued generalizations require appropriate conjugate and matrix formulations.

\subsubsection{Uniform vector stability and conditional convergence}\label{sec:vector_order}
The preceding pointwise displacement bounds do not themselves imply stability. We give explicit sufficient conditions for the actual coupled numerical map. For a finite real coordinate space, write $\|\cdot\|_\infty$ for the maximum coordinate norm (the norm in this subsection is not the Euclidean norm used for transport costs). The vector fields $v(x,t)$ and $m(x,t)$ may depend on all coordinates and on time. Define
\[
T_h(x,t)=x-h\varphi_1(-hm(x,t))\odot v(x,t).
\]
\begin{proposition}[Vector exponential stability and conditional second-order accuracy]\label{prop:vector_exp_order}
Suppose for all states and times considered that $\|m\|_\infty\le M$, $\|v\|_\infty\le V$, and that $m$ and $v$ have uniform state Lipschitz constants $L_m,L_v\ge0$ in the maximum norm, respectively. Let $0<h\le H$, and define
\begin{equation}
L=\varphi_1(HM)L_v+e^{HM}HV L_m.
\label{eq:vector_stability_const}
\end{equation}
Then $\|T_h(x,t)-T_h(w,t)\|_\infty\le(1+hL)\|x-w\|_\infty$. The same bound holds for the step-aware multiplier $m_{\rm safe}$ with cap $\min(M,\rho/h)$, $\rho\ge0$, provided the raw multiplier has the stated state Lipschitz bound (its magnitude need not be bounded before clipping).

Let $z(r)$ be an exact reverse-time trajectory, with $t(r)=t_0-r$, and assume a uniform Taylor remainder
\begin{equation}
\left\|z(r+h)-z(r)+h v(z(r),t(r))
-\frac{h^2}{2}D_v(z(r),t(r))\right\|_\infty\le C h^3.
\label{eq:uniform_trajectory_remainder}
\end{equation}
Assume $hM\le1$ and exact cancellation $m\odot v=D_v$ at the exact trajectory nodes. For $N$ uniform reverse steps over $T=Nh$, initialized at the exact state, the numerical state $y_N$ satisfies
\begin{equation}
\|y_N-z(T)\|_\infty\le(C+M^2V)T h^2 e^{LT}.
\label{eq:vector_second_order}
\end{equation}
For a safeguarded map, the same conclusion requires the cancellation condition for the \emph{clipped} allocation. These conditions are sufficient, not claims about every trained field.
\end{proposition}
\begin{proof}
The integral representation of $\varphi_1$ gives $0<\varphi_1(z)\le\varphi_1(HM)$ for $|z|\le HM$, and the mean-value inequality for the exponential yields $|\varphi_1(z)-\varphi_1(w)|\le e^{HM}|z-w|$ on that interval. Subtract the two step maps, adding and subtracting the product with the multiplier at $x$ and velocity at $w$. Taking the coordinatewise bound, then the maximum, gives
\begin{align*}
\|T_h(x,t)-T_h(w,t)\|_\infty
&\le\big[1+h\varphi_1(HM)L_v+h^2 e^{HM}V L_m\big]\|x-w\|_\infty\\
&\le(1+hL)\|x-w\|_\infty.
\end{align*}
Clipping to a fixed interval at a given step size is nonexpansive, hence does not increase the state Lipschitz constant. The clipped magnitude is at most $M$.
For $|z|\le1$, integrating the exponential's quadratic remainder gives $|\varphi_1(z)-1-z/2|\le z^2$. Consequently
\[
\left\|T_h(x,t)-\left(x-hv(x,t)+\tfrac12h^2m(x,t)\odot v(x,t)\right)\right\|_\infty\le M^2Vh^3.
\]
Under exact cancellation the local defect at the exact trajectory is at most $(C+M^2V)h^3$. If $E_k$ denotes the maximum-norm global error, stability yields $E_{k+1}\le(1+hL)E_k+(C+M^2V)h^3$, with $E_0=0$. Bounding the geometric sum by $Ne^{LT}$ gives Eq.~\eqref{eq:vector_second_order}.
\end{proof}
The Taylor hypothesis is on the exact trajectory, not on a presumed numerical error. In particular, a $C^3$ trajectory on a compact reverse-time interval with uniformly bounded third derivative satisfies Eq.~\eqref{eq:uniform_trajectory_remainder}: $z'=-v$ and the chain rule with $t'=-1$ give $z''=\partial_t v+J_vv=D_v$, and Taylor's theorem gives a cubic remainder. The formalization verifies the uniform Taylor estimate under an explicit third-derivative bound and the reverse-time material derivative separately. Compactness of the time interval gives such a bound for a $C^3$ trajectory. It does not construct global flows or establish trajectory regularity for arbitrary learned fields. If the coefficient cap is reached, or ridge regularization leaves $D_v-m\odot v\ne0$, this second-order claim no longer applies without a separate defect estimate. The numerical experiments compare the actual finite-budget errors, not merely the asymptotic order.
\FloatBarrier
\section{Analytical screening}\label{app:screening}
\subsection{Comparisons with fixed features and population velocities}

These controls hold the population target fixed. They distinguish an impossible output, an expensive coefficient vector and a readout that is hard to fit on a particular span. Only the last comparison uses a held-out regression split. Appendix~\ref{app:mechanisms} tests what survives with learned features.

\begin{figure}[!htbp]
\centering\includegraphics[width=\linewidth]{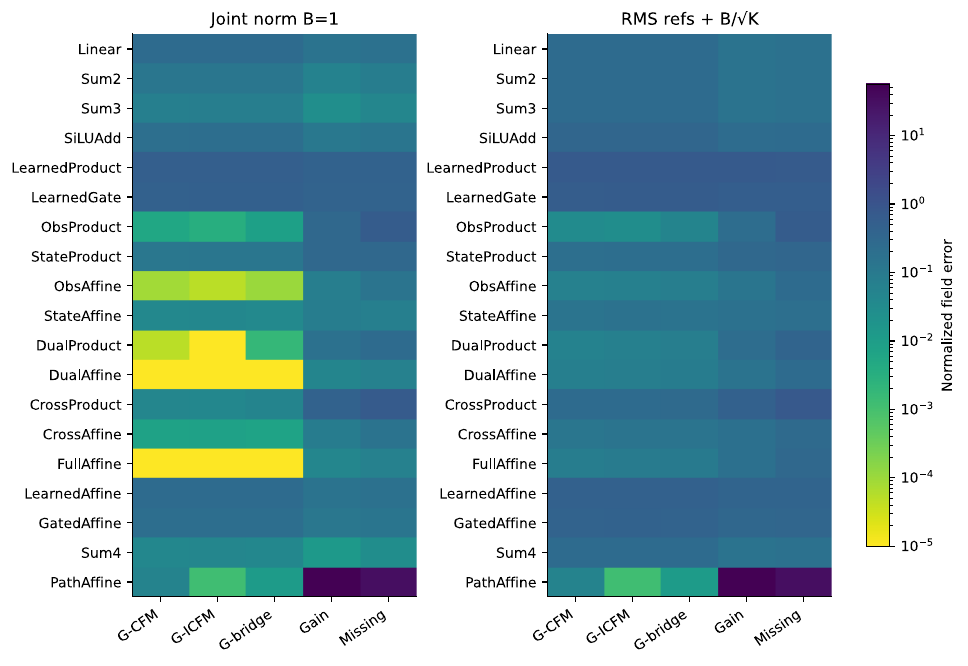}
\caption{Pointwise bounded-branch excess risk (velocity normalized by fit-split RMS). Left: joint branch norm $B=1$. Right: $B/\sqrt K$ and RMS-normalized nonconstant references. Dark/bright color meanings are indicated by the log scale; errors below $10^{-5}$ are floored for visualization only. Gain and Missing are random gain and erasure. All results average three independent evaluation seeds. The rankings depend strongly on the budget convention.}\label{fig:screenbudget}
\end{figure}

\begin{figure}[!htbp]
\centering\includegraphics[width=\linewidth]{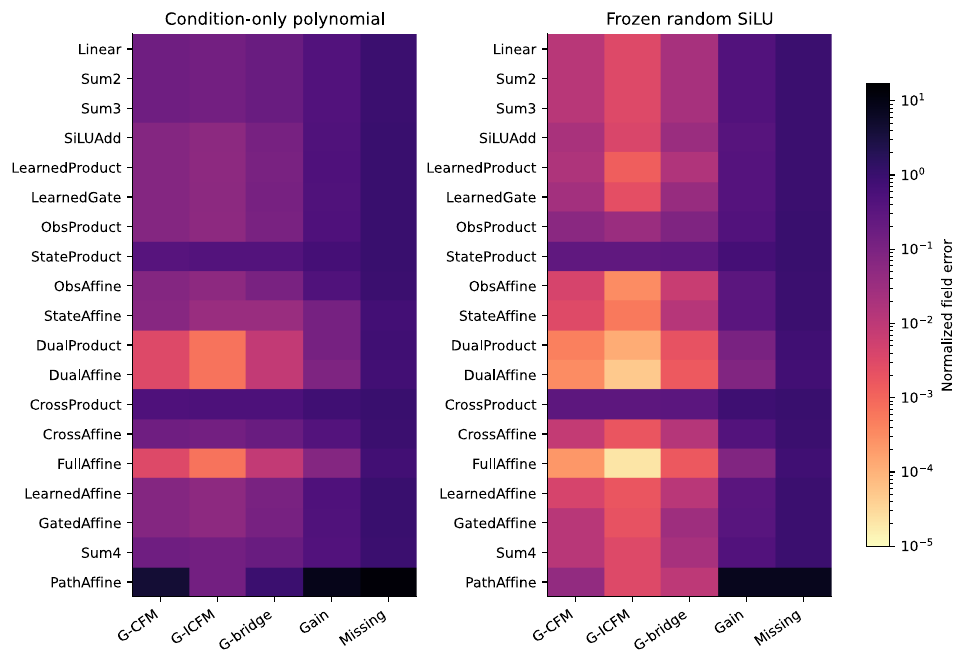}
\caption{Held-out normalized population-field MSE for all 19 formulations with condition-only polynomial heads (left) and fixed random SiLU features (right). Values below $10^{-5}$ are visually floored. These are restricted fits, not end-to-end neural models; nonlinear heads are numerically optimized rather than globally solved.}\label{fig:screenfeatures}
\end{figure}
\phantomsection\label{sec:screening}
The same population field permits four distinct comparisons. Can the branches attain a required velocity? What coefficient norm does that require? How accurately can a fixed feature span predict those coefficients? How does the chosen allocation change an exponential step? These questions separate properties of the 19 output formulas from the behavior of the 16 trained interfaces in Table~\ref{tab:staroutcomes}.

\subsubsection{Pointwise attainability and allocation burden}
Fix one real velocity coordinate and a complete input $w=(y,c,t)$. For the reference-linear interface $v=\phi(w)^\top b$, the minimum squared branch norm required to represent a scalar target $u$ is
\begin{equation}
 E_{\min}(u,\phi)=\frac{u^2}{\norm{\phi}^2},\qquad b^*=\frac{u\phi}{\norm{\phi}^2},\quad \phi\ne0.
 \label{eq:screenenergy}
\end{equation}
At $\phi=0$ the minimum is zero for $u=0$ and infinite otherwise. This follows from Cauchy--Schwarz with equality at the displayed allocation. It characterizes representational burden rather than optimization difficulty. In particular, small nonzero references may require large coefficients without causing an exact invariant.

Let $I_{\mathcal A}(w,B)$ denote the image of the closed Euclidean branch ball $\norm b\le B$ under the scalar output interface. For each continuous formulation this image is a compact interval (the ball is connected); write its endpoints $\ell_{\mathcal A},r_{\mathcal A}$. The distance to the interval gives the exact pointwise optimum and the unrestricted measurable branch-function excess-risk infimum:
\begin{equation}
 \mathcal R_{\mathcal A}(B)=\E\left[\operatorname{dist}\big(v^*(w),I_{\mathcal A}(w,B)\big)^2\right].
 \label{eq:screenrisk}
\end{equation}
The branch bound is imposed separately at every input and output coordinate, not on a network parameter norm or on the joint spatial vector. The scalar optimum is a projection; measurable minimizing selections exist for the continuous-in-branch, measurable-in-input map on the compact ball. For reference-linear forms $I=[-B\norm\phi,B\norm\phi]$, so the integrand is $(|v^*|-B\norm\phi)_+^2$. For PathAffine the interval is centered at $c_Y y+c_X x$ with radius $B|c_S|$. The nonlinear intervals are derived in Appendix~\ref{app:screen}; notably LearnedProduct has radius $B^2/2$, while LearnedAffine has radius $B$ for $B\le1$ and $(B^2+1)/2$ otherwise. These results constrain different branch spaces than the cross-condition cap of Theorem~\ref{thm:riskexact}; neither replaces the other.

\paragraph{Scale and head-count controls.} Branch norms are coordinate-system dependent. A repeated constant reference increases $\norm\phi$ by the square root of the number of heads even if it adds no expressivity. We therefore report a raw joint budget $B$, a redundancy-neutralizing convention $B/\sqrt K$ for $K$ active heads, and the latter with each nonconstant reference separately divided by its fit-split RMS. The adjusted convention intentionally equalizes the attainable intervals of Linear and Sum2--4; it is not a unique fair parameterization or an equal-parameter comparison. Path-derived coefficients are not rescaled. All target velocities and the fixed path offset are divided by the fit-split RMS of the population velocity. The corresponding scalar branch variables are expressed in this normalized velocity interface; multiplication of two learned branches is therefore dimensionless. We do not compare raw coefficient energies across physical units or infer a ranking independent of scaling.

\subsubsection{Controlled numerical screening across all nineteen forms}
We use the eight-dimensional random multiplicative and missing-coordinate GMM corruption generators and exact posterior velocity evaluator, with distortion power $.25$, and additionally sample scalar known-noise Gaussian restoration with $\tau\in\{.1,3\}$, equal regime probabilities and $S\mid x,\tau\sim\mathcal N(x/(1+\tau^2),\tau^2/(1+\tau^2))$. The regime is observed for Gaussian fits. The Gaussian data law is held fixed across CFM, ICFM and paired bridge, with $\sigma=.487$; all five settings use $t\sim\operatorname{Unif}[.05,.95]$ to avoid path singularities. Neural training uses the time distribution in Appendix~\ref{app:trainedrestoration}. For each of seeds 13, 23, 37, 1024 independent fitting draws determine scales and coefficient fits and 2048 separate evaluation draws measure the exact-field quantities. We report means across seeds, over coordinates within a setting. We do not interpret these Monte Carlo estimates as certified population integrals. We evaluate all 19 forms and the 15 nonempty reference subsets for the bounded-risk comparison.

\paragraph{Zero references and coefficient scale.} In the missing-coordinate task, ObsProduct and CrossProduct have nonzero target velocity at an exactly vanishing reference on $18.07\%$ of sampled coordinates. The fraction requiring joint norm above 8 (including infeasible coordinates) is $22.10\%$ and $31.79\%$, respectively. StateProduct requires norm above 8 on $6.09\%$ and DualProduct on $2.80\%$; the sampled absence of exact state zeros does not negate the continuous sign-preservation invariant. Equation~\eqref{eq:screenenergy} quantifies this effect before feature fitting. Figure~\ref{fig:screenbudget} demonstrates a separate confound: raw budgets favor additional additive heads, whereas the head-adjusted convention gives identical risk for Linear and Sum2--4. Under the adjusted RMS convention at $B=1$, DualAffine improves Gaussian-CFM risk from $.2391$ (Linear) to $.0662$, yet has risk $.2402$ versus $.1698$ for Linear on Missing. FullAffine does not uniformly improve DualAffine after adjustment. PathAffine can have large bounded risk when its known offset must be canceled by a restricted residual head (e.g., $52.97$ on Gain under the raw budget). The exact path identity places no such bound on the residual. Full budget sweeps and allocation-burden plots are in Appendix~\ref{app:screen}.

\subsubsection{Restricted fitting and observed output geometry}
To separate output structure from feature learning, we fit two controlled feature classes: condition-only polynomial coefficients in $x,t$ and regime where known, and fixed random 32-unit SiLU features of $(x,y,t,r,\sin\pi t,\cos\pi t)$ with a constant feature. Every form sees the same features and data for each seed. Linear-in-head forms use minimum-norm least squares; nonlinear forms use two 200-step full-batch Adam head fits and select the lower fitting loss, never the evaluation loss. The nonlinear scores include head optimization error, and different head counts imply different numbers of trainable coefficients. We report normalized held-out field MSE rather than claim a comparison at equal parameter count. No feature extractor, restoration network or existing checkpoint is trained or modified by this experiment.

\paragraph{Dependence on the feature span.} With condition-only coefficients on Gaussian-CFM, Linear has MSE $.1500$, StateAffine $.0615$, DualAffine $.0031$, and FullAffine $.0031$. On Gain the corresponding errors are $.4322$, $.1192$, $.0885$, and $.0701$. With frozen SiLU features, DualAffine attains $.0798$ on Gain against $.4128$ for Linear and $.3206$ for LearnedAffine; on Missing its error remains $.7480$, indicating the limitations of these small frozen features rather than a resolved restoration task. Under the same features, the four additive controls agree to numerical precision because their design spaces coincide. The generic learned-interaction controls remain necessary: on Gaussian-CFM LearnedAffine attains $.0041$ compared with $.0041$ for ObsAffine and $.0029$ for StateAffine. Additional cross terms do not uniformly improve generalization: on Gain, FullAffine has $.0805$ versus $.0798$ for DualAffine with the frozen features. PathAffine's frozen fit varies markedly across paths and tasks, including $.0421$ on Gaussian-CFM and $7.1811$ on Gain; the known analytical terms may require cancellation by an accurately fitted conditional estimator. The observed distinctions depend on feature restrictions, not a universal class ordering (Fig.~\ref{fig:screenfeatures}).

\paragraph{Gradient attenuation.} We measure the distribution of $g=\norm{\nabla_b\mathcal A}^2$ at controlled random initial heads and fitted heads, and the spectrum of a 32-row head-only kernel. For Missing, the fractions with $g<.01$ after frozen-feature fitting are $.2306$ (ObsProduct), $.0701$ (StateProduct), $.3421$ (CrossProduct) and $.3441$ (LearnedGate), but zero for the affine forms with an unrestricted additive branch. LearnedGate's attenuation is fit-dependent; the pure learned product's lower fifth percentile changes from $.0023$ at initialization to $.0701$ after fitting. These measurements validate output-level modulation and illustrate its dependence on branch allocation. A sampled head-only kernel is not the full trainable-network NTK, and no inference about faster end-to-end convergence follows (Appendix~\ref{app:screen}).

\paragraph{Solver sensitivity.} For the exact field, a minimum-norm decomposition of StateAffine yields $m=yv/(1+y^2)$, DualAffine yields $m=yv/(1+x^2+y^2)$, and CrossAffine yields $m=x^2yv/(1+x^2y^2)$. For FullAffine, combining its state-linear terms gives $(1+x^2)yv/[(1+x^2)(1+y^2)]=yv/(1+y^2)$, exactly the StateAffine effective multiplier. PathAffine exposes $m=c_Y$. This equality is specific to the unweighted minimum-norm oracle, not to arbitrary learned branches. We integrate the noncentered scalar Gaussian population fields on $[.05,.95]$ with 8192 paired draws per seed and a coefficient cap of 20. Under CFM at four steps, coupled endpoint MSE is $.03039$ for Euler, $.12102$ for both StateAffine and FullAffine minimum-norm exponential steps, $.03807$ for DualAffine, and $.15520$ for CrossAffine. R-Int-Safe attains $.001539$ using analytical derivatives and $\rho=2$. On the paired bridge, PathAffine's fixed state coefficient produces error $13.106$ at four steps versus $.04094$ for Euler. An analytically motivated factorization is therefore not automatically a useful exponential allocation. These numerical comparisons use the same aggregate population field; they do not measure a learned architecture's quality. The full curves appear in Appendix~\ref{app:screen}.

\paragraph{Cross terms.} For a scalar target $u$, define $A=1+x^2+y^2$ and $C=x^2y^2$. The unweighted minimum branch energies of DualAffine and FullAffine are $u^2/A$ and $u^2/(A+C)$. Their relative energy reduction (when $u\ne0$) is $C/(A+C)$, while the raw joint-budget attainable interval of FullAffine contains that of DualAffine. This dominance need not survive head-count adjustment: the squared radii are $B^2A/3$ and $B^2(A+C)/4$, respectively, so FullAffine has the larger interval precisely when $3C>A$ (equal when $3C=A$). CrossAffine is not a nested extension of DualAffine. Moreover, the unweighted minimum-energy effective state multiplier of FullAffine is $yu/(1+y^2)$, equal to StateAffine despite its lower allocation burden; this is a pointwise identity, not a statement about learned allocations. We apply the reference-linear screening to the nine native CFM corruption laws on independent draws (Appendix~\ref{app:crossnine}). Across these channels FullAffine lowers the mean raw minimum energy relative to DualAffine by $5.0$--$15.5\%$, but raises the held-out frozen-feature error on seven of nine task means; at adjusted RMS budget $B=1$, its risk is higher on all nine. The clipping task is a notable exception to the frozen-fit tendency ($.2702$ versus $.4068$ for DualAffine). Pure CrossProduct requires raw joint norm above 8 on $15.4$--$31.8\%$ of sampled coordinates across the nine laws, and inherits the exact erasure obstruction. These results motivate retaining cross-reference interactions as analytical controls, without implying that an end-to-end FullAffine network would be inferior.

\paragraph{Implications for model choice.} Additive controls test whether head count explains the gains. Pure products isolate structural restrictions. LearnedAffine tests whether generic multiplication is sufficient. These comparisons distinguish changes in representational capacity from effects of optimization and sampling.

\subsection{Attainable intervals and numerical checks}\label{app:screen}
\paragraph{Exact scalar attainable intervals.} Write $s(b)=\operatorname{sigmoid}(b)$ and $R_B(b)=\sqrt{B^2-b^2}$ for $|b|\le B$. For SiLUAdd, the two extrema are $\min_b[b s(b)-R_B(b)]$ and $\max_b[b s(b)+R_B(b)]$. For LearnedGate, fixing its gate branch gives a symmetric interval of radius $R_B(b)s(b)$; maximizing over $b$ yields the full radius. For GatedAffine, fixing the gate coordinate $c$ leaves a linear map $(a,b)\mapsto a+s(c)b$ on a disk, giving radius $\max_c R_B(c)\sqrt{1+s(c)^2}$. For LearnedProduct, $2|ab|\le a^2+b^2$ with equality at equal magnitudes, giving radius $B^2/2$. For LearnedAffine, fix $a$ and maximize $bc$ over the remaining disk, giving $\max_{a\in[-B,B]}[a+(B^2-a^2)/2]$. The maximizer is $a=\min(B,1)$ and symmetry gives the negative endpoint. For the reference-linear forms, Cauchy--Schwarz gives the stated interval; the affine path-derived offset simply translates it. Each interval follows from continuity and connectedness of the branch ball. For a nonlinear interface the minimum required norm is the smallest radius whose interval contains the target. Its square is the corresponding minimum energy. We use numerical inversion for those nonlinear interfaces rather than claim a closed form where none was derived.

\paragraph{Numerics.} For nonlinear extrema we bracket the optimum on 4,097 grid nodes and refine by bounded scalar search. Repeating the seven principal budgets with 200,001 nodes changes tested extrema by at most $2.9\times10^{-10}$. Nonlinear norm quantiles use interpolation over zero and 160 log-spaced radii in $[.001,64]$, treating out-of-range cases as infinite. Linear norms are exact. Exceedance fractions remain meaningful even when the average cost diverges near a zero.

\paragraph{Feature fits and kernel probes.} Features are standardized with fitting-split means and standard deviations (floor $.1$). Condition-only features are $[1,x,t,r,t^2,rt,xt]$ (broadcast $x$ and $xt$ over coordinates); $r=0$ for the native GMM tasks. The frozen full-input mapping has 32 SiLU units with Gaussian weights scaled by inverse square root of input dimension and Gaussian bias SD $.2$, plus a constant. Linear fits solve coordinatewise least squares with relative singular-value cutoff $10^{-9}$. Nonlinear heads use Adam with LR $.03$ and two seeded Gaussian initializations (weight SD $.05,.15$), 200 full-batch steps; results are from the lower training-MSE restart. This intentionally inexpensive procedure may underfit nonlinear interfaces; it does not estimate their global optimum. The head kernel is $JJ^\top$, where rows of $J$ are derivatives of the first output coordinate at the first 32 held-out draws with respect to its active head coefficients. Report rank above $\max(10^{-9}\lambda_{\max},10^{-14})$ and positive-spectrum condition ratio in the CSV. Gradient quantiles are per-coordinate, then averaged across three seeds for visualization. No network-level optimization ordering is inferred.

\subsubsection{Cross-reference analysis on nine corruption laws}\label{app:crossnine}
We compare the ten distinct reference-linear forms in Table~\ref{tab:main_interfaces} on all nine synthetic channels of Table~\ref{tab:laws}. Seven of the forms depend on the observation. We use the eight-dimensional prior and calibrated distortion power $.25$ from Appendix~\ref{app:channels} and evaluate the population velocity with $\sigma=.487$ and independent $t\sim\operatorname{Unif}[.05,.95]$. For seeds 13, 23 and 37, the fitting and evaluation draws use offsets 41000 and 42000, respectively, with 1024 fitting examples and 2048 held-out examples per task and seed. Velocity RMS, reference RMS and feature scaling are determined only on the fitting split. We use all three branch-budget conventions with seven budgets from $.125$ to $8$. Each coefficient fit uses either condition-only polynomials or a fixed bank of 32 SiLU features. We solve coordinatewise by minimum-norm least squares with relative cutoff $10^{-9}$. The FullAffine and StateAffine minimum-energy effective multipliers agree to within $8.9\times10^{-16}$ on the normalized held-out velocities. For each seed we compute the raw energy saving as one minus the ratio of mean FullAffine energy to mean DualAffine energy.

\begin{figure}[!htbp]
\centering\includegraphics[width=\linewidth]{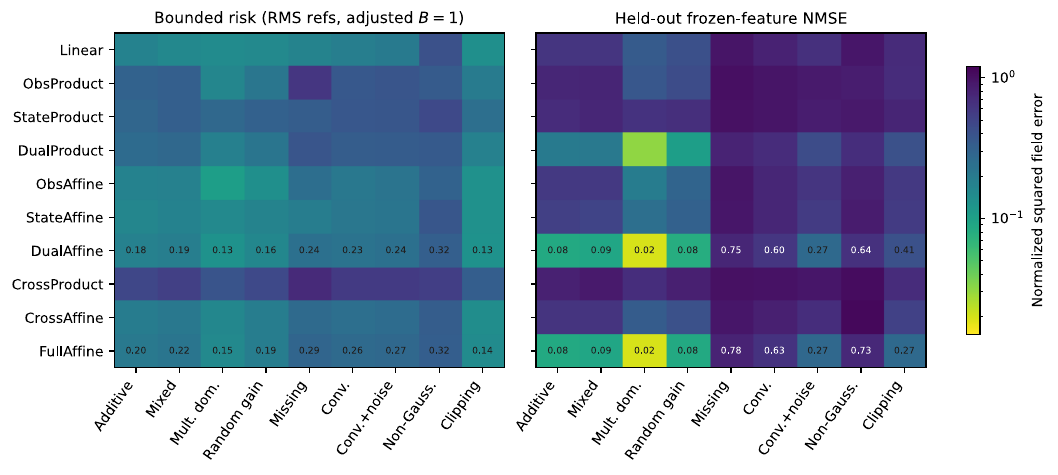}
\caption{Reference-linear screening across nine synthetic corruption laws. Left: pointwise risk under RMS reference scaling and head-adjusted budget $B=1$. Right: held-out field NMSE with frozen random SiLU features. Each cell is the mean across three seeds; selected DualAffine and FullAffine cells are annotated. Different constraints define different problems, and the results do not establish a neural architecture ranking.}\label{fig:crossnine}
\end{figure}
\begin{table}[!htbp]
\centering\scriptsize
\caption{Cross-reference diagnostics across nine corruption laws. Entries are mean $\pm$ sample SD across three seeds. Field errors are held-out normalized MSE with frozen features. Saving is the percent reduction in mean minimum raw branch energy for FullAffine versus DualAffine; burden is the percent of CrossProduct coordinates requiring raw norm above 8 (including infeasible coordinates).}\label{tab:crossnine}
\begin{adjustbox}{max width=\linewidth}
\begin{tabular}{lrrrrrr}\toprule
&\multicolumn{4}{c}{Frozen-feature NMSE}&\multicolumn{2}{c}{Raw allocation (\%)}\\
\cmidrule(lr){2-5}\cmidrule(lr){6-7}
Task & CrossProd. & CrossAff. & DualAff. & FullAff. & Saving & Burden\\\midrule
Additive & $0.804\pm0.021$ & $0.619\pm0.014$ & $0.084\pm0.029$ & $0.084\pm0.030$ & $12.7\pm0.5$ & $18.1\pm0.5$\\
Mixed & $0.875\pm0.016$ & $0.618\pm0.022$ & $0.089\pm0.029$ & $0.089\pm0.029$ & $8.4\pm0.3$ & $23.9\pm0.7$\\
Mult. dom. & $0.677\pm0.029$ & $0.337\pm0.024$ & $0.020\pm0.006$ & $0.019\pm0.006$ & $11.2\pm0.3$ & $22.9\pm0.3$\\
Random gain & $0.820\pm0.026$ & $0.408\pm0.017$ & $0.079\pm0.008$ & $0.083\pm0.012$ & $9.9\pm0.2$ & $23.5\pm0.9$\\
Missing & $0.981\pm0.026$ & $0.926\pm0.024$ & $0.748\pm0.019$ & $0.782\pm0.030$ & $5.0\pm0.1$ & $31.8\pm0.5$\\
Conv. & $0.972\pm0.027$ & $0.819\pm0.003$ & $0.597\pm0.008$ & $0.626\pm0.006$ & $9.9\pm0.3$ & $19.0\pm0.3$\\
Conv.+noise & $0.921\pm0.021$ & $0.673\pm0.007$ & $0.267\pm0.020$ & $0.274\pm0.023$ & $9.9\pm0.4$ & $19.1\pm0.4$\\
Non-Gauss. & $1.040\pm0.014$ & $1.095\pm0.134$ & $0.639\pm0.048$ & $0.726\pm0.018$ & $15.5\pm0.3$ & $15.4\pm0.3$\\
Clipping & $0.692\pm0.004$ & $0.517\pm0.016$ & $0.407\pm0.011$ & $0.270\pm0.007$ & $12.3\pm0.1$ & $17.6\pm0.2$\\
\bottomrule\end{tabular}\end{adjustbox}
\end{table}
Figure~\ref{fig:crossnine} compares the reference-linear forms. Table~\ref{tab:crossnine} isolates the effect of the cross term. CrossProduct forces zero whenever either reference vanishes. On this separate nine-channel sample, $17.89\%$ of erasure coordinates have a nonzero target and a vanishing product. For the other eight laws small nonzero references account for the high coefficient norms. Adding a free intercept in CrossAffine lowers mean held-out error relative to CrossProduct on eight channels, with impulsive noise the exception. Retaining the individual $x$ and $y$ terms in FullAffine further lowers the mean held-out error relative to CrossAffine on every channel. Relative to DualAffine, adding $xy$ lowers fitting error on every channel, while the held-out advantage depends on the channel. This last comparison distinguishes an enlarged approximation space from the error of fitting its coefficients.
\FloatBarrier
\section{Exact-field experiments and transport certification}\label{app:exactfield}
\subsection{Controlled exact-field experiments: conditional contrast}\label{sec:validation}
\paragraph{Unified view: optimality at different levels.} The contrast projection selects an optimal restricted population field under an overlap-weighted regression metric, not necessarily an optimal endpoint law. Allocation supervision modifies the local branch curvature and parameter pullback while preserving an unrestricted population minimizer, not necessarily a finite-network optimum or a faster training trajectory. The integration-aware allocation minimizes a leading local defect, not necessarily the complete finite-budget trajectory error. These are distinct optimization problems linked by the aggregate velocity: changing its representable class can change population risk, changing its parameterization can change the learning geometry, and reallocating the same field can change a decomposition-aware discrete map without changing its continuous flow. The following experiments test the first and third distinctions using exact fields; the second remains an analytical prediction. The contribution is this joint diagnostic framework and its quantified limitations, not novelty of the chain rule, metric projection or exponential integration in isolation.

We use the exact known-noise-regime data law in Eq.~\eqref{eq:posterior}, not a neural-network-trained target. We compare three reverse fields: the unrestricted Gaussian population field (Exact), the density-weighted optimum in Eq.~\eqref{eq:optimalfields} (Projected), and a symmetric clipped comparator (Symmetric). Writing $F_j=-u_j$ at reverse time, $d_F=F_1-F_0$ and $e_F=d_F-\operatorname{proj}_{\norm z\le B}d_F$, Symmetric uses $F_0+e_F/2,F_1-e_F/2$. Both capped fields have contrast at most $B$. Symmetric is not the population-risk optimum, but its state expansion is bounded by the larger Gaussian reverse gain $k_1(t)=-\dot q_{t,1}/q_{t,1}$. For Projected at $o=0$, differentiating the density weights yields the additional state-expansion term in Appendix~\ref{app:sim}. We use separate certified budgets; transferring Symmetric's certificate to Projected would be invalid.

\paragraph{Protocol.} We evaluate CFM and ICFM at $\sigma=.487$ with shared stochastic initialization. The balanced $o=0$ slice isolates dispersion (all means are zero). We evaluate strong noise contrast $(\tau_0,\tau_1)=(.1,3)$, moderate contrast $(.5,1)$, and a homoscedastic null $(.5,.5)$ in dimensions $1,8,32,128$, with $B=b\sqrt d$. Appendix~\ref{app:sim} checks two capped fields over 72 settings. Tables~\ref{tab:full_cfm_01_30} and~\ref{tab:full_icfm_01_30} list the 40 strong-contrast cases. Radial symmetry reduces the ODE to a scalar radius flow, and monotonicity of the radius map makes the squared radial quantile discrepancy the actual multivariate $W_2^2$, not a sliced or Gaussian-fit metric. We integrate with DOP853 and deterministic Gaussian/chi quantile quadrature. All errors in the centered experiment are divided by $d$. No training seeds or empirical standard deviations are applicable. ICFM is assessed against its smoothed stochastic endpoint, not the clean distribution. We separately evaluate the scalar population average over observations with actual posterior regime weights.

\begin{table}[!htbp]
\centering\small
\caption{Strong heteroscedasticity $(\tau_0,\tau_1)=(.1,3)$ at matched $o=0$, equal regime weights. P: density-weighted Projected; S: Symmetric. Risk is the population excess CFM objective; the endpoint columns are average conditional squared Wasserstein error and separately certified lower floors. All errors are per coordinate. Exact has zero field risk and endpoint error to numerical tolerance. Entries $<10^{-12}$ denote numerical values below the display threshold, not certified upper bounds or mathematical zeros.}\label{tab:centered_exact}
\begin{adjustbox}{max width=\linewidth}
\begin{tabular}{@{}lrrrrrrrr@{}}\toprule
Path & $d$ & $b$ & Risk P & Risk S & $W_2^2$ P & $W_2^2$ S & Floor P & Floor S\\
\midrule
CFM & 1 & 0.1 & 0.06253 & 0.3474 & 0.1769 & 0.2008 & 0.001059 & 0.1295\\
CFM & 1 & 0.25 & 0.04385 & 0.3016 & 0.1113 & 0.1683 & $2.78\cdot10^{-10}$ & 0.07543\\
CFM & 1 & 0.5 & 0.0232 & 0.2403 & 0.04864 & 0.1277 & $<10^{-12}$ & 0.02703\\
CFM & 8 & 0.25 & 0.01512 & 0.2829 & 0.08377 & 0.1548 & $<10^{-12}$ & 0.05039\\
CFM & 128 & 0.25 & 0.001095 & 0.2795 & 0.05281 & 0.1524 & $<10^{-12}$ & 0.04522\\
ICFM & 1 & 0.1 & 0.03085 & 0.04894 & 0.06063 & 0.05963 & 0.03682 & 0.05067\\
ICFM & 1 & 0.25 & 0.01715 & 0.03129 & 0.0314 & 0.03549 & 0.008841 & 0.02296\\
ICFM & 1 & 0.5 & 0.005588 & 0.01439 & 0.009199 & 0.01458 & $3.91\cdot10^{-4}$ & 0.004745\\
ICFM & 8 & 0.25 & 0.007559 & 0.02338 & 0.01658 & 0.02481 & $<10^{-12}$ & 0.01053\\
ICFM & 128 & 0.25 & $6.10\cdot10^{-4}$ & 0.02178 & 0.005959 & 0.02259 & $<10^{-12}$ & 0.007467\\
\bottomrule
\end{tabular}
\end{adjustbox}
\end{table}
\begin{table}[!htbp]
\centering\small
\caption{Scalar population average over the actual observation and regime law, $B=.25$. Unlike the balanced centered slice, both conditional means and variances can differ. The Symmetric endpoint floor uses actual posterior regime weights. We do not report a global state certificate for Projected on this noncentered experiment. Exact recovers the prescribed marginal up to numerical error.}\label{tab:full_data}
\begin{adjustbox}{max width=\linewidth}
\begin{tabular}{@{}lrrrrrr@{}}\toprule
Path & $(\tau_0,\tau_1)$ & Risk P & Risk S & $W_2^2$ P & $W_2^2$ S & Floor S\\
\midrule
CFM & $(0.1,3)$ & 0.09393 & 3.938 & 0.291 & 2.62 & 0.1973\\
CFM & $(0.5,1)$ & 0.00957 & 0.01527 & 0.01473 & 0.02029 & 0.01045\\
CFM & $(0.5,0.5)$ & 0 & 0 & 0 & 0 & 0\\
ICFM & $(0.1,3)$ & 0.06974 & 0.907 & 0.1869 & 1.429 & 0.1523\\
ICFM & $(0.5,1)$ & 0.005423 & 0.00822 & 0.009639 & 0.01323 & 0.008514\\
ICFM & $(0.5,0.5)$ & 0 & 0 & 0 & 0 & 0\\
\bottomrule
\end{tabular}
\end{adjustbox}
\end{table}
\begin{table}[!htbp]
\centering\small
\caption{Endpoint $W_2^2$ at matched observation $o=0$, $d=1$, $(\tau_0,\tau_1)=(.1,3)$, $B=.25$. Euler NFE are shown separately; Ref. is the converged DOP853 integration of each field. Exact has zero continuous field error but not zero few-step error.}\label{tab:euler_exact}
\begin{adjustbox}{max width=\linewidth}
\begin{tabular}{@{}lrrrrrrr@{}}\toprule
Path / field & 1 & 2 & 4 & 8 & 16 & 32 & Ref.\\
\midrule
CFM Exact & 0.4549 & 0.1618 & 0.04622 & 0.0132 & 0.003571 & $9.32\cdot10^{-4}$ & 0\\
CFM Projected & 0.4549 & 0.2323 & 0.1406 & 0.1127 & 0.1076 & 0.1082 & 0.1113\\
CFM Symmetric & 0.4549 & 0.2454 & 0.2119 & 0.1918 & 0.18 & 0.174 & 0.1683\\
ICFM Exact & 0.1679 & 0.05859 & 0.01637 & 0.00438 & 0.001139 & $2.91\cdot10^{-4}$ & 0\\
ICFM Projected & 0.1679 & 0.082 & 0.04797 & 0.03629 & 0.03283 & 0.03187 & 0.0314\\
ICFM Symmetric & 0.1679 & 0.08693 & 0.05558 & 0.04372 & 0.03914 & 0.03723 & 0.03549\\
\bottomrule
\end{tabular}
\end{adjustbox}
\end{table}


\paragraph{Interpretation.} In Table~\ref{tab:centered_exact}, the strong scalar CFM setting at $B=.25$ yields projected excess risk $.04385$ and endpoint error $.1113$; Symmetric yields $.1683$ endpoint error against a certified floor of $.07543$. The exact population field attains the path endpoint to numerical precision. Projected attains the constrained regression optimum but does not generally minimize endpoint error. Symmetric has a nonzero, often informative endpoint floor under its additional state envelope. In contrast, the conservative Projected state certificate grows sharply with dimension, making its endpoint floor negligible even when the measured endpoint error is not. This is a concrete demonstration of the distinction between a sharp regression restriction and a loose propagated endpoint certificate. Increasing the cap or reducing heteroscedasticity can greatly reduce both errors; the homoscedastic control has zero excess risk and endpoint error to solver tolerance. Table~\ref{tab:full_data} shows that the obstruction also appears under the actual scalar observation law; the noncentered errors include location differences and must not be interpreted as pure dispersion errors. These are controlled field-level tests, not evidence that a learned unconstrained Direct architecture is deficient.

\paragraph{Contrast mismatch versus common-field error.} Projected and Symmetric have identical clipped contrast $d_f=\operatorname{proj}_{\norm z\le B}\delta$ at every state, but different weighted barycenters. Equation~\eqref{eq:diagnostic} explains their risk difference exactly. In strong centered CFM at $d=1$ and $B=.25$, both have contrast risk $.04385$; Projected has zero common-field error whereas Symmetric has $.25774$ common-field error. The corresponding contrast-energy-only lower bound is $.03624$, without any global state certificate. At $d=128$, the two share contrast risk $.001095$ per coordinate and Symmetric's common-field risk is $.27845$. These diagnostics separate a shrinking overlap-weighted contrast signal from the common field cost of enforcing a symmetric allocation. They do not predict the relative endpoint ranking. Appendix~\ref{app:bracket} reports the numerical diagnostic and its consistency checks.

\paragraph{Reference-trajectory comparison without a global envelope.} For the centered Gaussian experiment, let $q_j(t)$ be the conditional path scale, $k_j(t)=-\dot q_j/q_j$, $k_1\ge k_0$, and $z\sim\chi_d$. The capped radial fields have reverse gains between $k_0 r$ and $k_1 r$, so their radii lie between $q_0(t)z$ and $q_1(t)z$. For Projected write $w_1(r,t)=p_1(r,t)/(p_0(r,t)+p_1(r,t))$ using the Gaussian state densities at equal regime weights. Put $e_-(t,z)=[(k_1-k_0)q_0(t)z-B]_+$. Variation of constants gives a lower bound on each terminal radial error magnitude:
\begin{align}
\ell_j(z)&=\int_0^1\frac{q_j(0)}{q_j(t)}\omega_j(t,z)e_-\,\dd t,\label{eq:bracket}\\
\omega_0&=w_1(q_0(t)z,t),\\
\omega_1&=1-w_1(q_1(t)z,t).
\end{align}
Thus the average endpoint error per coordinate is at least $\E(\ell_0^2+\ell_1^2)/(2d)$. For Symmetric replace both weights by $1/2$. Appendix~\ref{app:bracket} proves this comparator-specific result. It uses the known Gaussian gains and ordered radial dynamics, not a global Lipschitz estimate, and does not certify an arbitrary learned model.

\begin{table}[!htbp]
\centering\small
\caption{Projected field, strong centered noise regimes $(.1,3)$, $B=.25\sqrt d$. Comparison of the global propagated floor and the radial bracket floor with the integrated endpoint squared Wasserstein error, all per coordinate. The last column is bracket divided by observed error, not a guarantee of tightness. Values below $10^{-12}$ are numerical display thresholds.}\label{tab:bracket}
\begin{adjustbox}{max width=\linewidth}
\begin{tabular}{@{}lrrrrr@{}}\toprule
Path & $d$ & Global floor & Radial floor & Endpoint error & Bracket / error (\%)\\\midrule
CFM & 1 & $2.78\times10^{-10}$ & 0.0087954 & 0.11133 & 7.90\\
CFM & 8 & $<10^{-12}$ & 0.0025266 & 0.083769 & 3.02\\
CFM & 128 & $<10^{-12}$ & 0.00020146 & 0.052807 & 0.38\\
ICFM & 1 & 0.008841 & 0.012906 & 0.031397 & 41.11\\
ICFM & 8 & $<10^{-12}$ & 0.0044925 & 0.016582 & 27.09\\
ICFM & 128 & $<10^{-12}$ & 0.00018828 & 0.0059587 & 3.16\\
\bottomrule\end{tabular}
\end{adjustbox}
\end{table}


Table~\ref{tab:bracket} makes the weakness of the global certificate explicit. In strong CFM at $d=128$, the conservative projected budget is about $3.18\times10^{71}$, giving $\eta\approx3.31\times10^{70}$. The radial comparison raises the numerically negligible floor to $.0002015$, but this is only $0.38\%$ of the measured $.05281$ endpoint error. It does not resolve quantitative high-dimensional tightness. At $d=1$ the radial ICFM bound accounts for about $41\%$ of the projected error. Across 144 capped-field comparisons the radial bound is consistent with the integrated errors within numerical tolerance. Reporting both successful and weak certificates is essential; the exact population risk remains available independently of either endpoint bound. The bridge is excluded from this contrast experiment: its endpoint source is singular, and on the interior interval used below its two regimes have different initial scales. The shared-initial-law displacement argument and radial comparison used here would require a new initial-discrepancy term and a separate validation. The bridge solver experiment does not supply that certificate.

\paragraph{Finite inference budgets.} Table~\ref{tab:euler_exact} separates numerical error from field restriction at a representative strong contrast. One-step Euler under CFM collapses variance for all three fields, since the exact fields agree at $t=1$. Even the unrestricted field has nonzero error at few steps. Therefore an endpoint difference at small NFE alone cannot validate the representational mechanism. Full Euler results, deterministic quadrature convergence, weaker-contrast results and the actual-observation law appear in Appendix~\ref{app:sim}.

\subsection{Controlled exact-field experiments: decomposition and integration}\label{sec:solverexp}
The exact-field results above distinguish field error from numerical transport error. To isolate decomposition-dependent numerical effects, we hold the population field fixed and vary only the allocation and integration rule. For the balanced centered strong Gaussian regimes in Eq.~\eqref{eq:posterior}, $x=0$, $\tau\in\{.1,3\}$ and $\sigma=.487$, the exact scalar field is $v=A_ty$, where $A_t=\dot q_t/q_t$, and its material derivative is $D_v=(\ddot q_t/q_t)y$. We initialize both regimes with $y=q_{t_{\rm start}}z$, $z\sim\mathcal N(0,1)$, and compare with the coupled exact endpoint $q_{t_{\rm end}}z$. CFM and ICFM integrate from 1 to 0; the paired bridge uses the nonsingular interval $[.05,.95]$ with the correct interior marginal. These choices make the target an exact path-specific endpoint, not a common deterministic restoration target.

We evaluate ordinary Euler, Heun and classical RK4 with respectively one, two and four velocity evaluations per step, and the frozen-coefficient exponential step in Eq.~\eqref{eq:expstep} with three allocations. R-local uses $m=yv/(y^2+.01q_t^2)$, R-Dyn uses $m=A_t$, and R-Int uses $m=vD_v/[v^2+.01q_t^2(A_t^2+10^{-4})]$. The small positive ridge floor is a fixed scale-dependent regularizer, not a tuned optimum. All exponential multipliers are clipped to $[-20,20]$ before the step; their additive allocations are then recomputed as $a=v-ym$, preserving the exact aggregate. We use uniform steps and equal velocity evaluation budgets, but the R-Int and R-Dyn allocations use known analytical derivatives. Consequently equal NFE is not equal computational cost in a learned model. A learned implementation would require a calibrated frozen field teacher, automatic differentiation (including time derivatives and Jacobian--vector products), or finite differences with their extra evaluations; derivative-estimation errors, training cost, inference FLOPs, memory and wall time must be reported separately. No derivative-free implementation or learned oracle is inferred.

The reported error is $\E[(\hat y-q_{t_{\rm end}}z)^2]$, averaged equally across regimes. It is a coupled mean squared endpoint discrepancy, not necessarily $W_2^2$ for the nonlinear exponential maps. Deterministic standard-normal Gauss--Hermite quadrature uses 1,024 nodes; a 512-node repetition gives a maximum absolute difference below $6.0\times10^{-4}$ over the sweep. The maximum difference between Euler applied to the aggregate field and to the recomposed branches at trajectory probes is $7.11\times10^{-15}$, consistent with roundoff. Table~\ref{tab:oracle_solver} contains all tested budgets and methods, including failures of coarse-step accuracy. The reproducibility script and CSV retain unrounded results, quadrature discrepancies and clipping counts.
\begin{table}[!htbp]
\centering\small
\caption{Fixed exact Gaussian field, mean coupled squared endpoint discrepancy over two noise regimes. Exp columns use the frozen-coefficient exponential update with different allocations. CFM and ICFM use the entire interval; bridge uses a matched interior interval. Values are not measurements of trained neural networks.}\label{tab:oracle_solver}
\begin{adjustbox}{max width=\linewidth}
\begin{tabular}{@{}llrrrrrr@{}}\toprule
Path & NFE & Euler & Heun & RK4 & R-local-exp & R-Dyn-exp & R-Int-exp\\\midrule
CFM & 4 & $0.0462$ & $0.0235$ & $7.19\times10^{-6}$ & $0.0251$ & $0.0249$ & $0.691$\\
CFM & 8 & $0.0132$ & $8.71\times10^{-4}$ & $7.18\times10^{-5}$ & $0.00675$ & $0.00669$ & $0.0012$\\
CFM & 16 & $0.00357$ & $4.16\times10^{-5}$ & $1.64\times10^{-6}$ & $0.00174$ & $0.00173$ & $2.34\times10^{-5}$\\
CFM & 32 & $9.32\times10^{-4}$ & $2.27\times10^{-6}$ & $7.44\times10^{-10}$ & $4.42\times10^{-4}$ & $4.38\times10^{-4}$ & $1.04\times10^{-5}$\\
\midrule
ICFM & 4 & $0.0164$ & $0.00915$ & $4.23\times10^{-4}$ & $0.00755$ & $0.00746$ & $0.0024$\\
ICFM & 8 & $0.00438$ & $5.66\times10^{-4}$ & $7.04\times10^{-7}$ & $0.00165$ & $0.00163$ & $5.65\times10^{-5}$\\
ICFM & 16 & $0.00114$ & $3.25\times10^{-5}$ & $4.85\times10^{-9}$ & $3.84\times10^{-4}$ & $3.78\times10^{-4}$ & $8.77\times10^{-7}$\\
ICFM & 32 & $2.91\times10^{-4}$ & $1.92\times10^{-6}$ & $1.77\times10^{-11}$ & $9.21\times10^{-5}$ & $9.08\times10^{-5}$ & $6.29\times10^{-7}$\\
\midrule
Bridge & 4 & $0.0409$ & $0.04$ & $0.0152$ & $7.81$ & $8.06$ & $0.02$\\
Bridge & 8 & $0.0117$ & $0.0075$ & $0.00287$ & $0.523$ & $0.533$ & $0.00276$\\
Bridge & 16 & $0.00314$ & $0.00146$ & $2.93\times10^{-4}$ & $0.069$ & $0.07$ & $2.4\times10^{-4}$\\
Bridge & 32 & $7.94\times10^{-4}$ & $1.88\times10^{-4}$ & $1.3\times10^{-5}$ & $0.0125$ & $0.0126$ & $1.59\times10^{-5}$\\
\bottomrule\end{tabular}
\end{adjustbox}
\end{table}
\paragraph{Interpretation.} The fixed-field comparison confirms that the allocation changes an exponential step, although it cannot change an ordinary Euler step. R-local and R-Dyn improve over Euler at all tested CFM and ICFM budgets in this setting, but both substantially worsen the bridge error at coarse budgets. R-Int improves over Euler at 8, 16 and 32 evaluations for CFM and throughout the tested ICFM and bridge budgets. It nevertheless gives error approximately $.691$ at four CFM evaluations, versus $.0462$ for Euler. Minimizing the leading defect is therefore not sufficient to guarantee a good coarse-step map. At 32 evaluations RK4 attains smaller errors than R-Int on all three paths; Heun also improves over R-Int for CFM at that budget. These comparisons establish neither a universal ordering of allocations nor a compute advantage of derivative-aware integration. The path, coefficient regularization, turning points and finite step size are consequential even with zero aggregate field error. This complements the contrast-risk findings: neither an optimal constrained field nor an optimal local decomposition suffices to ensure globally optimal finite-budget transport.

\subsubsection{Diagnosing coarse-step amplification}\label{sec:diagnose}
For the high-variance CFM regime ($\tau=3$, $s^2=.9$), the dispersion turning point is $t_*=s^2/(s^2+\sigma^2)\approx .7914$. The four-step grid evaluates at $t=.75$, immediately on the reverse expansion side of the minimum. Here $A_t=-.248465$ and $\ddot q_t/q_t=5.93417$, so the unregularized ratio $D_v/v=\ddot q_t/\dot q_t=-23.8833$. The regularizer is $.01q_t^2(A_t^2+10^{-4})$, not simply $.01q_t^2$; it limits but does not eliminate large coefficients near this turning point. The median clipped allocation is $-20$, and the weighted fraction of quadrature mass clipped is $.8443$. With $h=.25$, the exponent is $-hm=5$ and $\varphi_1(5)\approx29.48$. The resulting median one-step state gain $1-hA_t\varphi_1(-hm)=2.83135$ substantially exceeds the exact gain $q_{.5}/q_{.75}=1.22433$. The error is generated locally, not merely accumulated across many small inaccurate steps: the coupled discrepancy in this regime rises from $.000752$ immediately before the step to $.386568$ after it; applying the same allocation rule at exact reference states gives a one-step MSE of $.489021$. Subsequent expansion propagates that error to an endpoint MSE of $1.38133$, which dominates the two-regime average $.691079$.

\begin{table}[!htbp]
\centering\small
\caption{Mechanistic trace of the high-variance CFM regime. Medians and clipping fractions use Gaussian quadrature weights, not counts of quadrature nodes. $g$ is the numerical state gain and $g^*$ the exact gain. The four-NFE trajectory overexpands at $t=.75$.}\label{tab:failuretrace}
\begin{adjustbox}{max width=\linewidth}
\begin{tabular}{@{}rrrrrrr@{}}\toprule
NFE & $t$ & $m$ median & Clipped (\%) & $g$ median & $g^*$ & MSE after step\\\midrule
4 & 1.00 & 3.704 & 0 & .8370 & .8942 & .000752\\
4 & .75 & -20.000 & 84.43 & 2.8314 & 1.2243 & .386568\\
4 & .50 & -2.254 & 0 & 1.3914 & 1.3538 & .784268\\
4 & .25 & -.662 & 0 & 1.3213 & 1.3142 & 1.381326\\\midrule
8 & .75 & -20.000 & 84.43 & 1.1389 & 1.0751 & .000225\\
\bottomrule\end{tabular}\end{adjustbox}
\end{table}
At eight NFE the same evaluation time and median clipped coefficient give $-hm=2.5$ and a much smaller amplification. Table~\ref{tab:failuretrace} diagnoses the interaction of near-zero velocity, curvature and finite step size rather than an inaccurate aggregate field. A controlled intervention changing the cap at $t=.75$ only from 20 to 10 reduces the high-regime endpoint discrepancy from $1.381326$ to $.0001153$; changing it to 40 increases the error to $7.44050$. Increasing the ridge multiplier from $.01$ to $1$ at cap 20 reduces the two-regime four-NFE error from $.691079$ to $.188368$, still above Euler's $.046216$. Thus neither the absolute cap nor a stronger ridge alone provides a reliable coarse-step correction. These are sensitivity interventions on the two reference regimes, not independent hyperparameter selection.

The bridge failure of R-Dyn has a complementary explanation. At $t=.95$, $h=.225$, the exact gains for the low and high regimes are $2.063$ and $2.921$, but the frozen spatial-Jacobian exponential gains are $e^{-hA_t}=8.472$ and $12.502$, respectively. Freezing a rapidly varying near-endpoint slope exaggerates reverse expansion; R-local approaches this same slope for typical nonzero states. These errors arise without field approximation or a singular endpoint evaluation.

\subsubsection{Safeguarded and finite-step allocation experiments}\label{sec:safexp}
We test Eq.~\eqref{eq:safealloc} using $M=20$ and $\rho\in\{1,2,2.5\}$, with exactly the same local ridge and trajectories' source laws. The finite-step comparator uses Eq.~\eqref{eq:finitealloc} with $\lambda_h=0$, $M=20$, $\rho=2$ and the analytical interval displacement $\Delta_h^*=(q_{t-h}/q_t-1)y$ at the current (possibly off-reference) state. It uses a scalar bracketed inversion of $\varphi_1$ when the target ratio is interior and clips to the attainable interval otherwise. For the sensitivity analysis we use $\tau\in\{.2,.5,1,2,5\}$ and the same integration intervals and grids. The choice $\rho=2$ is informed by the two reference regimes and is exploratory.

\begin{table}[!htbp]
\centering\small
\caption{Coupled endpoint MSE of the R-Int rule (Int), safeguarded R-Int (Safe, $\rho=2$), and privileged finite-step oracle (FS, $\rho=2$). The reference and sensitivity groups are averaged separately. FS receives exact interval displacement information; it is not a cost-matched solver baseline.}\label{tab:safesweep}
\begin{adjustbox}{max width=\linewidth}
\begin{tabular}{@{}llrrrrrr@{}}\toprule
& & \multicolumn{3}{c}{Two reference regimes} & \multicolumn{3}{c}{Five sensitivity regimes}\\
\cmidrule(lr){3-5}\cmidrule(lr){6-8}
Path & NFE & Int & Safe & FS & Int & Safe & FS\\\midrule
CFM & 4 & $6.911\times10^{-1}$ & $1.681\times10^{-3}$ & $2.527\times10^{-4}$ & $3.218\times10^{-1}$ & $2.506\times10^{-3}$ & $2.198\times10^{-3}$\\
CFM & 8 & $1.203\times10^{-3}$ & $1.495\times10^{-4}$ & $6.218\times10^{-5}$ & $7.992\times10^{-4}$ & $2.304\times10^{-4}$ & $1.048\times10^{-4}$\\
CFM & 16 & $2.340\times10^{-5}$ & $2.340\times10^{-5}$ & $3.712\times10^{-5}$ & $1.590\times10^{-5}$ & $1.590\times10^{-5}$ & $4.038\times10^{-5}$\\
CFM & 32 & $1.044\times10^{-5}$ & $1.044\times10^{-5}$ & $1.079\times10^{-5}$ & $7.638\times10^{-6}$ & $7.638\times10^{-6}$ & $9.874\times10^{-6}$\\
ICFM & 4 & $2.400\times10^{-3}$ & $2.400\times10^{-3}$ & $5.794\times10^{-3}$ & $2.004\times10^{-3}$ & $2.004\times10^{-3}$ & $5.048\times10^{-3}$\\
ICFM & 8 & $5.652\times10^{-5}$ & $5.652\times10^{-5}$ & $4.583\times10^{-4}$ & $4.621\times10^{-5}$ & $4.621\times10^{-5}$ & $3.945\times10^{-4}$\\
ICFM & 16 & $8.765\times10^{-7}$ & $8.765\times10^{-7}$ & $3.055\times10^{-5}$ & $7.849\times10^{-7}$ & $7.849\times10^{-7}$ & $2.622\times10^{-5}$\\
ICFM & 32 & $6.289\times10^{-7}$ & $6.289\times10^{-7}$ & $2.850\times10^{-6}$ & $5.401\times10^{-7}$ & $5.401\times10^{-7}$ & $2.446\times10^{-6}$\\
Bridge & 4 & $2.001\times10^{-2}$ & $1.993\times10^{-2}$ & $8.781\times10^{-5}$ & $2.177\times10^{-2}$ & $2.107\times10^{-2}$ & $1.313\times10^{-5}$\\
Bridge & 8 & $2.764\times10^{-3}$ & $2.764\times10^{-3}$ & $3.470\times10^{-6}$ & $3.040\times10^{-3}$ & $3.037\times10^{-3}$ & $5.618\times10^{-7}$\\
Bridge & 16 & $2.404\times10^{-4}$ & $2.404\times10^{-4}$ & $1.636\times10^{-7}$ & $2.673\times10^{-4}$ & $2.673\times10^{-4}$ & $1.678\times10^{-7}$\\
Bridge & 32 & $1.594\times10^{-5}$ & $1.594\times10^{-5}$ & $7.135\times10^{-8}$ & $1.779\times10^{-5}$ & $1.779\times10^{-5}$ & $3.437\times10^{-8}$\\
\bottomrule\end{tabular}\end{adjustbox}
\end{table}
For the reference CFM four-NFE case, the safe rule at $\rho=2$ reduces error from $.691079$ to $.001681$ (about 411-fold), versus Euler's $.046216$. At eight NFE it reduces $.00120344$ to $.00014946$; at 16 and 32 NFE the rule is effectively inactive. The $\rho=1$ and $2.5$ four-NFE errors are $.007503$ and $.0004734$; neither threshold is uniformly best across the budgets. At $\rho=2$, ICFM is unchanged and bridge errors improve slightly in the two reference regimes. In the sensitivity analysis, the four-NFE CFM mean improves from $.321806$ to $.002506$, and the eight-NFE mean from $.00079916$ to $.00023035$. This supports the near-turning-point amplification explanation beyond the two reference regimes, without establishing a universally optimal threshold. Full per-regime values and the 512/1024-node quadrature check are retained in the numerical evaluation records (maximum absolute difference across individual-regime evaluations below $.0012$; smaller errors must be interpreted with their corresponding numerical tolerances).

The privileged FS oracle yields small discrepancies for the bridge, and improves the reference CFM four- and eight-NFE cases relative to the safeguarded local allocation. It is worse than R-Int at 16 and 32 CFM evaluations and throughout ICFM. In ICFM, $A_1=0$ but $q_{1-h}>q_1$ for $s>0$; the first step is frozen, independently of the coefficient. For the reference regimes, both ICFM first steps are infeasible for every tested budget; two further bounded-ratio violations occur at 32 NFE. At four CFM evaluations two of eight regime-step pairs violate the bounded interval (none violate direction); at sixteen, two pairs have nonpositive target ratios. FS minimizes each feasible local discrepancy rather than compensating earlier trajectory errors, so lower endpoint error for R-Int is consistent with cancellation of local errors. These observations are direct examples of Proposition~\ref{prop:finitealloc}, not evidence of a learned method's superiority. RK4 remains a strong conventional baseline in Table~\ref{tab:oracle_solver}, with smaller CFM error at four evaluations than either safeguard or FS. A step-size-aware clipping rule is a low-overhead mitigation of excessive exponential displacement, whereas FS is a diagnostic upper-information comparator that reveals the limits of the frozen update family itself.

\subsection{Numerical method and strong-contrast controls}\label{app:sim}
\subsubsection{When the displacement bound becomes loose}
In the centered isotropic case, let $\varrho=\norm y$ and let the two reverse target fields be $F_j=k_j(t)y$, $k_j=-\dot q_j/q_j$. For CFM and ICFM with $s_1\ge s_0$, $q_1\ge q_0>0$ and $k_1\ge k_0$ on the whole interval (differentiate the Gaussian coefficient with respect to $s_j^2$). Write $\Delta k=k_1-k_0$, and $c(\varrho)=(\Delta k\varrho-B)_+$. The Projected fields at $\varrho>0$ have radial velocities
\begin{equation}
\begin{aligned}
F^{\mathrm P}_{0,\mathrm{rad}}&=k_0\varrho+\omega_1(\varrho)c(\varrho),\\
F^{\mathrm P}_{1,\mathrm{rad}}&=k_1\varrho-(1-\omega_1(\varrho))c(\varrho),\\
\omega_1(\varrho)&=\operatorname{sigmoid}\left[-D+\tfrac12 H\varrho^2\right],\\
D&=d\log(q_1/q_0),\qquad H=q_0^{-2}-q_1^{-2}.
\end{aligned}
\end{equation}
These expressions follow directly from the equal-prior Gaussian density ratio; the origin is defined by continuity. Symmetric replaces $\omega_1$ by $1/2$. The two fields are radial and globally Lipschitz in state at each time, with continuous time dependence and a finite bound over the compact time interval for positive $s_j,\sigma$; the clipping boundary has piecewise derivatives, sufficient for the Lipschitz and one-sided estimates. For either centered field the tangential eigenvalues of its state Jacobian are the radial velocity divided by $\varrho$. They are at most $k_1$. The radial derivatives of Symmetric lie between $k_0$ and $k_1$. More generally, even at nonzero observation, $F_1-F_0=\Delta k\,y+\ell(o,t)$, so in the scalar case Symmetric's derivative is either $k_j$ or $(k_0+k_1)/2$ on the differentiable pieces. Thus a common signed one-sided envelope for Symmetric is $k_1$, including nonzero scalar observations.

For Projected, within the active clipping region the radial derivative is at most $k_1+\omega_1'c$. As $c\le\Delta k\varrho$ and $\omega_1'=H\varrho\omega_1(1-\omega_1)$, write $z=H\varrho^2/2\ge0$, $u=z-D$. Then
\begin{equation}
\omega_1' c\le 2\Delta k z\,\operatorname{sigmoid}'(u)
\le2\Delta k(D/4+1/e),
\end{equation}
where $\operatorname{sigmoid}'(u)\le1/4$ and $|u|\operatorname{sigmoid}'(u)\le|u|\exp(-|u|)\le1/e$. In the inactive region its derivative is just $k_j$. These a.e. bounds give a one-sided envelope by integrating along line segments (or by continuity at exceptional boundaries). The centered Projected certificate is therefore
\begin{equation}
b_{\mathrm P}=k_1+2\Delta k(D/4+1/e),\qquad b_{\mathrm S}=k_1.
\end{equation}
The actual contrast of either field is capped by $B$, not by $b_{\mathrm P}$ or $b_{\mathrm S}$. With $D_0=0$ and reverse time $r=1-t$, their endpoint displacement budgets are
\begin{align}
K_{\mathrm S}&=B\int_0^1 \frac{q_{0,1}}{q_{t,1}}\,\dd t,\\
K_{\mathrm P}&=B\int_0^1\frac{q_{0,1}}{q_{t,1}}
\exp\!\left(\int_0^t 2\Delta k(u)[D(u)/4+1/e]\dd u\right)\dd t.
\end{align}
The Projected bound can be extremely loose. We use the uniform certificate. A tighter global envelope or direct proof of an endpoint budget is an open issue. At general nonzero observations, the derivative of the density weights also involves the shifted conditional means; we do not use the centered Projected bound there.

\subsubsection{Deterministic numerical methodology}
The centered source is $\sigma Z$ and each of the three continuous fields is radial, preserves the source direction, and has a unique scalar radius flow. Uniqueness preserves radius order, and the radius stays nonnegative since zero is invariant. The same-direction monotone coupling attains squared $W_2$ by the reverse triangle inequality for radii. For each regime $j$, writing $r_j(z)$ for the terminal radius from $\sigma z$, $z\sim\chi_d$, the numerical endpoint error is
\begin{equation}
\frac1{2d}\sum_j\E_{z\sim\chi_d}(r_j(z)-q_{0,j}z)^2.
\end{equation}
For Euler the monotonicity of the radial maps and nonnegative radius were checked on quadrature nodes, and also follow here from $k_j(t)\ge-1/t$ for CFM, nonnegative gains for ICFM, and the fact that the radial derivative of either clipped field is at least $k_0$ (the active density derivative term is nonnegative). Hence $1+hF'_\mathrm{rad}\ge0$ for $h\le t$; this includes the zero-gain first CFM step. The reported solver discrepancies compare the same initial quantiles with each field's converged flow, not with the exact population field. Radial second moments divided by $d$ equal marginal coordinate variances by rotational symmetry. This is an exact uncertainty metric up to deterministic numerical integration error, not an empirical high-dimensional OT estimate.

Centered calculations use 1024 Gauss--Legendre nodes in the chi quantile variable and 512 in time for field risks. The projected minimum is evaluated both through the explicit projected field residuals and through the overlap-weighted expression in Eq.~\eqref{eq:exactrisk}, using the same quadrature nodes. DOP853 uses relative and absolute tolerances $10^{-10},10^{-12}$, with maximum step $.05$. The sweep is repeated at half the quadrature resolution and looser tolerances $10^{-8},10^{-10}$ for selected strong-contrast dimensions/caps; the largest observed changes are $1.32\times10^{-6}$ in field risk and $1.74\times10^{-4}$ in endpoint error per coordinate. These are numerical convergence diagnostics, not statistical confidence intervals. Across the 72 centered settings, the largest difference between the two projected-risk evaluations is $1.74\times10^{-7}$; the largest unrestricted endpoint error is below $1.5\times10^{-25}$. All cap-field error estimates satisfy their reported certified floors within the numerical check tolerance $2\times10^{-6}$. The analytic floor is independently evaluated by a one-dimensional chi-density quadrature. Extremely small positive floors may underflow numerically; the text reports them as below resolution rather than zero. 

\paragraph{Actual scalar data law.} The balanced slice is not the entire observation distribution. In a second experiment, use $O$ distributed according to its actual equal-prior Gaussian mixture and weight conditional errors by $\pi_j(o)=p_j(o)/(p_0(o)+p_1(o))$, where here $p_j(o)$ denotes the observation density. At each time and observation the projected field uses posterior weights conditional on both $O$ and $Y_t$. Since the scalar ODE is order preserving, the common initial Gaussian quantiles yield the exact $W_2^2$ expression even with shifted conditional means. The Symmetric bound uses $K_{\mathrm S}$ uniformly in $o$ and the weighted endpoint relaxation: $\pi_0(o)\pi_1(o)\E[(|\mu_1(o)-\mu_0(o)+(q_{0,1}-q_{0,0})Z|-K_{\mathrm S})_+^2]$. Integration over the observation mixture gives the reported population floor. It includes location as well as dispersion error. We use 64 Gaussian-quantile quadrature nodes per observation regime, 256 state quantiles, 192 time nodes, and DOP853 relative/absolute tolerance $10^{-9}/10^{-11}$ (maximum step $.04$). The half-resolution comparison gives maximum absolute changes $.0070$ in field risk and $.0048$ in endpoint error, dominated by the large-error strong-contrast Symmetric case; projected field-risk changes are below $5.5\times10^{-6}$ and endpoint changes below $1.6\times10^{-5}$. The two evaluations of the population projected risk agree within $5.3\times10^{-6}$. These numerical tolerances should be considered when interpreting last digits. 

\paragraph{Findings.} At $d=1,B=.25$ for strong CFM, the capped risk-optimal field has risk $.04385$ and endpoint error $.1113$. The symmetric clipped field has risk $.3016$, endpoint error $.1683$ and certified floor $.07543$. Its floor is informative, but it is not sharp over the jointly constrained dynamical class. In ICFM at $B=.1$, symmetric clipping actually has smaller endpoint error than the risk-optimal projection ($.05963$ vs $.06063$), despite larger regression risk. At $d=128,B=.25\sqrt d$, Projected's risk falls to $.001095$ per coordinate under CFM, reflecting reduced state overlap; its endpoint error remains $.05281$, while its propagated floor is numerically negligible. The additional state constraint in the Symmetric comparator makes the bound more informative but increases its error. Thus there is no single contrast cap that predicts practical quality without information about state sensitivity and density overlap. The full-data results also illustrate how strongly the actual regime frequencies and mean differences matter; they are not presented as pure uncertainty-only comparisons. The homoscedastic null removes the field contrast altogether. A sufficiently large cap is another null regime for quantitative informativeness, not a guarantee of zero error at finite caps. Bridge paths require appropriate interior source laws and are not included in these numerical results. No learned-model claim follows from these exact-field comparisons.

\begin{table}[!htbp]
\centering\small
\caption{CFM: centered balanced slice with $(\tau_0,\tau_1)=(0.1,3)$. All errors per coordinate. P and S denote the two capped analytical fields. Exact error is zero to numerical tolerance.}\label{tab:full_cfm_01_30}
\begin{adjustbox}{max width=\linewidth}
\begin{tabular}{@{}lrrrrrrrr@{}}\toprule
Path & $d$ & $b$ & Risk P & Risk S & $W_2^2$ P & $W_2^2$ S & Floor P & Floor S\\
\midrule
CFM & 1 & 0 & 0.07854 & 0.3828 & 0.2376 & 0.2273 & 0.1803 & 0.1803\\
CFM & 1 & 0.1 & 0.06253 & 0.3474 & 0.1769 & 0.2008 & 0.001059 & 0.1295\\
CFM & 1 & 0.25 & 0.04385 & 0.3016 & 0.1113 & 0.1683 & $2.78\cdot10^{-10}$ & 0.07543\\
CFM & 1 & 0.5 & 0.0232 & 0.2403 & 0.04864 & 0.1277 & $<10^{-12}$ & 0.02703\\
CFM & 1 & 1 & 0.005249 & 0.1555 & 0.007413 & 0.07613 & $<10^{-12}$ & 0.002053\\
CFM & 8 & 0 & 0.03374 & 0.3828 & 0.2881 & 0.2273 & 0.1803 & 0.1803\\
CFM & 8 & 0.1 & 0.02501 & 0.3394 & 0.1846 & 0.1948 & $<10^{-12}$ & 0.1175\\
CFM & 8 & 0.25 & 0.01512 & 0.2829 & 0.08377 & 0.1548 & $<10^{-12}$ & 0.05039\\
CFM & 8 & 0.5 & 0.005317 & 0.2083 & 0.01436 & 0.1065 & $<10^{-12}$ & 0.004765\\
CFM & 8 & 1 & $1.25\cdot10^{-4}$ & 0.1109 & $5.78\cdot10^{-5}$ & 0.04954 & $<10^{-12}$ & $1.58\cdot10^{-7}$\\
CFM & 32 & 0 & 0.01379 & 0.3828 & 0.32 & 0.2273 & 0.1803 & 0.1803\\
CFM & 32 & 0.1 & 0.0093 & 0.3384 & 0.19 & 0.194 & $<10^{-12}$ & 0.1158\\
CFM & 32 & 0.25 & 0.004708 & 0.2802 & 0.07357 & 0.1529 & $<10^{-12}$ & 0.04628\\
CFM & 32 & 0.5 & 0.001047 & 0.2035 & 0.004744 & 0.1032 & $<10^{-12}$ & 0.001275\\
CFM & 32 & 1 & $6.84\cdot10^{-7}$ & 0.104 & $7.05\cdot10^{-8}$ & 0.04523 & $<10^{-12}$ & $<10^{-12}$\\
CFM & 128 & 0 & 0.0052 & 0.3828 & 0.3393 & 0.2273 & 0.1803 & 0.1803\\
CFM & 128 & 0.1 & 0.00299 & 0.3381 & 0.1793 & 0.1938 & $<10^{-12}$ & 0.1154\\
CFM & 128 & 0.25 & 0.001095 & 0.2795 & 0.05281 & 0.1524 & $<10^{-12}$ & 0.04522\\
CFM & 128 & 0.5 & $9.47\cdot10^{-5}$ & 0.2023 & $6.44\cdot10^{-4}$ & 0.1024 & $<10^{-12}$ & $3.22\cdot10^{-4}$\\
CFM & 128 & 1 & $<10^{-12}$ & 0.1022 & $<10^{-12}$ & 0.0441 & $<10^{-12}$ & $<10^{-12}$\\
\bottomrule
\end{tabular}
\end{adjustbox}
\end{table}
\begin{table}[!htbp]
\centering\small
\caption{ICFM: centered balanced slice with $(\tau_0,\tau_1)=(0.1,3)$. All errors per coordinate. P and S denote the two capped analytical fields. Exact error is zero to numerical tolerance.}\label{tab:full_icfm_01_30}
\begin{adjustbox}{max width=\linewidth}
\begin{tabular}{@{}lrrrrrrrr@{}}\toprule
Path & $d$ & $b$ & Risk P & Risk S & $W_2^2$ P & $W_2^2$ S & Floor P & Floor S\\
\midrule
ICFM & 1 & 0 & 0.04428 & 0.06536 & 0.09159 & 0.08391 & 0.08103 & 0.08103\\
ICFM & 1 & 0.1 & 0.03085 & 0.04894 & 0.06063 & 0.05963 & 0.03682 & 0.05067\\
ICFM & 1 & 0.25 & 0.01715 & 0.03129 & 0.0314 & 0.03549 & 0.008841 & 0.02296\\
ICFM & 1 & 0.5 & 0.005588 & 0.01439 & 0.009199 & 0.01458 & $3.91\cdot10^{-4}$ & 0.004745\\
ICFM & 1 & 1 & $3.05\cdot10^{-4}$ & 0.002748 & $4.27\cdot10^{-4}$ & 0.002263 & $3.08\cdot10^{-8}$ & $6.78\cdot10^{-5}$\\
ICFM & 8 & 0 & 0.02979 & 0.06536 & 0.1063 & 0.08391 & 0.08103 & 0.08103\\
ICFM & 8 & 0.1 & 0.01866 & 0.04509 & 0.05528 & 0.05394 & 0.001205 & 0.04336\\
ICFM & 8 & 0.25 & 0.007559 & 0.02338 & 0.01658 & 0.02481 & $<10^{-12}$ & 0.01053\\
ICFM & 8 & 0.5 & $5.82\cdot10^{-4}$ & 0.00596 & $8.18\cdot10^{-4}$ & 0.005014 & $<10^{-12}$ & $9.36\cdot10^{-5}$\\
ICFM & 8 & 1 & $1.76\cdot10^{-9}$ & $8.85\cdot10^{-5}$ & $8.16\cdot10^{-10}$ & $4.69\cdot10^{-5}$ & $<10^{-12}$ & $<10^{-12}$\\
ICFM & 32 & 0 & 0.01376 & 0.06536 & 0.1259 & 0.08391 & 0.08103 & 0.08103\\
ICFM & 32 & 0.1 & 0.008036 & 0.04456 & 0.05644 & 0.05314 & $<10^{-12}$ & 0.04231\\
ICFM & 32 & 0.25 & 0.002752 & 0.02211 & 0.01089 & 0.02305 & $<10^{-12}$ & 0.008128\\
ICFM & 32 & 0.5 & $6.05\cdot10^{-5}$ & 0.00456 & $6.35\cdot10^{-5}$ & 0.003511 & $<10^{-12}$ & $2.01\cdot10^{-7}$\\
ICFM & 32 & 1 & $<10^{-12}$ & $1.27\cdot10^{-6}$ & $<10^{-12}$ & $4.21\cdot10^{-7}$ & $<10^{-12}$ & $<10^{-12}$\\
ICFM & 128 & 0 & 0.0052 & 0.06536 & 0.1419 & 0.08391 & 0.08103 & 0.08103\\
ICFM & 128 & 0.1 & 0.002596 & 0.04443 & 0.05513 & 0.05293 & $<10^{-12}$ & 0.04205\\
ICFM & 128 & 0.25 & $6.10\cdot10^{-4}$ & 0.02178 & 0.005959 & 0.02259 & $<10^{-12}$ & 0.007467\\
ICFM & 128 & 0.5 & $1.37\cdot10^{-6}$ & 0.0042 & $6.22\cdot10^{-7}$ & 0.00312 & $<10^{-12}$ & $<10^{-12}$\\
ICFM & 128 & 1 & $<10^{-12}$ & $1.20\cdot10^{-10}$ & $<10^{-12}$ & $1.77\cdot10^{-11}$ & $<10^{-12}$ & $<10^{-12}$\\
\bottomrule
\end{tabular}
\end{adjustbox}
\end{table}
\begin{table}[!htbp]
\centering\small
\caption{Squared solver discrepancy from the converged flow of the same field, centered strong scalar setting at $B=.25$. This measures numerical integration error, not the discrepancy from the target.}\label{tab:solver_discrepancy}
\begin{adjustbox}{max width=\linewidth}
\begin{tabular}{@{}lrrrrrrr@{}}\toprule
Path / field & 1 & 2 & 4 & 8 & 16 & 32 & 64\\
\midrule
CFM Exact & 0.4549 & 0.1618 & 0.04622 & 0.0132 & 0.003571 & $9.32\cdot10^{-4}$ & $2.38\cdot10^{-4}$\\
CFM Projected & 0.4116 & 0.1654 & 0.0512 & 0.01507 & 0.00416 & 0.001105 & $2.87\cdot10^{-4}$\\
CFM Symmetric & 0.1032 & 0.01242 & 0.004821 & 0.00165 & $4.64\cdot10^{-4}$ & $1.22\cdot10^{-4}$ & $3.11\cdot10^{-5}$\\
ICFM Exact & 0.1679 & 0.05859 & 0.01637 & 0.00438 & 0.001139 & $2.91\cdot10^{-4}$ & $7.35\cdot10^{-5}$\\
ICFM Projected & 0.126 & 0.04307 & 0.01256 & 0.003399 & $8.89\cdot10^{-4}$ & $2.28\cdot10^{-4}$ & $5.79\cdot10^{-5}$\\
ICFM Symmetric & 0.0738 & 0.0196 & 0.004495 & 0.001041 & $2.51\cdot10^{-4}$ & $6.18\cdot10^{-5}$ & $1.53\cdot10^{-5}$\\
\bottomrule
\end{tabular}
\end{adjustbox}
\end{table}


\subsection{Conditional certification controls}\label{app:protocol}
The scalar witness is described in Sections~\ref{sec:witnesslearned} and \ref{app:trainedrestoration}. For a finite affine--SiLU direct network, a binary regime contrast can be bounded by the first-layer regime-column norm times the product of remaining operator norms and activation Lipschitz constants. A first-layer state block gives a separate state bound. The explicit CertifiedDirect architecture instead fixes the contrast cap through a bounded output head and uses an independently verified operator-norm product for state expansion. For StateAffine-General, $J_v=J_a+\diag(m)+\diag(y)J_m$; a bounded $m$ alone does not bound the last term. If the gain depends only on the condition, $J_m=0$ with respect to state, so the additive state derivative and coefficient bound suffice. A sampled Jacobian maximum is not a global certificate. Comparisons of other certified architectures, further caps, moderate and homoscedastic regimes, and high-dimensional trained witnesses are possible extensions. The capped population risk is an infimum over measurable fields, not the neural optimizer's objective.

\subsection{Reference-trajectory bracket bound for radial clipped fields}\label{app:bracket}
Consider the equal-prior, centered isotropic case with ordered variances, strictly positive scales, shared Gaussian source and $k_0\le k_1$. In reverse time $s=1-t$, the exact radii are $q_j(t)z$. The two clipped fields are $F_0(r)=k_0r+w_1(r)e(r)$ and $F_1(r)=k_1r-[1-w_1(r)]e(r)$, where $e(r)=[(k_1-k_0)r-B]_+$. For Symmetric, $w_1=1/2$. For Projected, $w_1=\operatorname{sigmoid}(-d\log(q_1/q_0)+r^2(q_0^{-2}-q_1^{-2})/2)$, nondecreasing in $r\ge0$. Since $0\le e(r)\le(k_1-k_0)r$, both fields lie between $k_0r$ and $k_1r$. Scalar comparison from the common initial radius gives $q_0(t)z\le r_j(t,z)\le q_1(t)z$. All fields preserve directions and have unique monotone nonnegative radial trajectories, so the shared radial quantile coupling realizes $W_2$ to the corresponding Gaussian.

Variation of constants relative to the exact scalar gain gives the exact signed deviations
\begin{align}
r_0(0,z)-q_0(0)z&=\int_0^1\frac{q_0(0)}{q_0(t)}w_1(r_0(t,z),t)e(r_0(t,z))\,\dd t,\\
q_1(0)z-r_1(0,z)&=\int_0^1\frac{q_1(0)}{q_1(t)}[1-w_1(r_1(t,z),t)]e(r_1(t,z))\,\dd t.
\end{align}
Both integrands are nonnegative. The first weight is bounded below by its value at $q_0(t)z$, the second by its value at $q_1(t)z$, and the excess by its value at $q_0(t)z$. This gives the bounds in Section~\ref{sec:validation} $\ell_j$. Squaring and integrating proves the stated radial comparison floor. The integrating-factor identity itself holds for arbitrary residuals to an affine reference, but the sign and ordering needed for this lower bound are specific to the clipped radial fields. No general learned-network endpoint certificate follows. In particular, the bracket does not apply to arbitrary nonradial or noncentered outputs.

Across 144 capped fields in 72 settings, the bracket uses 1024 radial quantiles and 512 time nodes. Using 256 time nodes changes the result by at most $7.79\times10^{-10}$ per coordinate. All bounds lie below the integrated errors to tolerance $10^{-7}$. Neither the global budget nor this bracket is claimed sharp for the dynamical class.

\paragraph{Contrast-energy validation.} For the six strong-noise settings in Table~\ref{tab:bracket}, we additionally evaluated the decomposition in Eq.~\eqref{eq:diagnostic} for both clipped fields, using 1024 state quantile nodes and 512 time nodes. Because they have the same contrast, their $V,C,H$ and contrast risks coincide; the density-weighted projected field has zero common-field error by construction, while the symmetric field has common residual $(1/2-w_1)e$. Across all twelve rows, the energy identity $V+C-2H=\mathcal E_{\rm contrast}$ holds within $10^{-12}$ and the total agrees with the stored field-risk evaluations to within $2\times10^{-7}$. This validates the arithmetic for analytic fields; no neural inference follows. The energy-only bound uses the actual contrast energy rather than a uniform certificate; it remains a field-risk bound, not an endpoint bound. 

\FloatBarrier
\section{Generative transport}\label{app:generation}
\subsection{Exact fields and restricted-fit controls}\label{sec:generative}

For each target law, the population velocity is known at every state. This lets us compare marginal field error, numerical integration error and endpoint distribution quality using the same fitted models. Let $Z\sim\mathcal N(0,I)$ be independent of the target $S$ conditional on an optional class $c$. Time increases from noise to data in this section.
\begin{equation}
Y_t=(1-t)Z+tS,\qquad U_t=S-Z,\qquad t\in[0,1].\label{eq:genpath}
\end{equation}

The network sees $(y,t)$ or $(y,t,c)$ without a separate observation or access to the initial draw. Twelve interfaces in Table~\ref{tab:main_interfaces} apply directly. These are Linear, Sum2--4, SiLUAdd, LearnedProduct, LearnedGate, LearnedAffine, GatedAffine, StateProduct, StateAffine and PathAffine. The other seven require observations. For PathAffine, Eq.~\eqref{eq:starpath} with $(P,T)=(Z,S)$ fixes the state coefficient at $(2t-1)/q_t$, where $q_t=(1-t)^2+t^2$. At the unrestricted regression optimum its head predicts the conditional mean of $K_t=(1-t)S-tZ$.

\paragraph{Target laws.} The two-component mixture has equal weights, centers $(-2,0),(2,0)$ and isotropic standard deviation $.4$. For two moons let $u_k=(\cos(k\pi/15),\sin(k\pi/15))$, $k=0,\dots,15$. The 32 centers are $\pm1.6(u_k-(.5,.25))$ and the standard deviation is $.12$. Eight Gaussians has equally spaced radius-two centers and standard deviation $.22$. The class-conditional mixture uses equiprobable labels selecting two equal-weight components with centers $(-2,\pm1)$ or $(2,\pm1)$ and standard deviation $.35$. Each source is independent standard Gaussian. These mixture laws admit exact posterior weights and field derivatives through Eq.~\eqref{eq:genexact}.

\paragraph{Exact generative fields.} For an equiprobable mixture of isotropic Gaussians with means $\mu_k$ and shared standard deviation $s$, let $r_t=(1-t)^2+t^2s^2$ and $A_t=(ts^2-(1-t))/r_t$. The mixture posterior weights are proportional to $\exp(-\norm{y-t\mu_k}^2/(2r_t))$, restricted to the given class when applicable. Within component $k$, Gaussian regression gives $\E[U_t\mid Y_t=y,k]=\mu_k+A_t(y-t\mu_k)$. Averaging with these posterior weights gives the exact field, writing $\bar\mu$ for the posterior mean of the component centers,
\begin{equation}
v^*(y,t,c)=A_ty+(1-tA_t)\bar\mu(y,t,c).\label{eq:genexact}
\end{equation}

\paragraph{Continuous reachability.} Under regular StateProduct dynamics each coordinate solves $\dot y_i=m_i(y,t)y_i$. Multiplication by the exponential of the time integral of $m_i$ preserves its sign. The source assigns probability $1/4$ to each planar orthant $O_j$. For the terminal law $P$ of this flow, coarsening to these events gives
\begin{equation}
\operatorname{TV}(P,P_{\rm target})\ge \frac12\sum_{j=1}^4\left|\frac14-P_{\rm target}(O_j)\right|.\label{eq:genorthant}
\end{equation}
The right-hand side is exactly computable from component Gaussian sign probabilities. It is approximately $.156665$ for two moons and $.5$ for each class of the conditional mixture, and zero for the symmetric two-component and eight-component mixtures. A zero bound is not a sufficiency result. A finite Euler step can cross a sign boundary and is not covered by the continuous-flow statement. The additive fallback of StateAffine removes this particular structural restriction.

\paragraph{A necessary amount of numerical sign change.}\label{app:signquota}
For a source $Z$ and numerical output $Y_N$ define $B(z)\in\{-,+\}^d$ by the coordinate signs, using a consistent tie rule at zero. Let $P_0,P_N$ be the two sign laws and $Q$ the target sign law. Write $m_N=d^{-1}\sum_i\Pr(B_i(Z)\ne B_i(Y_N))$. Total variation is bounded by the probability of inequality under any coupling. Applying the sampling coupling and the union bound gives
\begin{equation}\label{eq:signquota}
 [\TV(P_0,Q)-\TV(P_N,Q)]_+
 \le\TV(P_0,P_N)
 \le\Pr(B(Z)\ne B(Y_N))\le d\,m_N .
\end{equation}
This applies to paired empirical histograms as well. The positive part of the average TV difference gives a lower bound on the average mismatch after dividing by $d$. It counts differences of final signs, not intermediate crossings.

\subsection{Restricted features and exact-field integration}\label{app:generative}
\paragraph{Design.} We use matched draws from seeds 13, 23 and 37. Each restricted fit uses 1024 training examples and 2048 independent evaluation examples. The feature sets are time and condition polynomials, linear inputs and a frozen random width-64 depth-3 SiLU trunk. Linear fits use minimum-norm least squares with relative cutoff $10^{-8}$. For nonlinear fits we select between two 200-update Adam restarts by training loss. The SVD sensitivity grid is $10^{-8},10^{-6},10^{-4},10^{-3}$. Solver comparisons use 1024 shared initial draws per seed and condition in float64. Budget comparisons use raw joint norm, adjusted joint norm $B/\sqrt K$ and adjusted norm with RMS-standardized state reference. The path offset stays fixed.

\begin{figure}[!htbp]
\centering\includegraphics[width=.94\linewidth]{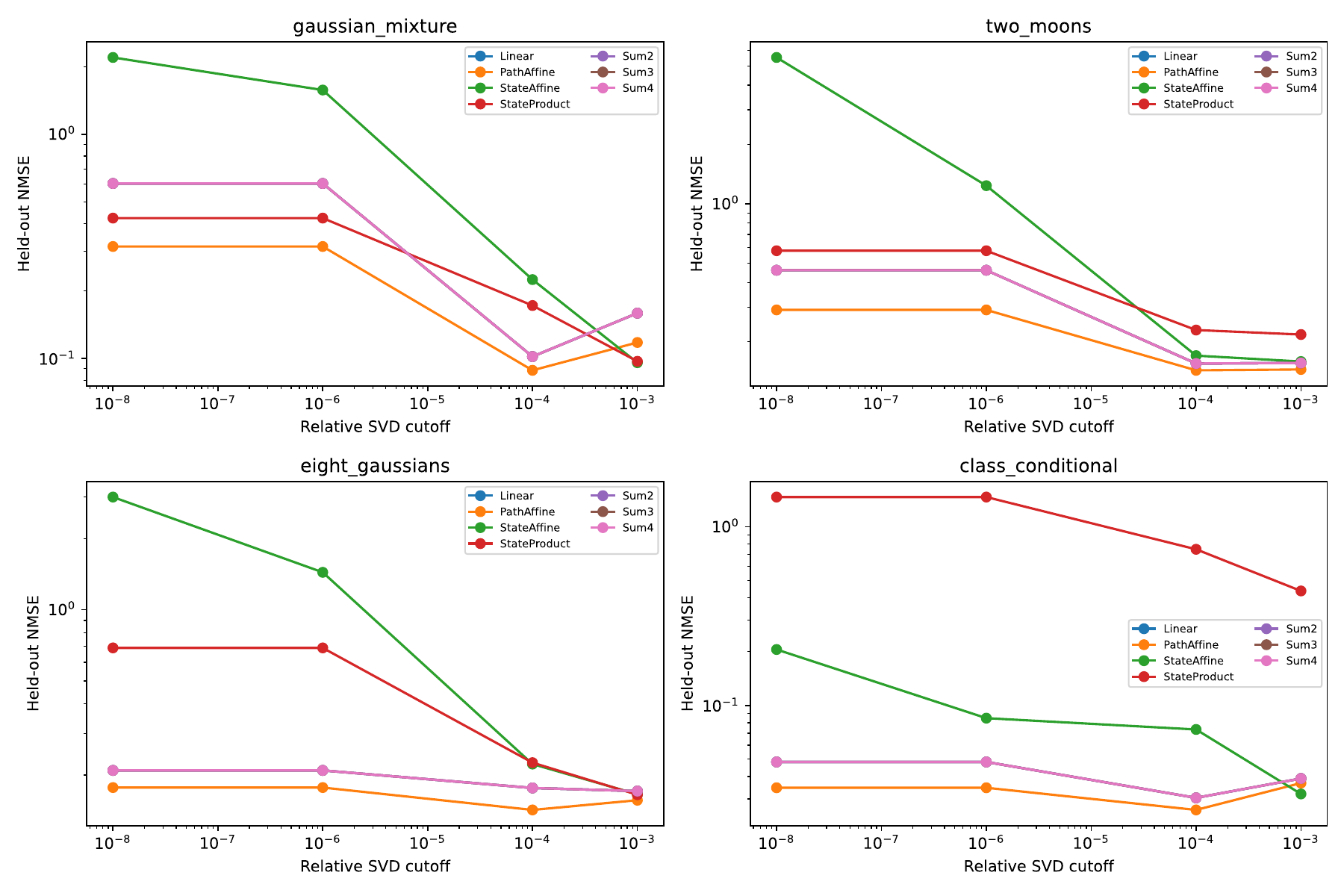}
\caption{Observation-free frozen-trunk least-squares sensitivity to relative SVD cutoff. The complete curves illustrate why an unregularized restricted head fit cannot by itself determine an architecture ranking. We use three probe seeds with a fixed backbone.}\label{fig:gensvd}
\end{figure}

\begin{figure}[!htbp]
\centering\includegraphics[width=.92\linewidth]{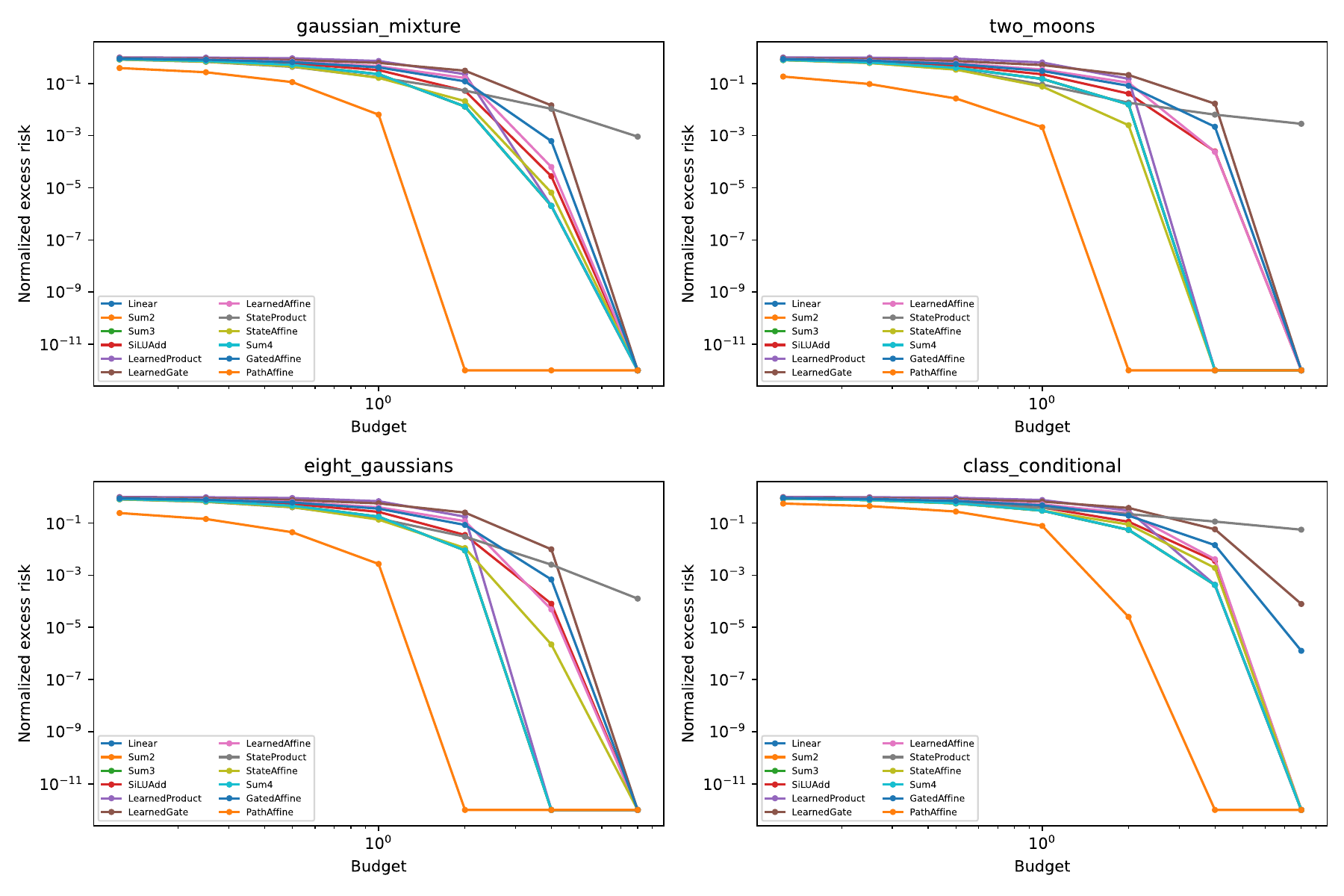}
\caption{Generative bounded-branch risks under redundancy-adjusted budgets. Additive head count alone does not expand the output interval under this convention.}\label{fig:genbudget}
\end{figure}

\begin{figure}[!htbp]
\centering\includegraphics[width=.92\linewidth]{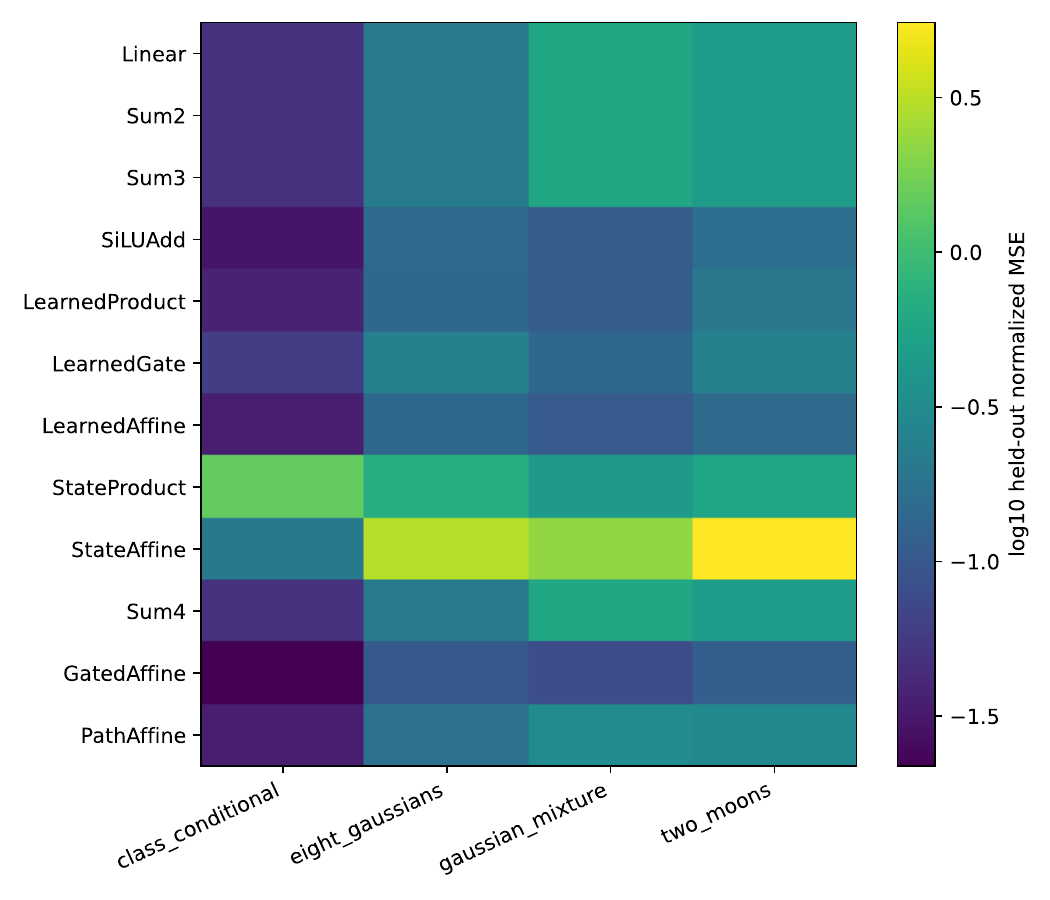}
\caption{Held-out normalized field error with fixed random trunks. Nonlinear fits include head optimization error. Linear fits can be sensitive to numerical conditioning.}\label{fig:genfit}
\end{figure}

\paragraph{Feature conditioning.} Under the adjusted budgets, additive interfaces have identical attainable risk (Figure~\ref{fig:genbudget}). On the same random trunk, GatedAffine has lower held-out normalized field MSE than LearnedAffine on all four tasks (Figure~\ref{fig:genfit}). This comparison includes nonlinear optimization error. On two moons, changing the StateAffine SVD cutoff from $10^{-8}$ to $10^{-4}$ and $10^{-3}$ changes held-out normalized MSE from $5.52413$ to $.17028$ and $.15897$, respectively (Figure~\ref{fig:gensvd}). Thus numerical conditioning can dominate a fixed-feature comparison. These evaluation scores play no role in selecting the training protocol.


\paragraph{Amplification at fixed velocity.} We freeze Eq.~\eqref{eq:genexact} and vary the allocation or integrator. Freezing a state coefficient $m$ gives $y_{t+h}=y_t+h\varphi_1(hm)v^*(y_t,t,c)$, with $\varphi_1(z)=(e^z-1)/z$ and $\varphi_1(0)=1$. At four velocity evaluations R-Int amplifies errors severely on two moons and eight Gaussians (Table~\ref{tab:gensolvers}). Imposing $|hm|\le\rho$ limits the amplification but need not beat Euler. R-Int also requires a material-derivative Jacobian--vector product per step. PathAffine requires no derivative. We use a 256-evaluation RK4 reference whose mean squared difference from the 128-evaluation version is at most $1.01\times10^{-9}$ on these draws.

\begin{table}[!htbp]
\centering\small
\caption{Exact-field generative coupled endpoint MSE at four velocity NFE (mean of three probe seeds, with equal class weights). R-Int uses an additional material-derivative JVP per step. PathAffine uses Eq.~\eqref{eq:starpath}. The safeguarded value $\rho=2$ is an illustrative fixed setting, not a test-selected optimum.}\label{tab:gensolvers}
\begin{tabular}{@{}lrrrr@{}}\toprule
Allocation / solver & Mixture & Moons & Eight & Conditional\\\midrule
Euler & .05348 & .12329 & .02246 & .02769\\
Heun & .02943 & .04814 & .04881 & .01455\\
RK4 & .04321 & .04755 & .07497 & .01789\\
StateAffine min-norm & .02677 & .10313 & .01395 & .02669\\
PathAffine & .03493 & .09777 & .01260 & .01941\\
R-local & .25842 & .08619 & .64348 & 11.35088\\
R-Dyn & 1.32334 & 2.60054 & 96.17749 & .03552\\
R-Int & 4.26481 & $8.96\times10^{26}$ & 6500.48494 & 312.61256\\
R-Int, $\rho=2$ & .03753 & .03304 & .03809 & .00622\\\bottomrule
\end{tabular}
\end{table}

\begin{figure}[!htbp]
\centering\includegraphics[width=.9\linewidth]{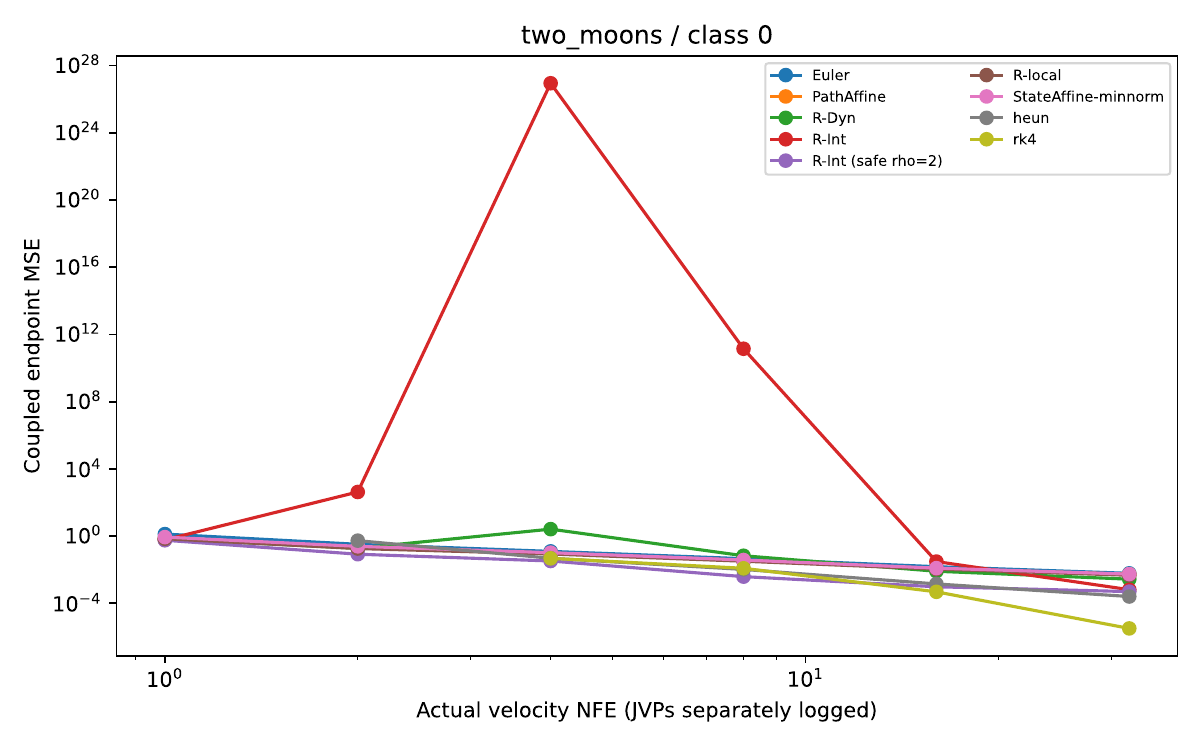}
\caption{Exact-field two-moons numerical integration over evaluation budgets. A common field is used across all allocations. Step-aware clipping suppresses extreme R-Int amplification. Actual derivative evaluations must be accounted for separately.}\label{fig:gensolver}
\end{figure}

\subsection{Learned observation-free generative transport}\label{sec:trainedgen}

\paragraph{Training.} We train the twelve observation-free aggregate interfaces and three oracle-supervised StateAffine variants on four tasks with seeds 13, 23 and 37, giving 180 networks (p.~\pageref{app:inventory}). Each trunk has three width-64 SiLU hidden layers. We match initialization of the trunk and first head within task and seed. Adam uses learning rate $.001$, batch size 1024 and 30,000 updates. Oracle supervision retains the aggregate objective and uses ridge $.01$ and auxiliary weight 1. We evaluate the final exponential moving average weights with decay $.999$.

\paragraph{Evaluation.} The benchmark panel uses 4,096 common probes per condition for field MSE against Eq.~\eqref{eq:genexact}, weighting time bins by probe count. We compute SWD$^2$ with 4,096 draws and 64 shared directions per condition. We average classes equally and report means and sample standard deviations over seeds. Appendices~\ref{app:planarpanels}--\ref{app:panelmeans} evaluate the aggregate interfaces on ten independent panels.

\subsubsection{Which rankings change with the budget?}\label{sec:planarreversals}
We compare three readouts with Sum3 across the same four laws and three seeds. Table~\ref{tab:staroutcomes} gives the complementary comparison of all twelve aggregate interfaces with Linear. Linear controls for removing redundant additive heads. StateAffine introduces a state multiplier. LearnedAffine matches Sum3's three heads and multiplies two learned outputs. All 48 fits use the fixed evaluation panel above. To isolate numerical effects, let $U_N$ be the learned solver's endpoint and $U$ and $V$ the 256-call RK4 endpoints of the learned and exact fields on the same source draw. For the empirical inner product averaged over draws and coordinates, the coupled error satisfies
\[
 C_N=\|U_N-V\|^2
 =\underbrace{\|U_N-U\|^2}_{\text{solver}}
 +\underbrace{\|U-V\|^2}_{\text{refined maps}}
 +2\langle U_N-U,U-V\rangle .
\]
The two errors can reinforce or cancel. The largest 128-to-256 RK4 refinement MSE is $1.06\times10^{-10}$ or less for the learned fields and $6.80\times10^{-10}$ or less for the exact fields in this comparison. SWD$^2$ compares projected distributions to target samples and discards source pairing. It can therefore rank models differently from $C_N$.

\begin{table}[!htbp]
\centering\small
\caption{Planar Euler reversals against Sum3 across 12 task--seed pairs. A reversal requires lower marginal field MSE and endpoint cost ratios to Sum3 above $1+\delta$ at four calls and below $1-\delta$ at 32 calls. The last column counts pairs that reverse on both metrics at zero margin.}\label{tab:planarreversals}
\begin{tabular}{@{}lrrrrrrrr@{}}\toprule
 & Lower field & \multicolumn{3}{c}{SWD$^2$ reversals} & \multicolumn{3}{c}{Coupled $C_N$ reversals} & Both\\
\cmidrule(lr){3-5}\cmidrule(lr){6-8}
Readout & MSE & $0\%$ & $1\%$ & $5\%$ & $0\%$ & $1\%$ & $5\%$ & $0\%$\\\midrule
Linear & 10 & 3 & 2 & 0 & 3 & 1 & 0 & 0\\
StateAffine & 11 & 3 & 3 & 0 & 8 & 5 & 1 & 3\\
LearnedAffine & 12 & 4 & 4 & 0 & 3 & 2 & 0 & 1\\\bottomrule
\end{tabular}
\end{table}

StateAffine illustrates the numerical tradeoff in Table~\ref{tab:planarreversals}. In all eight coupled reversals its four-call solver error exceeds Sum3's, even though its refined map is closer to the exact-field map in seven. Only three of the eight also reverse in SWD$^2$. For LearnedAffine, three of four SWD$^2$ reversals come from two moons, and only one of the four also reverses in coupled error. No Euler SWD$^2$ reversal in this comparison survives a $5\%$ margin. At that margin LearnedAffine still reverses on three pairs with Heun and two with RK4 at the same call budgets. The fixed panel shows that endpoint metric and solver both matter. These endpoint comparisons cannot locate a harmful velocity query or estimate the effect of replacing it.

\subsubsection{Algebraic interactions improve field approximation without a universal ordering}
\label{sec:trainedfield}

\begin{figure}[!htbp]
\centering\includegraphics[width=\linewidth]{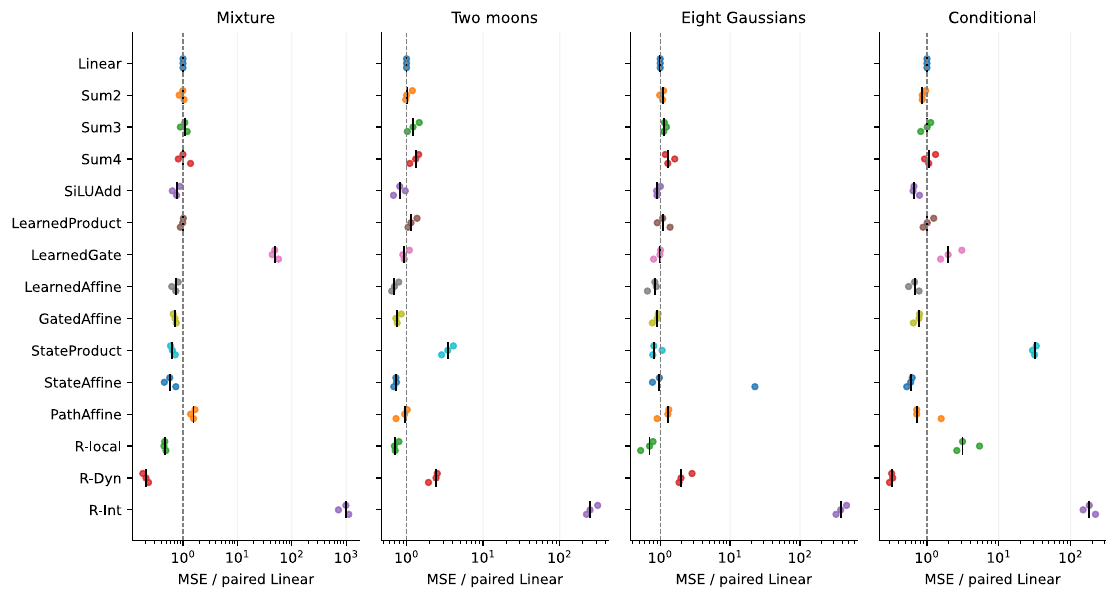}
\caption{Per-seed field-MSE ratios relative to matched Linear networks. Three points per interface/task. Black ticks mark the median. Logarithmic axes retain adverse outcomes. }\label{fig:trainedratios}
\end{figure}

Table~\ref{tab:trainedfield} measures excess population regression risk directly rather than using the noisy sampled target error. LearnedAffine and GatedAffine outperform Linear in all twelve matched task--seed comparisons, with median paired reductions of $28.4\%$ and $23.8\%$, respectively (Figure~\ref{fig:trainedratios}). LearnedAffine reduces mean field MSE by $28.4\%$, $29.8\%$, $21.8\%$, and $33.6\%$ on the four tasks, whereas Sum3, which has the same number of heads, wins only two of twelve paired comparisons with Linear. Sum4 has higher mean error than Linear on every task. LearnedProduct and LearnedGate each win four of twelve comparisons. LearnedAffine adds a direct branch to LearnedProduct. GatedAffine makes the corresponding addition to LearnedGate. Both changes improve the frequency of lower field error relative to Linear. Activation, initialization and optimization can all contribute. The ranking between the two learned-affine residuals also differs from the frozen-random-feature fits (Section~\ref{sec:generative}), illustrating the distinction between restricted approximation and trainable representation.

StateAffine wins eleven of twelve comparisons with Linear, but its eight-Gaussians seed 37 has field MSE $.05354$, compared with $.00176$ and $.00153$ for seeds 13 and 23. The reported means include all three seeds. R-local and R-Dyn win nine and six comparisons, respectively. R-Dyn is particularly accurate on the two-component and conditional mixtures but not the other two laws. No single interface dominates across tasks. These descriptive comparisons use three seeds and should not be interpreted as independent hypothesis tests over all twelve pairs.

\begin{table}[!htbp]
\centering\small
\caption{Learned population-field MSE ($\times10^3$), mean $\pm$ sample SD across three seeds. Conditional results average the two classes within each seed. All seeds, including the large StateAffine outlier, are retained.}\label{tab:trainedfield}
\begin{adjustbox}{max width=\linewidth}
\begin{tabular}{@{}lrrrr@{}}\toprule
Interface & Mixture & Moons & Eight & Conditional\\\midrule
Linear & $0.405\pm0.060$ & $3.135\pm0.449$ & $2.047\pm0.288$ & $0.418\pm0.025$\\
Sum2 & $0.387\pm0.013$ & $3.277\pm0.159$ & $2.174\pm0.341$ & $0.373\pm0.025$\\
Sum3 & $0.421\pm0.009$ & $3.803\pm0.148$ & $2.383\pm0.290$ & $0.412\pm0.073$\\
Sum4 & $0.421\pm0.065$ & $3.982\pm0.206$ & $2.786\pm0.566$ & $0.458\pm0.067$\\
SiLUAdd & $0.304\pm0.030$ & $2.544\pm0.477$ & $1.899\pm0.200$ & $0.290\pm0.024$\\
LearnedProduct & $0.392\pm0.073$ & $3.669\pm0.037$ & $2.343\pm0.814$ & $0.436\pm0.076$\\
LearnedGate & $19.916\pm1.165$ & $3.021\pm0.255$ & $1.895\pm0.062$ & $0.914\pm0.312$\\
LearnedAffine & $0.290\pm0.022$ & $2.199\pm0.087$ & $1.601\pm0.115$ & $0.277\pm0.032$\\
GatedAffine & $0.286\pm0.044$ & $2.420\pm0.222$ & $1.767\pm0.069$ & $0.309\pm0.045$\\
StateProduct & $0.262\pm0.038$ & $10.696\pm0.462$ & $1.806\pm0.318$ & $13.109\pm0.444$\\
StateAffine & $0.233\pm0.029$ & $2.236\pm0.269$ & $18.943\pm29.963$ & $0.242\pm0.029$\\
PathAffine & $0.616\pm0.048$ & $2.775\pm0.226$ & $2.357\pm0.201$ & $0.415\pm0.189$\\
R-local & $0.187\pm0.021$ & $2.283\pm0.211$ & $1.352\pm0.097$ & $1.575\pm0.732$\\
R-Dyn & $0.084\pm0.015$ & $7.105\pm0.582$ & $4.489\pm0.634$ & $0.134\pm0.014$\\
R-Int & $373.278\pm31.250$ & $809.310\pm21.661$ & $787.392\pm45.006$ & $76.568\pm11.413$\\
\bottomrule\end{tabular}\end{adjustbox}
\end{table}

\subsubsection{Discrete transport can conceal continuous reachability restrictions}

\begin{figure}[!htbp]
\centering\includegraphics[width=.94\linewidth]{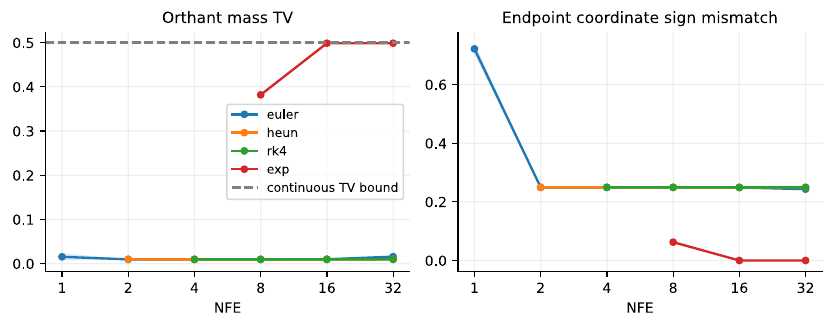}
\caption{Learned StateProduct on class-conditional generation with sign-preserving and conventional discrete solvers at matched NFE. Curves are valid-seed means, with sample SD bands where at least two seeds are valid after class averaging. Exponential has 0/3 valid seeds at 1, 2 and 4 NFE, 1/3 at 8, and 3/3 at 16 and 32. The dashed line is the population orthant lower bound, not a finite-sample equality.}\label{fig:trainedorthant}
\end{figure}

The sign-preserving exponential update leaves the empirical source orthant discrepancy unchanged at 32 evaluations. With shared source and target draws, its orthant TV therefore gives the starting value in Eq.~\eqref{eq:signquota}. Table~\ref{tab:signmain} shows that Euler, Heun and RK4 reach much smaller TV while changing almost the minimum required fraction of endpoint signs. Even 256-call RK4 has substantial sign mismatch and 128-to-256 refinement MSE of $.135$--$.179$ across the conditional classes after seed averaging. It is unreliable here as a reference for continuous dynamics. On two moons, exponential integration gives orthant TV $.15186$ at 32 calls, close to the population bound $.156665$. At coarse budgets the exponential increment can suffer cancellation and overflow (Figure~\ref{fig:trainedorthant}).

\begin{table}[!htbp]
\centering\small
\hypertarget{avfsigns}{}\caption{Class-conditional StateProduct at 32 velocity evaluations, averaged over seeds and classes. Sign mismatch counts coordinates whose source and endpoint signs differ. The minimum is the empirical lower bound in Eq.~\eqref{eq:signquota} with $d=2$.}\label{tab:signmain}
\begin{tabular}{@{}lrrrr@{}}\toprule
 & & Orthant &\multicolumn{2}{c}{Sign mismatch}\\
\cmidrule(l){4-5}
Solver & SWD$^2$ & TV & Observed & Minimum\\\midrule
Euler & .00660 & .01567 & 24.32\% & 24.16\%\\
Heun & .00093 & .00972 & 24.92\% & 24.45\%\\
RK4 & .00081 & .00960 & 24.93\% & 24.46\%\\
Exponential & .59473 & .49878 & 0.00\% & 0.00\%\\\bottomrule
\end{tabular}
\end{table}

\subsubsection{Path-derived factorization separates field learning from solver accuracy}
\begin{figure}[!htbp]
\centering\includegraphics[width=\linewidth]{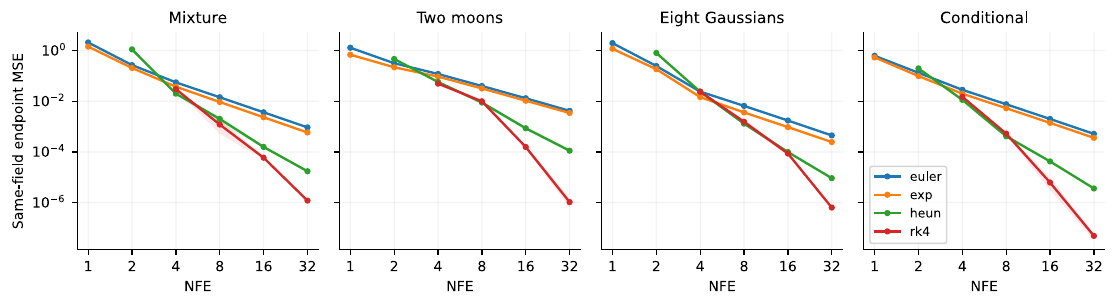}
\caption{Learned PathAffine, coupled squared discrepancy from its own 256-NFE RK4 reference. Same network and initial draws across solvers. Means and SDs across seeds use class averages within each seed. Heun and RK4 consume two and four evaluations per step.}\label{fig:trainedpath}
\end{figure}

PathAffine is not consistently more accurate than Linear in population-field MSE (five of twelve paired wins). Nevertheless, on the same learned PathAffine field, exponential integration improves coupled endpoint discrepancy relative to Euler in every one of 60 matched condition--seed--budget comparisons at 4, 8, 16 and 32 NFE. Here the 128-to-256-NFE RK4 refinement discrepancy is at most $7.22\times10^{-11}$ across the recorded PathAffine evaluations, supporting use of the numerical reference for these fields. At four NFE, mean solver discrepancy changes from $.05555$ to $.03740$, $.11897$ to $.09343$, $.02397$ to $.01454$, and $.02816$ to $.01977$ across tasks, respectively. Figure~\ref{fig:trainedpath} includes Heun and RK4 at the same actual velocity-evaluation budgets. This result mirrors the exact-field experiments without relying on access to exact population derivatives.

\begin{table}[!htbp]
\centering\small
\caption{Learned PathAffine distribution recovery at 8 NFE, mean SWD$^2$ over seeds (and classes within seed). Exponential improves over Euler in all four task means, but Heun is better than both.}\label{tab:trainedpathendpoint}
\begin{tabular}{@{}lrrr@{}}\toprule
Task & Euler & Exponential & Heun\\\midrule
Mixture & .03211 & .02860 & .02735\\
Moons & .01362 & .00872 & .00116\\
Eight & .00650 & .00376 & .00245\\
Conditional & .00787 & .00548 & .00113\\\bottomrule
\end{tabular}
\end{table}

The distribution comparison depends on sampling as well as integration. On the two-component mixture, RK4 with the exact field gives SWD$^2$ $.02759$ on the evaluation draws. Two independent target samples give $.00591$. This second number is a sampling reference, not a lower bound. Finite source draws can produce mode imbalance even with the exact field. Small differences in SWD$^2$ require caution.

\subsubsection{Oracle supervision changes functional allocation but need not improve learning}
\label{sec:trainedoracle}
\begin{figure}[!htbp]
\centering\includegraphics[width=\linewidth]{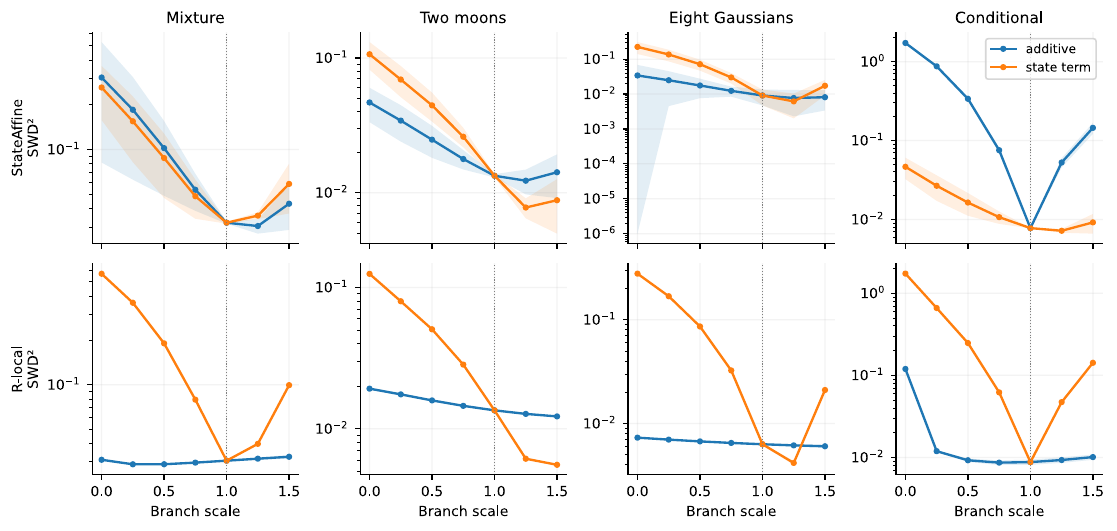}
\caption{Continuous branch attenuation for aggregate StateAffine (top) and R-local (bottom), Euler at eight NFE. Scale 1 gives the unmodified output. Scale 0 suppresses the specified term. Mean and SD across seeds with class averaging. Vertical axes are logarithmic. Bands are floored for visibility.}\label{fig:trainedbranch}
\end{figure}

For the state-affine velocity $a+ym$, we scale one evaluated contribution at a time by factors $0,.25,.5,.75,1,1.25,1.5$, leaving the other unchanged and using Euler at eight NFE. Figure~\ref{fig:trainedbranch} compares aggregate StateAffine with R-local. In the conditional task, removing the additive term increases StateAffine SWD$^2$ from $.00777$ to $1.72488$, whereas removing the state term gives $.04653$. For R-local, the corresponding baseline, no-additive and no-state errors are $.00877$, $.11955$ and $1.73673$. Removing the state contribution is more damaging than removing the additive contribution for R-local in all four task averages, but not for aggregate StateAffine. The Gaussian-mixture result shows a similar shift, while two moons and eight Gaussians already rely heavily on the state contribution under aggregate training. Thus supervision can reorganize functional reliance, without implying that the learned branches are uniquely identifiable from the aggregate objective or that the supervised network is uniformly more accurate. These are inference-time interventions on trained models, not retraining ablations or proofs of necessity.

\begin{figure}[!htbp]
\centering\includegraphics[width=\linewidth]{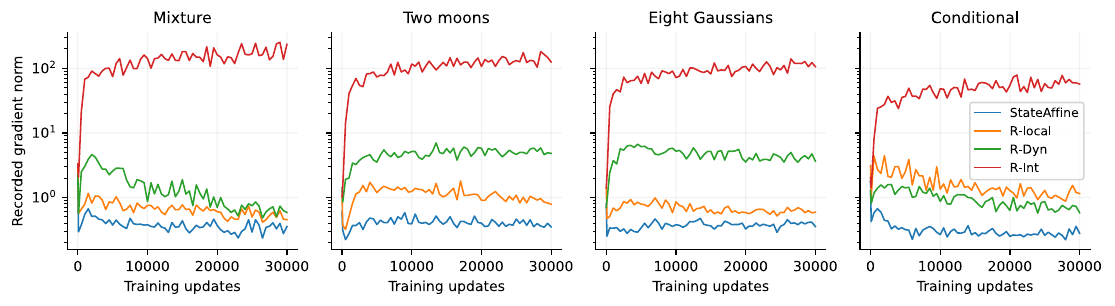}
\caption{Recorded total training-objective gradient norms, averaged over three runs, for state-affine aggregate and oracle-supervised models. Large R-Int norms are a diagnostic of the observed optimization difficulty, not a causal proof or a measurement of the aggregate-gradient component alone.}\label{fig:trainedgrads}
\end{figure}

\paragraph{Integration-aware supervision is difficult in the studied neural regime.} R-Int has substantially larger aggregate-field MSE than Linear in all twelve matched comparisons (Table~\ref{tab:trainedfield}). At the 256-NFE learned-field reference all nine unconditional R-Int models have at least one nonfinite generated sample. The three class-conditional models remain finite for both conditions. The reported distribution metrics are undefined for a run with any nonfinite sample, rather than computed on a filtered subset. This failure differs from the fixed-exact-field amplification in Table~\ref{tab:gensolvers}. Changing the solver cannot restore an accurate field that was not learned. The recorded training-gradient norms remain much larger for R-Int than StateAffine or R-local (Figure~\ref{fig:trainedgrads}). Averaging the logged updates strictly above 25000 gives R-Int norms of $192.84$, $140.97$, $115.51$, and $60.16$, compared with StateAffine norms $.35$, $.39$, $.40$, and $.28$. These observations motivate investigating the target scale, near-small-velocity allocation, regularization and auxiliary weighting. They do not establish a causal mechanism without independent target diagnostics and hyperparameter controls. Population compatibility of the oracle with aggregate regression is not a guarantee of finite-network optimization success. The present negative result is for the stated ridge and auxiliary weight. It is not a claim that integration-aware supervision cannot be learned.

\subsection{Learned generation across the four target laws}\label{app:trainedgen}

\begin{figure}[!htbp]
\centering\includegraphics[width=\linewidth]{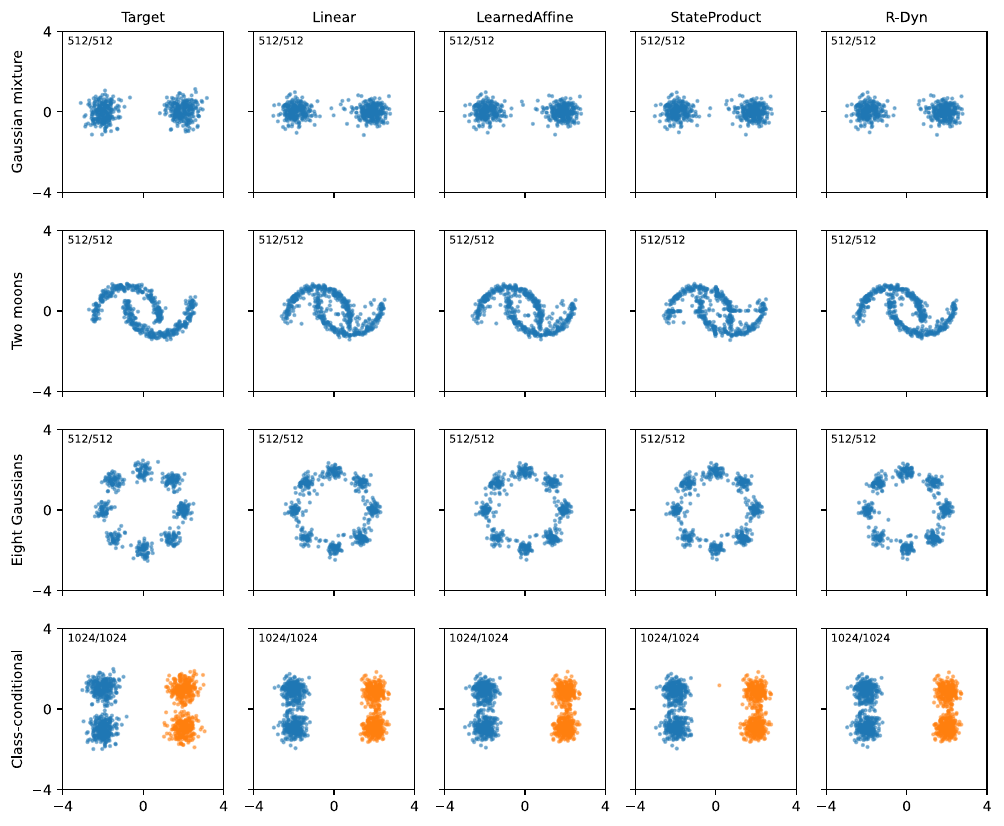}
\caption{Stored target and generated samples for seed 13 (Euler at 8 NFE). Columns show Linear, LearnedAffine, StateProduct and R-Dyn. Among R-local, R-Dyn and R-Int, R-Dyn has the lowest three-seed mean SWD$^2$ on three of four tasks at this budget. R-local leads these recipes on the Gaussian mixture. We selected the displayed example after comparing their means. All oracle outcomes are reported in Table~\ref{tab:trainedfield} and Appendix~\ref{app:trainedgen}. For each class/condition 512 points are stored. Labels in each panel report counts visible within $[-4,4]^2$ over the total stored points. Nonfinite or off-axis points are not shown and are not treated as successful samples. Conditional labels have distinct colors.}\label{fig:trainedsamples}
\end{figure}

\begin{figure}[!htbp]
\centering\includegraphics[width=.9\linewidth]{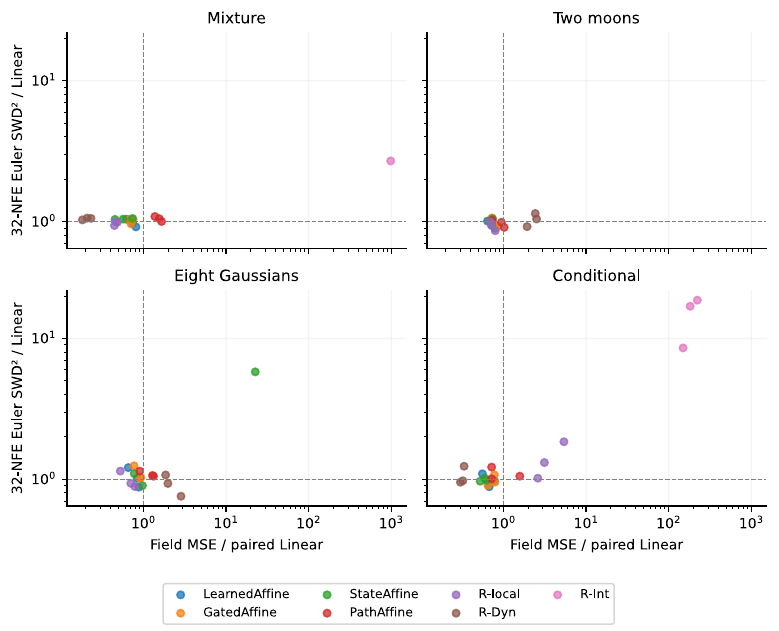}
\caption{Paired population-field and 32-NFE Euler SWD$^2$ ratios to Linear, for selected diagnostic interfaces. Each marker represents one seed. Only finite endpoint comparisons are plotted. Quadrants separate field and distribution improvement, and no association is interpreted as a causal result. R-Int has eight invalid unconditional seed endpoints at this NFE (see Table~\ref{tab:trainedeuler}).}\label{fig:trainedfieldendpoint}
\end{figure}

Table~\ref{tab:trainedeuler} requires every generated sample and the computed SWD$^2$ to be finite, for both classes when applicable. On eight Gaussians with eight Euler calls, R-Int produces finite coordinates for all three seeds, but the squared cost overflows for seed 13. The two finite costs are $5.654\times10^{15}$ and $15.20$. Their mean describes only those seeds. Comparisons with incomplete coverage are unsuitable for matched rankings. Figure~\ref{fig:trainedsamples} illustrates one seed, while Figure~\ref{fig:trainedfieldendpoint} compares paired errors across seeds.

\begin{table}[!htbp]
\centering\scriptsize
\caption{Euler SWD$^2$ at 8 and 32 calls. Means use only seeds with finite outputs and finite costs for every condition. Parentheses count eligible seeds out of three. A dash indicates no eligible seed.}\label{tab:trainedeuler}
\begin{adjustbox}{max width=\linewidth}
\begin{tabular}{@{}lrrrrrrrr@{}}\toprule
&\multicolumn{2}{c}{Mixture}&\multicolumn{2}{c}{Moons}&\multicolumn{2}{c}{Eight}&\multicolumn{2}{c}{Conditional}\\
\cmidrule(lr){2-3}\cmidrule(lr){4-5}\cmidrule(lr){6-7}\cmidrule(lr){8-9}
Model & 8 & 32 & 8 & 32 & 8 & 32 & 8 & 32\\\midrule
Linear & 0.02998 (3) & 0.02558 (3) & 0.01394 (3) & 0.0009171 (3) & 0.00652 (3) & 0.001925 (3) & 0.007811 (3) & 0.001334 (3)\\
Sum2 & 0.02995 (3) & 0.02603 (3) & 0.01369 (3) & 0.0009355 (3) & 0.006431 (3) & 0.001959 (3) & 0.007649 (3) & 0.001309 (3)\\
Sum3 & 0.02961 (3) & 0.02524 (3) & 0.01351 (3) & 0.0009208 (3) & 0.006532 (3) & 0.001941 (3) & 0.007717 (3) & 0.001294 (3)\\
Sum4 & 0.03139 (3) & 0.02622 (3) & 0.01439 (3) & 0.0009321 (3) & 0.006506 (3) & 0.001977 (3) & 0.007799 (3) & 0.001315 (3)\\
SiLUAdd & 0.0307 (3) & 0.02586 (3) & 0.01357 (3) & 0.000853 (3) & 0.006224 (3) & 0.001911 (3) & 0.007743 (3) & 0.001327 (3)\\
LearnedProduct & 0.03362 (3) & 0.02752 (3) & 0.01468 (3) & 0.00112 (3) & 0.006332 (3) & 0.001784 (3) & 0.007739 (3) & 0.001277 (3)\\
LearnedGate & 0.02502 (3) & 0.02422 (3) & 0.01393 (3) & 0.0008941 (3) & 0.006584 (3) & 0.002028 (3) & 0.007835 (3) & 0.001371 (3)\\
LearnedAffine & 0.02964 (3) & 0.025 (3) & 0.01369 (3) & 0.0008863 (3) & 0.006426 (3) & 0.001969 (3) & 0.007759 (3) & 0.001311 (3)\\
GatedAffine & 0.03079 (3) & 0.02586 (3) & 0.01395 (3) & 0.0008963 (3) & 0.006576 (3) & 0.002089 (3) & 0.007698 (3) & 0.001302 (3)\\
StateProduct & 0.03148 (3) & 0.02641 (3) & 0.01783 (3) & 0.003062 (3) & 0.006579 (3) & 0.001963 (3) & 0.007823 (3) & 0.006597 (3)\\
StateAffine & 0.03219 (3) & 0.02671 (3) & 0.01335 (3) & 0.0009126 (3) & 0.00908 (3) & 0.004443 (3) & 0.007774 (3) & 0.00132 (3)\\
PathAffine & 0.03211 (3) & 0.02677 (3) & 0.01362 (3) & 0.0008929 (3) & 0.006501 (3) & 0.002079 (3) & 0.007872 (3) & 0.001453 (3)\\
R-local & 0.03056 (3) & 0.02496 (3) & 0.0135 (3) & 0.0008552 (3) & 0.006307 (3) & 0.001875 (3) & 0.008769 (3) & 0.001842 (3)\\
R-Dyn & 0.03266 (3) & 0.02681 (3) & 0.01347 (3) & 0.0009455 (3) & 0.006052 (3) & 0.001737 (3) & 0.007794 (3) & 0.001401 (3)\\
R-Int & $8.315\!\times\!10^{17}$ (1) & 0.06839 (1) & $5.616\!\times\!10^{11}$ (2) & -- (0) & $2.827\!\times\!10^{15}$ (2) & -- (0) & 0.02406 (3) & 0.01988 (3)\\
\bottomrule\end{tabular}\end{adjustbox}
\end{table}

\begin{figure}[!htbp]
\centering\includegraphics[width=.8\linewidth]{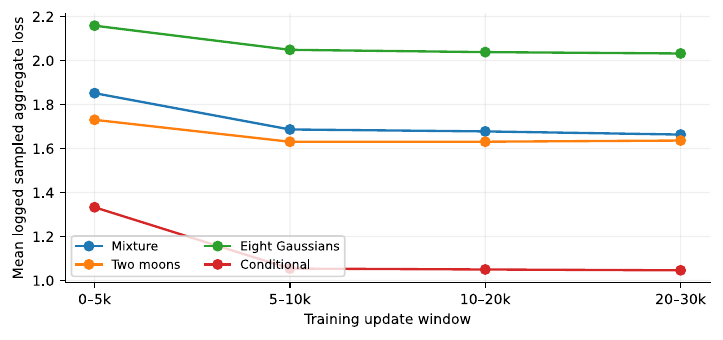}
\caption{Logged sampled aggregate losses, averaged over the 15 formulations, three seeds and recorded updates in each window. Loss changes are small after 10k, but sampled loss contains irreducible conditional variance and is not the exact population excess risk. This is not a separate 10k checkpoint evaluation or proof of convergence.}\label{fig:trainedloss}
\end{figure}
\FloatBarrier
\clearpage
\subsection{Matched heads and the choice of endpoint metric}\label{app:matchedplanar}
\paragraph{What changes when we replace a sum by an interaction?}
For planar generation we use the benchmark panel. We pair StateAffine with Sum2 and the two three-head interactions with Sum3. In each comparison the heads see the same inputs. The planar runs also match the initial trunk and first head within each task and seed (Appendix~\ref{sec:trainedgen}). We optimize each model end to end. Each comparison includes changes in the learned features. The frozen comparison in Appendix~\ref{app:refit} holds the representation fixed.

\begin{center}\small
\begin{tabular*}{.99\linewidth}{@{\extracolsep{\fill}}llrrrrrr@{}}\toprule
 & & \multicolumn{2}{c}{Field MSE} & \multicolumn{2}{c}{Euler SWD$^2$, 4 calls} & \multicolumn{2}{c}{Euler SWD$^2$, 32 calls}\\
\cmidrule(lr){3-4}\cmidrule(lr){5-6}\cmidrule(lr){7-8}
Interaction & Control & Wins & Change & Wins & Change & Wins & Change\\\midrule
\multicolumn{8}{l}{\emph{Planar generation, 12 task--seed pairs}}\\
StateAffine & Sum2 & 11 & $-30.60\%$ & 0 & $+3.86\%$ & 4 & $+1.92\%$\\
LearnedAffine & Sum3 & 12 & $-37.68\%$ & 6 & $-0.04\%$ & 8 & $-3.34\%$\\
GatedAffine & Sum3 & 12 & $-28.19\%$ & 6 & $-0.25\%$ & 5 & $+1.04\%$\\\midrule
\multicolumn{8}{l}{\emph{Synthetic restoration, 27 channel--seed pairs}}\\
StateAffine & Sum2 & 26 & $-36.01\%$ & 19 & $-0.75\%$ & 22 & $-3.21\%$\\
LearnedAffine & Sum3 & 24 & $-16.25\%$ & 13 & $+0.01\%$ & 15 & $-0.30\%$\\
GatedAffine & Sum3 & 26 & $-8.24\%$ & 15 & $-0.03\%$ & 21 & $-1.68\%$\\\bottomrule
\end{tabular*}
\end{center}
Wins count strictly lower error. Change is the median over pairs of $100(\text{interaction error}/\text{sum error}-1)$ in percent. We average classes or restoration panels within a pair before taking ratios. The nonfinite StateAffine clipping result counts as a loss with infinite cost at 32 calls. The median can conceal large losses. On the ring at seed 37, StateAffine has $20.87$ times the field MSE of Sum2.

\paragraph{Effect of the representation.}
On frozen planar trunks trained with Linear, refitting LearnedAffine beats a Linear refit in 0/12 held-out regression comparisons. On trunks trained with StateAffine it wins 10/12 (Table~\ref{tab:genfrozentrained}). Thus even the field advantage of a learned product depends on which features the head receives.

\paragraph{Does the ranking depend on what we score?}
For the ten interfaces of Figure~\ref{fig:comparison}c we correlate three-seed mean field MSE with two endpoint errors at 32 Euler calls. The first compares distributions by SWD$^2$. The second, $C_{32}$ in Appendix~\ref{sec:planarreversals}, compares each generated point to the endpoint from the same initial draw under the analytic field, integrated by 256-call RK4. Each row gives Spearman correlations, the range of mean SWD$^2$ over interfaces and two SWD$^2$ references on the same evaluation panel.

\begin{center}\small
\begin{tabular*}{.98\linewidth}{@{\extracolsep{\fill}}lrrcrr@{}}\toprule
Target & $\rho_{\mathrm{SWD}^2}$ & $\rho_{C_{32}}$ & Learned range & Analytic field & Target--target\\\midrule
Two modes & $-.224$ & $.394$ & $.02422$--$.02752$ & $.02759$ & $.00591$\\
Two moons & $.867$ & $.564$ & $.00085$--$.00306$ & $.00130$ & $.00086$\\
Ring & $-.406$ & $-.248$ & $.00178$--$.00209$ & $.00168$ & $.00258$\\
Class-conditional & $.394$ & $.915$ & $.00128$--$.00660$ & $.00081$ & $.00057$\\\midrule
Median & $.085$ & $.479$ & & & \\\bottomrule
\end{tabular*}
\end{center}
On two modes all ten learned means fall below the numerical analytic-field reference. Neither reference bounds empirical SWD$^2$ from below. Seed omission holds the draws and directions fixed. Appendix~\ref{app:panelranks} varies both across ten independent panels.

\paragraph{Two different questions.}
A map can send the same source points to different destinations while preserving the output law. For StateAffine versus Sum2 the coupled error favors StateAffine in 2/12 pairs at four calls and 8/12 at 32, compared with 0/12 and 4/12 for SWD$^2$. Neither comparison identifies the radius bias established for scale mixtures. Theorem~\ref{thm:readout} gives another way the two objectives can diverge. In a single update on shared features, adding a state product reduces paired squared error by $w(1-w)$ and increases squared marginal Wasserstein error by exactly the same amount. This example involves no accumulation of solver error.
\clearpage
\subsection{Selection on independent planar draws}\label{app:planarpanels}
\paragraph{Do the selected interfaces generalize to independent draws?}
We compare three ways to choose an interface for a given task and Euler budget. Each rule uses the same two training seeds on the benchmark panel. \emph{Endpoint} minimizes empirical SWD$^2$, \emph{Field} minimizes MSE against the analytic marginal velocity and \emph{Sampled} minimizes MSE against the sampled label $T-P$. We hold out each seed in $\{13,23,37\}$ in turn. We freeze all three choices before evaluating the held-out fit on any independent panel. The ten shared interfaces in Figure~\ref{fig:comparison}c exclude Sum4, absent from restoration, and StateAffine, nonfinite on clipping at 32 calls. The full planar set includes both.

\paragraph{What varies across panels?}
For each of ten panels we draw 4,096 Gaussian sources, 4,096 independent targets, 64 independent uniform unit directions and a separate set of 4,096 path probes per condition. We share these within a condition across all 36 fits and both budgets. Each budget starts at the source. Three unconditional tasks and the two classes of the conditional task give 50 evaluation sets in total. We keep the same 144 trained networks throughout.

\paragraph{Aggregation.}
We sort within each panel, average the two conditional classes equally and average scores across panels for each fit. For each fold let $e$ be this mean SWD$^2$ for Endpoint and $b$ the corresponding mean for the comparison rule. We report the median of $100(b/e-1)$ over the 12 task--seed folds. Positive excess favors Endpoint. Counts give Endpoint wins, ties and losses. The final columns give the range of each statistic over individual panels. Folds overlap and panels measure sampling variability for fixed weights.

\begin{center}\small
\begin{tabular*}{.99\linewidth}{@{\extracolsep{\fill}}rlrrrrrrr@{}}\toprule
& & & \multicolumn{2}{c}{Benchmark panel} & \multicolumn{2}{c}{Ten-panel means} & \multicolumn{2}{c}{Individual panels}\\
\cmidrule(lr){4-5}\cmidrule(lr){6-7}\cmidrule(lr){8-9}
Size & Rule & Calls & W/T/L & Excess (\%) & W/T/L & Excess (\%) & Wins & Excess (\%)\\\midrule
10 & Field & 4 & 11/1/0 & $3.51$ & 10/1/1 & $3.86$ & 9--11 & $2.96$ to $4.96$\\
10 & Field & 32 & 5/2/5 & $0.00$ & 5/2/5 & $0.00$ & 3--7 & $-3.85$ to $2.44$\\
10 & Sampled & 4 & 10/0/2 & $8.49$ & 10/0/2 & $9.52$ & 10--11 & $6.43$ to $10.89$\\
10 & Sampled & 32 & 8/1/3 & $2.49$ & 7/1/4 & $0.70$ & 5--10 & $-0.67$ to $5.39$\\
\midrule
12 & Field & 4 & 11/0/1 & $3.37$ & 10/0/2 & $4.77$ & 9--11 & $2.61$ to $5.52$\\
12 & Field & 32 & 6/0/6 & $1.21$ & 5/0/7 & $-0.54$ & 2--8 & $-5.66$ to $2.87$\\
12 & Sampled & 4 & 10/0/2 & $8.49$ & 10/0/2 & $9.52$ & 10--11 & $6.43$ to $10.89$\\
12 & Sampled & 32 & 8/1/3 & $2.49$ & 7/1/4 & $0.92$ & 5--10 & $-0.67$ to $5.39$\\
\bottomrule
\end{tabular*}
\end{center}

\paragraph{Which choices account for the four-call effect?}
The table gives every held-out comparison of Endpoint and Field for the ten shared interfaces. The two score columns report ten-panel means. The last column counts individual panels on which Endpoint wins strictly.

\begin{center}\small
\begin{tabular*}{.99\linewidth}{@{\extracolsep{\fill}}lrllrrrr@{}}\toprule
& & \multicolumn{2}{c}{Selected interface} & \multicolumn{2}{c}{Held-out SWD$^2$} & &\\
\cmidrule(lr){3-4}\cmidrule(lr){5-6}
Task & Seed & Endpoint & Field & Endpoint & Field & Excess (\%) & Wins\\\midrule
Two modes & 13 & LearnedGate & LearnedAffine & $.042761$ & $.059720$ & $39.66$ & 10\\
 & 23 & LearnedGate & StateProduct & $.041712$ & $.062484$ & $49.80$ & 10\\
 & 37 & LearnedGate & StateProduct & $.042794$ & $.060060$ & $40.35$ & 10\\
\addlinespace[2pt]
Two moons & 13 & Sum2 & LearnedAffine & $.084151$ & $.084066$ & $-0.10$ & 3\\
 & 23 & Sum3 & LearnedAffine & $.082812$ & $.085347$ & $3.06$ & 10\\
 & 37 & PathAffine & LearnedAffine & $.083108$ & $.086054$ & $3.54$ & 10\\
\addlinespace[2pt]
Ring & 13 & PathAffine & LearnedAffine & $.019538$ & $.020683$ & $5.86$ & 10\\
 & 23 & PathAffine & LearnedAffine & $.019513$ & $.021500$ & $10.18$ & 10\\
 & 37 & PathAffine & LearnedAffine & $.020343$ & $.021194$ & $4.18$ & 9\\
\addlinespace[2pt]
Conditional & 13 & Sum2 & LearnedAffine & $.026079$ & $.026109$ & $0.11$ & 6\\
 & 23 & GatedAffine & GatedAffine & $.026651$ & $.026651$ & $0.00$ & 0\\
 & 37 & Sum2 & LearnedAffine & $.025873$ & $.026439$ & $2.19$ & 10\\
\bottomrule
\end{tabular*}
\end{center}

At four calls the median excess ranges from $.11\%$ on the conditional task to $40.35\%$ on two modes. Both rules choose GatedAffine in the tied fold. The only loss occurs on two moons at seed 13. At 32 calls Field wins all three folds on two modes and Endpoint wins all three on the ring. A pooled median of zero can therefore mask systematic differences between tasks.
\clearpage

\subsection{Matched readouts and rank agreement across panels}\label{app:panelranks}
\paragraph{Does better velocity prediction translate into better transport?}
Each interaction and its additive control share the inputs, number of heads and initial trunk. Both networks train end to end. We compare their ten-panel means within each of 12 task--seed pairs. Wins count strictly lower error for the interaction. Changes give the median of $100(\text{interaction error}/\text{control error}-1)$. The SWD$^2$ range gives the smallest and largest win counts across individual panels. The last column counts pairs in which field MSE falls and SWD$^2$ rises.
\begin{center}\small
\begin{tabular*}{.99\linewidth}{@{\extracolsep{\fill}}llrrrrrrrr@{}}\toprule
& & & \multicolumn{2}{c}{Field MSE} & \multicolumn{3}{c}{Euler SWD$^2$} & $C_N$ & Field $\downarrow$\\
\cmidrule(lr){4-5}\cmidrule(lr){6-8}
Interaction & Control & $N$ & Wins & $\Delta$ (\%) & Wins & $\Delta$ (\%) & Range & Wins & SWD$^2$ $\uparrow$\\\midrule
StateAffine & Sum2 & 4 & 11 & $-32.86$ & 1 & $3.42$ & 0--2 & 2 & 10\\
 &  & 32 & 11 & $-32.86$ & 6 & $0.17$ & 5--8 & 10 & 5\\
\addlinespace[2pt]
LearnedAffine & Sum3 & 4 & 12 & $-37.63$ & 6 & $-0.29$ & 4--7 & 6 & 6\\
 &  & 32 & 12 & $-37.63$ & 4 & $1.57$ & 4--7 & 8 & 8\\
\addlinespace[2pt]
GatedAffine & Sum3 & 4 & 12 & $-31.54$ & 7 & $-0.40$ & 5--7 & 7 & 5\\
 &  & 32 & 12 & $-31.54$ & 7 & $-0.49$ & 5--8 & 7 & 5\\
\bottomrule
\end{tabular*}
\end{center}

At four calls StateAffine improves on Sum2 in field MSE in 11 pairs, yet improves SWD$^2$ in just one. At 32 calls it wins six comparisons on SWD$^2$ and ten on $C_N$, the squared error against a 256-call RK4 integration of the analytic field from the same source. The distinction matters even when a readout always improves the field. At 32 calls LearnedAffine beats Sum3 on the field in all 12 pairs, on the coupled map in eight and on SWD$^2$ in four.

\paragraph{How often does a larger budget reverse the comparison?}
Require a lower field MSE, a loss on SWD$^2$ by more than $1\%$ at four calls and a win by more than $1\%$ at 32, relative to the same sum. This occurs in four pairs for StateAffine and two each for LearnedAffine and GatedAffine. For LearnedAffine the benchmark panel alone gives four such pairs.

\paragraph{How much do the field and endpoint samples affect ranks?}
Within each task we rank the interfaces by their three-seed mean errors and compute Spearman's $\rho$ against field MSE. The first three columns of correlations use SWD$^2$. \emph{Benchmark} uses the benchmark panel for both scores. \emph{Fixed field} pairs its field MSE with ten-panel endpoint means. \emph{Both} uses ten-panel means for both scores, as in Figure~\ref{fig:comparison}c. The range uses each independent panel separately for both scores. The last column replaces SWD$^2$ with $C_N$ and uses ten-panel means. Summary rows take the median over tasks.

\begin{center}\small
\begin{tabular*}{.99\linewidth}{@{\extracolsep{\fill}}rlrrrrrr@{}}\toprule
& & & \multicolumn{4}{c}{Field MSE versus SWD$^2$} & Versus $C_N$\\
\cmidrule(lr){4-7}
Size & Task & $N$ & Benchmark & Fixed field & Both & Panel range & Both\\\midrule
10 & Two modes & 4 & $-.139$ & $-.321$ & $-.358$ & $-.903$ to $.030$ & $-.345$\\
10 & Two moons & 4 & $-.030$ & $.030$ & $.030$ & $-.103$ to $.030$ & $-.042$\\
10 & Ring & 4 & $-.018$ & $.079$ & $.176$ & $-.006$ to $.261$ & $.236$\\
10 & Conditional & 4 & $.539$ & $.612$ & $.600$ & $.467$ to $.636$ & $.624$\\
10 & \textbf{Median} & 4 & $-.024$ & $.055$ & $.103$ & $.012$ to $.127$ & $.097$\\
\addlinespace[3pt]
10 & Two modes & 32 & $-.224$ & $.212$ & $.321$ & $-.127$ to $.455$ & $.285$\\
10 & Two moons & 32 & $.867$ & $.442$ & $.442$ & $.370$ to $.782$ & $.491$\\
10 & Ring & 32 & $-.406$ & $-.042$ & $-.067$ & $-.552$ to $.321$ & $-.467$\\
10 & Conditional & 32 & $.394$ & $.527$ & $.539$ & $.152$ to $.867$ & $.879$\\
10 & \textbf{Median} & 32 & $.085$ & $.327$ & $.382$ & $.091$ to $.448$ & $.388$\\
\midrule
12 & \textbf{Median} & 4 & $.112$ & $.140$ & $.168$ & $.129$ to $.192$ & $.154$\\
\addlinespace[3pt]
12 & \textbf{Median} & 32 & $.206$ & $.448$ & $.441$ & $.126$ to $.577$ & $.552$\\
\bottomrule
\end{tabular*}
\end{center}

\paragraph{Interpreting the median.}
At 32 calls the median rank correlation for the ten shared interfaces rises from $.085$ to $.327$ when only the endpoint scores change and to $.382$ when field probes also change. The coupled and distributional medians then differ by only $.006$. They can still disagree within a task. On the ring the correlations are $-.467$ and $-.067$, respectively. Selection depends on the errors of the two chosen fits, whereas a rank correlation gives all interfaces a role.
\clearpage

\subsection{Planar scores across ten independent panels}\label{app:panelmeans}
Each entry averages three training seeds and ten independent evaluation panels, weighting the two classes equally for the conditional task. Field MSE compares the learned velocity with the exact marginal field at independent path probes. The other columns give empirical SWD$^2$ at 4 and 32 uniform Euler calls. Bold marks the lowest unrounded mean in a column. These means describe all fits. Appendix~\ref{app:planarpanels} evaluates choices made without the held-out seed or any of these panels.

\begin{center}\small
\begin{tabular*}{.99\linewidth}{@{\extracolsep{\fill}}lrrrrrr@{}}\toprule
 & \multicolumn{3}{c}{Two modes} & \multicolumn{3}{c}{Two moons}\\
\cmidrule(lr){2-4}\cmidrule(lr){5-7}
Interface & Field MSE & SWD$^2$ (4) & SWD$^2$ (32) & Field MSE & SWD$^2$ (4) & SWD$^2$ (32)\\\midrule
Linear & $.000390$ & $.059891$ & $\mathbf{.019652}$ & $.003727$ & $.082549$ & $.002900$\\
Sum2 & $.000378$ & $.059829$ & $.019731$ & $.003862$ & $.081944$ & $.002885$\\
Sum3 & $.000422$ & $.059574$ & $.019844$ & $.004303$ & $.081420$ & $.002802$\\
Sum4 & $.000403$ & $.060036$ & $.019936$ & $.004613$ & $.085144$ & $.002929$\\
SiLUAdd & $.000326$ & $.059537$ & $.020011$ & $.002936$ & $.083814$ & $.002822$\\
LearnedProduct & $.000416$ & $.061352$ & $.020493$ & $.003864$ & $.086975$ & $.003063$\\
LearnedGate & $.022505$ & $\mathbf{.042422}$ & $.020645$ & $.003420$ & $.083487$ & $.002952$\\
LearnedAffine & $.000293$ & $.060204$ & $.020064$ & $\mathbf{.002474}$ & $.085156$ & $.002826$\\
GatedAffine & $.000295$ & $.059261$ & $.020139$ & $.002753$ & $.085826$ & $.002848$\\
StateProduct & $.000247$ & $.061772$ & $.020026$ & $.010715$ & $.091111$ & $.005204$\\
StateAffine & $\mathbf{.000225}$ & $.062476$ & $.020116$ & $.002565$ & $.085725$ & $\mathbf{.002728}$\\
PathAffine & $.000632$ & $.060091$ & $.020336$ & $.003190$ & $\mathbf{.081299}$ & $.002889$\\
\bottomrule
\end{tabular*}
\end{center}

\begin{center}\small
\begin{tabular*}{.99\linewidth}{@{\extracolsep{\fill}}lrrrrrr@{}}\toprule
 & \multicolumn{3}{c}{Ring} & \multicolumn{3}{c}{Conditional}\\
\cmidrule(lr){2-4}\cmidrule(lr){5-7}
Interface & Field MSE & SWD$^2$ (4) & SWD$^2$ (32) & Field MSE & SWD$^2$ (4) & SWD$^2$ (32)\\\midrule
Linear & $.002108$ & $.021787$ & $.003803$ & $.000436$ & $.026635$ & $.001604$\\
Sum2 & $.002199$ & $.021876$ & $.003859$ & $.000383$ & $\mathbf{.025861}$ & $.001605$\\
Sum3 & $.002534$ & $.021733$ & $.003894$ & $.000423$ & $.026151$ & $.001613$\\
Sum4 & $.002901$ & $.021592$ & $.003896$ & $.000471$ & $.026049$ & $.001624$\\
SiLUAdd & $.001963$ & $.021633$ & $.003996$ & $.000309$ & $.026071$ & $.001616$\\
LearnedProduct & $.002299$ & $.021772$ & $.003883$ & $.000453$ & $.026090$ & $.001615$\\
LearnedGate & $.001900$ & $.021018$ & $.003889$ & $.001320$ & $.026687$ & $.001712$\\
LearnedAffine & $\mathbf{.001694}$ & $.021126$ & $.003959$ & $.000286$ & $.026335$ & $.001606$\\
GatedAffine & $.001787$ & $.021020$ & $\mathbf{.003783}$ & $.000317$ & $.026028$ & $.001598$\\
StateProduct & $.001951$ & $.022870$ & $.003879$ & $.012378$ & $.027016$ & $.009087$\\
StateAffine & $.018798$ & $.024533$ & $.006713$ & $\mathbf{.000249}$ & $.026277$ & $\mathbf{.001594}$\\
PathAffine & $.002361$ & $\mathbf{.019798}$ & $.003830$ & $.000419$ & $.026228$ & $.001611$\\
\bottomrule
\end{tabular*}
\end{center}

\paragraph{Scale of the empirical score.}
In each panel we compare the same targets with samples generated by integrating the analytic field (256 calls, RK4) and with a second independent target sample of size 4,096. We use the same 64 directions for all comparisons. The learned range spans the 12 interface means above at 32 calls.

\begin{center}\small
\begin{tabular*}{.99\linewidth}{@{\extracolsep{\fill}}lrrr@{}}\toprule
Task & Learned range & Analytic field & Target--target\\\midrule
Two modes & $.019652$ to $.020645$ & $.020871$ & $.024499$\\
Two moons & $.002728$ to $.005204$ & $.001471$ & $.001201$\\
Ring & $.003783$ to $.006713$ & $.003624$ & $.004155$\\
Conditional & $.001594$ to $.009087$ & $.001245$ & $.000950$\\
\bottomrule
\end{tabular*}
\end{center}

LearnedAffine gives the lowest mean field error for the two-moons and ring targets. PathAffine has the lowest four-call SWD$^2$ on both. At 32 calls StateAffine leads on two moons and GatedAffine on the ring. These task means use every seed, so the best mean here need not coincide with a selection in Appendix~\ref{app:planarpanels}.

The target--target score is positive even when both samples follow the same law. Both reference scores depend on finite samples. We use them to interpret small differences and keep the original SWD$^2$ values for all comparisons.
\clearpage
\subsection{Sensitivity of planar selection}\label{app:planarstability}
\paragraph{Does one target account for the gain?}
For the ten shared interfaces we omit one task at a time from the summary in Appendix~\ref{app:planarpanels}. Selection is task-specific, so the other choices stay fixed. W/T/L counts wins, ties and losses for endpoint selection against field selection. Excess is the median percentage increase in held-out SWD$^2$ from using field MSE. We average the ten test scores for each choice before taking ratios.
\begin{center}\small
\begin{tabular*}{.98\linewidth}{@{\extracolsep{\fill}}lrrrr@{}}\toprule
& \multicolumn{2}{c}{Four Euler calls} & \multicolumn{2}{c}{32 Euler calls}\\
\cmidrule(lr){2-3}\cmidrule(lr){4-5}
Omitted task & W/T/L & Excess & W/T/L & Excess\\\midrule
None & 10/1/1 & $3.86\%$ & 5/2/5 & $0.00\%$\\
Two modes & 7/1/1 & $3.06\%$ & 5/2/2 & $0.12\%$\\
Two moons & 8/1/0 & $5.86\%$ & 4/1/4 & $0.00\%$\\
Ring & 7/1/1 & $3.06\%$ & 2/2/5 & $-0.45\%$\\
Conditional & 8/0/1 & $5.86\%$ & 4/1/4 & $0.00\%$\\
\bottomrule
\end{tabular*}
\end{center}

Even without the two-mode mixture, where the four-call median excess reaches $40.35\%$, endpoint selection wins seven of nine folds. At 32 calls, omitting the ring or the two-mode mixture gives opposite signs.

\paragraph{Does one interface account for the gain?}
We remove the named candidate and repeat both four-call selections using only the original two selection seeds and benchmark panel. We score each choice on the held-out seed and ten test panels. Distinct gives the median excess over folds in which the choices differ.
\begin{center}\small
\begin{tabular*}{.98\linewidth}{@{\extracolsep{\fill}}lrrrrrr@{}}\toprule
 & \multicolumn{3}{c}{Ten shared interfaces} & \multicolumn{3}{c}{All 12 interfaces}\\
\cmidrule(lr){2-4}\cmidrule(lr){5-7}
Omitted interface & W/T/L & Excess & Distinct & W/T/L & Excess & Distinct\\\midrule
None & 10/1/1 & $3.86\%$ & $4.18\%$ & 10/0/2 & $4.77\%$ & $4.77\%$\\
\midrule
GatedAffine & 10/0/2 & $3.86\%$ & $3.86\%$ & 10/0/2 & $4.77\%$ & $4.77\%$\\
LearnedAffine & 10/1/1 & $4.42\%$ & $5.54\%$ & 11/0/1 & $5.45\%$ & $5.45\%$\\
LearnedGate & 8/1/3 & $1.78\%$ & $2.19\%$ & 9/0/3 & $2.24\%$ & $2.24\%$\\
LearnedProduct & 10/1/1 & $3.86\%$ & $4.18\%$ & 10/0/2 & $4.77\%$ & $4.77\%$\\
Linear & 10/1/1 & $3.86\%$ & $4.18\%$ & 10/0/2 & $4.77\%$ & $4.77\%$\\
PathAffine & 7/2/3 & $1.15\%$ & $2.63\%$ & 7/1/4 & $0.96\%$ & $1.03\%$\\
SiLUAdd & 10/1/1 & $3.86\%$ & $4.18\%$ & 10/0/2 & $4.77\%$ & $4.77\%$\\
StateProduct & 10/1/1 & $3.86\%$ & $4.18\%$ & 10/0/2 & $4.77\%$ & $4.77\%$\\
Sum2 & 8/1/3 & $3.86\%$ & $4.18\%$ & 9/0/3 & $4.77\%$ & $4.77\%$\\
Sum3 & 10/1/1 & $4.44\%$ & $4.69\%$ & 10/0/2 & $4.77\%$ & $4.77\%$\\
\midrule
Sum4 & -- & -- & -- & 10/0/2 & $4.77\%$ & $4.77\%$\\
StateAffine & -- & -- & -- & 10/1/1 & $3.86\%$ & $4.18\%$\\
\bottomrule
\end{tabular*}
\end{center}

Removing PathAffine reduces the four-call excess most. It remains positive under every single omission. Removing StateProduct leaves the median unchanged in both sets. These omissions test sensitivity using the same fits.

\paragraph{What if the budget changes after selection?}
Keep the two four-call choices from the shared set and evaluate both at 32 calls. The endpoint rule goes from 10/1/1 to 5/1/6, with median excess changing from $3.86\%$ to $-.59\%$. In six folds the field choice has lower test field MSE, loses by over $1\%$ at four calls and wins by over $1\%$ at 32, using the endpoint choice as denominator. These are all three two-mode seeds, seeds 23 and 37 on two moons and seed 37 on the conditional task. No fold reverses in the opposite direction at this margin. On the ring, PathAffine beats LearnedAffine at both budgets for every seed.

The magnitudes vary across tasks. On two modes all three folds select LearnedGate by endpoint error. Relative to the field choice its median field MSE ratio is $84.26$, while the median SWD$^2$ ratio is $.713$ at four calls and $1.036$ at 32. The corresponding ratios on the ring are $1.316$, $.945$ and $.963$.

Table~\ref{tab:symmetric} counts all eligible comparisons against a common baseline. Here each rule selects one candidate per fold. A reversal between the two selected candidates can affect deployment even when few candidates reverse against Linear. The folds share selection seeds and test panels within each task.
\clearpage

\section{Synthetic conditional restoration}\label{app:native}
\noindent The synthetic scores in Table~\ref{tab:main_interfaces} and Section~\ref{sec:two} use three panels and 4,096 draws per observation. Appendix~\ref{app:draws} gives the scoring rule, all budgets and the numerical failure under clipping. The single-panel benchmark below covers more budgets. The paired interventions in Appendix~\ref{sec:checksyn} use the first 64 draws on the three panels.
\subsection{Clean data, channel operators and calibration}\label{app:channels}
Table~\ref{tab:laws} describes nine conditional laws of $S$ given $X$ through a single prior and nine ways to generate $X$ from $S$. The model sees $X$. The mixture label, random gains, filters and impulse indicator are latent. A separate model is fit for each channel, so the channel family is fixed within a run.
\paragraph{Prior and power.} Set $a_i=-1+2(i-1)/7$ for $i=1,\ldots,8$. Choose one component for the entire vector with equal probabilities. Conditional on the component, draw independent Gaussian coordinates with respective (mean, standard deviation) pairs $(.8+.2a_i,\ .8+.1a_i),\quad (-.8-.2a_i,\ .9-.1a_i)$.
Write $m_i=\E S_i^2$, $\bar m=\sum_i m_i/8$ and $P=.25$. In each channel the mean distortion per coordinate is $P$. This is distinct from the independent source perturbation $.487Z$ used in the restoration path.
\paragraph{Fixed gains.} For additive, mixed and gain-dominant corruption use $f=1,.5,.1$ respectively. The $i$th diagonal entry of $D_f$ is $1-\sqrt{P(1-f)/m_i}$. With independent Gaussian noise of variance $Pf$ the expected squared error is $P$ on each coordinate. In particular $D_1=I$.
\paragraph{Hidden operators.} For random gain, convolution and noisy convolution use $f=.1,0,.5$ respectively. For a bank of eight raw perturbations $L_j$ and uniform index $J$, form the matrices
\[
  A_j(f)=I+\left(\frac{8P(1-f)}{\E_{J,S}\|L_JS\|^2}\right)^{1/2}L_j .
\]
Random gain uses negative diagonal entries sampled independently from $[-1,-.25]$ with a uniform law. For convolution, the only nonzero entries of $L_j$ lie on subdiagonals $k=1,\ldots,5$. Subdiagonal $k$ has a shared value $e^{-(k-1)/2}\xi_{jk}$ with independent standard normal $\xi_{jk}$. Thus $H_j=A_j(0)$ and $\widetilde H_j=A_j(.5)$ use the same tap patterns at different scales. Each bank uses generator seed 20261202. The independent noise term has covariance $PfI$.
\paragraph{Erasure, impulses and clipping.} For erasure, each mask entry independently vanishes with probability $P/\bar m$. Exact zeros identify the erased coordinates almost surely. For impulsive noise, one variance is drawn per vector, with $.9(.05)+.1(2.05)=P$. For clipping, choose the positive threshold $c$ solving $\sum_i\E[(|S_i|-c)_+^2]/8=P$ by bisection. The conditional reference accounts for the Gaussian tails at both saturation values.
\paragraph{Conditional comparisons.} We draw from the posterior given each observation, using full covariance matrices for convolution and integrating over the hidden operators. Conditional on a noiseless filter, the inverse is deterministic. For projection direction $\theta$, sort the projected model and reference draws separately and average squared differences at matching ranks. Averaging over projections and observations gives the empirical conditional SWD$^2$ used for model selection.
\subsection{Training and conditional evaluation}\label{app:trainedrestoration}
\paragraph{Shared training protocol.} The $9\times15\times3=405$ fits use the channels of Table~\ref{tab:laws}, the 15 synthetic recipes on p.~\pageref{app:inventory} and three training seeds. Conditional expectations use the channel posterior, with numerical integration where needed. CFM uses $Y_t=(1-t)S+t(X+.487Z)$, reverse integration and minimum training time $.03$. The common trunk has width 256 and depth 4, with 50,000 updates, batch size 4,096, Adam learning rate $.0003$ and EMA decay $.999$ for all 15 interfaces. The main field probe uses 4,096 draws. The single-panel benchmark uses 64 observations, 64 conditional draws per observation and 32 projections, with paired observation-Gaussian initialization. Conditional SWD$^2$ estimates a projected discrepancy between distributions. Its sampling variability may mask small differences between fields. Uniform Euler and Euler with a fixed final step use different grids for multiple calls and agree for one call (Appendix~\ref{app:ranks}). The primary Euler comparisons use standard spacing. Appendix~\ref{app:solvertransfer} compares midpoint at the same call counts. All exponential steps cap the multiplier magnitude at 20. Safeguarded variants additionally bound $h|m|$ by $\rho\in\{.5,1,2,3\}$.

\paragraph{Scores and initialization.}
The field score averages squared error per coordinate relative to the conditional velocity at an independent training-path draw, with $t$ uniform on $[.03,1]$. For each observation and each of 32 unit directions, the conditional SWD$^2$ score averages squared differences of the sorted projections of 64 predicted and 64 independent reference samples. We average over directions and observations. The energy score uses the same samples in their original order. Writing $P_i$ for a prediction and $S_i$ for the independent target, its estimator per observation is
\[
\frac{1}{64}\sum_{i=1}^{64}\|P_i-S_i\|
-\frac{1}{64}\sum_{j=1}^{32}\|P_{2j}-P_{2j-1}\| .
\]
It uses disjoint pairs in the second term. We minimize both scores. The synthetic model takes $y,x,t$ and sine and cosine features of $\pi t$ and $2\pi t$ as inputs. Its second and third linear outputs start at zero except for the third bias of LearnedAffine, initialized to one. This allows the second branch of $a+bc$ to receive a gradient immediately.

\paragraph{What additive controls hold fixed.}
Consider $K$ affine heads on the same hidden vector $z$ whose outputs enter only through their sum. Write $W_j$ for each weight matrix including its bias, with a constant entry appended to $z$. At fixed trunk parameters the predictor depends on $W=\sum_j W_j$. The gradient with respect to each $W_j$ equals the gradient with respect to $W$. The synthetic optimizer uses independent Adam moments, initialized at zero, with common hyperparameters and no weight decay. All $K$ head updates are therefore identical at every iteration in exact arithmetic. If each update is $-\eta A_n$, the change in $W$ is $-K\eta A_n$. For Sum3 the effective step on the aggregate output matrix is three times that of a single head with the same gradient history. The trunk gradient still depends on the current sum, so separate training runs may follow different trajectories. Comparing Sum3 with DualAffine matches the number of active heads while allowing differences in the feature representation and optimization. The frozen-feature fits in Appendix~\ref{app:mechanisms} separate readout capacity from joint training.

\paragraph{Mechanistic measurements.} The separate mechanistic probe uses 256 draws, with smaller gradient and exact spatial-Jacobian probes (four and eight examples, respectively) and eight sampled output coordinates for the empirical NTK. Spatial geometry is evaluated at five path times and selected rollout times; the material acceleration diagnostic is the squared norm of $\partial_t v+J_vv$, not MSE to a reference acceleration. Training geometry uses raw weights. Field and transport diagnostics use EMA weights. Training geometry is sampled at initialization and at 1,000, 5,000, 10,000, 20,000, 30,000 and 50,000 updates where available. Branch intervention scales additive contributions or full reference products by $0,.25,.5,.75,1,1.25,1.5$ at eight Euler evaluations, with the fitted weights held fixed. The diagnostic integration uses 16 observations, 16 conditional draws and 32 projections. The reference uses 32 four-stage RK4 steps up to $t=.03$ and one final Euler step, totaling 129 calls; refinement compares 65 to 129 calls. StateProduct has maximum reference refinement MSE $.00159$, versus $1.15\times10^{-6}$ for DualAffine and $1.21\times10^{-8}$ for Linear, so its reference is less reliable. Perturbation probes compare common-input runs with relative perturbations $10^{-4}$ to $10^{-1}$ and 32 Euler evaluations. Frozen fits use 4096 training and 1024 held-out draws with a bias-augmented frozen width-256 trunk. Linear-in-head fitting uses double-precision SVD least squares (relative cutoff $10^{-9}$); nonlinear heads use two 3000-update Adam restarts selected on fitting loss. The frozen-feature study tests 12 interfaces on random, Linear and StateAffine trunks with 27 task--seed cells per trunk type. No head refit is counted as an independent full-network training run.

\paragraph{Evaluation scope.} On the single 64-draw benchmark panel, all 405 models have finite field and endpoint scores at the training distortion. See Appendix~\ref{app:drawfailure} for the distinct 4,096-draw evaluation. The severity sweep changes the channel while keeping the fitted model fixed. Appendix~\ref{app:mechanisms} tests how the feature representation affects comparisons.

\subsection{Solver queries, endpoint objectives and single-call substitutions}\label{sec:checksyn}

\paragraph{Paired evaluation.}
We compare Linear, Sum3, StateAffine, DualAffine and LearnedAffine on all nine channels and three training seeds. This intervention study uses 135 fixed networks. Appendix~\ref{app:draws} compares all 405 fits without the intervention. We use three evaluation panels, indexed by 0, 1 and 2, independent of one another and of the main benchmark panel. For each channel, a panel contains 64 observations, the first 64 draws per observation and 32 projection directions shared across all networks. We hold initial noise and reference samples fixed across solvers and interventions. Each panel also has a separate 4,096-draw field probe. Unless we reserve panels for selection, we average the three scores before comparing checkpoints. The counts describe matched comparisons with shared draws.

\paragraph{Two calls.}
For an output $U$ initialized independently of the clean target given $X$, we integrate paired loss over that target. Its per-coordinate value given $X,U$ is
\[
  d^{-1}\big(\|U-\mu_X\|^2+\mathrm{tr}\,\Cov(S\mid X)\big),
  \qquad \mu_X=\E[S\mid X].
\]
We compare this loss and empirical conditional SWD$^2$ on the same outputs. Replacing the first velocity by $Y-\mu_X$ moves the second query to $(Y+\mu_X)/2$, where we evaluate the learned field again. In Eq.~\eqref{eq:pairdiff} the cross term then vanishes. The mean paired penalty for midpoint is $.08286$ per coordinate, close to $.08267$ with both calls learned. Relative to each solver's learned run, the substitution improves paired MSE in 121/135 Euler and 117/135 midpoint cases, but SWD$^2$ in only 44 and 36.

At two calls the main benchmark panel favors midpoint on SWD$^2$ in all 135 of these models. On the three independent panels the learned midpoint wins in 120, 133 and 120 cases separately. All changes of winner occur on noiseless convolution, where the average midpoint minus Euler gap is $+.00170$ with both calls learned and $-.00078$ with the mean substitution. This small gap changes sign across panels under both treatments. Table~\ref{tab:jointobjective} averages panels. With 4,096 draws per observation the learned midpoint wins all 135 SWD$^2$ comparisons, with no change to the fitted fields.

\begin{table}[!htbp]
\centering\small
\caption{Two calls on the first 64 draws for 135 checkpoints. Paired MSE integrates over the conditional target. Lower is better for both metrics. Wins count strict midpoint improvements after averaging three evaluation panels per checkpoint. The conditional-mean row recomputes call two with $E_1=\mu_c$.}\label{tab:jointobjective}
\begin{tabular}{@{}llrrr@{}}\toprule
First estimate & Metric & Euler & Midpoint & Wins\\\midrule
Learned & SWD$^2$ & .04135 & .01655 & 120\\
 & Paired MSE & .15258 & .23525 & 0\\
Conditional mean & SWD$^2$ & .04183 & .01668 & 135\\
 & Paired MSE & .15027 & .23314 & 0\\\bottomrule
\end{tabular}
\end{table}

\paragraph{One call as a control.}
A single learned Euler step achieves paired MSE $.12484$, beating two Euler steps ($.15258$) on all 135 fits. With an exact velocity the single step returns the conditional mean. The second step can benefit a distributional score by changing the spread across draws. Table~\ref{tab:criteria} shows how this distinction persists with increasing resolution. Coupled error uses the same input noise in the candidate and the population solver, whereas the energy score compares distributions without fixing the correspondence between samples. At 32 calls the median relative change in energy score for midpoint is only $-.044\%$, even with 105 strict wins. Two independent samples from the target itself have mean empirical SWD$^2$ $.01216$ at this sampling budget. That value gives a scale for finite-sample discrepancies and imposes no lower bound on an empirical score.

\begin{table}[!htbp]
\centering\small
\caption{The same learned fields and evaluation draws under four objectives. Each entry gives the mean loss and, in parentheses for midpoint, the number of strict improvements over Euler among 135 fits. The coupled reference uses 128 midpoint calls on the population field.}
\label{tab:criteria}
\begin{tabular}{@{}rlrrrr@{}}\toprule
Calls & Solver & Paired MSE & SWD$^2$ & Energy score & Coupled MSE\\\midrule
2 & Euler & .15258 & .04135 & .68010 & .03830\\
  & Midpoint & .23525 (0) & .01655 (120) & .62981 (120) & .00989 (120)\\
4 & Euler & .18755 & .02037 & .63488 & .01422\\
  & Midpoint & .24395 (0) & .01394 (120) & .62177 (120) & .00495 (127)\\
32 & Euler & .23777 & .01379 & .61970 & .00400\\
   & Midpoint & .24730 (0) & .01414 (2) & .61962 (105) & .00388 (100)\\\bottomrule
\end{tabular}
\end{table}

\paragraph{Calibrating the two-call output.}\label{app:dilation}
The exact conditional mean permits a controlled test of whether a common step size suits different channels. Use the mean for the first estimate and the network for the second velocity. The output
$Y_\lambda=\mu_X+\lambda(E_2-\mu_X)$
has the Euler and midpoint values at $\lambda=1,2$. For each observation and unit projection sort the projected draws of $E_2-\mu_X$ and $S-\mu_X$ independently, and denote corresponding entries by $u$ and $v$. With averages over observations, projections and ranks, set $B=\mathrm{avg}(u^2)$ and $C=\mathrm{avg}(uv)$. For $\lambda\ge0$ dilation preserves order, so the empirical conditional SWD$^2$ satisfies $D(\lambda)=D(1)+(\lambda^2-1)B-2(\lambda-1)C $.
This is a projected sample calculation. It uses the conditional mean and access to reference samples for calibration. It makes no assumption that the first call of a trained model is constant across source draws.

For each held-out training seed and channel, fit $\lambda=\max\{0,\sum C/\sum B\}$ on panel 0 using the other two seeds and all five interfaces. All denominators are positive. We evaluate on panels 1 and 2 of the omitted seed. We apply this common value to all five interfaces. Averaging panels per fit gives $.015203$ versus $.016232$ for midpoint, a $6.34\%$ reduction with 119/135 wins and lower means for eight of nine channels (Table~\ref{tab:dilation}). The mean reduction is positive on each test panel and for each seed. Restricting $\lambda$ to $[1,2]$ yields $.015532$ ($4.31\%$, 60 wins and 60 ties). Sharing one unrestricted nonnegative value across all channels produces $.016198$, only $ .21\%$ below midpoint. The folds share fitted models and the same two test panels. Appendix~\ref{app:imgidentity} evaluates a related rule with both velocities learned.

\begin{table}[!htbp]
\centering\small
\caption{Projected cost with a known conditional mean. Means over five interfaces and three held-out seeds. The fitted coefficient is averaged over the three folds. The last column uses the same folds with the coefficient restricted to $[1,2]$.}
\label{tab:dilation}
\begin{tabular}{@{}lrrrr@{}}\toprule
Channel & $\lambda$ & Midpoint & Calibrated & Restricted\\\midrule
Additive & 1.937 & .015353 & .015201 & .015201\\
Mixed & 1.936 & .016515 & .016269 & .016269\\
Gain-dominant & 2.323 & .006422 & .005260 & .006422\\
Random gain & 2.084 & .008284 & .008035 & .008284\\
Erasure & 2.075 & .014775 & .014656 & .014775\\
Convolution & 1.477 & .025506 & .021348 & .021348\\
Noisy convolution & 1.985 & .014650 & .014676 & .014676\\
Impulses & 2.258 & .025407 & .023971 & .025407\\
Clipping & 1.704 & .019178 & .017409 & .017409\\\bottomrule
\end{tabular}
\end{table}

\paragraph{Choosing one call.}
At each query time we measure velocity MSE against the population field on three sets of inputs. These are an independent path sample, the states visited by the population solver on the same grid, and the learned solver's own states. At call $j$ we substitute the population velocity at the learned query, retain the preceding trajectory and recompute all later stages with the network. For each checkpoint, solver and budget we compare two selection rules using panel 0. The first maximizes own-state MSE minus path MSE. The second maximizes the observed reduction in SWD$^2$ across all single-call substitutions. Ties go to the earliest call. We evaluate both choices on panels 1 and 2. Both rules require population information, and the second also uses endpoint targets and a sweep over calls.

\begin{table}[!htbp]
\centering\small
\caption{Single-call substitutions on held-out draws. Each rule selects one call. Gain is the median percentage reduction in SWD$^2$ from the learned baseline, computed after averaging the two test panels per model. Wins count lower cost than the baseline (B) or the expected cost of replacing a uniform random call (U), out of 135. The final column replaces every call on the same grid.}
\label{tab:synsubstitute}
\begin{tabular}{@{}lr rrr rrr r@{}}
\toprule
& & \multicolumn{3}{c}{Largest excess MSE} & \multicolumn{3}{c}{Largest endpoint gain} & All calls\\
\cmidrule(lr){3-5}\cmidrule(lr){6-8}
Solver & Calls & Gain (\%) & B & U & Gain (\%) & B & U & Gain (\%)\\
\midrule
Euler    &  2 & $-.376$ & 52 & 60 & $ .141$ &  91 & 131 & $-.676$\\
         &  4 & $-.055$ & 59 & 52 & $ .505$ & 128 & 132 & $-.084$\\
         & 32 & $ .014$ & 98 & 77 & $ .066$ & 112 & 100 & $ .632$\\
Midpoint &  2 & $-.476$ & 47 & 39 & $-.007$ &  67 &  93 & $-.009$\\
         &  4 & $ .016$ & 78 & 19 & $1.027$ & 111 & 109 & $ .596$\\
         & 32 & $-.002$ & 33 & 15 & $ .163$ & 123 & 121 & $ .608$\\
\bottomrule
\end{tabular}
\end{table}

\paragraph{Why the largest error can mislead.}
At 32 calls, erasure and clipping give the sharpest contrast. The excess-MSE rule selects call 32 for both solvers on all 30 models. On the two channels respectively, median ratios of own-state to path MSE are 498 and 164 for Euler, 525 and 170 for midpoint. At population-solver states all four median ratios lie between $.98$ and $1.02$. Using the population velocity at the final Euler call lowers SWD$^2$ by medians of $40.68\%$ and $29.73\%$. For midpoint, the final-call substitution changes SWD$^2$ by less than $1\%$ in magnitude in every case. The endpoint rule selects call 32 for Euler and call 30 for midpoint in every case, with midpoint reductions of $38.07\%$ and $28.30\%$. These channels account for all 30 Euler gains exceeding $1\%$ at 32 calls under the excess-MSE rule.

\paragraph{Magnitude and concentration.}
Under endpoint selection, 31/135 Euler and 38/135 midpoint fits improve by more than $1\%$ at 32 calls. Outside erasure and clipping those counts fall to 1/105 and 8/105, with median reductions of $.023\%$ and $.053\%$. On erasure and clipping the respective median energy-score reductions are $3.71\%$ and $2.24\%$ for Euler and $2.63\%$ and $1.84\%$ for midpoint. The frequency of a positive difference can obscure how small it is for most channels.

\paragraph{Coordinates determined by the observation.}
Write $m(q,t)=\E[S\mid Y_t=q,X]$. The linear path gives $v^*(q,X,t)=(q-m(q,t))/t$. Substitution in a last Euler step of length $t$ returns $m(q,t)$ directly. In the last midpoint step from $b$ at time $2t$, define the full Euler trial $B=b-2t\widehat v(b,X,2t)$. The internal query is $q=(b+B)/2$. The population second velocity gives $b-2t v^*(q,X,t)=2m(q,t)-B $.
On observed coordinates under erasure and unsaturated coordinates under clipping, $m_i=S_i=X_i$. Euler recovers such a coordinate exactly, while midpoint reflects the trial about $X_i$ and preserves its squared error. Thus observation consistency alone can explain part of the endpoint effect. The intervention measures the combined change across all coordinates.

An observation-only comparator for these channels is Euclidean projection onto the closed convex set of compatible targets. Fix every known coordinate, leave erased entries free and project saturated entries onto the compatible half-lines. For any compatible $S$, the projection inequality gives $\|\Pi_X U-S\|^2\le\|U-S\|^2$. Applying this to each joint coupling at fixed $X$ and taking the infimum gives the corresponding nonincrease of full conditional $W_2^2$. The inequality need not hold direction by direction after slicing. The reported SWD$^2$ reductions compare population-velocity substitution with the learned solver and do not quantify an advantage over projection.

\paragraph{Reversals across evaluation draws.}
For a head relative to Sum3 let $r_n$ denote the ratio of SWD$^2$ at $n$ calls. A reversal at margin $\delta$ requires strictly lower field MSE, $r_4>1+\delta$ and $r_{32}<1-\delta$ for the same channel and training seed. Table~\ref{tab:synreversal} separates the three comparisons. Only two Euler pairs clear the $1\%$ margin in both evaluations. Both use DualAffine under impulsive noise. Their three-panel ratios $(r_4,r_{32})$ are $(1.023,.971)$ and $(1.027,.967)$. With midpoint, nine of the 108 three-panel comparisons reverse strictly and none clears $1\%$. A lower field error often fails to predict the coarse ranking, but large reversals that persist across draws are rare in these independently trained networks.

\begin{table}[!htbp]
\centering\small
\caption{Uniform Euler against Sum3. Each entry counts channel--seed pairs out of 27. Field, 4 and 32 count separate wins. $R_0$ and $R_1$ count joint reversals at zero and $1\%$ margins. The last column counts $1\%$ reversals shared by the main panel and the three-panel average. No reversal clears $5\%$.}
\label{tab:synreversal}
\begin{tabular}{@{}l rrrrr rrrrr r@{}}
\toprule
 & \multicolumn{5}{c}{Main benchmark panel} & \multicolumn{5}{c}{Three independent panels} & \\
\cmidrule(lr){2-6}\cmidrule(lr){7-11}
Head & Field & 4 & 32 & $R_0$ & $R_1$ & Field & 4 & 32 & $R_0$ & $R_1$ & Both\\
\midrule
Linear        & 20 & 15 & 14 & 2 & 0 & 21 & 14 & 19 &  6 & 0 & 0\\
StateAffine   & 25 & 17 & 15 & 4 & 1 & 26 & 18 & 23 &  5 & 1 & 0\\
DualAffine    & 26 & 12 & 15 & 6 & 3 & 27 & 11 & 19 & 10 & 2 & 2\\
LearnedAffine & 22 &  8 & 11 & 6 & 2 & 24 & 15 & 12 &  2 & 0 & 0\\
\bottomrule
\end{tabular}
\end{table}

\subsubsection{Which learned reversals replicate?}\label{app:impulse}
Table~\ref{tab:synreplicate} compares the single benchmark panel with the first 64 draws on each of the three other panels. Against Sum3, the two shared cases survive omission of any one of panels 0--2. Against Linear, three of 108 comparisons reverse on each evaluation, but only one involves the same fit. That case fails the criterion if we omit panel 0 or panel 1. Table~\ref{tab:symmetric} reports both directions on the main panel for all interfaces.

\begin{table}[!htbp]
\centering\small
\caption{Training seeds meeting the $1\%$ Euler reversal criterion on either evaluation. Each baseline has 108 comparisons (four other heads, nine channels and three seeds). We average scores over independent panels 0--2 before forming ratios. A dash denotes an empty set.}
\label{tab:synreplicate}
\begin{tabular}{@{}llllll@{}}\toprule
Baseline & Channel & Challenger & Main & Independent & Shared\\\midrule
Linear & Impulsive noise & DualAffine & 13, 37 & 13, 23 & 13\\
Linear & Impulsive noise & StateAffine & 37 & 23 & --\\
\addlinespace
Sum3 & Convolution & LearnedAffine & 37 & -- & --\\
Sum3 & Impulsive noise & DualAffine & 13, 23, 37 & 13, 23 & 13, 23\\
Sum3 & Impulsive noise & LearnedAffine & 13 & -- & --\\
Sum3 & Impulsive noise & StateAffine & 37 & 23 & --\\
\bottomrule\end{tabular}
\end{table}

\paragraph{Separating field fit and integration on impulsive noise.}
DualAffine and Sum3 have mean field MSEs $.000127$ and $.000499$ on panels 0--2. For a common source draw let $U_N$ be the learned Euler endpoint, and $U,V$ the learned and population endpoints at 128 midpoint calls. Following Appendix~\ref{sec:planarreversals}, write $U_N-V=(U-V)+(U_N-U)$. Squaring and averaging over coordinates and draws gives the refined-map error, solver error and twice their inner product. At four calls the solver error alone outweighs DualAffine's refined-map advantage. At 32 calls the same advantage dominates both remaining terms (Table~\ref{tab:impulse}).

\begin{table}[!htbp]
\centering\small
\caption{Impulsive noise, first 64 draws. DualAffine minus Sum3 in units of $10^{-3}$, averaged over three training seeds and three evaluation panels. Positive means higher error for DualAffine. The first three differences add to the fourth up to rounding.}
\label{tab:impulse}
\begin{tabular}{@{}rrrrrrr@{}}\toprule
Euler calls & Refined maps & Solver & Cross term & Coupled MSE & SWD$^2$ & Energy score\\\midrule
4 & $-1.019$ & $1.358$ & $.483$ & $.822$ & $.419$ & $.650$\\
32 & $-1.019$ & $.044$ & $.086$ & $-.889$ & $-.482$ & $-.042$\\\bottomrule
\end{tabular}
\end{table}

Mean squared changes from 64 to 128 midpoint calls are $1.62\times10^{-7}$ for the learned endpoint and $1.71\times10^{-7}$ for the population endpoint. This checks numerical stability on these draws. The 128-call solver reaches $t=1/128$ below the training floor $.03$, where the learned field's accuracy remains uncertain.

\paragraph{Sensitivity to evaluation draws.}\label{app:impulsepanels}
On those first 64 draws, with the same $1\%$ margin on each endpoint metric, the reversal occurs in eight of nine seed--panel pairs for coupled MSE, three for SWD$^2$ and none for the energy score. Averaging scores over panels before applying the criterion gives three, two and zero of the three seeds, respectively. The common-source decomposition explains a trajectory ranking. A distributional comparison can pair samples differently.

\begin{table}[!htbp]
\centering\small
\caption{Impulsive noise. Conditional SWD$^2$ by independent panel, averaged over training seeds. The target column compares two independent sets of 64 target draws per observation. The last column counts seeds meeting both $1\%$ sliced margins and the field criterion on that panel. The final row applies the criterion to each seed's mean scores.}
\label{tab:impulsepanels}
\begin{tabular}{@{}lrrrrrr@{}}\toprule
& \multicolumn{2}{c}{4 Euler calls} & \multicolumn{2}{c}{32 Euler calls} & & \\
\cmidrule(lr){2-3}\cmidrule(lr){4-5}
Panel & DualAffine & Sum3 & DualAffine & Sum3 & Target & Reversals\\\midrule
0 & .028460 & .027554 & .020536 & .020596 & .019954 & 0/3\\
1 & .024295 & .023613 & .014270 & .014754 & .014995 & 3/3\\
2 & .021007 & .021340 & .015029 & .015933 & .013966 & 0/3\\\midrule
Mean & .024588 & .024169 & .016612 & .017094 & .016305 & 2/3\\\bottomrule
\end{tabular}
\end{table}

At 32 calls DualAffine has lower mean SWD$^2$ on every panel (Table~\ref{tab:impulsepanels}). At four calls DualAffine loses on panels 0 and 1 and wins on panel 2. Only panel 1 reproduces the sliced reversal for all seeds. The independent-target comparison illustrates the scale of finite-sample costs. It gives neither a lower bound on the measured score nor an uncertainty interval for a paired difference. The panels reuse fitted weights and change observations, samples and projections together. Holding those panels fixed, averaging all 64 blocks of size 64 gives five reversals in nine seed--panel pairs, and sorting all 4,096 draws together gives eight (Appendix~\ref{app:drawheads}).
\FloatBarrier
\subsection{Field and endpoint results for all 15 interfaces}
\begin{table}[!htbp]
\centering\small
\caption{Held-out population-field MSE ($\times 10^3$). Mean $\pm$ sample SD across seeds 13, 23, 37. Rows cover all 15 trained interfaces. Abbreviations: Add. (additive), Mixed (gain and noise), Mult. (multiplicative-dominant), Gain (random gain), Missing (erasures), Conv. (convolution), Conv.+N (convolution plus noise), Non-G. (non-Gaussian additive noise), Clip. (clipping).}\label{tab:nativefieldall}
\begin{adjustbox}{max width=\linewidth}
\begin{tabular}{@{}lrrrrr@{}}\toprule
Interface & Add. & Mixed & Mult. & Gain & Missing\\\midrule
Linear & $0.07723\pm0.0097$ & $0.05122\pm0.00422$ & $0.04827\pm0.000936$ & $1.097\pm0.0479$ & $6.63\pm0.58$\\
Sum2 & $0.08392\pm0.00775$ & $0.05643\pm0.00395$ & $0.04872\pm0.00109$ & $1.228\pm0.0905$ & $6.827\pm0.725$\\
Sum3 & $0.09205\pm0.00182$ & $0.06566\pm0.00679$ & $0.05074\pm0.00126$ & $1.319\pm0.084$ & $6.831\pm0.281$\\
SiLUAdd & $0.08057\pm0.00883$ & $0.05452\pm0.000694$ & $0.04843\pm0.000922$ & $1.073\pm0.0383$ & $6.863\pm0.549$\\
LearnedProduct & $0.08292\pm0.0135$ & $0.1263\pm0.0248$ & $0.1361\pm0.0772$ & $1.166\pm0.209$ & $7.677\pm0.56$\\
LearnedGate & $0.07297\pm0.00759$ & $0.04073\pm0.000778$ & $0.04403\pm0.00416$ & $0.7404\pm0.0366$ & $8.19\pm0.543$\\
LearnedAffine & $0.07386\pm0.00821$ & $0.05152\pm0.00174$ & $0.04906\pm0.000784$ & $0.6239\pm0.0108$ & $7.554\pm0.28$\\
ObsProduct & $3.279\pm0.0934$ & $3.501\pm0.123$ & $3.064\pm0.125$ & $3.659\pm0.0229$ & $179.4\pm0.212$\\
StateProduct & $2.791\pm0.122$ & $3.188\pm0.0464$ & $4.098\pm0.199$ & $5.002\pm0.272$ & $24.37\pm0.559$\\
DualProduct & $0.7492\pm0.00775$ & $0.7731\pm0.04$ & $0.3206\pm0.018$ & $0.6903\pm0.0287$ & $11.32\pm0.0997$\\
ObsAffine & $0.04616\pm0.0122$ & $0.03897\pm0.00264$ & $0.03443\pm0.00291$ & $0.4261\pm0.00111$ & $7.187\pm0.735$\\
StateAffine & $0.03556\pm0.00288$ & $0.03212\pm0.00157$ & $0.0291\pm0.00421$ & $0.6502\pm0.0187$ & $6.146\pm0.666$\\
DualAffine & $0.008784\pm0.000905$ & $0.007498\pm0.000674$ & $0.007838\pm0.00213$ & $0.1961\pm0.00498$ & $6.432\pm0.157$\\
PathAffine & $0.1531\pm0.0109$ & $0.1414\pm0.00153$ & $0.07939\pm0.000805$ & $1.864\pm0.0553$ & $11.66\pm0.874$\\
GatedAffine & $0.07621\pm0.00794$ & $0.0531\pm0.00221$ & $0.04828\pm0.0012$ & $0.8256\pm0.0194$ & $6.63\pm0.594$\\
\bottomrule\end{tabular}\end{adjustbox}
\par\medskip
\begin{adjustbox}{max width=\linewidth}
\begin{tabular}{@{}lrrrr@{}}\toprule
Interface & Conv. & Conv.+N & Non-G. & Clip.\\\midrule
Linear & $6.185\pm0.243$ & $0.633\pm0.0148$ & $0.5101\pm0.0113$ & $8.685\pm0.24$\\
Sum2 & $5.847\pm0.399$ & $0.6806\pm0.0235$ & $0.5038\pm0.0172$ & $8.7\pm0.178$\\
Sum3 & $5.692\pm0.143$ & $0.72\pm0.0259$ & $0.5042\pm0.0233$ & $8.774\pm0.0404$\\
SiLUAdd & $5.778\pm0.173$ & $0.6186\pm0.0173$ & $0.4939\pm0.00993$ & $8.207\pm0.318$\\
LearnedProduct & $4.274\pm0.285$ & $0.5643\pm0.0536$ & $0.3437\pm0.0168$ & $9.018\pm0.833$\\
LearnedGate & $8.539\pm0.411$ & $0.5813\pm0.0102$ & $0.4319\pm0.0297$ & $8.915\pm0.463$\\
LearnedAffine & $5.05\pm0.232$ & $0.5776\pm0.0175$ & $0.4217\pm0.021$ & $8.559\pm0.298$\\
ObsProduct & $35.64\pm0.708$ & $5.912\pm0.176$ & $5.221\pm0.154$ & $17.49\pm1.05$\\
StateProduct & $37.49\pm1.12$ & $5.342\pm0.242$ & $4.878\pm0.205$ & $29.15\pm0.567$\\
DualProduct & $20.82\pm0.378$ & $2.607\pm0.0569$ & $1.081\pm0.0145$ & $5.196\pm0.159$\\
ObsAffine & $6.05\pm0.339$ & $0.5727\pm0.0114$ & $0.2913\pm0.0196$ & $7.731\pm0.285$\\
StateAffine & $5.53\pm0.139$ & $0.5459\pm0.00649$ & $0.2944\pm0.00453$ & $7.518\pm0.244$\\
DualAffine & $3.783\pm0.135$ & $0.3647\pm0.00607$ & $0.1277\pm0.00235$ & $5.101\pm0.102$\\
PathAffine & $8.248\pm0.838$ & $1.045\pm0.0384$ & $0.5673\pm0.00385$ & $8.731\pm0.546$\\
GatedAffine & $5.199\pm0.114$ & $0.5875\pm0.00893$ & $0.4847\pm0.0129$ & $8.105\pm0.479$\\
\bottomrule\end{tabular}\end{adjustbox}
\end{table}

\begin{figure}[!htbp]
\centering\includegraphics[width=\linewidth]{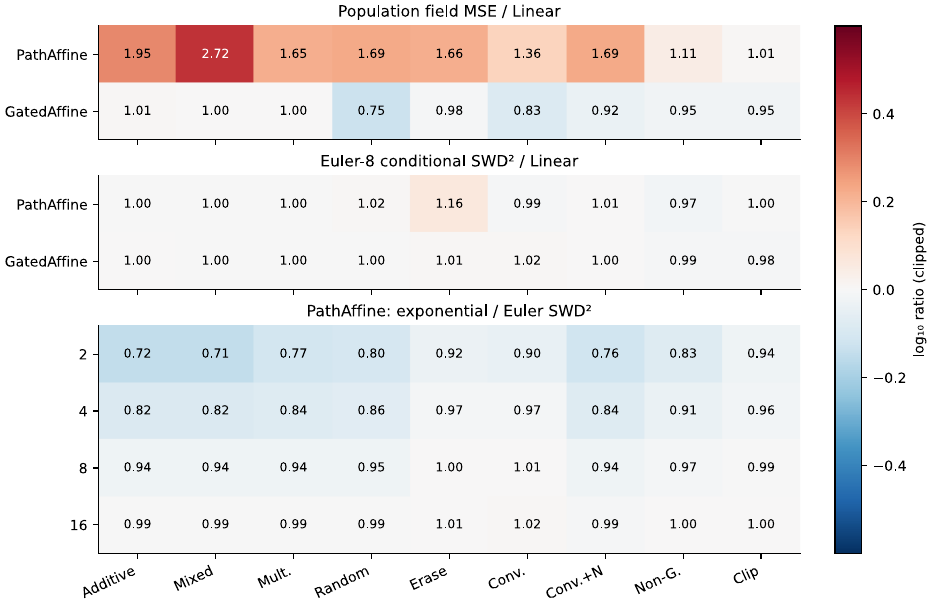}
\caption{PathAffine and GatedAffine across channels. Each cell is the median of three seed-wise ratios (lower is better); colors are clipped on a log scale. Top: population field error versus Linear. Middle: matched uniform-Euler endpoint SWD$^2$ versus Linear. Bottom: same PathAffine checkpoint, exponential versus uniform Euler. A smaller target error is not necessarily a smaller numerical discrepancy.}\label{fig:extranative}
\end{figure}

\begin{figure*}[!htbp]
\centering\includegraphics[width=\textwidth]{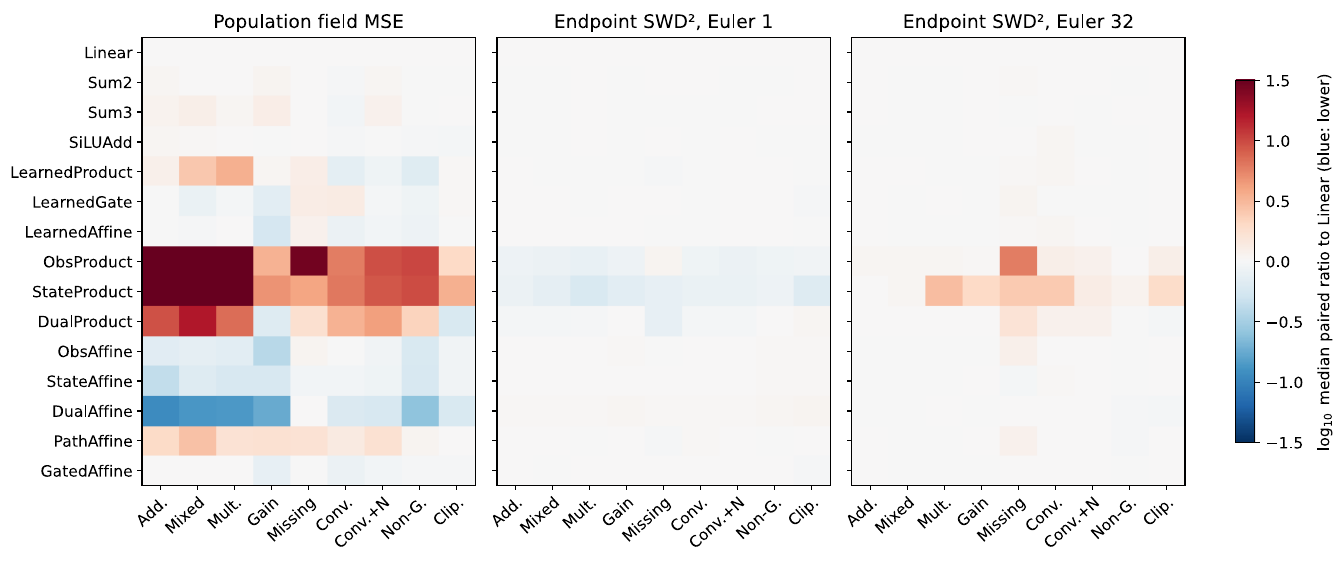}
\caption{Conditional restoration across nine corruption laws. Each cell gives the median of three matched ratios to Linear on a clipped log$_{10}$ scale. DualAffine reduces field error yet loses every one-step endpoint comparison. StateProduct reverses direction as the budget increases. Field and endpoint probes use independent samples (Appendix~\ref{app:native}).}\label{fig:main_native}
\end{figure*}
\subsubsection{Representational restrictions are visible in learned fields, but few-step scores can hide them}\label{sec:nativelearned}

\paragraph{Reference modulation and additive fallback.} Figure~\ref{fig:main_native} compares all 15 trained interfaces across nine laws with the median of the three task-matched seed ratios $e_{m,c,s}/e_{\mathrm{Linear},c,s}$. All 405 benchmark cells are complete. Table~\ref{tab:nativeallpaired} summarizes the 27 task--seed pairs per metric and interface. DualAffine, StateAffine and ObsAffine improve held-out population-field MSE relative to Linear in 25/27, 26/27 and 23/27 matched comparisons, respectively (median paired ratios $.249$, $.648$, and $.778$). The independent mechanistic probes also favor all three over Linear in most comparisons (26/27, 25/27 and 21/27). DualAffine reduces task-mean field MSE in all nine laws; the largest relative reductions occur in the fixed-operator Gaussian laws and random gain. LearnedAffine improves 20/27 native field comparisons, but its median ratio is $.942$, versus consistent improvement in the observation-free experiment. Additive controls Sum2 and Sum3 win only 8/27 and 7/27 native comparisons. Thus the available references and their interactions with the target law matter beyond the number of heads. For finite-width networks, the unrestricted additive route is useful: ObsProduct and StateProduct lose all 27 field comparisons (median ratios $10.18$ and $8.54$); DualProduct wins only six. On exact erasure coordinates, ObsProduct cannot predict a nonzero velocity irrespective of its coefficient head. Its held-out zero-observation stratum has MSE $.9373$, versus $.00471$ for Linear and $.00386$ for DualAffine (three-seed means on the mechanistic probes). The forced-zero mechanism persists even with calibrated initialization (Section~\ref{sec:branchcontrols}).

\paragraph{A reversal under coarse integration.} Despite its inferior learned field, StateProduct improves one-step Euler conditional SWD$^2$ on all 27 task--seed comparisons; its median endpoint ratio is $.745$. DualAffine, despite its accurate field, loses all 27 one-step comparisons (median $1.042$). With 32 Euler steps StateProduct loses all 27 comparisons (median $1.889$) and ObsProduct also loses all 27, while DualAffine improves only 17/27 with median $.999$. At eight steps DualAffine's median endpoint ratio is $.9995$. At the 129-call diagnostic reference (separate, smaller conditional probe and a terminal Euler step) DualAffine wins 16/27, median $.997$; the StateProduct reference itself has poorer refinement accuracy than the other models, so it is not interpreted as a converged continuous flow. These comparisons show that improvements in field MSE and one-step SWD$^2$ need not coincide. The paired moment errors help explain how a poorer field can compensate for underdispersion. Relative to Linear, DualAffine improves conditional-mean MSE in 26/27 cells (median ratio $.234$) but variance MSE in none (median $1.005$); StateProduct improves variance MSE in all 27 (median $.913$) while worsening mean MSE in all 27 (median $3.803$). StateProduct also worsens independent-target MSE in every one-step cell. Conditional mean, variance, energy score and independent-target MSE are additional diagnostics, not interchangeable with SWD$^2$. The energy-score median ratios at eight Euler evaluations are near unity for the affine families. A causal attribution to a specific numerical mechanism would require an exact-field comparison on these same probes.

\noindent The cross-reference controls and their nine-law coefficient-energy and frozen-feature comparisons are given in Appendix~\ref{app:crossnine}.

\subsubsection{Prescribed path scaling and learned gating}\label{sec:extra_native}

GatedAffine modulates an additive correction with a learned gate. PathAffine represents the aggregate as $[(2t-1)y+a]/q_t$ with $q_t=(1-t)^2+t^2$ and learned companion $a$. Its prescribed multiplier does not prevent population compatibility, but it shifts the learning burden to the companion head. In the main held-out population probe, PathAffine improves only 1/27 comparisons to Linear (median ratio $1.647$), and loses all 27 to StateAffine (median $2.002$). GatedAffine improves 20/27 against Linear (median $.951$), but only 13/27 against LearnedAffine (median $1.022$). At one Euler evaluation, PathAffine and GatedAffine improve on Linear in 8/27 and 7/27 task--seed comparisons, respectively (median paired ratios $1.0058$ and $1.0012$). Mean paired percentage gains are $-.41\pm2.06\%$ and $+.08\pm1.05\%$ across the 27 cells. PathAffine improves all three seeds on multiplicative-dominant noise and erasures (mean gains $2.51\%$ and $2.55\%$), but loses all three on convolution (mean gain $-3.64\%$). GatedAffine improves all three seeds on clipping (mean gain $2.87\%$), but loses all three on five laws. Its mixed-law gains are near zero. Table~\ref{tab:euleronepaired} reports the matched ratios, gains and win counts for every corruption. These are descriptive summaries of matched checkpoint evaluations, not significance tests; they do not establish overall superiority at one NFE. At eight uniform-Euler evaluations, both have endpoint ratios close to one relative to Linear (median $.99975$ and $.99966$ for PathAffine and GatedAffine); at 32 evaluations, neither provides a consistent advantage. The finite-network results distinguish the analytical availability of a nonsingular representation from its ease of learning.

\begin{table}[!htbp]
\centering\small
\caption{Targeted one-Euler-call conditional SWD$^2$ comparisons against Linear. Positive improvement is better: $100(1-E_{m,c,s}/E_{\mathrm{Linear},c,s})$. Mean $\pm$ sample SD of paired percentage improvements, median paired ratio, and strict wins across seeds 13, 23, 37. The pooled row is descriptive across nine laws and three seeds, not an independent-sample significance test.}\label{tab:euleronepaired}
\begin{adjustbox}{max width=\linewidth}
\begin{tabular}{@{}lrrrrrr@{}}\toprule
 & \multicolumn{3}{c}{PathAffine} & \multicolumn{3}{c}{GatedAffine}\\\cmidrule(lr){2-4}\cmidrule(lr){5-7}
Corruption & Gain (\%) & Ratio & Wins & Gain (\%) & Ratio & Wins\\\midrule
Additive & $-0.60\pm0.09$ & 1.0058 & 0/3 & $-0.02\pm0.03$ & 1.0002 & 1/3\\
Mixed & $-0.55\pm0.15$ & 1.0048 & 0/3 & $+0.01\pm0.08$ & 0.9999 & 2/3\\
Multiplicative & $+2.51\pm0.35$ & 0.9769 & 3/3 & $-0.06\pm0.06$ & 1.0006 & 0/3\\
Random gain & $-1.40\pm0.52$ & 1.0165 & 0/3 & $-0.77\pm0.14$ & 1.0075 & 0/3\\
Missing coordinates & $+2.55\pm0.95$ & 0.9726 & 3/3 & $+0.02\pm0.36$ & 1.0011 & 1/3\\
Convolution & $-3.64\pm1.91$ & 1.0287 & 0/3 & $-0.65\pm0.38$ & 1.0057 & 0/3\\
Convolution + noise & $-0.70\pm0.17$ & 1.0062 & 0/3 & $-0.34\pm0.15$ & 1.0036 & 0/3\\
Non-Gaussian additive & $-0.26\pm0.70$ & 0.9994 & 2/3 & $-0.32\pm0.05$ & 1.0031 & 0/3\\
Nonlinear clipping & $-1.63\pm2.07$ & 1.0049 & 0/3 & $+2.87\pm0.08$ & 0.9710 & 3/3\\
\midrule
All nine laws & $-0.41\pm2.06$ & 1.0058 & 8/27 & $+0.08\pm1.05$ & 1.0012 & 7/27\\
\bottomrule\end{tabular}\end{adjustbox}
\end{table}
\begin{table}[!htbp]
\centering\small
\caption{Comparison against Linear on the single 64-draw panel. Each entry gives median seed-wise ratio over 27 task--seed cells, followed by wins/27. Lower ratios are better. All 405 task--interface--metric groups have three finite paired seeds. This pooled descriptive summary does not replace corruption-specific results or constitute an independent significance test.}\label{tab:nativeallpaired}
\begin{tabular}{@{}lrrr@{}}\toprule
Interface & Field MSE & Euler 1 SWD$^2$ & Euler 32 SWD$^2$\\\midrule
Linear & 1.0000 (0/27) & 1.0000 (0/27) & 1.0000 (0/27)\\
Sum2 & 1.0196 (8/27) & 0.9998 (16/27) & 1.0005 (10/27)\\
Sum3 & 1.0740 (7/27) & 0.9990 (16/27) & 1.0006 (13/27)\\
SiLUAdd & 0.9903 (17/27) & 0.9998 (16/27) & 1.0001 (13/27)\\
LearnedProduct & 0.9969 (14/27) & 0.9910 (16/27) & 1.0007 (10/27)\\
LearnedGate & 0.9274 (19/27) & 1.0015 (8/27) & 0.9999 (14/27)\\
LearnedAffine & 0.9425 (20/27) & 1.0010 (8/27) & 1.0002 (11/27)\\
ObsProduct & 10.1806 (0/27) & 0.8342 (24/27) & 1.0853 (0/27)\\
StateProduct & 8.5397 (0/27) & 0.7449 (27/27) & 1.8892 (0/27)\\
DualProduct & 3.3626 (6/27) & 0.9450 (19/27) & 1.0084 (6/27)\\
ObsAffine & 0.7780 (23/27) & 1.0078 (3/27) & 0.9993 (17/27)\\
StateAffine & 0.6478 (26/27) & 1.0139 (1/27) & 0.9998 (14/27)\\
DualAffine & 0.2487 (25/27) & 1.0424 (0/27) & 0.9987 (17/27)\\
PathAffine & 1.6467 (1/27) & 1.0058 (8/27) & 1.0046 (10/27)\\
GatedAffine & 0.9506 (20/27) & 1.0012 (7/27) & 1.0001 (13/27)\\
\bottomrule\end{tabular}
\end{table}

\paragraph{A useful numerical interface need not learn a better field.} On the same PathAffine field, the capped exponential step improves conditional SWD$^2$ relative to Euler in all 27 task--seed cells at 1, 2, 3 and 4 NFE (median ratios $.574$, $.797$, $.820$ and $.855$); by 32 NFE only 3/27 improve. At two and four NFE the conventional midpoint has still lower median ratios ($.286$ and $.605$), with 26/27 and 27/27 improvements. The corresponding safe exponential results equal the exponential results at the default guard. This is an endpoint-score comparison, not an exact-field numerical error measurement; the separate generative study tests same-field numerical discrepancy directly. The gradient probes show larger raw gradient norm for PathAffine (median $1.048$ versus $.479$ for Linear) and higher sampled NTK maximum eigenvalue ($146.3$ versus $53.8$), but do not identify a causal optimization mechanism. GatedAffine's raw head-0/1 pullback cosine has median $.451$, compared with $-.004$ for LearnedAffine. Removing GatedAffine's additive branch changes the eight-Euler endpoint by median MSE $.148$, versus $.00365$ when removing its gated term. Thus bounded gating does not ensure balanced functional allocation.

\begin{figure}[!htbp]
\centering\includegraphics[width=\linewidth]{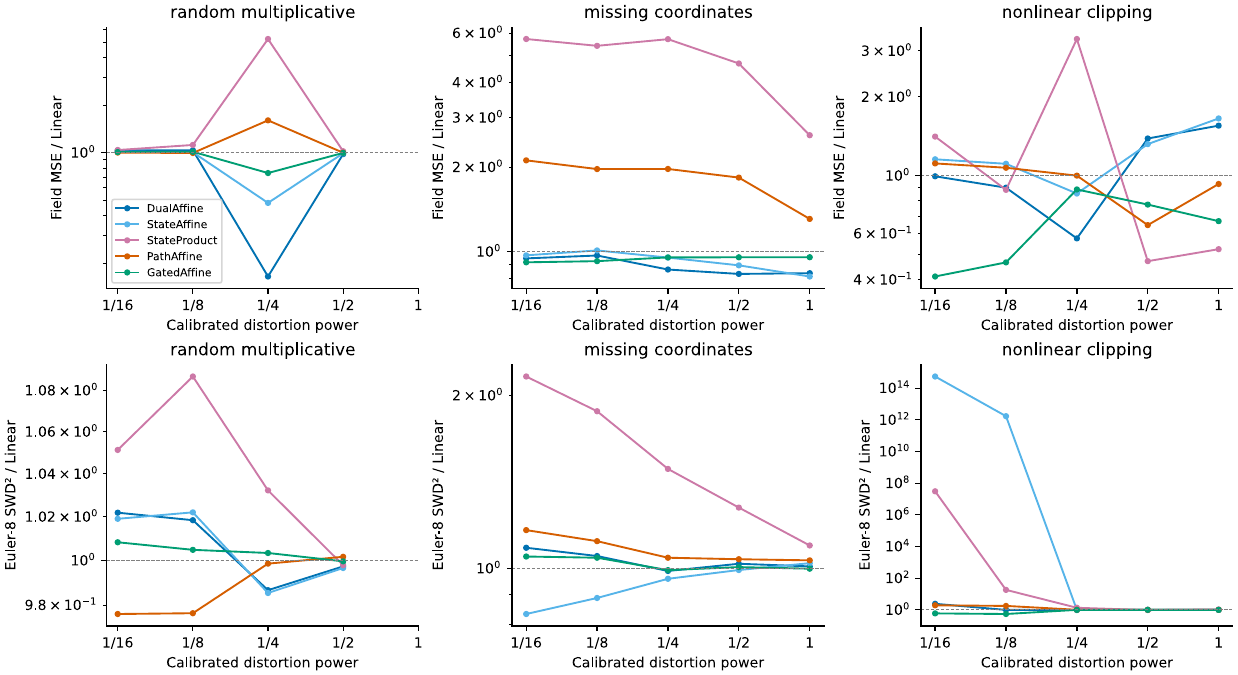}
\caption{Severity-resolved synthetic diagnostic results for three representative corruption laws. Lines show median ratios across available matched seeds to the Linear probe for the same task, severity and NFE, not averaged across tasks. Missing random-gain severity 1 is an invalid calibration; nonfinite scores at other budgets are counted separately. The training distortion power is $.25$. Two StateAffine clipping SWD$^2$ values at $.0625$ overflow at NFE 8; its curve there uses only the remaining finite seed.}\label{fig:nativesev}
\end{figure}

\paragraph{Training-law specificity.} The severity-resolved probes show that the field advantage is concentrated near the training distortion power $.25$. At powers $.0625,.125,.25,.5,1$, the median DualAffine/Linear population-field error ratios are $1.004,1.001,.181,.986,.976$; these are descriptive medians of matched task--seed ratios, with random gain unavailable at power 1. Off-training-law evaluation changes the conditional population target, not merely the integration tolerance. Figure~\ref{fig:nativesev} shows separate laws; the full results retain the seven explicitly nonfinite clipping records at 16 NFE, six additional clipping records with finite-output flags but infinite SWD$^2$, and the 45 invalid random-gain calibrations, which are not model failures. These stress tests do not support severity-independent extrapolation of the in-distribution ranking. Across nine task-specific groups (45 model--seed pairs per group), the median within-task Spearman association between exact-field probe MSE and diagnostic Euler SWD$^2$ rises from $.167$ at two evaluations to $.538$ at sixteen; this descriptive relationship is not monotone in each task and is not a causal test.

\begin{table}[!htbp]\centering\scriptsize
\caption{Prescribed scaling and learned gating. Population-field MSE ($\times10^3$), and uniform-Euler conditional SWD$^2$ at 1, 8 and 32 NFE. Mean $\pm$ sample SD across three seeds; all endpoints finite.}\label{tab:extranativeall}
\begin{adjustbox}{max width=\linewidth}\begin{tabular}{llrrrr}\toprule Task & Recipe & Field MSE & SWD$^2$ (1) & SWD$^2$ (8) & SWD$^2$ (32)\\\midrule
corruption additive & PathAffine & $0.1531\pm0.0109$ & $0.17898553\pm0.00013735$ & $0.01711\pm2.75e-05$ & $0.01518\pm2.62e-05$\\
corruption additive & GatedAffine & $0.07621\pm0.00794$ & $0.17795095\pm3.1757e-05$ & $0.01712\pm3.65e-05$ & $0.01519\pm3.45e-05$\\
corruption mixed & PathAffine & $0.1414\pm0.00153$ & $0.18335394\pm6.7566e-05$ & $0.01753\pm2.23e-05$ & $0.01553\pm1.67e-05$\\
corruption mixed & GatedAffine & $0.0531\pm0.00221$ & $0.1823471\pm0.00016026$ & $0.01755\pm7.73e-06$ & $0.01553\pm6.06e-06$\\
corruption multiplicative & PathAffine & $0.07939\pm0.000805$ & $0.060185075\pm0.00015379$ & $0.006265\pm5.24e-06$ & $0.005309\pm9.14e-06$\\
corruption multiplicative & GatedAffine & $0.04828\pm0.0012$ & $0.061773003\pm0.00012124$ & $0.006278\pm6.75e-06$ & $0.005322\pm8.75e-06$\\
random multiplicative & PathAffine & $1.864\pm0.0553$ & $0.084318469\pm0.00033479$ & $0.009031\pm1.85e-05$ & $0.007763\pm9.43e-06$\\
random multiplicative & GatedAffine & $0.8256\pm0.0194$ & $0.083792423\pm0.00011375$ & $0.008818\pm2.7e-05$ & $0.007607\pm3.82e-05$\\
missing coordinates & PathAffine & $11.66\pm0.874$ & $0.12748081\pm0.00051685$ & $0.02808\pm0.0014$ & $0.02911\pm0.00157$\\
missing coordinates & GatedAffine & $6.63\pm0.594$ & $0.13079829\pm0.0014969$ & $0.02512\pm0.00182$ & $0.02625\pm0.00195$\\
convolution only & PathAffine & $8.248\pm0.838$ & $0.062566573\pm0.00099492$ & $0.02159\pm0.00107$ & $0.02039\pm0.000889$\\
convolution only & GatedAffine & $5.199\pm0.114$ & $0.060760098\pm0.00030746$ & $0.0212\pm0.000307$ & $0.02001\pm0.000553$\\
convolution noise & PathAffine & $1.045\pm0.0384$ & $0.14182776\pm4.4745e-05$ & $0.01584\pm2.18e-05$ & $0.01351\pm8.52e-06$\\
convolution noise & GatedAffine & $0.5875\pm0.00893$ & $0.14132526\pm0.00015575$ & $0.01568\pm3.33e-05$ & $0.01343\pm3.89e-05$\\
non gaussian additive & PathAffine & $0.5673\pm0.00385$ & $0.11077604\pm0.00060801$ & $0.01983\pm0.000105$ & $0.01867\pm1.5e-05$\\
non gaussian additive & GatedAffine & $0.4847\pm0.0129$ & $0.11084026\pm0.00030887$ & $0.02016\pm0.000257$ & $0.01891\pm0.000304$\\
nonlinear clipping & PathAffine & $8.731\pm0.546$ & $0.088412769\pm0.00078238$ & $0.01508\pm0.000249$ & $0.01469\pm0.00023$\\
nonlinear clipping & GatedAffine & $8.105\pm0.479$ & $0.084514561\pm0.0010895$ & $0.01484\pm9.59e-05$ & $0.01447\pm0.000116$\\
\bottomrule\end{tabular}\end{adjustbox}
\end{table}

\begin{table}[!htbp]
\centering\scriptsize
\caption{Conditional SWD$^2$ at one Euler evaluation ($\times 10^3$), all 15 interfaces. Mean $\pm$ sample SD across seeds 13, 23, 37. Abbreviations follow Figure~\ref{fig:main_native}.}\label{tab:nativeeulerone}
\begin{adjustbox}{max width=\linewidth}
\begin{tabular}{@{}lrrrrrrrrr@{}}\toprule
Interface & Add. & Mixed & Mult. & Gain & Missing & Conv. & Conv.+N & Non-G. & Clip.\\\midrule
Linear & $177.9\pm0.0826$ & $182.4\pm0.226$ & $61.74\pm0.103$ & $83.15\pm0.167$ & $130.8\pm1.04$ & $60.37\pm0.156$ & $140.8\pm0.261$ & $110.5\pm0.329$ & $87.01\pm1.18$\\
Sum2 & $177.9\pm0.0837$ & $182.3\pm0.154$ & $61.78\pm0.155$ & $83.08\pm0.11$ & $131.1\pm1.38$ & $60.65\pm0.385$ & $140.6\pm0.261$ & $110.4\pm0.481$ & $87.4\pm0.571$\\
Sum3 & $177.8\pm0.213$ & $182.2\pm0.0894$ & $61.81\pm0.206$ & $82.95\pm0.0337$ & $129.7\pm1.8$ & $59.95\pm0.403$ & $140.5\pm0.283$ & $110.6\pm0.413$ & $87.59\pm0.442$\\
SiLUAdd & $177.9\pm0.0402$ & $182.3\pm0.156$ & $61.76\pm0.123$ & $83.14\pm0.212$ & $130.9\pm2.19$ & $60.32\pm0.403$ & $140.9\pm0.31$ & $110.3\pm0.239$ & $86.26\pm0.527$\\
LearnedProduct & $178.2\pm0.0848$ & $180.4\pm0.0551$ & $60.78\pm0.986$ & $82.5\pm0.97$ & $125.2\pm1.92$ & $59.67\pm0.605$ & $142.2\pm0.261$ & $112.7\pm0.244$ & $85.58\pm0.76$\\
LearnedGate & $178.1\pm0.0907$ & $182.6\pm0.0593$ & $61.74\pm0.024$ & $84.09\pm0.179$ & $131.3\pm2.17$ & $60.09\pm0.449$ & $141.5\pm0.105$ & $111.6\pm0.373$ & $82.49\pm0.628$\\
LearnedAffine & $178.1\pm0.0754$ & $182.4\pm0.141$ & $61.83\pm0.05$ & $84.6\pm0.0148$ & $129.7\pm1.25$ & $60.13\pm0.196$ & $141.3\pm0.416$ & $112\pm0.0941$ & $86.09\pm0.581$\\
ObsProduct & $148\pm0.154$ & $148.9\pm0.521$ & $47.4\pm0.373$ & $69.57\pm0.239$ & $144.4\pm0.297$ & $52.07\pm1.2$ & $116.5\pm0.348$ & $93.35\pm1.6$ & $77.52\pm1.31$\\
StateProduct & $146.3\pm0.517$ & $135.5\pm0.481$ & $36.32\pm0.902$ & $58.04\pm0.95$ & $97.8\pm1.64$ & $47.74\pm0.713$ & $113\pm0.763$ & $92.13\pm0.523$ & $55.87\pm0.693$\\
DualProduct & $168.1\pm0.182$ & $171\pm0.549$ & $59.39\pm0.149$ & $83.94\pm0.205$ & $98.23\pm0.762$ & $55.53\pm0.384$ & $130\pm0.176$ & $110.7\pm0.444$ & $93.87\pm0.0683$\\
ObsAffine & $178.9\pm0.217$ & $182.7\pm0.18$ & $61.97\pm0.225$ & $86.05\pm0.114$ & $130.9\pm1.22$ & $61.15\pm0.45$ & $141.6\pm0.386$ & $114.9\pm0.331$ & $91.44\pm0.339$\\
StateAffine & $179\pm0.0804$ & $183.7\pm0.0485$ & $62.36\pm0.126$ & $84.87\pm0.172$ & $133\pm1.54$ & $61.03\pm0.39$ & $142.2\pm0.352$ & $114.4\pm0.503$ & $90\pm0.231$\\
DualAffine & $183.1\pm0.0696$ & $187.5\pm0.0982$ & $64.28\pm0.0421$ & $88.25\pm0.0525$ & $136.3\pm0.638$ & $63.56\pm0.181$ & $145.6\pm0.279$ & $118.6\pm0.33$ & $94.43\pm0.424$\\
PathAffine & $179\pm0.137$ & $183.4\pm0.0676$ & $60.19\pm0.154$ & $84.32\pm0.335$ & $127.5\pm0.517$ & $62.57\pm0.995$ & $141.8\pm0.0447$ & $110.8\pm0.608$ & $88.41\pm0.782$\\
GatedAffine & $178\pm0.0318$ & $182.3\pm0.16$ & $61.77\pm0.121$ & $83.79\pm0.114$ & $130.8\pm1.5$ & $60.76\pm0.307$ & $141.3\pm0.156$ & $110.8\pm0.309$ & $84.51\pm1.09$\\
\bottomrule\end{tabular}\end{adjustbox}
\end{table}

\begin{table}[!htbp]
\centering\scriptsize
\caption{Conditional SWD$^2$ at eight Euler evaluations ($\times 10^3$), all 15 interfaces. Mean $\pm$ sample SD across seeds 13, 23, 37. Abbreviations follow Figure~\ref{fig:main_native}.}\label{tab:nativeeulereight}
\begin{adjustbox}{max width=\linewidth}
\begin{tabular}{@{}lrrrrrrrrr@{}}\toprule
Interface & Add. & Mixed & Mult. & Gain & Missing & Conv. & Conv.+N & Non-G. & Clip.\\\midrule
Linear & $17.1\,\pm\,0.031$ & $17.5\,\pm\,0.0112$ & $6.28\,\pm\,0.00405$ & $8.84\,\pm\,0.0202$ & $24.4\,\pm\,1.41$ & $21.3\,\pm\,1.13$ & $15.7\,\pm\,0.0302$ & $20.4\,\pm\,0.306$ & $15\,\pm\,0.0952$\\
Sum2 & $17.1\,\pm\,0.0363$ & $17.5\,\pm\,0.0115$ & $6.28\,\pm\,0.00651$ & $8.88\,\pm\,0.0372$ & $25\,\pm\,1.78$ & $21.2\,\pm\,0.192$ & $15.7\,\pm\,0.0365$ & $20.3\,\pm\,0.217$ & $15.1\,\pm\,0.178$\\
Sum3 & $17.1\,\pm\,0.0348$ & $17.5\,\pm\,0.0171$ & $6.27\,\pm\,0.00673$ & $8.89\,\pm\,0.0246$ & $24.3\,\pm\,1.44$ & $20.7\,\pm\,0.323$ & $15.7\,\pm\,0.058$ & $20.4\,\pm\,0.335$ & $15.1\,\pm\,0.203$\\
SiLUAdd & $17.1\,\pm\,0.0339$ & $17.5\,\pm\,0.0114$ & $6.28\,\pm\,0.00657$ & $8.86\,\pm\,0.0429$ & $25.3\,\pm\,2$ & $21.4\,\pm\,0.517$ & $15.7\,\pm\,0.00773$ & $20.3\,\pm\,0.349$ & $14.9\,\pm\,0.157$\\
LearnedProduct & $17.1\,\pm\,0.00591$ & $17.5\,\pm\,0.0112$ & $6.27\,\pm\,0.0102$ & $8.84\,\pm\,0.0452$ & $24.1\,\pm\,0.837$ & $21.9\,\pm\,0.564$ & $15.7\,\pm\,0.0537$ & $20\,\pm\,0.287$ & $15.2\,\pm\,0.117$\\
LearnedGate & $17.1\,\pm\,0.0245$ & $17.5\,\pm\,0.00904$ & $6.28\,\pm\,0.000934$ & $8.8\,\pm\,0.023$ & $25.9\,\pm\,1.39$ & $21.3\,\pm\,1$ & $15.7\,\pm\,0.0414$ & $20.3\,\pm\,0.21$ & $15.2\,\pm\,0.126$\\
LearnedAffine & $17.1\,\pm\,0.0374$ & $17.5\,\pm\,0.0167$ & $6.28\,\pm\,0.00822$ & $8.82\,\pm\,0.0321$ & $25.9\,\pm\,1.24$ & $21.3\,\pm\,0.223$ & $15.7\,\pm\,0.0223$ & $20.3\,\pm\,0.304$ & $15.2\,\pm\,0.225$\\
ObsProduct & $18\,\pm\,0.087$ & $18.4\,\pm\,0.235$ & $6.38\,\pm\,0.0288$ & $8.86\,\pm\,0.0403$ & $144\,\pm\,0.208$ & $24.2\,\pm\,0.276$ & $17.2\,\pm\,0.342$ & $20\,\pm\,0.16$ & $17.4\,\pm\,0.335$\\
StateProduct & $17\,\pm\,0.0726$ & $16.9\,\pm\,0.0152$ & $6.41\,\pm\,0.0742$ & $8.78\,\pm\,0.195$ & $50.2\,\pm\,3.65$ & $29.5\,\pm\,0.922$ & $16.3\,\pm\,0.104$ & $20.1\,\pm\,0.429$ & $25.4\,\pm\,0.294$\\
DualProduct & $17.1\,\pm\,0.0196$ & $17.4\,\pm\,0.0389$ & $6.31\,\pm\,0.0108$ & $8.85\,\pm\,0.0559$ & $36.6\,\pm\,0.533$ & $23.1\,\pm\,1.4$ & $17.4\,\pm\,0.0286$ & $20.2\,\pm\,0.28$ & $14.2\,\pm\,0.129$\\
ObsAffine & $17.1\,\pm\,0.0178$ & $17.5\,\pm\,0.0143$ & $6.28\,\pm\,0.00591$ & $8.79\,\pm\,0.00888$ & $28.4\,\pm\,1.92$ & $21.4\,\pm\,0.39$ & $15.7\,\pm\,0.0521$ & $20\,\pm\,0.221$ & $15\,\pm\,0.0521$\\
StateAffine & $17.1\,\pm\,0.00767$ & $17.5\,\pm\,0.00545$ & $6.27\,\pm\,0.00214$ & $8.77\,\pm\,0.0189$ & $23.1\,\pm\,0.985$ & $22.1\,\pm\,0.691$ & $15.7\,\pm\,0.0321$ & $20.2\,\pm\,0.365$ & $14.7\,\pm\,0.0963$\\
DualAffine & $17.1\,\pm\,0.00757$ & $17.5\,\pm\,0.00718$ & $6.29\,\pm\,0.00179$ & $8.83\,\pm\,0.00818$ & $23.9\,\pm\,1.05$ & $21.3\,\pm\,0.864$ & $15.8\,\pm\,0.0124$ & $19.8\,\pm\,0.0857$ & $14.1\,\pm\,0.127$\\
PathAffine & $17.11\,\pm\,0.0275$ & $17.53\,\pm\,0.0223$ & $6.265\,\pm\,0.00524$ & $9.031\,\pm\,0.0185$ & $28.08\,\pm\,1.4$ & $21.59\,\pm\,1.07$ & $15.84\,\pm\,0.0218$ & $19.83\,\pm\,0.105$ & $15.08\,\pm\,0.249$\\
GatedAffine & $17.12\,\pm\,0.0365$ & $17.55\,\pm\,0.00773$ & $6.278\,\pm\,0.00675$ & $8.818\,\pm\,0.027$ & $25.12\,\pm\,1.82$ & $21.2\,\pm\,0.307$ & $15.68\,\pm\,0.0333$ & $20.16\,\pm\,0.257$ & $14.84\,\pm\,0.0959$\\
\bottomrule\end{tabular}\end{adjustbox}
\end{table}

\begin{table}[!htbp]
\centering\scriptsize
\caption{Conditional SWD$^2$ at 32 Euler evaluations ($\times 10^3$), all 15 interfaces. Mean $\pm$ sample SD across seeds 13, 23, 37. Abbreviations follow Figure~\ref{fig:main_native}.}\label{tab:nativeeuler32}
\begin{adjustbox}{max width=\linewidth}
\begin{tabular}{@{}lrrrrrrrrr@{}}\toprule
Interface & Add. & Mixed & Mult. & Gain & Missing & Conv. & Conv.+N & Non-G. & Clip.\\\midrule
Linear & $15.18\pm0.0291$ & $15.53\pm0.0111$ & $5.324\pm0.00781$ & $7.637\pm0.0116$ & $25.25\pm1.62$ & $19.72\pm1.16$ & $13.41\pm0.0414$ & $19.09\pm0.328$ & $14.41\pm0.0506$\\
Sum2 & $15.19\pm0.0324$ & $15.53\pm0.0101$ & $5.321\pm0.0092$ & $7.676\pm0.0288$ & $25.98\pm1.98$ & $20.1\pm0.585$ & $13.43\pm0.0364$ & $19.04\pm0.272$ & $14.54\pm0.121$\\
Sum3 & $15.19\pm0.0351$ & $15.52\pm0.0145$ & $5.32\pm0.0103$ & $7.688\pm0.00958$ & $25.02\pm1.68$ & $19.91\pm0.625$ & $13.41\pm0.074$ & $19.15\pm0.326$ & $14.51\pm0.184$\\
SiLUAdd & $15.18\pm0.0309$ & $15.53\pm0.0104$ & $5.322\pm0.00841$ & $7.65\pm0.0342$ & $26.29\pm2.24$ & $20.64\pm0.775$ & $13.4\pm0.0136$ & $19.02\pm0.359$ & $14.38\pm0.0946$\\
LearnedProduct & $15.2\pm0.00455$ & $15.53\pm0.0109$ & $5.325\pm0.0155$ & $7.649\pm0.0514$ & $24.93\pm1.05$ & $21.27\pm0.548$ & $13.46\pm0.0471$ & $18.67\pm0.391$ & $14.75\pm0.151$\\
LearnedGate & $15.19\pm0.0227$ & $15.53\pm0.0149$ & $5.327\pm0.00548$ & $7.618\pm0.0115$ & $26.95\pm1.35$ & $20.12\pm0.973$ & $13.44\pm0.0283$ & $18.98\pm0.281$ & $14.7\pm0.161$\\
LearnedAffine & $15.18\pm0.036$ & $15.52\pm0.0113$ & $5.323\pm0.0103$ & $7.597\pm0.0274$ & $27.09\pm1.53$ & $20.25\pm0.25$ & $13.45\pm0.0357$ & $19.05\pm0.438$ & $14.74\pm0.133$\\
ObsProduct & $16.4\pm0.12$ & $16.8\pm0.242$ & $5.748\pm0.0168$ & $8.072\pm0.0758$ & $143.6\pm0.137$ & $23.7\pm0.585$ & $15.32\pm0.374$ & $19.47\pm0.246$ & $17.93\pm0.381$\\
StateProduct & $15.55\pm0.103$ & $16.58\pm0.0563$ & $15.64\pm0.0469$ & $15.11\pm0.173$ & $61.47\pm5.61$ & $47.03\pm0.934$ & $17.29\pm0.0588$ & $21.75\pm0.701$ & $27.19\pm0.428$\\
DualProduct & $15.33\pm0.0102$ & $15.62\pm0.0204$ & $5.368\pm0.00303$ & $7.673\pm0.0389$ & $41.06\pm1.27$ & $22.73\pm1.31$ & $15.4\pm0.0648$ & $18.95\pm0.451$ & $13.65\pm0.0461$\\
ObsAffine & $15.17\pm0.011$ & $15.52\pm0.0119$ & $5.318\pm0.00491$ & $7.594\pm0.0043$ & $31.62\pm3.86$ & $20.12\pm0.684$ & $13.43\pm0.0654$ & $18.58\pm0.342$ & $14.5\pm0.114$\\
StateAffine & $15.18\pm0.00463$ & $15.52\pm0.00415$ & $5.319\pm0.00239$ & $7.635\pm0.0106$ & $23.7\pm1.15$ & $21.09\pm0.905$ & $13.46\pm0.0404$ & $18.82\pm0.247$ & $14.87\pm0.87$\\
DualAffine & $15.17\pm0.00535$ & $15.52\pm0.00314$ & $5.328\pm0.00264$ & $7.602\pm0.00632$ & $24.88\pm1.59$ & $20.5\pm0.909$ & $13.43\pm0.0381$ & $18.45\pm0.259$ & $13.62\pm0.172$\\
PathAffine & $15.18\pm0.0262$ & $15.53\pm0.0167$ & $5.309\pm0.00914$ & $7.763\pm0.00943$ & $29.11\pm1.57$ & $20.39\pm0.889$ & $13.51\pm0.00852$ & $18.67\pm0.015$ & $14.69\pm0.23$\\
GatedAffine & $15.19\pm0.0345$ & $15.53\pm0.00606$ & $5.322\pm0.00875$ & $7.607\pm0.0382$ & $26.25\pm1.95$ & $20.01\pm0.553$ & $13.43\pm0.0389$ & $18.91\pm0.304$ & $14.47\pm0.116$\\
\bottomrule\end{tabular}\end{adjustbox}
\end{table}

\begin{table}[!htbp]
\centering\scriptsize
\caption{Diagnostic conditional SWD$^2$ at 129 reference evaluations (128 RK4 calls to $t_{\min}$ and one terminal Euler call; smaller probe than the main evaluation; $\times 10^3$). Mean $\pm$ sample SD across seeds 13, 23, 37. Abbreviations follow Figure~\ref{fig:main_native}.}\label{tab:nativeref}
\begin{adjustbox}{max width=\linewidth}
\begin{tabular}{@{}lrrrrrrrrr@{}}\toprule
Interface & Add. & Mixed & Mult. & Gain & Missing & Conv. & Conv.+N & Non-G. & Clip.\\\midrule
Linear & $60.4\,\pm\,0.077$ & $61.8\,\pm\,0.103$ & $21.3\,\pm\,0.0644$ & $25.6\,\pm\,0.118$ & $44.7\,\pm\,4.06$ & $43.7\,\pm\,0.528$ & $41.9\,\pm\,0.197$ & $50.2\,\pm\,0.685$ & $40.3\,\pm\,0.263$\\
Sum2 & $60.4\,\pm\,0.0633$ & $61.8\,\pm\,0.117$ & $21.3\,\pm\,0.0634$ & $25.6\,\pm\,0.00453$ & $46\,\pm\,4.41$ & $43.8\,\pm\,1.49$ & $41.9\,\pm\,0.277$ & $50.7\,\pm\,1.04$ & $40.5\,\pm\,0.357$\\
Sum3 & $60.4\,\pm\,0.0798$ & $61.8\,\pm\,0.101$ & $21.3\,\pm\,0.0618$ & $25.6\,\pm\,0.105$ & $43.7\,\pm\,5.35$ & $44.1\,\pm\,0.977$ & $41.8\,\pm\,0.185$ & $50.5\,\pm\,0.994$ & $40.4\,\pm\,0.264$\\
SiLUAdd & $60.4\,\pm\,0.0631$ & $61.8\,\pm\,0.102$ & $21.3\,\pm\,0.0604$ & $25.6\,\pm\,0.0138$ & $44.6\,\pm\,3.98$ & $43.9\,\pm\,0.566$ & $42\,\pm\,0.29$ & $50.5\,\pm\,0.849$ & $40.4\,\pm\,0.312$\\
LearnedProduct & $60.4\,\pm\,0.0841$ & $61.8\,\pm\,0.142$ & $21.3\,\pm\,0.0553$ & $25.5\,\pm\,0.0517$ & $43.2\,\pm\,0.952$ & $42.9\,\pm\,1.82$ & $42.2\,\pm\,0.157$ & $50.2\,\pm\,0.602$ & $41.1\,\pm\,0.177$\\
LearnedGate & $60.4\,\pm\,0.0826$ & $61.8\,\pm\,0.131$ & $21.3\,\pm\,0.0524$ & $25.5\,\pm\,0.0496$ & $44.2\,\pm\,3.42$ & $42\,\pm\,2.03$ & $42.1\,\pm\,0.247$ & $50.6\,\pm\,1.15$ & $41.1\,\pm\,0.293$\\
LearnedAffine & $60.4\,\pm\,0.0591$ & $61.8\,\pm\,0.125$ & $21.3\,\pm\,0.0651$ & $25.6\,\pm\,0.0998$ & $46.9\,\pm\,3.46$ & $44.3\,\pm\,0.492$ & $41.9\,\pm\,0.183$ & $50.2\,\pm\,0.736$ & $41\,\pm\,0.0274$\\
ObsProduct & $61.9\,\pm\,0.188$ & $62.7\,\pm\,0.0484$ & $21.7\,\pm\,0.122$ & $26.1\,\pm\,0.252$ & $148\,\pm\,0.0653$ & $47.8\,\pm\,3.13$ & $46.6\,\pm\,1.12$ & $48.3\,\pm\,2.05$ & $45.6\,\pm\,0.633$\\
StateProduct & $60.9\,\pm\,0.0624$ & $65.4\,\pm\,0.405$ & $37.7\,\pm\,0.0228$ & $37.2\,\pm\,0.0824$ & $76.7\,\pm\,6.79$ & $83.7\,\pm\,1.48$ & $52.1\,\pm\,0.521$ & $52.1\,\pm\,2.1$ & $56.1\,\pm\,0.721$\\
DualProduct & $60.6\,\pm\,0.274$ & $62.1\,\pm\,0.192$ & $21.2\,\pm\,0.0433$ & $25.6\,\pm\,0.101$ & $56.6\,\pm\,1.47$ & $46.1\,\pm\,2.5$ & $47.8\,\pm\,0.481$ & $50.4\,\pm\,0.946$ & $39.4\,\pm\,0.113$\\
ObsAffine & $60.4\,\pm\,0.00545$ & $61.8\,\pm\,0.119$ & $21.3\,\pm\,0.0201$ & $25.4\,\pm\,0.0425$ & $52\,\pm\,12.5$ & $43.7\,\pm\,1.19$ & $42.1\,\pm\,0.206$ & $50\,\pm\,1.23$ & $40.1\,\pm\,0.304$\\
StateAffine & $60.4\,\pm\,0.0358$ & $61.8\,\pm\,0.0132$ & $21.2\,\pm\,0.0289$ & $25.4\,\pm\,0.162$ & $41.5\,\pm\,1.02$ & $43.5\,\pm\,2.32$ & $42.1\,\pm\,0.219$ & $51.4\,\pm\,1.22$ & $40.1\,\pm\,0.329$\\
DualAffine & $60.4\,\pm\,0.0364$ & $61.8\,\pm\,0.019$ & $21.3\,\pm\,0.0195$ & $25.3\,\pm\,0.0689$ & $43.8\,\pm\,5.03$ & $43.6\,\pm\,0.795$ & $41.8\,\pm\,0.122$ & $49.4\,\pm\,0.839$ & $39.2\,\pm\,0.129$\\
\bottomrule\end{tabular}\end{adjustbox}
\end{table}

\FloatBarrier
\subsection{How the ordering of interfaces changes with integration budget}\label{app:ranks}
For each corruption $c$, let $F_{m,c}$ be the three-seed mean population-field MSE of interface $m$ from Table~\ref{tab:nativefieldall}, and let $S_{m,c,N}$ be the corresponding mean conditional SWD$^2$ from Tables~\ref{tab:nativeeulerone}--\ref{tab:nativeeuler32}. All 15 interfaces have complete entries on the single 64-draw panel. Appendix~\ref{app:draws} compares three independent panels at larger draw counts. We rank each vector across the same set of methods, assigning average ranks to ties, and take the Pearson correlation of those ranks. Positive values mean that the two error criteria tend to prefer the same interfaces. Multiplying a column by a common positive constant leaves this statistic unchanged.

\begin{table}[!htbp]
\centering\small
\caption{Within-law Spearman correlations of field and endpoint errors. The second block removes ObsProduct, StateProduct and DualProduct, then recomputes both sets of ranks. Numbers are descriptive, calculated from the displayed means.}\label{tab:ranklaw}
\begin{tabular}{@{}lrrrrrr@{}}\toprule
&\multicolumn{3}{c}{All 15 interfaces}&\multicolumn{3}{c}{Remaining 12 interfaces}\\
\cmidrule(lr){2-4}\cmidrule(l){5-7}
Corruption & 1 NFE & 8 NFE & 32 NFE & 1 NFE & 8 NFE & 32 NFE\\\midrule
Additive & $-.756$ & $.138$ & $.766$ & $-.527$ & $.290$ & $.530$\\
Mixed & $-.831$ & $.006$ & $.768$ & $-.674$ & $.360$ & $.514$\\
Multiplicative & $-.806$ & $.226$ & $.395$ & $-.620$ & $-.572$ & $-.186$\\
Random gain & $-.850$ & $.481$ & $.904$ & $-.769$ & $.816$ & $.930$\\
Erasure & $-.392$ & $.834$ & $.829$ & $-.560$ & $.688$ & $.680$\\
Convolution & $-.468$ & $.495$ & $.281$ & $.042$ & $.000$ & $-.410$\\
Convolution + noise & $-.860$ & $.552$ & $.345$ & $-.733$ & $.028$ & $-.275$\\
Non-Gaussian & $-.870$ & $.161$ & $.701$ & $-.851$ & $.511$ & $.623$\\
Clipping & $-.771$ & $.923$ & $.700$ & $-.552$ & $.848$ & $.413$\\\midrule
Median & $-.806$ & $.481$ & $.701$ & $-.620$ & $.360$ & $.514$\\
Strictly positive & 0/9 & 9/9 & 9/9 & 1/9 & 7/9 & 6/9\\\bottomrule
\end{tabular}
\end{table}

\paragraph{Interpretation.} DualAffine has the lowest mean field MSE on eight laws, with StateAffine leading on erasure. StateProduct has the lowest one-step mean SWD$^2$ on all nine. Removing the three reference products preserves the reversal of the median but weakens agreement across laws. In particular, at 32 calls multiplicative corruption and both convolution laws have negative correlations in the reduced set. These summaries can be sensitive to rounding when several means coincide. They give each law one vote. They differ from Figure~\ref{fig:main_native}, which uses the median of seed-wise ratios to Linear. The measurements share trained models and are not independent replications.

\paragraph{Cost of selecting by velocity error.}
For a fixed set of candidate interfaces $\mathcal C$, choose $m_F(c)=\arg\min_{m\in\mathcal C}F_{m,c}$ separately for each law $c$. Using the same set to define the best available endpoint, compute
\[
 R_N(c)=100\left(\frac{S_{m_F(c),c,N}}{\min_{m\in\mathcal C} S_{m,c,N}}-1\right).
\]
The selected interface is DualAffine except on erasure, where it is StateAffine, in both candidate sets. The comparison uses displayed task means throughout. The best endpoint for each task and budget is an oracle benchmark. Neither the field selection nor the endpoint minimum is a validation-set estimate of a new deployment rule. Ties in displayed endpoint means count as zero regret.

\begin{center}
\small
\textbf{Relative endpoint penalty in percent, by law and Euler budget}\par\smallskip
\begin{tabular}{@{}lrrrrrr@{}}\toprule
&\multicolumn{3}{c}{All 15 interfaces}&\multicolumn{3}{c}{Remaining 12 interfaces}\\
\cmidrule(lr){2-4}\cmidrule(l){5-7}
Corruption & 1 NFE & 8 NFE & 32 NFE & 1 NFE & 8 NFE & 32 NFE\\\midrule
Additive & 25.15 & 0.59 & 0.00 & 2.98 & 0.00 & 0.00\\
Mixed & 38.38 & 3.55 & 0.00 & 3.94 & 0.00 & 0.00\\
Multiplicative & 76.98 & 0.40 & 0.36 & 6.80 & 0.40 & 0.36\\
Random gain & 52.05 & 0.68 & 0.11 & 6.97 & 0.68 & 0.11\\
Erasure & 35.99 & 0.00 & 0.00 & 6.23 & 0.00 & 0.00\\
Convolution & 33.14 & 2.90 & 3.96 & 6.52 & 2.90 & 3.96\\
Convolution + noise & 28.85 & 0.77 & 0.22 & 3.63 & 0.77 & 0.22\\
Non-Gaussian & 28.73 & 0.00 & 0.00 & 7.52 & 0.00 & 0.00\\
Clipping & 69.02 & 0.00 & 0.00 & 14.47 & 0.00 & 0.00\\\midrule
Median & 35.99 & 0.59 & 0.00 & 6.52 & 0.00 & 0.00\\
Maximum & 76.98 & 3.55 & 3.96 & 14.47 & 2.90 & 3.96\\
Within $1\%$ of best & 0/9 & 7/9 & 8/9 & 0/9 & 8/9 & 8/9\\
\bottomrule
\end{tabular}
\end{center}

The three product controls affect the magnitude of the one-step penalty. In the full set, StateProduct wins at one call on every law despite its poor field error. Excluding the three products reduces the median from $35.99\%$ to $6.52\%$. At 32 calls convolution accounts for the largest residual penalty. On the full set, choosing Linear throughout gives medians of $33.74\%$, $2.90\%$ and $.28\%$ at 1, 8 and 32 calls. Small differences in these percentages can be sensitive to published precision and finite-sample SWD estimation.

\paragraph{Endpoint convention and source check.} The synthetic evaluator initializes $Y_1=X+.487Z$. Standard Euler uses $t_i=1-i/N$ and updates $Y_{t_{i+1}}=Y_{t_i}+(t_{i+1}-t_i)v_\theta(Y_{t_i},c,t_i)$. Euler with a fixed final step uses $N$ points from 1 to $.03$ followed by zero when $N>1$. For $N=1$ both grids are $(1,0)$ and the single field call is at $t=1$. The training cutoff does not shorten this step. There is no extra noise or clipping in this update. In contrast the diagnostic reference finishes with a step from $.03$ to zero. For an alternative step size $h$ from 1 the prediction is $(1-h)Y_1+h\mu_c-he$, retaining variance $(1-h)^2\sigma^2 I$ at zero error.

\subsection{Selecting an interface on two seeds and testing on the third}\label{app:held}
\begin{table}[!htbp]
\centering\small
\caption{Predicting held-out Euler SWD$^2$ using two other seeds. Left, wins for the choices made by field MSE ($F$) and endpoint error ($E$) across 27 cells. Right, median percentage of correctly ordered pairs. The smaller set excludes three reference products.}\label{tab:heldout}
\begin{tabular}{@{}rrrrrrr@{}}\toprule
& & \multicolumn{3}{c}{Chosen interface} &\multicolumn{2}{c}{Pair accuracy}\\
\cmidrule(lr){3-5}\cmidrule(l){6-7}
Heads & Calls & $E$ & Ties & $F$ & $F$ & $E$\\\midrule
15 & 1 & 27 & 0 & 0 & 17.14 & 94.29\\
12 & 1 & 27 & 0 & 0 & 25.76 & 90.91\\
15 & 32 & 7 & 10 & 10 & 77.14 & 77.14\\
12 & 32 & 7 & 12 & 8 & 66.67 & 66.67\\\bottomrule
\end{tabular}
\end{table}
\paragraph{Question and data.} The comparison in Appendix~\ref{app:ranks} selects and evaluates on the same displayed averages. We ask whether the choice transfers to another training run on the same corruption law. We use unrounded field MSE and conditional SWD$^2$ at 1 and 32 Euler calls for 405 models. The resulting 1,215 scores identify the same training seed and channel for each comparison. Appendix~\ref{app:learngrid} covers intermediate budgets and Appendix~\ref{app:solvertransfer} compares solvers.

\paragraph{Procedure.} For law $c$, test seed $s$ and budget $N$, write $F_{m,c,s}$ and $S_{m,c,N,s}$ for the errors of interface $m$. With $\mathcal S=\{13,23,37\}$ choose
\[
 m_F=\arg\min_m \frac12\sum_{i\in\mathcal S\setminus\{s\}} F_{m,c,i},
 \qquad
 m_E=\arg\min_m \frac12\sum_{i\in\mathcal S\setminus\{s\}} S_{m,c,N,i}.
\]
Both choices use the same candidate set. Let $A=S_{m_F,c,N,s}$, $B=S_{m_E,c,N,s}$ and $C=\min_m S_{m,c,N,s}$. Table~\ref{tab:heldout} counts wins and ties. We measure the penalty by $100(A/B-1)$. We also compute the two regrets $100(A/C-1)$ and $100(B/C-1)$ relative to an oracle that sees the omitted seed. They answer a different question. For instance, after excluding the three reference products the one-call field choice costs $5.66\%$ relative to the endpoint choice and $6.62\%$ relative to the oracle, using medians over the 27 cells. We compute ratios within each cell before taking the median.

\begin{center}
\textbf{Held-out ranking and regret at each budget}\par\smallskip
\small
\begin{tabular}{@{}rrrrrrr@{}}\toprule
Set size & NFE & Median $\rho$ & $\rho<0$ & Field regret (\%) & Endpoint regret (\%) & Field within 1\%\\\midrule
15 & 1 & $-.779$ & 27 & 36.518 & 0.000 & 0\\
12 & 1 & $-.594$ & 26 & 6.619 & 0.000 & 0\\
15 & 32 & $.671$ & 0 & .185 & .185 & 22\\
12 & 32 & $.385$ & 10 & .161 & .066 & 23\\\bottomrule
\end{tabular}
\end{center}
Here $\rho$ correlates the two-seed field ranks with the omitted seed's endpoint ranks across interfaces. Regrets are medians and counts are out of 27. A zero median need not mean that every selection is optimal. A tie in Table~\ref{tab:heldout} always corresponds to selecting the same interface in this extract.

\paragraph{Which decisions transfer?} Field MSE chooses DualAffine in 24 cells and StateAffine in the three missing-coordinate cells. At one call the full endpoint selector always chooses StateProduct, so a fixed choice of StateProduct matches it. Across the nine laws, the median within-law excess of the field choice ranges from $25.24\%$ to $75.15\%$. Removing ObsProduct, StateProduct and DualProduct leaves the field choices unchanged. The one-call endpoint choices then comprise LearnedProduct (11), Sum3 (5), LearnedGate (4), SiLUAdd (3), PathAffine (3) and Sum2 (1). The corresponding law medians range from $2.94\%$ to $14.68\%$. At 32 calls, the two selectors agree in 10 cells with the full set and 12 with the reduced set.

\paragraph{Effect of rounding.} Repeating the same-seed analysis with full precision gives full-set median correlations $-.8071$ and $.7143$ at 1 and 32 calls, versus $-.806$ and $.701$ from the displayed means in Table~\ref{tab:ranklaw}. The corresponding median regrets are $36.0021\%$ and $.0008\%$. The reduced set gives $-.6224$ and $.5874$, with regrets $6.5292\%$ and $.0008\%$. At eight calls the same comparison gives $.304$ at full precision versus $.481$ from displayed means. All 405 endpoint means at these three budgets agree with the displayed values at their printed precision. Rounding creates ties when errors nearly coincide. For restoration, Figure~\ref{fig:comparison}c uses unrounded means from three panels on ten interfaces (Appendix~\ref{app:sharedranks}).

\paragraph{Scope.} The folds test sensitivity to the training seed on a fixed evaluation panel. The law-transfer experiment below also excludes the target law during selection.

\subsection{Fixed baselines and selection on other corruption laws}\label{app:transfercheck}
The decision in Table~\ref{tab:heldout} uses two training seeds for the same corruption law. We test whether this specificity matters. For test law $c$, omitted seed $s$, budget $N$ and candidate set $\mathcal M$, define
\[
 m_T(c,s,N)=\arg\min_{m\in\mathcal M}
 \frac{1}{16}\sum_{c'\ne c}\sum_{i\in\mathcal S\setminus\{s\}} S_{m,c',N,i}.
\]
This excludes the test law and seed when selecting the interface. It uses the arithmetic mean of raw endpoint scores. We then evaluate the chosen interface's model trained for $c$ with seed $s$. Only the choice of interface transfers. No model is applied to a corruption excluded from its own training. A second baseline always chooses Linear independently of selection scores.

\begin{center}
\textbf{Selection controls at one Euler call}\par\smallskip
\small
\begin{tabular}{@{}rllrrrr@{}}\toprule
Set size & Rule A & Rule B & A wins & Ties & B wins & Median excess of A (\%)\\\midrule
15 & Field & Linear & 1 & 0 & 26 & $+4.16$\\
15 & Endpoint & Linear & 27 & 0 & 0 & $-25.51$\\
15 & Other laws & Endpoint & 0 & 27 & 0 & $0.00$\\
12 & Field & Linear & 1 & 0 & 26 & $+4.16$\\
12 & Endpoint & Linear & 22 & 0 & 5 & $-.93$\\
12 & Other laws & Endpoint & 1 & 9 & 17 & $+.17$\\\bottomrule
\end{tabular}
\end{center}
Each comparison uses the same 27 law--seed cells and the median of $100(S_A/S_B-1)$ on the omitted seed. With the full set, both endpoint rules choose StateProduct in every cell. Thus the full-set result also holds with a single fixed interface. With 12 candidates, selection using the other laws chooses LearnedProduct 25 times and LearnedGate twice. Adapting to a particular law helps in 17 cells but the typical improvement is small. The $5.66\%$ excess in Table~\ref{tab:heldout} must be interpreted alongside the poor performance of field selection relative to Linear.

At 32 calls with 15 candidates, the other-law rule wins 10, ties 4 and loses 13 comparisons against the within-law endpoint rule. With 12 candidates the counts are 9, 5 and 13. Both sets give zero median excess in this comparison. As in Appendix~\ref{app:held}, these are exploratory controls on overlapping splits.

\subsection{Held-out pairwise ordering}\label{app:pairs}
A single strong architecture could dominate the comparison of selected interfaces. To measure agreement away from the best choice, we evaluate all unordered pairs on the same splits as Appendix~\ref{app:held}. Let $m$ be the number of candidates, $c$ the corruption, $s$ the held-out training seed and $N$ the deployment budget. Let $Y_i$ be the SWD$^2$ of interface $i$ on $(c,s,N)$ and $X_i$ its score averaged over the other two seeds, using either field MSE or endpoint SWD$^2$ at $N$. Define
\[
 A_{c,s,N}(X)=\binom{m}{2}^{-1}\sum_{i<j}\mathbf1\{(X_i-X_j)(Y_i-Y_j)>0\}.
\]
There are no pairwise ties in the score extract. Thus $2A-1$ is Kendall's rank correlation without ties. This differs from Figure~\ref{fig:comparison}c, which uses Spearman correlations of the three-seed means for both rankings. We give each pair equal weight, even if the difference is small. We first average within each cell and then take the median separately for the two scoring rules.

\begin{center}\small
\begin{tabular}{@{}rrrrrrr@{}}\toprule
Heads & Calls & Pairs per cell & Median $F$ (\%) & Median $E$ (\%) & Cells with $F>50\%$ & Cells with $E>F$\\\midrule
15 & 1 & 105 & 17.14 & 94.29 & 0 & 27\\
12 & 1 & 66 & 25.76 & 90.91 & 2 & 27\\
15 & 32 & 105 & 77.14 & 77.14 & 25 & 18\\
12 & 32 & 66 & 66.67 & 66.67 & 17 & 18\\\bottomrule
\end{tabular}
\end{center}
Here $F$ and $E$ denote accuracy for field and endpoint scoring. At one call, field accuracy ranges from $5.71\%$ to $36.19\%$ with all 15 interfaces, whereas endpoint accuracy ranges from $76.19\%$ to $99.05\%$. At 32 calls the separate medians coincide even though endpoint scoring has higher accuracy in 18 cells. Winning more pairs need not yield a better selected model, and neither accuracy measures the size of the error. Table~\ref{tab:heldout} and Appendix~\ref{app:transfercheck} report complementary comparisons of winners. This exploratory analysis tests transfer across training seeds. Shared architectures, overlapping folds and possible reuse of evaluation samples rule out interpreting these counts as independent trials.

\subsection{Transferring a ranking across corruption laws}\label{app:crosslaw}
A fixed choice of StateProduct suffices to match the winner selected by one-call endpoint validation. We therefore ask how well a ranking learned without seeing the target law predicts the other pairwise orderings. For each omitted law $c$ and seed $s$, take the two remaining seeds and compute the mean endpoint error of each interface separately for each of the other eight laws. Rank these means within each law from smallest to largest. With $\mathcal C$ the nine laws, use
\[
 T_i(c,s,N)=\frac18\sum_{b\in\mathcal C\setminus\{c\}}
 \operatorname{rank}_i\!\left(\left(\tfrac12\sum_{u\ne s}S_{j,b,N,u}\right)_{j=1}^m\right).
\]
This assigns the same weight to each law regardless of its error scale. Appendix~\ref{app:transfercheck} instead averages raw scores for selecting a single winner. Only the ordering transfers. The models tested on $c$ were trained on $c$.

Evaluate $T$ by the pair statistic in Appendix~\ref{app:pairs}, with half credit for tied predicted ranks. Include a diagnostic reversal $-F$, motivated by the observed one-step anticorrelation. This is a retrospective control with the direction chosen after seeing the results. Entries below are median percentages over 27 cells. The final column counts cells where within-law endpoint scores $E$ order more pairs correctly than $T$.
\begin{center}\small
\begin{tabular}{@{}rrrrrrr@{}}\toprule
Heads & Calls & Field & Reversed field & Other-law ranks & Same-law endpoint & $E>T$\\\midrule
15 & 1 & 17.14 & 82.86 & 83.81 & 94.29 & 25/27\\
12 & 1 & 25.76 & 74.24 & 74.24 & 90.91 & 24/27\\
15 & 32 & 77.14 & 22.86 & 69.05 & 77.14 & 22/27\\
12 & 32 & 66.67 & 33.33 & 53.03 & 66.67 & 21/27\\\bottomrule
\end{tabular}
\end{center}

\paragraph{Do small differences drive the result?}
For each pair with two-seed endpoint means $e_i,e_j$ on the target law, retain it when $\max(e_i,e_j)/\min(e_i,e_j)-1>.05$. No held-out score enters the filter. The counts below pool retained pair instances, giving more weight to cells with more retained pairs.
\begin{center}\small
\begin{tabular}{@{}rrrrrrrr@{}}\toprule
Heads & Calls & Nonempty cells & Pairs & Field & Reversed field & Other laws & Endpoint\\\midrule
15 & 1 & 27 & 1093 & 58 & 1035 & 1015 & 1093\\
12 & 1 & 18 & 160 & 10 & 150 & 148 & 160\\
15 & 32 & 27 & 985 & 904 & 81 & 849.5 & 936\\
12 & 32 & 9 & 209 & 137 & 72 & 112 & 160\\\bottomrule
\end{tabular}
\end{center}
This filter selects confident endpoint predictions and can favor that rule. The perfect one-step counts describe conditional stability on this subset. They provide no independent estimate of performance on new problems. The unfiltered comparison above is primary.

\subsection{Learned fields on two Euler grids}\label{app:learngrid}
The solver sweep contains 8,100 matched Euler scores, from 15 interfaces on nine laws and three seeds, each evaluated at ten budgets on two grids. Every comparison uses the same recipe, corruption, training seed and actual number of network calls. For $N>1$ the standard evaluation times are $t_i=1-i/N$ whereas the fixed-tail grid uses $t_i=1-.97 i/(N-1)$ for $0\le i<N$. Both finish at zero. The fixed-tail grid reserves $.03$ for the last step. At one call both evaluate at one and all 405 scores coincide. The 810 standard entries at 1 and 32 calls agree with the selection extract to within $10^{-15}$. We pair by task, recipe and training seed.

Within each law, average each score over seeds before taking ranks. Let $\rho_S$ and $\rho_L$ be correlations of field MSE with the two endpoint scores and $\rho_{SL}$ the correlation between endpoint rankings. A flip means that two interfaces change their relative order between grids. Report medians across laws, the number of laws whose winning interface changes and the median ratio of fixed-tail to standard error over individual model--seed records. Use the stored scores before rounding. The same analysis after excluding reference products tests whether a small set of distinctive heads dominates the effect.
\begin{center}\small
\begin{tabular}{@{}rrrrrrrr@{}}\toprule
Heads & Calls & $\rho_S$ & $\rho_L$ & $\rho_{SL}$ & Flips & Winner changes & Median ratio\\\midrule
15 & 1 & -0.807 & -0.807 & 1.000 & 0 & 0/9 & 1.0000\\
15 & 2 & -0.121 & -0.668 & 0.718 & 24 & 0/9 & 2.4849\\
15 & 3 & 0.071 & -0.229 & 0.582 & 25 & 3/9 & 1.5305\\
15 & 4 & 0.171 & 0.100 & 0.875 & 14 & 1/9 & 1.2446\\
15 & 5 & 0.104 & 0.171 & 0.900 & 11 & 0/9 & 1.1300\\
15 & 8 & 0.304 & 0.279 & 0.968 & 6 & 3/9 & 1.0274\\
15 & 10 & 0.400 & 0.454 & 0.989 & 3 & 1/9 & 1.0115\\
15 & 16 & 0.671 & 0.661 & 0.996 & 1 & 0/9 & 1.0011\\
15 & 32 & 0.714 & 0.714 & 1.000 & 0 & 1/9 & 1.0000\\
15 & 50 & 0.675 & 0.700 & 1.000 & 0 & 0/9 & 1.0001\\
\midrule
12 & 1 & -0.622 & -0.622 & 1.000 & 0 & 0/9 & 1.0000\\
12 & 2 & -0.091 & -0.476 & 0.615 & 18 & 6/9 & 2.5421\\
12 & 3 & 0.329 & -0.007 & 0.762 & 13 & 5/9 & 1.5330\\
12 & 4 & 0.252 & 0.329 & 0.755 & 13 & 4/9 & 1.2480\\
12 & 5 & 0.119 & 0.259 & 0.909 & 6 & 2/9 & 1.1404\\
12 & 8 & 0.133 & 0.007 & 0.979 & 3 & 5/9 & 1.0312\\
12 & 10 & -0.147 & -0.028 & 0.986 & 2 & 1/9 & 1.0132\\
12 & 16 & 0.357 & 0.336 & 0.993 & 1 & 0/9 & 1.0013\\
12 & 32 & 0.587 & 0.503 & 1.000 & 0 & 1/9 & 1.0000\\
12 & 50 & 0.545 & 0.531 & 1.000 & 0 & 0/9 & 1.0001\\
\bottomrule
\end{tabular}
\end{center}
This single-panel comparison uses the same benchmark as Appendix~\ref{app:solvertransfer}. For three-panel comparisons at 4,096 draws see Figure~\ref{fig:comparison}c. At three calls the alternative grid makes its first step $.485$ instead of $1/3$ and its final step $.03$ instead of $1/3$. At 32 calls the two grids nearly coincide. A median of zero flips can coexist with a change of winner on an individual law. Small rank differences may reflect finite-sample SWD estimation. These evaluations measure sensitivity of trained interfaces to spacing. They do not isolate the Gaussian posterior mechanism or test the asymptotic rate in Theorem~\ref{thm:log}.
\subsection{How costly are the grid reversals?}\label{app:gridcost}
At three calls we compare standard and fixed-tail Euler on the same nine laws using the unrounded means from Appendix~\ref{app:learngrid}. Count each pair separately on each law. For two errors $a,b>0$, write $g(a,b)=\max(a,b)/\min(a,b)-1$. We report how many reversed pairs exceed the indicated gap on \emph{both} grids. The last column instead requires that each seed separately reproduce both mean orderings. The two diagnostics overlap.
\begin{center}\small
\begin{tabular}{@{}rrrrrr@{}}\toprule
Heads & Pair instances & Flips & Both $>1\%$ & Both $>5\%$ & All seeds agree\\\midrule
15 & 945 & 243 & 58 & 10 & 68\\
12 & 594 & 136 & 6 & 0 & 17\\\bottomrule
\end{tabular}
\end{center}
The practical question is whether the grid changes the choice. Let $i_G$ minimize the three-seed mean $S_G$ on grid $G$. For grids $G,H$, the penalty on $G$ is $100[S_G(i_H)/S_G(i_G)-1]$. Below we list all changes of winner. This is a comparison on the same means used to choose the winner. The thresholding and choice of three calls are retrospective.
\begin{center}\small
\begin{tabular}{@{}rlllrr@{}}\toprule
Heads & Law & Standard pick & Fixed tail pick & On standard (\%) & On fixed tail (\%)\\\midrule
15 & Convolution & Sum3 & StateProduct & 9.612 & 2.348\\
15 & Erasure & LearnedProduct & DualProduct & 6.119 & 3.599\\
15 & Clipping & SiLUAdd & StateProduct & 15.243 & 2.408\\
12 & Convolution + noise & ObsAffine & LearnedGate & 0.349 & 0.015\\
12 & Additive & ObsAffine & StateAffine & 0.333 & 0.314\\
12 & Mixed & ObsAffine & LearnedProduct & 0.021 & 0.392\\
12 & Multiplicative & DualAffine & LearnedAffine & 0.356 & 0.105\\
12 & Clipping & SiLUAdd & Linear & 0.849 & 0.405\\
\bottomrule
\end{tabular}
\end{center}
Many flips involve close scores. Even with more changes of winner in the smaller set, every penalty there is below $1\%$. For the full set, the three fixed-tail picks can be costly on the standard grid. The comparison below holds out one training seed on a common evaluation panel.

\subsection{How solver choice changes the value of endpoint selection}\label{app:solvertransfer}
We compare 2,835 midpoint scores with 8,100 Euler scores. At $N$ calls, midpoint uses $N/2$ uniform steps, with two network evaluations per step. In reverse time each step of length $h=2/N$ takes $k=v(y,c,t)$ and $y^+=y-hv(y-hk/2,c,t-h/2)$. We compare methods using 15 interfaces and all reported budgets. The projections, observation count and limits of identifier matching are as in Appendices~\ref{app:native} and~\ref{app:learngrid}. Comparisons match the number of network evaluations, without an assumption of equal wall time.

\paragraph{Selection protocol.} For each law and held-out training seed, minimize either the mean field MSE ($F$) or the mean conditional SWD$^2$ under the intended solver and budget ($E$) on the other two seeds. Evaluate the two choices on the omitted seed under that solver. We count wins and ties across 27 cells. $A_F,A_E$ give median accuracies in percent over all 105 pair orderings per cell as in Appendix~\ref{app:pairs}. The penalty $\Delta$ is the median of $100(S_F/S_E-1)$ for held-out scores $S_F,S_E$ of the chosen interfaces. Positive values favor endpoint selection. Values printed as zero can include small differences. The Spearman correlation $\rho$ uses three-seed means, then a median over laws. It is descriptive and uses different data splits from the pair accuracies.

\paragraph{A fixed contrast.} DualAffine has lower field error than StateProduct (SP) in all 27 cells. The last two columns count SP wins over DualAffine on endpoint error and give the median percentage excess of SP relative to DualAffine. This comparison fixes both heads before varying the solver. Neither head represents the time-only restriction by design.
\begin{center}\small
\begin{tabular}{@{}lrrrrrrrrrr@{}}\toprule
Method & Calls & $E$ & Ties & $F$ & $A_F$ & $A_E$ & $\Delta$ & $\rho$ & SP wins & SP gap\\\midrule
Euler & 1 & 27 & 0 & 0 & 17.14 & 94.29 & 36.52 & -0.807 & 27 & -27.51\\
Euler & 2 & 27 & 0 & 0 & 40.00 & 80.95 & 8.46 & -0.121 & 27 & -7.34\\
Euler & 3 & 22 & 1 & 4 & 54.29 & 81.90 & 5.21 & 0.071 & 18 & -4.95\\
Euler & 4 & 19 & 5 & 3 & 55.24 & 81.90 & 4.26 & 0.171 & 18 & -4.08\\
Euler & 5 & 19 & 5 & 3 & 54.29 & 79.05 & 3.01 & 0.104 & 18 & -2.66\\
Euler & 8 & 17 & 6 & 4 & 61.90 & 74.29 & 0.34 & 0.304 & 9 & 2.66\\
Euler & 10 & 16 & 8 & 3 & 63.81 & 76.19 & 0.15 & 0.400 & 4 & 8.24\\
Euler & 16 & 10 & 10 & 7 & 75.24 & 78.10 & 0.00 & 0.671 & 0 & 29.39\\
Euler & 32 & 7 & 10 & 10 & 77.14 & 77.14 & 0.00 & 0.714 & 0 & 97.70\\
Euler & 50 & 5 & 11 & 11 & 77.14 & 78.10 & 0.00 & 0.675 & 0 & 100.84\\
\midrule
Midpoint & 2 & 20 & 3 & 4 & 69.52 & 80.00 & 0.63 & 0.650 & 6 & 3.88\\
Midpoint & 4 & 6 & 12 & 9 & 76.19 & 79.05 & 0.00 & 0.661 & 1 & 11.91\\
Midpoint & 8 & 7 & 10 & 10 & 78.10 & 80.00 & 0.00 & 0.779 & 0 & 23.77\\
Midpoint & 10 & 4 & 12 & 11 & 78.10 & 80.00 & 0.00 & 0.793 & 0 & 29.49\\
Midpoint & 16 & 4 & 11 & 12 & 76.19 & 78.10 & 0.00 & 0.657 & 0 & 64.99\\
Midpoint & 32 & 6 & 7 & 14 & 75.24 & 79.05 & 0.00 & 0.657 & 0 & 101.65\\
Midpoint & 50 & 8 & 6 & 13 & 75.24 & 78.10 & 0.00 & 0.646 & 0 & 101.67\\
\bottomrule
\end{tabular}
\end{center}
Two Euler calls suffice to move the experiment beyond the one-step conditional-mean identity. At that budget field-based choices lose in all 27 cells. With four midpoint calls, they win nine and lose six. The endpoints of the empirical comparison depend on both solver and budget. At two calls the queries coincide and only the combination changes (Proposition~\ref{prop:shared}). At higher budgets the states can also differ.

\paragraph{Paired change of solver.} On the single benchmark panel with 64 draws per observation, each pair holds the interface, law, training seed and call count fixed. Wins count the 405 cases with lower error under midpoint. Ratios are medians of midpoint divided by Euler, computed before rounding.
\begin{center}\small
\begin{tabular}{@{}rrrrrrrrr@{}}\toprule
& \multicolumn{2}{c}{SWD$^2$} & \multicolumn{2}{c}{Energy score} & \multicolumn{2}{c}{Mean MSE} & \multicolumn{2}{c}{Variance MSE}\\ Calls & Wins & Ratio & Wins & Ratio & Wins & Ratio & Wins & Ratio\\\midrule
2 & 395 & 0.3124 & 395 & 0.9251 & 0 & 3.7780 & 405 & 0.1473\\
4 & 388 & 0.6436 & 358 & 0.9786 & 0 & 1.7564 & 400 & 0.1486\\
8 & 323 & 0.9253 & 376 & 0.9944 & 12 & 1.3134 & 387 & 0.3819\\
10 & 287 & 0.9616 & 368 & 0.9964 & 9 & 1.2533 & 378 & 0.4953\\
16 & 82 & 1.0147 & 339 & 0.9986 & 12 & 1.1553 & 306 & 0.7620\\
32 & 32 & 1.0257 & 315 & 0.9997 & 19 & 1.0770 & 231 & 0.9786\\
50 & 28 & 1.0209 & 303 & 0.9999 & 21 & 1.0487 & 98 & 1.0307\\
\bottomrule
\end{tabular}
\end{center}
At two calls midpoint lowers SWD$^2$ in 395/405 comparisons, variance error in all 405 and mean error in none. This illustrates how an improved distributional score can accompany worse mean estimation. At 32 calls only 32 SWD$^2$ comparisons still favor midpoint, while the energy score ratio is close to one. The 32-call ranking is sensitive to the number of draws sorted together. Appendix~\ref{app:draws} varies this number on three matched panels while holding all outputs fixed.

\subsection{Selection with an energy score}\label{app:energytransfer}
To assess dependence on random projections, we repeat the selection analysis using the energy score. For generated draws $Y_i$, matched reference draws $S_i$ and even sample size $m=64$, the evaluator averages the following expression over observations.
\[
 \frac1m\sum_{i=1}^m\|Y_i-S_i\|
 -\frac1m\sum_{i=1}^{m/2}\|Y_{2i-1}-Y_{2i}\|.
\]
The second term estimates half the expected distance between two generated draws. We use the score both for selecting $E$ and for evaluating both picks. All column definitions otherwise follow Appendix~\ref{app:solvertransfer}.
\begin{center}\small
\begin{tabular}{@{}lrrrrrrrr@{}}\toprule
Method & Calls & $E$ & Ties & $F$ & $A_F$ & $A_E$ & $\Delta$ & $\rho$\\\midrule
Euler & 1 & 27 & 0 & 0 & 17.14 & 94.29 & 9.36 & -0.818\\
Euler & 2 & 25 & 0 & 2 & 53.33 & 84.76 & 1.11 & -0.021\\
Euler & 3 & 18 & 6 & 3 & 60.95 & 80.95 & 0.28 & 0.204\\
Euler & 4 & 18 & 6 & 3 & 62.86 & 79.05 & 0.11 & 0.293\\
Euler & 5 & 18 & 5 & 4 & 65.71 & 77.62 & 0.07 & 0.361\\
Euler & 8 & 14 & 6 & 7 & 75.24 & 74.29 & 0.00 & 0.736\\
Euler & 10 & 12 & 6 & 9 & 74.29 & 73.33 & 0.00 & 0.782\\
Euler & 16 & 10 & 8 & 9 & 76.19 & 75.24 & 0.00 & 0.814\\
Euler & 32 & 5 & 9 & 13 & 77.14 & 73.33 & 0.00 & 0.807\\
Euler & 50 & 8 & 9 & 10 & 78.10 & 73.33 & 0.00 & 0.804\\
\midrule
Midpoint & 2 & 12 & 8 & 7 & 76.19 & 80.95 & 0.00 & 0.811\\
Midpoint & 4 & 7 & 11 & 9 & 75.24 & 76.19 & 0.00 & 0.846\\
Midpoint & 8 & 9 & 10 & 8 & 77.14 & 75.24 & 0.00 & 0.796\\
Midpoint & 10 & 9 & 12 & 6 & 77.14 & 73.33 & 0.00 & 0.818\\
Midpoint & 16 & 8 & 10 & 9 & 77.14 & 75.24 & 0.00 & 0.818\\
Midpoint & 32 & 8 & 10 & 9 & 77.14 & 74.29 & 0.00 & 0.811\\
Midpoint & 50 & 8 & 10 & 9 & 77.14 & 73.33 & 0.00 & 0.807\\
\bottomrule
\end{tabular}
\end{center}
At one Euler call endpoint selection wins in 27/27 cells, with a median field penalty of $9.36\%$. At two it wins in 25/27 with $1.11\%$. SWD$^2$ and energy score have different scales and finite-sample behavior. Their percentages measure relative changes within each metric. Different metrics on the same draws are dependent, as are overlapping seed folds. These summaries establish neither independent replication nor statistical significance.

\subsection{Which heads account for the selection penalty?}\label{app:subsets}
We repeat the held-out training-seed protocol under each solver on nested candidate sets. The set of 14 removes StateProduct alone. The set of 12 also removes ObsProduct and DualProduct. We recompute both winners after each exclusion. The three SWD$^2$ columns and the two energy columns give the median percentage excess of the field pick over the within-law endpoint pick, scored in the stated metric. The counts $E$, tie and $F$ use SWD$^2$ on 12 heads. The last column reports the percentage penalty of a transfer rule on 12 heads relative to within-law endpoint selection. The transfer rule averages unnormalized SWD$^2$ across the other eight laws and the two selection seeds as in Appendix~\ref{app:transfercheck}. Each relative change uses the same law, test training seed, solver and call count in the numerator and denominator.
\begin{center}\small
\begin{tabular}{@{}lrrrrrrrrrr@{}}\toprule
&&\multicolumn{3}{c}{SWD$^2$ penalty (\%)}&\multicolumn{3}{c}{12 heads}&\multicolumn{2}{c}{Energy (\%)}&Transfer\\
\cmidrule(lr){3-5}\cmidrule(lr){6-8}\cmidrule(lr){9-10}
Solver & Calls & 15 & 14 & 12 & $E$ & Tie & $F$ & 15 & 12 & 12 (\%)\\\midrule
Euler & 1 & 36.518 & 25.724 & 5.665 & 27 & 0 & 0 & 9.362 & 2.234 & 0.169\\
Euler & 2 & 8.460 & 6.455 & 0.973 & 26 & 0 & 1 & 1.112 & 0.060 & 0.434\\
Midpoint & 2 & 0.627 & 0.627 & 0.239 & 19 & 5 & 3 & 0.000 & 0.000 & 0.519\\
Euler & 3 & 5.211 & 3.024 & 0.704 & 19 & 3 & 5 & 0.276 & 0.025 & 0.793\\
Euler & 4 & 4.257 & 0.789 & 0.500 & 19 & 5 & 3 & 0.115 & 0.026 & 0.629\\
Midpoint & 4 & 0.000 & 0.000 & 0.000 & 6 & 13 & 8 & 0.000 & 0.000 & 0.000\\
Euler & 5 & 3.007 & 0.956 & 0.219 & 18 & 6 & 3 & 0.067 & 0.004 & 0.705\\
Euler & 8 & 0.343 & 0.303 & 0.062 & 16 & 7 & 4 & 0.002 & 0.000 & 0.343\\
Midpoint & 8 & 0.000 & 0.000 & 0.000 & 7 & 12 & 8 & 0.000 & 0.000 & 0.043\\
Euler & 10 & 0.151 & 0.122 & 0.013 & 15 & 9 & 3 & 0.000 & 0.000 & 0.279\\
Midpoint & 10 & 0.000 & 0.000 & 0.000 & 4 & 14 & 9 & 0.000 & 0.000 & 0.000\\
Euler & 16 & 0.000 & 0.000 & 0.000 & 10 & 11 & 6 & 0.000 & 0.000 & 0.134\\
Midpoint & 16 & 0.000 & 0.000 & 0.000 & 4 & 13 & 10 & 0.000 & 0.000 & 0.000\\
Euler & 32 & 0.000 & 0.000 & 0.000 & 7 & 12 & 8 & 0.000 & 0.000 & 0.000\\
Midpoint & 32 & -0.003 & -0.003 & 0.000 & 6 & 9 & 12 & 0.000 & 0.000 & -0.005\\
Euler & 50 & 0.000 & 0.000 & 0.000 & 5 & 13 & 9 & 0.000 & 0.000 & 0.000\\
Midpoint & 50 & 0.000 & 0.000 & 0.000 & 8 & 8 & 11 & 0.000 & 0.000 & 0.000\\
\bottomrule\end{tabular}
\end{center}
At one Euler call the median excess across 27 held-out seed comparisons falls from $36.518\%$ to $5.665\%$ when all three products are excluded. The corresponding comparison using the same three-seed means to choose and score across nine laws gives $35.99\%$ and $6.52\%$ (Appendix~\ref{app:ranks}). At two Euler calls, removing StateProduct alone leaves a penalty of $6.455\%$, with ObsProduct chosen in 21 splits. Removing the other two reference products reduces the median to $.97\%$, though the endpoint selector still wins 26 times. Energy scoring reduces the corresponding full and reduced penalties to $1.11\%$ and $.06\%$. Relative changes in these metrics have different denominators. A near-zero median can mask losses on particular laws. At two Euler calls the full other-law rule matches the within-law choice in 24 cells, whereas at four its median penalty is $9.50\%$.

\paragraph{How stable is the median?} At two calls define $p=100(S_F/S_E-1)$ separately in each fold, using its own solver's endpoint choice. A positive value favors endpoint selection. The means below average percentages over 27 folds, giving each channel equal weight. The threshold count describes the upper tail.
\begin{center}\small
\begin{tabular}{@{}llrrrr@{}}\toprule
Interfaces & Solver & Median $p$ & Mean $p$ & Maximum $p$ & $p>5$\\\midrule
15 & Euler & 8.460 & 11.701 & 24.831 & 25\\
15 & Midpoint & .627 & 3.317 & 25.577 & 7\\
14 & Euler & 6.455 & 7.771 & 16.888 & 20\\
14 & Midpoint & .627 & 2.332 & 13.609 & 7\\
12 & Euler & .973 & 2.295 & 9.917 & 3\\
12 & Midpoint & .239 & 2.007 & 11.814 & 7\\\bottomrule
\end{tabular}
\end{center}
Removing the three product interfaces narrows the difference in mean penalties to $.288$ percentage points. Midpoint still lowers the median but increases the number of penalties above $5\%$ within this subset. This compares selection rules within a solver. The next comparison holds the predictor fixed to measure changes in absolute endpoint performance across solvers.

\subsection{Choosing a solver together with an interface}\label{app:joint}
For each eligible budget, minimize mean endpoint error on the two selection seeds over the Cartesian product of 15 interfaces and two solvers. Denote the resulting pick by $J$. Compare with $F_M$, the field pick run under midpoint, $E_M$, the endpoint pick restricted to midpoint, and $E_E$, the endpoint pick restricted to uniform Euler. Score all four decisions on the held-out training seed. All comparisons use the same call budget. SWD$^2$ and energy define separate selection experiments. $J_M$ counts midpoint choices among the 27 joint decisions. Wins and median reductions compare each midpoint rule $P$ to $E_E$ using $100(1-S_P/S_{E_E})$. The joint penalty uses $100(S_{F_M}/S_J-1)$.
\begin{center}\small
\begin{tabular}{@{}lrrrrrrr@{}}\toprule
& & &\multicolumn{2}{c}{$F_M$ vs.\ $E_E$}&$F_M$ vs.\ $J$&\multicolumn{2}{c}{$E_M$ vs.\ $E_E$}\\
\cmidrule(lr){4-5}\cmidrule(lr){6-6}\cmidrule(l){7-8}
Score & Calls & $J_M$ & Wins & Reduction (\%) & Penalty (\%) & Wins & Reduction (\%)\\\midrule
SWD$^2$ & 2 & 27 & 25 & 67.53 & 0.627 & 27 & 67.77\\
SWD$^2$ & 4 & 27 & 27 & 33.99 & 0.000 & 27 & 33.99\\
SWD$^2$ & 8 & 23 & 22 & 7.53 & 0.000 & 22 & 7.53\\
SWD$^2$ & 10 & 21 & 20 & 3.02 & 0.000 & 18 & 2.33\\
SWD$^2$ & 16 & 6 & 5 & -1.36 & 1.305 & 5 & -1.42\\
SWD$^2$ & 32 & 2 & 3 & -2.57 & 2.585 & 2 & -2.59\\
SWD$^2$ & 50 & 1 & 3 & -2.08 & 2.079 & 1 & -2.09\\
Energy & 2 & 27 & 27 & 6.85 & 0.000 & 27 & 6.94\\
Energy & 4 & 24 & 24 & 1.95 & 0.000 & 24 & 1.95\\
Energy & 8 & 25 & 26 & 0.55 & 0.000 & 26 & 0.55\\
Energy & 10 & 25 & 26 & 0.35 & 0.000 & 26 & 0.35\\
Energy & 16 & 25 & 23 & 0.14 & 0.000 & 24 & 0.15\\
Energy & 32 & 23 & 22 & 0.04 & 0.000 & 22 & 0.04\\
Energy & 50 & 23 & 21 & 0.01 & 0.000 & 20 & 0.01\\
\bottomrule\end{tabular}
\end{center}
Joint validation assigns all 27 decisions to midpoint at two and four calls for SWD$^2$. Merely changing the solver of the field pick nearly matches the joint decision at those budgets in median relative loss. The direction changes by 16 calls. At 32 calls joint validation selects midpoint twice for SWD$^2$, even though the energy analysis often still prefers midpoint. This is why selecting a solver requires a deployment metric.

\paragraph{Unit of validation.} Each fold holds out the fitted weights from one training seed. The observation, reference draws, source noise and projections are common within a law. This pairing reduces variability when comparing solvers. The folds overlap and do not measure transfer to independent observations.

\subsection{Isolating the effect of the solver on fixed interfaces}\label{app:fixedhead}
Use the same conditional SWD$^2$ folds and 15 candidates as Appendix~\ref{app:joint}. For head $h$ let $M(h)$ and $E(h)$ be the held-out scores under midpoint and Euler. We use three fixed heads and the head $h_E$ chosen by the lowest Euler endpoint error on the other two seeds. The latter is then evaluated with midpoint without changing weights or reselecting the head. This isolates the effect of switching solvers after selection.

\begin{center}
\begin{minipage}{\linewidth}
\centering\small\captionsetup{type=table}
\caption{Fixed interfaces and joint selection. The first two groups give wins out of 27 and median percentage reduction for $M(h)$ against the indicated Euler comparator. The final group counts losses, ties and wins of $M(h)$ against the joint choice $J$, then summarizes $100(M(h)/S_J-1)$ in percent.}\label{tab:fixedhead}
\setlength{\tabcolsep}{4pt}
\begin{tabular}{@{}rlrrrrrrrrrr@{}}\toprule
&&\multicolumn{2}{c}{vs.\ $E(h)$}&\multicolumn{2}{c}{vs.\ $E(h_E)$}&\multicolumn{6}{c}{vs.\ joint choice $J$}\\
\cmidrule(lr){3-4}\cmidrule(lr){5-6}\cmidrule(l){7-12}
Calls & $h$ & Wins & Red. & Wins & Red. & L & T & W & Median & Mean & Max.\\\midrule
2 & Linear & 27 & $70.96$ & 26 & $67.54$ & 22 & 1 & 4 & $0.403$ & $2.864$ & $12.308$\\
2 & Sum3 & 27 & $71.085$ & 27 & $67.526$ & 18 & 4 & 5 & $0.218$ & $2.512$ & $12.913$\\
2 & DualAffine & 27 & $71.252$ & 25 & $67.535$ & 21 & 1 & 5 & $0.654$ & $3.544$ & $25.577$\\
2 & $h_E$ & 24 & $66.29$ & 24 & $66.29$ & 24 & 3 & 0 & $5.154$ & $16.554$ & $76.494$\\
\addlinespace[3pt]
4 & Linear & 27 & $39.461$ & 27 & $33.777$ & 18 & 0 & 9 & $0.198$ & $1.548$ & $19.593$\\
4 & Sum3 & 27 & $39.467$ & 27 & $33.858$ & 16 & 3 & 8 & $0.172$ & $1.314$ & $17.855$\\
4 & DualAffine & 27 & $39.716$ & 27 & $33.988$ & 8 & 9 & 10 & $0.0$ & $-0.256$ & $9.722$\\
4 & $h_E$ & 27 & $25.383$ & 27 & $25.383$ & 19 & 5 & 3 & $2.776$ & $5.978$ & $24.232$\\
\addlinespace[3pt]
8 & Linear & 24 & $9.108$ & 21 & $6.329$ & 19 & 0 & 8 & $0.223$ & $2.127$ & $26.322$\\
8 & Sum3 & 24 & $9.123$ & 21 & $7.014$ & 18 & 2 & 7 & $0.29$ & $2.049$ & $24.043$\\
8 & DualAffine & 22 & $9.255$ & 22 & $7.525$ & 10 & 7 & 10 & $0.0$ & $1.054$ & $22.66$\\
8 & $h_E$ & 19 & $5.175$ & 19 & $5.175$ & 18 & 5 & 4 & $0.609$ & $2.997$ & $31.789$\\
\addlinespace[3pt]
32 & Linear & 1 & $-2.536$ & 2 & $-2.681$ & 25 & 0 & 2 & $2.681$ & $4.096$ & $24.877$\\
32 & Sum3 & 3 & $-2.536$ & 3 & $-2.79$ & 24 & 1 & 2 & $2.79$ & $4.087$ & $22.878$\\
32 & DualAffine & 3 & $-2.6$ & 3 & $-2.574$ & 25 & 0 & 2 & $2.585$ & $3.058$ & $22.396$\\
32 & $h_E$ & 2 & $-2.589$ & 2 & $-2.589$ & 26 & 1 & 0 & $2.595$ & $2.886$ & $5.839$\\
\bottomrule\end{tabular}
\end{minipage}
\end{center}
At two calls, switching Linear alone reduces error in every fold. Even the simple policy of using Sum3 with midpoint beats Euler selected by endpoint error in every fold. The smaller median gap of Linear or Sum3 to joint selection conceals a substantial cost on some laws. In particular, the head chosen for Euler can be a poor choice for midpoint. Switching that head to midpoint improves 24 folds but leaves a median $5.15\%$ excess over joint selection. Since $J$ always chooses midpoint here, the remaining gap compares interfaces under the same solver. At 32 calls the sign of the typical solver effect reverses. These comparisons support validating the solver at the intended budget and selecting the head under that solver. The percentages have different denominators and do not add.

\subsection{Where a small pooled selection penalty fails}\label{app:lawtails}
At two midpoint calls, using all 15 heads, keep the solver fixed and repeat the two-seed selection with each third seed held out. For each metric let $F$ and $E$ be held-out scores of the field and endpoint choices. Table~\ref{tab:lawtails} gives $100(F/E-1)$ separately by law. A negative value favors the field choice. The endpoint choice is based on the stated score on the two selection seeds. The folds share training runs and evaluation draws.
\begin{center}
\begin{minipage}{\linewidth}
\centering\small
\captionsetup{type=table}
\caption{Percent excess by held-out seed for the two-call midpoint solver. Pooled medians weight the 27 folds equally.}\label{tab:lawtails}
\begin{tabular}{@{}lrrrrrr@{}}\toprule
&\multicolumn{3}{c}{Conditional SWD$^2$}&\multicolumn{3}{c}{Energy score}\\
\cmidrule(lr){2-4}\cmidrule(l){5-7}
Law &13&23&37&13&23&37\\\midrule
Convolution with noise & 1.296 & 0.627 & 0.654 & 0.116 & -0.007 & 0.044\\
Convolution only & 2.763 & 5.386 & 8.645 & 0.128 & -0.256 & 0.309\\
Additive & 0.074 & 0.215 & 0.239 & -0.011 & 0.000 & 0.000\\
Mixed & 0.163 & 0.125 & 0.099 & -0.009 & 0.000 & 0.000\\
Multiplicative & 5.371 & 6.603 & 4.917 & 0.349 & 0.264 & 0.173\\
Missing coordinates & 0.000 & 0.000 & -12.538 & 0.789 & 0.195 & -1.019\\
Non-Gaussian additive & 25.577 & 20.276 & 20.138 & 0.502 & 0.775 & 0.489\\
Nonlinear clipping & 0.000 & 0.695 & -1.219 & 0.000 & 0.000 & 0.000\\
Random multiplicative & -0.885 & -0.767 & 1.111 & -0.035 & -0.034 & 0.000\\
\bottomrule\end{tabular}
\end{minipage}
\end{center}
The pooled conditional SWD$^2$ median of $.627\%$ obscures three large losses on non-Gaussian additive noise. In all three folds and for both metrics the choices are DualAffine by field loss and StateProduct by endpoint score. The same decisions cost $20.14$--$25.58\%$ in conditional SWD$^2$ but only $.49$--$.77\%$ in energy score. Median SWD$^2$ losses also reach $5.39\%$ for convolution alone and $5.37\%$ for multiplicative corruption. On missing coordinates the field selection instead wins by $12.54\%$ on one seed. These comparisons describe the laws. They provide no independent replication across folds and no threshold for an unseen law. For a specified deployment law one should compare the candidate heads on its endpoint score even when the pooled penalty is small.

\subsection{Separating solver choice from interface selection}\label{app:decompose}
At two calls compare four policies on identical held-out training seeds. $E,M$ keep Linear and use Euler or midpoint. $E^*$ chooses among 15 heads by two-seed Euler endpoint error. $J$ chooses both head and solver on those same seeds and selects midpoint in every fold. Each score below is conditional SWD$^2$ on the remaining seed, averaged over its three possible choices. Percentages average foldwise ratios. The first measures the reduction from changing Linear's solver. The second measures the cost of keeping Linear relative to joint selection.
\begin{center}\small
\begin{tabular}{@{}lrrrrrr@{}}\toprule
Channel & $E$ & $E^*$ & $M$ & $J$ & $100(1-M/E)$ & $100(M/J-1)$\\\midrule
Noisy convolution & .049437 & .046767 & .014341 & .014271 & 70.99 & .49\\
Convolution & .030288 & .029076 & .028928 & .027628 & 4.51 & 4.73\\
Gaussian additive & .054003 & .050544 & .015467 & .015438 & 71.36 & .19\\
Mixed & .055318 & .048980 & .015812 & .015791 & 71.42 & .13\\
Gain-dominant & .024634 & .020065 & .006388 & .006114 & 74.07 & 4.48\\
Erasure & .052823 & .048882 & .024076 & .024478 & 54.44 & $-1.54$\\
Impulsive additive & .055010 & .049725 & .026921 & .024441 & 51.06 & 10.17\\
Clipping & .033859 & .032747 & .017412 & .016241 & 48.57 & 7.22\\
Random gain & .030977 & .026725 & .008367 & .008375 & 72.99 & $-.09$\\\midrule
Equal-channel mean & .042928 & .039279 & .017523 & .016975 & 57.71 & 2.86\\\bottomrule
\end{tabular}
\end{center}

\paragraph{Two orders of selection.}
Using unrounded means across all 27 folds, $(\bar E-\bar M)/(\bar E-\bar J)=97.89\%$. Omitting each channel in turn gives $97.40$--$98.79\%$. If we instead select a head for Euler first, the fraction left for joint optimization is $(\bar E^*-\bar J)/(\bar E-\bar J)=85.94\%$. This second comparison allows the head to change again. Both decompositions depend on the baseline, metric and order of decisions. Neither estimates a causal effect of architecture.

\paragraph{Where selection matters.}
Linear midpoint has higher error than joint selection in 22 folds. Its excess exceeds $5\%$ of the joint score in nine folds. Averaging within each held-out seed gives excesses of $1.88\%$, $3.84\%$ and $2.88\%$ for seeds 13, 23 and 37. The mean relative excess reaches $10.17\%$ on impulsive noise, while erasure and random gain slightly favor keeping Linear on average. The folds share training runs and evaluation draws. The deletion range describes channel sensitivity, with no independence assumption. These comparisons evaluate selection across training seeds on the same channels.

\paragraph{How large is the gain over a fixed midpoint head?}
For each metric, select the joint head and solver using that metric on the other two training seeds. For a fixed midpoint score $F$ and the joint score $J$, report the median and maximum of $100(F/J-1)$ and the number of folds with $J<F$ or $F>1.05J$. Ties count in neither column. All rows use the 15-head candidate set.
\begin{center}\small
\begin{tabular}{@{}llrrrr@{}}\toprule
Metric&Fixed head&Median (\%)&Maximum (\%)&Joint wins&Above 5\%\\\midrule
SWD$^2$&Linear&.403&12.31&22/27&9\\
&Sum3&.218&12.91&18/27&7\\
&DualAffine&.654&25.58&21/27&8\\
Energy&Linear&.047&1.22&24/27&0\\
&Sum3&.097&.77&23/27&0\\
&DualAffine&.000&.77&10/27&0\\\bottomrule
\end{tabular}
\end{center}
Relative to Linear midpoint, joint choice reduces the mean SWD$^2$ by $3.13\%$ and the mean energy score by $.14\%$. These are ratios of means. For SWD$^2$, divide each channel's summed signed difference $F-J$ by the total over all folds. Impulsive additive noise accounts for $50.25\%$, convolution alone $26.34\%$ and clipping $23.73\%$. Erasure offsets $8.15\%$ of the total. The positive shares can therefore sum to more than $100\%$. Removing StateProduct lowers the count above $5\%$ for Linear from nine to six. With 12 candidates, joint choice wins 19/27 and lowers the mean by $1.47\%$. A fixed midpoint head is competitive on typical folds. The largest gains from head selection depend on the channel and the evaluation metric.

\paragraph{Holding out both training seed and evaluation draws.}\label{app:freshselection}
We restrict the two-call intervention study to the five interfaces of Appendix~\ref{sec:checksyn} and two solvers. We use 64 draws per observation. Appendix~\ref{app:drawchoice} examines 32 calls with all 15 interfaces. For each channel and metric, we select the pair with the lowest two-seed mean on the main benchmark panel. We score the omitted seed by averaging its results over panels 0--2. Linear with each solver uses the same held-out draws. All four panels use the same 135 fitted networks.

\begin{table}[!htbp]
\centering\small
\caption{Two-call selection on the first 64 draws of each independent panel. $E$ and $M$ use Linear with Euler and midpoint. $J$ selects both head and solver. Scores average the 27 overlapping folds, with equal weight for each channel and held-out seed. Percentages use the unrounded means.}
\label{tab:freshselection}
\begin{tabular}{@{}lrrrrr@{}}\toprule
Metric & $\bar E$ & $\bar M$ & $\bar J$ & $(\bar E-\bar M)/(\bar E-\bar J)$ & $(\bar M-\bar J)/\bar M$\\\midrule
SWD$^2$ & .041138 & .016561 & .016331 & $99.07\%$ & $1.39\%$\\
Energy score & .679886 & .629993 & .629191 & $98.42\%$ & $.127\%$\\\bottomrule
\end{tabular}
\end{table}

Midpoint wins selection in all 27 folds for each metric. The last column measures the additional gain over Linear midpoint. The preceding column measures the share of the total gain from changing Linear's solver alone. Their denominators differ. For the same five candidates, testing the omitted seed on the main panel gives a $1.40\%$ gain over Linear midpoint in SWD$^2$, close to the $1.39\%$ on independent draws. The larger $3.13\%$ gain above uses all 15 candidates, including StateProduct, which wins the main-panel midpoint comparison on impulsive noise. The independent panels vary observations, source draws, targets and projection directions within the same nine channels. They do not test transfer to unseen channels.

For the five candidates at 64 draws, clipping and noiseless convolution account for $99.31\%$ of the net reduction in SWD$^2$ (Table~\ref{tab:synshare}). Over the other seven channels pooled together the relative reduction is $.014\%$. Missing coordinates give a loss. This post hoc breakdown measures concentration within the nine observed channels.

\begin{table}[!htbp]
\centering\small
\caption{Two calls on independent draws. $M_c$ and $J_c$ are the channel means of Linear midpoint and joint selection from Table~\ref{tab:freshselection}. For $D_c=M_c-J_c$, relative gain is $100D_c/M_c$ and share is $100D_c/\sum_k D_k$. Both percentages use unrounded scores.}
\label{tab:synshare}
\begin{tabular}{@{}lrrrr@{}}\toprule
Channel & $M_c$ & $J_c$ & Relative gain (\%) & Share (\%)\\\midrule
Additive & 0.01540382 & 0.01540087 & $0.019$ & $0.143$\\
Mixed & 0.01640389 & 0.01637890 & $0.152$ & $1.208$\\
Multiplicative & 0.00641496 & 0.00641362 & $0.021$ & $0.064$\\
Random gain & 0.00824418 & 0.00820523 & $0.472$ & $1.882$\\
Missing coordinates & 0.01967527 & 0.01972953 & $-0.276$ & $-2.622$\\
Convolution & 0.02694132 & 0.02635401 & $2.180$ & $28.375$\\
Convolution + noise & 0.01414470 & 0.01414431 & $0.003$ & $0.019$\\
Impulsive noise & 0.02586320 & 0.02586320 & $0.000$ & $0.000$\\
Clipping & 0.01596183 & 0.01449367 & $9.198$ & $70.932$\\
\bottomrule\end{tabular}
\end{table}

\subsection{How well does a short list of heads transfer?}\label{app:shortlist}
\paragraph{Concentration across channels.}
The three largest contributors to the signed SWD$^2$ reduction over Linear midpoint are impulsive noise, convolution alone and clipping. Excluding those channels leaves 18 folds. Over those folds joint choice has $.019\%$ \emph{higher} mean SWD$^2$ than Linear midpoint despite a $.172\%$ median excess for Linear. This exclusion depends on the observed contributions and measures their concentration.

\paragraph{Retrospective subsets.}
Fix midpoint at two calls and use each metric separately to select a head on two training seeds for the same channel. For score $H$ of this policy we compute $100(\bar M-\bar H)/(\bar M-\bar J)$ with $M$ the Linear midpoint score and $J$ the full joint decision. DA is DualAffine, SP is StateProduct and the base set contains Linear and Sum3. The last column counts held-out folds with $H>1.05J$ on SWD$^2$.
\begin{center}\small
\begin{tabular}{@{}lrrr@{}}\toprule
Candidate set & SWD$^2$ gain recovered (\%) & Energy gain recovered (\%) & Above 5\%\\\midrule
Base &20.59&12.38&7/27\\
Base and DA&40.44&64.14&5/27\\
Base and SP&71.18&32.22&4/27\\
Base, DA and SP&91.03&83.98&2/27\\\bottomrule
\end{tabular}
\end{center}

\paragraph{Choosing the set without the target channel.}
The retrospective choice of four heads uses all outcomes on the main panel. To test a reproducible alternative, for each held-out seed and channel we use only the other two seeds on the other eight channels to design the set. Enumerate all $\binom{14}{3}=364$ four-head sets containing Linear. In each source channel, take the minimum two-seed mean among the four. Choose the set minimizing the unnormalized average of these eight minima, breaking ties by lexicographic order of the three additional names. Only then use the two selection seeds on the target channel to choose one of the four. We score that head on the held-out seed. This withholds the channel for set construction, while the final head still uses within-channel validation.
\begin{center}\small
\begin{tabular}{@{}lrrrr@{}}\toprule
Metric & Linear midpoint & Transferred set & Full joint & Wins / ties / losses vs.\ Linear\\\midrule
SWD$^2$ &.017523&.017562&.016975&10 / 12 / 5\\
Energy &.641803&.641387&.640892&16 / 7 / 4\\\bottomrule
\end{tabular}
\end{center}
The transfer rule raises mean SWD$^2$ by $.218\%$ and lowers mean energy score by $.065\%$ relative to Linear midpoint. A short set can capture much of the observed benefit in retrospect. The folds reuse the main panel and training runs. This comparison gives no uncertainty estimate for fresh observations or guarantee for a new channel.
\clearpage
\subsection{How many conditional draws should be sorted together?}\label{app:draws}
We vary the scoring rule at fixed outputs and the solver budget at fixed scoring rule. Appendix~\ref{app:drawcorr} connects field and endpoint rankings to selection across channels. Appendix~\ref{app:sharedranks} gives the comparison with planar generation and the field-only selection rule. Tables~\ref{tab:drawscores2}--\ref{tab:drawscores32} give the channel means.

\subsubsection{Changing the empirical score with the trajectories fixed}
\paragraph{Paired sampling.}
For each of the nine channels, we use three independent panels of 64 observations each. For each observation $X$, we draw 4,096 initial states $X+.487Z$ and two independent sets of 4,096 targets from the law of $S\mid X$. One target set scores predictions. Comparing the two sets measures the sampling discrepancy even when the laws agree. We draw 32 unit directions per panel by normalizing independent standard Gaussian vectors. Within each channel, all interfaces, training seeds, budgets and solvers share the observations, initial states, targets and directions. We evaluate the 405 fitted fields and the nine analytic population fields with uniform Euler and explicit midpoint at 2, 4 and 32 velocity calls. Field MSE uses a separate sample of 4,096 path points per panel.

\paragraph{Block size versus sample count.}
For each observation and direction, split the projected outputs and targets into $4096/n$ disjoint blocks of size $n\in\{64,256,1024,4096\}$. Sort within each block and average squared differences at matching ranks over ranks, blocks, directions and observations. All four scores use the same 4,096 outputs. Conditional on the observations and directions, averaging independent blocks reduces variance while retaining the expectation of the small-block score. The energy score and expected paired MSE use all draws irrespective of $n$. Coupled MSE compares each output to a 128-call midpoint solution of the population field from the same initial state. This particular coupling need not be optimal.

The first block of 64 draws reproduces the five-interface solver scores in Appendix~\ref{sec:checksyn}. Across $135\times 3\times 2\times 3=2{,}430$ fit, panel, solver and budget combinations, the largest absolute difference in SWD$^2$ is below $1.19\times10^{-7}$. The mean discrepancy between independent target samples is $.012156$ on that first block. Averaging all blocks gives $.012330$, $.003947$, $.001287$ and $.000437$ in order of increasing $n$. These panels are separate from the main benchmark panel.

\paragraph{Why a smaller spread can help.}
Fix $X$ and a direction. Draw two independent samples of size $n$ from the same projected conditional law with finite second moment. Center both at the true projected mean and denote the sorted values by $u_i,v_i$. Let $V$ be the projected variance and $R_n=\E[n^{-1}\sum_i(u_i-v_i)^2]$. Scaling the first sample by $a\geq 0$ preserves order. The identity $(au_i-v_i)^2=a(u_i-v_i)^2+(a^2-a)u_i^2+(1-a)v_i^2$ and the fact that sorting preserves each sum of squares give expected empirical cost $V(a-1)^2+aR_n$. In the population the same dilation costs $V(a-1)^2$, since the monotone coupling pairs each value with its scaled copy. Both formulas average over observations and directions for common $a$, taking $V,R_n$ to be the corresponding averages.

For $V>0$ the empirical cost in expectation is smallest at $\max\{0,1-R_n/(2V)\}$. Averaging over uniform directions gives $V=\E[\mathrm{tr}\,\Cov(S\mid X)]/8$. Using the nine-channel estimate $.12265$ and the target discrepancies above gives illustrative scales $.9497$ at $n=64$ and $.9982$ at $n=4096$. Subtracting a common target discrepancy leaves every ranking unchanged.

\begin{table}[!htbp]
\centering\small
\caption{Midpoint wins over Euler. The benchmark uses a separate 64-draw panel. On three matched panels we compare the first 64 draws with the average over blocks of size $n$ using all draws. The five-interface subset is defined in Appendix~\ref{sec:checksyn}.}\label{tab:drawbridge}
\begin{tabular*}{\linewidth}{@{\extracolsep{\fill}}lrrrrrrrr@{}}\toprule
Interfaces & Calls & Benchmark & Finite fits & First & 64 & 256 & 1,024 & 4,096\\\midrule
15 & 2 & 395/405 &405&358&359&394&396&396\\
15 & 4 & 388/405 &405&350&364&389&391&392\\
15 & 32 & 32/405 &404&6&3&278&308&314\\\midrule
5 & 2 & 135/135 &135&120&120&135&135&135\\
5 & 4 & 135/135 &135&120&123&135&135&135\\
5 & 32 & 12/135 &134&2&0&104&114&114\\\bottomrule
\end{tabular*}
\end{table}

\clearpage
\subsubsection{Solver comparisons and numerical reliability}\label{app:drawfailure}
\paragraph{Control with known velocities.}
At 32 calls, Euler wins on all 27 channel--panel pairs for $n=64$ and midpoint wins all 27 for both $n=1024$ and $4096$. Mean Euler and midpoint SWD$^2$ change from $(.012076,.012335)$ to $(.000692,.000442)$ between the smallest and largest blocks. For each channel we divide the root mean squared distance from the output to the true conditional mean by its target counterpart. The median ratio across channels is $.9594$ for Euler and $.9997$ for midpoint. This control isolates a change in the score without any field estimation error. The dilation calculation illustrates one mechanism. Actual solver outputs can also differ in shape and location, and a finite block comparison cannot determine the population ordering.
\paragraph{A nonfinite StateAffine result.}
Among 405 fits, the StateAffine network trained on nonlinear clipping with seed 23 returns a nonfinite score on one of 192 observations at 32 calls (panel 2, observation 56, both numbered from zero). This occurs with both solvers at all four block sizes, accounting for eight records. The first 64 draws give a finite score, as do both lower call budgets. Hence the count of finite fits depends on which sample is evaluated (Table~\ref{tab:drawbridge}). Seeds 13 and 37 give finite scores on clipping at all budgets. The measurements do not identify the cause. We count the failed fit separately and give neither solver a win. We do not substitute a mean over 191 observations or pool only the surviving seeds for that interface and channel.

\begin{table}[!htbp]
\centering\small
\caption{Midpoint wins over Euler at 32 calls. Each channel has 45 fits. NF counts fits with a nonfinite score. The last two columns count changes in the preferred solver between blocks of size 64 and 4,096. E and M denote Euler and midpoint.}\label{tab:drawchanges}
\begin{tabular*}{\linewidth}{@{\extracolsep{\fill}}lrrrrrrrr@{}}\toprule
Channel & Finite & NF & 64 & 256 & 1,024 & 4,096 & E to M & M to E\\\midrule
Additive &45&0&0&44&45&45&45&0\\
Mixed &45&0&0&42&42&42&42&0\\
Gain-dominant &45&0&0&39&42&42&42&0\\
Random gain &45&0&0&39&42&42&42&0\\
Erasure &45&0&2&2&1&1&0&1\\
Convolution &45&0&1&29&34&35&34&0\\
Noisy convolution &45&0&0&42&44&44&44&0\\
Impulsive &45&0&0&41&43&45&45&0\\
Clipping &44&1&0&0&15&18&18&0\\\midrule
Total &404&1&3&278&308&314&312&1\\\bottomrule
\end{tabular*}
\end{table}

\paragraph{Magnitude and replication.}
At 32 calls and $n=4096$, midpoint wins 314 fits and Euler wins 90. Of 313 changes of winner relative to $n=64$, 295 repeat on all three panels separately. Using only the first block of 64 gives 310 changes instead. A count gives equal weight to each comparison regardless of magnitude. At $n=256$, for instance, midpoint wins most fits but has a larger mean SWD$^2$ (Table~\ref{tab:drawmeans}). Even at $n=4096$ its absolute advantage in the mean is small.

\begin{table}[!htbp]
\centering\small
\caption{Scores on the 404 finite fits at 32 calls. Gap is midpoint minus Euler in units of $10^{-3}$. The last three columns count agreements on the preferred solver with the energy score, coupled MSE and expected paired MSE, each computed once on all draws.}\label{tab:drawmeans}
\begin{tabular*}{\linewidth}{@{\extracolsep{\fill}}rrrrrrr@{}}\toprule
Block size & Euler SWD$^2$ & Midpoint SWD$^2$ & Gap & Energy & Coupled & Paired\\\midrule
64&.015809&.016210&$+.401$&93&124&402\\
256&.007857&.007928&$+.071$&312&379&127\\
1,024&.005426&.005392&$-.035$&332&369&95\\
4,096&.004716&.004648&$-.069$&332&363&89\\\bottomrule
\end{tabular*}
\end{table}

\paragraph{Sampling uncertainty.}
We resample 64 observations with replacement within each panel 1,000 times, preserving all pairings across solvers, interfaces, training seeds and draw counts. For 259 fits, pointwise 95\% percentile intervals for the gap at 64 and 4,096 exclude zero on opposite sides. For 401 fits the interval for the change in the gap lies below zero. These intervals condition on the fitted weights, panels and projections. They do not account for training variation or simultaneous comparisons. The fits share data, so counts describe this experiment.

\clearpage
\subsubsection{Reversals between interfaces at a fixed scoring rule}\label{app:drawheads}
We now compare two fitted fields under the same solver. For a fixed channel and training seed, retain a challenger if it has lower field MSE than the comparator. We first average over all three panels, then require more than $1\%$ higher SWD$^2$ at four calls and more than $1\%$ lower SWD$^2$ at 32. For the opposite direction we exchange the inequalities. For either comparator, the failure under clipping leaves $14\times27-1=377$ complete pairs. The three-panel field probes and endpoint samples differ from the single-panel benchmark in Table~\ref{tab:symmetric}.

\begin{table}[!htbp]
\centering\small
\caption{Among pairs with lower field loss, each cell gives losses followed by wins and wins followed by losses as calls increase from four to 32. The last column counts the former on impulsive noise alone with 4,096 draws.}\label{tab:drawrev}
\begin{tabular*}{\linewidth}{@{\extracolsep{\fill}}llrrrrrr@{}}\toprule
Solver & Baseline & Lower field & 64 & 256 & 1,024 & 4,096 & Impulsive\\\midrule
Euler & Linear &184&2, 6&9, 7&13, 8&15, 7&13\\
Euler & Sum3 &233&5, 2&12, 4&16, 5&19, 6&16\\
Midpoint & Linear &184&0, 2&0, 5&1, 5&3, 6&3\\
Midpoint & Sum3 &233&0, 2&0, 4&3, 4&4, 4&4\\\bottomrule
\end{tabular*}
\end{table}

\paragraph{Impulsive noise.}
Table~\ref{tab:impulse} uses the first 64 draws to compare errors on refined maps and errors of the finite solver. The full sample tests whether the endpoint ordering persists. Against Sum3, DualAffine meets the Euler reversal criterion on three of nine seed--panel pairs using the first 64 draws. Averaging blocks of size 64, 256, 1,024 and 4,096 gives five, six, eight and eight pairs. At 4,096 it also meets the criterion for each of the three seeds after averaging panels. Coupled MSE gives eight of nine and the energy score gives none at the same relative margin. The scale of a relative margin depends on the metric.

\begin{table}[!htbp]
\centering\small
\caption{Euler on impulsive noise, using all 4,096 draws. Entries are differences from Sum3 in units of $10^{-3}$. The last column subtracts the 32-call gap from the four-call gap on the same observations. Intervals use the paired resampling of Appendix~\ref{app:drawfailure} after averaging fixed seeds.}\label{tab:drawinteraction}
\begin{tabular*}{\linewidth}{@{\extracolsep{\fill}}llrrr@{}}\toprule
Interface & Metric & 4 calls & 32 calls & 4 minus 32\\\midrule
DualAffine & SWD$^2$ & $+.686$ & $-.364$ & $+1.050$\\
& 95\% interval & $[-.130,1.350]$ & $[-.841,-.026]$ & $[.632,1.445]$\\
& Coupled MSE & $+.714$ & $-.714$ & $+1.428$\\
& 95\% interval & $[-.352,1.550]$ & $[-1.534,-.075]$ & $[.990,1.911]$\\
& Energy & $+.295$ & $-.370$ & $+.665$\\
& 95\% interval & $[-.337,.760]$ & $[-.765,-.063]$ & $[.406,.880]$\\\midrule
ObsAffine & SWD$^2$ & $+.972$ & $-.264$ & $+1.237$\\
& 95\% interval & $[.328,1.499]$ & $[-.593,-.014]$ & $[.861,1.588]$\\\bottomrule
\end{tabular*}
\end{table}

\paragraph{What the intervals establish.}
The four-call interval for DualAffine includes zero on all three metrics. The change in its relative performance is better resolved, with positive intervals on all three. A positive change alone does not require a crossing. In particular, the gap can narrow without ever becoming negative. In an exploratory comparison, ObsAffine clears the SWD$^2$ margins against Sum3 in all nine seed--panel pairs. The concentration on impulsive noise, the weaker midpoint result and the dependence on the comparator limit extrapolation to new channels. These tests do not identify the radial mechanism of Section~\ref{sec:main_geometry} in trained restoration models.

\paragraph{Joint versus separate comparisons.}
Across the 27 matched comparisons of DualAffine with Linear, DualAffine has lower field error in 26, lower four-call Euler SWD$^2$ in 11 and lower 32-call SWD$^2$ in 26 (Table~\ref{tab:main_interfaces}). These marginal counts alone do not establish a reversal. Table~\ref{tab:drawrev} tests the three conditions on the same pair and applies both relative margins. This distinction matters when the differences between interfaces are small.

\clearpage
\subsubsection{Choosing an interface and solver on held-out seeds and panels}\label{app:drawchoice}
We compare the decisions induced by different block sizes. For each channel, reserve one training seed and one panel. Choose among 15 interfaces and two solvers by minimizing average SWD$^2$ on the other two seeds crossed with the other two panels at 32 calls. Evaluate the chosen pair on the reserved seed and panel, sorting all 4,096 draws together. Repeat over all nine choices of seed and panel per channel. The resulting 81 folds overlap. The design tests within-channel selection and does not estimate transfer to unseen channels.

\paragraph{Eligibility.}
A nonfinite observation in any of the four selection cells makes that candidate ineligible. This leaves 28 eligible pairs in four clipping folds and 30 in the other 77 folds. In particular, when seed 23 and panel 2 are both withheld, both StateAffine candidates remain eligible. The 4,096 rule selects DualAffine with midpoint in this fold. No test score affects eligibility. All chosen pairs return finite test scores at every block size.

\begin{table}[!htbp]
\centering\small
\caption{Joint choice at 32 calls. Counts are out of 81. Test scores always use 4,096 draws. Regret is the excess over the best finite pair on each test fold, an unavailable oracle. All scores are losses.}\label{tab:drawrules}
\begin{tabular*}{\linewidth}{@{\extracolsep{\fill}}rrrrrrrr@{}}\toprule
Block & Midpoint & StateAffine & SWD$^2$ & Regret & Coupled MSE & Energy & Paired MSE\\\midrule
64 &1&15&.002460&.000498&.003844&.619320&.237493\\
256 &63&14&.002231&.000269&.003547&.619084&.244992\\
1,024 &71&4&.002171&.000210&.003485&.619007&.245677\\
4,096 &72&5&.002162&.000200&.003444&.618982&.245761\\\bottomrule
\end{tabular*}
\end{table}

\begin{table}[!htbp]
\centering\small
\caption{Mean held-out SWD$^2$ by channel. Percent change compares the 4,096 and 64 selection rules using unrounded means. The pooled change uses the ratio of means.}\label{tab:drawbylaw}
\begin{tabular*}{.89\linewidth}{@{\extracolsep{\fill}}lrrrrr@{}}\toprule
Channel & 64 & 256 & 1,024 & 4,096 & Change (\%)\\\midrule
Additive &.000596&.000310&.000310&.000310&$-48.03$\\
Mixed &.000624&.000322&.000322&.000322&$-48.46$\\
Gain-dominant &.000234&.000107&.000105&.000105&$-55.27$\\
Random gain &.000330&.000172&.000172&.000172&$-47.94$\\
Erasure &.009814&.009814&.009483&.009483&$-3.37$\\
Convolution &.004960&.004475&.004299&.004191&$-15.49$\\
Noisy convolution &.000613&.000343&.000343&.000343&$-44.01$\\
Impulsive &.001211&.000777&.000777&.000805&$-33.57$\\
Clipping &.003758&.003758&.003731&.003724&$-.90$\\\midrule
Pooled &.002460&.002231&.002171&.002162&$-12.13$\\\bottomrule
\end{tabular*}
\end{table}

\paragraph{Which choice changes?}
From 64 to 4,096 the solver changes in 71 folds and the interface in 21. Replacing only the solver gives mean SWD$^2$ $.002268$ and replacing only the interface gives $.002361$. Their effects can interact. The joint change lowers SWD$^2$ in 72 folds with nine ties. Mean regret falls $59.88\%$, coupled MSE falls $10.39\%$ and energy falls $.055\%$, while paired MSE rises $3.48\%$. Mean SWD$^2$ at 1,024 is within $.45\%$ of that at 4,096. This comparison fixes the total sample count throughout. Relative to the 64 rule, the 4,096 rule improves coupled MSE on 61 folds, energy on 68 and paired MSE on one. The same nine folds tie on every metric.

\paragraph{Fixed alternatives and sensitivity.}
Linear with midpoint scores $.002410$. The post hoc fixed comparator DualAffine with midpoint scores $.002138$, slightly better than joint selection. The benefit from changing the selection score therefore does not establish an advantage over a strong fixed pair. Excluding clipping only gives a $14.43\%$ reduction in mean SWD$^2$. Keeping all channels and removing StateAffine uniformly gives a $13.79\%$ reduction.

\clearpage
\subsubsection{Conditional SWD\texorpdfstring{$^2$}{2} by interface and channel at 4,096 draws}\label{app:drawraw}
At two calls, six distinct interfaces achieve a channel minimum with midpoint. For example, StateProduct has the lowest mean on impulsive noise, gain-dominant corruption and random gain, while StateAffine leads on erasure. Euler favors StateProduct on seven channels. The scores compare the same draws at a fixed call budget.
\begin{table}[!htbp]
\centering\normalsize\renewcommand{\arraystretch}{1.065}
\caption{Two calls. Conditional SWD$^2$ with 4,096 draws per observation. Each learned entry averages training seeds 13, 23 and 37. Each seed uses three panels of 64 observations. The population row integrates the known field on the same grid. Bold marks the lowest unrounded learned mean per channel and solver. Differences at the rounding scale do not establish a reliable ordering.}\label{tab:drawscores2}
\setlength{\tabcolsep}{3pt}
\begin{tabular*}{\linewidth}{@{\extracolsep{\fill}}l*{9}{r}@{}}\toprule
\textbf{Euler} & Add. & Mixed & Gain-dom. & Random & Erasure & Conv. & Noisy conv. & Impulsive & Clipping\\\midrule
Linear & .047196 & .048782 & .022554 & .027721 & .042904 & .022116 & .043465 & .047292 & .026758\\
Sum2 & .047158 & .048779 & .022533 & .027760 & .044304 & .022054 & .043534 & .047365 & .026787\\
Sum3 & .047161 & .048771 & .022514 & .027775 & .043676 & .021728 & .043560 & .047389 & .026947\\
\addlinespace[2pt]
SiLUAdd & .047187 & .048768 & .022546 & .027748 & .043278 & .021715 & .043529 & .047426 & .026664\\
LearnedProduct & .047046 & .048298 & .022517 & .027668 & .040714 & \textbf{.021255} & .043414 & .048123 & .027061\\
LearnedGate & .047082 & .048591 & .022553 & .027595 & .043504 & .022187 & .043493 & .048323 & .027449\\
LearnedAffine & .047190 & .048793 & .022513 & .027649 & .043722 & .021601 & .043599 & .047736 & .027551\\
GatedAffine & .047186 & .048773 & .022553 & .027717 & .043680 & .022202 & .043548 & .047827 & .027264\\
\addlinespace[2pt]
ObsProduct & .043787 & .044166 & .019350 & .024314 & .138720 & .025029 & .040718 & .041820 & .026442\\
StateProduct & \textbf{.043240} & \textbf{.041696} & \textbf{.016875} & \textbf{.022291} & .042220 & .021308 & \textbf{.039134} & \textbf{.040751} & \textbf{.025108}\\
DualProduct & .047304 & .048716 & .022590 & .027737 & \textbf{.038655} & .023282 & .042950 & .049324 & .027721\\
ObsAffine & .047265 & .048596 & .022604 & .027610 & .042410 & .021892 & .043350 & .049129 & .026941\\
StateAffine & .047037 & .048581 & .022562 & .027629 & .043430 & .022077 & .043586 & .048101 & .027553\\
DualAffine & .047471 & .048835 & .022581 & .027810 & .045691 & .021905 & .043854 & .049740 & .027628\\
PathAffine & .047536 & .049086 & .022823 & .028565 & .043067 & .023098 & .043668 & .047885 & .027244\\
\midrule
Population & .047557 & .049011 & .022554 & .028086 & .044100 & .025459 & .044925 & .050464 & .025590\\
\midrule
\textbf{Midpoint} & Add. & Mixed & Gain-dom. & Random & Erasure & Conv. & Noisy conv. & Impulsive & Clipping\\\midrule
Linear & .000364 & .000391 & .002041 & .001353 & .010717 & .020871 & .001500 & .018907 & .007398\\
Sum2 & .000366 & .000398 & .002021 & .001368 & .011666 & .020686 & .001499 & .019128 & .007378\\
Sum3 & .000364 & .000406 & .002001 & .001368 & .011230 & .020177 & .001489 & .019221 & .007501\\
\addlinespace[2pt]
SiLUAdd & .000365 & .000393 & .002029 & .001352 & .011281 & .020163 & .001509 & .019167 & .007028\\
LearnedProduct & .000369 & .000402 & .002048 & .001329 & .010781 & \textbf{.019507} & .001497 & .019954 & .007249\\
LearnedGate & .000364 & .000387 & .002051 & .001325 & .012422 & .021179 & .001519 & .020141 & .007047\\
LearnedAffine & .000361 & .000397 & .002079 & .001277 & .012187 & .020066 & .001516 & .019666 & .007079\\
GatedAffine & .000360 & .000394 & .002034 & .001322 & .011077 & .020699 & .001502 & .019447 & .006730\\
\addlinespace[2pt]
ObsProduct & .001266 & .001627 & .002011 & .001596 & .138660 & .028208 & .003715 & .016195 & .010316\\
StateProduct & .000592 & .000636 & \textbf{.001224} & \textbf{.001139} & .029700 & .027932 & .001953 & \textbf{.015915} & .019278\\
DualProduct & .000674 & .000696 & .002081 & .001512 & .014973 & .025147 & .002359 & .021557 & .006216\\
ObsAffine & \textbf{.000358} & \textbf{.000375} & .002026 & .001323 & .010941 & .020082 & .001501 & .020757 & .007264\\
StateAffine & .000359 & .000380 & .002019 & .001351 & \textbf{.010601} & .020192 & .001529 & .019728 & .006787\\
DualAffine & .000358 & .000388 & .002137 & .001335 & .011174 & .019818 & .001497 & .021451 & \textbf{.006168}\\
PathAffine & .000402 & .000502 & .001695 & .001267 & .016118 & .022213 & \textbf{.001440} & .020378 & .007769\\
\midrule
Population & .000359 & .000398 & .002149 & .001419 & .003923 & .023055 & .001775 & .021811 & .002061\\
\bottomrule\end{tabular*}
\par\smallskip\raggedright Columns follow Table~\ref{tab:laws}. Add. denotes additive noise, Gain-dom. the gain-dominant channel, Random the random gain channel, Conv. noiseless convolution and Noisy conv. convolution with additive noise.
\end{table}
\clearpage
\paragraph{Four calls.}
With midpoint, DualAffine gives the lowest mean on six channels, StateAffine on additive and gain-dominant noise, and LearnedGate on mixed noise. With Euler, StateProduct gives the lowest mean on six channels, including impulsive noise. The ranking gaps can be small. On mixed noise, LearnedGate and DualAffine have identical midpoint scores to six decimal places.
\begin{table}[!htbp]
\centering\normalsize\renewcommand{\arraystretch}{1.065}
\caption{Four calls. Conditional SWD$^2$ with 4,096 draws per observation. Each learned entry averages three seeds and three panels. The population row uses the known field. Bold marks the lowest unrounded learned mean per channel and solver. A smaller score than the population row is possible because that row also includes discretization error.}\label{tab:drawscores4}
\setlength{\tabcolsep}{3pt}
\begin{tabular*}{\linewidth}{@{\extracolsep{\fill}}l*{9}{r}@{}}\toprule
\textbf{Euler} & Add. & Mixed & Gain-dom. & Random & Erasure & Conv. & Noisy conv. & Impulsive & Clipping\\\midrule
Linear & .014803 & .015420 & .006483 & .008412 & .017976 & .011060 & .013453 & .015701 & .011086\\
Sum2 & .014789 & .015426 & .006477 & .008432 & .018996 & .011117 & .013482 & .015622 & .011077\\
Sum3 & .014792 & .015424 & .006473 & .008447 & .018501 & .010790 & .013492 & .015581 & .011102\\
\addlinespace[2pt]
SiLUAdd & .014799 & .015418 & .006481 & .008418 & .018473 & .010905 & .013459 & .015694 & .010788\\
LearnedProduct & .014777 & .015266 & .006489 & .008389 & \textbf{.016847} & .010996 & .013398 & .015747 & .011070\\
LearnedGate & .014760 & .015343 & .006482 & .008338 & .019142 & .011300 & .013456 & .015962 & .010944\\
LearnedAffine & .014804 & .015426 & .006464 & .008342 & .019148 & .010832 & .013458 & .015910 & .011169\\
GatedAffine & .014802 & .015421 & .006481 & .008366 & .018424 & .011006 & .013463 & .015878 & .010750\\
\addlinespace[2pt]
ObsProduct & .014334 & .014767 & .005597 & .007337 & .138615 & .018345 & .014413 & .014911 & .011881\\
StateProduct & \textbf{.013633} & \textbf{.012620} & \textbf{.004044} & \textbf{.005975} & .030083 & .015259 & \textbf{.012441} & \textbf{.013761} & .016500\\
DualProduct & .014808 & .015332 & .006506 & .008343 & .020549 & .016125 & .013811 & .016581 & .010571\\
ObsAffine & .014873 & .015354 & .006466 & .008298 & .017874 & .010994 & .013334 & .016554 & .010725\\
StateAffine & .014809 & .015368 & .006407 & .008229 & .017603 & .010934 & .013465 & .015728 & .010699\\
DualAffine & .014983 & .015478 & .006480 & .008346 & .018212 & \textbf{.010616} & .013497 & .016267 & \textbf{.010496}\\
PathAffine & .014923 & .015504 & .006567 & .008811 & .020459 & .011527 & .013627 & .016394 & .011087\\
\midrule
Population & .014989 & .015486 & .006469 & .008356 & .012895 & .011337 & .013654 & .015837 & .007755\\
\midrule
\textbf{Midpoint} & Add. & Mixed & Gain-dom. & Random & Erasure & Conv. & Noisy conv. & Impulsive & Clipping\\\midrule
Linear & .000384 & .000412 & .000121 & .000334 & .009703 & .007759 & .000497 & .002339 & .005307\\
Sum2 & .000385 & .000421 & .000121 & .000361 & .010973 & .007626 & .000503 & .002300 & .005316\\
Sum3 & .000388 & .000429 & .000121 & .000371 & .010339 & .007418 & .000508 & .002323 & .005324\\
\addlinespace[2pt]
SiLUAdd & .000384 & .000415 & .000121 & .000335 & .010374 & .007418 & .000494 & .002316 & .005005\\
LearnedProduct & .000386 & .000423 & .000123 & .000337 & .009095 & .007692 & .000474 & .002175 & .005602\\
LearnedGate & .000380 & \textbf{.000403} & .000120 & .000285 & .011448 & .008081 & .000485 & .002285 & .005160\\
LearnedAffine & .000382 & .000418 & .000121 & .000276 & .011430 & .007404 & .000487 & .002331 & .005302\\
GatedAffine & .000383 & .000415 & .000121 & .000295 & .010176 & .007542 & .000487 & .002271 & .004992\\
\addlinespace[2pt]
ObsProduct & .001271 & .001680 & .000794 & .000917 & .138600 & .018051 & .003229 & .003373 & .007627\\
StateProduct & .000640 & .000663 & .000739 & .000745 & .036261 & .017084 & .001377 & .002783 & .017275\\
DualProduct & .000638 & .000661 & .000196 & .000417 & .017320 & .017167 & .001678 & .002797 & .004189\\
ObsAffine & .000382 & .000405 & .000114 & .000253 & .010086 & .007709 & .000470 & .002355 & .005010\\
StateAffine & \textbf{.000377} & .000405 & \textbf{.000111} & .000267 & .009087 & .007623 & .000463 & .002178 & .004594\\
DualAffine & .000378 & .000403 & .000111 & \textbf{.000242} & \textbf{.009004} & \textbf{.007191} & \textbf{.000437} & \textbf{.002160} & \textbf{.004078}\\
PathAffine & .000410 & .000500 & .000125 & .000472 & .013457 & .008127 & .000614 & .002761 & .005676\\
\midrule
Population & .000372 & .000391 & .000110 & .000213 & .000281 & .006469 & .000345 & .001747 & .000355\\
\bottomrule\end{tabular*}
\end{table}
\clearpage
\paragraph{Thirty-two calls.}
Among interfaces with three finite seed scores, DualAffine gives the lowest mean on eight channels with either solver. LearnedProduct leads on erasure with both solvers. Under clipping, the StateAffine comparison is incomplete because one observation produces nonfinite scores with both solvers.
\begin{table}[!htbp]
\centering\normalsize\renewcommand{\arraystretch}{1.065}
\caption{Thirty-two calls. Conditional SWD$^2$ with 4,096 draws per observation. Each learned entry requires three finite seed scores. NF denotes a numerical failure. Bold marks the lowest unrounded mean among complete learned entries per channel and solver. The population row uses the known field.}\label{tab:drawscores32}
\setlength{\tabcolsep}{3pt}
\begin{tabular*}{\linewidth}{@{\extracolsep{\fill}}l*{9}{r}@{}}\toprule
\textbf{Euler} & Add. & Mixed & Gain-dom. & Random & Erasure & Conv. & Noisy conv. & Impulsive & Clipping\\\midrule
Linear & .000596 & .000631 & .000238 & .000432 & .009516 & .004900 & .000647 & .001569 & .004670\\
Sum2 & .000597 & .000640 & .000237 & .000459 & .010732 & .004882 & .000657 & .001537 & .004670\\
Sum3 & .000599 & .000647 & .000237 & .000466 & .010137 & .004738 & .000663 & .001575 & .004717\\
\addlinespace[2pt]
SiLUAdd & .000596 & .000633 & .000237 & .000434 & .010217 & .004794 & .000645 & .001529 & .004555\\
LearnedProduct & .000597 & .000642 & .000236 & .000428 & \textbf{.008903} & .005225 & .000625 & .001285 & .005836\\
LearnedGate & .000594 & .000624 & .000236 & .000379 & .011267 & .005403 & .000640 & .001422 & .004773\\
LearnedAffine & .000595 & .000635 & .000238 & .000368 & .011250 & .004928 & .000640 & .001469 & .004844\\
GatedAffine & .000596 & .000633 & .000238 & .000395 & .010018 & .004746 & .000641 & .001489 & .004592\\
\addlinespace[2pt]
ObsProduct & .001461 & .001861 & .000747 & .000896 & .138532 & .016049 & .003288 & .002611 & .007105\\
StateProduct & .000879 & .000946 & .008657 & .006369 & .051546 & .037296 & .004542 & .005512 & .017003\\
DualProduct & .000780 & .000803 & .000298 & .000474 & .020467 & .014440 & .001648 & .001890 & .003799\\
ObsAffine & .000595 & .000624 & .000233 & .000342 & .010595 & .004937 & .000623 & .001311 & .004503\\
StateAffine & .000594 & .000624 & .000233 & .000363 & .008939 & .004812 & .000621 & .001258 & NF\\
DualAffine & \textbf{.000592} & \textbf{.000622} & \textbf{.000230} & \textbf{.000330} & .009121 & \textbf{.004314} & \textbf{.000603} & \textbf{.001211} & \textbf{.003733}\\
PathAffine & .000614 & .000722 & .000241 & .000560 & .013180 & .005245 & .000755 & .001656 & .005033\\
\midrule
Population & .000588 & .000617 & .000229 & .000308 & .000465 & .002246 & .000522 & .000936 & .000320\\
\midrule
\textbf{Midpoint} & Add. & Mixed & Gain-dom. & Random & Erasure & Conv. & Noisy conv. & Impulsive & Clipping\\\midrule
Linear & .000324 & .000337 & .000112 & .000277 & .009752 & .004733 & .000391 & .001134 & .004632\\
Sum2 & .000326 & .000346 & .000112 & .000305 & .011030 & .004723 & .000399 & .001109 & .004638\\
Sum3 & .000329 & .000355 & .000113 & .000313 & .010399 & .004575 & .000405 & .001154 & .004689\\
\addlinespace[2pt]
SiLUAdd & .000325 & .000340 & .000112 & .000278 & .010490 & .004585 & .000390 & .001105 & .004567\\
LearnedProduct & .000326 & .000375 & .000112 & .000280 & \textbf{.009166} & .004921 & .000377 & .000877 & .006138\\
LearnedGate & .000321 & .000328 & .000110 & .000228 & .011587 & .005317 & .000386 & .000995 & .004802\\
LearnedAffine & .000323 & .000342 & .000112 & .000212 & .011584 & .004703 & .000386 & .001041 & .004869\\
GatedAffine & .000324 & .000340 & .000112 & .000243 & .010293 & .004512 & .000384 & .001063 & .004647\\
\addlinespace[2pt]
ObsProduct & .001254 & .001674 & .000724 & .000871 & .138527 & .016338 & .003144 & .002314 & .007345\\
StateProduct & .000728 & .001180 & .009281 & .007012 & .056389 & .038186 & .004529 & .005432 & .017810\\
DualProduct & .000573 & .000579 & .000184 & .000339 & .021189 & .014616 & .001480 & .001421 & .003767\\
ObsAffine & .000319 & .000334 & .000109 & .000191 & .011277 & .004763 & .000381 & .000857 & .004492\\
StateAffine & .000315 & .000329 & .000107 & .000215 & .009214 & .004642 & .000363 & .000859 & NF\\
DualAffine & \textbf{.000310} & \textbf{.000322} & \textbf{.000105} & \textbf{.000172} & .009433 & \textbf{.004083} & \textbf{.000343} & \textbf{.000777} & \textbf{.003696}\\
PathAffine & .000352 & .000432 & .000118 & .000402 & .013572 & .005175 & .000500 & .001194 & .005059\\
\midrule
Population & .000307 & .000319 & .000103 & .000151 & .000214 & .001826 & .000262 & .000616 & .000178\\
\bottomrule\end{tabular*}
\par\smallskip\raggedright StateAffine under clipping, in (Euler, midpoint) order. Seed 13 gives $(.004134, .004280)$, seed 23 gives (NF, NF), and seed 37 gives $(.004312, .004337)$. We do not substitute the mean of the two finite seeds.
\end{table}
\FloatBarrier
\clearpage
\subsubsection{How well does field error rank interfaces at 4,096 draws?}\label{app:drawcorr}
\paragraph{All eligible interfaces.} We first measure agreement across all available restoration interfaces. Appendix~\ref{app:sharedranks} restricts this comparison to the ten interfaces shared with planar generation in Figure~\ref{fig:comparison}c. For each channel, we average field MSE and conditional SWD$^2$ separately over three seeds and three panels. Field probes use 4,096 path points per panel. We rank the unrounded means across interfaces from low to high and calculate Spearman's $\rho$ within the channel. We hold the interface set fixed across solvers and budgets, using all 15 learned interfaces except on clipping, where we omit StateAffine throughout because of the nonfinite 32-call observation. E and M denote uniform Euler and explicit midpoint at equal numbers of velocity calls.

\begin{center}\small
\begin{tabular*}{.92\linewidth}{@{\extracolsep{\fill}}lrrrrrr@{}}\toprule
&\multicolumn{2}{c}{2 calls}&\multicolumn{2}{c}{4 calls}&\multicolumn{2}{c}{32 calls}\\
\cmidrule(lr){2-3}\cmidrule(lr){4-5}\cmidrule(lr){6-7}
Channel & E & M & E & M & E & M\\\midrule
Additive          & $-.211$ & $.886$ & $-.493$ & $.971$ & $.961$ & $.989$\\
Mixed             & $-.329$ & $.943$ & $-.407$ & $.950$ & $.971$ & $.968$\\
Gain-dominant     & $-.525$ & $-.371$ & $-.021$ & $.968$ & $.789$ & $.957$\\
Random gain       & $-.039$ & $.089$ & $.207$ & $.889$ & $.882$ & $.896$\\
Erasure           & $-.296$ & $.811$ & $.736$ & $.850$ & $.825$ & $.832$\\
Convolution       & $.443$ & $.886$ & $.843$ & $.879$ & $.771$ & $.821$\\
Noisy convolution & $-.486$ & $.289$ & $.321$ & $.982$ & $.982$ & $.986$\\
Impulsive         & $-.621$ & $-.493$ & $-.414$ & $.796$ & $.986$ & $.986$\\
Clipping          & $-.538$ & $.754$ & $.793$ & $.881$ & $.916$ & $.886$\\\midrule
\textbf{Median} & $\mathbf{-.329}$ & $\mathbf{.754}$ & $\mathbf{.207}$ & $\mathbf{.889}$ & $\mathbf{.916}$ & $\mathbf{.957}$\\
Positive channels & 1/9 & 7/9 & 5/9 & 9/9 & 9/9 & 9/9\\\midrule
\multicolumn{7}{@{}l}{\emph{Sensitivity of the median}}\\
Omit impulsive noise & $-.313$ & $.782$ & $.264$ & $.920$ & $.899$ & $.927$\\
Omit three pure products & $.000$ & $.491$ & $.385$ & $.902$ & $.923$ & $.937$\\
Benchmark field probes & $-.325$ & $.763$ & $.207$ & $.903$ & $.930$ & $.957$\\
Displayed table values & $-.325$ & $.763$ & $.207$ & $.903$ & $.928$ & $.939$\\\bottomrule
\end{tabular*}
\end{center}

\paragraph{Sensitivity.} At two and four calls the correlation is higher under midpoint in all nine channels. At two calls it remains negative on gain-dominant and impulsive noise. Dropping ObsProduct, StateProduct and DualProduct and reranking the remaining interfaces attenuates the two-call contrast. The four-call contrast persists on every channel. For the last two rows we use the separate field probes of Table~\ref{tab:nativefieldall} with the same three-panel endpoints. The final row uses the displayed entries of that table and Tables~\ref{tab:drawscores2}--\ref{tab:drawscores32}, assigning average ranks to ties. The single-panel results in Appendix~\ref{app:solvertransfer} also change the endpoint sample.

\paragraph{Selecting on other channels.} For each budget, rank all 30 interface--solver pairs by mean SWD$^2$ within each of eight channels. Assign tied last ranks to the two nonfinite entries for clipping at 32 calls. Select the pair with the lowest average rank and evaluate its channel-specific fit on the omitted channel. All 27 choices have a unique best mean rank. The comparison below averages over nine omitted channels. Change is the percentage difference from Linear with midpoint, computed before rounding. The last column counts strict improvements over that baseline.
\begin{center}\small
\begin{tabular*}{.88\linewidth}{@{\extracolsep{\fill}}rrrrrr@{}}\toprule
Calls & Linear, M & Sum3, M & Selected & Change & Wins\\\midrule
2 & .007060 & .007084 & .007214 & $+2.17\%$ & 4/9\\
4 & .002984 & .003025 & .002667 & $-10.62\%$ & 9/9\\
32 & .002410 & .002481 & .002138 & $-11.31\%$ & 9/9\\\bottomrule
\end{tabular*}
\end{center}
At two calls, midpoint pairs with StateAffine four times, ObsAffine three times and GatedAffine and DualAffine once each. At four and 32 calls all folds select DualAffine with midpoint, even when we also withhold the test seed across the eight selection channels. In this stricter check it beats Linear with midpoint on 26 of 27 channel--seed pairs at each budget. These exploratory folds overlap. They assess transfer of a choice across separately trained models. The candidate set contains no mixed solver, so this evidence leaves the transfer of the midpoint--Heun schedule open.

\clearpage
\subsubsection{Field and endpoint rankings on the same ten interfaces}\label{app:sharedranks}
\paragraph{Which interfaces enter Figure~\ref{fig:comparison}c?}
We use the first 12 interfaces in Table~\ref{tab:main_interfaces} except Sum4 (planar only) and StateAffine (a nonfinite clipping result at 32 calls). This leaves Linear, Sum2, Sum3, SiLUAdd, LearnedProduct, LearnedGate, LearnedAffine, GatedAffine, StateProduct and PathAffine. All ten have complete Euler scores on all 13 tasks.

\paragraph{Within-task comparison.}
Here we use the planar benchmark panel. Figure~\ref{fig:comparison}c pairs the restoration results below with the independent planar tests in Appendix~\ref{app:panelranks}. We average field MSE and SWD$^2$ separately, weighting classes, restoration panels and seeds equally within tasks. We compute Spearman's $\rho$ across ten unrounded interface means and take the median over tasks. Each planar condition uses 4,096 draws and 64 directions. Each restoration observation uses 4,096 draws and 32 directions (Appendix~\ref{app:drawcorr}). Dashes mark untested comparisons.

\begin{center}\small
\begin{tabular*}{.89\linewidth}{@{\extracolsep{\fill}}lrrrrrr@{}}\toprule
 &\multicolumn{3}{c}{Euler calls}&\multicolumn{3}{c}{Midpoint calls}\\
\cmidrule(lr){2-4}\cmidrule(l){5-7}
Task & 2 & 4 & 32 & 2 & 4 & 32\\\midrule
Two modes & $-.842$ & $-.139$ & $-.224$ & -- & -- & --\\
Two moons & $.055$ & $-.030$ & $.867$ & -- & -- & --\\
Ring & $-.479$ & $-.018$ & $-.406$ & -- & -- & --\\
Class-conditional & $.685$ & $.539$ & $.394$ & -- & -- & --\\
\textbf{Planar median} & $\mathbf{-.212}$ & $\mathbf{-.024}$ & $\mathbf{.085}$ & -- & -- & --\\\midrule
Additive & $-.030$ & $-.067$ & $.927$ & $.661$ & $.927$ & $.964$\\
Mixed & $-.248$ & $-.115$ & $.903$ & $.903$ & $.903$ & $.927$\\
Gain-dominant & $-.552$ & $-.212$ & $.297$ & $-.515$ & $.915$ & $.855$\\
Random gain & $.358$ & $.394$ & $.952$ & $-.030$ & $.988$ & $.988$\\
Erasure & $-.455$ & $.673$ & $.721$ & $.782$ & $.721$ & $.721$\\
Convolution & $.345$ & $.818$ & $.552$ & $.903$ & $.758$ & $.673$\\
Noisy convolution & $.042$ & $.273$ & $.964$ & $-.139$ & $.964$ & $.964$\\
Impulsive & $-.612$ & $-.430$ & $.976$ & $-.442$ & $.782$ & $.976$\\
Clipping & $-.152$ & $.430$ & $.770$ & $.600$ & $.709$ & $.685$\\
\textbf{Restoration median} & $\mathbf{-.152}$ & $\mathbf{.273}$ & $\mathbf{.903}$ & $\mathbf{.600}$ & $\mathbf{.903}$ & $\mathbf{.927}$\\\bottomrule
\end{tabular*}
\end{center}

\paragraph{Sensitivity at 32 Euler calls.}
Omitting seed 13, 23 or 37 throughout and recomputing the means and ranks gives planar medians of $.115, .236, .309$ and restoration medians of $.818, .879, .855$, respectively. Omitting StateProduct instead and retaining all seeds gives $.008$ and $.867$. With all 12 planar and 15 restoration interfaces (14 for clipping), the medians are $.206$ and $.916$. Differences in dimension, geometry and evaluation protocol preclude attributing the gap to conditioning alone.

\paragraph{Does joint selection improve on a fixed solver?}
For each omitted channel we rank the 15 interfaces by field MSE within each of the other eight channels, then choose the lowest mean rank. This selects DualAffine in every fold. We compare mean SWD$^2$ across nine channels for DualAffine and Linear under each solver. Change is the percentage difference between the two averages, computed before rounding. Wins count channels with lower SWD$^2$.

\begin{center}\small
\begin{tabular*}{.88\linewidth}{@{\extracolsep{\fill}}rlrrrr@{}}\toprule
Calls & Solver & Linear & DualAffine & Change & Wins\\\midrule
2 & Euler & .036532 & .037279 & $+2.05\%$ & 1/9\\
2 & Midpoint & .007060 & .007147 & $+1.23\%$ & 6/9\\\addlinespace[2pt]
4 & Euler & .012710 & .012708 & $-0.02\%$ & 4/9\\
4 & Midpoint & .002984 & .002667 & $-10.62\%$ & 9/9\\\addlinespace[2pt]
32 & Euler & .002578 & .002306 & $-10.52\%$ & 9/9\\
32 & Midpoint & .002410 & .002138 & $-11.31\%$ & 9/9\\\bottomrule
\end{tabular*}
\end{center}

At four and 32 calls, fixing midpoint and selecting by field rank reproduces every choice from the joint search in Appendix~\ref{app:drawcorr}. The choices also coincide in all 27 folds per budget when the test seed is excluded on all eight selection channels. The only loss to Linear with midpoint at each budget occurs on erasure with seed 23. The overlapping folds measure configuration transfer across separately trained models. Joint search gives no additional improvement over the fixed-midpoint rule at either budget.

\clearpage
\subsubsection{Selecting an interface for a fixed task and solver}\label{app:withinpick}
\paragraph{Decision rule.}
Fix a task, solver and call budget. Choose $i_F$ by minimizing mean squared error against the analytic marginal field, or $i_E$ by minimizing mean empirical endpoint SWD$^2$ on the same selection cells. If $e(i)$ denotes SWD$^2$ on the held-out cell, define the percentage excess as $100(e(i_F)/e(i_E)-1)$. Positive values favor endpoint selection. We compute the median of these ratios after scoring each fold separately. All exact ties correspond to identical choices.

\paragraph{What is held out?}
For each planar task we select on two seeds and test on the third using one benchmark panel and equal class weights. Appendix~\ref{app:planarpanels} tests the same choices on independent panels. For restoration we omit both a seed and a panel of 64 observations. We select on the other two seeds crossed with the other two panels, with equal weights, and test on the omitted intersection. Folds overlap. Appendix~\ref{app:sharedranks} holds out a channel and Appendix~\ref{app:drawchoice} varies the sorting block size.

\begin{center}\small
\begin{tabular*}{.99\linewidth}{@{\extracolsep{\fill}}llrrrrrrrrr@{}}\toprule
 & & & \multicolumn{4}{c}{Ten shared interfaces} & \multicolumn{4}{c}{All interfaces in the task}\\
\cmidrule(lr){4-7}\cmidrule(lr){8-11}
Task & Solver & Calls & End & Tie & Field & Excess & End & Tie & Field & Excess\\\midrule
Planar & Euler & 2 & 11 & 1 & 0 & $4.89\%$ & 11 & 0 & 1 & $4.78\%$\\
 &  & 4 & 11 & 1 & 0 & $3.51\%$ & 11 & 0 & 1 & $3.37\%$\\
 &  & 32 & 5 & 2 & 5 & $0.00\%$ & 6 & 0 & 6 & $1.21\%$\\\midrule
Restoration & Euler & 2 & 72 & 5 & 4 & $11.57\%$ & 78 & 0 & 3 & $13.95\%$\\
 &  & 4 & 69 & 2 & 10 & $9.54\%$ & 61 & 16 & 4 & $10.45\%$\\
 &  & 32 & 16 & 48 & 17 & $0.00\%$ & 4 & 60 & 17 & $0.00\%$\\\midrule
Restoration & Midpoint & 2 & 41 & 25 & 15 & $0.41\%$ & 47 & 13 & 21 & $1.97\%$\\
 &  & 4 & 13 & 51 & 17 & $0.00\%$ & 11 & 48 & 22 & $0.00\%$\\
 &  & 32 & 17 & 49 & 15 & $0.00\%$ & 1 & 74 & 6 & $0.00\%$\\\bottomrule
\end{tabular*}
\end{center}
End and Field count strict wins on held-out SWD$^2$. The full sets contain 12 planar and 15 restoration interfaces. An interface with a nonfinite endpoint on a selection cell is ineligible under both rules. All selected test scores are finite. In the shared set, the four-call Euler median excess is positive on all four planar tasks and eight of nine restoration channels. Clipping has $-2.11\%$. At 32 calls the pooled planar median is zero, with $+16.02\%$ on the ring and $-5.11\%$ on the conditional task.

\paragraph{Sampled loss on the planar benchmark panel.}
Replacing field MSE by MSE against sampled velocities $S-Z$ on 4,096 probes per condition tests selection with the usual noisy CFM labels. On the ten interfaces, endpoint wins, ties and sampled-loss wins are $(9,0,3)$, $(10,0,2)$ and $(8,1,3)$ at 2, 4 and 32 Euler calls, with median excess $8.07\%$, $8.49\%$ and $2.49\%$. These summaries agree to the shown precision for all 12 interfaces. Among ten, the two smallest sampled losses differ by a median of only $0.026\%$ of the smaller loss. Sampled and analytic losses choose different interfaces in all 12 folds. At four calls the median excess for sampled loss is $37.61\%$ on two modes, $5.36\%$ on two moons, $14.43\%$ on the ring and $-0.26\%$ on the conditional task.

\paragraph{Impulsive noise.}\label{tab:decomp}
Field MSE and Euler SWD$^2$ below are in units of $10^{-3}$, averaged over three seeds and three panels of 4,096 draws. Reversals count seed--panel pairs with lower field error, a four-call loss and a 32-call win against Sum3, both by over $1\%$ (Table~\ref{tab:drawinteraction}).
\begin{center}\small
\begin{tabular*}{\linewidth}{@{\extracolsep{\fill}}lrrrr@{}}\toprule
Interface & Field MSE & 4 calls & 32 calls & Reversals\\\midrule
Sum3 & .499 & 15.581 & 1.575 & --\\
DualAffine & .127 & 16.267 & 1.211 & 8/9\\
ObsAffine & .312 & 16.554 & 1.311 & 9/9\\\bottomrule
\end{tabular*}
\end{center}
DualAffine loses by $4.4\%$ at four calls and wins by $23.1\%$ at 32. The four-call gap alone is uncertain. Its decrease is $.001050$ (paired 95\% bootstrap interval $[.000632,.001445]$, fixed seeds).
\clearpage
\subsubsection{Which interfaces drive the restoration result?}\label{app:selectiondrivers}
\paragraph{Reselecting after an omission.}
We repeat the four-call Euler comparison in Appendix~\ref{app:withinpick} after excluding each shared candidate. Both rules use the same two seeds and two panels for selection and the held-out seed and panel for testing. W/T/L counts endpoint wins, ties and losses against field selection. Excess is the median percentage increase in SWD$^2$ from choosing by field error. Distinct restricts this median to differing choices. The last row excludes ObsProduct, StateProduct and DualProduct together.
\begin{center}\small
\begin{tabular*}{.98\linewidth}{@{\extracolsep{\fill}}lrrrrrr@{}}\toprule
 & \multicolumn{3}{c}{Ten shared interfaces} & \multicolumn{3}{c}{All 15 interfaces}\\
\cmidrule(lr){2-4}\cmidrule(lr){5-7}
Omitted interface & W/T/L & Excess & Distinct & W/T/L & Excess & Distinct\\\midrule
None & 69/2/10 & $9.54\%$ & $9.63\%$ & 61/16/4 & $10.45\%$ & $17.33\%$\\
\midrule
GatedAffine & 68/9/4 & $9.63\%$ & $14.58\%$ & 61/16/4 & $10.45\%$ & $17.33\%$\\
LearnedAffine & 67/4/10 & $9.54\%$ & $9.81\%$ & 61/16/4 & $10.45\%$ & $17.33\%$\\
LearnedGate & 69/2/10 & $9.63\%$ & $9.86\%$ & 61/16/4 & $10.45\%$ & $17.33\%$\\
LearnedProduct & 60/11/10 & $8.62\%$ & $10.07\%$ & 55/20/6 & $10.16\%$ & $20.23\%$\\
Linear & 69/2/10 & $9.63\%$ & $9.81\%$ & 61/16/4 & $10.45\%$ & $17.33\%$\\
PathAffine & 69/2/10 & $9.54\%$ & $9.63\%$ & 61/16/4 & $10.45\%$ & $17.33\%$\\
SiLUAdd & 68/8/5 & $9.54\%$ & $11.64\%$ & 61/16/4 & $10.45\%$ & $17.33\%$\\
StateProduct & 42/21/18 & $0.018\%$ & $0.342\%$ & 61/16/4 & $4.24\%$ & $5.14\%$\\
Sum2 & 69/2/10 & $9.54\%$ & $9.63\%$ & 61/16/4 & $10.45\%$ & $17.33\%$\\
Sum3 & 69/2/10 & $8.91\%$ & $9.54\%$ & 60/18/3 & $10.45\%$ & $18.77\%$\\
\midrule
Three products & -- & -- & -- & 60/16/5 & $1.25\%$ & $1.41\%$\\
\bottomrule
\end{tabular*}
\end{center}

In the shared set only removing StateProduct reduces the median below $8\%$. In the larger set, excluding StateProduct leaves 14 candidates. ObsProduct takes 45 of 81 endpoint choices. With midpoint and the shared set, removing StateProduct leaves the four-call counts at 13/51/17 and median excess at zero.

\paragraph{Changing only the budget.}
Keep both choices from the ten shared interfaces at four Euler calls. For each channel, report the median held-out error ratio (endpoint choice divided by field choice) over nine seed--panel folds. SP counts endpoint selections of StateProduct. A reversal requires lower field MSE for the field choice and SWD$^2$ ratios for the field choice relative to the endpoint choice above $1.01$ at four calls and below $.99$ at 32.
\begin{center}\small
\begin{tabular*}{.98\linewidth}{@{\extracolsep{\fill}}lrrrrrrr@{}}\toprule
& & \multicolumn{3}{c}{Median ratio} & \multicolumn{2}{c}{Endpoint W/T/L} & \\
\cmidrule(lr){3-5}\cmidrule(lr){6-7}
Channel & SP & Field MSE & SWD$^2_4$ & SWD$^2_{32}$ & 4 & 32 & Reversals\\\midrule
Additive & 9 & $32.808$ & $0.924$ & $1.462$ & 9/0/0 & 0/0/9 & 9\\
Mixed & 9 & $85.148$ & $0.819$ & $1.462$ & 9/0/0 & 0/0/9 & 9\\
Gain-dominant & 9 & $97.386$ & $0.628$ & $36.180$ & 9/0/0 & 0/0/9 & 9\\
Random gain & 9 & $8.119$ & $0.717$ & $16.852$ & 9/0/0 & 0/0/9 & 9\\
Erasure & 0 & $1.176$ & $0.932$ & $0.922$ & 8/0/1 & 7/0/2 & 0\\
Convolution & 0 & $1.225$ & $0.988$ & $0.873$ & 6/0/3 & 7/0/2 & 0\\
Noisy convolution & 9 & $9.910$ & $0.927$ & $7.418$ & 9/0/0 & 0/0/9 & 9\\
Impulsive & 9 & $13.255$ & $0.880$ & $4.355$ & 9/0/0 & 0/0/9 & 9\\
Clipping & 0 & $1.000$ & $1.022$ & $1.000$ & 1/2/6 & 4/2/3 & 0\\
\midrule
All channels & 54 & $9.910$ & $0.913$ & $1.548$ & 69/2/10 & 18/2/61 & 54\\
\bottomrule
\end{tabular*}
\end{center}

All 54 StateProduct selections reverse against the field choices (LearnedGate in 27 folds, LearnedProduct in 18 and LearnedAffine in nine). Their median ratios are $22.83$ for field MSE, $.834$ at four calls and $5.72$ at 32. The opposite reversal occurs twice, both on clipping. Each channel contributes nine overlapping folds. Reselecting at 32 calls gives 16/48/17. 
\paragraph{Which moments improve?}
On the separate 64-draw benchmark panel, compare StateProduct directly with Linear. At four Euler calls StateProduct lowers conditional variance MSE in 23/27 pairs, conditional mean MSE in 2/27 and SWD$^2$ in 18/27. Median ratios are $.834$, $1.433$ and $.964$, respectively. At 32 calls the win counts are all zero and the ratios are $2.458$, $1.982$ and $1.889$. The coarse advantage coexists with a less accurate conditional mean. The moment scores alone cannot identify the radial mechanism in the scale mixture.
\clearpage
\FloatBarrier
\section{Certified Gaussian neural witness}\label{app:witness}
\subsection{Training and conditional contrast}\label{sec:witnesslearned}
\begin{figure}[!htbp]
\centering\includegraphics[width=\linewidth]{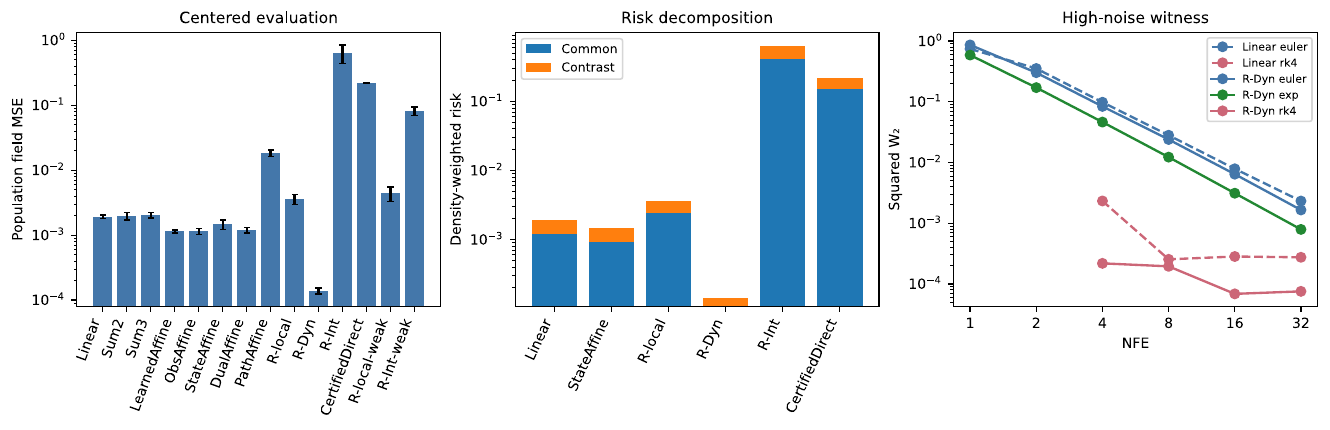}
\caption{Gaussian witness: field MSE (mean and SD over three seeds), density-weighted common and contrast errors, and high-noise squared Wasserstein error versus actual field NFE. The cap applies to CertifiedDirect only. PathAffine in the plot denotes PathAffine-Clean. Full solver and supervision results are in Appendix~\ref{sec:witnesslearned}.}\label{fig:main_witness}
\end{figure}

\paragraph{Protocol and field accuracy.} We train on the varying-observation law in Eq.~\eqref{eq:posterior}, with equiprobable known noise regimes $\tau=.1$ and $3$, but evaluate on the balanced $x=0$ slice to isolate dispersion. The witness contains twelve recipes including CertifiedDirect, the regularized clean-prediction PathAffine-Clean and three StateAffine oracles. All use three width-64 hidden layers, 10000 updates, Adam at $.001$, batch 512 and EMA $.999$. The CertifiedDirect trunk uses tanh and spectral projection, not the unrestricted SiLU interface. R-Dyn achieves field MSE $(.140\pm.015)\times10^{-3}$ compared with $(1.930\pm.125)\times10^{-3}$ for Linear (92.8\% lower) and $(1.467\pm.248)\times10^{-3}$ for StateAffine. ObsAffine, DualAffine and LearnedAffine all improve over Linear in this centered probe; the observation-mediated term vanishes at $x=0$, so the improvement cannot be explained by an active observation product there. Sum2 and Sum3 do not improve the mean. The regularized PathAffine-Clean, $v=(y-a)/\max(t,.03)$, has field MSE $.01824$ and is not the nonsingular companion interface used in generation.

\paragraph{Witness setup.} For each witness model, field estimates use 4096 draws of time, mixture label and state. Common/contrast estimates Rao--Blackwellize over the two regime labels at the sampled state and time using conditional density weights. The cap projection estimates the unrestricted constrained risk, not the neural training objective. Each regime uses 4096 deterministic normal quantiles for the matched source and target distributions; sorting generated endpoints gives the empirical scalar squared Wasserstein cost. Reference refinement compares 256 and 512 actual RK4 evaluations. The two weak recipes set the auxiliary weight to $.1$, retaining ridge $.01$ and all other witness settings. For R-Int the witness uses the regularized derivative allocation $m=v^*\mathcal Dv^*/[(v^*)^2+\lambda Q_t^2(A_t^2+10^{-4})]$ with $Q_t^2$ the conditional path variance. The variant differs from the plain absolute ridge used in the generative implementation; comparisons within each protocol keep its recipe fixed. We report both field-learning and numerical failures without assigning causation to a regularizer alone. Gradient geometry is evaluated on raw model parameters, whereas endpoint and field comparisons use the EMA.

\paragraph{The trained contrast obstruction and its limit.} CertifiedDirect imposes a uniform contrast cap $.25$ and an independent state expansion bound by construction. Across seeds the observed contrasts are $.2192$--$.2239$ and the certified state Lipschitz upper bounds are $2.171$--$2.434$. Its mean posterior-label-weighted contrast risk is $.069888$, exceeding the estimated capped optimum $.044614$. But its common risk is $.151901$ (68.5\% of the total $.221789$), demonstrating that the representational cap alone does not explain all learned error. The sampled-label field MSE is $.222369$, a different Monte Carlo estimator from the weighted sum. The learned certificate lower bounds range from $.01498$ to $.02412$ in average endpoint $W_2^2$; observed two-regime errors range from $.264$ to $.284$, giving floor/error ratios of 5.3--8.8\%. The floor is nontrivial but conservative. Both the contrast projection and endpoint relaxation are relevant to this trained comparison; they do not imply that CertifiedDirect reaches the optimum or that all remaining excess is due to the contrast cap. The spectral/activation restrictions and optimization differ from unrestricted Linear. The exact-field evidence in Appendix~\ref{sec:validation} separately shows that identical clipped contrasts can yield different common risks and endpoints, and that a global bound can become numerically vacuous with dimension.

\paragraph{Interpreting the certificate.} For a certified state bound $L>0$ and contrast $.25$ the common source gives $K=.25(e^L-1)/L$ on the unit interval. Range endpoints for $L$ imply $K$ approximately $.894$--$1.069$. Inserting each bound into the scalar Gaussian expression in Appendix~\ref{app:gauss} gives the endpoint certificate. The estimates below retain the reported ranges across three checkpoints. No pairing of extrema is assumed.

\begin{table}[!htbp]
\centering\small
\caption{CertifiedDirect on the centered witness. The three risk terms use the same posterior-label-weighted estimate. The floor is the plug-in estimate on these probes. The exact-field quadrature at cap $.25$ in Table~\ref{tab:centered_exact} uses separate integration nodes.}\label{tab:certsummary}
\begin{tabular}{@{}lrl@{}}\toprule
Quantity & Value & Interpretation\\\midrule
Contrast cap & .25 & Observed contrasts $.2192$--$.2239$\\
Certified state bound & 2.171--2.434 & Uniform operator bound\\
Average endpoint floor & .01498--.02412 & 5.3--8.8\% of measured error\\
Average endpoint cost & .264--.284 & Two regimes, 512-call RK4\\\midrule
Common-field risk & .151901 & 68.5\% of total\\
Minimum contrast risk & .044614 & 20.1\% of total\\
Remaining contrast error & .025274 & 11.4\% of total\\
Total risk & .221789 & Posterior-label weighted\\\bottomrule
\end{tabular}
\end{table}

\paragraph{Why R-Dyn succeeds here.} The Gaussian field is $\dot M_t+A_t(y-M_t)$. R-Dyn targets its state derivative $A_t$. At $x=0$, $M_t=\dot M_t=0$, so the field equals $A_ty$. The population residual vanishes. The sampled residual $U-A_tY_t$ has conditional mean zero given $(Y_t,c,t)$ but can have nonzero variance. R-Dyn improves 512-NFE RK4 squared Wasserstein errors over Linear in all six matched seed--regime comparisons, from $.00002921$ to $.00000157$ at low noise and $.00027432$ to $.00007467$ at high noise (seed means). The 256-to-512 NFE discrepancy for R-Dyn is at most $1.2\times10^{-13}$ on the quantile probes. R-local and R-Int have higher field and fine endpoint errors than Linear. A diagonal derivative alone need not encode a multimodal field.

At eight Euler evaluations in the high-noise witness, suppressing the additive term in aggregate StateAffine changes $W_2^2$ from $.02574$ to $.36580$, whereas suppressing its multiplicative term gives $.05959$. For R-Dyn the corresponding full, additive-suppressed and multiplicative-suppressed values are $.02395$, $.02371$, and $.21263$. R-local has the same qualitative shift. In the low-noise regime, StateAffine's multiplicative suppression even reduces the error at this budget; that numerical effect should not be interpreted as absence of a multiplicative role in continuous transport. The branch energies independently support the shift: StateAffine has mean additive/state energies $.3224/.02125$, versus $.000119/.2791$ for R-Dyn. The witness sampled raw-gradient pullback cosine changes from $-.528$ for StateAffine to $-.762$ for R-Dyn, while Sum2 and Sum3 are positively aligned ($.886$ and $.846$). These results corroborate the allocation and learning-geometry distinction. Full witness estimates and seed variability are in Table~\ref{tab:witnessall}.

\begin{table}[!htbp]
\centering\scriptsize
\caption{Centered Gaussian witness: all values $\times10^3$, mean $\pm$ sample SD across three seeds. Field MSE uses sampled labels; common and contrast risks use posterior label weighting on the same mixture probes, so their sum estimates the mixture risk, not exactly the sampled-label MSE. Endpoints use 512-NFE RK4; the high-noise R-Int-weak cell is conditional on the two valid seeds (seed 37 invalid).}\label{tab:witnessall}
\begin{adjustbox}{max width=\linewidth}
\begin{tabular}{@{}lrrrrr@{}}\toprule
Recipe & Field & Common & Contrast & $W_2^2$, low & $W_2^2$, high\\\midrule
Linear & $1.93\,\pm\,0.125$ & $1.22\,\pm\,0.178$ & $0.675\,\pm\,0.114$ & $0.0292\,\pm\,0.00791$ & $0.274\,\pm\,0.236$\\
Sum2 & $1.96\,\pm\,0.26$ & $1.24\,\pm\,0.0366$ & $0.697\,\pm\,0.206$ & $0.0332\,\pm\,0.00484$ & $0.507\,\pm\,0.4$\\
Sum3 & $2.04\,\pm\,0.195$ & $1.35\,\pm\,0.163$ & $0.678\,\pm\,0.187$ & $0.0502\,\pm\,0.0241$ & $0.404\,\pm\,0.219$\\
LearnedAffine & $1.15\,\pm\,0.0624$ & $0.695\,\pm\,0.0647$ & $0.429\,\pm\,0.0279$ & $0.0203\,\pm\,0.00608$ & $0.161\,\pm\,0.0769$\\
ObsAffine & $1.14\,\pm\,0.119$ & $0.722\,\pm\,0.0508$ & $0.407\,\pm\,0.0726$ & $0.0148\,\pm\,0.0109$ & $0.149\,\pm\,0.0317$\\
StateAffine & $1.47\,\pm\,0.248$ & $0.925\,\pm\,0.174$ & $0.541\,\pm\,0.102$ & $0.0181\,\pm\,0.00674$ & $0.505\,\pm\,0.363$\\
DualAffine & $1.2\,\pm\,0.11$ & $0.77\,\pm\,0.0948$ & $0.421\,\pm\,0.0358$ & $0.0152\,\pm\,0.0102$ & $0.122\,\pm\,0.0588$\\
PathAffine-Clean & $18.2\,\pm\,2.11$ & $9.9\,\pm\,0.332$ & $8.52\,\pm\,1.85$ & $0.332\,\pm\,0.0639$ & $2.02\,\pm\,0.883$\\
R-local & $3.6\,\pm\,0.646$ & $2.46\,\pm\,0.355$ & $1.13\,\pm\,0.273$ & $0.127\,\pm\,0.0339$ & $1.28\,\pm\,0.18$\\
R-Dyn & $0.14\,\pm\,0.0148$ & $0.108\,\pm\,0.0133$ & $0.0335\,\pm\,0.00849$ & $0.00157\,\pm\,0.000353$ & $0.0747\,\pm\,0.0321$\\
R-Int & $642\,\pm\,205$ & $410\,\pm\,149$ & $235\,\pm\,34.9$ & $6.23\,\pm\,4.94$ & $2.31e+03\,\pm\,2.38e+03$\\
CertifiedDirect & $222\,\pm\,2.82$ & $152\,\pm\,3.1$ & $69.9\,\pm\,0.283$ & $546\,\pm\,19.7$ & $0.97\,\pm\,0.528$\\
R-local-weak & $4.39\,\pm\,1.1$ & $2.87\,\pm\,0.656$ & $1.56\,\pm\,0.429$ & $0.0696\,\pm\,0.0261$ & $2.94\,\pm\,1.08$\\
R-Int-weak & $81.9\,\pm\,12.2$ & $62\,\pm\,2.84$ & $25\,\pm\,10.7$ & $2.07\,\pm\,1.1$ & $88.7\,\pm\,102$ (2/3)\\
\bottomrule\end{tabular}\end{adjustbox}
\end{table}
\subsection{Auxiliary-weight ablations}\label{sec:ablationresults}
\begin{figure}[!htbp]
\centering\includegraphics[width=.96\linewidth]{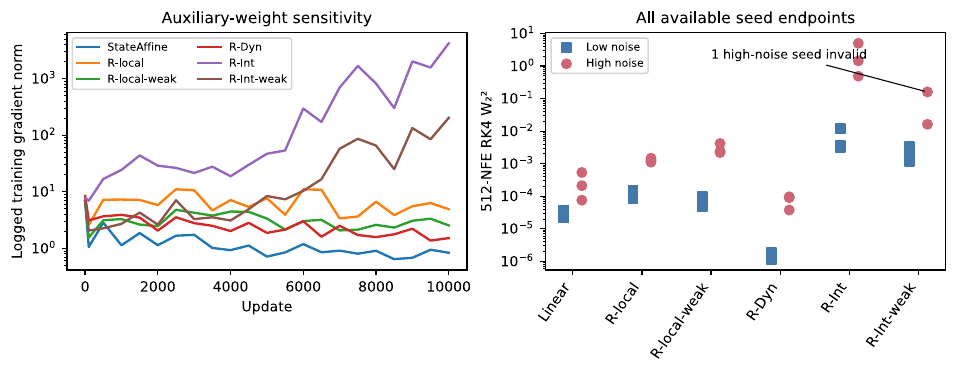}
\caption{Witness auxiliary-weight ablation ($1\to .1$). Left: mean logged total-objective gradient norm across three training seeds. Right: all available 512-NFE RK4 endpoint errors (seeds shown individually); R-Int-weak seed 37 at high noise has an invalid reference, so no $W_2^2$ value is plotted for that cell. Its failure is included in the denominator.}\label{fig:weakabl}
\end{figure}

\paragraph{Weak oracle supervision.} At auxiliary weight 1, the R-Int witness field error is $.6420$ (333 times Linear's); mean logged gradient norm over updates 8000--10000 is $1777.7$ versus $.80$ for StateAffine. Reducing the auxiliary weight to $.1$ reduces R-Int field MSE to $.08187$ and gradient norm to $102.2$, but field MSE remains 42 times Linear's. Low-noise 512-NFE RK4 error improves from $.00623$ to $.00207$; for high noise only two of three weak R-Int seeds have a valid reference ($.01626$ and $.16112$), and seed 37 has no valid Wasserstein score. All 42 scheduled high-noise endpoint/intervention records for that seed are marked failed by the evaluator (which also requires a finite reference). The other weak ablation, R-local, reduces the late mean gradient norm from $5.47$ to $2.78$ yet increases field error from $.00360$ to $.00439$; fine endpoints remain worse than Linear. The change in gradient norm is partly intrinsic to changing the loss weight, not by itself evidence of improved aggregate optimization. This controlled result supports sensitivity to branch supervision and its scaling, but does not establish that near-turning-point target magnitudes alone caused the failure. Direct target-distribution and ridge diagnostics, and extension of the weight ablation to multimodal generation, remain open. No failed seed is silently discarded from the comparison.
\FloatBarrier
\section{Natural-image restoration}\label{app:images}
\subsection{Training and evaluation}\label{app:imagefull}
We train a width-12 RGB U-Net on a bank of 32,768 DIV2K patches of size $32\times32$ \citep{agustsson2017}. We use Adam at $.0003$, batch size 8, 30,000 updates, EMA $.999$, times uniform on $[.03,1]$ and source $Q=X+.487Z$. The 13 recipes, three tasks and three seeds $(13,23,37)$ give 117 fits. The trunk has 56,940 parameters and each of the three output convolutions has 327. The implementation stores 57,921 parameters, of which 57,267--57,921 enter the velocity according to the active heads. The second and third convolutions start at zero, except that LearnedAffine starts with unit bias on the third head so that its product can receive a gradient. Each fit covers the test levels of one task. Training standard deviations range over $[0,50/255]$ for Gaussian noise and $[.05,.3]$ for relative speckle. Inpainting masks pixels with probability in $[.1,.5]$. The respective test levels are $(15,25,50)/255$, $(.1,.2,.3)$ and $(.1,.3,.5)$.

For each level we use 68 CBSD68 and 24 Kodak24 images \citep{kodak}. All methods share one corruption and source draw per image, task and level. A cell averages images at fixed recipe, training seed, task, dataset, level, solver and budget. At a given solver and budget we weight the 54 cells per recipe equally. Individual record counts weight images equally and repeat images across settings. We report PSNR and valid-window Gaussian SSIM after clipping finite predictions to $[0,1]$. We exclude a cell from quality comparisons if any image has a nonfinite output or undefined metric.

The uniform Euler grid uses 1, 2, 4, 8, 16 and 32 network calls. Midpoint uses the even budgets with two calls per step. For StateAffine, DualAffine, R-local, R-Dyn, R-Int and PathAffine, the exponential and safeguarded updates use the Euler budgets. The exponential step clips the gain to $[-20,20]$. We test $\rho=2$ and $.5,1,3$ for the safeguard.

\subsection{Where does the two-call difference arise?}\label{app:imgidentity}
We evaluate the five interfaces in Table~\ref{tab:rawpair} on all tasks and seeds. This gives 45 fitted fields and $45\times 3\times(68+24)=12{,}420$ paired image records. For the same source draw we form one-step Euler $E_1$, two-step Euler $E_2$ and one-step explicit midpoint $M_2$. The latter two share both field evaluations. With $\Delta=E_2-E_1$, let $A=3\|\Delta\|^2$ and $B=2\langle E_1-S,\Delta\rangle$, where the inner product averages over the unpadded RGB entries. Before clipping, the largest absolute pixel residual of $2E_2-E_1-M_2$ is $3.58\times10^{-7}$. The largest absolute discrepancy between the raw MSE difference and $A+B$ is $1.87\times10^{-9}$ or less.

\begin{table}[!htbp]
\centering\small
\caption{Two-call midpoint minus Euler on images. The first four columns show $10^3$ times the two terms of Eq.~\eqref{eq:pairdiff} and the raw and clipped MSE changes. PSNR (dB) and SSIM use clipped images. Means weight 54 cells equally per recipe. The last columns count positive PSNR changes in cell means and individual records.}
\label{tab:rawpair}
\begin{tabular}{@{}lrrrrrrrr@{}}\toprule
& \multicolumn{4}{c}{Squared error, scaled by $10^3$} & \multicolumn{2}{c}{Score change} & \multicolumn{2}{c}{PSNR wins}\\
Interface & $A$ & $B$ & Raw & Clipped & PSNR & SSIM & Cells & Records\\\midrule
Linear & 1.563 & $-1.169$ & .394 & .368 & $-.661$ & $-.0505$ & 2/54 & 130/2,484\\
Sum3 & 1.604 & $-1.155$ & .448 & .421 & $-.901$ & $-.0519$ & 0/54 & 75/2,484\\
StateAffine & 2.842 & $-2.158$ & .684 & .640 & $-1.258$ & $-.0561$ & 0/54 & 47/2,484\\
LearnedAffine & 1.555 & $-1.144$ & .411 & .370 & $-.842$ & $-.0518$ & 1/54 & 67/2,484\\
DualAffine & 2.043 & $-1.537$ & .505 & .479 & $-1.256$ & $-.0563$ & 0/54 & 22/2,484\\\midrule
All five & 1.921 & $-1.433$ & .488 & .456 & $-.983$ & $-.0533$ & 3/270 & 341/12,420\\\bottomrule
\end{tabular}
\end{table}

The displacement $\Delta$ points toward the target on average in every cell ($B<0$). Doubling it from $E_1+\Delta$ to $E_1+2\Delta$ increases raw MSE in 267 cells. Clipping preserves the direction of the MSE comparison in every cell, and mean PSNR favors the smaller MSE in all 270. The three midpoint gains all occur at $50\%$ missing pixels with seed 13, for Linear on both datasets and LearnedAffine on Kodak24. SSIM also improves in three cells, all different (DualAffine, speckle, seed 23). Across all 13 recipes midpoint wins 12/702 cell means and 877/32,292 individual PSNR comparisons. The five-interface decomposition concerns the observed images and draws. The negative cross term shows why the exact initial regression assumption matters when interpreting a learned field.

\paragraph{Transferring a two-call rule across datasets and seeds.}\label{app:imagecal}
Mean raw MSE is $.002894$, $.002101$ and $.002590$ for $E_1,E_2,M_2$, respectively. Two Euler steps improve on one step in 268/270 cells. Unlike the conditional-mean experiment in Appendix~\ref{app:dilation}, both velocities are learned. We estimate how much a calibrated combination can improve on Euler without increasing the number of network evaluations. For $Y_\lambda=E_1+\lambda\Delta$, the raw squared error averaged within each cell is quadratic, $L(\lambda)=L(0)+\lambda B+\lambda^2 A/3 $.
Here $A$ and $B$ are the cell averages defined above. The quadratic reproduces the measured $L(1)$ and $L(2)$ to within $2\,10^{-9}$. These formulas apply before clipping and averaging per-image PSNR.

For each held-out dataset and training seed we fit $\lambda=\max(0,-3\sum B/(2\sum A))$ on the other dataset and the other two seeds. Each fold uses 90 calibration cells and 45 test cells. Fitting one coefficient per task pools interfaces and levels. All 18 task--fold combinations select Euler if the candidates are $\{0,1,2\}$. The continuous fit ranges from $.928$ to $1.239$ and reduces mean MSE from $.002101$ to $.002095$ ($.29\%$, 155/270 cells). It lowers the means for speckle and inpainting, raises the mean for Gaussian noise, and raises both dataset means for seed 23. Sharing a single coefficient across tasks saves $.26\%$. Fitting per task and level saves $.25\%$. Further conditioning on the interface raises mean error by $.27\%$. In this regime the two-step Euler output already captures most of the improvement over a single step attainable by these calibrated rules.

\subsection{Does closer integration improve restoration?}\label{app:imgrefine}
Let $F=M_{64}$ be the 64-call midpoint output of the same learned field on the same input. For each raw candidate $Y$ write $D_Y=\|Y-F\|^2,\quad H_Y=2\langle Y-F,F-S\rangle,\quad \|Y-S\|^2-\|F-S\|^2=D_Y+H_Y$.
The discrepancy $D_Y$ measures agreement with a numerical reference. A negative $H_Y$ indicates that the displacement opposes the reference residual. We count compensation only when $D_Y+H_Y<0$, so the candidate actually has lower raw MSE against the clean image. We check refinement per image by requiring
$\|M_{32}-M_{64}\|^2/\max\{\|M_{64}-S\|^2,10^{-12}\}\le10^{-3}$.
This retains 8,035 of 12,420 records, including 2,625 Gaussian, 2,298 speckle and 3,112 inpainting records out of 4,140 each. The filter uses the target and changes the task mix. We therefore give unfiltered cell means alongside filtered record counts.

\begin{table}[!htbp]
\centering\small
\caption{Discrepancy from 64-call midpoint and reconstruction loss. The middle columns average over all 270 cells. The last two count individual records among the 8,035 passing the refinement check. $M_{32}$ enters the check itself.}
\label{tab:refcomp}
\begin{tabular}{@{}lrrrrr@{}}\toprule
&\multicolumn{3}{c}{Cell means, scaled by $10^3$}&\multicolumn{2}{c}{Records passing refinement}\\
Candidate & $D_Y$ & $H_Y$ & $D_Y+H_Y$ & $H_Y<0$ & $D_Y+H_Y<0$\\\midrule
$E_1$ & 2.143 & $-2.023$ & $.119$ & 7,852 & 4,293\\
$E_2$ & .839 & $-1.512$ & $-.673$ & 7,916 & 6,501\\
$M_2$ & .816 & $-1.001$ & $-.184$ & 7,253 & 4,786\\
$E_4$ & .390 & $-1.089$ & $-.700$ & 8,016 & 7,783\\
$M_4$ & .253 & $-.652$ & $-.399$ & 8,022 & 7,469\\
$E_{32}$ & .017 & $-.211$ & $-.194$ & 8,035 & 8,031\\
$M_{32}$ & .002 & $-.016$ & $-.014$ & 5,834 & 5,737\\\bottomrule
\end{tabular}
\end{table}

\paragraph{Same fields, opposite rankings.}
At four calls midpoint has lower $D_Y$ than Euler in 249 of 270 cells. In 239 of those cells it also has higher raw target MSE, including all 180 Gaussian and speckle cells. The mean reduction in $D_Y$ of $.137\times10^{-3}$ is outweighed by a $.438\times10^{-3}$ increase in $H_Y$. Among the 59 cells in which every image passes refinement, 47 exhibit both changes. At two calls all 150 cells with smaller midpoint discrepancy have higher midpoint target MSE. Inpainting accounts for most of the two-call difference in compensation counts, with 1,580 records for Euler and 178 for midpoint among the 3,112 passing records. For Gaussian noise the corresponding counts are 2,625 and 2,506, and for speckle 2,296 and 2,102.

\paragraph{A change of numerical reference.}
The ranking by solver discrepancy can be checked without filtering on the clean target. Write $d_E=\sqrt{D_{E_4}}$, $d_M=\sqrt{D_{M_4}}$ and $r=\|M_{32}-M_{64}\|$, using the root of the cell mean squared norm. Replacing $M_{64}$ by $M_{32}$ changes either distance by at most $r$. Thus $d_E-d_M>2r$ suffices for midpoint to remain closer with either reference. This inequality holds in 179/270 cells. In 172 of these, midpoint also has higher MSE against the clean image. This gives a lower bound on the number of opposite rankings under both references.

These comparisons hold the weights and initial draw fixed. The 64-call grid includes a query at $1/64$, below the training time floor $.03$. Agreement across two grids cannot establish convergence to an exact flow, and $F$ itself need not minimize reconstruction loss. Repeated corruptions would be needed to quantify sensitivity to a different noise draw.

\subsection{Interface comparisons and numerical failures}\label{sec:imagelearned}
\begin{figure}[!htbp]\centering\includegraphics[width=\linewidth]{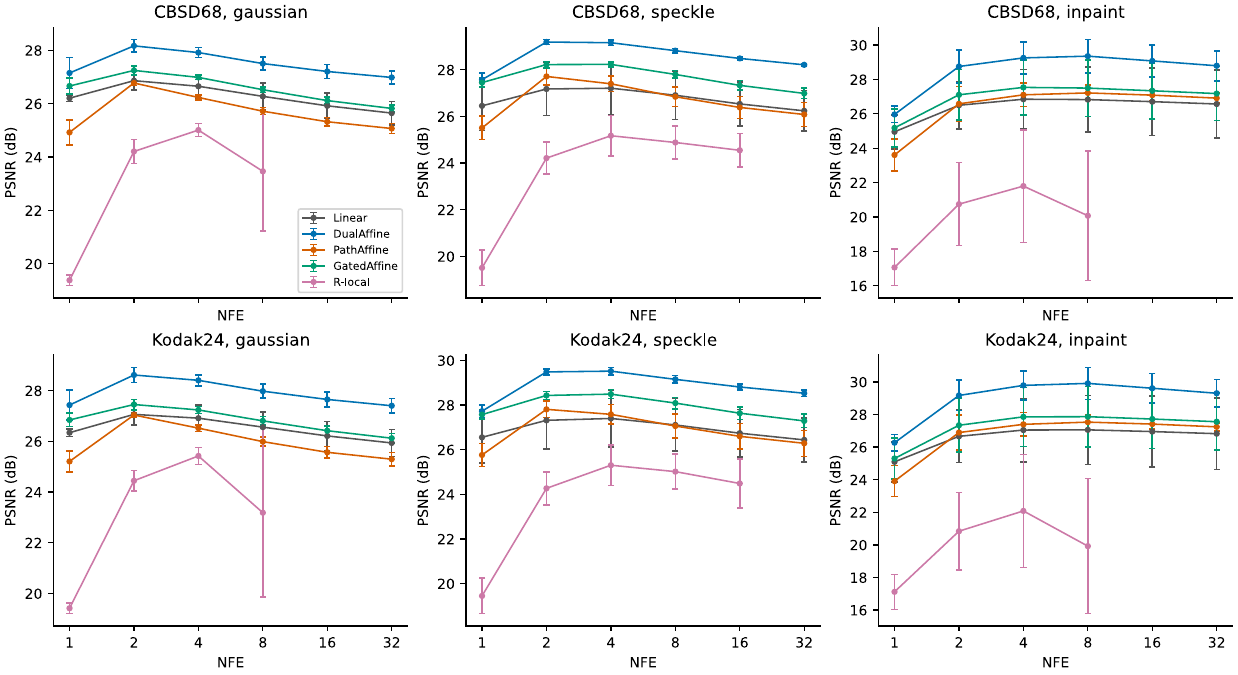}
\caption{Uniform Euler PSNR at the middle severity of each task. Panels separate the two datasets. Error bars show sample SD across training seeds. Each plotted point requires three complete seeds.}\label{fig:imgcurves}\end{figure}

\begin{figure}[!htbp]
\centering\includegraphics[width=0.96\linewidth]{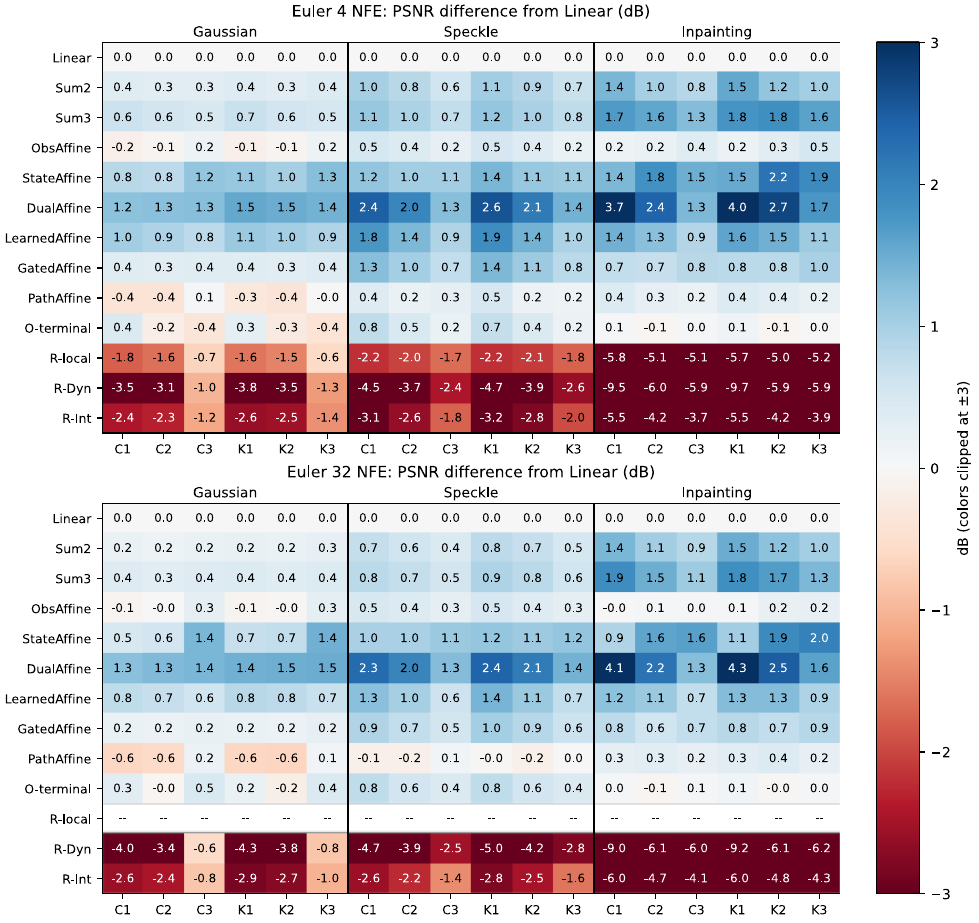}
\caption{PSNR differences from Linear at 4 and 32 Euler calls, averaged across three seeds. Blocks show Gaussian noise, speckle and inpainting from left to right. C and K denote CBSD68 and Kodak24. Digits index increasing severity. Blank cells lack three complete seeds. Colors saturate at $\pm3$ dB. Tables~\ref{tab:imgpsnr4gaussian}--\ref{tab:imgssim4inpaint} give absolute four-call scores.}\label{fig:imagepsnr}
\end{figure}

\paragraph{Reconstruction at four Euler calls.}
LearnedAffine improves PSNR over Linear in 54/54 cells (median gain $1.04$ dB) and SSIM in 52/54. DualAffine improves in 49/54 (median $1.53$ dB) and 48/54, respectively. In CBSD68 inpainting with missing fraction $.3$, Linear and DualAffine yield $26.85\pm1.73$ and $29.25\pm.93$ dB. StateAffine has higher SSIM than DualAffine ($.851$ versus $.836$). Sum3 improves PSNR over Linear in 52/54 (median $.91$ dB). GatedAffine wins 48/54 against Linear but 5/54 against LearnedAffine. PathAffine improves in 29/54 on PSNR and 7/54 on SSIM against Linear and loses to StateAffine on PSNR in 52/54. Appendix~\ref{app:robust} reports effect sizes and seed sensitivity for the three-head comparison. Figures~\ref{fig:imgcurves} and~\ref{fig:imagepsnr} show dependence on budget and severity.

\paragraph{Differences by training task and seed.}
Averaging over both datasets and three levels per training task leaves nine Euler comparisons at four calls. DualAffine exceeds Sum3 in eight. The paired PSNR differences in dB for seeds 13, 23 and 37 are $(.716,.792,.900)$ for Gaussian noise, $(1.459,.555,1.044)$ for speckle and $(1.634,2.424,-.979)$ for inpainting. The variation across seeds is largest for inpainting. Table~\ref{tab:imrobust} reports sensitivity to deleting a seed.

\paragraph{Supervised allocations.}\label{app:terminalimpl}
The image and speech implementations of O-terminal use the ObsAffine interface. For each coordinate let $\Pi_3$ project onto the real interval $[-3,3]$ for images or onto the closed complex disk of radius 3 for speech. With $U=X+.487Z-S$ the sampled velocity label, the two branch targets are $q=\frac{\overline X S+.01}{|X|^2+.01},\quad m=1-\Pi_3(q),\quad a=U-Xm $.
The projection acts on the estimated clean-signal mask $q$ before taking its complement. Without clipping, $m=-\overline X(S-X)/(|X|^2+.01)$, as for linear progress $k(t)=1-t$ in Appendix~\ref{sec:oracles}. The residual preserves $a+Xm=U$ even when clipping is active. Training adds the sum of the two squared branch errors to the aggregate velocity loss with unit weight. At inference the network predicts both branches from the available inputs.

The three supervised StateAffine recipes instead set $a=U-Ym$ and use the same auxiliary weight. R-local takes $m=\overline Y U/(|Y|^2+.01)$. With $v$ the frozen Linear EMA teacher for the task and seed, R-Int takes $m=\overline v(\partial_t v+J_v v)/(|v|^2+.01)$. R-Dyn estimates the diagonal with a real Rademacher vector $z$. For images it uses $z\odot J_v z$. For speech it uses $z\odot(J_v z-iJ_v(iz))/2$, where $J_v$ is the real derivative. This extracts the complex-linear part before estimating its diagonal.

At four Euler calls each supervised StateAffine recipe loses all 54 image PSNR comparisons to StateAffine trained on aggregate loss alone. The derivative comparisons also depend on teacher error. O-terminal wins 27/54 against ObsAffine. Table~\ref{tab:learnedpair} compares DualAffine with LearnedAffine under aggregate supervision.

\begin{figure}[!htbp]\centering\includegraphics[width=\linewidth]{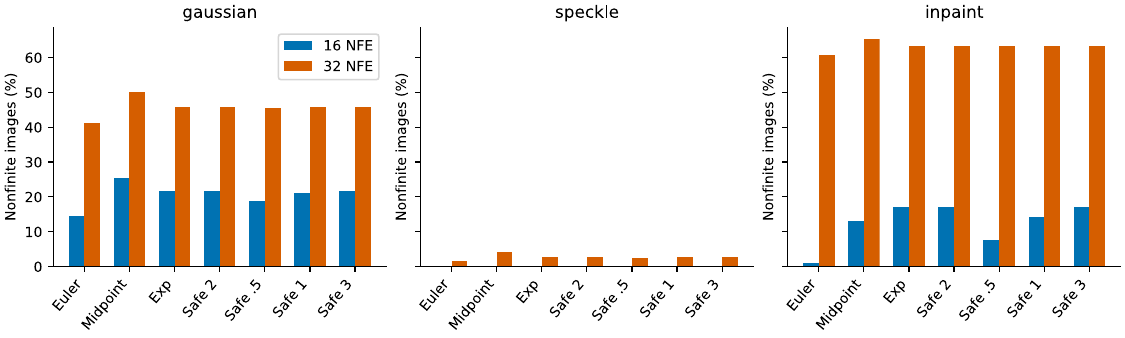}
\caption{R-local nonfinite output rates at 16 and 32 calls. Each bar covers 828 image, seed and severity records. All lower budgets and all other recipes have finite full-image outputs.}\label{fig:imfail}\end{figure}

\paragraph{Instability of R-local.}
Of 17,442 cells over all budgets and solvers, 368 contain nonfinite outputs. All 8,402 nonfinite records among 802,332 come from five R-local fits at 16 or 32 calls (Gaussian and inpainting seeds 13 and 23, speckle seed 13). At 32 calls Euler, exponential and midpoint fail in 857, 927 and 990 of 2,484 R-local records each. Tightening the exponential safeguard to $\rho=.5$ reduces the 16-call count from 322 to 218, but the 32-call count only from 927 to 921 (Figure~\ref{fig:imfail}). Limiting a frozen multiplier leaves other sources of amplification in the learned update.

\paragraph{Other solver comparisons.}
At four calls the capped exponential update loses all 54 PSNR comparisons against Euler on both StateAffine and DualAffine (median changes $-5.12$ and $-4.87$ dB). At 32 calls these gaps narrow to $-1.06$ and $-.43$ dB. Midpoint improves PSNR over Euler in 3/672 fully valid 32-call comparisons across recipes. PathAffine's exponential step loses all 54 comparisons to its Euler step at two calls but wins 40/54 at four, 50/54 at eight and 53/54 at 32 (median gains $.069,.100,.037$ dB). Its SSIM rises in all 54 cells at eight and 32 calls. The default safeguard leaves PathAffine scores unchanged, consistent with its bounded multiplier. We measure no exponential discrepancy against a refined reference.


\subsection{Patch probes and full-image scores}
We use eight held-out patches per split, four gradient samples, eight geometry samples and eight sampled neural tangent kernel (NTK) rows. Four randomized Jacobian probes, four power iterations and five rollout locations give local estimates of Jacobian and Euler-map norms. Gradient and NTK measurements use final raw weights. Velocity, trajectory and solver probes use the EMA weights. These finite probes cannot bound worst-case amplification.

\paragraph{Sampled regression and reconstruction.}
The patch target is a sampled velocity label. Its squared error includes target variability even at the population field. Relative to Linear, DualAffine has median sampled regression error ratio $1.012$ and wins 8/18 task--dataset--seed comparisons. StateAffine has ratio $1.232$ and wins 1/18, and LearnedAffine has ratio $.979$ and wins 14/18. R-Dyn, R-local and R-Int have ratios $3.45$, $2.12$ and $1.92$. Across the 39 recipe--seed pairs in each of six task--dataset groups, the empirical Spearman correlation of sampled loss and eight-Euler patch MSE is positive (median $.845$). The poorly performing supervised models contribute to this association. The patch comparison uses different inputs and a different objective from full-image PSNR.

\begin{figure}[!htbp]
\centering\includegraphics[width=\linewidth]{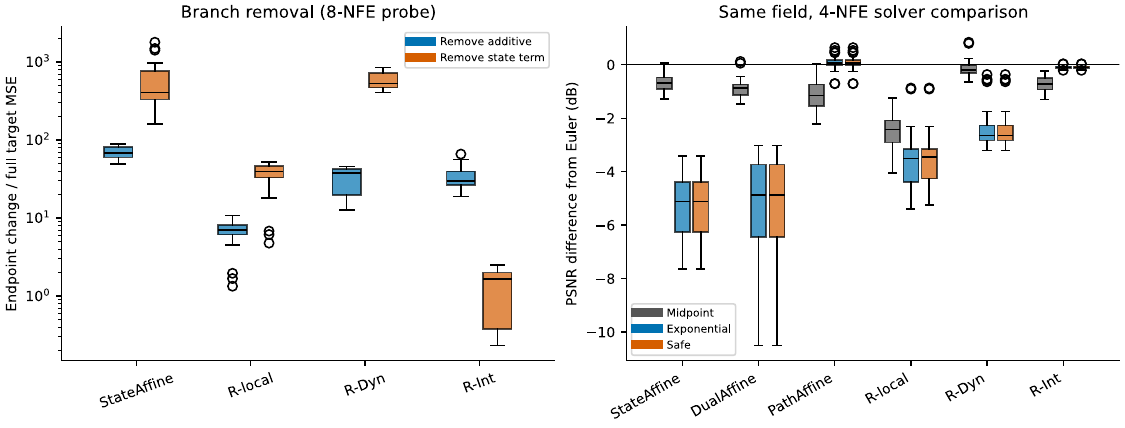}
\caption{On the left, squared change after removing a branch from an eight-Euler patch rollout, normalized by the full predictor's MSE (18 cells per recipe). On the right, full-image PSNR changes from Euler at four calls (54 cells per applicable comparison). All four-call comparisons are finite.}\label{fig:imgmech}
\end{figure}

\paragraph{Fixed-weight branch changes.}
We multiply one branch by $0,.25,.5,.75,1,1.25,1.5$ for an eight-Euler rollout. Suppression measures dependence of the fitted predictor on the branch without retraining. R-Dyn and StateAffine exhibit cancellation between additive and state terms (median cosine $-.962$ and $-.900$). Suppressing the additive term moves the R-Int endpoint more than suppressing the state term. For R-local the state term has the larger effect (Figure~\ref{fig:imgmech}).

\paragraph{Trajectory and solver probes.}
The trajectory statistic integrates $\|\partial_t v+J_vv\|^2$. Its medians are $78.7$ for R-Dyn and $125.3$ for R-Int, compared with $1.77$ for Linear. R-local's estimated median Jacobian norm and Euler amplification are $5.86$ and $1.41$, versus $1.58$ and $.80$ for Linear. Table~\ref{tab:imdiag} reports the remaining diagnostics. We use two solver samples and match Euler, Heun and RK4 by field calls. The patch reference uses RK4 to $t=.03$ followed by a common terminal Euler step (65 or 129 total calls). The maximum squared discrepancy between reference resolutions is $4.59\times10^{-9}$ for Linear and $1.18\times10^{-5}$ for R-local. For R-local the eight-Euler discrepancy reaches $2.75$ despite a median of $.000211$. All 2,808 diagnostic solver records are finite, so the patch probes miss the full-image failures.

\begin{table}[!htbp]\centering\scriptsize
\caption{Image diagnostic medians over 18 task--dataset--seed cells per recipe. Sampled regression MSE ($\times 10^3$), randomized spectral Jacobian and Euler-map estimates, final raw-weight gradient norm and maximum sampled NTK eigenvalue, trajectory-integrated squared material acceleration, and terminal relative-perturbation amplification at $\epsilon=.001$. These are descriptive finite probes, not global stability bounds.}\label{tab:imdiag}
\begin{adjustbox}{max width=\linewidth}\begin{tabular}{lrrrrrrr}\toprule Recipe & Reg. & $\|J\|$ & Euler amp. & Grad. & NTK max & Accel. & Pert.\\\midrule
Linear & 12.5 & 1.58 & 0.804 & 0.114 & 859 & 1.77 & 0.0492\\
Sum2 & 11.9 & 1.57 & 0.789 & 0.139 & 943 & 1.86 & 0.0497\\
Sum3 & 11.9 & 1.57 & 0.763 & 0.142 & 809 & 1.54 & 0.0557\\
ObsAffine & 12.5 & 1.58 & 0.74 & 0.132 & 986 & 1.62 & 0.0536\\
StateAffine & 15.5 & 1.58 & 0.649 & 0.0866 & 387 & 1.32 & 0.0616\\
DualAffine & 12.9 & 1.58 & 0.634 & 0.0635 & 365 & 1.81 & 0.0506\\
LearnedAffine & 11.9 & 1.58 & 0.802 & 0.209 & 1.45e+03 & 1.74 & 0.0538\\
GatedAffine & 12 & 1.57 & 0.786 & 0.126 & 972 & 1.71 & 0.0522\\
PathAffine & 15.1 & 1.58 & 0.737 & 0.159 & 1.11e+03 & 1.42 & 0.0547\\
O-terminal & 13.7 & 1.57 & 0.789 & 0.127 & 1.19e+03 & 1.75 & 0.0484\\
R-local & 23.7 & 5.86 & 1.41 & 0.366 & 3.48e+03 & 1.04 & 0.124\\
R-Dyn & 33.9 & 1.56 & 0.731 & 0.371 & 489 & 78.7 & 0.0717\\
R-Int & 22.7 & 1.67 & 0.836 & 0.18 & 704 & 125 & 0.0905\\
\bottomrule\end{tabular}\end{adjustbox}
\end{table}
\begin{table}[!htbp]
\centering\scriptsize
\caption{PSNR for gaussian, uniform Euler at 4 NFE, mean $\pm$ sample SD across three seeds. Each seed is averaged over images in its dataset. Incomplete seeds are excluded and valid seed count is shown in parentheses if fewer than three.}\label{tab:imgpsnr4gaussian}
\begin{adjustbox}{max width=\linewidth}
\begin{tabular}{lrrrrrr}\toprule
&\multicolumn{3}{c}{CBSD68}&\multicolumn{3}{c}{Kodak24}\\
Recipe & 0.0588 & 0.098 & 0.196 & 0.0588 & 0.098 & 0.196\\\midrule
Linear & $27.24\pm0.46$ & $26.65\pm0.44$ & $23.52\pm0.47$ & $27.49\pm0.52$ & $26.91\pm0.53$ & $23.69\pm0.63$\\
Sum2 & $27.61\pm0.20$ & $26.97\pm0.17$ & $23.85\pm0.34$ & $27.87\pm0.24$ & $27.26\pm0.21$ & $24.10\pm0.42$\\
Sum3 & $27.89\pm0.21$ & $27.21\pm0.06$ & $23.99\pm0.68$ & $28.15\pm0.17$ & $27.48\pm0.13$ & $24.20\pm0.82$\\
ObsAffine & $27.09\pm0.63$ & $26.56\pm0.60$ & $23.68\pm0.62$ & $27.34\pm0.68$ & $26.82\pm0.66$ & $23.85\pm0.75$\\
StateAffine & $28.08\pm0.07$ & $27.44\pm0.13$ & $24.72\pm0.11$ & $28.63\pm0.13$ & $27.91\pm0.19$ & $24.98\pm0.21$\\
DualAffine & $28.48\pm0.14$ & $27.92\pm0.19$ & $24.80\pm0.43$ & $29.02\pm0.14$ & $28.41\pm0.22$ & $25.11\pm0.55$\\
LearnedAffine & $28.28\pm0.49$ & $27.58\pm0.29$ & $24.31\pm0.35$ & $28.60\pm0.50$ & $27.92\pm0.30$ & $24.59\pm0.43$\\
GatedAffine & $27.60\pm0.10$ & $26.99\pm0.08$ & $23.88\pm0.25$ & $27.84\pm0.13$ & $27.24\pm0.14$ & $24.08\pm0.35$\\
PathAffine & $26.83\pm0.09$ & $26.23\pm0.10$ & $23.58\pm0.19$ & $27.17\pm0.11$ & $26.52\pm0.12$ & $23.68\pm0.25$\\
O-terminal & $27.68\pm1.00$ & $26.47\pm0.65$ & $23.16\pm0.71$ & $27.78\pm1.04$ & $26.64\pm0.77$ & $23.29\pm0.87$\\
R-local & $25.45\pm0.21$ & $25.01\pm0.24$ & $22.86\pm0.29$ & $25.88\pm0.31$ & $25.42\pm0.33$ & $23.10\pm0.40$\\
R-Dyn & $23.76\pm0.88$ & $23.51\pm0.81$ & $22.51\pm0.55$ & $23.65\pm0.88$ & $23.41\pm0.80$ & $22.43\pm0.55$\\
R-Int & $24.81\pm0.17$ & $24.32\pm0.16$ & $22.36\pm0.27$ & $24.88\pm0.23$ & $24.37\pm0.24$ & $22.32\pm0.36$\\
\bottomrule\end{tabular}\end{adjustbox}
\end{table}
\begin{table}[!htbp]
\centering\scriptsize
\caption{SSIM for gaussian, uniform Euler at 4 NFE, mean $\pm$ sample SD across three seeds. Each seed is averaged over images in its dataset. Incomplete seeds are excluded and valid seed count is shown in parentheses if fewer than three.}\label{tab:imgssim4gaussian}
\begin{adjustbox}{max width=\linewidth}
\begin{tabular}{lrrrrrr}\toprule
&\multicolumn{3}{c}{CBSD68}&\multicolumn{3}{c}{Kodak24}\\
Recipe & 0.0588 & 0.098 & 0.196 & 0.0588 & 0.098 & 0.196\\\midrule
Linear & $0.783\pm0.006$ & $0.751\pm0.003$ & $0.566\pm0.017$ & $0.770\pm0.004$ & $0.732\pm0.002$ & $0.524\pm0.026$\\
Sum2 & $0.783\pm0.010$ & $0.752\pm0.006$ & $0.580\pm0.013$ & $0.768\pm0.009$ & $0.733\pm0.007$ & $0.543\pm0.019$\\
Sum3 & $0.787\pm0.016$ & $0.756\pm0.007$ & $0.586\pm0.035$ & $0.774\pm0.009$ & $0.738\pm0.007$ & $0.547\pm0.047$\\
ObsAffine & $0.776\pm0.010$ & $0.746\pm0.010$ & $0.576\pm0.025$ & $0.764\pm0.010$ & $0.729\pm0.012$ & $0.535\pm0.034$\\
StateAffine & $0.801\pm0.007$ & $0.766\pm0.011$ & $0.614\pm0.014$ & $0.794\pm0.008$ & $0.751\pm0.018$ & $0.576\pm0.020$\\
DualAffine & $0.805\pm0.002$ & $0.782\pm0.006$ & $0.629\pm0.029$ & $0.800\pm0.001$ & $0.772\pm0.011$ & $0.593\pm0.040$\\
LearnedAffine & $0.791\pm0.017$ & $0.763\pm0.012$ & $0.601\pm0.016$ & $0.778\pm0.017$ & $0.747\pm0.011$ & $0.566\pm0.022$\\
GatedAffine & $0.781\pm0.012$ & $0.751\pm0.009$ & $0.581\pm0.007$ & $0.765\pm0.010$ & $0.731\pm0.008$ & $0.543\pm0.013$\\
PathAffine & $0.749\pm0.021$ & $0.708\pm0.026$ & $0.546\pm0.018$ & $0.733\pm0.024$ & $0.684\pm0.027$ & $0.500\pm0.016$\\
O-terminal & $0.805\pm0.028$ & $0.741\pm0.022$ & $0.532\pm0.025$ & $0.789\pm0.023$ & $0.717\pm0.019$ & $0.490\pm0.036$\\
R-local & $0.691\pm0.019$ & $0.658\pm0.020$ & $0.517\pm0.017$ & $0.684\pm0.014$ & $0.643\pm0.020$ & $0.480\pm0.024$\\
R-Dyn & $0.701\pm0.040$ & $0.668\pm0.033$ & $0.561\pm0.015$ & $0.688\pm0.036$ & $0.650\pm0.028$ & $0.529\pm0.009$\\
R-Int & $0.679\pm0.010$ & $0.635\pm0.007$ & $0.495\pm0.014$ & $0.657\pm0.014$ & $0.605\pm0.011$ & $0.450\pm0.017$\\
\bottomrule\end{tabular}\end{adjustbox}
\end{table}
\begin{table}[!htbp]
\centering\scriptsize
\caption{PSNR for speckle, uniform Euler at 4 NFE, mean $\pm$ sample SD across three seeds. Each seed is averaged over images in its dataset. Incomplete seeds are excluded and valid seed count is shown in parentheses if fewer than three.}\label{tab:imgpsnr4speckle}
\begin{adjustbox}{max width=\linewidth}
\begin{tabular}{lrrrrrr}\toprule
&\multicolumn{3}{c}{CBSD68}&\multicolumn{3}{c}{Kodak24}\\
Recipe & 0.1 & 0.2 & 0.3 & 0.1 & 0.2 & 0.3\\\midrule
Linear & $28.35\pm1.45$ & $27.21\pm1.13$ & $25.38\pm0.80$ & $28.53\pm1.59$ & $27.40\pm1.29$ & $25.57\pm0.94$\\
Sum2 & $29.36\pm0.28$ & $28.04\pm0.18$ & $25.99\pm0.24$ & $29.58\pm0.34$ & $28.29\pm0.24$ & $26.25\pm0.32$\\
Sum3 & $29.48\pm0.46$ & $28.17\pm0.43$ & $26.12\pm0.45$ & $29.69\pm0.54$ & $28.37\pm0.51$ & $26.32\pm0.53$\\
ObsAffine & $28.88\pm1.09$ & $27.62\pm0.86$ & $25.62\pm0.64$ & $29.04\pm1.14$ & $27.78\pm0.91$ & $25.78\pm0.67$\\
StateAffine & $29.54\pm0.45$ & $28.26\pm0.21$ & $26.44\pm0.10$ & $29.91\pm0.64$ & $28.54\pm0.31$ & $26.64\pm0.12$\\
DualAffine & $30.80\pm0.12$ & $29.16\pm0.12$ & $26.67\pm0.05$ & $31.12\pm0.19$ & $29.52\pm0.17$ & $26.99\pm0.06$\\
LearnedAffine & $30.11\pm0.03$ & $28.57\pm0.15$ & $26.28\pm0.33$ & $30.40\pm0.04$ & $28.83\pm0.16$ & $26.52\pm0.37$\\
GatedAffine & $29.64\pm0.23$ & $28.23\pm0.11$ & $26.12\pm0.28$ & $29.88\pm0.26$ & $28.49\pm0.20$ & $26.38\pm0.38$\\
PathAffine & $28.73\pm0.47$ & $27.40\pm0.33$ & $25.65\pm0.19$ & $29.04\pm0.61$ & $27.58\pm0.43$ & $25.73\pm0.26$\\
O-terminal & $29.12\pm1.45$ & $27.66\pm0.61$ & $25.58\pm0.54$ & $29.25\pm1.32$ & $27.82\pm0.62$ & $25.74\pm0.63$\\
R-local & $26.17\pm0.99$ & $25.17\pm0.86$ & $23.71\pm0.74$ & $26.34\pm1.08$ & $25.30\pm0.91$ & $23.80\pm0.72$\\
R-Dyn & $23.84\pm0.78$ & $23.49\pm0.70$ & $22.95\pm0.60$ & $23.83\pm0.85$ & $23.48\pm0.78$ & $22.95\pm0.66$\\
R-Int & $25.26\pm0.72$ & $24.58\pm0.51$ & $23.60\pm0.28$ & $25.29\pm0.58$ & $24.59\pm0.37$ & $23.61\pm0.16$\\
\bottomrule\end{tabular}\end{adjustbox}
\end{table}
\begin{table}[!htbp]
\centering\scriptsize
\caption{SSIM for speckle, uniform Euler at 4 NFE, mean $\pm$ sample SD across three seeds. Each seed is averaged over images in its dataset. Incomplete seeds are excluded and valid seed count is shown in parentheses if fewer than three.}\label{tab:imgssim4speckle}
\begin{adjustbox}{max width=\linewidth}
\begin{tabular}{lrrrrrr}\toprule
&\multicolumn{3}{c}{CBSD68}&\multicolumn{3}{c}{Kodak24}\\
Recipe & 0.1 & 0.2 & 0.3 & 0.1 & 0.2 & 0.3\\\midrule
Linear & $0.845\pm0.010$ & $0.789\pm0.013$ & $0.693\pm0.020$ & $0.835\pm0.005$ & $0.767\pm0.013$ & $0.656\pm0.023$\\
Sum2 & $0.846\pm0.006$ & $0.796\pm0.003$ & $0.706\pm0.011$ & $0.834\pm0.006$ & $0.774\pm0.007$ & $0.671\pm0.017$\\
Sum3 & $0.849\pm0.009$ & $0.799\pm0.014$ & $0.710\pm0.022$ & $0.835\pm0.010$ & $0.775\pm0.017$ & $0.672\pm0.027$\\
ObsAffine & $0.844\pm0.012$ & $0.788\pm0.015$ & $0.691\pm0.020$ & $0.833\pm0.010$ & $0.766\pm0.012$ & $0.653\pm0.017$\\
StateAffine & $0.867\pm0.004$ & $0.807\pm0.006$ & $0.720\pm0.008$ & $0.861\pm0.004$ & $0.786\pm0.012$ & $0.682\pm0.014$\\
DualAffine & $0.881\pm0.002$ & $0.831\pm0.004$ & $0.731\pm0.003$ & $0.872\pm0.004$ & $0.812\pm0.007$ & $0.696\pm0.005$\\
LearnedAffine & $0.862\pm0.005$ & $0.809\pm0.007$ & $0.715\pm0.019$ & $0.848\pm0.006$ & $0.783\pm0.008$ & $0.675\pm0.022$\\
GatedAffine & $0.853\pm0.008$ & $0.801\pm0.003$ & $0.710\pm0.015$ & $0.838\pm0.007$ & $0.777\pm0.008$ & $0.673\pm0.022$\\
PathAffine & $0.832\pm0.013$ & $0.763\pm0.011$ & $0.675\pm0.008$ & $0.816\pm0.016$ & $0.730\pm0.013$ & $0.626\pm0.009$\\
O-terminal & $0.865\pm0.014$ & $0.800\pm0.006$ & $0.693\pm0.020$ & $0.851\pm0.004$ & $0.775\pm0.013$ & $0.655\pm0.024$\\
R-local & $0.721\pm0.024$ & $0.661\pm0.023$ & $0.585\pm0.020$ & $0.695\pm0.028$ & $0.625\pm0.025$ & $0.539\pm0.020$\\
R-Dyn & $0.728\pm0.015$ & $0.686\pm0.013$ & $0.636\pm0.011$ & $0.714\pm0.015$ & $0.665\pm0.014$ & $0.607\pm0.013$\\
R-Int & $0.760\pm0.010$ & $0.698\pm0.015$ & $0.625\pm0.017$ & $0.747\pm0.012$ & $0.674\pm0.016$ & $0.589\pm0.017$\\
\bottomrule\end{tabular}\end{adjustbox}
\end{table}
\begin{table}[!htbp]
\centering\scriptsize
\caption{PSNR for inpaint, uniform Euler at 4 NFE, mean $\pm$ sample SD across three seeds. Each seed is averaged over images in its dataset. Incomplete seeds are excluded and valid seed count is shown in parentheses if fewer than three.}\label{tab:imgpsnr4inpaint}
\begin{adjustbox}{max width=\linewidth}
\begin{tabular}{lrrrrrr}\toprule
&\multicolumn{3}{c}{CBSD68}&\multicolumn{3}{c}{Kodak24}\\
Recipe & 0.1 & 0.3 & 0.5 & 0.1 & 0.3 & 0.5\\\midrule
Linear & $29.34\pm2.27$ & $26.85\pm1.73$ & $24.00\pm1.45$ & $29.61\pm2.17$ & $27.05\pm1.95$ & $24.17\pm1.85$\\
Sum2 & $30.71\pm1.88$ & $27.85\pm1.51$ & $24.84\pm1.13$ & $31.16\pm2.01$ & $28.23\pm1.73$ & $25.19\pm1.45$\\
Sum3 & $31.03\pm1.10$ & $28.40\pm1.04$ & $25.31\pm0.56$ & $31.39\pm1.05$ & $28.90\pm1.07$ & $25.78\pm0.81$\\
ObsAffine & $29.49\pm1.31$ & $27.06\pm1.22$ & $24.37\pm1.12$ & $29.79\pm1.05$ & $27.37\pm1.12$ & $24.70\pm1.33$\\
StateAffine & $30.69\pm0.67$ & $28.68\pm0.42$ & $25.47\pm0.67$ & $31.13\pm0.51$ & $29.26\pm0.32$ & $26.07\pm0.69$\\
DualAffine & $33.06\pm1.16$ & $29.25\pm0.93$ & $25.34\pm0.93$ & $33.60\pm1.21$ & $29.79\pm0.89$ & $25.92\pm0.94$\\
LearnedAffine & $30.79\pm2.36$ & $28.10\pm1.89$ & $24.89\pm1.19$ & $31.20\pm2.44$ & $28.50\pm2.12$ & $25.23\pm1.44$\\
GatedAffine & $30.09\pm1.79$ & $27.54\pm1.60$ & $24.84\pm1.25$ & $30.42\pm1.73$ & $27.86\pm1.81$ & $25.15\pm1.58$\\
PathAffine & $29.76\pm0.80$ & $27.11\pm0.68$ & $24.19\pm0.69$ & $30.02\pm0.70$ & $27.40\pm0.73$ & $24.38\pm0.85$\\
O-terminal & $29.40\pm2.23$ & $26.78\pm1.87$ & $24.05\pm1.26$ & $29.72\pm2.03$ & $26.98\pm2.05$ & $24.19\pm1.66$\\
R-local & $23.58\pm3.63$ & $21.80\pm3.27$ & $18.89\pm3.15$ & $23.95\pm3.87$ & $22.08\pm3.48$ & $19.01\pm3.28$\\
R-Dyn & $19.89\pm1.10$ & $20.87\pm0.67$ & $18.12\pm1.00$ & $19.95\pm1.37$ & $21.13\pm0.75$ & $18.23\pm1.03$\\
R-Int & $23.79\pm1.76$ & $22.65\pm1.21$ & $20.28\pm2.27$ & $24.09\pm1.57$ & $22.80\pm1.37$ & $20.30\pm2.61$\\
\bottomrule\end{tabular}\end{adjustbox}
\end{table}
\begin{table}[!htbp]
\centering\scriptsize
\caption{SSIM for inpaint, uniform Euler at 4 NFE, mean $\pm$ sample SD across three seeds. Each seed is averaged over images in its dataset. Incomplete seeds are excluded and valid seed count is shown in parentheses if fewer than three.}\label{tab:imgssim4inpaint}
\begin{adjustbox}{max width=\linewidth}
\begin{tabular}{lrrrrrr}\toprule
&\multicolumn{3}{c}{CBSD68}&\multicolumn{3}{c}{Kodak24}\\
Recipe & 0.1 & 0.3 & 0.5 & 0.1 & 0.3 & 0.5\\\midrule
Linear & $0.887\pm0.026$ & $0.808\pm0.040$ & $0.693\pm0.037$ & $0.885\pm0.026$ & $0.798\pm0.046$ & $0.676\pm0.044$\\
Sum2 & $0.895\pm0.021$ & $0.819\pm0.035$ & $0.698\pm0.024$ & $0.896\pm0.017$ & $0.814\pm0.035$ & $0.685\pm0.028$\\
Sum3 & $0.897\pm0.015$ & $0.824\pm0.025$ & $0.703\pm0.011$ & $0.894\pm0.011$ & $0.817\pm0.022$ & $0.690\pm0.013$\\
ObsAffine & $0.902\pm0.014$ & $0.823\pm0.022$ & $0.695\pm0.039$ & $0.901\pm0.015$ & $0.814\pm0.027$ & $0.679\pm0.052$\\
StateAffine & $0.911\pm0.013$ & $0.851\pm0.015$ & $0.731\pm0.031$ & $0.911\pm0.013$ & $0.848\pm0.017$ & $0.721\pm0.034$\\
DualAffine & $0.913\pm0.030$ & $0.836\pm0.031$ & $0.713\pm0.031$ & $0.907\pm0.033$ & $0.823\pm0.030$ & $0.694\pm0.032$\\
LearnedAffine & $0.898\pm0.032$ & $0.823\pm0.039$ & $0.708\pm0.024$ & $0.898\pm0.027$ & $0.816\pm0.039$ & $0.695\pm0.028$\\
GatedAffine & $0.893\pm0.022$ & $0.815\pm0.038$ & $0.700\pm0.031$ & $0.893\pm0.018$ & $0.808\pm0.041$ & $0.687\pm0.038$\\
PathAffine & $0.856\pm0.018$ & $0.770\pm0.012$ & $0.653\pm0.010$ & $0.854\pm0.025$ & $0.757\pm0.016$ & $0.633\pm0.013$\\
O-terminal & $0.888\pm0.023$ & $0.807\pm0.041$ & $0.691\pm0.033$ & $0.886\pm0.023$ & $0.797\pm0.047$ & $0.674\pm0.041$\\
R-local & $0.606\pm0.174$ & $0.520\pm0.167$ & $0.415\pm0.142$ & $0.591\pm0.187$ & $0.503\pm0.174$ & $0.395\pm0.143$\\
R-Dyn & $0.488\pm0.057$ & $0.441\pm0.047$ & $0.374\pm0.033$ & $0.481\pm0.062$ & $0.429\pm0.052$ & $0.360\pm0.035$\\
R-Int & $0.599\pm0.149$ & $0.535\pm0.118$ & $0.445\pm0.101$ & $0.579\pm0.157$ & $0.510\pm0.122$ & $0.421\pm0.100$\\
\bottomrule\end{tabular}\end{adjustbox}
\end{table}

\subsection{Corrupted-input baselines and matched restoration gains}\label{app:noisyimage}
\paragraph{Restoration improves upon the corrupted input.}
Using the same test-image and corruption keys, we compare each restored image with its corrupted observation. At four Euler NFE, LearnedAffine, GatedAffine, ObsAffine, StateAffine, DualAffine and PathAffine improve both mean PSNR and mean SSIM in all 54 task--dataset--severity--seed cells, compared with 52/54 PSNR and 54/54 SSIM improvements for Linear. DualAffine improves individual-image PSNR in 2,468/2,484 image--corruption--seed comparisons and LearnedAffine in 2,467/2,484. At the lowest speckle level, Linear with seed 13 reduces mean PSNR by $.35$ and $.27$ dB on CBSD68 and Kodak24, respectively, whereas DualAffine improves PSNR by at least $3.67$ dB across all six seed--dataset cells (the corresponding minimum for LearnedAffine is approximately $3.03$ dB). 

We use one corrupted observation per test image, task and severity (seed 20261203). The $92\times3\times3=828$ observations are shared across recipes. Paired differences use the same input and clean reference.

\begin{figure}[!ht]
\centering\includegraphics[width=\linewidth]{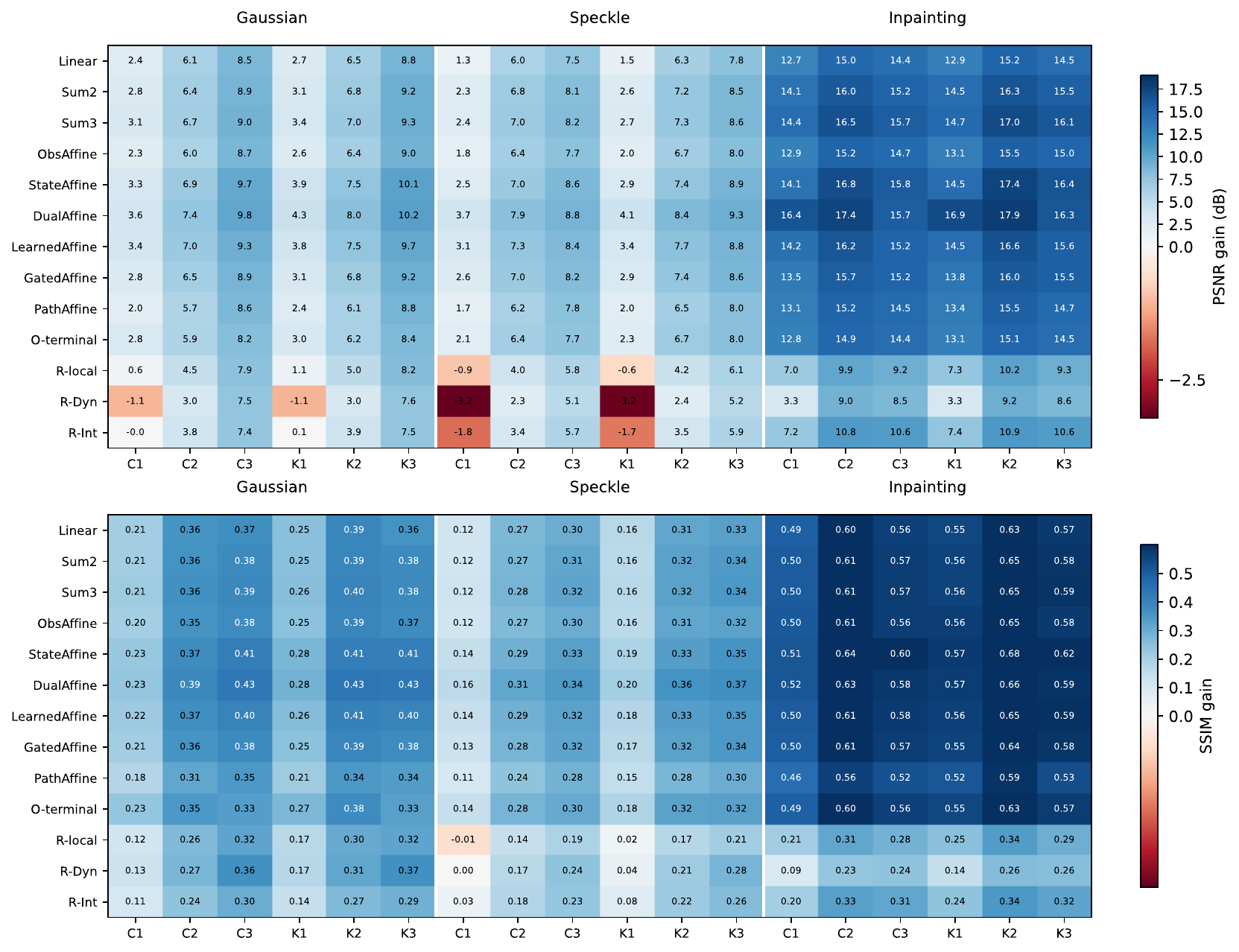}
\caption{Matched gains over the corrupted observation at four uniform Euler NFE, averaged over images and then over three seeds. C and K denote CBSD68 and Kodak24. 1--3 indicate increasing severity. Each row is a distinct recipe. The top panel reports PSNR gains (dB). the bottom panel reports SSIM gains. All four-NFE cells have three fully finite seeds.}\label{fig:noisygain}
\end{figure}

For a restored image $\hat s$ with target $s$ and corrupted observation $x$, define $\Delta_{\mathrm{PSNR}}=\mathrm{PSNR}(\hat s,s)-\mathrm{PSNR}(x,s),\quad \Delta_{\mathrm{SSIM}}=\mathrm{SSIM}(\hat s,s)-\mathrm{SSIM}(x,s)$.
Within a task--dataset--severity cell, we first average over the fixed test images for each seed and then report the mean and sample SD over the three seeds. Positive values denote improvement. Table~\ref{tab:noisyreference} gives the corrupted-input scores. Figure~\ref{fig:noisygain} and Tables~\ref{tab:noisygain-gaussian}--\ref{tab:noisygain-inpaint} give the full four-Euler-NFE comparison. For the corrupted input, the SD is across images.
\begin{table}[!ht]
\centering\small
\caption{Corrupted-input metrics, mean $\pm$ sample SD across test images. Severity denotes Gaussian standard deviation, speckle scale or missing-pixel fraction.}\label{tab:noisyreference}
\begin{tabular}{llrrrr}\toprule
Task & Dataset & Severity & Images & PSNR (dB) & SSIM\\\midrule
Gaussian & CBSD68 & 15/255 & 68 & $24.83\pm0.29$ & $0.573\pm0.123$\\
Gaussian & CBSD68 & 25/255 & 68 & $20.53\pm0.35$ & $0.395\pm0.125$\\
Gaussian & CBSD68 & 50/255 & 68 & $15.00\pm0.39$ & $0.199\pm0.088$\\
Gaussian & Kodak24 & 15/255 & 24 & $24.76\pm0.21$ & $0.518\pm0.110$\\
Gaussian & Kodak24 & 25/255 & 24 & $20.43\pm0.25$ & $0.340\pm0.108$\\
Gaussian & Kodak24 & 50/255 & 24 & $14.86\pm0.33$ & $0.163\pm0.074$\\
Speckle & CBSD68 & 0.1 & 68 & $27.05\pm1.55$ & $0.726\pm0.135$\\
Speckle & CBSD68 & 0.2 & 68 & $21.22\pm1.49$ & $0.521\pm0.158$\\
Speckle & CBSD68 & 0.3 & 68 & $17.88\pm1.45$ & $0.393\pm0.149$\\
Speckle & Kodak24 & 0.1 & 24 & $26.99\pm1.48$ & $0.670\pm0.132$\\
Speckle & Kodak24 & 0.2 & 24 & $21.11\pm1.44$ & $0.454\pm0.141$\\
Speckle & Kodak24 & 0.3 & 24 & $17.74\pm1.40$ & $0.330\pm0.122$\\
Inpaint & CBSD68 & 0.1 & 68 & $16.63\pm1.78$ & $0.397\pm0.141$\\
Inpaint & CBSD68 & 0.3 & 68 & $11.86\pm1.78$ & $0.209\pm0.103$\\
Inpaint & CBSD68 & 0.5 & 68 & $9.64\pm1.78$ & $0.132\pm0.073$\\
Inpaint & Kodak24 & 0.1 & 24 & $16.66\pm1.72$ & $0.338\pm0.117$\\
Inpaint & Kodak24 & 0.3 & 24 & $11.89\pm1.69$ & $0.167\pm0.071$\\
Inpaint & Kodak24 & 0.5 & 24 & $9.67\pm1.70$ & $0.103\pm0.045$\\
\bottomrule
\end{tabular}
\end{table}
\begin{table}[!ht]
\centering\small
\caption{Matched PSNR (dB) and SSIM gains for Gaussian noise at four Euler NFE, mean $\pm$ sample SD over the three seeds. C and K denote CBSD68 and Kodak24. Digits denote increasing severity.}\label{tab:noisygain-gaussian}
\begin{adjustbox}{max width=\linewidth}
\begin{tabular}{lrrrrrr}\toprule
PSNR gain & C1 & C2 & C3 & K1 & K2 & K3\\\midrule
Linear & $2.41\pm0.46$ & $6.12\pm0.44$ & $8.52\pm0.47$ & $2.73\pm0.52$ & $6.48\pm0.53$ & $8.83\pm0.63$\\
Sum2 & $2.78\pm0.20$ & $6.44\pm0.17$ & $8.85\pm0.34$ & $3.12\pm0.24$ & $6.83\pm0.21$ & $9.23\pm0.42$\\
Sum3 & $3.06\pm0.21$ & $6.67\pm0.06$ & $9.00\pm0.68$ & $3.39\pm0.17$ & $7.05\pm0.13$ & $9.34\pm0.82$\\
ObsAffine & $2.25\pm0.63$ & $6.03\pm0.60$ & $8.68\pm0.62$ & $2.58\pm0.68$ & $6.39\pm0.66$ & $8.99\pm0.75$\\
StateAffine & $3.25\pm0.07$ & $6.90\pm0.13$ & $9.72\pm0.11$ & $3.87\pm0.13$ & $7.47\pm0.19$ & $10.11\pm0.21$\\
DualAffine & $3.65\pm0.14$ & $7.38\pm0.19$ & $9.80\pm0.43$ & $4.27\pm0.14$ & $7.97\pm0.22$ & $10.25\pm0.55$\\
LearnedAffine & $3.44\pm0.49$ & $7.04\pm0.29$ & $9.31\pm0.35$ & $3.85\pm0.50$ & $7.49\pm0.30$ & $9.73\pm0.43$\\
GatedAffine & $2.77\pm0.10$ & $6.45\pm0.08$ & $8.88\pm0.25$ & $3.08\pm0.13$ & $6.80\pm0.14$ & $9.22\pm0.35$\\
PathAffine & $2.00\pm0.09$ & $5.70\pm0.10$ & $8.58\pm0.19$ & $2.42\pm0.11$ & $6.09\pm0.12$ & $8.82\pm0.25$\\
O-terminal & $2.85\pm1.00$ & $5.93\pm0.65$ & $8.16\pm0.71$ & $3.02\pm1.04$ & $6.20\pm0.77$ & $8.43\pm0.87$\\
R-local & $0.62\pm0.21$ & $4.48\pm0.24$ & $7.86\pm0.29$ & $1.13\pm0.31$ & $4.99\pm0.33$ & $8.24\pm0.40$\\
R-Dyn & $-1.08\pm0.88$ & $2.98\pm0.81$ & $7.51\pm0.55$ & $-1.11\pm0.88$ & $2.98\pm0.80$ & $7.56\pm0.55$\\
R-Int & $-0.02\pm0.17$ & $3.79\pm0.16$ & $7.36\pm0.27$ & $0.12\pm0.23$ & $3.94\pm0.24$ & $7.46\pm0.36$\\
\bottomrule\end{tabular}\end{adjustbox}
\par\smallskip
\begin{adjustbox}{max width=\linewidth}
\begin{tabular}{lrrrrrr}\toprule
SSIM gain & C1 & C2 & C3 & K1 & K2 & K3\\\midrule
Linear & $0.210\pm0.006$ & $0.356\pm0.003$ & $0.366\pm0.017$ & $0.252\pm0.004$ & $0.393\pm0.002$ & $0.361\pm0.026$\\
Sum2 & $0.210\pm0.010$ & $0.358\pm0.006$ & $0.380\pm0.013$ & $0.250\pm0.009$ & $0.394\pm0.007$ & $0.380\pm0.019$\\
Sum3 & $0.215\pm0.016$ & $0.362\pm0.007$ & $0.386\pm0.035$ & $0.256\pm0.009$ & $0.398\pm0.007$ & $0.383\pm0.047$\\
ObsAffine & $0.203\pm0.010$ & $0.352\pm0.010$ & $0.376\pm0.025$ & $0.246\pm0.010$ & $0.390\pm0.012$ & $0.372\pm0.034$\\
StateAffine & $0.229\pm0.007$ & $0.371\pm0.011$ & $0.415\pm0.014$ & $0.276\pm0.008$ & $0.411\pm0.018$ & $0.412\pm0.020$\\
DualAffine & $0.232\pm0.002$ & $0.388\pm0.006$ & $0.429\pm0.029$ & $0.282\pm0.001$ & $0.432\pm0.011$ & $0.430\pm0.040$\\
LearnedAffine & $0.218\pm0.017$ & $0.368\pm0.012$ & $0.401\pm0.016$ & $0.260\pm0.017$ & $0.407\pm0.011$ & $0.403\pm0.022$\\
GatedAffine & $0.208\pm0.012$ & $0.356\pm0.009$ & $0.382\pm0.007$ & $0.247\pm0.010$ & $0.391\pm0.008$ & $0.379\pm0.013$\\
PathAffine & $0.176\pm0.021$ & $0.314\pm0.026$ & $0.346\pm0.018$ & $0.214\pm0.024$ & $0.344\pm0.027$ & $0.337\pm0.016$\\
O-terminal & $0.232\pm0.028$ & $0.346\pm0.022$ & $0.332\pm0.025$ & $0.271\pm0.023$ & $0.377\pm0.019$ & $0.326\pm0.036$\\
R-local & $0.118\pm0.019$ & $0.263\pm0.020$ & $0.318\pm0.017$ & $0.165\pm0.014$ & $0.304\pm0.020$ & $0.316\pm0.024$\\
R-Dyn & $0.128\pm0.040$ & $0.273\pm0.033$ & $0.361\pm0.015$ & $0.170\pm0.036$ & $0.310\pm0.028$ & $0.365\pm0.009$\\
R-Int & $0.106\pm0.010$ & $0.240\pm0.007$ & $0.296\pm0.014$ & $0.139\pm0.014$ & $0.266\pm0.011$ & $0.287\pm0.017$\\
\bottomrule\end{tabular}\end{adjustbox}
\par\smallskip
\end{table}
\begin{table}[!ht]
\centering\small
\caption{Matched PSNR (dB) and SSIM gains for speckle at four Euler NFE, mean $\pm$ sample SD over the three seeds. C and K denote CBSD68 and Kodak24. Digits denote increasing severity.}\label{tab:noisygain-speckle}
\begin{adjustbox}{max width=\linewidth}
\begin{tabular}{lrrrrrr}\toprule
PSNR gain & C1 & C2 & C3 & K1 & K2 & K3\\\midrule
Linear & $1.30\pm1.45$ & $5.99\pm1.13$ & $7.50\pm0.80$ & $1.54\pm1.59$ & $6.29\pm1.29$ & $7.83\pm0.94$\\
Sum2 & $2.31\pm0.28$ & $6.83\pm0.18$ & $8.11\pm0.24$ & $2.59\pm0.34$ & $7.18\pm0.24$ & $8.51\pm0.32$\\
Sum3 & $2.43\pm0.46$ & $6.95\pm0.43$ & $8.24\pm0.45$ & $2.70\pm0.54$ & $7.26\pm0.51$ & $8.58\pm0.53$\\
ObsAffine & $1.82\pm1.09$ & $6.41\pm0.86$ & $7.74\pm0.64$ & $2.05\pm1.14$ & $6.67\pm0.91$ & $8.04\pm0.67$\\
StateAffine & $2.49\pm0.45$ & $7.04\pm0.21$ & $8.56\pm0.10$ & $2.92\pm0.64$ & $7.43\pm0.31$ & $8.90\pm0.12$\\
DualAffine & $3.75\pm0.12$ & $7.94\pm0.12$ & $8.79\pm0.05$ & $4.13\pm0.19$ & $8.41\pm0.17$ & $9.25\pm0.06$\\
LearnedAffine & $3.06\pm0.03$ & $7.35\pm0.15$ & $8.40\pm0.33$ & $3.41\pm0.04$ & $7.72\pm0.16$ & $8.78\pm0.37$\\
GatedAffine & $2.59\pm0.23$ & $7.02\pm0.11$ & $8.24\pm0.28$ & $2.89\pm0.26$ & $7.38\pm0.20$ & $8.64\pm0.38$\\
PathAffine & $1.68\pm0.47$ & $6.18\pm0.33$ & $7.77\pm0.19$ & $2.05\pm0.61$ & $6.48\pm0.43$ & $7.99\pm0.26$\\
O-terminal & $2.06\pm1.45$ & $6.45\pm0.61$ & $7.70\pm0.54$ & $2.26\pm1.32$ & $6.71\pm0.62$ & $8.00\pm0.63$\\
R-local & $-0.88\pm0.99$ & $3.96\pm0.86$ & $5.83\pm0.74$ & $-0.65\pm1.08$ & $4.20\pm0.91$ & $6.06\pm0.72$\\
R-Dyn & $-3.22\pm0.78$ & $2.27\pm0.70$ & $5.07\pm0.60$ & $-3.16\pm0.85$ & $2.37\pm0.78$ & $5.21\pm0.66$\\
R-Int & $-1.79\pm0.72$ & $3.36\pm0.51$ & $5.72\pm0.28$ & $-1.70\pm0.58$ & $3.48\pm0.37$ & $5.87\pm0.16$\\
\bottomrule\end{tabular}\end{adjustbox}
\par\smallskip
\begin{adjustbox}{max width=\linewidth}
\begin{tabular}{lrrrrrr}\toprule
SSIM gain & C1 & C2 & C3 & K1 & K2 & K3\\\midrule
Linear & $0.119\pm0.010$ & $0.268\pm0.013$ & $0.300\pm0.020$ & $0.165\pm0.005$ & $0.313\pm0.013$ & $0.326\pm0.023$\\
Sum2 & $0.121\pm0.006$ & $0.275\pm0.003$ & $0.313\pm0.011$ & $0.163\pm0.006$ & $0.320\pm0.007$ & $0.342\pm0.017$\\
Sum3 & $0.123\pm0.009$ & $0.278\pm0.014$ & $0.318\pm0.022$ & $0.165\pm0.010$ & $0.321\pm0.017$ & $0.342\pm0.027$\\
ObsAffine & $0.118\pm0.012$ & $0.267\pm0.015$ & $0.298\pm0.020$ & $0.162\pm0.010$ & $0.311\pm0.012$ & $0.323\pm0.017$\\
StateAffine & $0.141\pm0.004$ & $0.286\pm0.006$ & $0.327\pm0.008$ & $0.190\pm0.004$ & $0.332\pm0.012$ & $0.352\pm0.014$\\
DualAffine & $0.156\pm0.002$ & $0.310\pm0.004$ & $0.339\pm0.003$ & $0.202\pm0.004$ & $0.358\pm0.007$ & $0.367\pm0.005$\\
LearnedAffine & $0.137\pm0.005$ & $0.288\pm0.007$ & $0.323\pm0.019$ & $0.177\pm0.006$ & $0.329\pm0.008$ & $0.346\pm0.022$\\
GatedAffine & $0.127\pm0.008$ & $0.280\pm0.003$ & $0.317\pm0.015$ & $0.168\pm0.007$ & $0.323\pm0.008$ & $0.344\pm0.022$\\
PathAffine & $0.107\pm0.013$ & $0.242\pm0.011$ & $0.282\pm0.008$ & $0.146\pm0.016$ & $0.276\pm0.013$ & $0.297\pm0.009$\\
O-terminal & $0.139\pm0.014$ & $0.279\pm0.006$ & $0.300\pm0.020$ & $0.180\pm0.004$ & $0.321\pm0.013$ & $0.325\pm0.024$\\
R-local & $-0.005\pm0.024$ & $0.139\pm0.023$ & $0.192\pm0.020$ & $0.024\pm0.028$ & $0.171\pm0.025$ & $0.210\pm0.020$\\
R-Dyn & $0.003\pm0.015$ & $0.165\pm0.013$ & $0.243\pm0.011$ & $0.044\pm0.015$ & $0.211\pm0.014$ & $0.277\pm0.013$\\
R-Int & $0.035\pm0.010$ & $0.177\pm0.015$ & $0.232\pm0.017$ & $0.077\pm0.012$ & $0.220\pm0.016$ & $0.259\pm0.017$\\
\bottomrule\end{tabular}\end{adjustbox}
\par\smallskip
\end{table}
\begin{table}[!ht]
\centering\small
\caption{Matched PSNR (dB) and SSIM gains for inpainting at four Euler NFE, mean $\pm$ sample SD over the three seeds. C and K denote CBSD68 and Kodak24. Digits denote increasing severity.}\label{tab:noisygain-inpaint}
\begin{adjustbox}{max width=\linewidth}
\begin{tabular}{lrrrrrr}\toprule
PSNR gain & C1 & C2 & C3 & K1 & K2 & K3\\\midrule
Linear & $12.71\pm2.27$ & $14.99\pm1.73$ & $14.36\pm1.45$ & $12.95\pm2.17$ & $15.16\pm1.95$ & $14.50\pm1.85$\\
Sum2 & $14.08\pm1.88$ & $15.99\pm1.51$ & $15.20\pm1.13$ & $14.49\pm2.01$ & $16.35\pm1.73$ & $15.52\pm1.45$\\
Sum3 & $14.40\pm1.10$ & $16.54\pm1.04$ & $15.67\pm0.56$ & $14.72\pm1.05$ & $17.01\pm1.07$ & $16.11\pm0.81$\\
ObsAffine & $12.86\pm1.31$ & $15.20\pm1.22$ & $14.73\pm1.12$ & $13.13\pm1.05$ & $15.48\pm1.12$ & $15.03\pm1.33$\\
StateAffine & $14.06\pm0.67$ & $16.82\pm0.42$ & $15.83\pm0.67$ & $14.46\pm0.51$ & $17.37\pm0.32$ & $16.41\pm0.69$\\
DualAffine & $16.43\pm1.16$ & $17.39\pm0.93$ & $15.69\pm0.93$ & $16.94\pm1.21$ & $17.90\pm0.89$ & $16.25\pm0.94$\\
LearnedAffine & $14.16\pm2.36$ & $16.24\pm1.89$ & $15.24\pm1.19$ & $14.54\pm2.44$ & $16.61\pm2.12$ & $15.56\pm1.44$\\
GatedAffine & $13.46\pm1.79$ & $15.68\pm1.60$ & $15.20\pm1.25$ & $13.75\pm1.73$ & $15.97\pm1.81$ & $15.48\pm1.58$\\
PathAffine & $13.13\pm0.80$ & $15.25\pm0.68$ & $14.55\pm0.69$ & $13.36\pm0.70$ & $15.51\pm0.73$ & $14.72\pm0.85$\\
O-terminal & $12.77\pm2.23$ & $14.92\pm1.87$ & $14.41\pm1.26$ & $13.05\pm2.03$ & $15.09\pm2.05$ & $14.53\pm1.66$\\
R-local & $6.95\pm3.63$ & $9.94\pm3.27$ & $9.25\pm3.15$ & $7.28\pm3.87$ & $10.20\pm3.48$ & $9.34\pm3.28$\\
R-Dyn & $3.26\pm1.10$ & $9.01\pm0.67$ & $8.48\pm1.00$ & $3.29\pm1.37$ & $9.24\pm0.75$ & $8.56\pm1.03$\\
R-Int & $7.16\pm1.76$ & $10.79\pm1.21$ & $10.64\pm2.27$ & $7.43\pm1.57$ & $10.91\pm1.37$ & $10.64\pm2.61$\\
\bottomrule\end{tabular}\end{adjustbox}
\par\smallskip
\begin{adjustbox}{max width=\linewidth}
\begin{tabular}{lrrrrrr}\toprule
SSIM gain & C1 & C2 & C3 & K1 & K2 & K3\\\midrule
Linear & $0.489\pm0.026$ & $0.599\pm0.040$ & $0.560\pm0.037$ & $0.546\pm0.026$ & $0.631\pm0.046$ & $0.573\pm0.044$\\
Sum2 & $0.498\pm0.021$ & $0.609\pm0.035$ & $0.566\pm0.024$ & $0.558\pm0.017$ & $0.646\pm0.035$ & $0.582\pm0.028$\\
Sum3 & $0.500\pm0.015$ & $0.614\pm0.025$ & $0.571\pm0.011$ & $0.556\pm0.011$ & $0.649\pm0.022$ & $0.587\pm0.013$\\
ObsAffine & $0.504\pm0.014$ & $0.614\pm0.022$ & $0.563\pm0.039$ & $0.563\pm0.015$ & $0.647\pm0.027$ & $0.576\pm0.052$\\
StateAffine & $0.513\pm0.013$ & $0.642\pm0.015$ & $0.599\pm0.031$ & $0.573\pm0.013$ & $0.680\pm0.017$ & $0.618\pm0.034$\\
DualAffine & $0.515\pm0.030$ & $0.627\pm0.031$ & $0.580\pm0.031$ & $0.569\pm0.033$ & $0.656\pm0.030$ & $0.591\pm0.032$\\
LearnedAffine & $0.501\pm0.032$ & $0.614\pm0.039$ & $0.576\pm0.024$ & $0.559\pm0.027$ & $0.649\pm0.039$ & $0.592\pm0.028$\\
GatedAffine & $0.496\pm0.022$ & $0.606\pm0.038$ & $0.568\pm0.031$ & $0.555\pm0.018$ & $0.641\pm0.041$ & $0.584\pm0.038$\\
PathAffine & $0.459\pm0.018$ & $0.560\pm0.012$ & $0.521\pm0.010$ & $0.515\pm0.025$ & $0.590\pm0.016$ & $0.530\pm0.013$\\
O-terminal & $0.491\pm0.023$ & $0.597\pm0.041$ & $0.559\pm0.033$ & $0.548\pm0.023$ & $0.629\pm0.047$ & $0.571\pm0.041$\\
R-local & $0.208\pm0.174$ & $0.311\pm0.167$ & $0.282\pm0.142$ & $0.253\pm0.187$ & $0.336\pm0.174$ & $0.292\pm0.143$\\
R-Dyn & $0.091\pm0.057$ & $0.232\pm0.047$ & $0.242\pm0.033$ & $0.143\pm0.062$ & $0.261\pm0.052$ & $0.257\pm0.035$\\
R-Int & $0.202\pm0.149$ & $0.325\pm0.118$ & $0.313\pm0.101$ & $0.241\pm0.157$ & $0.342\pm0.122$ & $0.318\pm0.100$\\
\bottomrule\end{tabular}\end{adjustbox}
\par\smallskip
\end{table}
\FloatBarrier
\section{Speech enhancement}\label{app:speech}
\subsection{Full-utterance evaluation and solver sensitivity}\label{app:speechresults}
\paragraph{Data and training.}
Linear implements the conditional path and regression objective of FlowSE \citep{lee2025flowse} after time reversal, using our compact architecture and training budget (Appendix~\ref{sec:formulationprior}). We train on paired clean and noisy VoiceBank+DEMAND speech without added reverberation. We evaluate on 824 held-out utterances and a separate paired, non-reverberant subset of 150 DNS utterances. The width-24 complex spectral U-Net has 224,430 parameters. We use 1.02\,s segments, batch size 8, 30,000 updates, source noise $\sigma=.487$ and training times in $[.03,1]$. All 13 recipes use seeds 13, 23 and 37. R-Dyn and R-Int use frozen Linear EMA teachers from the matching seed.

\paragraph{Spectral representation and supervision.}
We normalize each training pair by the noisy segment's peak magnitude, floored at $10^{-8}$. The short-time Fourier transform uses a Hann window of length 510 and hop 128. A complex coefficient $w$ becomes $.15\sqrt{|w|}\exp(i\arg w)$ before flow matching. The U-Net uses real and imaginary input channels and emits complex pairs. Multiplication is complex, and a sigmoid gate acts on the real part of its argument. Each of the three output heads contains 434 parameters. The trunk has 223,128 parameters. We use Adam at $.0001$ and EMA $.999$. Appendix~\ref{app:terminalimpl} gives the branch targets on these compressed coefficients, including the projected mask for O-terminal. Its comparison with DualAffine in Table~\ref{tab:spbudget} changes both supervision and readout.

\paragraph{Inference.}
We restore 16\,kHz mono waveforms with 16,320-sample chunks, an 8,192-sample stride and normalized overlap-add. The uniform grid runs from 1 to 0. Euler and the exponential updates use 1, 2, 4, 8 and 16 calls. Midpoint uses the even budgets. Exponential and safeguarded updates apply to StateAffine, DualAffine, PathAffine, R-local, R-Dyn and R-Int. The exponential step limits the complex gain magnitude to 20 and the safeguard uses $\rho=2$ or $.5,1,3$. The real scalar sign result does not imply the same bounds for complex coefficients.

\paragraph{Metrics.}
We average SI-SDR, PESQ-WB, STOI, ESTOI, DNSMOS P.808 and P.835 scores and real-time factor over utterances within each seed. For word error rate (WER) we use the same Distil-Whisper medium.en recognizer \citep{gandhi2023distil}, native short/long utterance decoding and transcript normalization for all comparisons. Corpus WER is $100\sum_i(S_i+D_i+I_i)/\sum_i N_i$, where the numerator counts substitutions, deletions and insertions. The reference totals are 6,316 words on VoiceBank and 4,022 on DNS. We report means and sample SDs across seeds within each split, solver and budget. Noisy and clean are fixed baselines. We omit clean self-SI-SDR. All 534 trained recipe, split, solver and budget combinations have complete scores for three seeds (Table~\ref{tab:speechcoverage}).

\paragraph{Two-call paired scores.}\label{app:spaired}
We compare SI-SDR under midpoint and Euler on the same utterances for each fitted model. Table~\ref{tab:speechpaired} uses the five interfaces in the raw image comparison. All 30 split--seed--recipe means favor Euler. Midpoint wins 17 of 14,610 utterance comparisons, all on DNS. Across the full 13 recipes it wins 0/78 means and 250/37,986 utterance comparisons. These repeated scores describe the observed utterances. SI-SDR projects the estimate onto the clean reference before scoring the residual, so we cannot infer a raw two-call MSE decomposition from these scores.

\paragraph{Two versus four Euler calls.}
At fixed DualAffine weights, two calls improve SI-SDR, PESQ-WB, STOI and corpus WER over four calls in every split--seed comparison. On VoiceBank, mean SI-SDR rises from $15.83$ to $16.30$ dB and WER falls from $6.72\%$ to $5.79\%$. On DNS the corresponding changes are $10.86$ to $11.21$ dB and $12.98\%$ to $11.46\%$. The noisy inputs have lower WER on both splits ($3.78\%$ and $7.04\%$). Optimizing WER alone can favor fewer calls. One Euler call gives DualAffine an even lower WER of $4.80\%$ on VoiceBank.

\begin{table}[!htbp]
\centering\small
\caption{Midpoint minus Euler at two calls, in dB of SI-SDR. The first two columns average three seeds each. The mean weights both splits equally. The last column counts individual utterance--seed pairs favoring midpoint.}
\label{tab:speechpaired}
\begin{tabular}{@{}lrrrr@{}}\toprule
Interface & VoiceBank & DNS & Mean & Midpoint wins\\\midrule
Linear & $-2.693$ & $-1.748$ & $-2.220$ & 3/2,922\\
Sum3 & $-2.796$ & $-1.825$ & $-2.311$ & 4/2,922\\
StateAffine & $-2.706$ & $-1.813$ & $-2.259$ & 3/2,922\\
LearnedAffine & $-2.795$ & $-1.811$ & $-2.303$ & 3/2,922\\
DualAffine & $-2.839$ & $-1.854$ & $-2.346$ & 4/2,922\\\bottomrule
\end{tabular}
\end{table}

\begin{table}[!htbp]
\centering\small
\caption{Speech endpoint coverage. Each row counts evaluations at fixed recipe, seed, split, solver and budget. The baselines cover clean and noisy speech on both splits. All utterance records have finite and valid metrics.}
\label{tab:speechcoverage}
\begin{tabular}{@{}lrrr@{}}\toprule
Solver & Jobs & Utterance records & Invalid\\\midrule
Euler & 390 & 189,930 & 0\\
Midpoint & 312 & 151,944 & 0\\
Exponential & 180 & 87,660 & 0\\
Safe ($\rho=2$) & 180 & 87,660 & 0\\
Safe ($\rho=.5$) & 180 & 87,660 & 0\\
Safe ($\rho=1$) & 180 & 87,660 & 0\\
Safe ($\rho=3$) & 180 & 87,660 & 0\\
Noisy / clean & 4 & 1,948 & 0\\\midrule
Total & 1,606 & 782,122 & 0\\\bottomrule
\end{tabular}
\end{table}

\begin{figure}[!htbp]
\centering\includegraphics[width=\linewidth]{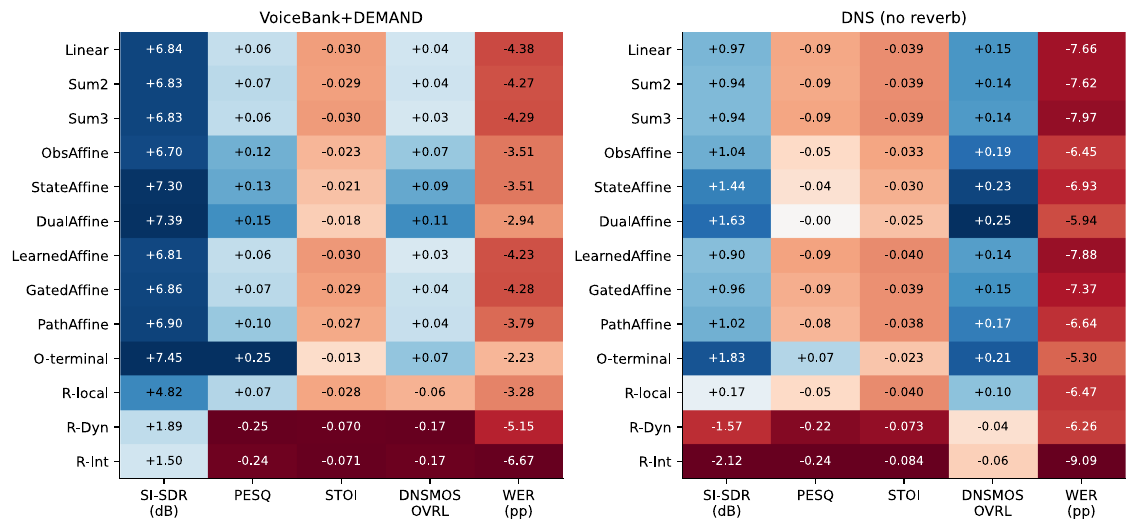}
\caption{Matched noisy-input differences at four Euler NFE across all recipes. Each entry is the mean of three seed-level differences. Positive means improvement (WER uses noisy minus enhanced, in percentage points). Colors normalize within each metric and dataset for readability. Annotations give the raw differences.}
\label{fig:speechgains}
\end{figure}

\paragraph{Comparison with Linear and with noisy speech.}
At four Euler calls, StateAffine improves SI-SDR over Linear in all six dataset--seed cells. The three state-affine supervised recipes (R-local, R-Dyn and R-Int) obtain lower SI-SDR than Linear in all six cells. At the fixed four-Euler comparison, O-terminal and DualAffine outperform Linear in all six paired seed--dataset cells on SI-SDR, PESQ-WB, STOI, DNSMOS OVRL and WER. Relative to the noisy input, O-terminal gains $+7.45$ and $+1.83$ dB SI-SDR but increases WER by $2.23$ and $5.30$ percentage points (VoiceBank and DNS). Across the entire sweep, 1,098 of 1,602 enhanced seed-level cells improve mean SI-SDR and 369 improve PESQ-WB. None of these cells improves STOI or corpus WER over the noisy input. Even on the clean references the recognizer has nonzero WER ($2.34\%$ and $4.35\%$). These comparisons concern the fixed utterances and recognizer. They cannot establish intelligibility to human listeners or accuracy under another recognizer. At four Euler NFE all 39 VoiceBank cells improve mean SI-SDR, whereas 33/39 DNS cells do. O-terminal improves individual SI-SDR on 2,453/2,472 VoiceBank and 355/450 DNS utterance--seed pairs. Corresponding Linear counts are 2,413/2,472 and 299/450. Figure~\ref{fig:speechgains} gives the changes relative to noisy speech for all recipes.

\begin{figure}[!htbp]
\centering\includegraphics[width=\linewidth]{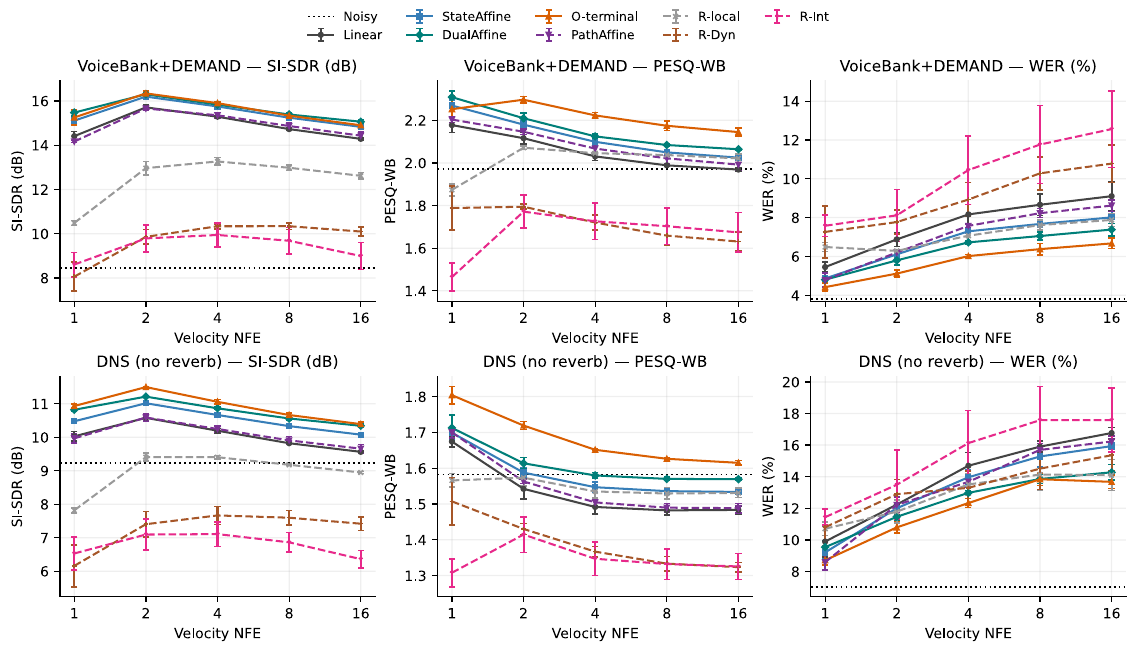}
\caption{Uniform-Euler speech reconstruction and linguistic recoverability. Lines show means and error bars sample SD across three seeds for selected aggregate and oracle-supervised controls. The dotted line is the fixed noisy-input metric. Both datasets are displayed separately.}
\label{fig:speechcurves}
\end{figure}

\paragraph{NFE dependence.}
Figure~\ref{fig:speechcurves} reports selected interface and oracle controls across all Euler budgets, with seed variability and fixed noisy references. O-terminal's two-NFE SI-SDR is higher than at four NFE on both datasets, while its one-NFE WER is lower than at two NFE. Tables~\ref{tab:speech_voicebank_si_sdr_db}--\ref{tab:speech_dns_no_reverb_wer} give all thirteen Euler recipes and budgets for SI-SDR, PESQ and WER.

\begin{figure}[!htbp]
\centering\includegraphics[width=\linewidth]{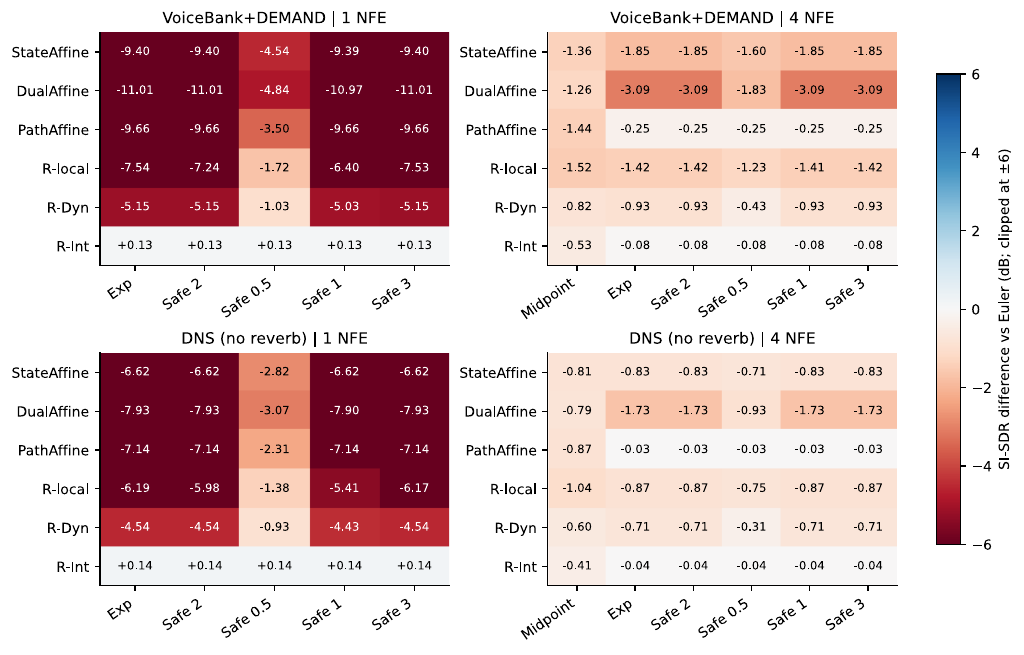}
\caption{Same-checkpoint solver differences from uniform Euler in SI-SDR (dB) at 1 and 4 velocity NFE. Each cell averages matched seed differences. Midpoint requires two calls per step and is omitted at one NFE. Colors clip at $\pm6$ dB. Annotations retain actual differences.}
\label{fig:speechsolvers}
\end{figure}

\paragraph{Solver and safeguarding.}
In the speech study, for DualAffine and StateAffine, exponential SI-SDR is lower than Euler in all 30 matched cells per recipe. For PathAffine it is higher in only 4/30. Safeguarding with $\rho=.5$ improves one-NFE SI-SDR relative to exponential in 34/36 cells, but the effect shrinks with NFE. The median same-field SI-SDR gain at 16 NFE is below $.001$ dB in either split. Figure~\ref{fig:speechsolvers} shows the same-checkpoint differences at 1 and 4 NFE. Midpoint is not defined at one velocity NFE. Four-NFE solver tables report absolute SI-SDR and WER for all six applicable recipes. These comparisons measure speech quality. Applying the solver bounds would additionally require control of the learned fields along trajectories.

\begin{table}[!htbp]
\centering\small
\caption{Complementary intelligibility and DNSMOS P.835 scores at four Euler NFE (mean $\pm$ sample SD over three seeds). Higher is better. Noisy and clean are fixed baselines. DNSMOS is a predicted score, not a listening test.}
\label{tab:speechaux}
\begin{adjustbox}{max width=\linewidth}
\begin{tabular}{@{}lrrrrrrrrrr@{}}\toprule
&\multicolumn{5}{c}{VoiceBank+DEMAND}&\multicolumn{5}{c}{DNS (no reverb)}\\
\cmidrule(lr){2-6}\cmidrule(lr){7-11}
Recipe & STOI & ESTOI & OVRL & SIG & BAK & STOI & ESTOI & OVRL & SIG & BAK\\\midrule
Noisy & $0.921$ & $0.787$ & $2.698$ & $3.348$ & $3.126$ & $0.915$ & $0.810$ & $2.484$ & $3.392$ & $2.621$\\
Clean & $1.000$ & $1.000$ & $3.220$ & $3.511$ & $4.036$ & $1.000$ & $1.000$ & $3.277$ & $3.563$ & $4.038$\\
\midrule
Linear & $0.891\pm0.004$ & $0.759\pm0.007$ & $2.733\pm0.013$ & $3.188\pm0.005$ & $3.546\pm0.024$ & $0.876\pm0.002$ & $0.753\pm0.005$ & $2.629\pm0.022$ & $3.235\pm0.009$ & $3.238\pm0.050$\\
Sum2 & $0.892\pm0.004$ & $0.760\pm0.007$ & $2.733\pm0.007$ & $3.192\pm0.008$ & $3.540\pm0.004$ & $0.876\pm0.003$ & $0.753\pm0.006$ & $2.628\pm0.013$ & $3.233\pm0.013$ & $3.239\pm0.044$\\
Sum3 & $0.891\pm0.003$ & $0.758\pm0.005$ & $2.728\pm0.004$ & $3.182\pm0.012$ & $3.546\pm0.013$ & $0.876\pm0.002$ & $0.752\pm0.005$ & $2.624\pm0.014$ & $3.226\pm0.003$ & $3.243\pm0.028$\\
ObsAffine & $0.898\pm0.002$ & $0.772\pm0.004$ & $2.764\pm0.021$ & $3.193\pm0.008$ & $3.611\pm0.035$ & $0.882\pm0.003$ & $0.765\pm0.005$ & $2.673\pm0.022$ & $3.251\pm0.012$ & $3.311\pm0.035$\\
StateAffine & $0.900\pm0.001$ & $0.777\pm0.002$ & $2.786\pm0.007$ & $3.208\pm0.005$ & $3.637\pm0.026$ & $0.886\pm0.001$ & $0.772\pm0.001$ & $2.711\pm0.006$ & $3.267\pm0.006$ & $3.373\pm0.006$\\
DualAffine & $0.903\pm0.001$ & $0.783\pm0.001$ & $2.805\pm0.015$ & $3.221\pm0.021$ & $3.660\pm0.026$ & $0.890\pm0.001$ & $0.781\pm0.001$ & $2.732\pm0.010$ & $3.290\pm0.012$ & $3.382\pm0.009$\\
LearnedAffine & $0.891\pm0.003$ & $0.757\pm0.005$ & $2.725\pm0.015$ & $3.186\pm0.010$ & $3.532\pm0.025$ & $0.875\pm0.003$ & $0.752\pm0.007$ & $2.621\pm0.021$ & $3.238\pm0.008$ & $3.221\pm0.043$\\
GatedAffine & $0.892\pm0.004$ & $0.761\pm0.007$ & $2.736\pm0.015$ & $3.190\pm0.009$ & $3.548\pm0.022$ & $0.877\pm0.002$ & $0.754\pm0.005$ & $2.633\pm0.024$ & $3.240\pm0.008$ & $3.238\pm0.058$\\
PathAffine & $0.894\pm0.002$ & $0.763\pm0.003$ & $2.738\pm0.003$ & $3.190\pm0.009$ & $3.555\pm0.014$ & $0.877\pm0.002$ & $0.755\pm0.003$ & $2.655\pm0.017$ & $3.233\pm0.001$ & $3.300\pm0.036$\\
O-terminal & $0.908\pm0.000$ & $0.793\pm0.000$ & $2.766\pm0.005$ & $3.172\pm0.007$ & $3.653\pm0.024$ & $0.892\pm0.000$ & $0.787\pm0.001$ & $2.692\pm0.021$ & $3.254\pm0.005$ & $3.348\pm0.040$\\
R-local & $0.893\pm0.001$ & $0.761\pm0.002$ & $2.638\pm0.004$ & $3.101\pm0.020$ & $3.487\pm0.031$ & $0.875\pm0.002$ & $0.755\pm0.003$ & $2.585\pm0.010$ & $3.208\pm0.021$ & $3.194\pm0.041$\\
R-Dyn & $0.851\pm0.002$ & $0.674\pm0.002$ & $2.524\pm0.007$ & $2.978\pm0.011$ & $3.456\pm0.019$ & $0.842\pm0.004$ & $0.688\pm0.006$ & $2.444\pm0.032$ & $3.083\pm0.022$ & $3.104\pm0.037$\\
R-Int & $0.850\pm0.010$ & $0.675\pm0.015$ & $2.528\pm0.034$ & $3.001\pm0.052$ & $3.407\pm0.048$ & $0.831\pm0.012$ & $0.674\pm0.017$ & $2.425\pm0.018$ & $3.094\pm0.055$ & $3.028\pm0.050$\\
\bottomrule
\end{tabular}
\end{adjustbox}
\end{table}
\begin{table}[!htbp]
\centering\small
\caption{DNSMOS P.808 and waveform enhancement real-time factor at four Euler NFE. RTF is the measured per-utterance inference-time/duration ratio averaged per seed. Baseline RTF measures input handling. These are implementation-specific timings rather than hardware-normalized FLOPs.}
\label{tab:speechrtf}
\begin{adjustbox}{max width=\linewidth}
\begin{tabular}{@{}lrrrr@{}}\toprule
&\multicolumn{2}{c}{VoiceBank+DEMAND}&\multicolumn{2}{c}{DNS (no reverb)}\\
\cmidrule(lr){2-3}\cmidrule(lr){4-5}
Recipe & P.808 & RTF & P.808 & RTF\\\midrule
Noisy & $3.054$ & $0.0000$ & $3.156$ & $0.0000$\\
Clean & $3.534$ & $0.0000$ & $4.016$ & $0.0000$\\
\midrule
Linear & $3.269\pm0.018$ & $0.0071\pm0.0000$ & $3.478\pm0.018$ & $0.0114\pm0.0000$\\
Sum2 & $3.264\pm0.008$ & $0.0072\pm0.0000$ & $3.475\pm0.013$ & $0.0114\pm0.0000$\\
Sum3 & $3.264\pm0.007$ & $0.0072\pm0.0000$ & $3.474\pm0.014$ & $0.0115\pm0.0000$\\
ObsAffine & $3.304\pm0.011$ & $0.0072\pm0.0000$ & $3.532\pm0.013$ & $0.0115\pm0.0000$\\
StateAffine & $3.323\pm0.010$ & $0.0072\pm0.0000$ & $3.544\pm0.008$ & $0.0114\pm0.0000$\\
DualAffine & $3.329\pm0.009$ & $0.0072\pm0.0000$ & $3.560\pm0.014$ & $0.0114\pm0.0000$\\
LearnedAffine & $3.261\pm0.013$ & $0.0072\pm0.0000$ & $3.469\pm0.021$ & $0.0114\pm0.0000$\\
GatedAffine & $3.270\pm0.020$ & $0.0072\pm0.0000$ & $3.480\pm0.024$ & $0.0114\pm0.0000$\\
PathAffine & $3.286\pm0.006$ & $0.0072\pm0.0000$ & $3.501\pm0.012$ & $0.0114\pm0.0000$\\
O-terminal & $3.320\pm0.005$ & $0.0072\pm0.0000$ & $3.546\pm0.012$ & $0.0114\pm0.0000$\\
R-local & $3.257\pm0.005$ & $0.0072\pm0.0000$ & $3.479\pm0.017$ & $0.0114\pm0.0000$\\
R-Dyn & $3.104\pm0.017$ & $0.0072\pm0.0000$ & $3.306\pm0.007$ & $0.0114\pm0.0000$\\
R-Int & $3.126\pm0.032$ & $0.0072\pm0.0000$ & $3.326\pm0.022$ & $0.0114\pm0.0000$\\
\bottomrule
\end{tabular}
\end{adjustbox}
\end{table}
\begin{table}[!htbp]
\centering\small
\caption{SI-SDR (dB) on VoiceBank+DEMAND, uniform Euler at each NFE (mean $\pm$ sample SD over three seeds). The noisy baseline is fixed and repeated for reference.}
\label{tab:speech_voicebank_si_sdr_db}
\begin{adjustbox}{max width=\linewidth}
\begin{tabular}{@{}lrrrrr@{}}\toprule
Recipe & 1 & 2 & 4 & 8 & 16\\\midrule
Noisy & $8.45$ & $8.45$ & $8.45$ & $8.45$ & $8.45$\\\midrule
Linear & $14.41\pm0.20$ & $15.71\pm0.10$ & $15.29\pm0.06$ & $14.73\pm0.04$ & $14.28\pm0.04$\\
Sum2 & $14.49\pm0.09$ & $15.73\pm0.19$ & $15.27\pm0.11$ & $14.71\pm0.09$ & $14.25\pm0.07$\\
Sum3 & $14.39\pm0.12$ & $15.70\pm0.06$ & $15.28\pm0.04$ & $14.71\pm0.04$ & $14.26\pm0.05$\\
ObsAffine & $14.38\pm0.34$ & $15.70\pm0.10$ & $15.14\pm0.16$ & $14.60\pm0.16$ & $14.21\pm0.16$\\
StateAffine & $15.11\pm0.13$ & $16.19\pm0.08$ & $15.75\pm0.03$ & $15.24\pm0.04$ & $14.83\pm0.07$\\
DualAffine & $15.47\pm0.15$ & $16.30\pm0.09$ & $15.83\pm0.08$ & $15.38\pm0.09$ & $15.06\pm0.09$\\
LearnedAffine & $14.36\pm0.09$ & $15.72\pm0.10$ & $15.26\pm0.04$ & $14.71\pm0.01$ & $14.26\pm0.01$\\
GatedAffine & $14.52\pm0.12$ & $15.72\pm0.11$ & $15.31\pm0.06$ & $14.77\pm0.05$ & $14.34\pm0.04$\\
PathAffine & $14.16\pm0.04$ & $15.66\pm0.10$ & $15.35\pm0.12$ & $14.86\pm0.16$ & $14.43\pm0.18$\\
O-terminal & $15.25\pm0.33$ & $16.34\pm0.12$ & $15.90\pm0.05$ & $15.33\pm0.04$ & $14.90\pm0.02$\\
R-local & $10.48\pm0.11$ & $12.96\pm0.31$ & $13.26\pm0.17$ & $12.98\pm0.12$ & $12.62\pm0.14$\\
R-Dyn & $8.06\pm0.66$ & $9.86\pm0.33$ & $10.34\pm0.11$ & $10.34\pm0.15$ & $10.10\pm0.19$\\
R-Int & $8.60\pm0.55$ & $9.79\pm0.62$ & $9.94\pm0.55$ & $9.68\pm0.61$ & $8.99\pm0.60$\\
\bottomrule
\end{tabular}
\end{adjustbox}
\end{table}
\begin{table}[!htbp]
\centering\small
\caption{PESQ-WB on VoiceBank+DEMAND, uniform Euler at each NFE (mean $\pm$ sample SD over three seeds). The noisy baseline is fixed and repeated for reference.}
\label{tab:speech_voicebank_pesq_wb}
\begin{adjustbox}{max width=\linewidth}
\begin{tabular}{@{}lrrrrr@{}}\toprule
Recipe & 1 & 2 & 4 & 8 & 16\\\midrule
Noisy & $1.97$ & $1.97$ & $1.97$ & $1.97$ & $1.97$\\\midrule
Linear & $2.18\pm0.03$ & $2.12\pm0.03$ & $2.03\pm0.02$ & $1.99\pm0.01$ & $1.97\pm0.01$\\
Sum2 & $2.17\pm0.03$ & $2.12\pm0.03$ & $2.04\pm0.03$ & $2.00\pm0.02$ & $1.97\pm0.01$\\
Sum3 & $2.17\pm0.03$ & $2.13\pm0.01$ & $2.03\pm0.00$ & $1.99\pm0.00$ & $1.97\pm0.00$\\
ObsAffine & $2.21\pm0.03$ & $2.17\pm0.02$ & $2.09\pm0.01$ & $2.05\pm0.01$ & $2.03\pm0.01$\\
StateAffine & $2.27\pm0.03$ & $2.18\pm0.02$ & $2.10\pm0.02$ & $2.05\pm0.01$ & $2.02\pm0.01$\\
DualAffine & $2.31\pm0.03$ & $2.21\pm0.03$ & $2.12\pm0.01$ & $2.08\pm0.01$ & $2.06\pm0.00$\\
LearnedAffine & $2.17\pm0.04$ & $2.12\pm0.03$ & $2.03\pm0.02$ & $1.99\pm0.01$ & $1.97\pm0.01$\\
GatedAffine & $2.17\pm0.05$ & $2.12\pm0.03$ & $2.04\pm0.02$ & $2.00\pm0.00$ & $1.98\pm0.01$\\
PathAffine & $2.20\pm0.01$ & $2.15\pm0.01$ & $2.07\pm0.02$ & $2.02\pm0.03$ & $1.99\pm0.03$\\
O-terminal & $2.25\pm0.06$ & $2.30\pm0.01$ & $2.22\pm0.01$ & $2.17\pm0.02$ & $2.14\pm0.02$\\
R-local & $1.87\pm0.03$ & $2.07\pm0.01$ & $2.05\pm0.00$ & $2.04\pm0.02$ & $2.02\pm0.02$\\
R-Dyn & $1.79\pm0.10$ & $1.79\pm0.01$ & $1.72\pm0.04$ & $1.66\pm0.05$ & $1.63\pm0.04$\\
R-Int & $1.46\pm0.07$ & $1.77\pm0.08$ & $1.73\pm0.08$ & $1.70\pm0.09$ & $1.67\pm0.09$\\
\bottomrule
\end{tabular}
\end{adjustbox}
\end{table}
\begin{table}[!htbp]
\centering\small
\caption{Corpus WER (\%) on VoiceBank+DEMAND, uniform Euler at each NFE (mean $\pm$ sample SD over three seeds). The noisy baseline is fixed and repeated for reference.}
\label{tab:speech_voicebank_wer}
\begin{adjustbox}{max width=\linewidth}
\begin{tabular}{@{}lrrrrr@{}}\toprule
Recipe & 1 & 2 & 4 & 8 & 16\\\midrule
Noisy & $3.78$ & $3.78$ & $3.78$ & $3.78$ & $3.78$\\\midrule
Linear & $5.45\pm0.26$ & $6.88\pm0.36$ & $8.16\pm0.50$ & $8.66\pm0.55$ & $9.10\pm0.75$\\
Sum2 & $5.35\pm0.45$ & $6.82\pm0.45$ & $8.05\pm0.63$ & $8.79\pm0.83$ & $9.07\pm0.78$\\
Sum3 & $5.40\pm0.38$ & $6.77\pm0.24$ & $8.07\pm0.47$ & $8.64\pm0.54$ & $9.15\pm0.60$\\
ObsAffine & $5.01\pm0.09$ & $6.01\pm0.10$ & $7.29\pm0.23$ & $7.93\pm0.07$ & $8.12\pm0.25$\\
StateAffine & $4.86\pm0.15$ & $6.11\pm0.19$ & $7.29\pm0.01$ & $7.67\pm0.19$ & $8.01\pm0.31$\\
DualAffine & $4.80\pm0.15$ & $5.79\pm0.23$ & $6.72\pm0.09$ & $7.05\pm0.20$ & $7.38\pm0.32$\\
LearnedAffine & $5.60\pm0.10$ & $6.90\pm0.29$ & $8.02\pm0.39$ & $8.69\pm0.66$ & $8.97\pm0.77$\\
GatedAffine & $5.52\pm0.55$ & $6.67\pm0.57$ & $8.06\pm0.45$ & $8.69\pm0.54$ & $9.02\pm0.50$\\
PathAffine & $4.79\pm0.37$ & $6.20\pm0.13$ & $7.57\pm0.07$ & $8.23\pm0.23$ & $8.62\pm0.29$\\
O-terminal & $4.42\pm0.21$ & $5.11\pm0.18$ & $6.02\pm0.08$ & $6.38\pm0.30$ & $6.67\pm0.27$\\
R-local & $6.49\pm0.23$ & $6.29\pm0.04$ & $7.07\pm0.32$ & $7.62\pm0.25$ & $7.88\pm0.33$\\
R-Dyn & $7.26\pm1.35$ & $7.77\pm0.61$ & $8.93\pm0.88$ & $10.28\pm0.85$ & $10.78\pm0.97$\\
R-Int & $7.58\pm0.56$ & $8.12\pm1.34$ & $10.45\pm1.77$ & $11.76\pm2.00$ & $12.56\pm1.97$\\
\bottomrule
\end{tabular}
\end{adjustbox}
\end{table}
\begin{table}[!htbp]
\centering\small
\caption{SI-SDR (dB) on DNS (no reverb), uniform Euler at each NFE (mean $\pm$ sample SD over three seeds). The noisy baseline is fixed and repeated for reference.}
\label{tab:speech_dns_no_reverb_si_sdr_db}
\begin{adjustbox}{max width=\linewidth}
\begin{tabular}{@{}lrrrrr@{}}\toprule
Recipe & 1 & 2 & 4 & 8 & 16\\\midrule
Noisy & $9.23$ & $9.23$ & $9.23$ & $9.23$ & $9.23$\\\midrule
Linear & $10.03\pm0.14$ & $10.58\pm0.08$ & $10.19\pm0.07$ & $9.82\pm0.04$ & $9.56\pm0.03$\\
Sum2 & $10.04\pm0.13$ & $10.56\pm0.19$ & $10.17\pm0.13$ & $9.81\pm0.10$ & $9.55\pm0.07$\\
Sum3 & $10.03\pm0.02$ & $10.57\pm0.05$ & $10.17\pm0.01$ & $9.78\pm0.01$ & $9.51\pm0.03$\\
ObsAffine & $10.15\pm0.28$ & $10.73\pm0.14$ & $10.26\pm0.12$ & $9.89\pm0.11$ & $9.62\pm0.11$\\
StateAffine & $10.48\pm0.04$ & $11.02\pm0.04$ & $10.66\pm0.04$ & $10.33\pm0.05$ & $10.08\pm0.04$\\
DualAffine & $10.82\pm0.03$ & $11.21\pm0.01$ & $10.86\pm0.04$ & $10.56\pm0.05$ & $10.34\pm0.05$\\
LearnedAffine & $9.99\pm0.18$ & $10.54\pm0.20$ & $10.13\pm0.15$ & $9.76\pm0.15$ & $9.50\pm0.15$\\
GatedAffine & $10.10\pm0.18$ & $10.58\pm0.14$ & $10.19\pm0.10$ & $9.82\pm0.06$ & $9.57\pm0.05$\\
PathAffine & $9.97\pm0.14$ & $10.59\pm0.10$ & $10.25\pm0.10$ & $9.91\pm0.11$ & $9.66\pm0.13$\\
O-terminal & $10.93\pm0.06$ & $11.50\pm0.02$ & $11.06\pm0.07$ & $10.66\pm0.07$ & $10.39\pm0.06$\\
R-local & $7.82\pm0.08$ & $9.40\pm0.12$ & $9.40\pm0.05$ & $9.18\pm0.02$ & $8.95\pm0.02$\\
R-Dyn & $6.16\pm0.62$ & $7.40\pm0.38$ & $7.66\pm0.26$ & $7.60\pm0.22$ & $7.42\pm0.20$\\
R-Int & $6.53\pm0.49$ & $7.09\pm0.46$ & $7.11\pm0.36$ & $6.86\pm0.29$ & $6.36\pm0.26$\\
\bottomrule
\end{tabular}
\end{adjustbox}
\end{table}
\begin{table}[!htbp]
\centering\small
\caption{PESQ-WB on DNS (no reverb), uniform Euler at each NFE (mean $\pm$ sample SD over three seeds). The noisy baseline is fixed and repeated for reference.}
\label{tab:speech_dns_no_reverb_pesq_wb}
\begin{adjustbox}{max width=\linewidth}
\begin{tabular}{@{}lrrrrr@{}}\toprule
Recipe & 1 & 2 & 4 & 8 & 16\\\midrule
Noisy & $1.58$ & $1.58$ & $1.58$ & $1.58$ & $1.58$\\\midrule
Linear & $1.67\pm0.01$ & $1.54\pm0.03$ & $1.49\pm0.02$ & $1.48\pm0.01$ & $1.48\pm0.01$\\
Sum2 & $1.66\pm0.03$ & $1.54\pm0.03$ & $1.49\pm0.03$ & $1.48\pm0.02$ & $1.49\pm0.02$\\
Sum3 & $1.66\pm0.01$ & $1.54\pm0.01$ & $1.49\pm0.01$ & $1.48\pm0.01$ & $1.48\pm0.01$\\
ObsAffine & $1.69\pm0.03$ & $1.58\pm0.01$ & $1.54\pm0.01$ & $1.52\pm0.01$ & $1.52\pm0.01$\\
StateAffine & $1.70\pm0.02$ & $1.59\pm0.01$ & $1.55\pm0.01$ & $1.54\pm0.01$ & $1.53\pm0.01$\\
DualAffine & $1.71\pm0.04$ & $1.61\pm0.02$ & $1.58\pm0.01$ & $1.57\pm0.00$ & $1.57\pm0.00$\\
LearnedAffine & $1.66\pm0.03$ & $1.54\pm0.03$ & $1.49\pm0.02$ & $1.48\pm0.02$ & $1.48\pm0.02$\\
GatedAffine & $1.66\pm0.01$ & $1.54\pm0.02$ & $1.50\pm0.02$ & $1.49\pm0.01$ & $1.49\pm0.01$\\
PathAffine & $1.70\pm0.02$ & $1.56\pm0.01$ & $1.50\pm0.01$ & $1.49\pm0.01$ & $1.49\pm0.01$\\
O-terminal & $1.80\pm0.02$ & $1.72\pm0.01$ & $1.65\pm0.00$ & $1.63\pm0.00$ & $1.62\pm0.01$\\
R-local & $1.57\pm0.02$ & $1.57\pm0.02$ & $1.54\pm0.02$ & $1.53\pm0.02$ & $1.53\pm0.01$\\
R-Dyn & $1.51\pm0.07$ & $1.43\pm0.02$ & $1.37\pm0.01$ & $1.33\pm0.02$ & $1.32\pm0.01$\\
R-Int & $1.31\pm0.04$ & $1.41\pm0.05$ & $1.35\pm0.05$ & $1.33\pm0.04$ & $1.33\pm0.04$\\
\bottomrule
\end{tabular}
\end{adjustbox}
\end{table}
\begin{table}[!htbp]
\centering\small
\caption{Corpus WER (\%) on DNS (no reverb), uniform Euler at each NFE (mean $\pm$ sample SD over three seeds). The noisy baseline is fixed and repeated for reference.}
\label{tab:speech_dns_no_reverb_wer}
\begin{adjustbox}{max width=\linewidth}
\begin{tabular}{@{}lrrrrr@{}}\toprule
Recipe & 1 & 2 & 4 & 8 & 16\\\midrule
Noisy & $7.04$ & $7.04$ & $7.04$ & $7.04$ & $7.04$\\\midrule
Linear & $9.90\pm0.99$ & $12.23\pm0.66$ & $14.69\pm0.84$ & $15.90\pm0.34$ & $16.77\pm0.35$\\
Sum2 & $9.78\pm0.71$ & $12.85\pm0.52$ & $14.65\pm0.47$ & $15.89\pm0.26$ & $16.45\pm0.61$\\
Sum3 & $10.06\pm0.65$ & $12.50\pm0.76$ & $15.01\pm0.56$ & $15.63\pm0.42$ & $16.18\pm0.21$\\
ObsAffine & $9.57\pm0.73$ & $11.27\pm0.24$ & $13.48\pm0.64$ & $14.89\pm0.69$ & $15.95\pm0.38$\\
StateAffine & $9.21\pm0.40$ & $12.00\pm0.06$ & $13.96\pm0.46$ & $15.28\pm0.66$ & $15.94\pm0.19$\\
DualAffine & $9.54\pm0.38$ & $11.46\pm0.27$ & $12.98\pm0.14$ & $13.86\pm0.27$ & $14.28\pm0.50$\\
LearnedAffine & $9.91\pm0.64$ & $12.60\pm0.46$ & $14.92\pm0.48$ & $15.50\pm0.25$ & $16.53\pm0.39$\\
GatedAffine & $10.00\pm1.10$ & $12.60\pm0.71$ & $14.40\pm0.45$ & $15.46\pm0.35$ & $16.14\pm0.42$\\
PathAffine & $8.59\pm0.48$ & $12.22\pm0.49$ & $13.67\pm0.34$ & $15.70\pm0.40$ & $16.23\pm0.34$\\
O-terminal & $8.71\pm0.30$ & $10.79\pm0.35$ & $12.33\pm0.28$ & $13.84\pm0.41$ & $13.67\pm0.42$\\
R-local & $10.71\pm0.42$ & $11.79\pm0.73$ & $13.51\pm0.67$ & $14.14\pm0.97$ & $14.11\pm0.98$\\
R-Dyn & $10.80\pm1.17$ & $12.90\pm0.92$ & $13.29\pm1.07$ & $14.51\pm1.31$ & $15.36\pm1.01$\\
R-Int & $11.44\pm0.50$ & $13.49\pm2.19$ & $16.13\pm2.06$ & $17.58\pm2.14$ & $17.59\pm2.02$\\
\bottomrule
\end{tabular}
\end{adjustbox}
\end{table}
\begin{table}[!htbp]
\centering\small
\caption{SI-SDR (dB) on VoiceBank+DEMAND at four velocity NFE for the six explicit-state-multiplier recipes (mean $\pm$ sample SD across three seeds). Safe uses the listed $\rho$.}
\label{tab:speech_solver_voicebank_si_sdr_db}
\begin{adjustbox}{max width=\linewidth}
\begin{tabular}{@{}lrrrrrrr@{}}\toprule
Recipe & Euler & Midpoint & Exp & Safe 2 & Safe .5 & Safe 1 & Safe 3\\\midrule
StateAffine & $15.75\pm0.03$ & $14.39\pm0.08$ & $13.90\pm0.10$ & $13.90\pm0.10$ & $14.15\pm0.09$ & $13.90\pm0.10$ & $13.90\pm0.10$\\
DualAffine & $15.83\pm0.08$ & $14.57\pm0.09$ & $12.74\pm0.09$ & $12.74\pm0.09$ & $14.00\pm0.15$ & $12.75\pm0.10$ & $12.74\pm0.09$\\
PathAffine & $15.35\pm0.12$ & $13.91\pm0.13$ & $15.10\pm0.10$ & $15.10\pm0.10$ & $15.10\pm0.10$ & $15.10\pm0.10$ & $15.10\pm0.10$\\
R-local & $13.26\pm0.17$ & $11.74\pm0.31$ & $11.84\pm0.35$ & $11.84\pm0.35$ & $12.04\pm0.38$ & $11.85\pm0.36$ & $11.84\pm0.35$\\
R-Dyn & $10.34\pm0.11$ & $9.52\pm0.06$ & $9.41\pm0.24$ & $9.41\pm0.24$ & $9.91\pm0.26$ & $9.41\pm0.24$ & $9.41\pm0.24$\\
R-Int & $9.94\pm0.55$ & $9.41\pm0.47$ & $9.86\pm0.54$ & $9.86\pm0.54$ & $9.86\pm0.54$ & $9.86\pm0.54$ & $9.86\pm0.54$\\
\bottomrule
\end{tabular}
\end{adjustbox}
\end{table}
\begin{table}[!htbp]
\centering\small
\caption{Corpus WER (\%) on VoiceBank+DEMAND at four velocity NFE for the six explicit-state-multiplier recipes (mean $\pm$ sample SD across three seeds). Safe uses the listed $\rho$.}
\label{tab:speech_solver_voicebank_wer}
\begin{adjustbox}{max width=\linewidth}
\begin{tabular}{@{}lrrrrrrr@{}}\toprule
Recipe & Euler & Midpoint & Exp & Safe 2 & Safe .5 & Safe 1 & Safe 3\\\midrule
StateAffine & $7.29\pm0.01$ & $7.92\pm0.12$ & $6.54\pm0.07$ & $6.54\pm0.07$ & $6.89\pm0.11$ & $6.54\pm0.05$ & $6.54\pm0.07$\\
DualAffine & $6.72\pm0.09$ & $7.43\pm0.25$ & $7.04\pm0.12$ & $7.04\pm0.12$ & $6.48\pm0.05$ & $7.02\pm0.12$ & $7.04\pm0.12$\\
PathAffine & $7.57\pm0.07$ & $9.00\pm0.26$ & $7.41\pm0.16$ & $7.41\pm0.16$ & $7.41\pm0.16$ & $7.41\pm0.16$ & $7.41\pm0.16$\\
R-local & $7.07\pm0.32$ & $8.05\pm0.25$ & $7.84\pm0.44$ & $7.84\pm0.44$ & $7.56\pm0.41$ & $7.80\pm0.49$ & $7.84\pm0.44$\\
R-Dyn & $8.93\pm0.88$ & $10.55\pm0.65$ & $13.23\pm1.67$ & $13.23\pm1.67$ & $11.18\pm0.40$ & $13.20\pm1.66$ & $13.23\pm1.67$\\
R-Int & $10.45\pm1.77$ & $12.98\pm1.36$ & $10.72\pm1.67$ & $10.72\pm1.67$ & $10.73\pm1.69$ & $10.72\pm1.67$ & $10.72\pm1.67$\\
\bottomrule
\end{tabular}
\end{adjustbox}
\end{table}
\begin{table}[!htbp]
\centering\small
\caption{SI-SDR (dB) on DNS (no reverb) at four velocity NFE for the six explicit-state-multiplier recipes (mean $\pm$ sample SD across three seeds). Safe uses the listed $\rho$.}
\label{tab:speech_solver_dns_no_reverb_si_sdr_db}
\begin{adjustbox}{max width=\linewidth}
\begin{tabular}{@{}lrrrrrrr@{}}\toprule
Recipe & Euler & Midpoint & Exp & Safe 2 & Safe .5 & Safe 1 & Safe 3\\\midrule
StateAffine & $10.66\pm0.04$ & $9.86\pm0.04$ & $9.84\pm0.07$ & $9.84\pm0.07$ & $9.95\pm0.05$ & $9.84\pm0.07$ & $9.84\pm0.07$\\
DualAffine & $10.86\pm0.04$ & $10.08\pm0.06$ & $9.13\pm0.06$ & $9.13\pm0.06$ & $9.93\pm0.10$ & $9.13\pm0.06$ & $9.13\pm0.06$\\
PathAffine & $10.25\pm0.10$ & $9.38\pm0.09$ & $10.22\pm0.09$ & $10.22\pm0.09$ & $10.22\pm0.09$ & $10.22\pm0.09$ & $10.22\pm0.09$\\
R-local & $9.40\pm0.05$ & $8.36\pm0.14$ & $8.53\pm0.19$ & $8.53\pm0.19$ & $8.65\pm0.20$ & $8.54\pm0.19$ & $8.53\pm0.19$\\
R-Dyn & $7.66\pm0.26$ & $7.06\pm0.19$ & $6.96\pm0.30$ & $6.96\pm0.30$ & $7.35\pm0.32$ & $6.96\pm0.30$ & $6.96\pm0.30$\\
R-Int & $7.11\pm0.36$ & $6.70\pm0.28$ & $7.06\pm0.35$ & $7.06\pm0.35$ & $7.06\pm0.35$ & $7.06\pm0.35$ & $7.06\pm0.35$\\
\bottomrule
\end{tabular}
\end{adjustbox}
\end{table}
\begin{table}[!htbp]
\centering\small
\caption{Corpus WER (\%) on DNS (no reverb) at four velocity NFE for the six explicit-state-multiplier recipes (mean $\pm$ sample SD across three seeds). Safe uses the listed $\rho$.}
\label{tab:speech_solver_dns_no_reverb_wer}
\begin{adjustbox}{max width=\linewidth}
\begin{tabular}{@{}lrrrrrrr@{}}\toprule
Recipe & Euler & Midpoint & Exp & Safe 2 & Safe .5 & Safe 1 & Safe 3\\\midrule
StateAffine & $13.96\pm0.46$ & $15.93\pm0.39$ & $12.14\pm0.22$ & $12.14\pm0.22$ & $12.71\pm0.34$ & $12.12\pm0.21$ & $12.14\pm0.22$\\
DualAffine & $12.98\pm0.14$ & $14.65\pm0.57$ & $12.17\pm0.18$ & $12.17\pm0.18$ & $11.31\pm0.19$ & $12.12\pm0.20$ & $12.17\pm0.18$\\
PathAffine & $13.67\pm0.34$ & $16.90\pm0.41$ & $13.26\pm0.08$ & $13.26\pm0.08$ & $13.26\pm0.08$ & $13.26\pm0.08$ & $13.26\pm0.08$\\
R-local & $13.51\pm0.67$ & $14.79\pm0.73$ & $13.73\pm0.39$ & $13.73\pm0.39$ & $13.38\pm0.44$ & $13.77\pm0.41$ & $13.73\pm0.39$\\
R-Dyn & $13.29\pm1.07$ & $14.56\pm1.06$ & $15.23\pm0.72$ & $15.23\pm0.72$ & $14.30\pm0.63$ & $15.35\pm0.77$ & $15.23\pm0.72$\\
R-Int & $16.13\pm2.06$ & $18.44\pm1.39$ & $16.47\pm1.97$ & $16.47\pm1.97$ & $16.46\pm2.00$ & $16.47\pm1.97$ & $16.47\pm1.97$\\
\bottomrule
\end{tabular}
\end{adjustbox}
\end{table}
\FloatBarrier
\section{Mechanistic investigations and targeted ablations}\label{app:mechanisms}
\subsection{Frozen native features and branch geometry}\label{sec:nativegeometry}
\begin{figure}[!htbp]
\centering\includegraphics[width=\linewidth]{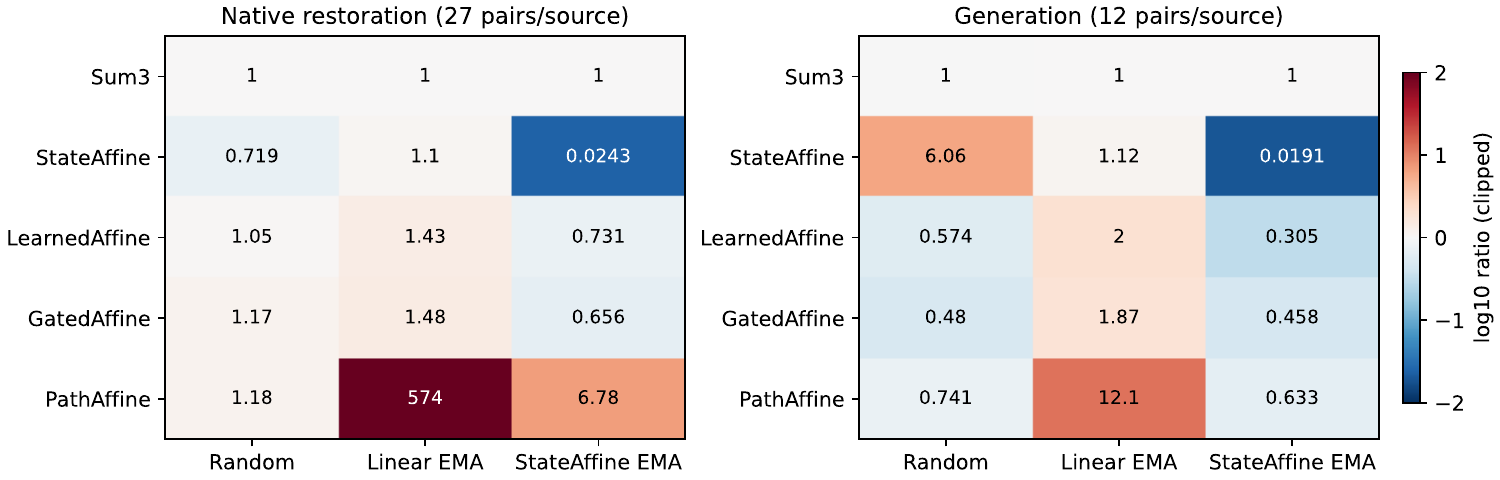}
\caption{Frozen-feature transfer: median matched test-MSE ratio to a refitted Linear head on the same trunk. Native restoration (27 task--seed cells) and generation (12 cells). The absolute reference error differs across trunks. Full results and sensitivity to the singular-value cutoff: Appendix~\ref{app:trainedfrozenextra}.}\label{fig:main_frozen}
\end{figure}

\begin{figure}[!htbp]
\centering\includegraphics[width=\linewidth]{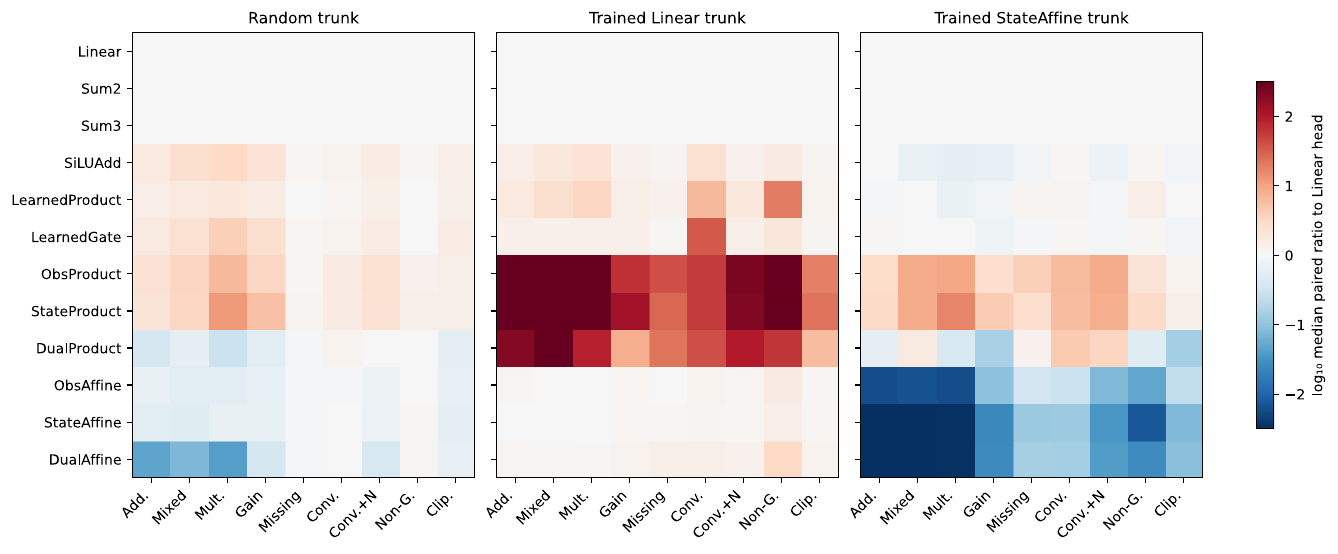}
\caption{Synthetic frozen-trunk head fits: median matched test-MSE ratio to a Linear head on the \emph{same} feature source. Random, learned Linear, and learned StateAffine trunks are kept separate. The features remain fixed. Figure~\ref{fig:main_frozen} compares six interfaces under matched fitting conditions.}\label{fig:nativefrozen}
\end{figure}
\paragraph{Frozen features.} The 12-interface native comparison in Figure~\ref{fig:nativefrozen} uses a relative SVD cutoff of $10^{-9}$ for linear designs and fitting-loss selection over Adam restarts for nonlinear designs. The separate study in Figure~\ref{fig:main_frozen} uses $10^{-4}$ for native and $10^{-8}$ for generative linear designs.  A head's performance cannot be extrapolated across feature sources. On a random trunk DualAffine wins 25/27 restricted head fits relative to Linear (median ratio $.404$). On the trained StateAffine trunk it wins all 27 (median $.0285$), as does StateAffine (median $.0244$). On the trained Linear trunk DualAffine wins none (median $1.239$); StateAffine wins just two (median $1.099$). Linear, Sum2 and Sum3 have indistinguishable minimum-norm least-squares errors up to numerical precision on a shared trunk, as expected from their identical linear span. The improvement of trained DualAffine is not a universal property of an extra head on fixed features. The held-out fits can degrade despite larger design spaces, reflecting the interaction of representation, numerical conditioning and generalization. We use the observed training and test ranks without selecting the fit on the held-out error (Figure~\ref{fig:nativefrozen}).

\paragraph{Transfer to alternative heads on trained features.}
A separate six-interface native study uses identical fit and held-out examples within each task--seed pair, with three trunk sources (random, Linear EMA and StateAffine EMA). Figure~\ref{fig:main_frozen} shows the median paired held-out field-MSE ratio against a refitted Linear head on the \emph{same} trunk. With relative SVD cutoff $10^{-4}$ for the linear-in-head designs, LearnedAffine and GatedAffine lose all 27 native comparisons on the Linear EMA trunk (median ratios $1.428$ and $1.484$), but win 22/27 and 24/27 on the StateAffine EMA trunk (ratios $.731$ and $.656$). The PathAffine head loses all 27 comparisons on each of the three native feature sources; its median ratio on the Linear EMA trunk is $574$. A trunk optimized for the direct velocity need not contain features suitable for cancelling the fixed path-derived state term. This observation is specific to the frozen-feature experiment, not an expressivity lower bound or evidence that the companion interface is universally inferior. Absolute median NMSEs for the refitted Linear head on the two learned trunks are $.00333$ and $.157$, respectively: a large relative gain on StateAffine features does not imply a lower absolute error than on Linear features. Nonlinear heads are fitted with finite Adam restarts rather than a global solver, so these comparisons also include head-optimization error.

\subsection{Frozen-feature transfer and generative diagnostic coverage}\label{app:trainedfrozenextra}
\paragraph{Synthetic protocol.} The six-interface synthetic study contains 81 complete task--seed--feature-source groups (nine laws, three seeds, three trunks). Each group uses 4096 fit samples and 1024 independent held-out samples, with the width-256, depth-four trunk and exact population field. The four linear-in-head interfaces are refitted using coordinatewise double-precision truncated SVD at each of $10^{-6},10^{-4},10^{-3}$. The two nonlinear learned residuals use two 3000-update Adam restarts, selected by training MSE, with minibatches of at most 512 and learning rate $.01$. The feature vectors include a constant. There are $81(4\cdot3+2)=1134$ finite fit records, with the three cutoffs reusing each linear design; this is not 1134 trained backbones. The random, Linear EMA and StateAffine EMA sources all have complete coverage. The 972 fits in the 12-interface comparison use a separate protocol and are not pooled with these records. 
\begin{table}[!htbp]
\centering\small
\caption{Six-interface comparison on frozen synthetic features. Median held-out MSE ratio to the refitted Linear head at fixed relative cutoff $10^{-4}$, with strict improvements out of 27 pairs in parentheses (relative differences within $10^{-10}$ treated as ties). Nonlinear fits use the same finite optimization results at each comparison cutoff.}\label{tab:extrafrozen}
\begin{tabular}{@{}lrrr@{}}\toprule
Head & Random & Linear EMA & StateAffine EMA\\\midrule
Sum3 & 1 (0/27) & 1 (0/27) & 1 (0/27)\\
StateAffine & 0.719 (27/27) & 1.099 (2/27) & 0.02428 (27/27)\\
LearnedAffine & 1.045 (12/27) & 1.428 (0/27) & 0.731 (22/27)\\
GatedAffine & 1.165 (5/27) & 1.484 (0/27) & 0.6564 (24/27)\\
PathAffine & 1.183 (0/27) & 573.9 (0/27) & 6.779 (0/27)\\
\bottomrule\end{tabular}
\end{table}
\paragraph{Cutoff dependence.} On random native trunks, the median effective rank of the direct design falls from 257 to 191 to 81 as the cutoff increases. The corresponding StateAffine design ranks are 514, 357 and 145.5 (median across task--seed probes, after averaging coordinate ranks). With the smallest cutoff, GatedAffine improves on Linear in 4/27 pairs; with the largest cutoff, 18/27. Its own nonlinear fit has not changed: the denominator changes with the cutoff. LearnedAffine goes from 11/27 to 27/27 under the same comparison. This is why we report a fixed comparison and a sensitivity curve rather than choose a cutoff on the held-out error. The truncated additive and direct spans yield the same errors to relative numerical precision (maximum relative discrepancy $8.1\times10^{-14}$). The fixed cutoff tests numerical conditioning and generalization of refits, not the global optimum of the original nonlinear network.
\begin{figure}[!htbp]
\centering\includegraphics[width=\linewidth]{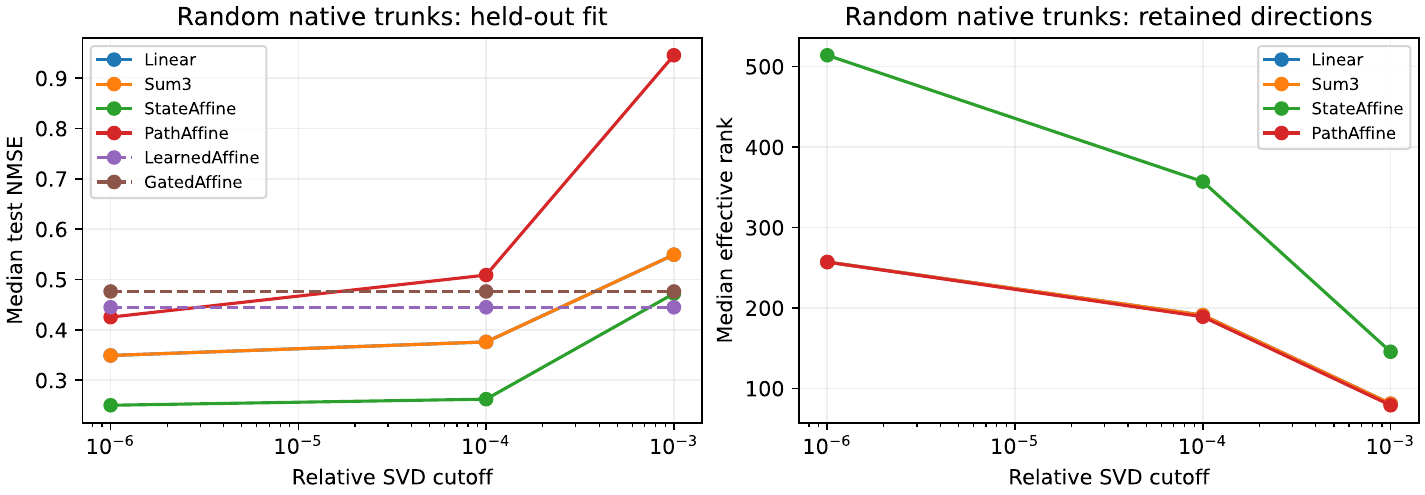}
\caption{Native random-trunk sensitivity to three prespecified relative SVD cutoffs. Left: median held-out NMSE over 27 task--seed pairs, with the nonlinear fits held fixed (dashed). Right: median retained design rank, with Sum3 overlapping Linear. No cutoff is selected by test error.}\label{fig:extrafrozencutoff}
\end{figure}
\paragraph{Generation.} We fit each of 12 interfaces to five feature sources on four tasks with three seeds. All 720 held-out errors are finite. The 288 fits on Linear and StateAffine EMA trunks measure transfer from a trained representation. The other 432 fits use random, polynomial or linear-input features. Each fit uses 1024 training and 2048 held-out draws with the optimization procedures of Appendix~\ref{app:generative}. The SVD sensitivity analysis uses random trunks. Replicated control fits differ by median absolute normalized MSE $1.1\times10^{-16}$ and maximum $.000286$. Bounded-risk and exact-solver values agree to relative tolerance $3\times10^{-11}$ with denominator floored at $10^{-12}$.
\begin{table}[!htbp]
\centering\scriptsize
\caption{Generative refits: median paired held-out MSE ratio to Linear on the same feature source, with strict improvements out of 12 in parentheses (relative tolerance $10^{-10}$). The polynomial and linear-input features are distinct from neural trunks.}\label{tab:genfrozentrained}
\begin{adjustbox}{max width=\linewidth}
\begin{tabular}{@{}lrrrrr@{}}\toprule
Head & Time/condition & Linear input & Random trunk & Linear EMA & StateAffine EMA\\\midrule
Sum2 & 1 (0/12) & 1 (0/12) & 1 (0/12) & 1 (0/12) & 1 (0/12)\\
Sum3 & 1 (0/12) & 1 (0/12) & 1 (0/12) & 1 (0/12) & 1 (0/12)\\
Sum4 & 1 (0/12) & 1 (0/12) & 1 (0/12) & 1 (0/12) & 1 (0/12)\\
SiLUAdd & 1 (4/12) & 0.5278 (12/12) & 0.6143 (11/12) & 1.696 (0/12) & 0.5268 (8/12)\\
LearnedProduct & 1.001 (2/12) & 0.426 (11/12) & 0.688 (11/12) & 90.5 (0/12) & 2.343 (3/12)\\
LearnedGate & 1.002 (1/12) & 0.525 (12/12) & 1.005 (6/12) & 2.918 (0/12) & 0.4659 (9/12)\\
StateProduct & 0.2466 (9/12) & 0.5838 (9/12) & 2.709 (3/12) & 34.84 (0/12) & 0.4724 (9/12)\\
StateAffine & 0.2111 (12/12) & 0.3864 (12/12) & 6.058 (0/12) & 1.122 (2/12) & 0.01912 (12/12)\\
LearnedAffine & 1.001 (2/12) & 0.3872 (12/12) & 0.5739 (11/12) & 2.001 (0/12) & 0.3054 (10/12)\\
GatedAffine & 1.001 (1/12) & 0.3137 (12/12) & 0.48 (12/12) & 1.865 (0/12) & 0.4581 (10/12)\\
PathAffine & 0.3994 (12/12) & 0.387 (12/12) & 0.7407 (12/12) & 12.05 (0/12) & 0.6328 (12/12)\\
\bottomrule\end{tabular}
\end{adjustbox}
\end{table}
\paragraph{Frozen-trunk reversal in generation.}
The generative comparison includes 288 fits of the twelve observation-free interfaces on trained Linear and StateAffine EMA features (Figure~\ref{fig:main_frozen}). LearnedAffine and GatedAffine win 11/12 and 12/12 on random trunks, yet neither wins a single pair on Linear EMA trunks (median ratios $2.001$ and $1.865$). On StateAffine EMA trunks they win 10/12 each (ratios $.305$ and $.458$); the refitted StateAffine head wins 12/12 with ratio $.0191$. PathAffine wins 12/12 on StateAffine EMA features but none on Linear EMA features (ratios $.633$ and $12.05$), unlike its uniformly weaker synthetic frozen fits. GatedAffine beats LearnedAffine on 11/12 random-trunk comparisons, but only 3/12 StateAffine-trunk comparisons. The median absolute NMSE of the refitted Linear head is $.00105$ on Linear EMA features versus $.0536$ on StateAffine EMA features. These reversals corroborate feature dependence across domains and qualify the favorable end-to-end learned-residual results: fixing a trained trunk changes the problem, and the relative ratios do not identify the best absolute field error or the globally optimized nonlinear head. Additive refits again share the same linear span, with relative errors agreeing to about $5.3\times10^{-12}$. The generative head fits are complete, but the trained-network geometry report covers only three Gaussian-mixture Linear checkpoints; no comparative generative NTK, cancellation or Jacobian conclusion is drawn from this partial report (Appendix~\ref{app:trainedfrozenextra}).

\paragraph{Scope of diagnostics.} Full-network geometry is available for the three Linear fits on the two-component mixture. They cannot establish differences across interfaces or tasks.
\begin{table}[!htbp]
\centering\small
\caption{Available full-network generative geometry: Gaussian-mixture Linear only. Means and sample SD over three seeds, raw-parameter diagnostic probe. These are descriptive baseline measurements, not comparative results.}\label{tab:partialgendiag}
\begin{tabular}{@{}lr@{}}\toprule
Metric & Mean $\pm$ SD\\\midrule
Population-field MSE & $0.0035502\pm 0.000895$\\
Sampled half-squared loss & $0.63571\pm 0.00449$\\
Parameter gradient norm & $0.54193\pm 0.0166$\\
Trunk gradient norm & $0.33443\pm 0.016$\\
Branch-output gradient norm & $0.070473\pm 0.000249$\\
Largest sampled NTK eigenvalue & $128.05\pm 58.9$\\
Sampled NTK rank & $8\pm 0$\\
Sampled NTK condition number & $15.618\pm 4.39$\\
Full branch energy & $1.5571\pm 0.0573$\\
Cancellation ratio & $1\pm 0$\\
Mean Jacobian Frobenius norm & $1.5043\pm 0.0157$\\
Mean Jacobian spectral norm & $1.2332\pm 0.0102$\\
Mean squared material acceleration & $10.567\pm 0.195$\\
\bottomrule\end{tabular}
\end{table}

\subsection{Branch interactions, capacity and numerical dynamics}\label{sec:branchcontrols}
\begin{figure}[!htbp]
\centering\includegraphics[width=\linewidth]{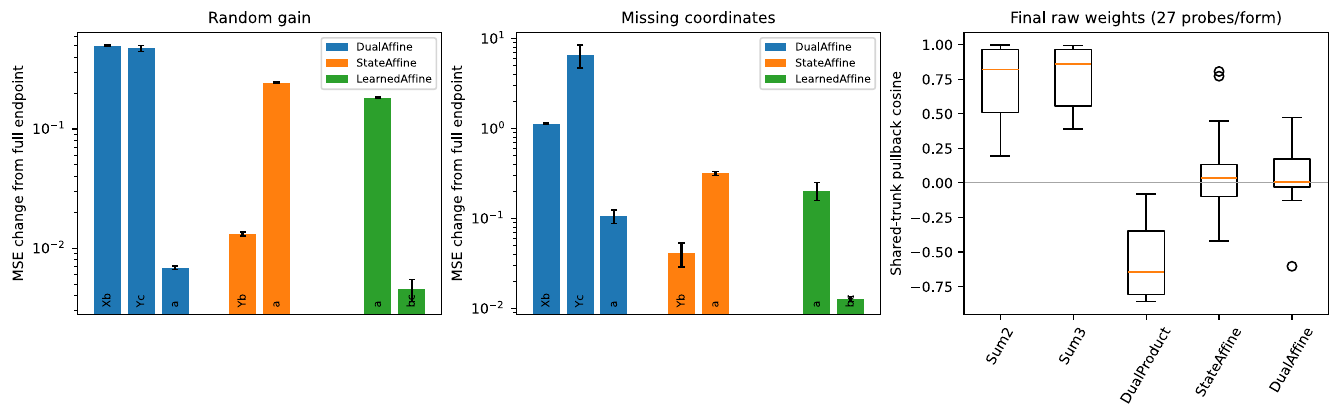}
\caption{Synthetic branch interventions and shared-trunk gradient geometry. Left/middle: three-seed mean and SD of squared change from the full eight-Euler endpoint after setting the named branch to zero (not target-error degradation). Right: distribution across 27 task--seed cells of final raw-parameter gradient pullback cosines for heads 0 and 1. Suppression reveals functional dependence at fixed weights; it is not retrained ablation evidence.}\label{fig:nativebranch}
\end{figure}

We measure how the trained branches cooperate by removing individual terms at fixed weights and by measuring the shared-trunk gradient pullbacks, sampled kernels and state derivatives (Figure~\ref{fig:nativebranch}).

\paragraph{Functional allocation and cancellation.} On random gain, DualAffine's additive-branch removal changes the endpoint by MSE $.00690$, versus $.49975$ and $.47230$ for observation- and state-mediated terms. On erasures these changes are $.10651$, $1.14063$, and $6.60952$. Its observation and state branch energies are $34.96$ and $36.12$ on erasures, even though Linear's total output energy is $.4240$ on the same probes. The large opposing terms (Table~\ref{tab:nativegeo} and the exported branch records) illustrate why a small aggregate field need not imply a small allocation burden. StateAffine is more additive-dependent in these two native laws, and LearnedAffine uses its additive route more strongly than the product branch by the same intervention criterion. These observations identify functional dependence of trained branches without asserting unique identification of the factors or a causal benefit of a branch if the network were retrained without it.

\paragraph{Learning and state geometry.} The trained-network measurements are consistent with the pullback distinction in Eq.~\eqref{eq:gradgeom}. Across native task--seed cells, the median final shared-trunk cosine for heads 0 and 1 is $.819$ (Sum2), $.858$ (Sum3), $-.645$ (DualProduct), and $.036$ (StateAffine); DualAffine is near zero ($.008$). The measured pullback-sum residual is at most $1.4\times10^{-6}$ at the final native probes. The median largest sampled NTK eigenvalue is $53.8$ for Linear, $171.8$ for DualAffine, $907.9$ for ObsProduct and $722.7$ for StateProduct. The pure products also have larger median minibatch-gradient variance and final gradient norm. A near-zero scalar branch multiplier does not imply a small parameter-gradient norm for a trained network: learned coefficients, residuals and parameter Jacobians enter jointly. Conversely, larger sampled NTK eigenvalues do not imply faster optimization. On the five path-time probes, StateProduct's median spectral Jacobian norm is $3.00$ (Linear $1.06$), and the median maximum reverse symmetric eigenvalue is positive ($.628$ versus $-.335$ for Linear). Its largest terminal perturbation amplification among the reported probe sizes is $4.77$ (Linear below $.86$); its integrated squared material derivative has median $1.57$ versus $.714$. These diagnostics expose different learned dynamics but are local finite-probe quantities, not global Lipschitz certificates or causal mediation tests. See Table~\ref{tab:nativegeo} and Appendix~\ref{sec:nativegeometry} for the full snapshot, time and perturbation diagnostics. Generative full-network probes are reported only for the available three baseline checkpoints in Appendix~\ref{app:trainedfrozenextra}.

\paragraph{Capacity and initialization.} On random gain, reducing width 256 to 64 raises mean population-field MSE from $.00110$ to $.00552$ for Linear, $.000650$ to $.00317$ for StateAffine, and $.000196$ to $.001317$ for DualAffine. DualAffine at width 64 retains a clear advantage over Linear at width 64, but is not better than full-width Linear; field error increases without a proportionate change in the 32-step endpoint score. On missing coordinates, calibrated product initialization changes ObsProduct mean field MSE $.17936\to.17939$ and StateProduct $.02437\to.02540$; it does not solve the structural restriction. These five configurations each use three paired seeds, the same data laws and update budgets. Table~\ref{tab:ablative} reports these matched comparisons.

\paragraph{Matched numerical solvers.} At four native Euler evaluations, replacing Euler with the fixed-cap frozen-coefficient exponential step on the same DualAffine or StateAffine field reduces conditional SWD$^2$ in 21/27 pairs for each (median ratios $.834$ and $.963$); at eight evaluations the counts are 23/27 and 20/27. By 32 evaluations the median ratios are $1.003$ and $1.001$. The default safeguard at $\rho=2$ has little additional effect on these learned aggregate-only models; aggressive clipping at $\rho=.5$ can affect many coordinates. In the separate diagnostic solver study, Heun and RK4 improve same-field reference discrepancy over Euler in 235/351 comparisons each at four actual evaluations, and in 299/351 and 311/351 at eight. These are comparisons at the same NFE, not the same number of steps. The reference includes a shared terminal Euler step from $t_{\min}$, so convergence of its RK4 portion alone does not certify exact full-path integration. In the scalar witness, high-noise R-Dyn at four evaluations has $W_2^2=.08397$ with Euler, $.04636$ with exponential and $.000218$ with RK4. The corresponding low-noise values are $.002685$, $.000076$, and $.000090$. The diagonal gain is helpful for some budgets and regimes, but conventional higher-order methods remain strong controls. The exact-field tests in Appendix~\ref{sec:solverexp} isolate a further limitation: an allocation optimized for the leading local defect can produce severe finite-step amplification, which safeguarding can mitigate without improving the learned field.

\begin{table}[!htbp]
\centering\scriptsize
\caption{Matched native ablations: width 64 versus 256 on random gain and calibrated versus default initialization on missing coordinates. Field and 32-NFE Euler SWD$^2$ are scaled by $10^3$; mean $\pm$ sample SD over three seeds.}\label{tab:ablative}
\begin{adjustbox}{max width=\linewidth}
\begin{tabular}{@{}lrrrr@{}}\toprule
Recipe & Field control & Field ablated & SWD control & SWD ablated\\\midrule
ObsProduct (init) & $179\,\pm\,0.212$ & $179\,\pm\,0.236$ & $144\,\pm\,0.137$ & $144\,\pm\,0.124$\\
StateProduct (init) & $24.4\,\pm\,0.559$ & $25.4\,\pm\,0.448$ & $61.5\,\pm\,5.61$ & $68\,\pm\,7.88$\\
DualAffine (64) & $0.196\,\pm\,0.00498$ & $1.32\,\pm\,0.067$ & $7.6\,\pm\,0.00632$ & $7.72\,\pm\,0.0756$\\
Linear (64) & $1.1\,\pm\,0.0479$ & $5.52\,\pm\,0.0584$ & $7.64\,\pm\,0.0116$ & $9.22\,\pm\,0.0831$\\
StateAffine (64) & $0.65\,\pm\,0.0187$ & $3.17\,\pm\,0.11$ & $7.64\,\pm\,0.0106$ & $8.25\,\pm\,0.11$\\
\bottomrule\end{tabular}\end{adjustbox}
\end{table}

\begin{table}[!htbp]
\centering\scriptsize
\caption{Descriptive native geometry summaries: medians across task--seed probes (and five path times for the spatial columns). Final raw-parameter gradients/NTK versus EMA rollout probes are different objects. Acc. is integrated squared material derivative along the reference trajectory, not error against a true acceleration. Pert. is the final amplification at relative initial perturbation $10^{-3}$.}\label{tab:nativegeo}
\begin{adjustbox}{max width=\linewidth}
\begin{tabular}{@{}lrrrrrrrr@{}}\toprule
Recipe & $\lambda_{\max}(K)$ & $\kappa_+(K)$ & Grad. & Grad. var. & $\|J\|_2$ & $\lambda_{\max}(-J_s)$ & Acc. & Pert.\\\midrule
Linear & $53.8$ & $3.81$ & $0.479$ & $0.685$ & $1.06$ & $-0.335$ & $0.714$ & $0.679$\\
Sum2 & $53.3$ & $3.77$ & $0.522$ & $0.827$ & $1.06$ & $-0.343$ & $0.711$ & $0.674$\\
Sum3 & $49.2$ & $3.95$ & $0.53$ & $0.823$ & $1.06$ & $-0.329$ & $0.723$ & $0.669$\\
SiLUAdd & $67.7$ & $4.36$ & $0.495$ & $0.744$ & $1.06$ & $-0.191$ & $0.72$ & $0.677$\\
LearnedProduct & $91$ & $7.18$ & $0.651$ & $1.08$ & $1.06$ & $-0.14$ & $0.732$ & $0.664$\\
LearnedGate & $61.2$ & $5.65$ & $0.587$ & $0.827$ & $1.07$ & $-0.328$ & $0.705$ & $0.679$\\
LearnedAffine & $53.3$ & $4.32$ & $0.476$ & $0.692$ & $1.04$ & $-0.235$ & $0.714$ & $0.679$\\
ObsProduct & $908$ & $12.1$ & $1.23$ & $4.37$ & $1.18$ & $-0.109$ & $0.688$ & $0.598$\\
StateProduct & $723$ & $12.8$ & $1.62$ & $7.05$ & $3$ & $0.628$ & $1.57$ & $0.781$\\
DualProduct & $221$ & $32.9$ & $0.905$ & $2.12$ & $1.22$ & $-0.165$ & $0.749$ & $0.592$\\
ObsAffine & $73.7$ & $6.59$ & $0.484$ & $0.692$ & $1.04$ & $-0.32$ & $0.756$ & $0.684$\\
StateAffine & $96.3$ & $6.35$ & $0.552$ & $0.854$ & $1.04$ & $-0.195$ & $0.724$ & $0.694$\\
DualAffine & $172$ & $17.7$ & $0.554$ & $0.906$ & $1.01$ & $-0.36$ & $0.745$ & $0.668$\\
\bottomrule\end{tabular}\end{adjustbox}
\end{table}
\FloatBarrier
\section{Evaluation protocols and uncertainty}\label{app:protocols}
\subsection{Units of comparison}\label{app:reproscope}
The inventory on p.~\pageref{app:inventory} lists architectures, optimization budgets and seeds. Within a study we match the data distribution and training budget. Changing an interface can change its number of parameters and the effective size of a gradient step. Equal numbers of velocity calls need not entail equal computational cost, especially for methods using derivatives.

\paragraph{Metrics and sampling.}\label{app:broaderprotocol}\label{sec:restoration}
For generation we compare the model distribution with the target law. For synthetic restoration we compare conditional distributions at common observations. For images and speech we compare a reconstruction to the corresponding clean reference. These latter comparisons measure point accuracy and cannot establish recovery of conditional uncertainty. The speech evaluation concerns denoising without reverberation.

\paragraph{A common comparator for trained interfaces.}
Table~\ref{tab:staroutcomes} compares each trained aggregate interface with the direct velocity predictor, Linear. Planar pairs share a task, seed and benchmark panel, averaging classes equally. Synthetic pairs use the single benchmark panel with 64 draws per observation, matched by channel and seed. Table~\ref{tab:main_interfaces} uses three synthetic panels of 4,096 draws and ten planar panels for Sum4. For images we match the dataset, task, severity and seed, and for speech the dataset and seed. All pairs use the same measurement and solver budget within a column. Appendix~\ref{app:draws} separates variation in draws from changes in the score.

\begin{table}[!htbp]
\centering\small
\hypertarget{avfmatched}{}
\caption{Aggregate interfaces relative to Linear. Synthetic scores use the single 64-draw panel. Counts give strict improvements on the same comparison units within each domain. F denotes field MSE, 4 and 32 are endpoint SWD$^2$ at those Euler call counts. R counts pairs with lower field MSE, more than $1\%$ higher four-call cost and more than $1\%$ lower 32-call cost. Image and speech columns count higher PSNR and SI-SDR at four Euler calls. Dashes denote untrained combinations. The final block gives frozen-feature results for the three cross terms on separate draws.}
\label{tab:staroutcomes}
\begin{tabular*}{\linewidth}{@{\extracolsep{\fill}}lrrrrrrrrrr@{}}\toprule
 & \multicolumn{4}{c}{Planar ($12$)} & \multicolumn{4}{c}{Synthetic ($27$)} & Images & Speech\\
\cmidrule(lr){2-5}\cmidrule(lr){6-9}
Interface & F & 4 & 32 & R & F & 4 & 32 & R & ($54$) & ($6$)\\\midrule
Sum2 & 7 & 8 & 4 & 0 & 8 & 14 & 10 & 0 & 44 & 2\\
Sum3 & 2 & 9 & 6 & 0 & 7 & 12 & 13 & 0 & 52 & 2\\
Sum4 & 3 & 7 & 5 & 0 & -- & -- & -- & -- & -- & --\\
SiLUAdd & 11 & 9 & 7 & 2 & 17 & 16 & 13 & 0 & -- & --\\
LearnedProduct & 4 & 6 & 4 & 0 & 14 & 12 & 10 & 2 & -- & --\\
LearnedGate & 4 & 9 & 5 & 1 & 19 & 14 & 14 & 0 & -- & --\\
ObsProduct & -- & -- & -- & -- & 0 & 13 & 0 & 0 & -- & --\\
StateProduct & 5 & 2 & 1 & 0 & 0 & 18 & 0 & 0 & -- & --\\
DualProduct & -- & -- & -- & -- & 6 & 12 & 6 & 0 & -- & --\\
ObsAffine & -- & -- & -- & -- & 23 & 17 & 17 & 3 & 41 & 4\\
StateAffine & 11 & 2 & 4 & 3 & 26 & 18 & 14 & 1 & 48 & 6\\
DualAffine & -- & -- & -- & -- & 25 & 12 & 17 & 2 & 49 & 6\\
LearnedAffine & 12 & 9 & 7 & 0 & 20 & 10 & 11 & 0 & 54 & 3\\
GatedAffine & 12 & 7 & 5 & 2 & 20 & 14 & 13 & 0 & 48 & 3\\
PathAffine & 5 & 7 & 2 & 0 & 1 & 7 & 10 & 0 & 29 & 4\\\midrule
\multicolumn{11}{@{}l}{\makebox[0pt][l]{Frozen-feature normalized field MSE for erasure and clipping (Table~\ref{tab:crossnine})}}\\
\multicolumn{11}{@{}l}{\makebox[0pt][l]{CrossProduct $(.981,.692)$, CrossAffine $(.926,.517)$, FullAffine $(.782,.270)$, DualAffine $(.748,.407)$.}}\\\bottomrule
\end{tabular*}
\end{table}

\paragraph{What moves with the budget?}
On the single benchmark panel StateProduct has median field MSE $8.54$ times Linear's. Its median SWD$^2$ is $3.63\%$ lower at four calls and $88.92\%$ higher at 32, using paired ratios. DualAffine exhibits a smaller change in the opposite direction. A $75.13\%$ median reduction in field MSE accompanies a $.23\%$ median increase in four-call SWD$^2$ and a $.13\%$ median reduction at 32. Only eight of the $14\times27$ synthetic comparisons meet the joint $1\%$ criterion. The same criterion holds for eight of $11\times12$ planar pairs. The shared Linear controls and repeated draws make these descriptive frequencies.

\paragraph{Are changes of ranking directional?}\label{app:symmetric}
For a given task and training seed, retain each competing interface with strictly lower field MSE than the comparator. Let $r_n$ be its Euler SWD$^2$ divided by the comparator's at $n$ calls on the same task and seed. A loss followed by a win requires $r_4>1+\delta$ and $r_{32}<1-\delta$. A win followed by a loss exchanges these two inequalities. Table~\ref{tab:symmetric} tests both directions on the same set of comparisons. We average the two conditional classes within each planar seed. Comparisons on a given task and seed share a single fitted model for each baseline.

\begin{table}[!htbp]
\centering\small
\caption{Euler reversals on the benchmark panels and on ten-panel planar means (10). Counts give loss then win, followed by win then loss, among field improvements. The last column averages scores over seeds before taking ratios, giving 126 synthetic and 44 planar comparisons per baseline.}
\label{tab:symmetric}
\begin{tabular}{@{}llrrrrr@{}}\toprule
& & & \multicolumn{3}{c}{By task and seed} & By task\\
\cmidrule(lr){4-6}
Domain & Baseline & Field & $0\%$ & $1\%$ & $5\%$ & $1\%$\\\midrule
Synthetic & Linear & $186/378$ & $31,40$ & $8,8$ & $0,0$ & $3,1$\\
          & Sum3   & $228/378$ & $39,43$ & $13,5$ & $0,0$ & $3,2$\\
Planar    & Linear & $76/132$  & $11,22$ & $8,19$ & $0,2$ & $4,7$\\
          & Sum3   & $96/132$  & $27,16$ & $22,8$ & $2,1$ & $4,5$\\\midrule
Planar (10) & Linear & $80/132$ & $14,26$ & $11,10$ & $2,1$ & $4,3$\\
          & Sum3 & $96/132$ & $22,19$ & $11,8$ & $0,0$ & $1,1$\\\bottomrule
\end{tabular}
\end{table}

On the benchmark panels at a $1\%$ margin against Linear, all eight synthetic losses followed by wins occur on impulsive noise. The eight changes in the opposite direction occur on noiseless convolution (six) and clipping (two). Six of the eight planar losses followed by wins occur on two moons. After averaging seeds, all three synthetic and all four planar losses followed by wins occur on impulsive noise and two moons, respectively. Changing the comparator to Sum3 changes both the eligible set and the more frequent direction in the planar comparison. The two planar losses followed by wins against Sum3 at $5\%$ involve StateProduct on eight Gaussians and GatedAffine on two moons, both at seed 37. Neither is in the three-readout comparison of Table~\ref{tab:planarreversals}. On ten-panel means, two moons accounts for ten of eleven losses followed by wins against Linear at $1\%$ and all four after seed averaging. Appendix~\ref{app:planarstability} compares selected pairs.

\paragraph{Which products transfer to reconstruction?}
LearnedAffine improves image PSNR over Linear in all 54 cells, with median gain $1.04$ dB, and speech SI-SDR in three of six, with median change $-.026$ dB. DualAffine improves in 49/54 image cells and 6/6 speech cells, with respective median gains of $1.527$ and $.617$ dB. The state and observation factors provide an alternative to a product of learned branches. The relative benefit of these factors depends on the metric and signal domain. Tables~\ref{tab:imrobust} and~\ref{tab:learnedpair} compare DualAffine directly with the other image readouts.

\subsection{Image aggregation and seed sensitivity}
Let $P_{m,h,s}$ denote mean image PSNR for recipe $m$ in stratum $h$ (dataset, task and severity) at seed $s$, with solver and budget fixed. For DualAffine and control $b$, write $d_{h,s}=P_{\mathrm{DualAffine},h,s}-P_{b,h,s}$. We report $d_s=\sum_h d_{h,s}/18$ and the mean across the three seeds. We compute differences before rounding. The two test sets contribute equally despite their different sizes. The 54 paired cells share test images and weights within a fit. They cannot serve as 54 independent training runs.

\subsection{Paired restoration comparisons}\label{app:robust}
\paragraph{How much does one seed matter?}
For each seed $j$ we delete it from both methods in all strata and average the two remaining $d_s$. We also report a more stringent sensitivity check that drops the largest paired difference separately in each stratum. The latter can remove different training seeds in different strata. Both checks summarize the three observed seeds and give no confidence guarantee for future fits.

\begin{table}[!htbp]
\centering\small
\caption{Four-call PSNR gain for DualAffine. Counts above two descriptive effect sizes use all 54 paired cells. The last columns give minimum mean gains in dB after deleting one seed, either common to all strata or selected separately within each stratum.}
\label{tab:imrobust}
\begin{tabular}{@{}llrrrr@{}}\toprule
Control & Solver & $>.5$ dB & $>1$ dB & Common & Separate\\\midrule
Linear & Euler & 48 & 44 & 1.498 & 1.419\\
Linear & Midpoint & 45 & 28 & 1.062 & .891\\
Sum3 & Euler & 43 & 24 & .789 & .567\\
Sum3 & Midpoint & 30 & 11 & .312 & .161\\
StateAffine & Euler & 28 & 13 & .667 & .488\\
StateAffine & Midpoint & 23 & 9 & .427 & .216\\
LearnedAffine & Euler & 31 & 14 & .472 & .274\\
LearnedAffine & Midpoint & 21 & 9 & .093 & $-.090$\\\bottomrule
\end{tabular}
\end{table}

DualAffine beats Sum3 in all 18 three-seed PSNR means under both solvers. The mean gain for seed 37 changes from $+.322$ to $-.138$ dB under midpoint. The SD across the three seed means is $.544$ dB under Euler and $.612$ under midpoint. Under separate deletions, 16/18 Euler and 11/18 midpoint strata retain a positive gain. The midpoint SSIM advantage averages only $.00023$ and drops to $-.00475$ under the worst common deletion.

\paragraph{What changes when the multiplier acts on a reference?}
LearnedAffine and DualAffine each have three active output heads. LearnedAffine multiplies two learned outputs. DualAffine multiplies its second and third outputs by the observation and current state. At four calls DualAffine improves mean PSNR over LearnedAffine in every one of the 18 strata after averaging seeds, under both solvers. For each solver the mean gain is positive at seeds 13 and 23 and negative at seed 37 (Table~\ref{tab:learnedpair}). The largest task-mean gains occur on inpainting, $1.376$ dB for Euler and $.789$ dB for midpoint. Under midpoint the mean SSIM difference on that task is $-.01413$, which accounts for much of the negative overall mean despite positive differences in 29 of 54 cells. The fitted trunks and branch initializations also differ.

\begin{table}[!htbp]
\centering\small
\caption{Four-call image scores for DualAffine minus LearnedAffine. Each seed column averages 18 matched strata. The final columns count strictly positive differences among 54 individual cells and nine task--seed means.}
\label{tab:learnedpair}
\begin{tabular}{@{}llrrrrrr@{}}\toprule
Score & Solver & Seed 13 & Seed 23 & Seed 37 & Mean & Cells & Task--seed\\\midrule
PSNR (dB) & Euler & .977 & 1.433 & $-.033$ & .793 & 44 & 8\\
          & Midpoint & .449 & 1.044 & $-.262$ & .410 & 35 & 7\\
SSIM & Euler & .03064 & .02232 & $-.00081$ & .01738 & 46 & 8\\
     & Midpoint & .00327 & .00026 & $-.01560$ & $-.00402$ & 29 & 4\\\bottomrule
\end{tabular}
\end{table}

\paragraph{Speech across budgets.} For each comparator, subtract its mean from DualAffine for SI-SDR and PESQ-WB and reverse the subtraction for WER. We average over VoiceBank+DEMAND and non-reverberant DNS and over $1,2,4,8,16$ uniform Euler calls with equal weights. We compute the three-seed means before rounding in Tables~\ref{tab:speech_voicebank_si_sdr_db}--\ref{tab:speech_dns_no_reverb_wer}. The averages summarize a fixed set of operating points that reuse models. The four-call rows reuse the six seed--dataset pairs in the comparison below.

\begin{table}[!htbp]
\centering\small
\caption{Speech improvements across ten dataset--budget combinations. Parentheses give positive mean differences out of ten. WER reductions are percentage points.}\label{tab:spbudget}
\begin{tabular}{@{}lrrr@{}}\toprule
DualAffine vs. & SI-SDR gain (dB) & PESQ-WB gain & WER reduction\\\midrule
Linear & .725 (10) & .088 (10) & 1.388 (10)\\
Sum3 & .745 (10) & .088 (10) & 1.354 (10)\\
StateAffine & .216 (10) & .031 (10) & .647 (9)\\
O-terminal & $-.042$ (3) & $-.067$ (1) & $-.593$ (0)\\\bottomrule
\end{tabular}
\end{table}

At one DNS call, WER is $9.54\%$ with DualAffine and $9.21\%$ with StateAffine, accounting for the sole loss against StateAffine on this metric. The noisy input scores $7.04\%$. Across all ten comparisons to Sum3, SI-SDR gains range from $.56$ to $1.08$ dB and WER reductions from $.52$ to $2.03$ points. O-terminal has lower WER than DualAffine in all ten comparisons. DualAffine has higher DNSMOS OVRL in all ten, with mean gain $.04477$. The O-terminal comparison changes the supervision as well as the interface (Appendix~\ref{app:terminalimpl}).

\paragraph{Paired differences at four calls.}\label{app:realpair}
We fix the solver and compare the trained predictors at four calls. Each entry is the mean gain of DualAffine over a control, followed by the number of positive differences in parentheses. For images we average over 54 task--dataset--level--seed combinations, and for speech over six dataset--seed combinations. WER reduction is in percentage points. Each pair of rows uses the same fitted models.
\begin{center}\small
\begin{tabular}{@{}llrrrrr@{}}\toprule
& & \multicolumn{2}{c}{Image, 54 comparisons} & \multicolumn{3}{c}{Speech, 6 comparisons}\\
Control & Solver & PSNR & SSIM & SI-SDR & PESQ-WB & WER reduction\\\midrule
Linear & Euler & 1.999 (49) & .03523 (48) & .607 (6) & .091 (6) & 1.578 (6)\\
Linear & Midpoint & 1.459 (48) & .01160 (43) & .606 (6) & .087 (6) & 1.846 (6)\\
Sum3 & Euler & .949 (49) & .02428 (48) & .627 (6) & .090 (6) & 1.691 (6)\\
Sum3 & Midpoint & .551 (45) & .00023 (32) & .630 (6) & .084 (6) & 1.793 (6)\\
StateAffine & Euler & .699 (44) & .00522 (34) & .141 (6) & .029 (5) & .778 (6)\\
StateAffine & Midpoint & .470 (34) & $-.00459$ (19) & .202 (6) & .029 (5) & .884 (6)\\
\bottomrule
\end{tabular}
\end{center}
\paragraph{Does the sampler change the gain from the readout?}\label{app:interaction}
For each four-call paired difference above, subtract the Euler gain from the midpoint gain before averaging. Positive values indicate that changing to midpoint favors DualAffine relative to its control. For each image task the mean covers two datasets, three severities and three training seeds. Each speech mean gives the two datasets equal weight.
\begin{center}\small
\begin{tabular}{@{}lrrrrrr@{}}\toprule
&\multicolumn{3}{c}{PSNR interaction (dB)}&\multicolumn{3}{c}{Speech interaction}\\
Control & Gaussian & Speckle & Inpainting & SI-SDR (dB) & PESQ-WB & WER reduction (pp)\\\midrule
Sum3 & $-.235$ & $-.481$ & $-.478$ & $.003$ & $-.006$ & $.102$\\
StateAffine & $-.189$ & $-.318$ & $-.181$ & $.062$ & $.0002$ & $.105$\\\bottomrule
\end{tabular}
\end{center}
Against Sum3 the mean PSNR interaction is negative for every training seed ($-.508,-.226,-.460$ dB) and for 49 of 54 cells or 17 of 18 three-seed means. All 18 SSIM interactions are negative. The SI-SDR interaction against Sum3 changes sign across seeds ($-.007,.032,-.015$ dB). Against StateAffine the speech SI-SDR interaction is positive for all three seeds. These differences hold weights fixed as the solver changes. Across readouts they compare independently trained models, so they cannot isolate a branch intervention or identify the Gaussian mechanism in images or speech.
\subsection{How branch supervision interacts with the solver}\label{app:allocationresults}

We compare training objectives within the same output formula. For the state-dependent field $a+y\odot m$, the control fits only the aggregate velocity. R-local, R-Dyn and R-Int additionally supervise both branches using instantaneous, Jacobian and integration targets, respectively. For $a+x\odot m$, we compare the aggregate fit with O-terminal, which supervises the observation mask and residual. Appendix~\ref{app:terminalimpl} specifies the targets. We hold weights fixed across solvers within each recipe. Training separate recipes can change the aggregate field, whereas the exact-field experiment in Table~\ref{tab:oracle_solver} holds it fixed.

\begin{table}[!htbp]
\centering\small
\caption{Four-call restoration under StateAffine. Each entry is a mean in dB. Parentheses count strict improvements over the aggregate fit under the same solver. Exp freezes the affine coefficients with a gain magnitude cap of 20. Safe adds the step-dependent bound with $\rho=.5$. All compared cells have complete, finite scores.}
\label{tab:allocationresults}
\begin{tabular*}{\linewidth}{@{\extracolsep{\fill}}lrrrrrr@{}}\toprule
& \multicolumn{3}{c}{Image PSNR (54 cells)} & \multicolumn{3}{c}{Speech SI-SDR (6 cells)}\\
\cmidrule(lr){2-4}\cmidrule(lr){5-7}
Objective & Euler & Exp & Safe & Euler & Exp & Safe\\\midrule
Aggregate & 27.910 & 22.601 & 24.199 & 13.207 & 11.868 & 12.051\\
R-local & 23.752 (0) & 20.117 (0) & 21.414 (0) & 11.333 (0) & 10.188 (0) & 10.345 (0)\\
R-Dyn & 22.111 (0) & 19.683 (0) & 20.923 (0) & 9.000 (0) & 8.181 (0) & 8.627 (0)\\
R-Int & 23.551 (0) & 23.460 (48) & 23.460 (11) & 8.524 (0) & 8.460 (0) & 8.460 (0)\\\bottomrule
\end{tabular*}
\end{table}

\paragraph{What reverses at four calls?}
For solver $s$, let $g_s$ be image PSNR under R-Int minus PSNR under aggregate training in a matched cell. The mean of $g_s$ changes from $-4.359$ dB under Euler to $+.859$ dB under Exp. The difference $g_{\rm Exp}-g_{\rm Euler}$ is positive in all 54 cells and averages $5.218$ dB. Switching to Exp reduces mean PSNR by $5.309$ dB for the aggregate fit and by $.092$ dB for R-Int. The ranking changes because the aggregate fit loses more. R-Int with Exp never beats the aggregate fit with Euler. With the tighter safeguard the mean gap between recipes returns to $-.739$ dB.

\paragraph{Budget and domain.}
For images, each cell matches task, severity, dataset and seed. Averaging over datasets and severities, R-Int beats the aggregate fit under Exp in eight of nine task--seed means at four calls. For speech, we match dataset and seed. The advantage under Exp lasts for fewer calls on speech. Each entry below gives the mean R-Int gain in dB and the number of positive differences using the unrounded scores.

\begin{center}\small
\begin{tabular*}{\linewidth}{@{\extracolsep{\fill}}lrrrrrr@{}}\toprule
Calls & 1 & 2 & 4 & 8 & 16 & 32\\\midrule
PSNR & $+6.118$ (54) & $+4.653$ (54) & $+.859$ (48) & $-1.803$ (2) & $-3.115$ (0) & $-3.710$ (0)\\
SI-SDR & $+2.921$ (6) & $-1.381$ (0) & $-3.408$ (0) & $-4.048$ (0) & $-4.479$ (0) & ---\\\bottomrule
\end{tabular*}
\end{center}

\paragraph{Supervising the observation branch.}
We compare O-terminal with ObsAffine on two speech datasets and three training seeds at $1,2,4,8,16$ Euler calls. O-terminal improves SI-SDR, PESQ-WB and STOI in all 30 comparisons and reduces WER in 29. For images at four Euler calls, it improves PSNR in 27 of 54 cells, with means of $26.738$ versus $26.824$ dB. We weight the 30 speech cells equally. Gains use the favorable direction for each metric, with WER reduction in percentage points.
\begin{center}\small
\begin{tabular}{@{}lrrrr@{}}\toprule
Speech objective & SI-SDR (dB) & PESQ-WB & STOI & WER (\%)\\\midrule
ObsAffine & 12.470 & 1.841 & .89111 & 9.953\\
O-terminal & 13.226 & 1.950 & .90146 & 8.794\\
Mean gain & .756 & .110 & .01035 & 1.159\\\bottomrule
\end{tabular}
\end{center}
Because the same examples and fitted models recur across budgets, the counts are descriptive. The script \texttt{analyses/allocation/compare.py} computes the differences before rounding.
\FloatBarrier
\clearpage
\subsection{Which interface leads across restoration budgets?}\label{app:budgetranks}
\paragraph{Comparison set.}
We rank the first nine recipes of Table~\ref{tab:rawmain} separately at each solver and budget. These train only on aggregate velocity. The remaining four supervise individual branches, which changes the training objective (Appendix~\ref{app:allocationresults}). All rankings use the same three seeds and weight the 18 image settings or two speech splits equally. An Euler step costs one velocity call and an explicit midpoint step costs two.

\paragraph{Reading the scores.}
DualAffine attains the highest mean in every row. We give the runner-up and its score, the gap between the two, and the gain over Sum3, which matches the number of heads. The minimum gap recomputes the strongest competitor after omitting each common seed in turn and takes the smallest resulting difference between DualAffine and that competitor. A negative value means that the winner changes for at least one omission. All entries are in dB. Differences are computed before rounding.

\begin{center}\small
\begin{tabular*}{.99\linewidth}{@{\extracolsep{\fill}}lrrlrrrr@{}}\toprule
Solver & Calls & DualAffine & Runner-up & Score & Gap & Gain vs.\ Sum3 & Min.\ gap\\\midrule
\multicolumn{8}{l}{\emph{Image PSNR}}\\
Euler & 1 & $26.556$ & LearnedAffine & $26.485$ & $0.071$ & $0.165$ & $-0.143$\\
 & 2 & $28.476$ & LearnedAffine & $27.759$ & $0.717$ & $0.846$ & $0.474$\\
 & 4 & $28.609$ & StateAffine & $27.910$ & $0.699$ & $0.949$ & $0.472$\\
 & 8 & $28.417$ & StateAffine & $27.677$ & $0.740$ & $1.072$ & $0.571$\\
 & 16 & $28.133$ & StateAffine & $27.272$ & $0.860$ & $1.128$ & $0.671$\\
 & 32 & $27.840$ & StateAffine & $27.012$ & $0.828$ & $1.102$ & $0.692$\\\addlinespace[2pt]
Midpoint & 2 & $27.221$ & LearnedAffine & $26.917$ & $0.304$ & $0.491$ & $-0.029$\\
 & 4 & $27.712$ & LearnedAffine & $27.302$ & $0.410$ & $0.551$ & $0.093$\\
 & 8 & $27.749$ & LearnedAffine & $26.903$ & $0.846$ & $0.921$ & $0.480$\\
 & 16 & $27.536$ & StateAffine & $26.649$ & $0.887$ & $0.949$ & $0.579$\\
 & 32 & $27.467$ & StateAffine & $26.685$ & $0.782$ & $1.028$ & $0.644$\\\midrule
\multicolumn{8}{l}{\emph{Speech SI-SDR}}\\
Euler & 1 & $13.146$ & StateAffine & $12.792$ & $0.353$ & $0.938$ & $0.311$\\
 & 2 & $13.755$ & StateAffine & $13.604$ & $0.151$ & $0.619$ & $0.103$\\
 & 4 & $13.347$ & StateAffine & $13.207$ & $0.141$ & $0.627$ & $0.119$\\
 & 8 & $12.973$ & StateAffine & $12.787$ & $0.186$ & $0.726$ & $0.160$\\
 & 16 & $12.700$ & StateAffine & $12.453$ & $0.248$ & $0.814$ & $0.225$\\\addlinespace[2pt]
Midpoint & 2 & $11.409$ & StateAffine & $11.345$ & $0.064$ & $0.584$ & $0.025$\\
 & 4 & $12.323$ & StateAffine & $12.121$ & $0.202$ & $0.630$ & $0.182$\\
 & 8 & $12.385$ & StateAffine & $12.133$ & $0.251$ & $0.828$ & $0.230$\\
 & 16 & $12.339$ & StateAffine & $12.025$ & $0.314$ & $0.899$ & $0.283$\\\bottomrule
\end{tabular*}
\end{center}
\paragraph{What survives seed omission?}
DualAffine ranks first in 31 of 33 image comparisons and all 27 speech comparisons after dropping one seed. At four Euler calls the mean gain over Sum3 is $.949$~dB for images and $.627$~dB for speech. Comparing with the strongest alternative, StateAffine, reduces these differences to $.699$ and $.141$~dB. A common winning interface does not imply a common optimal budget. For DualAffine, mean Euler PSNR peaks at four calls and mean Euler SI-SDR peaks at two among the budgets tested.

\paragraph{What the rankings support.}
These means describe paired reconstruction under the listed corruptions and evaluation splits. They reuse the same fitted models across budgets and solvers. The results do not establish an ordering for unconditional image generation or for other speech metrics. With branch supervision, O-terminal exceeds DualAffine in four-call Euler SI-SDR on both splits (Table~\ref{tab:rawmain}), while its word error rates still exceed those of the noisy inputs. Across the full speech sweep, 1,098 of 1,602 enhanced cells improve SI-SDR over noisy speech. None improves short-time objective intelligibility or corpus word error rate (Appendix~\ref{app:speech}).
\clearpage
\section{Relationship to prior methods}\label{app:related}\label{sec:relatedextended}
\paragraph{Speech enhancement with multiplicative branches.}
MaRFlow \citep{marflow} introduced observation-mediated and recursive multiplicative--additive velocity predictors for flow-matching speech enhancement. In Table~\ref{tab:main_interfaces} these correspond to ObsAffine and StateAffine. Reference-specific supervision also has a precedent in that work. AVF studies when such choices restrict conditional velocities, how they affect the law under integration, and which conclusions carry over to other interfaces and data domains. DualAffine exposes both references at once. The speech evidence here comes from the compact matched protocol in Appendix~\ref{app:speech}.

\paragraph{What can a regression loss tell us?}
\citet{li2026path} study a gap between training loss and generation quality when jointly optimizing a path and a flow. In Theorem~\ref{thm:adaptive} both predictors use the same path and attain the population optima in their respective classes. The reversal arises from how a common output is scored against heterogeneous groups. Corollary~\ref{cor:trade} quantifies when this choice matters. The comparison of trained interfaces in Table~\ref{tab:heldout} instead fixes an Euler budget and measures transfer across training seeds.

\paragraph{Which small-step limit?}
\citet{hurault2026geometry} expand weak and Fr\'echet errors of Euler--Maruyama for smooth reverse diffusions, including a perturbative treatment of Gaussian scale mixtures. Our balanced mixture keeps the two component scales fixed as dimension grows. The deterministic Euler trajectory can then miss a positive fraction of a component even as its largest step tends to zero. The critical ratio quantifies that fraction. The lower bound in Theorem~\ref{thm:log} applies to a fixed physical path and a common deterministic grid.

\paragraph{When a solver misses a mixture component.}
\citet[Proposition 1]{aranguri2025} study a variance-preserving interpolant between a Gaussian source and two components with separated means. In the iterated limit of high dimension followed by grid refinement, the majority mode receives all mass for unequal weights. The balanced case retains equal weights in that result. Here the two means coincide, and the numerical trajectory concentrates near the narrow scale even with balanced weights. We quantify the cost of that concentration relative to the less expressive regression optimum on the same path.

\citet[Section 4.2]{achilli2026} analyze class identification in a balanced mixture of centered isotropic Gaussians with different variances. The scale in Theorem~\ref{thm:growing} is consistent with that analysis. At diffusion time $t_{\rm diff}$ the ratio of signal to noise coefficients is $e^{-t_{\rm diff}}/\sqrt{1-e^{-2t_{\rm diff}}}$. At $t_{\rm diff}=\tfrac14\log d+O(1)$ this ratio has order $d^{-1/4}$. In elapsed reverse time $x$ on our path the ratio is $x/[\sigma(1-x)]$, giving the same order for $x$ near zero. Identifying this interval alone does not determine the numerical endpoint. Theorem~\ref{thm:growing} controls Euler error through and beyond this interval. Theorem~\ref{thm:critical} derives the residual mass discrepancy at a positive finite resolution ratio, and hence the ordering of the two population optima. We apply Euler directly to the same physical field at uneven times. Applying a solver to a time-reparameterized velocity can give a different update, since the local derivative of the time change need not equal its secant slope. The critical law is specific to fixed power exponents. Theorem~\ref{thm:log} then optimizes the asymptotic order across deterministic Euler grids for this field. Its lower bound arises from the loss of broad mass after a large relative step. It does not apply to different solvers.

\paragraph{Numerical error and model error.} \citet{zhou2026small} gives both a moment-divergence example and a bounded neural construction. In their Proposition~4.3 the network parameters depend on the prescribed Euler budget. Velocity error and continuous-path discrepancy can vanish across the family while the corresponding numerical endpoint error is large. Theorem~\ref{thm:robust} asks a different question for one midpoint step. It locates the entire interval on which an optimal projection changes the winner, even with a smooth shared feature. The feature depends on the dimension and the law, with no uniform Lipschitz guarantee. Our fixed-grid lower bound uses the population optimum itself. For a given dimension the same posterior field is evaluated at every budget. We compare it with the optimum of a smaller readout class, quantify the component mass lost at the critical scale, and bound how many Euler steps restore consistency. For each fixed dimension the numerical law converges, and the normalized radii have bounded fourth moments uniformly in the dimension and mesh. Our lower bound arises from missing a fixed fraction of target mass as the dimension grows. The paired neural intervention in Appendix~\ref{app:learnradial} changes the first marginal without changing the fitted gains. Proposition~\ref{prop:shared} instead holds both velocity queries fixed and changes the final combination. These controls test different effects.

\paragraph{What is held fixed?} \citet{claustre2026} study commuting Gaussian laws and separate the choice of a variance path from factorizations that affect training variance. Their finite-step question concerns Euler accuracy under path design. We hold the variance paths of both components fixed. The resulting mixture field is nonlinear in the radius and the schedule allocates calls along that field. \citet{khelifa2026} separate score errors according to whether they affect marginal evolution. In our radial example the true marginal velocity is known, and even exact regression can produce a finite-step error. The nested family in Proposition~\ref{prop:partial} quantifies how restricting the regression class can offset that numerical effect. Theorem~\ref{thm:adaptlimit} identifies when this restriction precludes consistency even with an arbitrarily fine Euler discretization.

\paragraph{Which conditioning information is available?}
Conditional Wasserstein distances formalize averaging over matched observations and admit flow-matching formulations \citep{chemseddine2025}. Our construction distinguishes the observation shared with the generator from a label available only for evaluation. When the label is withheld, the output law is common across groups at each observation. The two-law interpolation in Corollary~\ref{cor:trade} is related to geodesic descriptions of the distortion--perception tradeoff \citep{freirich2021}. There, distortion measures reconstruction error against the paired signal. Here both criteria measure discrepancies between laws, and the additional restriction to time-only gains selects a Gaussian family.

\paragraph{Probability paths, training targets and output interfaces.}
Flow matching regresses a velocity associated with a prescribed interpolation \citep{lipman2023}; rectified flow uses straight paths and can refine the coupling through rectification \citep{liu2023rectified}. Stochastic interpolants provide a broader construction of deterministic and stochastic dynamics \citep{albergo2025,albergo2024}, while conditional flow matching addresses conditional distribution recovery and efficient restoration \citep{generale2024,cross2025,tong2024}. These choices govern the population target or coupling. MeanFlow \citep{geng2025meanflow} instead learns an interval-average velocity; shortcut models \citep{frans2025shortcut} condition on the requested step size and enforce consistency across steps. Such methods address finite-displacement prediction through different training objectives. AVF studies the instantaneous field under a common regression target, with auxiliary branch supervision treated separately. Its numerical comparisons do not constitute evaluations of MeanFlow or shortcut models.

\paragraph{Marginalization, stability and groupwise objectives.} Averaging fluxes produces a marginal flow \citep{lipman2023}. A different question is which common law minimizes weighted groupwise squared Wasserstein loss. This is a barycenter problem \citep{agueh2011}. The factor-two upper bound uses elementary coupling and interpolation. The issue for prediction is whether the optimum of a smooth regression problem can approach that bound while the per-coordinate excess tends to zero. Theorem~\ref{thm:separation} exhibits this joint limit. Theorem~\ref{thm:adaptive} compares two nested multiplier classes under the same path and the same available labels. Analyses of class identification in diffusion include mixtures distinguishable by covariance \citep{achilli2026}. In our construction it is the radius that helps predict the instantaneous velocity at intermediate times. The source at the start of reverse sampling carries no group information. The distinction explains why good regression need not recover separate group laws. Regularity enters deterministic flow-matching error estimates \citep{benton2023}. The explicit comparison in Appendix~\ref{app:gap} shows why our sequence lacks dimension-uniform amplification control.

\paragraph{Algebraic interfaces and conditional expressivity.}
Residual networks and gated linear units \citep{he2016resnet,dauphin2017glu} exemplify additive and multiplicative neural computation. AVF makes these operations explicit at the velocity output, so that their realizable ranges, invariants and pullback derivatives can be analyzed independently of the internal backbone architecture. Affine coupling \citep{dinh2017} transforms the state directly, whereas our reference-affine heads modulate its instantaneous derivative. Lipschitz-flow expressivity analyses \citep{jaini2020,verine2023} study distributional restrictions imposed by regularity. Our contrast cap is a different restriction: it controls the discrepancy between two condition-specific fields at the same state. The associated exact population loss and endpoint relaxation quantify its consequences under the stated hypotheses, drawing on Wasserstein projection and statistical-risk tools \citep{auricchio2026,cutler2026}. These results do not assert that affine or gated operations themselves are new; the contribution is their velocity-level construction and analysis.

\paragraph{Allocation and numerical integration.}
Classical exponential integration \citep{hochbruck2010} treats a linear part analytically. AREX \citep{lin2026} constructs an affine part from target moments for an already trained flow-matching model. In contrast, AVF exposes an explicit state coefficient in the learned velocity, so distinct allocations can represent the same field while producing different frozen-coefficient steps. PathAffine derives its coefficient from the interpolation rather than externally estimated target moments. Our local, derivative-based and finite-step allocation analyses identify when such decompositions help or fail; the privileged exact-field allocations are diagnostic controls, not learned cost-matched competitors. Neither AREX nor the few-step training methods above are implemented baseline systems in the reported experiments.

\paragraph{Image denoising and restoration.}
Residual prediction is an established design principle in image denoising: DnCNN learns a noise residual relative to the corrupted image \citep{zhang2017dncnn}, while Restormer uses an expressive restoration backbone \citep{zamir2022restormer}. Diffusion preconditioning likewise exposes an affine skip and a scaled network output \citep{karras2022edm}. Mean-reverting restoration SDEs explicitly couple the evolving image to its observation \citep{luo2023irsde}, and PnP-Flow applies a flow-matching prior to imaging inverse problems \citep{martin2025pnp}. Residual denoising diffusion models (RDDM) separate degradation residuals from injected noise \citep{liu2024rddm}. These approaches motivate distinguishing the algebra of the prediction from the backbone, probability path and inference procedure. In AVF notation, an additive correction, observation modulation and state modulation correspond to the additive route, $x\odot b$ and $y\odot d$, respectively. Unlike endpoint residual prediction or a prescribed diffusion skip, AVF learns their allocation within the instantaneous velocity; PathAffine provides a separate, path-derived alternative. The reference-linear geometry and solver analysis in Section~\ref{app:learning} characterize this distinction. The matched image experiments in Section~\ref{app:images} compare these interfaces under a common CFM protocol rather than changing the restoration backbone.

\paragraph{Speech enhancement.}
Complex spectral mapping directly estimates the clean spectrum \citep{wang2020csm}, whereas complex ratio masking estimates a gain applied to the noisy spectrum \citep{williamson2016crm}. Both are established restoration parameterizations; their output-level algebra motivates AVF's additive and observation-product branches, but their targets differ from an instantaneous transport velocity. Score-based speech restoration uses conditional reverse dynamics \citep{richter2023sgmse}, and FlowSE and subsequent conditional flow-matching work establish direct velocity regression for efficient speech enhancement \citep{lee2025flowse,cross2025}. FRSE is a distinct residual--noise decoupled speech-enhancement framework \citep{cai2026frse}, not an evaluated AVF interface. The difference in learning objectives is detailed below. AVF retains the conventional CFM target with jointly learned complex modulation and additive correction at each field evaluation. ObsAffine combines the two routes, DualAffine additionally modulates the evolving state, and O-terminal uses a path-consistent terminal-displacement allocation to supervise the observation branch. The residual route permits correction even at observation zeros; the reference-dependent route exploits the available spectral structure. Section~\ref{app:speech} tests the resulting interfaces against the direct-velocity control using the same small-scale architecture, training protocol and NFE. These matched comparisons compare velocity parameterizations under a common training budget.

\paragraph{Experimental scope.}
The experiments isolate the proposed velocity parameterizations through matched backbones, training budgets and numerical evaluation protocols. Exact or controlled population references characterize the synthetic fields, while full-image reconstruction and full-utterance speech metrics establish the transfer of the proposed interfaces to real-data restoration. The central comparison is with the corresponding direct velocity predictor, consistent with the methodological objective of AVF. Appendix~\ref{app:reproscope} defines the comparison units; Appendix~\ref{app:broaderprotocol} states the limits of the comparisons.

\subsection{Published formulations instantiated in the benchmark}\label{sec:formulationprior}
We identify a published baseline only when its predicted quantity, probability path and regression objective agree with the implemented formulation, up to a change of notation or time direction. The baseline is retrained with the common compact backbone and study-specific training and evaluation protocol; the original paper's checkpoint and reported scores are not used. Table~\ref{tab:priorformulations} separates such direct formulation-level matches from internal controls and proposed AVF interfaces. An algebraic resemblance to a signal estimator, a network layer or a different learning objective is not sufficient to establish an implemented baseline.

\paragraph{Exact objective-level correspondence to FlowSE.}
With $X$ noisy speech, $S$ clean speech and $Q=X+\sigma Z$, the forward-time FlowSE path (Lee et al., ICASSP 2025, Eqs.~17--21) \citep{lee2025flowse} can be written $Y^{\rm F}_\tau=(1-\tau)Q+\tau S$, with target $U^{\rm F}=S-Q$ and direct velocity regression. Under $\tau=1-t$,
\begin{equation}
Y_t=(1-t)S+tQ,\qquad U_t=Q-S,\qquad
v_\theta(y,X,t)=-v^{\rm F}_\theta(y,X,1-t).
\end{equation}
The squared velocity errors therefore coincide under the corresponding change of variables. AVF-Linear implements precisely this direct velocity interface and CFM objective. The source scale $\sigma=.487$ and reversed training-time cutoff $.03$ agree with the FlowSE configuration. We replace the original NCSN++ with our width-24 compact complex spectral U-Net (224,430 registered parameters), train for 30,000 updates rather than the published 250 epochs, and use our common data and evaluation protocol. In particular, the uniform reverse-time integration grid used here is not the original FlowSE nonuniform last-step schedule. The comparison is consequently a controlled compact reimplementation of the FlowSE formulation, not a reproduction of its complete published system.

\begin{table}[!htbp]
\centering\small
\caption{Direct published formulation matches and internal AVF controls. The first two rows identify established objectives. The MaRFlow row records the origin of two interfaces. The remaining rows classify controls, predictors and auxiliary targets.}\label{tab:priorformulations}
\begin{tabular}{@{}p{.23\linewidth}p{.34\linewidth}p{.37\linewidth}@{}}\toprule
Evaluated interface & Published formulation & Scope\\\midrule
Linear (generation) & Flow Matching \citep{lipman2023}; straight-line regression of Rectified Flow \citep{liu2023rectified} & Direct velocity and linear interpolation; no additional rectification rounds claimed.\\
Linear (restoration) & FlowSE direct conditional velocity regression \citep{lee2025flowse} & Same conditional path and regression objective after time reversal; applied to speech and transferred to synthetic/image restoration.\\
Sum2, Sum3, Sum4, SiLUAdd, LearnedProduct, LearnedGate, ObsProduct, StateProduct, DualProduct & Internal algebraic controls & Shared aggregate CFM target; no separate published-method reimplementation established.\\
CrossProduct, CrossAffine, FullAffine & Internal analytical controls & Explicit cross-reference interactions; not trained native comparators.\\
ObsAffine, StateAffine & MaRFlow precursors \citep{marflow} & Observation and state modulation under the common protocol.\\
LearnedAffine, GatedAffine, DualAffine, PathAffine & Additional AVF interfaces & Learned products, gating, joint modulation and a prescribed path skip.\\
O-terminal, R-local, R-Dyn, R-Int & Supervised allocations & Reference-based, derivative and integration targets under the common protocol.\\\bottomrule
\end{tabular}
\end{table}

\noindent Complex ratio masking predicts a clean spectral estimate, whereas ObsProduct predicts an instantaneous velocity; they are not the same evaluated formulation. Other architectural and solver connections above are background, not additional baseline experiments. We do not assign a published method to an interface merely because both contain a product or an additive term.

\subsection{Evaluated baselines by benchmark}
\begin{table}[!htbp]
\centering\small
\caption{Actual evaluated controls by experimental domain. All learned head-to-head comparisons use the specified compact backbone and common protocol within each study.}\label{tab:baseline_scope}
\begin{tabular}{@{}p{.24\linewidth}p{.36\linewidth}p{.34\linewidth}@{}}\toprule
Benchmark & Evaluated direct baseline & Interpretation\\\midrule
Generative transport & Linear: straight-path FM \citep{lipman2023,liu2023rectified} & Matched neural velocity regression.\\
Conditional restoration & Linear: observation-conditioned direct CFM & FlowSE conditional path and objective transferred to synthetic data.\\
Gaussian witness & Linear and contrast-capped CertifiedDirect & Controlled internal neural comparators and analytical reference.\\
Image denoising, despeckling, inpainting & Linear: observation-conditioned direct CFM; corrupted input & Same conditional objective adapted to images with compact U-Net; not a reproduced external image-restoration system.\\
Speech enhancement & Linear: compact FlowSE \citep{lee2025flowse}; noisy input & Direct published CFM formulation with matched backbone and budget.\\
Exact-field integration & Euler, midpoint, RK4 as applicable & Classical numerical controls with fixed fields.\\\bottomrule
\end{tabular}
\end{table}
The comparisons establish gains over the matched direct velocity baseline, including compact FlowSE in speech. They do not establish gains over external full-scale checkpoints or independently tuned restoration systems. The contextual related-work citations in this appendix are not entries in the experimental baseline inventory.

GAF is an endpoint-supervised baseline across the five learned benchmarks; its distinct endpoint objective, native IER and scores are documented together in Appendix~\ref{app:gaf}. The 816-run AVF inventory excludes this baseline. FRSE is related work only.

\paragraph{Changing the path or the query states.}
\citet{levy2026correcting} study explicit midpoint for Gaussian targets. They show cancellation of the leading error on the CondOT path and construct nearby noise schedules that achieve exact sampling for sufficiently many uniform steps. Our mixture has two conditional Gaussian paths. We keep both fixed. Its posterior gain depends nonlinearly on the radius, so changing an interior node changes the component weights at later calls. Appendix~\ref{app:queryaudit} isolates this effect at one node. For small-step diffusion error analysis see \citet{hurault2026geometry}. The interface construction also draws on residual prediction and gating \citep{he2016resnet,dauphin2017glu}.
\FloatBarrier
\section{Lean formalization and theorem correspondence}\label{app:lean}\label{app:formalverification}
\subsection{Formal statements and assumptions}\label{app:compiled}\label{app:proofscope}
The accompanying Lean~4.36.0 and Mathlib~4.36.0 project covers the mathematical arguments identified below. The generated statement index, \texttt{Review.html}, links each result to its formal hypotheses and proof modules. A total of 1,929 theorems across 430 modules have been formally verified in Lean, including supporting lemmas and results beyond the paper. The axiom audit permits only propositional extensionality, classical choice and quotient soundness. For Eq.~\eqref{eq:pairdiff}, \texttt{BF.paired\_square} proves the pointwise inner-product expansion. Appendix~\ref{app:two} gives the conditional-expectation argument. The score calculation in Appendix~\ref{app:draws}, numerical quadrature, trained weights and empirical scores lie outside the scope of formal verification.

\paragraph{Conventions.} In the formalization, \texttt{AVF.Transport.W} denotes squared transport cost before normalization by dimension. Gaussian component scales $a,b$ correspond to $s_0,s_1$ and the variance parameter $s$ to $\sigma^2$. In the following discussion we omit the namespace prefix \texttt{AVF}.
\paragraph{Population objectives.}
Theorem~\ref{thm:riskexact} has two useful formulations. In \texttt{Paper.labeled\_cap} the variable is a measurable pair of fields satisfying the cap almost everywhere. The loss is a nonnegative integral on the joint label space. The theorem proves an infimum identity and exhibits an attaining pair. For \texttt{Principal.from\_feasible\_fields}, one feasible pair with integrable error suffices for the stronger finite-risk gap. In Theorem~\ref{thm:sharp} the optimization variable changes to a pair of laws. The equality in \texttt{Final.exact\_marginal\_winfty\_p2} is a statement about all feasible endpoint laws. The inequality in \texttt{Claims.trajectory\_to\_floor} applies to the terminal maps of particular coupled paths.

\paragraph{The Gaussian comparison.}
In \texttt{Paper.mixture}, the infimum ranges over the normalized scores of all competing laws with finite second moment. For $d>0$, division by $d$ commutes with this infimum. For the Gaussian pair, \texttt{Paper.attained} identifies the score of $G_{\bar s}$ with that same infimum. The declarations \texttt{Paper.strict} and \texttt{Paper.sharp\_limit} use the time-one pushforwards of the two paths in \texttt{Comparison.both\_paths}. Lean uses elapsed time $x=1-t$. With $s=\sigma^2$, $a=s_0$, $b=s_1$ and $p=\pi_0$, the strict comparison covers both excess and sampled losses. Only the former vanishes per coordinate. The latter tends to the integrated conditional variance.

\paragraph{Order of limits and the critical scale.}
For the balanced pair, \texttt{Paper.Scales.make} constructs the positive RMS scale from $a,b$. The statement \texttt{Paper.reversal} quantifies over a family of power grids and records both strict rankings and both iterated limits. The exceptional one-step case uses \texttt{Paper.single}. The proof of \texttt{Paper.power} also gives eventual strict inequalities on each side of the critical scale. At a finite positive ratio, \texttt{Paper.critical} returns a continuous threshold, divergence in both open regions, a continuous limiting cost and existence of a crossing. It does not infer a unique crossing from continuity.

\paragraph{Explicit midpoint.}
For Theorem~\ref{thm:midpoint}, \texttt{Midpoint.fixed\_grid} combines the posterior limit at both queries with \texttt{step\_bounds} and \texttt{step\_strict}. Its partition permits a single step. The lemma \texttt{Midpoint.vector\_step} identifies the signed coefficient update with the two evaluations of the vector field. At fixed dimension \texttt{Midpoint.refinement\_wins} uses vanishing mesh energy. This supplies a solver comparison without claiming a midpoint complexity rate.

\paragraph{Step counts and state dependence.}
The lower bounds \texttt{Paper.sublog} and \texttt{Paper.fixed\_weight} use the extended-real liminf of the actual costs. Theorem~\ref{thm:adaptlimit} permits a useful equivalent formulation on the constructed grid. In \texttt{Paper.optimal\_grid} the grid is chosen before the blend sequence. Every weight sequence tending to one succeeds on this grid, and every successful sequence must tend to one. Applying necessity to the constant sequence $1$ supplies the lower step count for this same construction. For state-dependent gates, \texttt{Paper.state} instead bounds an expected squared sum along the realized path. Its constant depends only on $s,a,b$. This bound alone gives no sufficient criterion for arbitrary measurable gates.

Corollaries~\ref{cor:accuracy} and~\ref{cor:finite} correspond to \texttt{Paper.fixed\_accuracy} and \texttt{Paper.finite\_budget}. The former quantifies over all grids in every sufficiently large dimension. The latter retains the squared inverse step count in the estimate on the realized attenuation.

\paragraph{A bounded feature and a fixed grid.}
For Theorem~\ref{thm:bounded}, \texttt{BF.bounded\_feature\_reversal} combines the integrated labeled excess with both endpoint comparisons. The theorem \texttt{BF.sampled\_reversal} gives the same strict risk ordering under the Gaussian endpoint sampling law, with convergence to the labeled noise floor. The proofs use the same fitted coefficients. \texttt{BF.first\_lt} and \texttt{BF.left\_moments} work directly with the Gaussian law tilted by the normalized squared radius. \texttt{BF.coordinate\_optimal} allows distinct coefficients for each output coordinate. The reflection and multiplication identities are in \texttt{BFAlgebra.lean}. Substitution of the named head formulas and the conditional translation in Appendix~\ref{app:bounded} are explained there in ordinary mathematical notation. The two fixed-grid limits use \texttt{BF.euler} and \texttt{BF.midpoint} with \texttt{BF.fitted\_consistent}. In both cases the gain acts on the square of a signed radius. The concentration proof permits either sign away from the limiting trajectory and assumes no convergence uniform in the number of queries.
\paragraph{Growing grids for the bounded feature.}
For Theorem~\ref{thm:boundedlog}, \texttt{BF.bounded\_log\_complexity} quantifies over all deterministic meshes of at least two steps in the lower bound. The upper bound constructs a fixed spacing in Eq.~\eqref{eq:logmesh} and concludes convergence of normalized squared Wasserstein cost. \texttt{BF.inner\_link} and \texttt{BF.outer\_link} prove the gain estimates for the population normal equations. \texttt{BF.selection} and \texttt{BF.tracking} identify the terminal scales. The cost argument uses \texttt{BF.to\_cost} and the Gaussian fluctuation criterion. For arbitrary grids \texttt{BF.subtube} handles the signed Euler factors and \texttt{BF.sub\_cost} controls their symmetric clipping. \texttt{BF.uniform\_rate} converts the sublogarithmic obstruction into a uniform lower bound by extending a subsequence of putative exceptions. In these declarations $s=\sigma^2$. The one-call case follows directly from the prescribed boundary slope.

\paragraph{Identical features and different readouts.}
For Theorem~\ref{thm:interface}, \texttt{Interface.same\_features} proves optimality at each time and coordinate. The formal even class is a set containing zero and the posterior gain. Every even feature span in the theorem satisfies these conditions. The proof uses Gaussian reflection, the coordinate variance and a pointwise weighted square decomposition. The statement \texttt{Interface.reversal} joins these optima to the strict integrated risk comparison, \texttt{Budget.fixed\_mesh} and \texttt{Midpoint.fixed\_grid}. It evaluates the specified representatives. It does not infer pointwise values at solver queries from almost-everywhere optimality. For Corollary~\ref{cor:projected}, \texttt{Interface.fitted\_projection} assumes integrable weighted moments up to order two and a positive mean weight. For Corollary~\ref{cor:margin}, \texttt{Queries.ranking\_transfer} applies the trajectory bound to both fields and checks both signs of the margin.

\paragraph{Approximate features.}
Theorem~\ref{thm:approxfeature} uses the centered inner product formulation in Appendix~\ref{app:approxfeature}. In namespace \texttt{AVF.Feature}, \texttt{solve} projects onto a finite-dimensional range, \texttt{intercept} separates the constant direction and \texttt{moment\_identity} expresses the gain using the normalized inner products. The code represents $\Sigma a=b$ by testing all directions, so no matrix inverse is required. \texttt{positive\_iff} and \texttt{strict\_gain} pass from a correlated direction to strict integrated improvement. For the endpoint condition, \texttt{BF.paired\_endpoint} uses the common-draw coupling and \texttt{BF.paired\_ranking} transfers either strict ranking. The stronger condition based on propagated errors uses \texttt{approximate\_reversal}, which combines the regression result with \texttt{Queries.ranking\_transfer} on two paired recursions. In Lean the distances are unnormalized, which multiplies both sides of the margin test by $\sqrt d$. The regression input is the centered response and feature operator, and the sampling inputs are the prescribed trajectories. The identification with $RG_c$, $R\phi_c$ and the chosen solver representatives is made in the written proof. The formal statement takes normal solutions and integrability as hypotheses. It does not assert that the numerical SVD coefficients solve the continuous population equations.

\paragraph{A feature with exponentially small marginal error.}
Theorem~\ref{thm:rare} uses namespace \texttt{AVF.Rare}. Here \texttt{z} denotes the squared normalized radius of a standard Gaussian and \texttt{read} evaluates the three plateaus on a squared radius. \texttt{shield\_mean} bounds the weighted noncentral mass via two Gaussian exponential moments. \texttt{marginal\_accuracy} bounds the integrated squared gain discrepancy with the two mixture densities and radius weight, uniformly over the time window. Elsewhere the feature equals the posterior by definition. \texttt{band\_gain} proves existence of optimal parameters and strict improvement over every constant throughout the window in sufficiently large dimension. \texttt{marginal\_counterexample} supplies optimal midpoint parameters, three limits for actual normalized Wasserstein costs and both strict inequalities. The parameter $t$ in \texttt{fits} indexes the second fitted plateau, not elapsed time. The Lean score uses component slopes. The conditional-square decomposition and reflection reduction identify this score with the velocity comparison up to a common variance. The written argument passes from strict improvement on the fixed interval to integrated risk. These checks do not assume smoothness of the feature or make a claim about convergence of trained weights.

\paragraph{Smooth features and the interval.}
For Theorem~\ref{thm:robust}, \texttt{AVF.Plateau.Shape} encodes measurability, range and the two training plateaus. The separate hypothesis \texttt{Plateau.Flat} places the trial radius strictly inside a constant plateau. \texttt{criterion}, \texttt{ties} and \texttt{endpoints} check the strict interval, equality cases and decimal enclosures. \texttt{feature\_smooth} checks joint smoothness, \texttt{kernel\_density} identifies the Gaussian kernel and \texttt{uniform\_error} proves the weighted bound. \texttt{core\_readout} and \texttt{core\_affine} identify both directions of the affine representation. \texttt{smooth\_counterexample} combines the smooth construction with strict component score improvement on the core, existence of midpoint fits and the eventual cost ordering for every such fitted sequence in the interval. The written proof uses conditioning, symmetry and timewise regression to interpret these statements as integrated risk comparisons. The numerical CDF and sampler calculations are separate.

\paragraph{Midpoint, Heun and the distribution of queries.}
For Theorem~\ref{thm:hybrid}, \texttt{Hybrid.boundary} and \texttt{last\_identity} give the two endpoint gains and the Heun update. \texttt{half\_source} and \texttt{mixed\_limit} give transport convergence for arbitrary vanishing first widths. \texttt{two\_limits} instantiates $d^{-1/4}$, with equal surrogate scales for the time-only field. In these declarations the source argument is a standard deviation.
For Theorem~\ref{thm:threshold}, \texttt{Shift.transfer} controls the query integral by the narrow component. \texttt{threshold} selects a cutoff, \texttt{clipped\_transfer} handles the truncated loss and \texttt{above} combines the bounded-gain estimate with \texttt{joint} and \texttt{gold\_cost}. The unbounded case uses \texttt{stat\_bound}, \texttt{stat\_target} and \texttt{stat\_le}. The declaration \texttt{Shift.unbounded} proves eventual dominance over every level strictly below $L(c_0)$ and the eventual time-only win, assuming finite endpoint second moments. Conversely, \texttt{construction} and \texttt{below} check the tuned smooth plateaus, the faster component-score estimate at the midpoint and the strict fitted ranking. This score dominates posterior error by \texttt{Plateau.posterior\_bound}. As in Theorem~\ref{thm:robust}, \texttt{band\_gain} supplies the strict comparison on the core interval. The interpretation as integrated regression risk uses that pointwise comparison and feasibility of constants elsewhere.

\paragraph{Equality at the critical exponent.}
In \texttt{Edge.equality}, the training feature depends on dimension. Its two training plateaus stay fixed, but \texttt{Plateau.Flat} is absent. The proof of \texttt{Edge.score\_bound} takes the lower-tail exponent exactly at $I_*$. The density identity \texttt{gold\_identity} and \texttt{risk\_le} compare the posterior discrepancy of the fitted gain with this label score. The declarations \texttt{exists\_fit}, \texttt{coefficients} and \texttt{band\_gain} handle existence, coefficient convergence and strict improvement on the time core. The proof of \texttt{switch} treats each sign of the normalized radial fluctuation. The result \texttt{inside} ensures that restricting the multiplier to $[0,1]$ in the limit proof leaves every sufficiently large dimension unchanged. The theorem \texttt{criterion} transfers the moving Gaussian limit to the vector law, using \texttt{balanced\_cost} to sort the two masses. The declaration \texttt{endpoint} identifies this output with the single midpoint update. The comparison \texttt{better} is strict for the exact expression \texttt{Edge.value}. The decimal approximations and network experiments are numerical.

\paragraph{Projection residual.}
For Theorem~\ref{thm:residual}, \texttt{Hybrid.segment} identifies the clipped gain, and \texttt{residual} applies \texttt{Paper.state} given a root-cost bound. Theorem~\ref{thm:rollout} supplies a bound for paired trajectories. Numerical estimates are outside the kernel checks.

\paragraph{Two evaluations.}
The field argument in \texttt{Queries.pair} is a function of state and time, with the observation held fixed. The statement forms both updates using that function. Under a fixed conditional probability law, \texttt{Queries.means} and \texttt{Queries.centered} transfer the identity to means and centered variables. The results \texttt{Queries.covariance\_pair} and \texttt{Queries.projected} use scalar covariances, so choosing coordinate functionals gives individual matrix entries. The result \texttt{Queries.spread} bounds the centered $L^2$ norms. Equation~\eqref{eq:collapse} specifies the endpoint representative required for exact quadrupling. For Corollary~\ref{cor:twoW}, \texttt{Queries.scaled\_transport} proves the formula for every positive dilation by transporting plans in both directions. The theorem \texttt{Queries.two\_call\_wasserstein} applies it to the Euler and midpoint pushforwards. The constant first estimate is required only almost surely. The target law can be arbitrary with finite second moment about the chosen center.

For Corollary~\ref{cor:robust}, \texttt{Queries.endpoint\_stability} uses \texttt{Queries.transport\_triangle}, the dilation identity and the common-draw coupling. The hypotheses include finite second moments for the target, midpoint and the doubled Euler law on a standard Borel space.

\paragraph{Grid, readout and transport bounds.}
In Corollary~\ref{cor:shiftlog}, \texttt{Paper.shift\_floor} uses the limit of the last interval and the finite mesh bound for arbitrary measurable gates. Theorem~\ref{thm:readout} uses a finite program on eight labeled atoms with sign assignments as the coupling variables. The results \texttt{Readout.optima}, \texttt{Readout.lower}, \texttt{Readout.attained} and \texttt{Readout.reversal} check the regressions, all feasible assignment costs, attainment and the two changes. For Corollary~\ref{cor:tests}, \texttt{Queries.coupling\_tests} proves the two signs of the dilation expression used with Corollary~\ref{cor:twoW}. For Theorem~\ref{thm:rollout}, \texttt{Queries.path\_defect} proves the pointwise recursion and \texttt{Queries.transport\_defect} bounds the distance change using the common coupling and integration.

\paragraph{Geometry and integration.} Proposition~\ref{prop:features} uses \texttt{Paper.nested\_features} for nested real subspaces admitting orthogonal projections. The results \texttt{Interaction.residual\_space} and \texttt{Interaction.gain} identify the added directions and characterize strict gain by a nonzero inner product. The spaces generated by the individual heads are the application given in Appendix~\ref{app:features}. The gradient and Hessian in Propositions~\ref{prop:pullback} and~\ref{prop:curvature} use orthonormal coordinates and the stated differentiability assumptions. The finite-dataset objective sums the losses. The vector integration bounds in Proposition~\ref{prop:vector_exp_order} use the maximum norm and require a uniform Taylor remainder. Second order requires cancellation along the exact trajectory after any safeguarding. 
\begin{center}
\begin{minipage}{\linewidth}
\centering\small\captionsetup{type=table}
\caption{Scope of the formal results. The last column identifies assumptions and differences between the analytical and machine-checked arguments. The statement index maps each numbered claim to Lean declarations.}\label{tab:proofsnew}
\setlength{\tabcolsep}{4pt}\renewcommand{\arraystretch}{1.15}
\begin{tabular}{@{}>{\raggedright\arraybackslash}p{.14\linewidth}>{\raggedright\arraybackslash}p{.40\linewidth}>{\raggedright\arraybackslash}p{.415\linewidth}@{}}\toprule
Claim & Checked in Lean & Assumptions and scope\\\midrule
Thm.~\ref{thm:separation} & Sharp mixture bounds, independent endpoint conditional means, posterior risk limit, continuity equation and vector flow. & Standard Gaussian endpoints are independent within each label. The scores use explicit versions of the conditional velocities.\\
Thm.~\ref{thm:adaptive} & Time-only optimum and flow, positive integrated risk gap, both endpoint laws and strict cost ordering. & The field is fixed even at null states. Modifying a velocity on a null set may change an Euler step.\\
Thm.~\ref{thm:budget} & Both orders of limits, fixed-grid and fixed-dimensional reversals, one-step collapse. & The proof uses common-source couplings. Numerical quantile evaluation is separate.\\
Thm.~\ref{thm:bounded} & Tilted Gaussian moments, coordinatewise optimality, strict integrated risk improvement and both fixed-grid cost limits. & One bounded radial feature. The number and locations of solver queries are fixed independently of dimension.\\
Thm.~\ref{thm:growing} & Time-only limit, coarse and fine power-grid costs, radial identity and convergence to the two selected scales. & On fine grids a signed estimate selects the component without drawing a label from the posterior. See Appendix~\ref{app:formalgrid}.\\
Thm.~\ref{thm:critical} & Gaussian fluctuation law, finite Euler prefixes, continuous threshold, terminal vector cost, both ratio limits and existence of a crossing. & Fixed positive scales and exponent. The cost transfer uses convergence away from the threshold and a second-moment estimate.\\
Thm.~\ref{thm:log} & Sublogarithmic cost lower bound including one call. Existence, call count and convergence of the inverse grid in Eq.~\eqref{eq:logmesh}. & Grids are common to all draws. The construction takes at least two steps, which leaves the asymptotic formula unchanged.\\
Thm.~\ref{thm:boundedlog} & Fitted gain, early selection, tail tracking, sublogarithmic obstruction, threshold lower bound and inverse-grid consistency. & Same bounded feature and scales as Theorem~\ref{thm:bounded}. One common deterministic Euler grid per dimension.\\
Thm.~\ref{thm:adaptlimit} & Blended Euler recursion, both necessary conditions, matching upper bound and stability under radial gain errors. & Sufficiency uses measurable gains between the two component slopes and the uniform error in Eq.~\eqref{eq:gainerror}.\\
Thm.~\ref{thm:times} & Population odds, state-dependent Euler bound, $L^2$ and probability limits, schedule rigidity and a uniform-grid counterexample. & Fixed schedules are continuous maps $[0,1]\to[0,1]$. The extension outside the interval is derived in Lean.\\
Prop.~\ref{prop:shared}, Cor.~\ref{cor:twoW} & Shared queries, covariance, spread, dilation of couplings and the exact transport gap. & The cost test requires a constant first estimate, measurable output and finite second moments.\\
Prop.~\ref{prop:unique} & Gaussian cutoff, rational orbit bounds, derivative control and uniqueness of the limiting cost crossing in $(1.9039,1.9041)$. & The uniqueness statement uses the specified scales and uniform grid. Other positive exponents have an existence result.\\
Prop.~\ref{prop:partial} & Weighted $L^2$ isometry, closed range, Gaussian projection, exact excess, unique feasible optimum and scalar representation. & Population law with prescribed label velocities and arbitrary positive component weights.\\
Cors.~\ref{cor:trade}, \ref{cor:shift} & Score threshold, joint infimum, conditional kernel, centered path and velocity law, translated ODE, Euler and transport costs. & For each observation the chosen kernel is explicit. Averaging is over conditional scores. The marginal score can differ.\\
\bottomrule\end{tabular}
\end{minipage}
\end{center}

\subsection{From population regression to transport}
\paragraph{The mixture and the strict comparison.}
For a coupling of the two components, interpolation gives a candidate for the common output. Conversely, gluing two couplings along that output gives the required lower bound on every candidate. The result \texttt{sharp\_mixture} combines this argument with the two mixture couplings. The theorem \texttt{scale\_identity} transports any coupling to a second target scale by rescaling its second coordinate, then reverses the two roles. In particular, writing $m_2(H)$ for the second moment and $G_b$ for the dilation of a common law $G$ by $b>0$, it gives
\[
 aW_2^2(H,G_b)-bW_2^2(H,G_a)
 =(a-b)m_2(H)+ab(b-a)m_2(G).
\]
This gives Eq.~\eqref{eq:barygap} after weighting. The declarations \texttt{reversal}, \texttt{threshold} and \texttt{optimum} prove the strict endpoint comparison and both score claims. The proof of \texttt{gaussian\_ratio} applies \texttt{sharp\_estimate} to the Euclidean image of the standard product Gaussian. Its error in Eq.~\eqref{eq:sharpquant} depends on the second moment of the normalized radius fluctuation.
\subsection{From Gaussian regression to a transporting characteristic}\label{app:flowlean}
We give the construction used in \texttt{AVF.Radial.flow}. It proves the law at every time without invoking uniqueness of a weak continuity equation. Use elapsed time $x$, prior $p$, component scales $a,b$, and $C_j(x)=\sqrt{\sigma^2(1-x)^2+s_j^2x^2}$ with $s_0=a$ and $s_1=b$. Let $\rho_j$ be the centered Gaussian density of scale $C_j$ and $g_j=C_j'/C_j$. The elapsed-time velocity has the opposite sign to the velocity in the original $t$ coordinate.

\paragraph{The regression measure.}
In \texttt{AVF.Regression}, \texttt{dilation\_formula} identifies the scaled product Gaussian with the density measure. The declarations \texttt{post\_eq} and \texttt{posterior\_gain} identify the posterior and its log odds at any state. In particular, writing $m$ for the scalar gain,
\[
 [p\rho_0+(1-p)\rho_1]m=p\rho_0 g_0+(1-p)\rho_1g_1 .
\]
The identity holds pointwise, including at zero. Differentiating the density and each coordinate of the flux gives \texttt{continuity\_eq}. For the balanced prior, \texttt{balanced\_step} identifies $1+h m$ with the multiplier evaluated in the discrete recursion. The population objective takes the two label velocities as inputs.

\paragraph{Matching a radius and a direction.}
Put $e(z)=z/\|z\|$ off the origin and $e(0)=0$. For a standard Gaussian input $Z$ define
\[
 \phi_d(u)=(2\pi)^{-d/2}\int_0^u v^{d-1}e^{-v^2/2}\,\dd v,\qquad
 F_x(R)=p\phi_d(R/C_0(x))+(1-p)\phi_d(R/C_1(x)).
\]
The angular mass is omitted from $\phi_d$. For any Borel direction set $D$, integration in polar coordinates gives
\[
 \Pr\{e(Z)\in D,\ \|Z\|\le u\}=\omega(D)\phi_d(u)
\]
with the same angular measure $\omega$ for every positive dilation. Hence the mixture probability at radius $R$ is $\omega(D)F_x(R)$. The map from a vector to its direction and radius is measurable and injective. Equality on these sets determines the full vector law by rectangle uniqueness (\texttt{cone\_ext}).

For $u=\|z\|$, solve $F_x(R)=\phi_d(u)$ on the nonnegative axis. The left side is continuous and strictly increasing. Zero and $u\max_j C_j(x)$ bracket a solution. The radius is monotone in $u$, so $Y_x(z)=R e(z)$ is measurable for each $x$. Applying the preceding probability formula at the inverse radius proves the pushforward identity (\texttt{push\_law}).

\paragraph{Why the quantile path follows the field.}
For $R>0$, differentiation along $R+h v$ at time $x+h$ gives
\[
 \left.\frac{\dd}{\dd h}F_{x+h}(R+hv)\right|_{h=0}
 =R^{d-1}\big[p\rho_0(Y_x)+(1-p)\rho_1(Y_x)\big]\big[v-m(Y_x,x)R\big].
\]
Here we used $\phi_d'(R/C_j)/C_j=R^{d-1}\rho_j(Y_x)$. The prefactor is positive. Slopes on either side of $mR$ bound the difference quotients of the solution by strict monotonicity in $R$. Letting the slopes approach $mR$ gives $R'=mR$. This is the argument in \texttt{implicit\_velocity} and \texttt{path\_deriv}. At zero the constant solution suffices. Thus $Y_0=\sigma z$, $Y'_x=m(Y_x,x)Y_x$ and $Y_1$ has the desired mixture law.

\subsection{Grid error and the random initial radius}\label{app:formalgrid}\label{app:proofpath}
\paragraph{Tangent deficit.} Write $C_b(x)^2=\sigma^2(1-x)^2+b^2x^2$ and $g_b=C_b'/C_b$. For $0\le x<y=x+h\le1$ put $A=C_b(x)$, $B'=C_b(y)$ and $N=\sigma^2(1-x)(1-y)+b^2xy$. The identity $(AB')^2-N^2=\sigma^2 b^2h^2$ gives
\[
 1-\frac{C_b(x)(1+hg_b(x))}{C_b(y)}
 =\frac{\sigma^2 b^2h^2}{AB'(AB'+N)} .
\]
For a target scale $b$, let $m_b=\min(\sigma^2,b^2)/2$ and $M_b=\sigma^2+b^2$. Then $m_b\le C_b^2\le M_b$. The Gram identity above and $0\le N\le C_b(x)C_b(y)$ give
\[
 \frac{\sigma^2b^2}{2M_b^2}h^2
 \le 1-\frac{C_b(x)(1+h g_b(x))}{C_b(y)}
 \le \frac{\sigma^2b^2}{m_b^2}h^2 .
\]
The lemma \texttt{local\_grid} proves both inequalities, and \texttt{telescope} cancels the scale ratios. Together with the balanced gain gap, these estimates supply grid constants that depend only on the scales.

\paragraph{Retaining the label.}
For each output coupling, \texttt{latent\_plan} uses conditional laws on standard Borel spaces twice. The first marginal of the resulting joint law is the original source. The second is a fresh Gaussian with an attached balanced label, and the two deterministic output maps recover the prescribed coupling. The label may depend on the numerical source under this law. The lemma \texttt{tag\_error} integrates the target error separately on its two components. The reverse triangle inequality in \texttt{radius\_cost} bounds the radial discrepancy by the plan cost divided by $d$. Taking the infimum in \texttt{wasserstein\_grid} gives the estimate of Appendix~\ref{app:times} for the actual output law. Convergence in probability follows from the second-moment estimate in \texttt{vanishing\_probability}.
\paragraph{The variable that determines selection.}
Write $s=\sigma^2$, $a=s_0$, $b=s_1$, $\delta=d^{-1/4}$ and $Y_d=\|Z\|-\sqrt d$ for a standard Gaussian vector $Z$. For a numerical radius $R_i=\|Y_i^{\rm num}\|/\sqrt d$ at elapsed time $x_i<1$, use
\[
 v_i=\frac{x_i}{\delta(1-x_i)},\qquad
 z_i=\frac{R_i/[\sigma(1-x_i)]-1}{\delta^2}-\alpha v_i^2,\qquad
 \alpha=\frac{a^2+b^2}{4s},\qquad \beta=\frac{b^2-a^2}{2s}.
\]
Thus $z_0=Y_d$. In \texttt{Fluctuation.chi\_limit}, linearization at $\sqrt d$ reduces the problem to the ordinary central limit theorem for the sum of centered squared coordinates. The characteristic functions of $Y_d$ and $(\|Z\|^2-d)/(2\sqrt d)$ differ by at most $2|t|/\sqrt d$ at frequency $t$. In particular the limit $Y\sim\mathcal N(0,1/2)$ has no atom at a deterministic threshold.

\paragraph{Critical and fine grids.}
At a positive finite limiting ratio, \texttt{Layer.critical\_prefix} proves convergence at every fixed step of the actual Euler iteration. The finite-prefix limit retains the term $-\alpha(\Delta v_i)^2$ from subtracting successive quadratic centers. For $Y$ on either side of the threshold, a sufficiently long finite prefix enters a neighborhood of the corresponding component (\texttt{Layer.tail\_limit}).

For fine grids Lean uses a direct estimate on the iteration. Under Eq.~\eqref{eq:gainerror}, the update of $z$ has the form $\Delta z_i=\Delta v_i\,F(\delta^2,\Delta v_i,u_i,v_i,z_i)$ with $|u_i|\le\varepsilon_d$. On compact sets the drift converges uniformly as its first three arguments vanish to $\beta v\tanh(\beta v^2z)$ (\texttt{Fine.consistency}). Fix a nonzero limiting fluctuation and choose $j=\pm1$ and $t>0$ so that $t\le jz_0\le3t$ in a neighborhood of it. On a fixed bounded $v$ interval and for sufficiently small errors and steps, \texttt{Fine.track} gives
\[
 \left|jz_k-jz_0-\frac{\beta}{2}v_k^2\right|
 \le \left(2\beta+\frac{2}{jz_0}+2\right)v_k .
\]
Consequently the selected scale is $c=b$ for positive fluctuations and $c=a$ for negative ones. First choose a large fixed $M$, then take $d$ large. At the first node $x_k\ge M\delta$, the relative radius error $E_k=|R_k/C_c(x_k)-1|$ is at most $\epsilon x_k^2$ for a sufficiently small fixed $\epsilon$.

\paragraph{Why the selection persists.}
With sufficiently small relative steps after entry, \texttt{Tail.control} bounds the terminal error by
\[
 E_N\le E_k+K\sum_i h_i^2+D\big[\varepsilon_d+H\exp(-q d x_k^4)\big],
 \qquad q=\frac{(b^2-a^2)^2}{16(s+b^2)^2},
\]
where $K,D,H$ depend only on the scales. The final exponential is bounded by $\exp(-qM^4)$. The power grid with $\kappa\to\infty$ and the inverse grid both satisfy these step conditions. For the latter, \texttt{Fine.log\_upper} constructs the nodes, proves $N\le(3/\eta+2)\log d$ eventually, and handles both full adaptation and constant blends with $w_d\to1$. The declaration \texttt{Fine.radial\_upper} derives the same conclusion from the gain inequalities for a measurable radial solver.

\paragraph{From branch probabilities to vector cost.}
The coefficient converges locally away from the threshold $z_*$. Bounded coefficients and Gaussian radius concentration make the squared discrepancy from the selected two-scale law negligible. The mass assigned to $b$ tends to $\Pr(Y>z_*)$ by continuity at the threshold. Matching the common mass at each scale leaves precisely $(1/2-\Pr(Y>z_*))(b-a)^2$ in normalized squared cost (\texttt{Branch.criterion}). For fine grids $z_*=0$. A separate proof of the radial identity projects couplings by the norm and lifts scalar couplings with a common independent direction. This argument verifies the limiting cost without requiring a pathwise coupling to the exact ODE on the initial interval.

\subsection{Interfaces and boundary cases}
\paragraph{Deriving the 19 entries of Table~\ref{tab:gradient_all}.}
For a scalar output, pad the input by unused coordinates to get $z=(a,b,c,d)$. Fix the state, observation and prescribed coefficients. The theorem \texttt{Table.chain} differentiates the velocity along four differentiable scalar paths. Specializing these paths to $z+\tau h$ gives \texttt{Table.along}. The theorem \texttt{Table.differentiable} proves differentiability of the output map on the product space. Uniqueness of the derivative along each line therefore identifies its Fr\'echet derivative on $h$. Evaluating on the four coordinate directions gives the row in \texttt{Table.actual\_row}. The results \texttt{all\_multipliers} and \texttt{loss\_multiplier} square and sum those entries for velocity and half squared loss, respectively. This is the Euclidean sum of squared coordinate partials, which is independent of the choice of equivalent product norm used to define differentiability.

\paragraph{Reachability and invariance.}
The result \texttt{Table.scalar\_range} proves both directions of the budget criterion. If the reference vector vanishes, every dot product is zero. Otherwise the minimum-energy allocation witnesses the entire interval. The result \texttt{residual\_floor} then follows from the triangle inequality. Four Boolean selectors encode the constant, observation, state and cross monomials. The declarations \texttt{frozen}, \texttt{state\_factor}, \texttt{joint\_zero} and \texttt{factorization} yield the classification in Table~\ref{tab:inv}.

\paragraph{A lower bound from signs.}
For a scalar state product, \texttt{Completion.ac\_state\_sign} applies to an absolutely continuous solution and an integrable along-path coefficient. The result \texttt{SignCost.product\_cost} uses that statement to identify the terminal CDF at zero. It combines the two projections in \texttt{SignCost.both\_bands}. The proof orders the ranks in opposite directions for the two half-lines and integrates only the interval between the source and target CDF values at zero. It assumes finite second moments of the output and target and allows either distribution to have atoms.

\paragraph{From hypotheses to the two floors.}
The result \texttt{Principal.from\_feasible\_fields} starts with any feasible pair having finite weighted error. It derives integrability of the pointwise floor, constructs the measurable minimizing pair and gives the risk gap against every measurable finite-risk competitor. The result \texttt{Claims.trajectory\_to\_floor} uses the coupled paths, initial distance, two field envelopes and terminal laws. It derives the displacement cap and then applies the relaxed target bound. Its assumptions include the nonnegative budget given by Eq.~\eqref{eq:budget} and the target and output second moments.

\paragraph{Conditional solvers.}
The result \texttt{LocalSampler.path\_eq} centers the recursion before taking its law. The result \texttt{same} proves score equality for each observation. The result \texttt{averaged} integrates conditional scores over an arbitrary observation law. The results \texttt{fixed}, \texttt{growing} and \texttt{transition} specialize to the fixed mesh, the coarse and fine power grids and the continuous critical curve. The results \texttt{log\_lower}, \texttt{necessary} and \texttt{sufficient} transfer the lower bound and exhibit a common sufficient grid for blends tending to full adaptation.

\FloatBarrier
\section{Generative Anchored Fields as an endpoint baseline}\label{app:gaf}
\paragraph{What changes in the objective.}\label{sec:gafmath}
Generative Anchored Fields (GAF) \citep{deressa2025gaf} predict two endpoints on the linear path $Y_t=(1-t)Z+tS$ from source to target. For restoration $Z=X+\sigma\epsilon$, so this clock runs opposite to the restoration clock in the main text. Write $w=(Y_t,t,C)$ for the input with optional condition $C$, and $\bar w=(Y_t,1-t,C)$. With shared features $h$ and affine residual heads $H_J,H_K$, the predictions and velocity are
\[
 J=(1-t)Y_t+H_J(w),\qquad K=tY_t+H_K(w),\qquad
 K-J=(2t-1)Y_t+W h(w)+b .
\]
Here $W,b$ are differences of the active heads' weights and biases. The resulting velocity has an affine readout and a fixed state term. GAF trains both endpoints with a complementary-time penalty using the loss
\begin{align*}
 \mathcal L_{\rm GAF}={}&\E\big[(1-t)\|J-Z\|^2+t\|K-S\|^2\big]
 +.003\,\E\big[(1-t)\|H_J(w)\|^2+t\|H_K(w)\|^2\big]\\
 &+.002\,\E\big[\|H_J(w)+H_K(\bar w)\|^2+\|H_K(w)+H_J(\bar w)\|^2\big].
\end{align*}
Even a common shift of both heads, which cancels in $K-J$, can change this loss.

\paragraph{Comparison of three-seed means.}\label{app:gaftrained}
Each domain uses one GAF recipe with three seeds and two samplers. GAF-ODE integrates $K-J$ by Euler. Iterative endpoint refinement (GAF-IER) starts from $\widehat S=Z$ and updates $\widehat S\leftarrow K((1-t)Z+t\widehat S,t,C)$ along the sampling grid. Table~\ref{tab:gafpaired} compares these summaries with Euler on the velocity predictors at four nominal evaluations. We use the planar benchmark panel and the single 64-draw synthetic panel (Appendix~\ref{app:draws}). The grids, internal calls and runtimes may differ. We compare means within rows, counting the two conditional generation classes separately. Several rows use the same fitted networks.

\paragraph{Unit of comparison.}\label{app:gafscope}
For the planar, synthetic, image and speech studies we compute the Linear and AVF means and sample standard deviations from individual seed scores (three columns in 58 rows). For GAF and the Gaussian witness we have only three-seed summaries. The available GAF results omit the implementation and individual seed scores. We therefore report comparisons of stratum means. The summaries alone do not in general determine paired win counts or the covariance between methods.

\paragraph{When field quality fails to predict the endpoint.}
LearnedAffine, GatedAffine and Linear each have lower field MSE than GAF on all five planar strata. Each also has lower SWD$^2$ than GAF-ODE on five strata and GAF-IER on three. GAF-IER gives the lowest mean SWD$^2$ on the two-component mixture and two moons. On two moons the difference from Linear is only $.00002$ in unscaled units at the displayed precision. In synthetic restoration, DualAffine, StateAffine and Linear each have lower field MSE than GAF on all nine laws, yet each improves on GAF-ODE in six endpoint comparisons and GAF-IER in three. DualAffine beats GAF-IER on gain-dominant corruption, clipping and random gain (Multiplicative, Nonlinear clipping and Random multiplicative in the table). For the Gaussian witness, Linear has the lowest mean endpoint cost in regime 0 and GAF-IER in regime 1.

\paragraph{Paired reconstruction.}
DualAffine and LearnedAffine each have higher mean PSNR than both GAF samplers in all 18 image strata. In speech, Linear, DualAffine and O-terminal improve on both GAF samplers for each of six metrics on each of two test sets. These comparisons change both the training objective and the numerical method. The aggregate controls in Appendix~\ref{app:robust} give a closer comparison of readouts.

\begingroup
\scriptsize
\setlength{\tabcolsep}{2.2pt}
\captionsetup{singlelinecheck=false,width=0.78\linewidth}
\setlength{\LTcapwidth}{0.78\linewidth}
\setlength{\LTleft}{\fill}
\setlength{\LTright}{\fill}
\begin{longtable}{@{}p{.21\linewidth}p{.09\linewidth}rrrrr@{}}
\caption{Four nominal evaluations. Mean $\pm$ sample SD across three seeds, with the best mean in bold. GAF field MSE is shared by both samplers. PSNR and SI-SDR use dB, WER uses percent and image levels are normalized.}\label{tab:gafpaired}\\
\toprule
\endfirsthead
\multicolumn{7}{@{}l}{\tablename\ \thetable\ (continued)\quad Trained methods at four evaluations}\\*
\toprule
\endhead
\midrule\multicolumn{7}{r@{}}{Continued on next page}\\
\endfoot
\bottomrule
\endlastfoot
Benchmark stratum & Metric & Linear & AVF 1 & AVF 2 & GAF-ODE & GAF-IER\\*
\midrule\multicolumn{7}{@{}l}{\textbf{Generative endpoints}\quad AVF 1 = LearnedAffine, AVF 2 = GatedAffine}\\*
\multicolumn{7}{@{}l}{\emph{Scores in $10^{-3}$ units.}}\\*
Class-conditional (0) & SWD$^2\downarrow$ & $28.72\pm0.23$ & $28.57\pm0.35$ & $\mathbf{28.43\pm1}$ & $32.16\pm0.58$ & $38.96\pm1.8$\\
Class-conditional (1) & SWD$^2\downarrow$ & $25.37\pm0.4$ & $24.95\pm0.19$ & $\mathbf{24.49\pm0.67}$ & $27.72\pm0.52$ & $34.57\pm0.8$\\
Eight Gaussians & SWD$^2\downarrow$ & $19.75\pm0.35$ & $\mathbf{18.96\pm0.23}$ & $19.09\pm0.18$ & $26.69\pm0.34$ & $26.36\pm2.4$\\
Gaussian mixture & SWD$^2\downarrow$ & $57.48\pm0.8$ & $56.26\pm7.7$ & $56.26\pm1.9$ & $58.6\pm0.99$ & $\mathbf{53.42\pm1.5}$\\
Two moons & SWD$^2\downarrow$ & $67.48\pm1.4$ & $69.92\pm0.97$ & $70.58\pm0.63$ & $75.19\pm0.16$ & $\mathbf{67.46\pm2.4}$\\
\midrule\multicolumn{7}{@{}l}{\textbf{Synthetic endpoints}\quad AVF 1 = DualAffine, AVF 2 = StateAffine}\\*
Benchmark stratum & Metric & Linear & AVF 1 & AVF 2 & GAF-ODE & GAF-IER\\*\midrule
\multicolumn{7}{@{}l}{\emph{Scores in $10^{-3}$ units.}}\\*
Convolution + noise & cSWD$^2\downarrow$ & $23.35\pm0.046$ & $23.55\pm0.05$ & $23.4\pm0.029$ & $24.04\pm0.22$ & $\mathbf{22.43\pm0.85}$\\
Convolution only & cSWD$^2\downarrow$ & $22.51\pm0.95$ & $22.69\pm0.71$ & $23.27\pm0.27$ & $\mathbf{21.79\pm0.21}$ & $22.43\pm1$\\
Additive & cSWD$^2\downarrow$ & $25.32\pm0.033$ & $25.41\pm0.028$ & $25.28\pm0.0076$ & $24.73\pm0.087$ & $\mathbf{23.42\pm0.13}$\\
Mixed & cSWD$^2\downarrow$ & $26.02\pm0.046$ & $26.02\pm0.022$ & $25.96\pm0.016$ & $26.91\pm0.27$ & $\mathbf{24.79\pm0.13}$\\
Multiplicative & cSWD$^2\downarrow$ & $10.03\pm0.0081$ & $10.03\pm0.0055$ & $\mathbf{9.962\pm0.0099}$ & $10.24\pm0.059$ & $10.22\pm0.12$\\
Missing coordinates & cSWD$^2\downarrow$ & $28.95\pm1.1$ & $28.89\pm0.65$ & $27.97\pm0.87$ & $31.07\pm1.6$ & $\mathbf{27.52\pm2}$\\
Non-Gaussian additive & cSWD$^2\downarrow$ & $27.1\pm0.38$ & $27.64\pm0.067$ & $27.46\pm0.31$ & $\mathbf{25.24\pm0.37}$ & $25.32\pm0.26$\\
Nonlinear clipping & cSWD$^2\downarrow$ & $18.92\pm0.16$ & $\mathbf{18.18\pm0.12}$ & $18.61\pm0.048$ & $23.89\pm0.4$ & $21.16\pm0.24$\\
Random multiplicative & cSWD$^2\downarrow$ & $13.65\pm0.032$ & $13.64\pm0.0078$ & $\mathbf{13.44\pm0.023}$ & $15.09\pm0.071$ & $14.25\pm0.13$\\
\midrule\multicolumn{7}{@{}l}{\textbf{Gaussian witness endpoints}\quad AVF 1 = R-Dyn, AVF 2 = DualAffine}\\*
Benchmark stratum & Metric & Linear & AVF 1 & AVF 2 & GAF-ODE & GAF-IER\\*\midrule
\multicolumn{7}{@{}l}{\emph{Scores in $10^{-3}$ units.}}\\*
Regime 0 & $W_2^2\downarrow$ & $\mathbf{1.516\pm0.21}$ & $2.685\pm0.036$ & $1.524\pm0.04$ & $2.001\pm0.056$ & $4.146\pm0.41$\\
Regime 1 & $W_2^2\downarrow$ & $98.41\pm4.8$ & $83.97\pm2.8$ & $84.76\pm5.6$ & $58.02\pm13$ & $\mathbf{41.83\pm10}$\\
\midrule\multicolumn{7}{@{}l}{\textbf{Image restoration}\quad AVF 1 = LearnedAffine, AVF 2 = DualAffine}\\*
Benchmark stratum & Metric & Linear & AVF 1 & AVF 2 & GAF-ODE & GAF-IER\\*\midrule
CBSD68 / gaussian / 0.05882 & PSNR$\uparrow$ & $27.24\pm0.46$ & $28.28\pm0.49$ & $\mathbf{28.48\pm0.14}$ & $26.29\pm0.76$ & $25.37\pm2$\\*
CBSD68 / gaussian / 0.09804 & PSNR$\uparrow$ & $26.65\pm0.44$ & $27.58\pm0.29$ & $\mathbf{27.92\pm0.19}$ & $25.71\pm0.57$ & $24.77\pm1.9$\\*
CBSD68 / gaussian / 0.1961 & PSNR$\uparrow$ & $23.52\pm0.47$ & $24.31\pm0.35$ & $\mathbf{24.8\pm0.43}$ & $23.47\pm0.36$ & $22.46\pm1.2$\\*
Kodak24 / gaussian / 0.05882 & PSNR$\uparrow$ & $27.49\pm0.52$ & $28.6\pm0.5$ & $\mathbf{29.02\pm0.14}$ & $26.14\pm0.86$ & $25.32\pm1.9$\\*
Kodak24 / gaussian / 0.09804 & PSNR$\uparrow$ & $26.91\pm0.53$ & $27.92\pm0.3$ & $\mathbf{28.41\pm0.22}$ & $25.59\pm0.62$ & $24.73\pm1.8$\\*
Kodak24 / gaussian / 0.1961 & PSNR$\uparrow$ & $23.69\pm0.63$ & $24.59\pm0.43$ & $\mathbf{25.11\pm0.55}$ & $23.41\pm0.25$ & $22.43\pm1.2$\\*
CBSD68 / inpaint / 0.1 & PSNR$\uparrow$ & $29.34\pm2.3$ & $30.79\pm2.4$ & $\mathbf{33.06\pm1.2}$ & $29.05\pm0.72$ & $27.05\pm0.72$\\*
CBSD68 / inpaint / 0.3 & PSNR$\uparrow$ & $26.85\pm1.7$ & $28.1\pm1.9$ & $\mathbf{29.25\pm0.93}$ & $26.58\pm0.87$ & $25.36\pm0.82$\\*
CBSD68 / inpaint / 0.5 & PSNR$\uparrow$ & $24\pm1.5$ & $24.89\pm1.2$ & $\mathbf{25.34\pm0.93}$ & $23.9\pm0.39$ & $24.02\pm0.46$\\*
Kodak24 / inpaint / 0.1 & PSNR$\uparrow$ & $29.61\pm2.2$ & $31.2\pm2.4$ & $\mathbf{33.6\pm1.2}$ & $29.52\pm0.56$ & $27.2\pm1.1$\\*
Kodak24 / inpaint / 0.3 & PSNR$\uparrow$ & $27.05\pm1.9$ & $28.5\pm2.1$ & $\mathbf{29.79\pm0.89}$ & $26.98\pm0.78$ & $25.57\pm0.85$\\*
Kodak24 / inpaint / 0.5 & PSNR$\uparrow$ & $24.17\pm1.9$ & $25.23\pm1.4$ & $\mathbf{25.92\pm0.94}$ & $24.24\pm0.57$ & $24.29\pm0.36$\\*
CBSD68 / speckle / 0.1 & PSNR$\uparrow$ & $28.35\pm1.5$ & $30.11\pm0.033$ & $\mathbf{30.8\pm0.12}$ & $27.46\pm0.69$ & $25.89\pm1.7$\\*
CBSD68 / speckle / 0.2 & PSNR$\uparrow$ & $27.21\pm1.1$ & $28.57\pm0.15$ & $\mathbf{29.16\pm0.12}$ & $26.45\pm0.52$ & $25.04\pm1.5$\\*
CBSD68 / speckle / 0.3 & PSNR$\uparrow$ & $25.38\pm0.8$ & $26.28\pm0.33$ & $\mathbf{26.67\pm0.048}$ & $25.12\pm0.35$ & $23.89\pm1.4$\\*
Kodak24 / speckle / 0.1 & PSNR$\uparrow$ & $28.53\pm1.6$ & $30.4\pm0.045$ & $\mathbf{31.12\pm0.19}$ & $27.66\pm0.89$ & $25.72\pm1.6$\\*
Kodak24 / speckle / 0.2 & PSNR$\uparrow$ & $27.4\pm1.3$ & $28.83\pm0.16$ & $\mathbf{29.52\pm0.17}$ & $26.62\pm0.66$ & $24.91\pm1.5$\\*
Kodak24 / speckle / 0.3 & PSNR$\uparrow$ & $25.57\pm0.94$ & $26.52\pm0.37$ & $\mathbf{26.99\pm0.057}$ & $25.23\pm0.43$ & $23.79\pm1.4$\\
\midrule\multicolumn{7}{@{}l}{\textbf{Speech enhancement}\quad AVF 1 = DualAffine, AVF 2 = O-terminal}\\*
Benchmark stratum & Metric & Linear & AVF 1 & AVF 2 & GAF-ODE & GAF-IER\\*\midrule
DNS & OVRL$\uparrow$ & $2.629\pm0.022$ & $\mathbf{2.732\pm0.01}$ & $2.692\pm0.021$ & $2.383\pm0.23$ & $2.5\pm0.093$\\
DNS & ESTOI$\uparrow$ & $0.7532\pm0.0051$ & $0.781\pm0.0011$ & $\mathbf{0.7868\pm0.0012}$ & $0.6275\pm0.093$ & $0.6813\pm0.07$\\
DNS & PESQ$\uparrow$ & $1.492\pm0.019$ & $1.58\pm0.0077$ & $\mathbf{1.651\pm0.0021}$ & $1.215\pm0.1$ & $1.307\pm0.13$\\
DNS & SI-SDR$\uparrow$ & $10.19\pm0.071$ & $10.86\pm0.041$ & $\mathbf{11.06\pm0.073}$ & $6.439\pm2.2$ & $8.045\pm1.5$\\
DNS & STOI$\uparrow$ & $0.8761\pm0.0023$ & $0.8905\pm0.00074$ & $\mathbf{0.8921\pm0.00047}$ & $0.7929\pm0.067$ & $0.8329\pm0.047$\\
DNS & WER$\downarrow$ & $14.69\pm0.84$ & $12.98\pm0.14$ & $\mathbf{12.33\pm0.28}$ & $25.3\pm12$ & $19.02\pm7.2$\\
VoiceBank+DEMAND & OVRL$\uparrow$ & $2.733\pm0.013$ & $\mathbf{2.805\pm0.015}$ & $2.766\pm0.0054$ & $2.47\pm0.22$ & $2.578\pm0.11$\\
VoiceBank+DEMAND & ESTOI$\uparrow$ & $0.759\pm0.007$ & $0.7834\pm0.0013$ & $\mathbf{0.7929\pm0.00047}$ & $0.6329\pm0.088$ & $0.6805\pm0.062$\\
VoiceBank+DEMAND & PESQ$\uparrow$ & $2.03\pm0.019$ & $2.124\pm0.012$ & $\mathbf{2.223\pm0.014}$ & $1.512\pm0.22$ & $1.675\pm0.23$\\
VoiceBank+DEMAND & SI-SDR$\uparrow$ & $15.29\pm0.058$ & $15.83\pm0.078$ & $\mathbf{15.9\pm0.053}$ & $9.719\pm2.8$ & $11.7\pm1.9$\\
VoiceBank+DEMAND & STOI$\uparrow$ & $0.8914\pm0.004$ & $0.9034\pm0.00091$ & $\mathbf{0.9082\pm0.00027}$ & $0.8163\pm0.056$ & $0.8487\pm0.039$\\
VoiceBank+DEMAND & WER$\downarrow$ & $8.164\pm0.5$ & $6.724\pm0.091$ & $\mathbf{6.016\pm0.082}$ & $17.86\pm10$ & $12.87\pm6.8$\\
\midrule\multicolumn{7}{@{}l}{\textbf{Generative field}\quad AVF 1 = LearnedAffine, AVF 2 = GatedAffine}\\*
Benchmark stratum & Metric & Linear & AVF 1 & AVF 2 & GAF-ODE & GAF-IER\\*\midrule
\multicolumn{7}{@{}l}{\emph{Scores in $10^{-3}$ units.}}\\*
Class-conditional (0) & MSE$\downarrow$ & $0.4362\pm0.047$ & $\mathbf{0.2837\pm0.038}$ & $0.3191\pm0.049$ & $2.572\pm0.24$ & --\\
Class-conditional (1) & MSE$\downarrow$ & $0.3988\pm0.0068$ & $\mathbf{0.271\pm0.034}$ & $0.2988\pm0.041$ & $2.57\pm0.11$ & --\\
Eight Gaussians & MSE$\downarrow$ & $2.047\pm0.29$ & $\mathbf{1.601\pm0.12}$ & $1.767\pm0.069$ & $4.53\pm0.047$ & --\\
Gaussian mixture & MSE$\downarrow$ & $0.4054\pm0.06$ & $0.2903\pm0.022$ & $\mathbf{0.286\pm0.044}$ & $0.9283\pm0.12$ & --\\
Two moons & MSE$\downarrow$ & $3.135\pm0.45$ & $\mathbf{2.199\pm0.087}$ & $2.42\pm0.22$ & $4.603\pm0.2$ & --\\
\midrule\multicolumn{7}{@{}l}{\textbf{Synthetic field}\quad AVF 1 = DualAffine, AVF 2 = StateAffine}\\*
Benchmark stratum & Metric & Linear & AVF 1 & AVF 2 & GAF-ODE & GAF-IER\\*\midrule
\multicolumn{7}{@{}l}{\emph{Scores in $10^{-3}$ units.}}\\*
Convolution + noise & MSE$\downarrow$ & $0.633\pm0.015$ & $\mathbf{0.3647\pm0.0061}$ & $0.5459\pm0.0065$ & $6.019\pm0.072$ & --\\
Convolution only & MSE$\downarrow$ & $6.185\pm0.24$ & $\mathbf{3.783\pm0.13}$ & $5.53\pm0.14$ & $14.41\pm0.75$ & --\\
Additive & MSE$\downarrow$ & $0.07723\pm0.0097$ & $\mathbf{0.008784\pm0.00091}$ & $0.03556\pm0.0029$ & $5.382\pm0.11$ & --\\
Mixed & MSE$\downarrow$ & $0.05122\pm0.0042$ & $\mathbf{0.007498\pm0.00067}$ & $0.03212\pm0.0016$ & $3.252\pm0.1$ & --\\
Multiplicative & MSE$\downarrow$ & $0.04827\pm0.00094$ & $\mathbf{0.007838\pm0.0021}$ & $0.0291\pm0.0042$ & $2.803\pm0.064$ & --\\
Missing coordinates & MSE$\downarrow$ & $6.63\pm0.58$ & $6.432\pm0.16$ & $\mathbf{6.146\pm0.67}$ & $13.94\pm2.1$ & --\\
Non-Gaussian additive & MSE$\downarrow$ & $0.5101\pm0.011$ & $\mathbf{0.1277\pm0.0024}$ & $0.2944\pm0.0045$ & $4.204\pm0.2$ & --\\
Nonlinear clipping & MSE$\downarrow$ & $8.685\pm0.24$ & $\mathbf{5.101\pm0.1}$ & $7.518\pm0.24$ & $11.54\pm0.1$ & --\\
Random multiplicative & MSE$\downarrow$ & $1.097\pm0.048$ & $\mathbf{0.1961\pm0.005}$ & $0.6502\pm0.019$ & $3.819\pm0.14$ & --\\
\midrule\multicolumn{7}{@{}l}{\textbf{Gaussian witness field}\quad AVF 1 = R-Dyn, AVF 2 = DualAffine}\\*
Benchmark stratum & Metric & Linear & AVF 1 & AVF 2 & GAF-ODE & GAF-IER\\*\midrule
\multicolumn{7}{@{}l}{\emph{Scores in $10^{-3}$ units.}}\\*
Both regimes & MSE$\downarrow$ & $1.93\pm0.12$ & $\mathbf{0.1395\pm0.015}$ & $1.198\pm0.11$ & $2.934\pm0.79$ & --\\
\end{longtable}
\endgroup
\FloatBarrier
\bookmark[level=0,dest=section.1]{1  Introduction}
\bookmark[level=0,dest=section.2]{2  Algebraic velocity fields}
\bookmark[level=1,dest=subsection.2.1]{Branch allocation objectives}
\bookmark[level=0,dest=section.3]{3  Velocity risk and endpoint transport}
\bookmark[level=0,dest=section.4]{4  When integration reverses the ranking}
\bookmark[level=1,dest=subsection.4.1]{Readout comparison}
\bookmark[level=1,dest=subsection.4.2]{Resolution on power grids}
\bookmark[level=1,dest=subsection.4.3]{Missing mass at the critical ratio}
\bookmark[level=1,dest=subsection.4.4]{Logarithmic complexity}
\bookmark[level=0,dest=section.5]{5  From training states to solver queries}
\bookmark[level=1,dest=subsection.5.1]{The midpoint threshold}
\bookmark[level=1,dest=subsection.5.2]{Frozen radial features and interventions}
\bookmark[level=1,dest=subsection.5.3]{Planar generation and coordinate signs}
\bookmark[level=0,dest=section.6]{6  Solver choice in restoration}
\bookmark[level=1,dest=subsection.6.1]{Conditional restoration on nine channels}
\bookmark[level=1,dest=subsection.6.2]{When does field error predict transport?}
\bookmark[level=0,dest=section.7]{7  Paired image and speech restoration}
\bookmark[level=1,dest=subsection.7.1]{Natural images}
\bookmark[level=1,dest=subsection.7.2]{Branch supervision}
\bookmark[level=1,dest=subsection.7.3]{Speech enhancement}
\bookmark[level=0,dest=section.8]{8  Related work and discussion}
\bookmark[level=0,dest=section.9]{9  Conclusion}
\bookmark[level=0,dest=avfguide]{Appendix guide}
\bookmark[level=0,dest=avfinventory]{Model inventory}
\bookmark[level=0,dest=appendix.appendix.A]{A  Notation and interfaces}
\bookmark[level=0,dest=appendix.appendix.B]{B  Representation and conditional transport theory}
\bookmark[level=1,dest=subsection.appendix.B.13]{Finite-budget reversal}
\bookmark[level=1,dest=subsection.appendix.B.15]{Missing mass at the critical ratio}
\bookmark[level=1,dest=subsection.appendix.B.18]{Logarithmic complexity}
\bookmark[level=1,dest=subsection.appendix.B.22]{State-dependent adaptation}
\bookmark[level=1,dest=subsection.appendix.B.26]{Intervening on learned radial flows}
\bookmark[level=1,dest=subsection.appendix.B.34]{Interface-induced reversal}
\bookmark[level=1,dest=subsection.appendix.B.36]{Bounded-feature reversal and quadrature}
\bookmark[level=1,dest=subsection.appendix.B.37]{Euler complexity of the fitted product}
\bookmark[level=1,dest=subsection.appendix.B.38]{Finite budgets for the fitted product}
\bookmark[level=1,dest=subsection.appendix.B.39]{Approximate features}
\bookmark[level=1,dest=subsection.appendix.B.40]{Frozen-feature refits}
\bookmark[level=1,dest=subsection.appendix.B.42]{Which query changes the winner?}
\bookmark[level=1,dest=subsection.appendix.B.47]{Marginal accuracy and critical equality}
\bookmark[level=1,dest=subsection.appendix.B.49]{Grid placement and calibration}
\bookmark[level=1,dest=subsubsection.appendix.B.49.2]{Velocity and state interventions}
\bookmark[level=0,dest=appendix.appendix.C]{C  Learning geometry}
\bookmark[level=0,dest=appendix.appendix.D]{D  Allocation and integration}
\bookmark[level=1,dest=subsection.appendix.D.1]{Allocation objectives and the exponential step}
\bookmark[level=1,dest=subsubsection.appendix.D.1.1]{Safeguards and finite-step objectives}
\bookmark[level=1,dest=subsection.appendix.D.4]{Two-call identity and Wasserstein costs}
\bookmark[level=1,dest=subsection.appendix.D.7]{Trajectory errors and coverage}
\bookmark[level=0,dest=appendix.appendix.E]{E  Analytical comparisons}
\bookmark[level=0,dest=appendix.appendix.F]{F  Exact-field experiments}
\bookmark[level=1,dest=subsection.appendix.F.2]{Allocating a fixed Gaussian velocity}
\bookmark[level=0,dest=appendix.appendix.G]{G  Planar generation}
\bookmark[level=1,dest=subsection.appendix.G.3]{Observation-free interfaces and planar targets}
\bookmark[level=2,dest=avfsigns]{Sign changes under discrete solvers}
\bookmark[level=1,dest=subsection.appendix.G.4]{Planar models and rank reversals}
\bookmark[level=1,dest=subsection.appendix.G.5]{Matched heads and endpoint metrics}
\bookmark[level=1,dest=subsection.appendix.G.6]{Selection on independent planar draws}
\bookmark[level=1,dest=subsection.appendix.G.7]{Matched readouts and rank agreement across panels}
\bookmark[level=1,dest=subsection.appendix.G.8]{Planar scores across ten independent panels}
\bookmark[level=1,dest=subsection.appendix.G.9]{Sensitivity of planar selection}
\bookmark[level=0,dest=appendix.appendix.H]{H  Synthetic conditional restoration}
\bookmark[level=1,dest=subsection.appendix.H.3]{Held-out interventions and reversals}
\bookmark[level=1,dest=subsubsection.appendix.H.3.1]{Independent panels and trajectory error}
\bookmark[level=1,dest=subsection.appendix.H.6]{Selection across seeds}
\bookmark[level=1,dest=subsection.appendix.H.19]{Transferring candidate sets}
\bookmark[level=1,dest=subsection.appendix.H.20]{Fixed outputs at 64 to 4,096 draws}
\bookmark[level=2,dest=subsubsection.appendix.H.20.2]{Solver rankings and the StateAffine failure}
\bookmark[level=2,dest=subsubsection.appendix.H.20.3]{Interface reversals}
\bookmark[level=2,dest=subsubsection.appendix.H.20.4]{Held-out selection}
\bookmark[level=2,dest=subsubsection.appendix.H.20.5]{All scores by channel and interface}
\bookmark[level=2,dest=subsubsection.appendix.H.20.6]{Field and endpoint rankings at 4,096 draws}
\bookmark[level=2,dest=subsubsection.appendix.H.20.7]{Ten shared interfaces and fixed-solver selection}
\bookmark[level=2,dest=subsubsection.appendix.H.20.8]{Choosing by field or endpoint error within a task}
\bookmark[level=2,dest=subsubsection.appendix.H.20.9]{Which interfaces drive the restoration result?}
\bookmark[level=0,dest=appendix.appendix.I]{I  Gaussian conditional regression}
\bookmark[level=0,dest=appendix.appendix.J]{J  Image restoration}
\bookmark[level=1,dest=subsection.appendix.J.2]{Two-call decomposition}
\bookmark[level=1,dest=subsection.appendix.J.3]{Solver refinement and compensation}
\bookmark[level=0,dest=appendix.appendix.K]{K  Speech enhancement}
\bookmark[level=1,dest=subsection.appendix.K.1]{Paired speech comparisons}
\bookmark[level=0,dest=appendix.appendix.L]{L  Features and ablations}
\bookmark[level=0,dest=appendix.appendix.M]{M  Protocols and uncertainty}
\bookmark[level=1,dest=avfmatched]{Matched comparisons across all interfaces}
\bookmark[level=1,dest=subsection.appendix.M.3]{Paired seed differences}
\bookmark[level=1,dest=subsection.appendix.M.4]{Branch supervision across solvers}
\bookmark[level=1,dest=subsection.appendix.M.5]{Image and speech rankings across budgets}
\bookmark[level=0,dest=appendix.appendix.N]{N  Related work}
\bookmark[level=0,dest=appendix.appendix.O]{O  Lean correspondence}
\bookmark[level=1,dest=subsection.appendix.O.1]{Formal statements and assumptions}
\bookmark[level=0,dest=appendix.appendix.P]{P  Generative Anchored Fields}
\end{document}